\documentclass[10pt]{article}

\usepackage[a4paper,left=2.4cm,right=2.4cm,top=2.6cm,bottom=2.6cm]{geometry}

\usepackage[T1]{fontenc}
\usepackage[utf8]{inputenc}
\usepackage{utopia}                   
\usepackage[scaled=0.92]{helvet}      
\usepackage{courier}
\usepackage{microtype}

\usepackage{amsmath,amssymb}
\usepackage{textcomp}

\usepackage{graphicx}
\usepackage{booktabs}
\usepackage{pdfpages}
\usepackage{float}
\usepackage[section]{placeins}
\usepackage[labelfont={bf,sf},textfont=normalfont,labelsep=period,
            font=small,justification=justified,singlelinecheck=false]{caption}

\usepackage{xcolor}
\definecolor{linkcol}{HTML}{8C1C13}
\usepackage[colorlinks=true,allcolors=linkcol,breaklinks=true]{hyperref}
\usepackage{url}

\usepackage[super,comma,sort&compress]{natbib}
\usepackage{titlesec}
\titleformat{\section}{\sffamily\large\bfseries}{\thesection}{0.6em}{}
\titleformat{\subsection}{\sffamily\normalsize\bfseries}{\thesubsection}{0.6em}{}
\titleformat{\subsubsection}{\sffamily\small\bfseries\itshape}{}{0em}{}
\titlespacing*{\section}{0pt}{2.2ex plus .4ex minus .2ex}{1.0ex plus .2ex}
\titlespacing*{\subsection}{0pt}{1.8ex plus .3ex minus .2ex}{0.7ex plus .2ex}
\titlespacing*{\subsubsection}{0pt}{1.4ex plus .3ex minus .2ex}{0.5ex plus .2ex}
\usepackage{fancyhdr}
\usepackage{setspace}
\begin{document}

\nocite{ref1,ref2,ref3,ref4,ref5,ref6,ref7,ref8,ref9,ref10,ref11,ref12,ref13,ref14,ref15,ref16,ref17,ref18,ref19,ref20,ref21,ref22,ref23,ref24,ref25,ref26,ref27,ref28,ref29,ref30,ref31,ref32,ref33,ref34,ref35,ref36,ref37,ref38}

\begin{center}
{\sffamily\LARGE\bfseries
Interpretable classifiers teach a small language model\\[2pt]
to predict context-dependent perturbation response\par}

\vspace{1.2em}

{\large
Barbara Bodinier, Gaetan Dissez, Lucile Ter-Minassian, Denis Fouchard,\\
Nitesh Kamlashankar Pandey, Roberta Codato, Almudena Espin-Perez\par}

\vspace{0.7em}

{\itshape Owkin, Inc., New York, NY, USA\par}

\vspace{0.4em}

{\small Correspondence: \texttt{barbara.bodinier@gmail.com}\par}
\end{center}

\vspace{0.8em}

\begin{center}
\begin{minipage}{0.92\textwidth}
{\sffamily\bfseries\small Abstract}\\[0.3em]
{\small
Predicting from baseline transcriptomics which cancer models are sensitive to a
perturbation underpins drug discovery. Perturbation-specific classifiers require
screening data per perturbation and provide no biological rationale. Large language
models (LLMs) perform at chance, preventing their direct use as teachers for
post-training. Here, we curate a question--answer benchmark of 26,624
context-dependent responses, spanning 111 perturbations across 1,385 cancer cell
lines and organoids, and combine machine learning with LLM post-training. Mechanism
reports with predictive genes from regularized regressions serve as privileged
information for the teacher. We introduce relative accuracy with cited genes,
quantifying the predictive signal recovered and rewarding it during reinforcement
learning. Post-training a 4-billion-parameter model raises balanced accuracy from
51\% to 67\% and relative accuracy from 60\% to 86\%, approaching
perturbation-specific classifiers and outperforming larger commercial models. While
accuracy on unseen perturbations remains modest, cited genes are predictive and
scaling trends suggest potential for better generalisation.}
\end{minipage}
\end{center}

\vspace{1.2em}
\section{Introduction}

Predicting how cancer models respond to genetic and pharmacological perturbations is
a central problem in drug discovery. It underpins the identification of therapeutic
targets, the stratification of patients likely to benefit from a treatment and the
repositioning of existing drugs to new indications. Large-scale preclinical screens
have measured the viability of cancer cell lines after genome-wide CRISPR
knockouts\cite{ref1,ref2} or treatment with hundreds of compounds\cite{ref3,ref4,ref5}.
These experiments have recently been extended to next-generation cancer models,
including patient-derived three-dimensional (3D) \textit{in vitro} models\cite{ref1},
collectively referred to as ``organoids'' in the present paper. Organoids better
preserve the architecture and clinical treatment responses of patient tumors than
traditional 2D cell lines. However, while baseline transcriptomics profiling of
organoids is becoming increasingly widespread, functional perturbation and
drug-sensitivity data remain scarce.

Machine learning approaches have previously been proposed to predict perturbation
response from molecular profiles, including deep learning models of gene
dependency\cite{ref6} and systematic benchmarks of response prediction
methods\cite{ref7}. Among these, perturbation-specific regression models fitted on
baseline gene expression remain among the best-performing approaches\cite{ref7}. This
task differs from the prediction of transcriptomic responses to perturbations,
addressed by models such as CPA\cite{ref8}, GEARS\cite{ref9},
CellGemma\cite{ref10}, single-cell foundation models\cite{ref11}, and by language
models including rbio1\cite{ref12}, C2S-Scale\cite{ref15} and Thalamus\cite{ref14},
which predict how a perturbation changes gene expression rather than its phenotypic
outcome. Perturbation-specific classifiers have two main limitations. First, their
interpretability is limited as predictions are not accompanied by a biological
rationale explaining the underlying mechanisms of response. Second,
perturbation-specific models require screening data for each perturbation for model
fitting, and therefore cannot be applied to a perturbation that has not previously
been tested experimentally.

Large language models (LLMs) could address both limitations. First, LLMs generate not
only a prediction but also a report explaining the reasoning behind it. Provided that
these explanations are grounded in relevant biology, they give access to plausible
mechanisms of response, which can support the generation of hypotheses on biomarkers
and combination partners. Second, LLMs can combine the biological knowledge acquired
during pre-training with insights learned from data during post-training, across many
perturbations and disease models. If the reasoning learned this way generalises, it
could enable predictions for perturbations without any screening data. In the present
paper, we ask whether an LLM can learn biological reasoning about perturbation
response that transfers to new perturbations. To provide the model with its
biological input, we follow the paradigm introduced by Cell2Sentence\cite{ref13} and
C2S-Scale\cite{ref15}, in which transcriptomic profiles are represented as cell
sentences, defined as lists of genes ranked by expression. We focus on a language
model relying only on its parametric knowledge, without tool calls or retrieval, in
contrast with agentic systems for biomedical research\cite{ref16}.

In oncology, the most valuable perturbations are those with context-dependent
effects. Perturbations that are lethal across all cancer models, such as the knockout
of core essential genes, are likely to be toxic to healthy tissues as well, while
perturbations with no effect in any model are unlikely to be effective. In contrast,
perturbations that are effective only in specific contexts offer a therapeutic window
and a basis for patient selection, and are therefore the most relevant targets for
drug development. We therefore restrict the scope of our study to the prediction of
context-dependent perturbation response, i.e. which disease models respond to a given
perturbation. Specifically, we focus on the prediction of viability response,
formulated as a binary outcome (sensitive or resistant), from the baseline
transcriptomic profile of the disease model measured by bulk RNAseq before
perturbation. Binary labels make responses comparable across studies and perturbation
types, and provide verifiable answers for model training and evaluation.

Post-training with supervised fine-tuning (SFT) and reinforcement learning (RL) from
verifiable rewards has proven successful in improving the reasoning abilities of
LLMs, as illustrated by DeepSeek-R1, which revealed the potential of reinforcement
learning for reasoning\cite{ref17}. The classical post-training recipe consists of
generating synthetic completions with a teacher model, selecting high-quality
completions by rejection sampling, fine-tuning a student model on these completions,
and further training it with RL\cite{ref18}. This approach has led to improved
performance on specialised biomedical tasks\cite{ref12,ref19,ref20}. The two stages
play complementary roles. SFT instills the expected format and domain knowledge. RL
only requires a reward rather than a full reference answer, which allows the model to
explore diverse reasoning paths, and tends to generalise better than SFT\cite{ref18}.
However, RL has been shown to reinforce reasoning paths that the model can already
produce rather than creating new ones\cite{ref21,ref22}, which makes the quality of
the model obtained after SFT critical. Knowledge can also be injected through
continued pre-training on domain-specific corpora\cite{ref18}. Here, we focus on
post-training alone, to assess whether the biological knowledge already acquired
during pre-training can be leveraged for perturbation response prediction, and leave
continued pre-training for future work. For perturbation response prediction, the
classical post-training recipe fails at its first step: both open-weight and
commercial LLMs, including language models trained on transcriptomic tasks, predict
response close to chance level, so that no teacher model can generate reasoning
traces of sufficient quality for SFT.

In this work, we address this limitation and make three contributions. First, we
curate a question and answer benchmark from public preclinical screens
(DepMap\cite{ref2}, DepMap NextGen\cite{ref1,ref2}, CTRP\cite{ref3},
PRISM\cite{ref4} and GDSC\cite{ref5}), covering cancer cell lines and organoids,
genetic knockouts and drugs. We restrict the benchmark to perturbations with a
context-dependent response that is predictable from RNAseq, and balance sensitive and
resistant examples for each perturbation to avoid shortcut learning. Response
prediction is evaluated by balanced accuracy, the mean of the accuracies in sensitive
and resistant examples, for which chance level is 50\%. Data splits evaluate
generalisation to perturbations unseen during post-training, to held-out indications,
and to an external study (GDSC). As all perturbations were selected for having a
transcriptomic signal, the benchmark assesses whether the model can predict responses
to new perturbations known to be predictable from RNAseq, rather than to arbitrary
untested perturbations. Second, we propose a mechanism-guided teacher, which combines
the strengths of classical machine learning and LLMs. For each perturbation, we
identify predictive genes with interpretable classifiers (logistic LASSO regression),
and use an LLM to generate a report describing plausible biological mechanisms
involving these genes and the perturbation target. These reports are provided in the
system prompt of the teacher model, which substantially improves the quality of the
completions used for SFT. The mechanism reports act as privileged
information\cite{ref23}, available to the teacher during training but not to the
student at inference. Third, we introduce the relative accuracy with cited genes, a
metric quantifying the share of the predictive signal available in RNAseq that is
recovered by the genes cited by the model. While balanced accuracy measures whether
the predicted label is correct, relative accuracy measures whether the cited genes
are predictive of response, from 0\% at chance to 100\% for the full model. We use
relative accuracy both to evaluate biological grounding and as a reward during RL.

Providing mechanism reports to the teacher model (Qwen3-32B) increases its balanced
accuracy from 54\% to 63\%, and its relative accuracy with cited genes from 53\% to
81\%, yielding better-quality completions for SFT. Our post-trained Qwen3-4B student
model improves at each stage of post-training, from near-chance performance with the
base model to a balanced accuracy of 60\% after SFT and 67\% after RL in seen
perturbations. Relative accuracy with cited genes also increases from 60\% to 80\%
and 86\%, respectively. The post-trained model approaches the performance of
classical machine learning classifiers in perturbations seen during post-training,
while providing an explanation for each prediction. In fully unseen perturbations,
the model cites predictive genes (relative accuracy of 77\%), although this
translates into a modest gain in accuracy. Our 4B model outperforms larger
general-purpose commercial models in DepMap NextGen, a comparison restricted to
models released before this dataset was made public to rule out pre-training data
leakage. Replacing the cell sentence with a random one reduces accuracy to near
chance, demonstrating that the model relies on its biological input. Finally, scaling
analyses show that performance continues to improve with student model size and SFT
dataset size, suggesting that the model is not at capacity.

\section{Results}

\subsection{Response is driven by the perturbation more than by the disease model}

Binary labels indicating sensitivity or resistance to a given perturbation were
defined from the continuous gene dependency scores in DepMap and DepMap NextGen
(Supplementary Figure~1), or from the continuous IC50 values in CTRP/PRISM
(Supplementary Table~1). To characterise the main sources of variation in
perturbation response across preclinical cancer models, we used additive two-way
fixed-effect models predicting response from perturbation and disease model identity
(Supplementary Figure~2). Across all three datasets, perturbation identity was the
predominant determinant of response, accounting for 73\% to 78\% of total variance
(Supplementary Figure~2A). In contrast, disease model effects were negligible
($<$2\% across datasets), indicating that cell lines and organoids do not tend to be
broadly sensitive or resistant across perturbations. The fixed-effects decomposition
also captured modest covariance between perturbation and disease model effects in
CTRP/PRISM, reflecting non-random testing patterns across compounds and lineages.
Functional annotations explained a substantial share of perturbation variance.
Top-level Reactome pathways accounted for 31.8\% and 30.9\% of gene knock-out
response variance in DepMap and in DepMap NextGen, respectively, while annotated
mechanisms of action accounted for 74.1\% of drug response variance in CTRP/PRISM
(Supplementary Figure~2C). The residual variance (ranging from 22.2\% to 29.3\%)
reflects the context-dependent response variability that we aim to explain from
transcriptomics profiles in the present paper.

Perturbations were classified as inactive, pan-active or selective based on their
adjusted response prevalence, which is estimated from the fixed-effects model to
account for differences in the disease models tested for each perturbation. Selective
(adjusted prevalence between 5\% and 95\%) and pan-active (above 95\%) gene
perturbations exhibited enrichment in various pathways compared to inactive (below
5\%) perturbations (Supplementary Figure~3), including core cell cycle and metabolic
machinery (e.g. RNA metabolism, cell cycle, DNA replication; adjusted
$P<10^{-50}$) and proliferation hallmarks (Myc and E2F targets). Interestingly,
selective perturbations were specifically enriched in oxidative phosphorylation
targets. These patterns are consistent with known biology: dependency on core
machinery is shared across disease models, whereas reliance on oxidative
phosphorylation rather than glycolysis varies with lineage and genotype, making it a
context-dependent vulnerability rather than a universal one. We restricted downstream
analyses to selective perturbations, which specifically showcase context-dependent
responses (Supplementary Figure~4).

\begin{figure}[p]
\centering
\includegraphics[width=\textwidth,height=0.80\textheight,keepaspectratio]{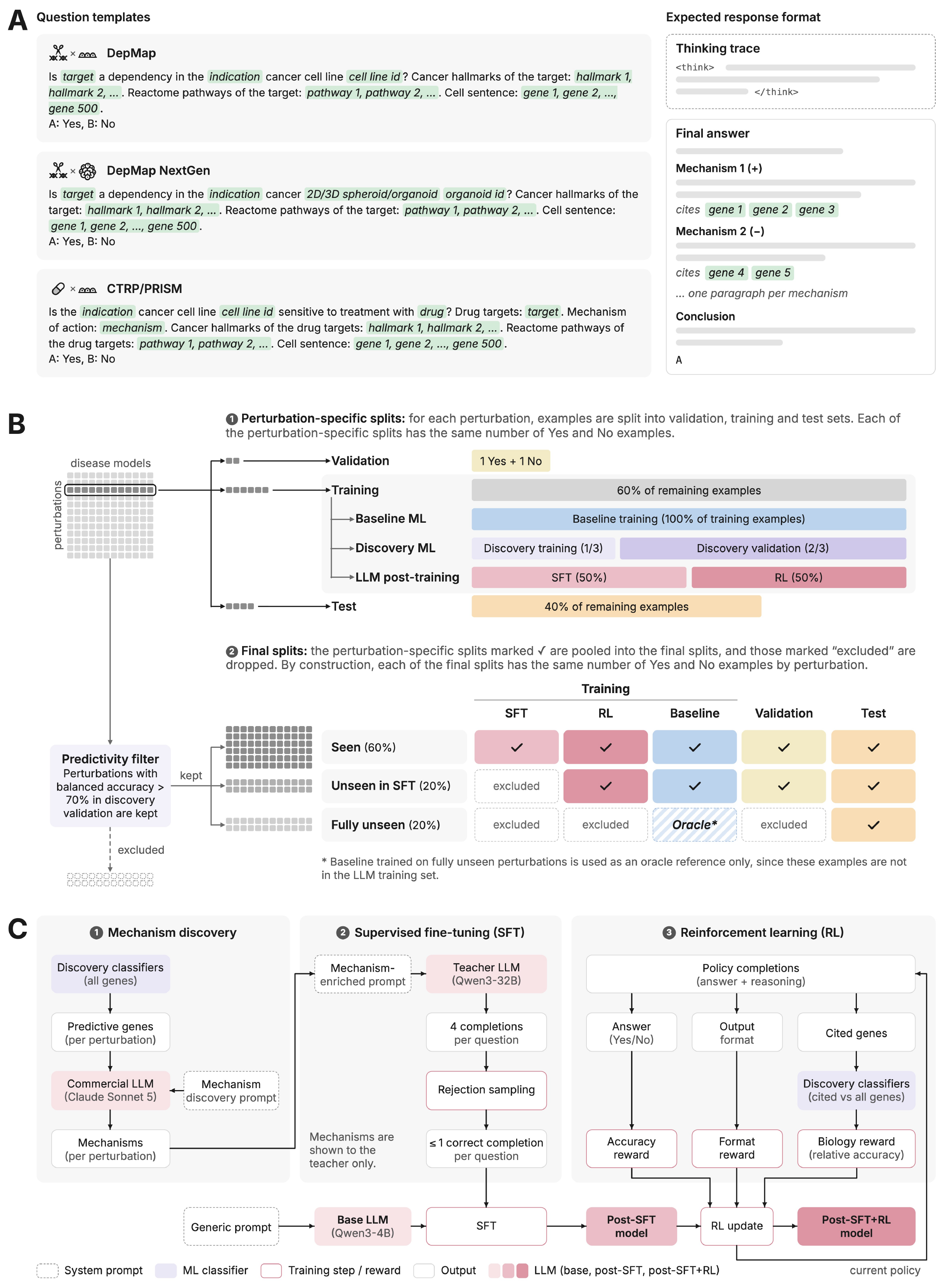}
\caption{\textbf{Benchmark, data splits and post-training recipe.}
(A) Question templates are shown for gene knockouts in DepMap and DepMap NextGen and
for drugs in CTRP/PRISM, together with the expected response format, which contains a
reasoning trace, one paragraph per mechanism citing supporting genes, and the answer.
(B) For each perturbation, examples are split into validation, training and test sets,
and the training set is further split for baseline classifiers, discovery classifiers
and LLM post-training. Perturbations predictable from RNAseq are assigned to seen,
unseen in SFT and fully unseen groups, and pooled into final splits balanced between
Yes and No examples. (C) In the post-training recipe, mechanism reports derived from
discovery classifiers guide the teacher LLM, whose filtered completions are used for
SFT of the student LLM, followed by RL with format, accuracy and biology rewards.}
\label{fig:1}
\end{figure}

\subsection{Baseline gene expression predicts response to a subset of selective
perturbations}

To provide language models with a compact baseline transcriptomic context, each
disease model was represented by a cell sentence, defined as the list of its 500 most
expressed genes out of the 5,000 highly variable genes (Figure~\ref{fig:1}A). A
500-gene cell sentence provides an effective trade-off between dimensionality and
information retention, capturing 93\% of the pairwise rank distance structure of full
expression profiles (Supplementary Figure~5). Low-dimensional UMAP embeddings
confirmed that 500-gene cell sentences preserve the alignment of cell lines and
organoids relative to full log2(TPM) counts without introducing distortion
(Supplementary Figure~6).

To identify perturbations inducing predictable responses from cell sentences, we
fitted perturbation-specific logistic LASSO regressions in the discovery training set
to predict response from binary indicators of gene presence in the 500-gene cell
sentence (Figure~\ref{fig:1}B and Supplementary Figure~7). We assessed the
sensitivity of this approach to the choice of input and classifier across the 2,181
selective perturbations in DepMap, using balanced accuracy in the discovery
validation set. Using more than 500 genes in the cell sentence did not further
improve balanced accuracy (Supplementary Figure~8). Gene presence in the 500-gene
cell sentence outperformed all other RNAseq representations, including gene ranks in
the cell sentence, principal components of log-transformed TPM counts, and embeddings
from foundation models of gene expression or gene descriptions (GenePT, scGPT,
C2S-Scale, BulkFormer, UCE and CellGemma), with median differences in accuracy
ranging from 0.7\% to 5.1\% (Supplementary Figure~9). This held even for
representations derived from TPM counts rather than cell sentences, namely PCA on the
5,000 highly variable genes, and GenePT-w\cite{ref24}, scGPT\cite{ref25},
BulkFormer\cite{ref26} and UCE\cite{ref27} on the full protein-coding transcriptome.
These results suggest that 500-gene cell sentences preserve the predictive signal in
RNAseq for this task.

The tabular foundation model TabICL\cite{ref28} did not outperform Ridge regression,
suggesting that regularised logistic regressions remain a strong approach for this
task (Supplementary Figure~10A). Logistic LASSO regressions performed slightly below
Ridge regressions (median difference of 2.9\%) but enabled the identification of
predictive genes for each perturbation, and were therefore used as discovery models
(Supplementary Figure~10B).

For most perturbations, classifiers trained in DepMap cell lines led to lower
performances in DepMap NextGen organoids compared to classifiers trained in DepMap
NextGen (Supplementary Figure~11). These results suggest limited transferability of
insights from our models trained in cancer cell lines to organoids, and justify the
need to train classifiers separately in DepMap and DepMap NextGen in the present
study.

We retained perturbations with balanced accuracy above 70\% in the discovery
validation set to ensure that there is sufficient prediction signal in baseline
transcriptomics profiles for LLM post-training and evaluation (Figure~\ref{fig:1}B
and Supplementary Figure~4). Note that, due to small sample size, we observed
differences in balanced accuracies calculated in the discovery validation set (used
for perturbation selection) or test set (used for downstream evaluation),
particularly in DepMap NextGen (Supplementary Figure~12). Selected perturbations were
then partitioned into seen, unseen in SFT, and fully unseen groups
(Figure~\ref{fig:1}B).

\subsection{Mechanism reports derived from classical ML improve teacher completions}

\begin{figure}[p]
\centering
\includegraphics[width=0.86\textwidth]{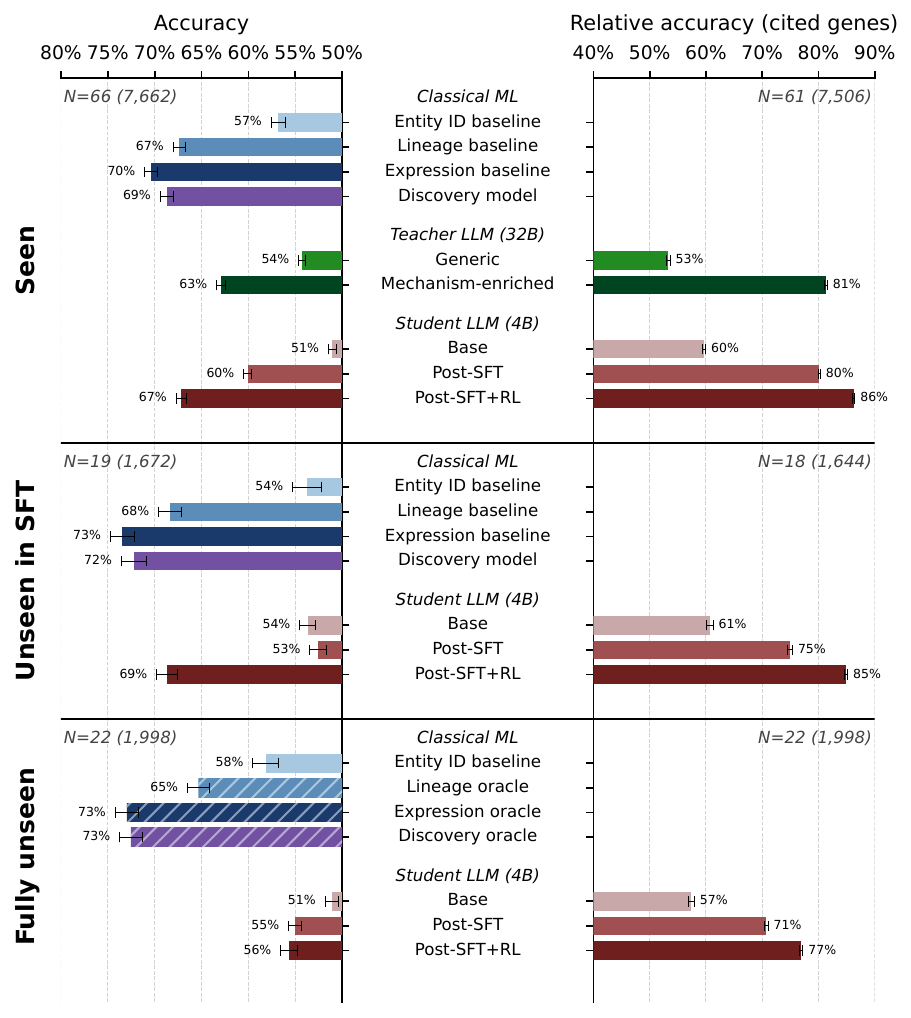}
\caption{\textbf{Prediction accuracy and biological grounding of classifiers and
language models.}
Balanced accuracy in the test set (left) is shown for classical ML classifiers, for
the teacher LLM (Qwen3-32B) with generic or mechanism-enriched system prompts, and for
the student LLM (Qwen3-4B) before and after post-training, by perturbation group
(rows). LLM accuracy is averaged over four completions per question. Hatched bars show
classifiers trained on fully unseen perturbations, which are used as oracle references.
Relative accuracy with cited genes (right) measures the predictive signal recovered by
the genes cited in the final answer, from 0\% (chance) to 100\% (expression baseline).
Perturbations whose expression baseline did not exceed chance in the test set are
excluded, so fewer perturbations contribute to relative accuracy than to accuracy. N
indicates the number of perturbations, with the number of questions in parentheses.
Error bars show the standard error of the mean induced by the disease models sampled
for each perturbation, with the set of perturbations treated as fixed.}
\label{fig:2}
\end{figure}

With a generic system prompt incentivising biological reasoning (Supplementary
Table~4), base language models yielded predictive accuracy close to chance (54\%
balanced accuracy with Qwen3-32B; Figure~\ref{fig:2}) and low self-consistency (40\%
of questions with strictly less than 3 of 4 completions leading to the same final
answer; Supplementary Table~5). As such, these language models cannot be used
directly as teacher models to generate good quality completions for supervised
fine-tuning (SFT) as in classical post-training recipes\cite{ref17}. To circumvent
this limitation, we propose a novel strategy where (i) we fit logistic LASSO
regressions to identify predictive genes (nonzero coefficients) of response to a
given perturbation, (ii) we generate a structured report with a large language model
(Claude Sonnet 5) explaining plausible biological mechanisms involving predictive
genes and the perturbation target, and (iii) we provide this report in
perturbation-specific system prompts for the language model (Figure~\ref{fig:1}C,
Supplementary Table~4). Providing these structured mechanism reports in the system
prompts increased accuracy from 54\% to 63\% (Figure~\ref{fig:2}). The increase in
accuracy is consistent across perturbations (Supplementary Figure~13).

To measure the quality of biological reasoning, we introduced a novel metric defined
as the balanced accuracy of a classifier fitted on cited genes in the answer relative
to the balanced accuracy of a classifier fitted on all genes (Figure~\ref{fig:1}C).
Our relative accuracy metric is corrected for chance, so that 0\% corresponds to
chance level and 100\% to the performance of the full model. The use of mechanism
reports led to an increase in relative accuracy with cited genes from 53\% with
generic system prompts to 81\% with mechanism-enriched system prompts
(Figure~\ref{fig:2}).

Beyond the open-weight base models evaluated above, we also assessed how commercial
language models could perform on the task of predicting sensitivity or resistance to
a perturbation from transcriptomic profiles. Using the same generic system prompt
incentivising biological reasoning, commercial models also reached a predictive
accuracy close to chance (balanced accuracy of 45--52\% across models;
Figure~\ref{fig:3}). This suggests that the task requires complex biological
reasoning that current large language models do not reliably perform, and that the
poor performance of base models is not specific to open-weight models.

\subsection{Mechanism-grounded SFT transfers these gains to a small student model}

We generated a question and answer (Q\&A) dataset for SFT by retaining completions
with valid format, correctly predicted label and good self-consistency
(Figure~\ref{fig:1}C, Supplementary Table~5). SFT increased balanced accuracy in seen
perturbations from 51\% with the base model (Qwen3-4B) to 60\% with our post-SFT
model (Figure~\ref{fig:2}). These improvements were observed for most perturbations
(Supplementary Figure~14). Relative accuracy with cited genes also increased in seen
perturbations from 60\% with the base model to 80\% with the post-SFT model. The
post-SFT model almost reaches performances of the mechanism-enriched teacher model
(accuracy of 63\% and relative accuracy of 81\%), which suggests that the increase in
answer quality observed when providing mechanisms in system prompts is transferred to
the student model during fine-tuning. SFT also resulted in an increase in relative
accuracy in perturbations that are unseen in SFT or fully unseen, reaching 75\% and
71\%, respectively (Figure~\ref{fig:2}). However, SFT alone yielded more moderate
improvements in accuracy in unseen perturbations (reaching 53\% in perturbations
unseen in SFT and 55\% in fully unseen perturbations). These results are consistent
across the DepMap, DepMap NextGen and CTRP/PRISM studies (Supplementary Figure~15).

In comparison, SFT using completions generated with the generic system prompt yielded
a more modest increase in accuracy (reaching 54\% in seen perturbations) and no
increase in relative accuracy with cited genes compared to the base model
(Supplementary Figure~16). This ablation study demonstrates that the increase in
performance is driven by the use of mechanism reports when generating teacher
completions, and not by the use of SFT alone.

\subsection{RL improves prediction and biological grounding beyond SFT}

We further post-trained the post-SFT model with Group Relative Policy Optimization
(GRPO) using a composite verifiable reward capturing answer formatting, accuracy and
relative accuracy with cited genes (Figure~\ref{fig:1}C). RL with GRPO consistently
improved both response prediction and mechanistic grounding across all perturbation
groups (Figure~\ref{fig:2}, Supplementary Figure~14). Compared to the post-SFT model,
our post-SFT+RL model led to an absolute increase in balanced accuracy ranging from
1\% (in fully unseen perturbations) to 16\% (in perturbations unseen in SFT), and to
an absolute increase in relative accuracy ranging from 6\% (in seen or fully unseen
perturbations) to 10\% (in perturbations unseen in SFT). Interestingly, the
post-SFT+RL model outperforms the mechanism-enriched teacher in seen perturbations,
with an absolute increase of 4\% in balanced accuracy and 5\% in relative accuracy.

Post-trained models displayed good self-consistency, with a clear increase in the
proportion of consistently correct answers following post-training (Supplementary
Figure~20). Stratified analyses by study (Supplementary Figure~15), indication
(Supplementary Figure~17), or ground truth labels (Supplementary Table~6) showed
similar performance improvements following post-training. Notably, results are
consistent in unseen indications, which are held-out of training (Supplementary
Figure~18). In the external validation study (GDSC), our post-SFT+RL model performed
best for 2 of the 4 drugs, our post-SFT model performed best for one drug, and all
models performed worse than random for the last drug (Supplementary Figure~19).

Training traces showed that the use of the continuous relative accuracy reward
stabilised policy optimisation, notably by reducing the proportion of groups with
zero reward variance which provide no learning signal (up to 54\% when using the
format and accuracy rewards only, and up to 12\% when adding the continuous relative
accuracy reward; Supplementary Figure~21). Despite the additional cost of computing
the relative accuracy reward, training was slightly faster with this reward (27.6 vs
28.9 hours for 4 epochs), consistent with the shorter completions it induced (about
1,600 vs 2,600 tokens on average). The use of the relative accuracy reward leads to
an absolute increase in relative accuracy in the test set ranging from 6\% to 9\%,
and to a modest increase in accuracy up to 3\% (Supplementary Figure~22).

\subsection{The post-trained model approaches classical ML accuracy and adds
mechanistic explanations}

We first compared the performances of classical machine learning classifiers on the
test set (Figure~\ref{fig:2}). As expected by design, with selective perturbations
only and balanced numbers of ``Yes'' and ``No'' questions for each perturbation, a
baseline using disease model and perturbation identities performed close to chance
(54\% to 58\% balanced accuracy). This confirms that our benchmark cannot be solved
from the general sensitivity of disease models or the overall response rate of
perturbations, but requires capturing context-dependent responses.
Perturbation-specific classifiers using the tissue of origin of the disease model as
input reached 65\% to 68\%, showing that the indication alone carries a substantial
part of the predictive signal. Expression-based classifiers performed best, with a
balanced accuracy of 70\% in seen perturbations and 73\% in perturbations that are
unseen in SFT (expression baseline). The discovery models, which were used to
identify predictive genes for mechanism inference, performed slightly below the
expression baseline (69\% in seen perturbations and 72\% in perturbations unseen in
SFT), as they were fitted in the discovery training set, which corresponds to one
third of the training set.

In seen perturbations, the post-SFT+RL model reached a balanced accuracy of 67\%,
close to that of the expression baseline (70\%) and comparable to that of the lineage
baseline (67\%). In perturbations unseen in SFT but seen in RL, it reached 69\%,
compared with 73\% for the expression baseline and 68\% for the lineage baseline.
Post-training also narrowed the gap with the expression baseline for individual
perturbations, with a median difference in balanced accuracy decreasing from 19.0\%
with the base model to 13.2\% with the post-SFT model and 4.7\% with the post-SFT+RL
model (Supplementary Figure~23).

Classical machine learning classifiers require perturbation-specific training data
and therefore cannot be applied to fully unseen perturbations. If such data were
available, an expression-based classifier would reach a balanced accuracy of 73\% in
fully unseen perturbations (expression oracle, Figure~\ref{fig:2}). In contrast, our
post-trained model can make zero-shot predictions, i.e. without any training data for
the perturbation. In fully unseen perturbations, the post-SFT+RL model reached a
modest balanced accuracy of 56\%, while maintaining a high relative accuracy with
cited genes (77\%).

Beyond prediction accuracy, the main added value of the post-trained model is that
each prediction comes with a report explaining plausible biological mechanisms
supporting it (Supplementary Table~7). These reports combine insights learned from
data during post-training with biological knowledge acquired during pre-training. The
high relative accuracy with cited genes indicates that the genes used in these
explanations are predictive of the perturbation response, including in perturbations
for which no training data was available.

\begin{figure}[p]
\centering
\includegraphics[width=0.86\textwidth]{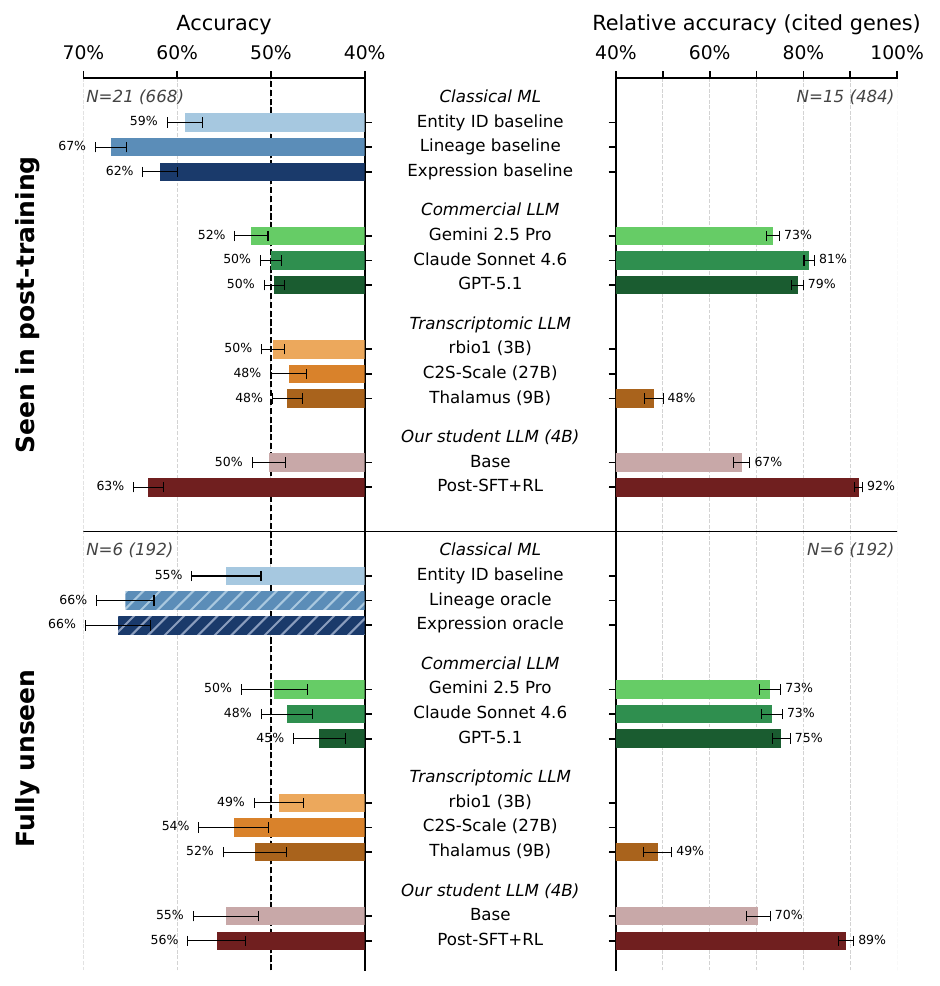}
\caption{\textbf{Comparison with commercial and transcriptomic language models in
DepMap NextGen.}
Balanced accuracy in the DepMap NextGen test set (left) is shown for three commercial
LLMs, three LLMs developed to work with transcriptomic data, the base and post-SFT+RL
Qwen3-4B models, and classical ML classifiers, in perturbations seen during
post-training (including both perturbations that are seen and unseen in SFT) and in
fully unseen perturbations. All commercial models were released before DepMap NextGen
data was made public. Commercial models, Thalamus and our student models were
evaluated with the same generic system prompt, while rbio1 and C2S-Scale were run with
model-specific prompting. All LLMs were evaluated with one completion per question.
Hatched bars show classifiers fitted on fully unseen perturbations, which are used as
oracle references. Relative accuracy with cited genes (right) is shown for the same
language models. It could not be computed for rbio1 and C2S-Scale, whose completions
contained no cited genes. Perturbations whose expression baseline did not exceed
chance in the test set are excluded, so fewer perturbations contribute to relative
accuracy than to accuracy. N indicates the number of perturbations, with the number of
questions in parentheses. Error bars show the standard error of the mean induced by
the disease models sampled for each perturbation, with the set of perturbations
treated as fixed. The dashed line indicates chance.}
\label{fig:3}
\end{figure}

\subsection{The post-trained model outperforms larger commercial models in data
released after their pre-training}

We then compared our post-trained model with three commercial large language models:
GPT-5.1, Gemini 2.5 Pro and Claude Sonnet 4.6 (Figure~\ref{fig:3}). To avoid
pre-training data leakage, this comparison was restricted to the DepMap NextGen
study. DepMap NextGen data was first made publicly available on 20 February 2026, and
all three commercial models were released before that date, so that the response
labels could not have been seen by these models during pre-training. Commercial
models were prompted with the same generic system prompt as our student models,
without access to web search or any other tools.

In the 21 perturbations seen during post-training (combining perturbations that are
seen or unseen in SFT), commercial models performed at chance level, with balanced
accuracies ranging from 50\% to 52\%, similar to the base Qwen3-4B model (50\%). In
contrast, our post-SFT+RL model reached a balanced accuracy of 63\%, comparable to
the expression baseline (62\%) and below the lineage baseline (67\%) in this study.
In the six fully unseen perturbations, all language models performed close to chance,
with balanced accuracies ranging from 45\% to 50\% for commercial models, 55\% for
the base Qwen3-4B model and 56\% for our post-SFT+RL model, compared with 66\% for
the expression or lineage oracles.

Commercial models cited genes carrying predictive signal, with relative accuracy
ranging from 73\% to 81\% in perturbations seen during post-training, above the base
Qwen3-4B model (67\%) but below our post-SFT+RL model (92\%). The same ordering was
observed in fully unseen perturbations, with 73\% to 75\% for commercial models,
compared with 70\% for the base model and 89\% for our post-SFT+RL model, although
these estimates were based on six perturbations only. Altogether, these results show
that our 4B post-trained model outperforms larger general-purpose models, both in
prediction accuracy and in the predictive relevance of the genes cited in its
explanations.

We further evaluated three language models designed to reason over transcriptomic
data: C2S-Scale (27B), rbio1 (3B), and Thalamus (9B). None of these models was
trained to predict sensitivity or resistance to a perturbation, however they were all
trained on tasks including the prediction of expression changes after perturbation.
All three performed close to chance, with balanced accuracies of 48\% to 50\% in
perturbations seen during post-training and 49\% to 54\% in fully unseen
perturbations, in the same range as generalist commercial models (Figure~\ref{fig:3}).
These results indicate that the ability to predict context-dependent viability
response is not conferred by training on transcriptomic tasks alone.

\begin{figure}[p]
\centering
\includegraphics[width=0.92\textwidth]{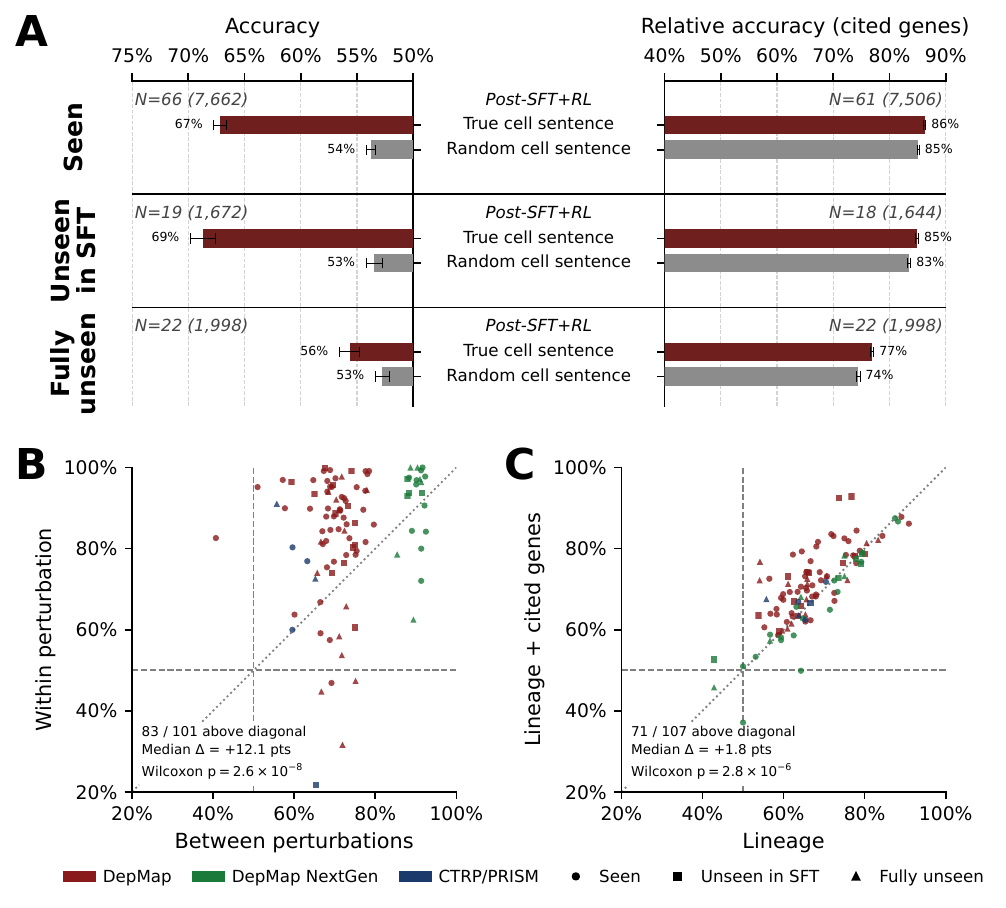}
\caption{\textbf{The post-trained model grounds its predictions in its biological
inputs.}
(A) Balanced accuracy and relative accuracy with cited genes are shown for the
post-SFT+RL model with the true cell sentence or a random cell sentence. N and error
bars are as in Figure~\ref{fig:2}. (B) The relative accuracy of the cited genes is
compared when evaluated for the perturbation they were cited for (within perturbation)
or for the other perturbations of the same study (between perturbations). (C) The
balanced accuracy of logistic regressions using lineage only is compared with that of
logistic regressions using lineage and the presence of cited genes. In B and C, each
point is a perturbation, and p-values are from two-sided Wilcoxon signed-rank tests.}
\label{fig:4}
\end{figure}

\subsection{The post-trained model grounds its predictions in its biological inputs}

For the post-SFT+RL model, answer accuracy correlated positively with relative
accuracy across perturbations (Spearman's correlation of 0.44,
$p = 2.3\times10^{-6}$), suggesting that correct predictions depend on grounding in
predictive genes (Supplementary Figure~24). In addition, attention rollout
analysis\cite{ref29} showed that post-training increased attention allocation to the
target ($\times$2.0 with the post-SFT+RL model relative to the base model),
indication ($\times$1.9), and cell sentence ($\times$1.6) and chain-of-thought
($\times$3.1) tokens (Supplementary Figure~25).

To assess whether the post-trained model uses the transcriptomic profile of the
disease model, we replaced the cell sentence of each test question with a random cell
sentence, consisting of 500 genes sampled at random among the 5,000 highly variable
genes, while keeping the rest of the prompt unchanged\cite{ref30}
(Figure~\ref{fig:4}A). Balanced accuracy of the post-SFT+RL model then fell from
56--69\% to 53--54\% across perturbation groups, and for most perturbations
individually (Supplementary Figure~26), indicating that predictions rely on the
content of the cell sentence rather than on the perturbation or indication alone. In
contrast, relative accuracy with cited genes was barely affected, falling only from
86\% to 85\% and from 85\% to 83\% in perturbations that are seen or unseen in SFT,
respectively, and from 77\% to 74\% in fully unseen perturbations. The model
therefore selects the genes it cites from its knowledge of the perturbation, while
the cell sentence is required to predict the response.

We next compared the relative accuracy of the cited genes when evaluated for the
perturbation they were cited for (within perturbation) and for the other
perturbations of the same study (between perturbations; Figure~\ref{fig:4}B). Cited
genes were more predictive for their own perturbation in most cases
($p = 2.6\times10^{-8}$), indicating that the model cites perturbation-specific
genes. Relative accuracy between perturbations nevertheless remained high (mostly
60--90\%), particularly in DepMap NextGen. This suggests that some cited genes
capture context that is predictive across perturbations, such as lineage, which by
itself carries a substantial part of the signal (Figure~\ref{fig:2}). We therefore
compared logistic regressions using lineage indicators alone with regressions also
including the presence of the cited genes in the cell sentence
(Figure~\ref{fig:4}C). Adding the cited genes increased balanced accuracy for most
perturbations ($p = 2.8\times10^{-6}$). No such gain was detected in DepMap NextGen
(9 of 27 perturbations, $p = 0.21$), where lineage alone already reached a high
balanced accuracy.

\begin{figure}[p]
\centering
\includegraphics[width=\textwidth]{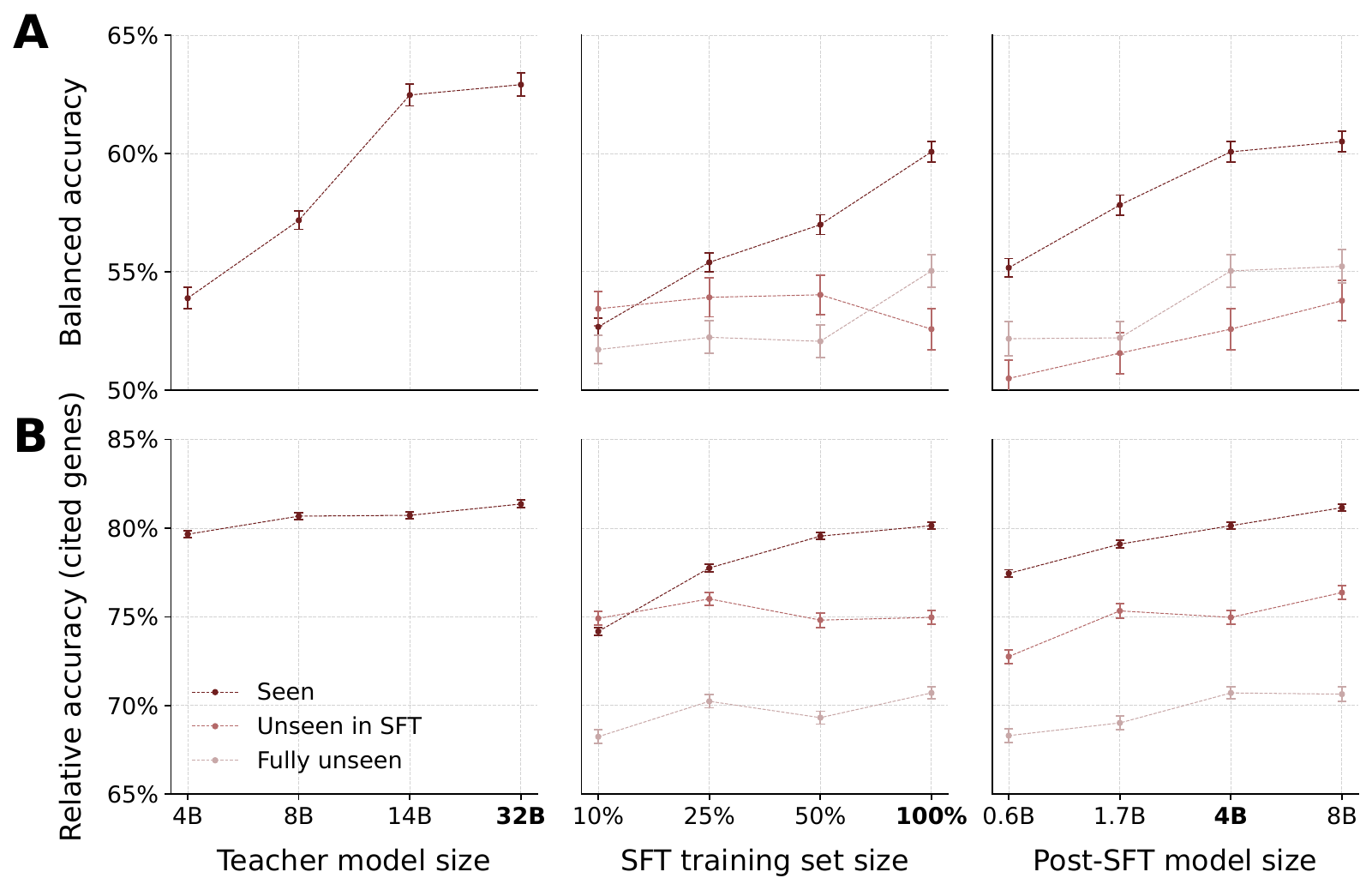}
\caption{\textbf{Performance improves with model and data scale.}
(A) Balanced accuracy in the test set is shown for teacher LLMs of increasing size
with mechanism-enriched prompts (left), for the Qwen3-4B student after SFT on
increasing fractions of the Q\&A dataset (middle), and for students of increasing size
after SFT on the full dataset (right). Students are evaluated after SFT only, and
settings of the main model are shown in bold. (B) Relative accuracy with cited genes
is shown for the same models, excluding perturbations whose expression baseline did
not exceed chance in the test set. Error bars are as in Figure~\ref{fig:2}.}
\label{fig:5}
\end{figure}

\subsection{Performance improves with model and data scale}

Increasing teacher model size from 4B to 32B improved completion quality, with the
balanced accuracy of the teacher model using mechanism-enriched prompts increasing
from 54\% to 63\% in seen perturbations (Figure~\ref{fig:5}). Most of this gain was
obtained between 4B and 14B parameters, and accuracy reached a plateau between 14B
and 32B (62\% and 63\%, respectively). Relative accuracy with cited genes was high
for all teacher sizes and increased only slightly, from 80\% to 81\%. These results
suggest a saturation of teacher model performance with the number of parameters in
this family of Qwen3 models.

\FloatBarrier

Increasing the SFT dataset size and student model both led to consistent performance
improvements (Figure~\ref{fig:5}). Scaling SFT training volume from 10\% to 100\% led
to an increase in seen perturbations from 53\% to 60\% in accuracy and 74\% to 80\%
in relative accuracy with cited genes. Scaling student model capacity from 0.6B to 8B
improved balanced accuracy from 55\% to 61\% and relative accuracy with cited genes
from 77\% to 81\% in seen perturbations. Interestingly, increasing the number of
parameters in the student model also improved balanced accuracy from 50\% to 54\% in
perturbations that are unseen in SFT and 52\% to 55\% in fully unseen perturbations.
We also observed consistent decreases in SFT training and evaluation losses when
increasing the number of parameters and training samples (Supplementary Figure~27).
These trends indicate that our post-trained model is not at capacity and that
increasing the size of the SFT data and the number of student model parameters has
the potential to further improve both response prediction and biological grounding.

\FloatBarrier
\section{Discussion}

We showed that a small language model can be post-trained to predict
context-dependent perturbation response from baseline transcriptomics, while
grounding its predictions in predictive genes. Several lines of evidence suggest that
the model learnt biological signal rather than shortcuts, such as perturbation or
disease model identity. First, accuracy and relative accuracy with cited genes
increased at each stage of post-training, including in indications held out from
training. Second, predictions depended on the cell sentence, as random cell sentences
reduced accuracy to near chance, while relative accuracy with cited genes was largely
unaffected. This indicates that the model selects the genes it cites from its
knowledge of the perturbation, and uses the cell sentence to make its prediction.
Third, cited genes were perturbation-specific and carried predictive signal beyond
lineage in DepMap. Fourth, performance improved with student model size and SFT
dataset size, suggesting that the model acquires generalizable reasoning mechanisms.
Importantly, our post-trained 4B model outperformed larger commercial models in
DepMap NextGen, both in accuracy (56\% to 63\% with our model vs 45\% to 52\% with
commercial models) and in relative accuracy with cited genes (89\% to 92\% vs 73\% to
81\%). As DepMap NextGen was released after these models, this shows that our
post-training recipe provides capabilities that are not acquired through
general-purpose pre-training, even at a much larger scale, nor through training on
transcriptomic tasks.

These results relied on three contributions. First, restricting the benchmark to
selective perturbations and balancing sensitive and resistant examples for each
perturbation limited the risk of shortcut learning by reducing the predictive value
of perturbation and disease model identities. Second, mechanism reports derived from
interpretable classifiers were used as privileged information\cite{ref23}, which
enabled the generation of teacher completions of sufficient quality for SFT. Third,
relative accuracy with cited genes enabled the evaluation of biological grounding.
Using relative accuracy as a reward stabilised RL by reducing the proportion of
groups with zero reward variance, and increased relative accuracy by 6\% to 9\% in
the test set. More generally, our recipe applies to any task where interpretable
classifiers can identify predictive features from tabular data, and is particularly
relevant where interpretability is key.

SFT and RL played complementary roles in our post-training recipe. SFT taught the
model the expected answer format and provided examples of reasoning steps, but its
gains in accuracy were largely restricted to perturbations seen during SFT (60\% in
seen perturbations vs 53\% in perturbations unseen in SFT). RL extended these gains
to perturbations without SFT data (from 53\% to 69\%), which suggests that rewarding
correct answers incentivised the model to apply similar reasoning steps to other
perturbations rather than reproduce those seen during SFT.

Transcriptomic foundation models did not transfer to this task in either form. Their
frozen embeddings did not outperform gene presence in the 500-gene cell sentence,
although they were not fine-tuned for this task, which suggests that cell sentences
preserve the predictive signal in RNAseq. This is consistent with reports that
foundation models and deep-learning approaches do not yet outperform simple baselines
for predicting transcriptomic responses to perturbations\cite{ref31}. Language models
trained on transcriptomic tasks also predicted response close to chance, in the same
range as generalist commercial models. TabICL performed close to Ridge regression,
which suggests that regularised logistic regressions remain a strong approach for
this task\cite{ref7}.

The post-trained model approached the accuracy of classical ML classifiers without
exceeding it (67\% vs 70\% in seen perturbations). The added value of a post-trained
LLM for this task lies in the explanation provided with each prediction, and in its
ability to make predictions for perturbations without screening data. In fully unseen
perturbations, the model reached a high relative accuracy (77\%), which did not
translate into a high accuracy (56\%). As the classifier used to compute relative
accuracy learns how the cited genes relate to response from data, this metric
captures the relevance of cited genes but not how the model uses them. This suggests
that the model identifies relevant genes for new perturbations, but does not yet know
how to use them to predict response.

Our study has several limitations. First, the benchmark was restricted to selective
perturbations that are predictable from RNAseq, with balanced sensitive and resistant
examples, so performances would likely be lower for new perturbations. Second, sample
sizes were limited in DepMap NextGen and in pharmacogenomics studies. Third, relative
accuracy requires enough samples to fit and evaluate a classifier for each
perturbation. In this study, we used at least 6 examples per class to fit the
classifier and 12 to evaluate its performance during RL. Relative accuracy measures
the predictive relevance of cited genes, which may be correlated with response rather
than mechanistically related to the target. In addition, this metric does not measure
the correctness of the biological claims made about them, and some completions
contained factual errors (Supplementary Table~7). Fourth, our post-SFT+RL model shows
some bias towards predicting resistance, as it reached a higher accuracy in resistant
than in sensitive examples (76\% vs 59\% in seen perturbations, Supplementary
Table~6). Fifth, the model relies on knowledge acquired during pre-training, which is
not uniform across genes and may bias predictions towards known mechanisms. Finally,
the positive correlation between relative accuracy and accuracy suggests that citing
predictive genes helps the model predict correctly, but it does not demonstrate that
the explanations faithfully reflect how predictions are made\cite{ref32}.

Future work could enrich the biological knowledge of the model through continued
pre-training\cite{ref18} or tool calls to biological knowledge bases\cite{ref33}. In
addition, larger and more recent open-weight student models could further improve
performance. Post-training could also be conducted more efficiently using
parameter-efficient fine-tuning methods such as LoRA\cite{ref34}, which may also
better preserve the biological knowledge acquired during pre-training. The training
data could be extended in three directions. First, more disease models could improve
performance, as suggested by our scaling trends with SFT dataset size, particularly
in organoids, where the limited sample size of DepMap NextGen hampers learning beyond
lineage effects. Second, adding other modalities, such as mutations, copy number
variations or protein levels, could extend the scope of the model to perturbations
whose response is not predictable from RNAseq alone. Third, perturbational
transcriptomics datasets, such as PerturbSeq\cite{ref35} or DrugSeq\cite{ref36},
could provide valuable signal on the effects of perturbations on gene expression,
which may benefit the prediction of sensitivity or resistance. Finally, the
mechanisms proposed by the model should be validated experimentally.

In conclusion, combining classical machine learning with language model post-training
enables a small model to predict context-dependent perturbation responses with
explanations grounded in predictive genes. Our results highlight both the potential
and the current limits of this approach for perturbations without screening data.

\section{Methods}

\subsection{Overview}

\subsubsection{Task formulation}

We focus on the classification task for prediction of perturbation response in
preclinical cancer models. Perturbations include both genetic knockouts and treatment
with small molecules. The binary label indicates sensitivity or resistance to a given
perturbation and is defined from experimental viability readouts (gene dependency for
genetic knockouts, and IC50 for compounds). Compounds are characterised by their
target gene. All perturbations are characterised by the Reactome pathways and cancer
hallmarks of the target gene. Preclinical disease models include both traditional 2D
cancer cell lines and next-generation 2D/3D models (spheroids and organoids), and are
characterised by their tissue of origin and RNAseq profile at baseline (before
perturbation).

We formulated this task in natural language via question and answer datasets for
training and evaluation of language models. Baseline gene expression is represented
as a cell sentence, defined as the list of the 500 most expressed genes in the
corresponding disease model out of the 5,000 most variable genes. One
question-answer pair corresponds to a unique combination of a preclinical disease
model (e.g. a specific cell line) and a perturbation. We wrote question templates
with placeholders for all features, including disease model identifier, disease model
type (e.g. cell line or 3D organoid), indication, perturbation identifier, target
(for compounds only), Reactome pathways, cancer hallmarks, and cell sentence. The
question is formulated as a multiple choice question with two options (Yes or No).
The ordering of the two options is randomly shuffled to ensure that the model does
not learn from the ordering. The ground truth answer is either Yes or No, indicating
sensitivity or resistance, respectively.

\subsubsection{Training recipe}

Our training workflow comprises three main phases (Figure~\ref{fig:1}C). First, we
generate a synthetic dataset of chains-of-thoughts generated by a teacher model.
Second, we post-train our student model with supervised fine-tuning (SFT) on this
synthetic dataset. Third, we continue post-training with reinforcement learning (RL)
from verifiable rewards using group relative policy optimization (GRPO).

Our contributions lie in the first and third phases. In the first phase, we propose
to generate completions for SFT conditionally on biological mechanisms inferred from
classical machine learning. For this, we (i) train interpretable classifiers (e.g.
logistic LASSO regression) to predict perturbation response from gene expression at
baseline, (ii) use a large language model to explain plausible mechanistic
relationships between selected genes and the perturbation target, and (iii) generate
chains-of-thoughts by providing this mechanisms in the system prompt of the teacher
model. In the third phase, we introduce a biology reward for GRPO defined as the
relative accuracy obtained with the genes cited by the model in its completion
compared to the accuracy of a model using all genes. This reward incentivises the
model to cite a set of genes that are jointly predictive of perturbation response.

\subsection{Data sources}

\subsubsection{DepMap}

The DepMap dataset (public release 26Q1) comprises pooled genome-wide CRISPR-Cas9
knockout screens for a total of 1,110 cancer cell lines covering 27
indications\cite{ref2}. Gene fitness effects are measured by the relative depletion
of sgRNAs via next-generation sequencing and modeled using Chronos. Downstream
dependency probabilities are provided, ranging from 0 (unlikely dependency) to 1
(likely dependency) based on the score distributions of non-essential and common
essential genes. We restrict our analyses to protein-coding genes. Baseline cell line
gene expression profiles are provided as log2-transformed transcripts per million
(log2(TPM $+$ 1)) from bulk RNAseq.

\subsubsection{DepMap NextGen}

The DepMap NextGen dataset is an extension of the original DepMap study with 143
next-generation cancer models covering 10 indications\cite{ref1}. These
next-generation models include 3D patient-derived organoids and spheroids, as well as
specialised 2D cultures, which for simplicity are all referred to as ``organoids'' in
the present paper. Following the same CRISPR-Cas9 screening and Chronos workflow as
the primary DepMap cohort, gene dependencies are provided as dependency probabilities
ranging from 0 to 1. Baseline gene expression is also provided as log2-transformed
TPM counts from bulk RNAseq.

\subsubsection{PharmacoDB}

Pharmacogenomics datasets were obtained from PharmacoDB, which harmonizes multiple
large-scale drug screening studies, including the CTRP, PRISM and GDSC. In these
datasets, compounds are administered at different concentrations to cancer cell lines
and relative viability is quantified. Dose-response curves were modeled to derive
IC50 values, defined as the compound concentration required to reduce viability by
50\% relative to vehicle-treated (DMSO) controls. We retrieved the uniformly
recomputed IC50 values from PharmacoDB using the PharmacoGx R package. We restricted
our analyses to a total of 1,301 small molecules with annotated targets in the Broad
Drug Repurposing Hub, and a total of 796 cell lines with RNAseq profiles available in
DepMap.

\subsection{Perturbation response data preparation}

\subsubsection{Definition of binary labels}

Continuous response metrics were converted to binary labels
$Y_{ij} \in \{0, 1\}$ for disease model $i$ and perturbation $j$. In DepMap and
DepMap NextGen, the binary labels were defined as $Y_{ij} = 1$ (i.e. ``Yes'',
indicating sensitivity) for a dependency score above 0.6, and $Y_{ij} = 0$ (i.e.
``No'', indicating resistance) for a dependency score below 0.4 (Supplementary
Figure~1).

In pharmacogenomics studies (CTRP, PRISM and GDSC), we first corrected for
differences associated with cell line growth pattern by fitting two-way fixed-effects
models of $\log_{10}(\mathrm{IC}_{50})$ with drug and growth pattern, separately for
CTRP, PRISM and GDSC\cite{ref37,ref38}. Growth patterns were classified as adherent,
suspension, mixed or unknown, and used as a proxy for cell line division rate. IC50
values were capped at 100\,\textmu M for model fitting only. The fitted model provides
an estimated growth pattern effect $\kappa_g$ on $\log_{10}(\mathrm{IC}_{50})$ for
each growth pattern $g$, with adherent cell lines, the most common group, taken as the
reference. We then subtracted $\kappa_g - \kappa_{\mathrm{adherent}}$ from the
$\log_{10}(\mathrm{IC}_{50})$ of each original, uncapped value, which removes the
shift associated with the growth pattern of the cell line and places all values on the
scale of adherent cell lines. Adherent cell lines are therefore unchanged, while cell
lines from growth patterns that appear systematically more sensitive, such as
suspension, have their corrected IC50 increased. Cell lines without a growth pattern
annotation were left unchanged. Labels were then defined as $Y_{ij} = 1$ (Yes) if
corrected IC50 $<$ 0.1\,\textmu M and $Y_{ij} = 0$ (No) if corrected IC50 $>$
1.0\,\textmu M. For all studies, data points with intermediate values (between 0.4 and
0.6 in probability of dependency, or between 0.1 and 1 in corrected IC50) were
excluded.

\subsubsection{Variance decomposition}

To control for sparsity in the study design (e.g. compounds are not all tested in the
same cell lines in pharmacogenomics studies), we fitted an additive fixed-effects
model:
\begin{equation*}
Y_{ij} = \alpha + \beta_i + \gamma_j + \varepsilon_{ij}
\end{equation*}
where $Y_{ij}$ is the binary response for disease model $i$ and perturbation $j$,
$\alpha$ is the baseline intercept, $\beta_i$ is the disease model effect, $\gamma_j$
is the perturbation effect, and $\varepsilon_{ij}$ represents the residual.

We decomposed the total variance $\mathrm{Var}(Y_{ij})$ of the binary response labels
into variance explained by disease model effects ($\beta_i$), perturbation effects
($\gamma_j$), their corresponding covariance, and residual variation
($\varepsilon_{ij}$):
\begin{equation*}
\mathrm{Var}(Y_{ij}) = \mathrm{Var}(\beta_i) + \mathrm{Var}(\gamma_j)
+ 2 \cdot \mathrm{Cov}(\beta_i, \gamma_j) + \mathrm{Var}(\varepsilon_{ij})
\end{equation*}
The covariance component reflects potential experimental design imbalance, where
perturbations are not consistently tested on all disease models.

Disease model effects were further decomposed into indication effects and
within-indication residual deviations:
\begin{equation*}
\beta_i = \delta_{I(i)} + \beta_i^{*}
\end{equation*}
where $\delta_{I(i)}$ denotes the effect of indication $I(i)$, and $\beta_i^{*}$
represents disease model-specific residual within that indication.

Similarly, gene and drug perturbation effects were further decomposed by functional
annotation class (Reactome pathway for genetic perturbations, or mechanism of action
for small molecules):
\begin{equation*}
\gamma_j = \eta_{P(j)} + \gamma_j^{*}
\end{equation*}
where $\eta_{P(j)}$ represents the effect of functional class $P(j)$ and
$\gamma_j^{*}$ captures the perturbation-specific within-class residual.

\subsubsection{Definition of perturbation classes}

The adjusted prevalence of perturbation $j$ was estimated as $\alpha + \gamma_j$.
Perturbations are classified into inactive (adjusted prevalence below 0.05),
pan-active (adjusted prevalence above 0.95), or selective (intermediate adjusted
prevalence between 0.05 and 0.95). In the present paper, we focused on
context-dependent response, and therefore restricted our analyses to selective
perturbations. Enrichment analyses in Reactome pathway annotations and MSigDB cancer
hallmarks were performed using Fisher's exact test. Multiple testing corrections were
applied via the Benjamini-Hochberg procedure, retaining gene sets with false discovery
rate $P < 0.05$ as statistically significant.

\subsection{RNAseq data preparation}

We used bulk RNAseq data collected before perturbation from DepMap and DepMap
NextGen, which also provide the expression profiles of the cell lines screened in
CTRP/PRISM. We retained the protein coding genes available in both datasets. We
defined the 5,000 most variable genes in log-transformed TPM counts from DepMap
training indications. Held-out indications (cervix, kidney, pancreas, and peripheral
nervous system) were excluded from this selection to avoid data leakage. All analyses
were restricted to this gene set, except for some of the foundation model embeddings,
which were computed from the full protein coding panel (see Alternative RNAseq
representations).

For each sample, the cell sentence was generated by ranking the expression levels of
the 5,000 most variable genes and retaining the 500 highest-expressed genes in
descending order. We also evaluated other sentence lengths (100 to 2,000 genes) based
on Spearman's correlation in pairwise disease model similarities computed from cell
sentences or log-transformed TPM counts (Supplementary Figure~5). Cell sentences were
used as the transcriptomic input of all language models in the present paper.

To use cell sentences as input to tabular classifiers, each cell sentence of $R$
genes was encoded as a binary presence matrix $X \in \{0,1\}^{N \times M}$, where $N$
is the number of samples and $M$ is the size of the union of all genes seen in at
least one of the $R$-gene cell sentences across all samples ($M \ge R$). An entry
$X_{ik} = 1$ if gene $k$ is present in the cell sentence of sample $i$, and
$X_{ik} = 0$ otherwise. By construction, each row contains exactly $R$ non-zero
entries. Unless stated otherwise, gene presence in the 500-gene cell sentence was used
as the input of all classifiers in the present paper.

\subsection{Perturbation-specific splits}

We used the DepMap, DepMap NextGen and CTRP/PRISM studies for training, validation
and evaluation. All cell lines and organoids from the four held-out indications were
excluded from training. In each study, we retained perturbations with more than 30
sensitive and 30 resistant disease models in seen indications.

We then defined perturbation-specific splits for these kept perturbations
(Figure~\ref{fig:1}B). For each perturbation, we assigned one sensitive example and
one resistant example from seen indications to the validation set. Remaining examples
from seen indications were then split into training (60\%) and test (40\%) sets. The
entire training set was used for training of baseline models (see Baselines and oracle
references), but it was further split for training of discovery models and for LLM
post-training. We used one third of the training examples for training of discovery
models, and the remaining two thirds for their validation. We used half of the
training examples for LLM supervised fine-tuning, and the other half for reinforcement
learning. These are two independent partitions of the same training examples, so the
examples used to fit discovery models were also used for LLM post-training. We ensured
that each of these sets contained the same number of sensitive and resistant examples.
A balanced subset of examples from unseen indications (40\% of the available examples
per class) was added to the test set.

\subsection{Alternative RNAseq representations}

Gene presence in the 500-gene cell sentence was compared with alternative
representations of the same baseline RNAseq profiles (Supplementary Figure~9), namely
gene rank in the cell sentence, principal components of expression, and frozen
embeddings from six foundation models of gene expression or gene descriptions. No
foundation model was fine-tuned for this task. Several of them were developed for
single-cell count data, so their application to bulk RNAseq profiles is an adaptation
rather than their native pipeline, as detailed below. Some of these representations
are derived from the 500-gene cell sentence, while others are computed from TPM
counts over the full protein coding panel. All representations were compared across
the 2,181 selective perturbations in DepMap, using perturbation-specific Ridge
logistic regressions fitted in the discovery training set and evaluated in the
discovery validation set.

\subsubsection{Gene rank in cell sentence}

A cell sentence of $R$ genes was encoded as a vector of gene ranks, where each gene
present in the cell sentence takes its rank from 1 to $R$ in order of decreasing
expression, and all genes absent from the cell sentence are assigned a constant rank
of $R+1$.

\subsubsection{Principal Component Analysis}

As a classical linear reference, log-transformed TPM counts over the 5,000 most
variable genes were standardised to zero mean and unit variance per gene, and
projected onto their first 16 or 512 principal components. Principal component
analysis is fitted in training cell lines.

\subsubsection{GenePT-w}

GenePT represents each gene by a text embedding of its NCBI summary rather than by
expression data\cite{ref24}. We used the published gene text embeddings and computed,
for each cell line, the average of the embeddings of all matched genes weighted by
their log2(TPM+1) expression over the full protein-coding panel, followed by L2
normalisation. Genes absent from the GenePT vocabulary were excluded.

\subsubsection{BulkFormer}

BulkFormer is pre-trained on bulk RNAseq\cite{ref26}. We used both the 37M and 147M
checkpoints. Expression was converted from log2(TPM+1) to ln(TPM+1) and aligned to
the model's fixed 20,010-gene vocabulary, with genes absent from a sample set to the
sentinel value of $-10$ expected by the model. Per-gene embeddings were mean-pooled
over the genes actually observed in each sample, excluding sentinel positions,
yielding 131-dimensional and 643-dimensional vectors for the 37M and 147M models,
respectively, which include three sample-level summary statistics.

\subsubsection{scGPT}

We used the whole-human checkpoint\cite{ref25}. Each bulk profile was treated as a
pseudo-cell. Gene symbols were matched to the checkpoint vocabulary, non-zero
log2(TPM+1) values were binned with scGPT's 51-bin method, and the 1,199
highest-expressed genes were retained together with the CLS token. Selecting the
highest-expressed genes replaces the random subsampling used upstream. The embedding
is the L2-normalised 512-dimensional CLS vector from the inference-only encoder, and
decoder weights were not used.

\subsubsection{UCE}

Universal Cell Embeddings expect single-cell counts\cite{ref27}. We used both the
4-layer and 33-layer checkpoints. Each cell line's log2(TPM+1) profile over the full
protein-coding panel was inverted to approximate pseudo-counts as
round($2^x-1$), clipped at zero, which preserves the relative ranking of genes within
a sample. UCE's own log1p-based weighting was then used to sample 1,024 genes per
sample, with a fixed random seed, and sequences were padded to 1,536 tokens. The
embedding is the 1,280-dimensional output vector.

\subsubsection{C2S-Scale}

C2S-Scale models are causal language models fine-tuned on cell
sentences\cite{ref15}. We used the Gemma-2 2B and 27B checkpoints. Each 500-gene cell
sentence was prefixed with ``The following is a list of 500 gene names ordered by
descending expression level in a human cell. Cell sentence: '' and passed to the
model, and the final hidden states were mean-pooled over all tokens except the initial
BOS token and padding.

\subsubsection{CellGemma}

CellGemma is designed to predict transcriptomic responses to
perturbations\cite{ref10}. The official CellGemma pipeline uses the 1,000 most
expressed genes and a full perturbation prompt. We adapted CellGemma for our task on
the prediction of sensitivity vs resistance by using it as a representation probe.
Each 500-gene cell sentence was prefixed with ``Source: '' and passed to the
\texttt{google/\allowbreak cellgemma-e4b} checkpoint without any perturbation or baseline, and the
final hidden states were mean-pooled over all tokens except the initial BOS token and
padding, yielding a 2,560-dimensional vector.

\subsection{Classifiers}

We used regularised logistic regressions throughout the paper. We compared them with
the tabular foundation model TabICL at fixed representation, using gene presence in
the 500-gene cell sentence as input and the same perturbations and splits as above
(Supplementary Figure~10).

\subsubsection{Regularised logistic regression}

For each perturbation, we trained a regularised logistic regression predicting the
binary label from one of the RNAseq representations described above. Features were
standardised to zero mean and unit variance before fitting. We used L2 (Ridge) or L1
(LASSO) regularisation depending on the purpose of the model.

Ridge regressions were used whenever the model was only required to predict, namely
for the comparison of cell sentence lengths and RNAseq representations (Supplementary
Figures~8 and 9) and for the classifiers fitted on the genes cited by the model (see
Relative accuracy with cited genes). L2 regularisation shrinks all coefficients
without selecting variables, which makes it more stable than L1 in the presence of
correlated features. It also makes the comparison of representations more fair, as L1
favours representations whose predictive signal is concentrated in a few features over
those where it is spread across many, such as dense embeddings. For comparisons on
high-dimensional embeddings, the penalty parameter $C$ was set to 0.001 rather than
tuned. For the classifiers fitted on the genes cited by the model, the set of features
is already determined by the model, so no further variable selection should be
applied. The penalty parameter $C$ was set to 1 with class-balanced weights, as a
weaker penalty is appropriate for the small number of cited genes.

LASSO regressions were used whenever the identity of the predictive features was
needed, and for all baseline models. L1 regularisation induces variable selection, so
that features with a nonzero coefficient are considered as selected by the model.
Fitted on gene presence, this identifies a sparse set of predictive genes for each
perturbation, which we used to select perturbations predictable from RNAseq and to
generate the mechanism reports (see Discovery models). The lineage and expression
baselines use the same estimator with different inputs, so that their comparison
reflects the information available to each model rather than a difference in
regularisation (see Baselines and oracle references). The penalty parameter $C$ was
tuned for each perturbation by 5-fold cross-validation maximising the average balanced
accuracy, over a grid of 11 values logarithmically spaced between $10^{-1.5}$ and
$10^{0.5}$, as it directly controls the number of selected genes.

\subsubsection{Tabular foundation model}

TabICL is a transformer pre-trained on synthetic tabular datasets, which classifies by
in-context learning without any task-specific training\cite{ref28}. We used checkpoint
version \texttt{tabicl-\allowbreak classifier-\allowbreak v2-\allowbreak 20260212} with a single estimator and no feature,
class or normalisation shuffling. Binary presence features were passed directly to the
model, without standardisation or dimensionality reduction.

\subsubsection{Discovery models}

Discovery models are perturbation-specific logistic LASSO regressions predicting the
binary label from gene presence in the 500-gene cell sentence, fitted in the discovery
training set and evaluated in the discovery validation set. They identify, for each
perturbation, whether its response is predictable from RNAseq and which genes carry
that signal. They serve three purposes. First, they define which perturbations enter
the benchmark, as we retained perturbations for which the discovery model reaches a
balanced accuracy above 70\% in the discovery validation set (see Perturbation groups
and final splits). Second, the genes with a nonzero coefficient are the predictive
genes passed to the language model that generates the mechanism reports (see
Biological mechanism inference). Third, their balanced accuracy is the reference
against which the relative accuracy with cited genes is computed (see Relative
accuracy with cited genes).

\subsection{Perturbation groups and final splits}

To construct the final splits, we first filtered out the perturbations whose response
could not be well predicted from baseline RNAseq (Figure~\ref{fig:1}B). For this, we
retained the perturbations with a balanced accuracy of the discovery model above 70\%
in the discovery validation set (see Discovery models).

Retained perturbations were then split into seen (60\%), unseen in SFT (20\%) and
fully unseen (20\%) groups, separately for gene targets and for drugs
(Figure~\ref{fig:1}B). To ensure that all groups have similar levels of difficulty,
both splits were stratified by discovery validation balanced accuracy (below or above
80\%). The target split was further stratified by the studies in which the target
qualified such that each target received a single group assignment, shared across
DepMap and DepMap NextGen. Targets of genetic perturbations that are also targets of
drugs in our pharmacogenomics datasets were always assigned to the seen group. The
GDSC study was entirely unseen during training and kept for external validation, and
its drugs were selected on selectivity alone, as the sample size was too small to fit
discovery models in GDSC.

\subsection{Baselines and oracle references}

We compared the language models with three classical machine learning baselines,
which differ in the information available to them (Figure~\ref{fig:2}). The entity
identity baseline is a single L2-regularised logistic regression predicting response
from one-hot indicators of disease model and perturbation identity, with the default
penalty $C = 1$. It quantifies how much of the response can be recovered from
identities alone, without any biological information. The lineage baseline and the
expression baseline are perturbation-specific logistic LASSO regressions predicting
response from one-hot indicators of the tissue of origin of the disease model, and
from gene presence in the 500-gene cell sentence, respectively. They use the same
estimator and differ only in their input, so that their comparison isolates the
predictive signal carried by the transcriptomic profile beyond lineage. All three were
fitted on the baseline training set, which covers perturbations that are seen or
unseen in SFT. In the entity identity baseline, identities that were not observed
during training contribute no feature, so predictions for a fully unseen perturbation
rely on the disease model indicator alone, and on the intercept when neither identity
was observed.

Classical machine learning classifiers require perturbation-specific training data and
can therefore not be applied to fully unseen perturbations. To quantify what they
would achieve if such data were available, we also fitted the lineage, expression and
discovery models in the perturbation-specific training sets of fully unseen
perturbations. These oracle references are shown as hatched bars in Figure~\ref{fig:2}
and provide an upper reference for perturbations on which the language models make
zero-shot predictions.

\subsection{LLM post-training}

\subsubsection{Biological mechanism inference}

For each perturbation, we defined a list of predictive genes of perturbation response
using logistic LASSO regressions fitted in the discovery training set. We then used a
large language model (Claude Sonnet 5) to infer a plausible interpretation of the
involvement of these genes in the biological mechanisms of response to this specific
perturbation. The model was instructed to recapitulate predictive genes into separate
mechanisms based on their direction of association with perturbation response and
provided biological pathways (Supplementary Table~4). The prompt included the target
name, type of disease model (cell line vs organoid), balanced accuracy of the logistic
LASSO regression in the discovery validation set, discovery training sample size,
mechanism of action (for drugs only), Reactome pathways and cancer hallmarks of the
target, list of predictive genes with their direction of association (sign of the
regression coefficient), Reactome pathways and cancer hallmarks of each of the
predictive genes, three examples of ``Yes'' questions, and three examples of ``No''
questions. The model was asked to generate a report with one paragraph per mechanism,
including the names of supporting predictive genes and a rationale based on their
biological function. Each paragraph was annotated with ``($+$)'' or ``($-$)'' to
indicate whether the genes characterising the mechanism tend to be present in the cell
sentence of disease models that are sensitive ($+$) or resistant ($-$) to the
perturbation. Predictive genes that could not be plausibly related to the target based
on available biological knowledge (from pre-training and provided information in the
prompt) were not included in the mechanism report.

\subsubsection{Completion generation}

The teacher model (Qwen3-32B) was then used to generate four completions for each
question in the SFT training set (Figure~\ref{fig:1}B). We used a mechanism-enriched
system prompt, which provides the mechanism report generated for the corresponding
perturbation and incentivises the model to leverage these insights to predict
sensitivity or resistance (Figure~\ref{fig:1}C, Supplementary Table~4). As the student
model would not have access to these mechanism reports, the teacher model was also
instructed not to reference explicitly its access to this privileged information. Any
explicit mentions of the provided mechanisms (e.g., ``according to the mechanism'')
were re-formulated in post-processing while preserving the rest of the reasoning
traces. For scaling trend analyses, we also considered smaller teacher models of the
same Qwen family (4B, 8B, or 14B parameters). For an ablation study, we also generated
completions with a generic system prompt that also incentivises biological reasoning
but does not provide the mechanism report (Supplementary Table~4).

\subsubsection{Rejection sampling}

We excluded completions failing at least one of the six following criteria: 1)
presence of exactly one closing \texttt{</think>} tag, 2) non-empty reasoning trace,
3) inclusion of a valid option letter (A or B) in the final part of the completion, 4)
correct option letter relative to ground truth, 5) absence of unparsed quantitative
leakage (e.g., exact dependency scores or IC50 metrics) and 6) alignment between the
explicit option letter and the prose verdict (``Yes'' or ``No''). We kept questions
for which at least 3 of the 4 generated completions have the correct option letter.
For each of the kept questions, we kept only the first generated completion that
fulfilled all criteria. We kept the perturbations for which at least one ``Yes'' and
one ``No'' question were retained.

\subsubsection{Supervised fine-tuning}

We fine-tuned the student model (Qwen3-4B) on the filtered question and answer (Q\&A)
pairs using the generic system prompt, which does not provide the mechanism report
(Supplementary Table~4). We held out 10\% of the Q\&A pairs, stratified by
perturbation, to monitor the loss during training. We used a next token prediction
objective restricted to the completion (including the reasoning trace between
\texttt{<think>} tags and the answer), with the system and user prompt tokens excluded
from the loss. We trained for 3 epochs using AdamW with a learning rate of
$2 \times 10^{-5}$, a cosine schedule with 8 warm-up steps, and gradient clipping at
1. We kept the model checkpoint from the epoch with the lowest held-out loss.
Sequences were capped at 9,000 tokens. Training ran on 8 H100 GPUs with DeepSpeed
ZeRO-2, where optimizer states and gradients are sharded across GPUs. We used a
per-GPU batch size of 1 and gradient accumulation over 4 steps, leading to an
effective global training batch size of 32. We used bfloat16 mixed precision,
FlashAttention 2, and gradient checkpointing. For scaling trend analyses, we also
performed SFT on subsamples of the Q\&A dataset (10\%, 25\%, and 50\%), and with
different sizes of student models from the same Qwen family (0.6B, 1.7B, and 8B).

\subsubsection{Reinforcement learning from verifiable rewards}

We further post-trained our post-SFT model using Group Relative Policy Optimization
(GRPO) on the RL training set. As for SFT, we used the generic system prompt which
does not include the mechanism reports for RL (Supplementary Table~4).

We used a composite reward $R$ with four components, including (i) a binary indicator
$R_{\mathrm{think}}$ that the completion includes exactly one \texttt{</think>} tag,
(ii) a binary indicator $R_{\mathrm{format}}$ that a valid option letter (A or B) can
be extracted from the completion, (iii) a binary indicator $R_{\mathrm{accuracy}}$
that the extracted option letter is correct, and (iv) an intermediate reward
$R_{\mathrm{genes}} \in [0,1]$ measuring how much of the predictive signal is
recovered by the genes cited by the model, which we refer to as relative accuracy with
cited genes. Cited genes were defined as highly variable genes mentioned in the
completion, identified by case-insensitive whole-word matching, and restricted to
genes present in at least 5\% of the cell sentences in the training set of the
corresponding perturbation. For each perturbation, we fitted a Ridge logistic
regression ($C = 1$, class-balanced weights) on binary indicators of the presence of
the cited genes in the cell sentence, and computed its balanced accuracy
$A_{\mathrm{cited}}$. We compared it with the balanced accuracy $A_{\mathrm{full}}$ of
the perturbation-specific logistic LASSO regression (full model, also referred to as
the discovery model). During RL, both models were fitted in the discovery training set
and evaluated in the discovery validation set. The relative accuracy was defined as:
\begin{equation*}
R_{\mathrm{genes}} =
\begin{cases}
0 & \text{if } A_{\mathrm{full}} \le 0.5 \text{ or } N_{\mathrm{cited}} > 50\\[4pt]
\mathrm{clip}\!\left(\dfrac{A_{\mathrm{cited}} - 0.5}{A_{\mathrm{full}} - 0.5},\,0,\,1\right)
& \text{otherwise}
\end{cases}
\end{equation*}
such that $R_{\mathrm{genes}} = 0$ corresponds to chance-level performance of the
model with cited genes, and $R_{\mathrm{genes}} = 1$ to a performance at least as good
as that of the full model. $R_{\mathrm{genes}}$ was set to 0 if none of the cited
genes could be used, or if the full model did not perform better than chance
($A_{\mathrm{full}} \le 0.5$). To ensure that the model is not incentivised to cite
all genes, $R_{\mathrm{genes}}$ was also set to 0 if more than 50 genes were cited in
the completion.

Our reward $R$ was then defined as a weighted sum of these four terms:
\begin{equation*}
R = 0.1\,R_{\mathrm{think}} + 0.1\,R_{\mathrm{format}}
+ 0.5\,R_{\mathrm{accuracy}} + 0.25\,R_{\mathrm{genes}}
\end{equation*}

RL training was configured for 6 epochs (1,128 steps), using a learning rate of
$2 \times 10^{-6}$ with a cosine schedule over the full 6 epochs, 40 warm-up steps and
gradient clipping at 1.0. At each optimization step, we sampled 32 questions from the
RL training set and generated $G = 16$ completions per question (512 completions per
step), with a sampling temperature of 1.0 and a maximum completion length of 12,000
tokens. Batches were stratified so that each step contained 26 questions on seen
perturbations and 6 on perturbations unseen in SFT, matching their proportions in the
RL training set. Advantages were obtained by standardising rewards within each group
of 16 completions. The policy was updated once per batch using a clipped surrogate
objective ($\varepsilon = 0.2$) with token-level loss aggregation and no KL penalty,
and completions reaching the maximum length were excluded from the loss. We monitored
rewards on the validation set every 20 steps. Checkpoints were saved at the end of
each epoch, and we used the checkpoint obtained after 4 epochs (752 steps), which
reached the highest accuracy in the validation set. Training ran on two nodes with 8
H100 GPUs each using DeepSpeed ZeRO-3, where model parameters, gradients and optimizer
states were sharded across the 16 GPUs. We used a per-GPU batch size of 1 and gradient
accumulation over 32 steps, bfloat16 mixed precision, FlashAttention 2 and gradient
checkpointing. Completions were generated with vLLM running on the training GPUs with
tensor parallelism of 8 (i.e. one engine per node), using 25\% of GPU memory, with
vLLM weights offloaded to CPU memory during training updates. We used the GRPO
implementation of TRL v1.3.0. As an ablation study, we also conducted RL training
without the relative accuracy reward, using
$R = 0.1\,R_{\mathrm{think}} + 0.1\,R_{\mathrm{format}} + 0.5\,R_{\mathrm{accuracy}}$.
Weights were not renormalised, and we used otherwise identical settings.

\subsubsection{Scaling trend analyses}

We conducted scaling trend analyses relative to (i) the number of parameters in the
teacher model, (ii) the size of the Q\&A dataset for SFT, and (iii) the number of
parameters in the student model. For this, we conducted SFT with (i) the Qwen3-4B
student model on completions generated by teacher models of different sizes, (ii) the
Qwen3-4B student model on stratified subsamples of 10\%, 25\%, 50\% and 100\% of the
Q\&A dataset generated with the Qwen3-32B teacher, and (iii) student models of
different sizes (Qwen3-0.6B, Qwen3-1.7B, and Qwen3-8B) on the Q\&A dataset generated
with the Qwen3-32B teacher. All SFT training were conducted with the same training
objective and hyperparameters as the main SFT model. For the Qwen3-8B student, which
did not fit in memory with the default setup, we used 4 GPUs with gradient
accumulation over 8 steps (same effective batch size of 32) and the Liger kernel to
reduce memory usage.

\subsection{Inference}

\subsubsection{Qwen3 models}

Teacher completions were generated with vLLM using Qwen3's thinking mode, with four
completions per question, a temperature of 0.7 and a maximum of 6,000 generated
tokens. Top-p and top-k were set to the model defaults (0.95 and 20). The same
settings were used for all teacher model sizes (4B to 32B) and for the
mechanism-enriched and generic system prompts. Completions were also generated for the
test set to evaluate teacher models.

For the base and post-trained student models, we generated completions on the test set
using the generic system prompt also used for SFT and RL training (Supplementary
Table~4). For each test question, we sampled four independent completions using vLLM
v0.19.1 with a temperature of 0.6, Qwen3's thinking mode enabled, and a maximum of
8,000 generated tokens. We used Qwen3's recommended top-p (0.95) and top-k (20) for
the base model, and no top-p or top-k truncation for the post-trained models, as
during RL training. For efficiency, we used 16 independent vLLM replicas of the model
(one H100 GPU each, across two nodes), with questions processed in batches of 100 and
requests distributed across replicas.

The reasoning trace and the final answer were separated using vLLM's Qwen3 reasoning
parser. The selected option letter was then extracted with the rule-based parser also
used for the format and accuracy rewards during RL. Completions from which no option
letter could be extracted were excluded.

\subsubsection{Commercial models}

We also evaluated three commercial models: GPT-5.1 (OpenAI), Gemini 2.5 Pro (Google)
and Claude Sonnet 4.6 (Anthropic). To avoid pre-training data leakage, these models
were evaluated on the DepMap NextGen test questions only (860 questions across 27
perturbations). DepMap NextGen data was first made publicly available on 20 February
2026 (figure source data for a subset of genes), and the full genome-wide dependency
and expression data was released in August 2026\cite{ref1}. As all three models were
released before 20 February 2026, the response labels could not have been seen by
these models during pre-training. Models were accessed through the Requesty router
using EU-hosted endpoints (Azure Sweden Central for GPT-5.1, Google Vertex AI
europe-west1 for Gemini 2.5 Pro, and Amazon Bedrock eu-north-1 for Claude Sonnet 4.6),
with one completion per question. We used the same generic system prompt as for the
student models (Supplementary Table~4), a temperature of 1.0 and a maximum of 8,000
output tokens. GPT-5.1 was run with a medium reasoning effort, and the other models
with the provider's default reasoning settings. The selected option letter was
extracted with the same rule-based parser as for the student models. For this
comparison, a single completion per question (the first of the four completions
generated during inference) was also used for the base and post-trained Qwen3-4B
models.

\subsubsection{Transcriptomic language models}

We also evaluated three language models developed to work with transcriptomic data:
rbio1 (3B), C2S-Scale (27B) and Thalamus (9B). None was designed for the prediction of
viability response, and their documented tasks include prediction of perturbation
effect on gene expression rather than viability. However, they are, to our knowledge,
the closest published language models to our task: we included language models with
publicly available weights that connect transcriptomic data to biological reasoning
about perturbations in natural language. DepMap NextGen was not used to train these
models, ensuring that there is no leakage. These models were evaluated on the same 860
DepMap NextGen test questions as the commercial models, with one completion per
question, and the selected option letter was extracted with the same rule-based
parser. As these models are not instruction-tuned for general chat, rbio1 and
C2S-Scale were run with model-specific prompting rather than with our generic system
prompt. For this reason, completions from these two models contained no cited genes,
and relative accuracy with cited genes was not computed for them. Thalamus accepts
chat-style instructions and was run with the generic prompt.

rbio1 is a reasoning model post-trained from Qwen2.5-3B-Instruct using virtual cell
models as soft verifiers. We used the rbio1-EXP checkpoint released by CZI with the
chain-of-thought system prompt of its authors, a temperature of 0.7, top-p of 0.9,
top-k of 50 and a maximum of 1,024 generated tokens.

C2S-Scale is a Gemma-2 model fine-tuned on cell sentences. We used the pinned BF16
checkpoint (\texttt{vandijklab/\allowbreak C2S-\allowbreak Scale-\allowbreak Gemma-2-27B}, revision 44c2ff7d). As the
model is not instruction-tuned and its tokenizer provides no chat template, the prompt
was concatenated as plain text and terminated with an ``Answer:'' cue, preceded by a
short instruction to choose one of the two options and explain the answer, with a
temperature of 0 and a maximum of 1,024 generated tokens.

Thalamus is a multimodal model built on a Qwen3.5-9B backbone that encodes bulk or
single-cell expression profiles as continuous embeddings interleaved with text. We
evaluated it in text-only mode, with the cell sentence provided in the question as for
all other language models rather than through its expression encoder, so that all
models received the same input. We used the gated
\texttt{ingenix/\allowbreak Thalamus-\allowbreak Reasoning-9B} checkpoint (revision 96b6df67) served with the
authors' vLLM plugin in a separate environment, the same generic system prompt as for
our student models (Supplementary Table~4), a temperature of 1.0 and a maximum of
8,000 generated tokens.

\subsection{Performance metrics}

\subsubsection{Prediction accuracy}

We assessed perturbation response prediction using balanced accuracy. For each test
question, we computed the accuracy as the proportion of correct answers among the
four sampled completions (mean@4), which estimates the probability that a single
sampled completion is correct (pass@1). Completions from which no option letter could
be extracted were excluded, and questions for which no option letter could be
extracted from any completion were assigned an accuracy of 0.5 (chance level).
Balanced accuracy was computed for each perturbation as the mean of the average
question-level accuracy in ``Yes'' questions and in ``No'' questions. The reported
value is the unweighted mean of these perturbation-level balanced accuracies.
Perturbations are defined per study, so a target screened in both DepMap and DepMap
NextGen contributes one value for each.

Error bars on balanced accuracy are the standard error of the reported mean induced by
the disease models sampled for each perturbation, with the set of perturbations
treated as fixed. Balanced accuracy is the unweighted mean of two class means computed
on disjoint sets of disease models, so its standard error within a perturbation is
\begin{equation*}
SE_p = \tfrac{1}{2}\sqrt{SE_{\mathrm{yes}}^{2} + SE_{\mathrm{no}}^{2}},
\end{equation*}
where $SE_{\mathrm{yes}}$ and $SE_{\mathrm{no}}$ are the standard deviation of the
per-question scores in the ``Yes'' and in the ``No'' questions of that perturbation,
each divided by the square root of the number of questions in that class. As the
reported value is the unweighted mean of the $P$ per-perturbation scores, these
combine as
\begin{equation*}
SE(\mathrm{mean}) = \frac{\sqrt{\sum_{p=1}^{P} SE_p^{2}}}{P}.
\end{equation*}

\subsubsection{Relative accuracy with cited genes}

We measured the predictive relevance of the genes used by the model using the
relative accuracy with cited genes, as defined for the $R_{\mathrm{genes}}$ reward
used in RL, with four differences. First, completions citing more than 50 genes were
not penalised. Second, cited genes were instead extracted from the final answer only,
excluding the reasoning trace between \texttt{<think>} tags. This avoids giving an
advantage to models that list many genes from the cell sentence while going through it
in their reasoning. Third, both logistic regressions were fitted in the union of the
perturbation-specific SFT and RL training sets and evaluated in the test set
(Figure~\ref{fig:1}B). Fourth, perturbations for which the full model did not perform
better than chance in the test set ($A_{\mathrm{full}} \le 0.5$) were excluded rather
than assigned a relative accuracy of 0. Relative accuracy expresses the share of the
predictive signal available in RNAseq that the cited genes recover, which is not
defined when the reference model recovers none of it, so assigning 0 would incorrectly
attribute the failure of the reference classifier to the language model. Relative
accuracy was averaged over the completions of each question, then over the questions
of each perturbation, and then over perturbations, following the same hierarchy as
balanced accuracy. Error bars on relative accuracy were obtained as for balanced
accuracy.

\subsubsection{Self-consistency}

For each test question, we counted the number of completions (out of four) leading to
the same final answer, and the number of correct completions. A question was
considered self-consistent if at least three of the four completions led to the same
answer. We reported the proportion of self-consistent questions, and the distribution
of the number of correct completions per question to distinguish consistently correct,
consistently incorrect and uncertain predictions.

\subsubsection{Attention rollout}

To characterise which parts of the input the models rely on, we computed attention
rollout\cite{ref29} for the base, post-SFT and post-SFT+RL models. We selected the
same 100 test questions for each model (60 from DepMap, 20 from DepMap NextGen and 20
from CTRP/PRISM, sampled at random). We used the first completion generated for each
question during inference. The system prompt, user prompt and completion were passed
through the model in a single forward pass, without generating new tokens. Inputs
longer than 4,200 tokens were shortened by removing tokens from the middle of the
reasoning trace, then from the middle of the answer if needed. We extracted attention
weights for every layer, averaged them across heads, added the identity matrix to
account for residual connections and normalised rows to sum to one. We then multiplied
these matrices across layers and kept the row of the rollout matrix corresponding to
the token preceding the last non-punctuation token of the answer, which determines the
final answer. Each input token was assigned to one of the following segments: system
prompt, perturbation (target or drug), indication, disease model, pathways, hallmarks,
cell sentence, other prompt text, reasoning trace, answer, and chat-control tokens
(special and chat-template tokens). Rollout scores were summed within each segment. As
chat-control tokens act as attention sinks and capture most of the attention mass, we
excluded them and renormalised the scores of the remaining segments to sum to one.
Renormalised segment scores were then divided by the number of tokens in the segment
and averaged across questions.

\section{Data availability}

The Owkin Perturbation Sensitivity QA benchmark generated in this study is available
on HuggingFace at
\url{https://huggingface.co/datasets/owkin/perturbation-sensitivity-qa} under a CC
BY-NC 4.0 licence. The weights of the post-trained models are available under the same
licence at \url{https://huggingface.co/owkin/perturbation-specialist-4b-sft}
(post-SFT) and \url{https://huggingface.co/owkin/perturbation-specialist-4b-sft-rl}
(post-SFT+RL). The benchmark is derived from publicly available preclinical screens.
CRISPR-Cas9 dependency probabilities and baseline bulk RNAseq profiles for DepMap
(public release 26Q1) and DepMap NextGen were obtained from the DepMap portal
(\url{https://depmap.org/portal/}). Pharmacogenomics data for CTRP, PRISM and GDSC
were obtained from PharmacoDB (\url{https://pharmacodb.ca/}) using the PharmacoGx R
package. Cancer hallmark gene sets (MSigDB Hallmark, Enrichr library
MSigDB\_Hallmark\_2020) and Reactome pathway gene sets (Enrichr library
Reactome\_Pathways\_2024) were accessed with gseapy v1.3.1, and the Reactome pathway
hierarchy (ReactomePathways.txt and ReactomePathwaysRelation.txt) was retrieved from
\url{https://reactome.org/download/current/}. Compound target annotations were
obtained from the Broad Drug Repurposing Hub.

\section{Code availability}

All code for the post-training recipe and its evaluation is available at
\url{https://github.com/bbdnr/perturbation-specialist} under an MIT licence. The
repository covers the perturbation-specific discovery classifiers, the generation of
mechanism reports, the generation and rejection sampling of teacher completions,
supervised fine-tuning, reinforcement learning with the relative accuracy reward, and
inference and scoring for all evaluated models. It runs from the published benchmark,
and the discovery classifier fits and mechanism reports used in the reported runs are
included. The software environment is pinned in the repository's lock file.

\section{Acknowledgements}

We thank Scaleway for providing the computational resources used in this study,
comprising two nodes with eight H100 GPUs each. We thank Gilles Wainrib, John Klein
and Mikhail Zaslavskiy for discussions on language model post-training for biological
reasoning, and Nathan Bigaud, Arthur Pignet, Vincent Cabeli and Meltem G\"{u}rel for
implementing the first version of the supervised fine-tuning, reinforcement learning
and inference pipelines. We thank Haithem Dakhli, Josep Monserrat Sanchez and Sandrine
Sanchez for discussions on wet-lab experiments in patient-derived organoids and their
differences from traditional 2D cell lines. We also thank Yijie Xu and Pierre Llompart
(AMD) for reviewing this work.

Claude Code (Claude Sonnet 5 and Claude Opus 5) and opencode (GPT 6.1 Terra) were used
to support software development for the analyses reported in this study, and Claude
Opus 5 was used to improve the wording of the manuscript. All code was reviewed and
tested by the authors, and all text was reviewed and edited by the authors, who take
responsibility for the content of this work.

\section{Author contributions}

B.B., R.C. and A.E.-P. defined the scope, task and objectives of the study. B.B.,
G.D., R.C. and A.E.-P. prepared the datasets. B.B. developed the mechanism reports and
the relative accuracy with cited genes, implemented the post-training pipeline and ran
all supervised fine-tuning, reinforcement learning and inference experiments. B.B.,
G.D., L.T.-M., D.F. and N.K.P. benchmarked the foundation models and existing
transcriptomic language models. R.C. contributed the biological interpretation of the
results. B.B., G.D., R.C. and A.E.-P. wrote the manuscript. R.C. and A.E.-P.
supervised the study. All authors reviewed and approved the manuscript.

\section{Competing interests}

All authors are employees of Owkin, Inc., New York, NY, USA.

\bibliography{references}

\begin{thebibliography}{38}
\providecommand{\natexlab}[1]{#1}
\providecommand{\url}[1]{\texttt{#1}}
\expandafter\ifx\csname urlstyle\endcsname\relax
  \providecommand{\doi}[1]{doi: #1}\else
  \providecommand{\doi}{doi: \begingroup \urlstyle{rm}\Url}\fi

\bibitem[Neiswender et~al.(2026)]{ref1}
J.~V. Neiswender et~al.
\newblock A dependency map enhanced with next-generation {3D} cancer models.
\newblock \emph{Nature}, 657:\penalty0 789--799, 2026.

\bibitem[Tsherniak et~al.(2017)]{ref2}
A.~Tsherniak et~al.
\newblock Defining a cancer dependency map.
\newblock \emph{Cell}, 170:\penalty0 564--576.e16, 2017.

\bibitem[Basu et~al.(2013)]{ref3}
A.~Basu et~al.
\newblock An interactive resource to identify cancer genetic and lineage
  dependencies targeted by small molecules.
\newblock \emph{Cell}, 154:\penalty0 1151--1161, 2013.

\bibitem[Corsello et~al.(2020)]{ref4}
S.~M. Corsello et~al.
\newblock Discovering the anticancer potential of non-oncology drugs by
  systematic viability profiling.
\newblock \emph{Nature Cancer}, 1:\penalty0 235--248, 2020.

\bibitem[Yang et~al.(2012)]{ref5}
W.~Yang et~al.
\newblock Genomics of drug sensitivity in cancer ({GDSC}): a resource for
  therapeutic biomarker discovery in cancer cells.
\newblock \emph{Nucleic Acids Research}, 41:\penalty0 D955--D961, 2012.

\bibitem[Chiu et~al.(2021)]{ref6}
Y.-C. Chiu et~al.
\newblock Predicting and characterizing a cancer dependency map of tumors with
  deep learning.
\newblock \emph{Science Advances}, 7:\penalty0 eabh1275, 2021.

\bibitem[Bodinier et~al.(2026)]{ref7}
B.~Bodinier et~al.
\newblock Predicting gene essentiality and drug response from preclinical
  perturbation screens with layered ensemble of autoencoders and predictors.
\newblock \emph{Scientific Reports}, 16:\penalty0 26261, 2026.

\bibitem[Lotfollahi et~al.(2023)]{ref8}
M.~Lotfollahi et~al.
\newblock Predicting cellular responses to complex perturbations in
  high-throughput screens.
\newblock \emph{Molecular Systems Biology}, 19:\penalty0 MSB202211517, 2023.

\bibitem[Roohani et~al.(2024)Roohani, Huang, and Leskovec]{ref9}
Y.~Roohani, K.~Huang, and J.~Leskovec.
\newblock Predicting transcriptional outcomes of novel multigene perturbations
  with {GEARS}.
\newblock \emph{Nature Biotechnology}, 42:\penalty0 927--935, 2024.

\bibitem[Azizi et~al.()]{ref10}
S.~Azizi et~al.
\newblock {CellGemma}.
\newblock Technical report, Google DeepMind.
\newblock REF: confirm authors and year. Available at
  \url{https://storage.googleapis.com/deepmind-media/gemma/cellgemma-report.pdf}.

\bibitem[Wu et~al.(2025)]{ref11}
J.~Wu et~al.
\newblock Biology-driven insights into the power of single-cell foundation
  models.
\newblock \emph{Genome Biology}, 26:\penalty0 334, 2025.

\bibitem[Istrate et~al.(2025)]{ref12}
A.-M. Istrate et~al.
\newblock rbio1: training scientific reasoning {LLMs} with biological world
  models as soft verifiers, 2025.
\newblock Preprint at \url{https://doi.org/10.1101/2025.08.18.670981}.

\bibitem[Levine et~al.(2023)]{ref13}
D.~Levine et~al.
\newblock Cell2sentence: Teaching large language models the language of
  biology, 2023.
\newblock Preprint at \url{https://doi.org/10.1101/2023.09.11.557287}.

\bibitem[Sypetkowski et~al.(2026)]{ref14}
M.~Sypetkowski et~al.
\newblock Thalamus-reasoning: A multimodal large language model for
  multi-sample omics reasoning, 2026.
\newblock Preprint at \url{https://doi.org/10.48550/ARXIV.2605.06728}.

\bibitem[Rizvi et~al.(2025)]{ref15}
S.~A. Rizvi et~al.
\newblock Scaling large language models for next-generation single-cell
  analysis, 2025.
\newblock Preprint at \url{https://doi.org/10.1101/2025.04.14.648850}.

\bibitem[Huang et~al.(2026)]{ref16}
K.~Huang et~al.
\newblock Autonomous biomedical research with an artificial intelligence agent.
\newblock \emph{Science}, 393:\penalty0 eadz4351, 2026.

\bibitem[Guo et~al.(2025)]{ref17}
D.~Guo et~al.
\newblock {DeepSeek-R1} incentivizes reasoning in {LLMs} through reinforcement
  learning.
\newblock \emph{Nature}, 645:\penalty0 633--638, 2025.

\bibitem[Fesser et~al.(2026)]{ref18}
L.~Fesser et~al.
\newblock How post-training shapes biological reasoning models, 2026.
\newblock Preprint at \url{https://doi.org/10.48550/ARXIV.2606.16517}.

\bibitem[Wang et~al.(2025)]{ref19}
E.~Wang et~al.
\newblock {TxGemma}: Efficient and agentic {LLMs} for therapeutics, 2025.
\newblock Preprint at \url{https://doi.org/10.48550/ARXIV.2504.06196}.

\bibitem[Fallahpour et~al.(2025)]{ref20}
A.~Fallahpour et~al.
\newblock {BioReason}: Incentivizing multimodal biological reasoning within a
  {DNA-LLM} model, 2025.
\newblock Preprint at \url{https://doi.org/10.48550/ARXIV.2505.23579}.

\bibitem[Yue et~al.(2025)]{ref21}
Y.~Yue et~al.
\newblock Does reinforcement learning really incentivize reasoning capacity in
  {LLMs} beyond the base model?, 2025.
\newblock Preprint at \url{https://doi.org/10.48550/ARXIV.2504.13837}.

\bibitem[Espin-Perez et~al.()]{ref22}
A.~Espin-Perez et~al.
\newblock Beyond final answer accuracy: how supervised fine-tuning and
  reinforcement learning shape biological reasoning in {LLMs}.
\newblock REF: add venue and year.

\bibitem[Vapnik and Izmailov(2015)]{ref23}
V.~Vapnik and R.~Izmailov.
\newblock Learning using privileged information: Similarity control and
  knowledge transfer.
\newblock \emph{Journal of Machine Learning Research}, 16:\penalty0 2023--2049,
  2015.

\bibitem[Chen and Zou(2023)]{ref24}
Y.~Chen and J.~Zou.
\newblock {GenePT}: A simple but effective foundation model for genes and cells
  built from {ChatGPT}, 2023.
\newblock Preprint at \url{https://doi.org/10.1101/2023.10.16.562533}.

\bibitem[Cui et~al.(2024)]{ref25}
H.~Cui et~al.
\newblock {scGPT}: toward building a foundation model for single-cell
  multi-omics using generative {AI}.
\newblock \emph{Nature Methods}, 21:\penalty0 1470--1480, 2024.

\bibitem[Kang et~al.(2026)Kang, Fan, Yi, Cui, and Cui]{ref26}
B.~Kang, R.~Fan, M.~Yi, C.~Cui, and Q.~Cui.
\newblock {BulkFormer}: A large-scale foundation model for bulk transcriptomes.
\newblock \emph{Cell Systems}, 17:\penalty0 101657, 2026.

\bibitem[Rosen et~al.(2026)]{ref27}
Y.~Rosen et~al.
\newblock Universal cell embedding provides a foundation model for cell
  biology.
\newblock \emph{Nature}, 656:\penalty0 183--191, 2026.

\bibitem[Qu et~al.(2025)Qu, Holzm\"{u}ller, Varoquaux, and Le~Morvan]{ref28}
J.~Qu, D.~Holzm\"{u}ller, G.~Varoquaux, and M.~Le~Morvan.
\newblock {TabICL}: A tabular foundation model for in-context learning on large
  data, 2025.
\newblock Preprint at \url{https://doi.org/10.48550/ARXIV.2502.05564}.

\bibitem[Abnar and Zuidema(2020)]{ref29}
S.~Abnar and W.~Zuidema.
\newblock Quantifying attention flow in transformers.
\newblock In \emph{Proceedings of the 58th Annual Meeting of the Association
  for Computational Linguistics}, pages 4190--4197, 2020.

\bibitem[Fang et~al.(2026)]{ref30}
A.~Fang et~al.
\newblock When do biological reasoning models use their biological inputs?,
  2026.
\newblock Preprint at \url{https://doi.org/10.48550/ARXIV.2610.00898}.

\bibitem[Ahlmann-Eltze et~al.(2025)Ahlmann-Eltze, Huber, and Anders]{ref31}
C.~Ahlmann-Eltze, W.~Huber, and S.~Anders.
\newblock Deep-learning-based gene perturbation effect prediction does not yet
  outperform simple linear baselines.
\newblock \emph{Nature Methods}, 22:\penalty0 1657--1661, 2025.

\bibitem[Turpin et~al.(2023)Turpin, Michael, Perez, and Bowman]{ref32}
M.~Turpin, J.~Michael, E.~Perez, and S.~R. Bowman.
\newblock Language models don't always say what they think: unfaithful
  explanations in chain-of-thought prompting.
\newblock In \emph{Advances in Neural Information Processing Systems},
  volume~36, 2023.

\bibitem[Huang et~al.(2025)]{ref33}
K.~Huang et~al.
\newblock {Biomni}: A general-purpose biomedical {AI} agent, 2025.
\newblock Preprint at \url{https://doi.org/10.1101/2025.05.30.656746}.

\bibitem[Hu et~al.(2021)]{ref34}
E.~J. Hu et~al.
\newblock {LoRA}: Low-rank adaptation of large language models, 2021.
\newblock Preprint at \url{https://doi.org/10.48550/ARXIV.2106.09685}.

\bibitem[Dixit et~al.(2016)]{ref35}
A.~Dixit et~al.
\newblock {Perturb-Seq}: Dissecting molecular circuits with scalable
  single-cell {RNA} profiling of pooled genetic screens.
\newblock \emph{Cell}, 167:\penalty0 1853--1866.e17, 2016.

\bibitem[Ye et~al.(2018)]{ref36}
C.~Ye et~al.
\newblock {DRUG-seq} for miniaturized high-throughput transcriptome profiling
  in drug discovery.
\newblock \emph{Nature Communications}, 9:\penalty0 4307, 2018.

\bibitem[Hafner et~al.(2016)Hafner, Niepel, Chung, and Sorger]{ref37}
M.~Hafner, M.~Niepel, M.~Chung, and P.~K. Sorger.
\newblock Growth rate inhibition metrics correct for confounders in measuring
  sensitivity to cancer drugs.
\newblock \emph{Nature Methods}, 13:\penalty0 521--527, 2016.

\bibitem[Ayestaran et~al.(2020)]{ref38}
I.~Ayestaran et~al.
\newblock Identification of intrinsic drug resistance and its biomarkers in
  high-throughput pharmacogenomic and {CRISPR} screens.
\newblock \emph{Patterns}, 1:\penalty0 100065, 2020.

\end{thebibliography}

\clearpage

\clearpage
\setcounter{figure}{0}
\renewcommand{\thefigure}{\arabic{figure}}
\captionsetup[figure]{name=Supplementary Figure}

\begin{center}
{\sffamily\LARGE\bfseries Supplementary Information\par}
\vspace{0.5em}
{\large Interpretable classifiers teach a small language model\\
to predict context-dependent perturbation response\par}
\vspace{0.4em}
{Barbara Bodinier, Gaetan Dissez, Lucile Ter-Minassian, Denis Fouchard,\\
Nitesh Kamlashankar Pandey, Roberta Codato, Almudena Espin-Perez\par}
\end{center}

\vspace{1.5em}

\section{Supplementary Figures}

\begin{figure}[p]
\centering
\includegraphics[page=1,trim=54.0pt 27.0pt 51.0pt 125.0pt,clip,%
  width=\textwidth,height=0.78\textheight,keepaspectratio]{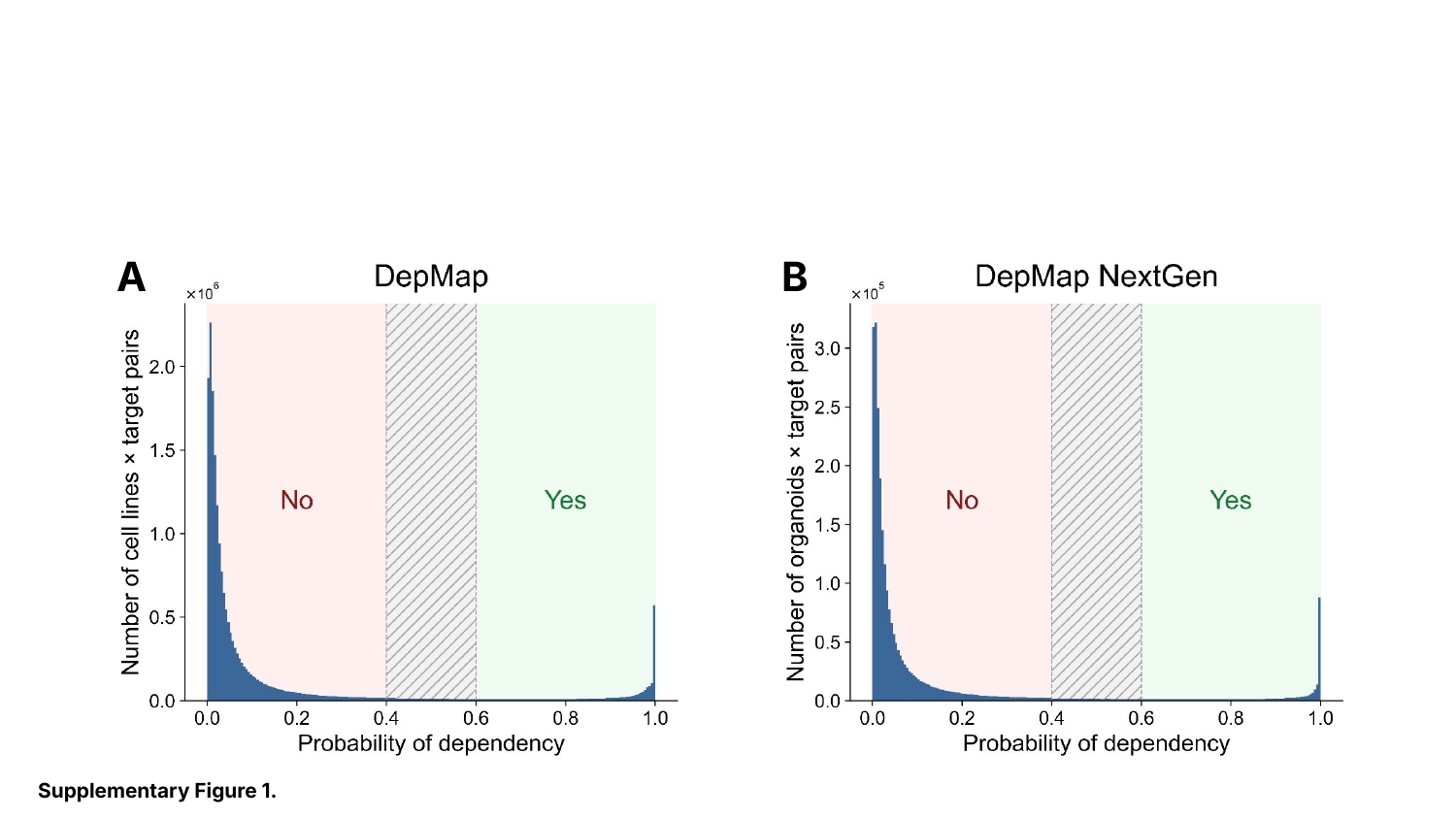}
\caption{\textbf{Distribution of the probability of dependency.} (A) The probability of dependency is shown across all cell line $\times$ target pairs in DepMap. (B) The probability of dependency is shown across all organoid $\times$ target pairs in DepMap NextGen. Pairs are labelled Yes above 0.6 and No below 0.4, and intermediate values (hatched) are excluded.}
\label{sfig:1}
\end{figure}

\begin{figure}[p]
\centering
\includegraphics[page=2,trim=181.5pt 24.5pt 182.0pt 104.5pt,clip,%
  width=\textwidth,height=0.78\textheight,keepaspectratio]{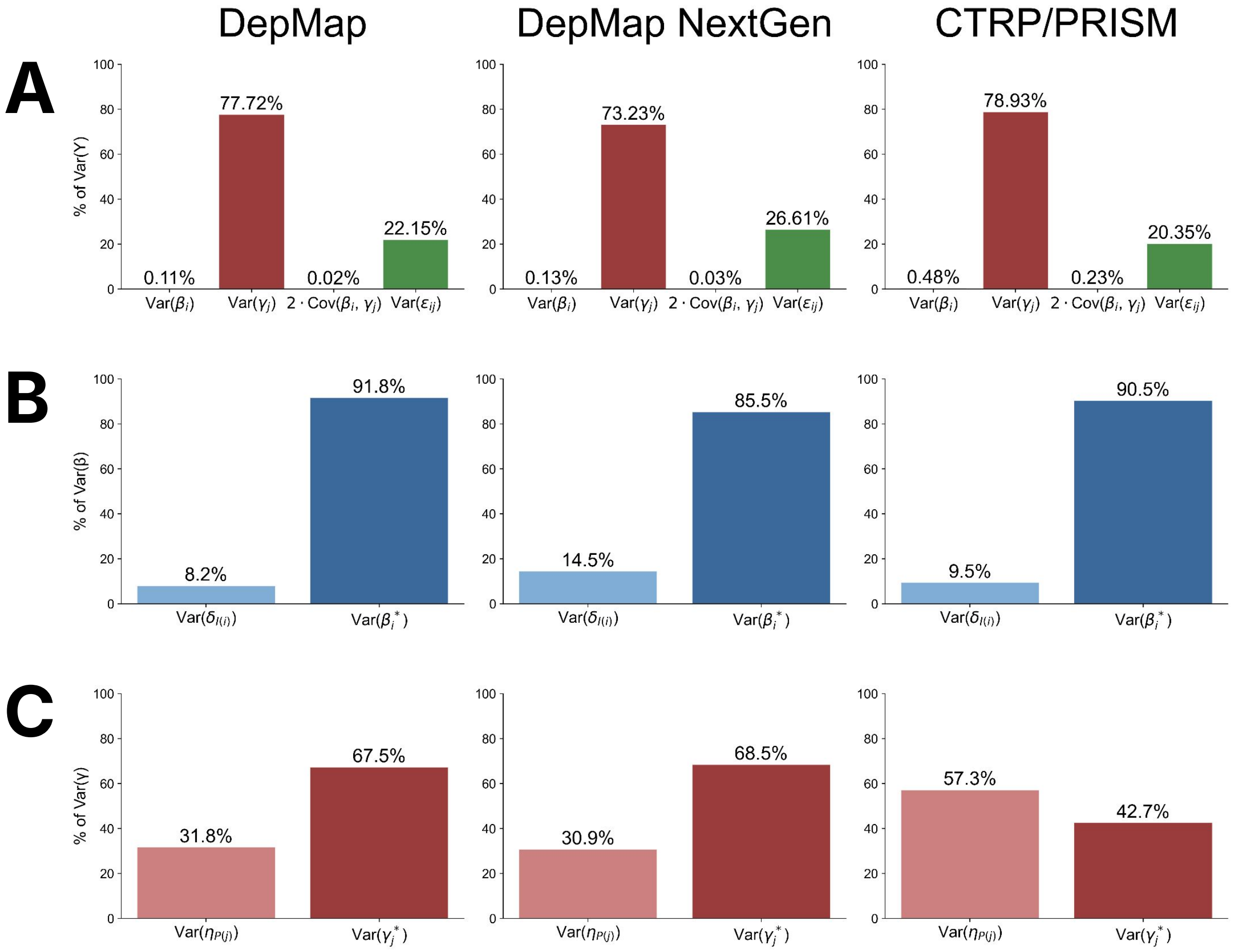}
\caption{\textbf{Variance decomposition of perturbation response.} (A) Bars show the share of variance in binary response explained by disease model effects, perturbation effects, their covariance and residuals in an additive fixed-effects model. (B) Bars show the share of disease model variance explained by indication. (C) Bars show the share of perturbation variance explained by functional class, defined as the top-level Reactome pathway for genes and the mechanism of action for drugs.}
\label{sfig:2}
\end{figure}

\begin{figure}[p]
\centering
\includegraphics[page=3,trim=100.0pt 45.5pt 116.5pt 83.5pt,clip,%
  width=\textwidth,height=0.78\textheight,keepaspectratio]{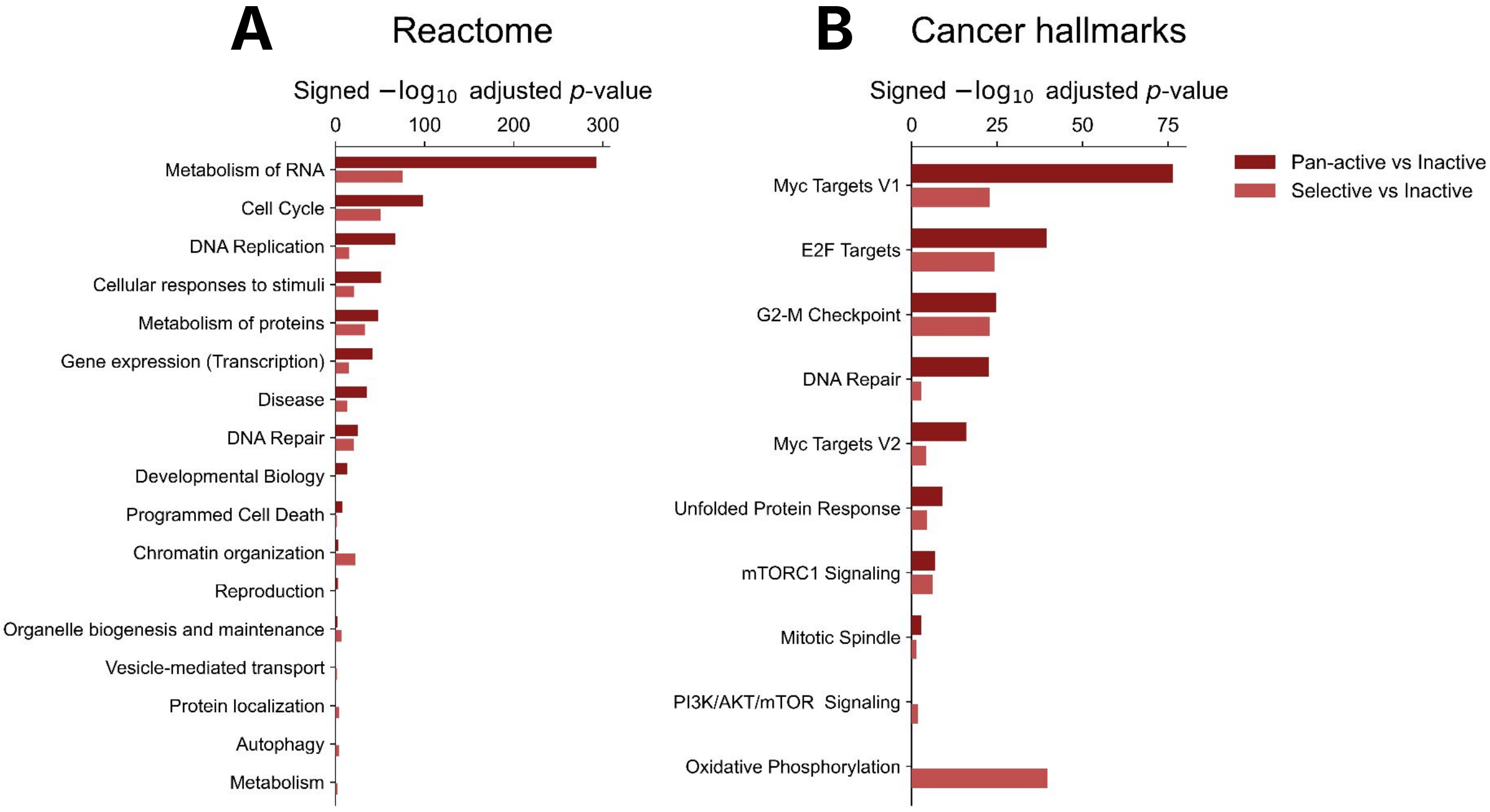}
\caption{\textbf{Pathway enrichment of pan-active and selective targets in DepMap.} (A) Reactome pathways enriched in pan-active (dark red) and selective (light red) targets compared with inactive targets are shown. (B) Cancer hallmarks enriched in pan-active and selective targets compared with inactive targets are shown. Enrichment was tested with two-sided Fisher's exact tests, and gene sets with a Benjamini-Hochberg adjusted p-value below 0.05 are shown.}
\label{sfig:3}
\end{figure}

\begin{figure}[p]
\centering
\includegraphics[page=4,trim=90.0pt 33.0pt 90.5pt 42.0pt,clip,%
  width=\textwidth,height=0.78\textheight,keepaspectratio]{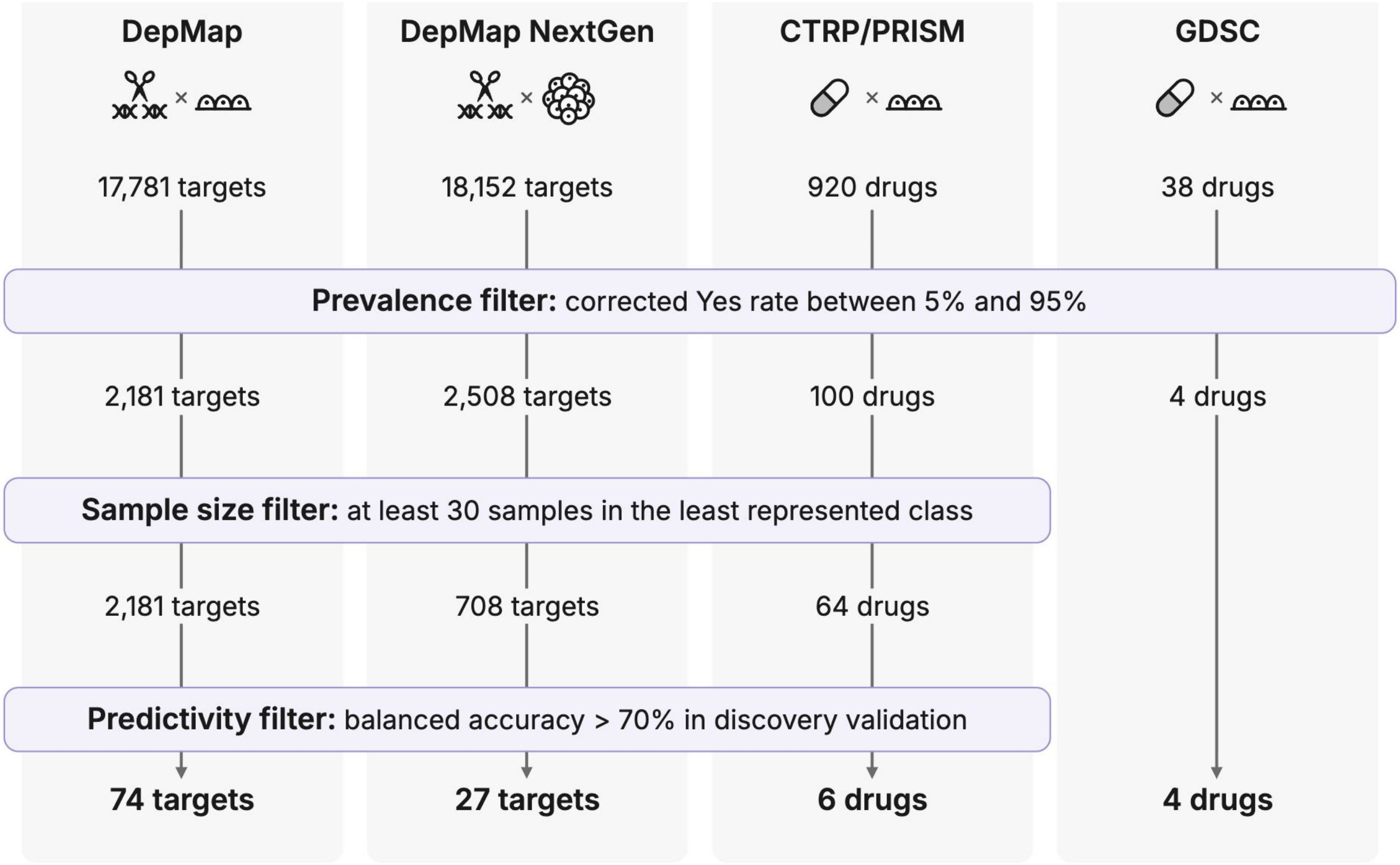}
\caption{\textbf{Selection of perturbations.} The number of perturbations retained in each study is shown after filtering on adjusted prevalence (selective perturbations only), sample size (at least 30 Yes and 30 No examples) and predictability from RNAseq (balanced accuracy above 70\% in discovery validation). GDSC drugs are kept for external validation.}
\label{sfig:4}
\end{figure}

\begin{figure}[p]
\centering
\includegraphics[page=5,trim=165.0pt 28.0pt 164.5pt 128.5pt,clip,%
  width=\textwidth,height=0.78\textheight,keepaspectratio]{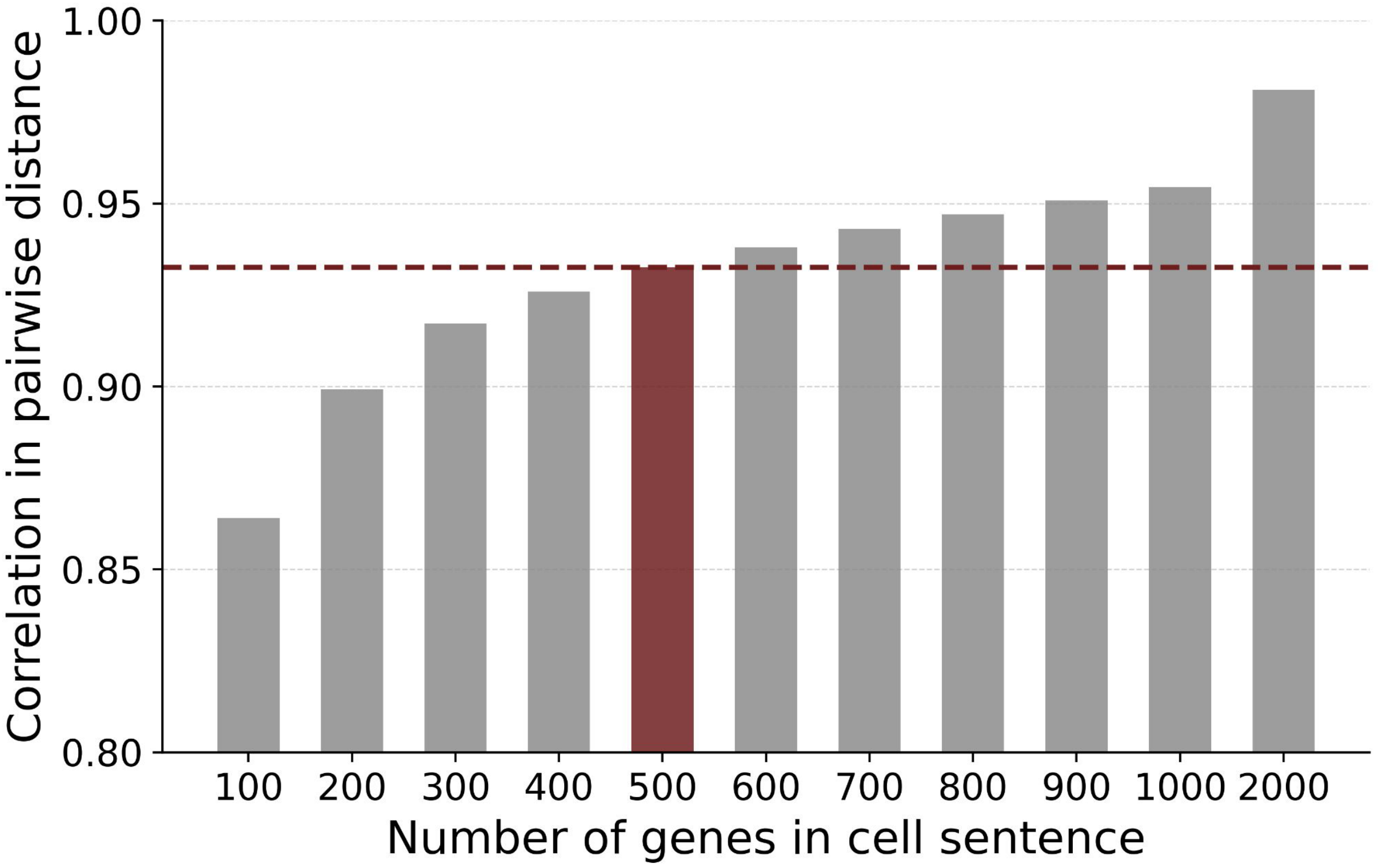}
\caption{\textbf{Cell sentences preserve the similarity structure of expression profiles.} Bars show the Spearman correlation between pairwise similarities of DepMap cell lines computed from TPM counts of the 5,000 highly variable genes and from cell sentences of different lengths. The 500-gene cell sentence is highlighted.}
\label{sfig:5}
\end{figure}

\begin{figure}[p]
\centering
\includegraphics[page=6,trim=40.5pt 28.0pt 40.5pt 117.0pt,clip,%
  width=\textwidth,height=0.78\textheight,keepaspectratio]{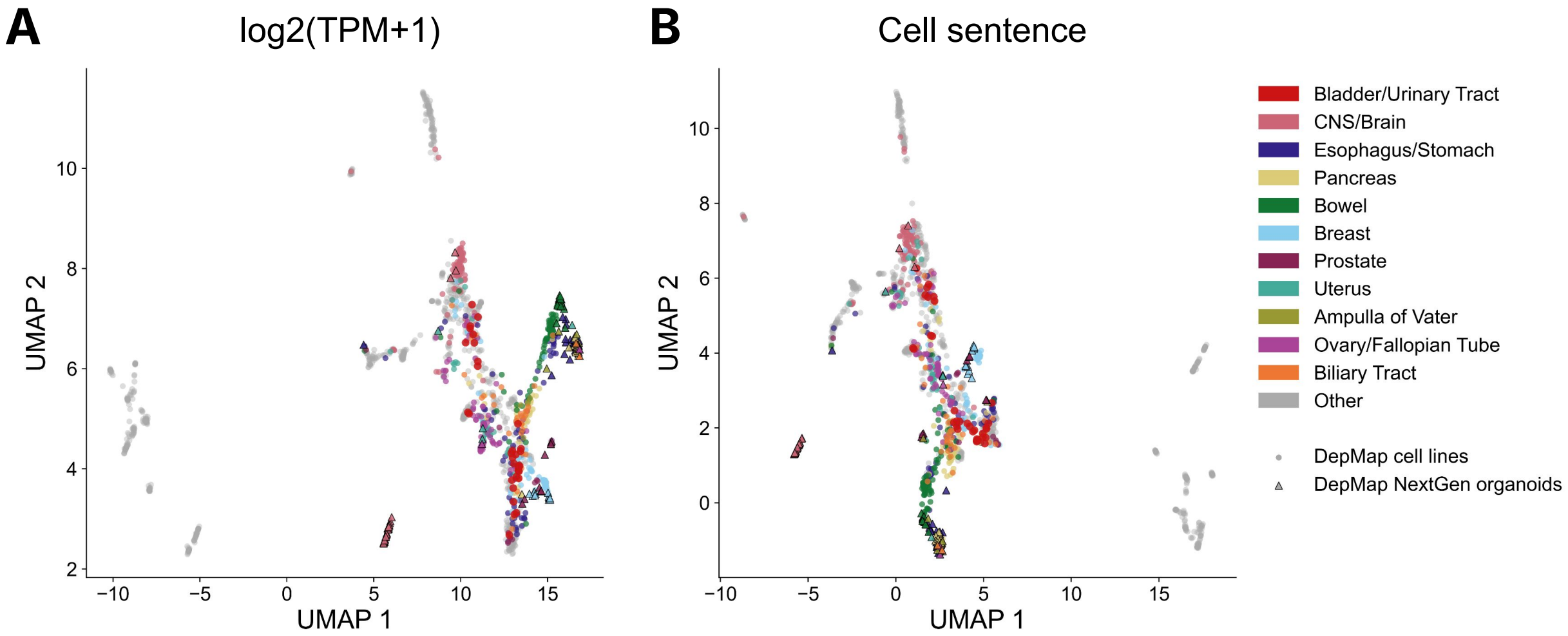}
\caption{\textbf{UMAP embeddings of cell lines and organoids.} (A) DepMap cell lines (circles) and DepMap NextGen organoids (triangles) are embedded from log2(TPM $+$ 1) expression. (B) The same disease models are embedded from 500-gene cell sentences. Points are coloured by indication.}
\label{sfig:6}
\end{figure}

\begin{figure}[p]
\centering
\includegraphics[page=7,trim=95.5pt 25.5pt 92.0pt 75.0pt,clip,%
  width=\textwidth,height=0.78\textheight,keepaspectratio]{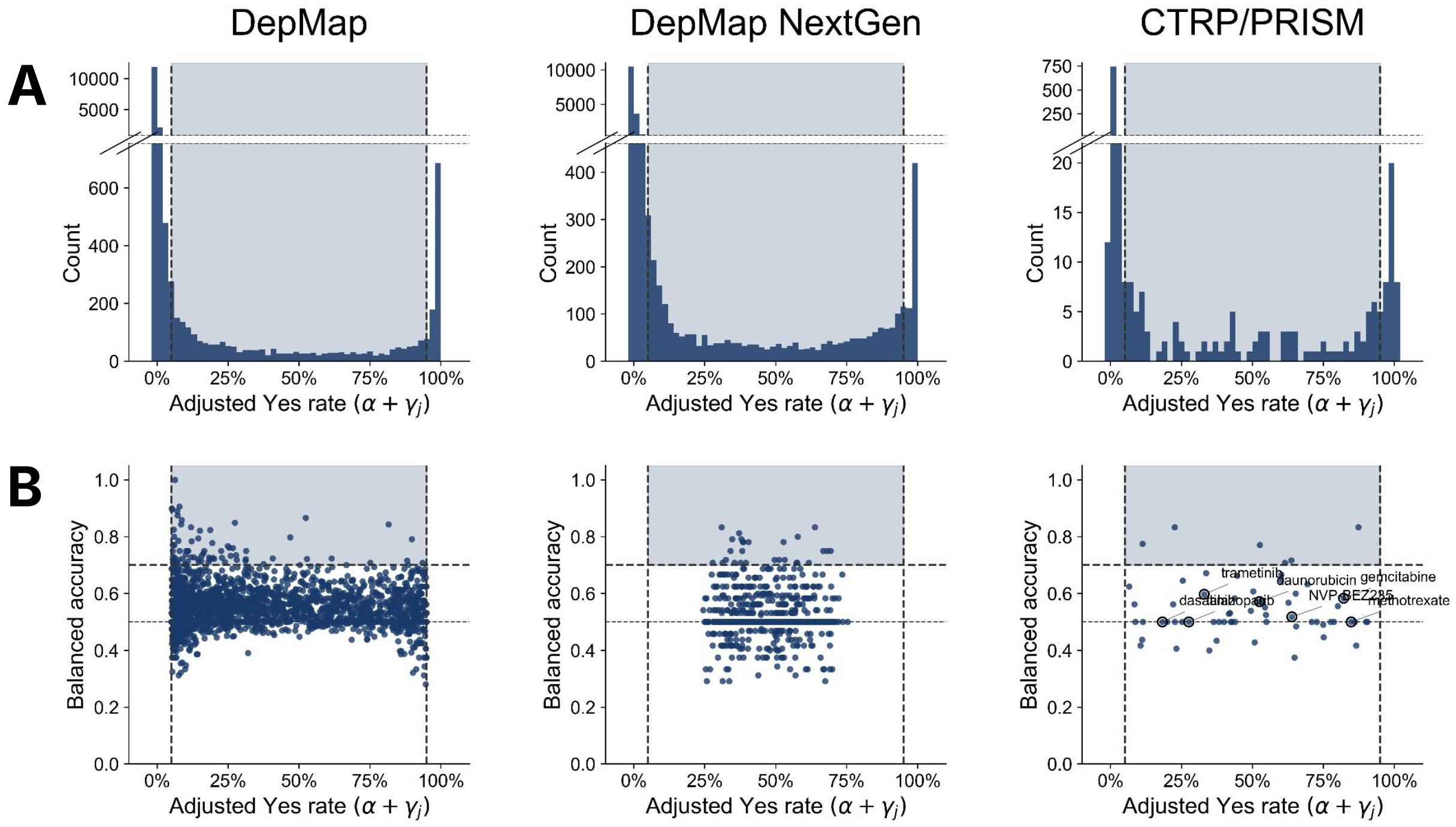}
\caption{\textbf{Perturbation counts and predictability by adjusted prevalence.} (A) The number of perturbations is shown by adjusted prevalence. Dashed lines at 5\% and 95\% separate inactive, selective (shaded) and pan-active perturbations. (B) The balanced accuracy of discovery models in discovery validation is shown by adjusted prevalence. Perturbations above 70\% (dashed line) are selected.}
\label{sfig:7}
\end{figure}

\begin{figure}[p]
\centering
\includegraphics[page=8,trim=11.0pt 27.0pt 8.0pt 174.5pt,clip,%
  width=\textwidth,height=0.78\textheight,keepaspectratio]{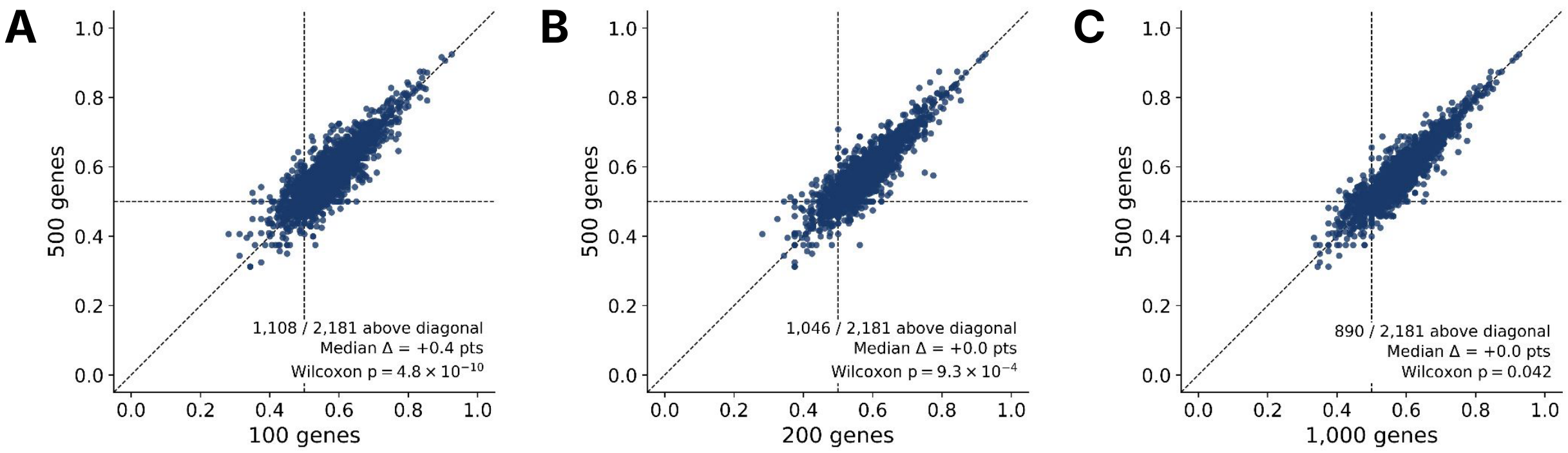}
\caption{\textbf{Cell sentence length.} (A--C) Balanced accuracy in discovery validation is compared between Ridge logistic regressions using gene presence in cell sentences of 100 (A), 200 (B) or 1,000 (C) genes (x-axis) and in cell sentences of 500 genes (y-axis), for the 2,181 selective DepMap targets. Each panel reports the number of targets above the diagonal, the median difference and the p-value of a two-sided Wilcoxon signed-rank test.}
\label{sfig:8}
\end{figure}

\begin{figure}[p]
\centering
\includegraphics[page=9,trim=94.5pt 25.0pt 94.5pt 0.0pt,clip,%
  width=\textwidth,height=0.78\textheight,keepaspectratio]{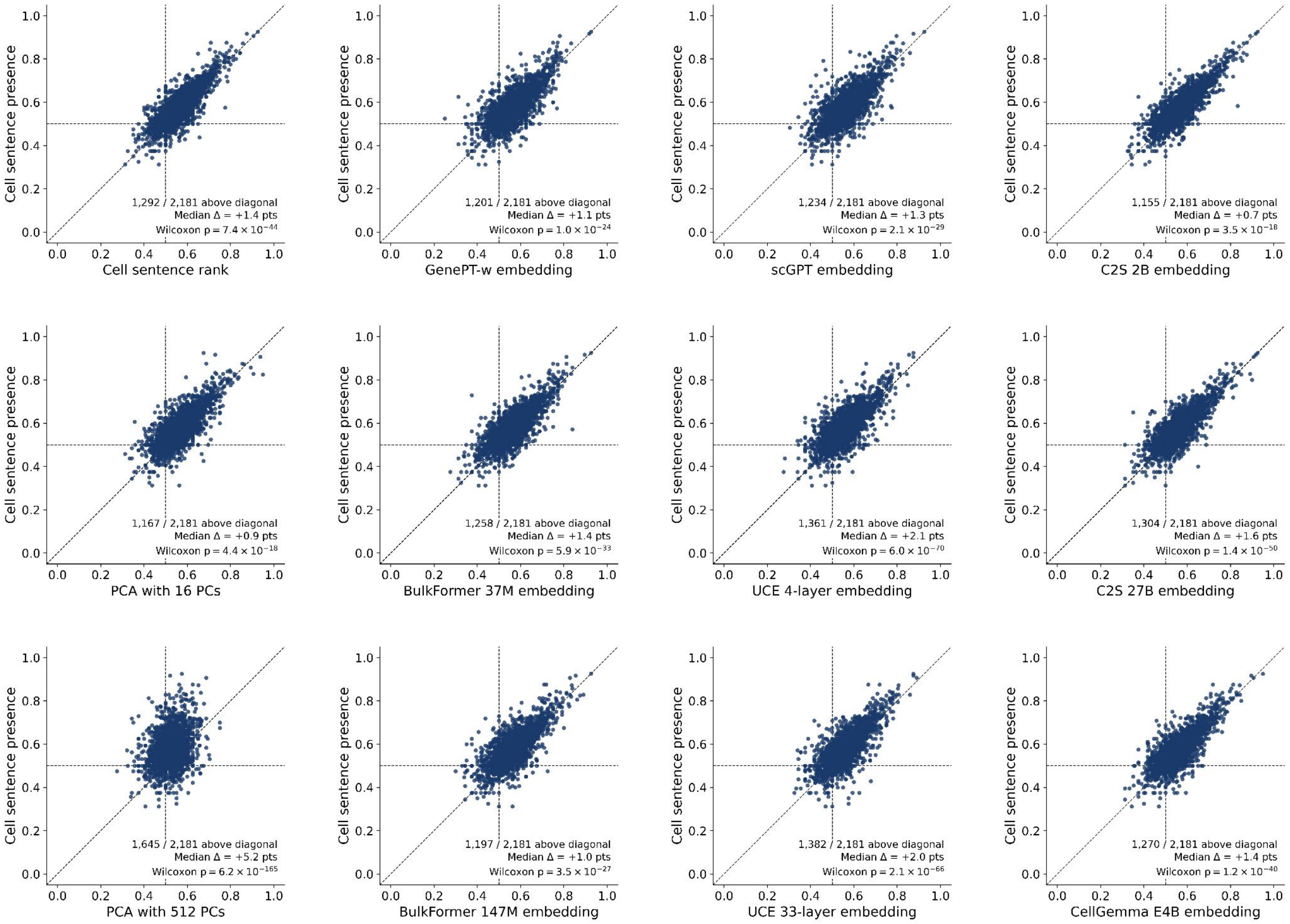}
\caption{\textbf{RNAseq representations and foundation model embeddings.} Balanced accuracy in discovery validation of Ridge logistic regressions using gene presence in the 500-gene cell sentence (y-axis) is compared with that obtained using gene ranks, principal components of TPM counts, and frozen embeddings from GenePT, scGPT, BulkFormer, UCE, C2S-Scale and CellGemma (x-axis). Statistics are reported as in Supplementary Figure~\ref{sfig:8}.}
\label{sfig:9}
\end{figure}

\begin{figure}[p]
\centering
\includegraphics[page=10,trim=147.0pt 26.5pt 143.5pt 189.5pt,clip,%
  width=\textwidth,height=0.78\textheight,keepaspectratio]{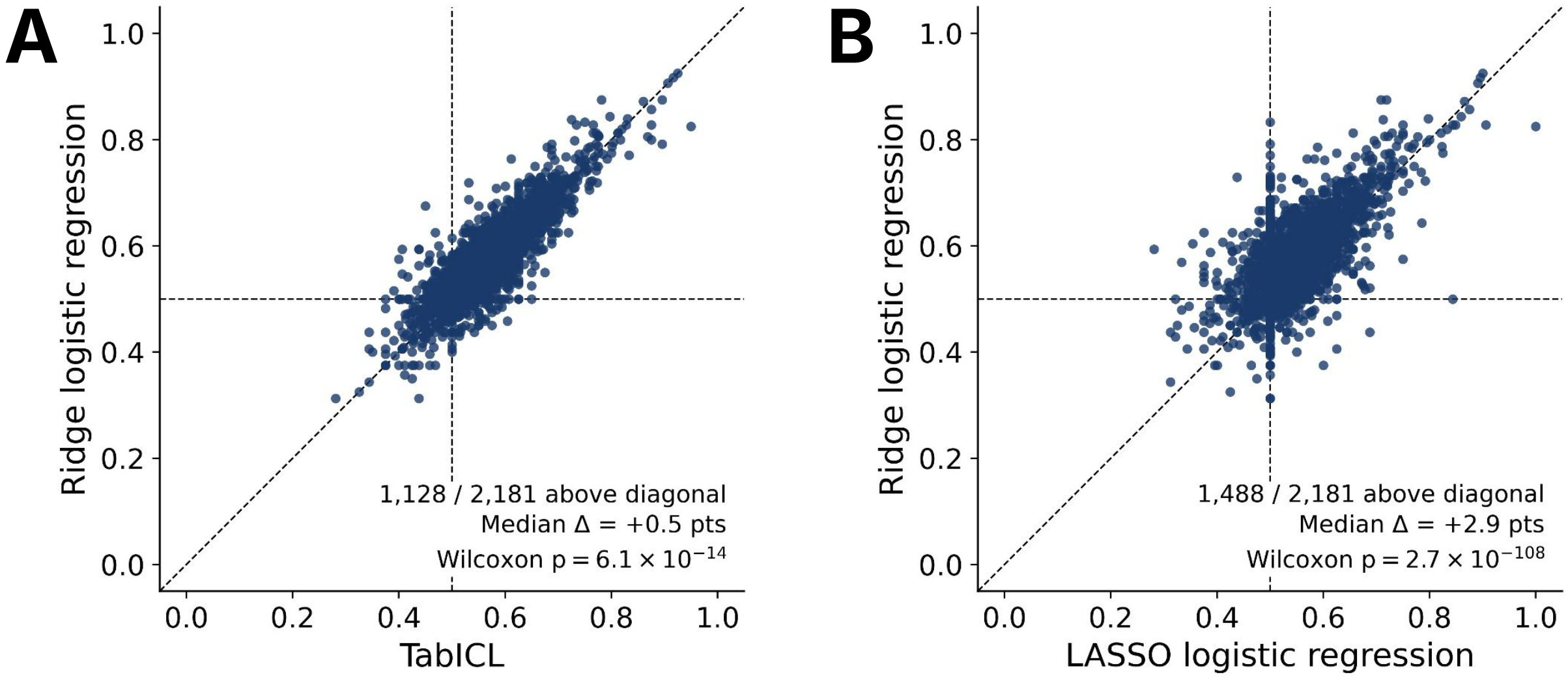}
\caption{\textbf{Classifiers.} (A) Balanced accuracy in discovery validation of Ridge logistic regression (y-axis) is compared with that of logistic LASSO regression (x-axis). (B) Balanced accuracy of Ridge logistic regression is compared with that of TabICL. All classifiers use gene presence in the 500-gene cell sentence, and statistics are reported as in Supplementary Figure~\ref{sfig:8}.}
\label{sfig:10}
\end{figure}

\begin{figure}[p]
\centering
\includegraphics[page=11,trim=115.5pt 25.0pt 112.5pt 167.5pt,clip,%
  width=\textwidth,height=0.78\textheight,keepaspectratio]{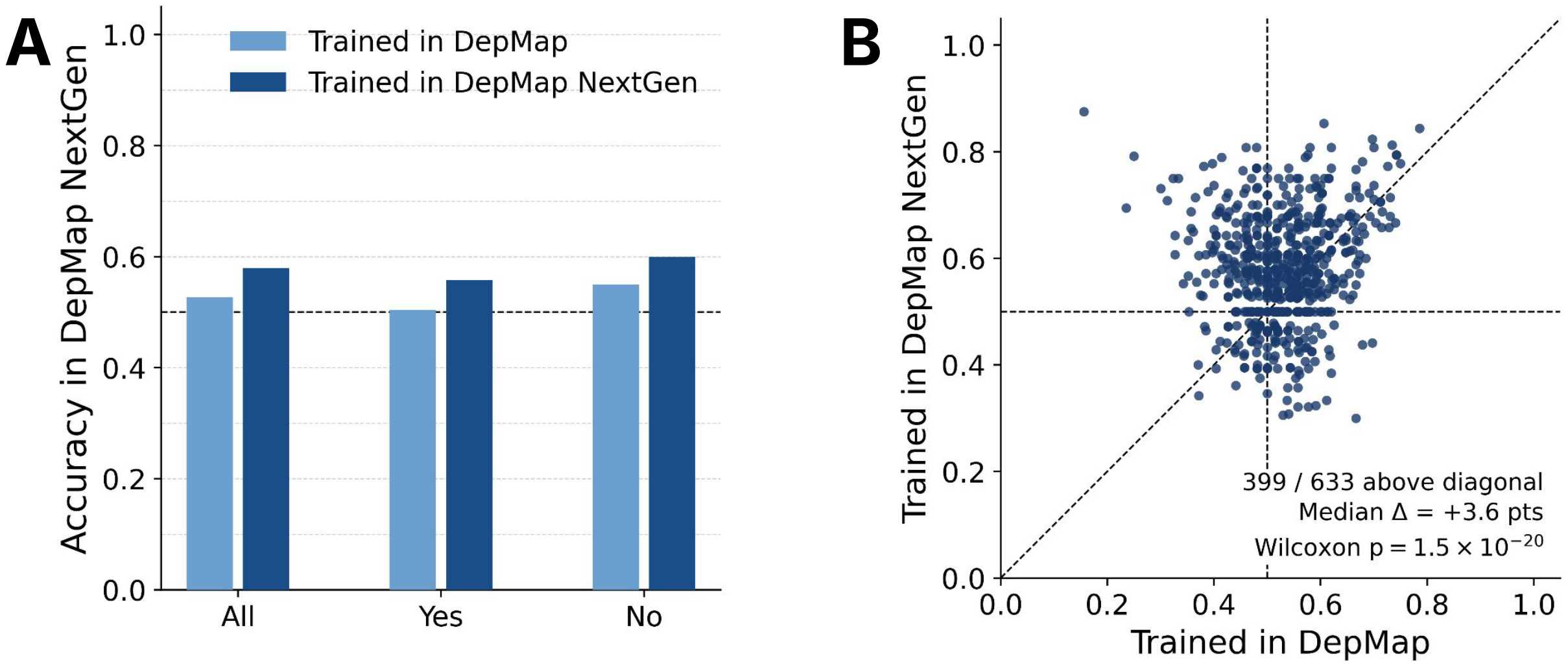}
\caption{\textbf{Transfer of classifiers from cell lines to organoids.} (A) Balanced accuracy in DepMap NextGen organoids is shown for classifiers fitted in DepMap cell lines or in DepMap NextGen organoids, overall and in Yes and No examples. (B) Balanced accuracy is compared for each target shared between the two studies. Statistics are reported as in Supplementary Figure~\ref{sfig:8}.}
\label{sfig:11}
\end{figure}

\begin{figure}[p]
\centering
\includegraphics[page=12,trim=12.0pt 27.0pt 10.0pt 156.0pt,clip,%
  width=\textwidth,height=0.78\textheight,keepaspectratio]{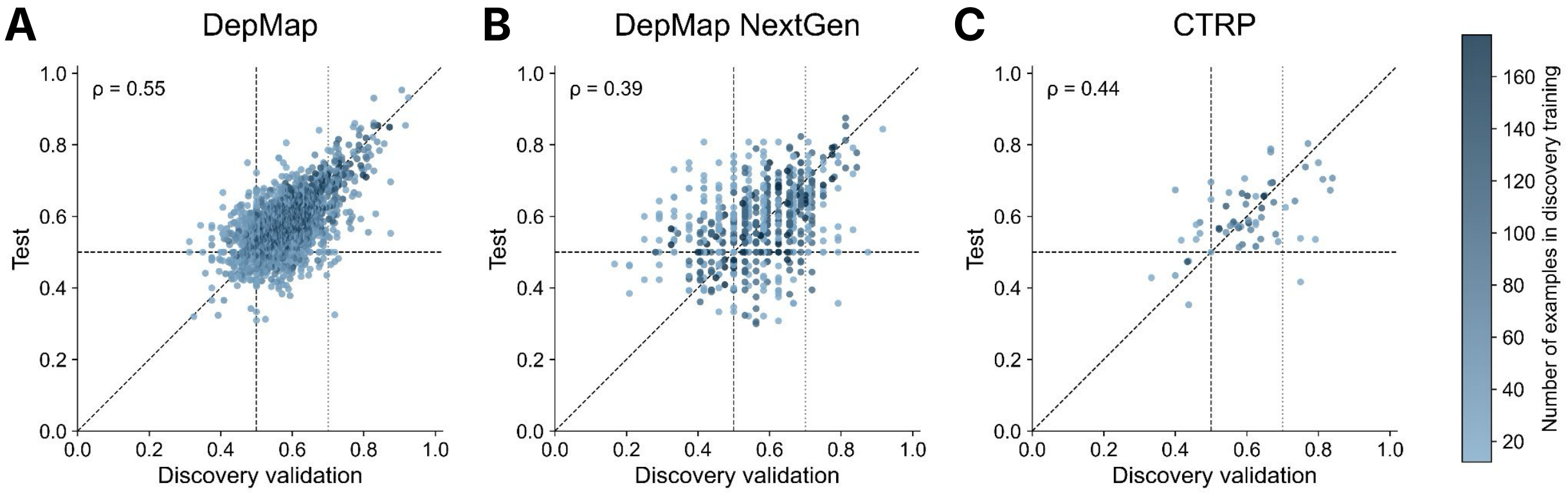}
\caption{\textbf{Discovery validation and test accuracy of discovery models.} (A--C) Balanced accuracy in the discovery validation set (x-axis) is compared with that in the test set (y-axis) in DepMap (A), DepMap NextGen (B) and CTRP/PRISM (C). Points are coloured by discovery training sample size, and $\rho$ denotes the Spearman correlation. The dotted line marks the 70\% selection threshold.}
\label{sfig:12}
\end{figure}

\begin{figure}[p]
\centering
\includegraphics[page=13,trim=11.0pt 29.0pt 10.5pt 157.5pt,clip,%
  width=\textwidth,height=0.78\textheight,keepaspectratio]{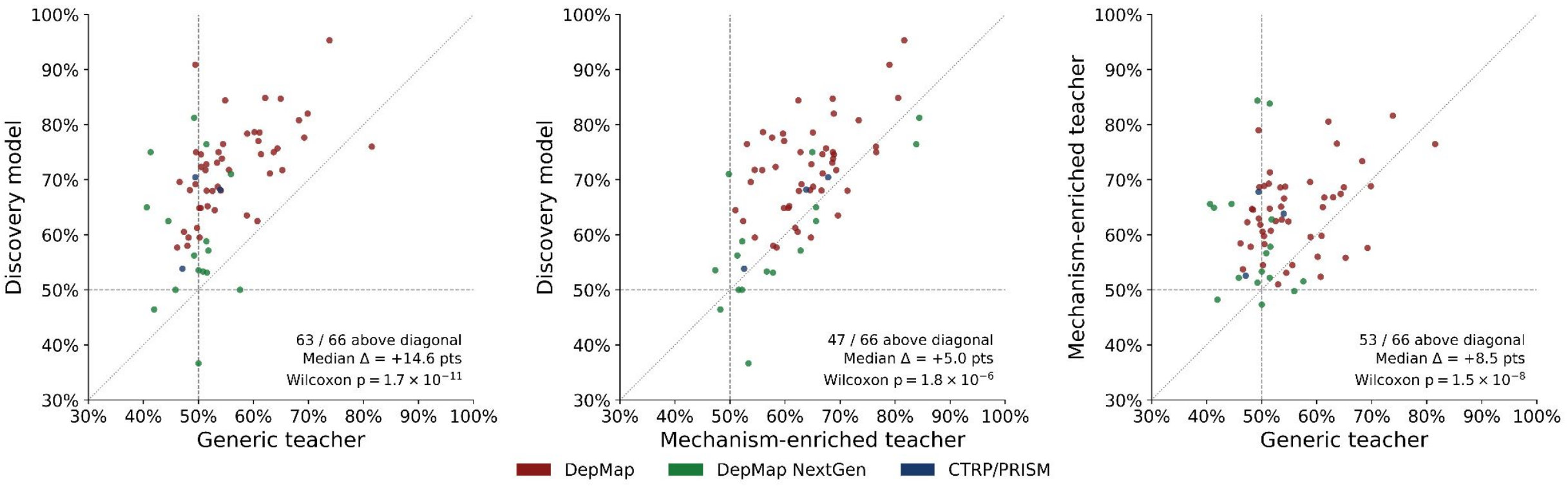}
\caption{\textbf{Mechanism reports improve teacher accuracy across perturbations.} (A) Balanced accuracy in the test set of seen perturbations is compared between the discovery model and the teacher (Qwen3-32B) with generic prompts. (B) The discovery model is compared with the teacher with mechanism-enriched prompts. (C) The teacher with mechanism-enriched prompts is compared with the teacher with generic prompts. Statistics are reported as in Supplementary Figure~\ref{sfig:8}.}
\label{sfig:13}
\end{figure}

\begin{figure}[p]
\centering
\includegraphics[page=14,trim=11.5pt 29.0pt 10.5pt 157.5pt,clip,%
  width=\textwidth,height=0.78\textheight,keepaspectratio]{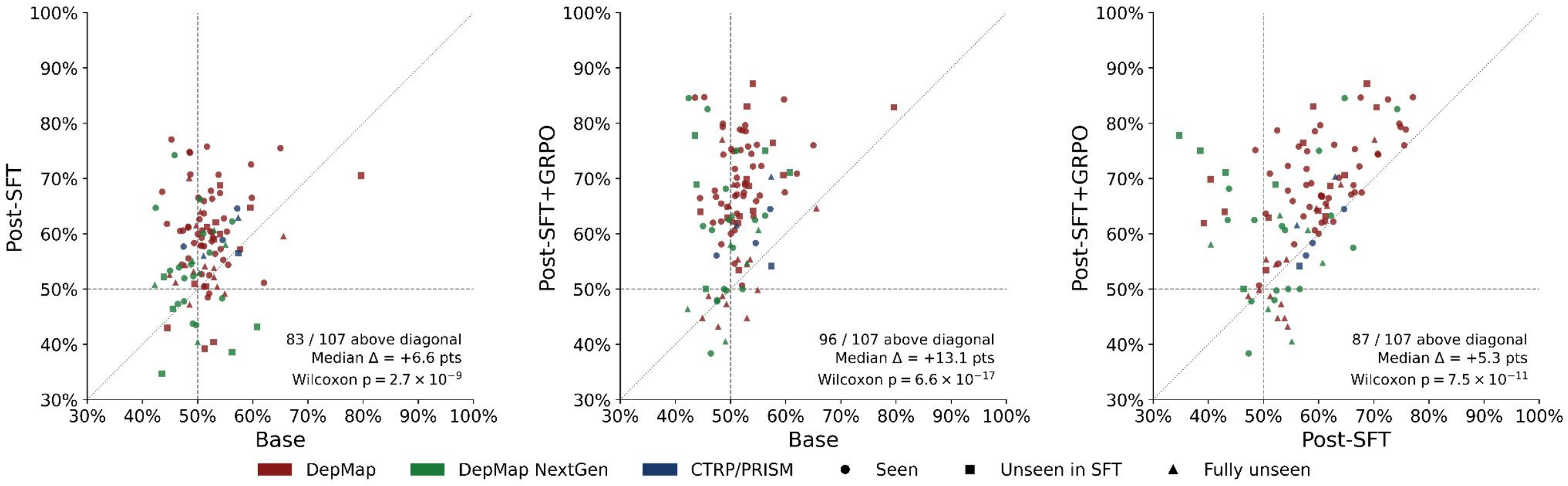}
\caption{\textbf{Post-training improves accuracy across perturbations.} (A) Balanced accuracy in the test set is compared between the post-SFT and base models. (B) The post-SFT+RL model is compared with the base model. (C) The post-SFT+RL model is compared with the post-SFT model. Statistics are reported as in Supplementary Figure~\ref{sfig:8}.}
\label{sfig:14}
\end{figure}

\begin{figure}[p]
\centering
\includegraphics[page=15,trim=11.5pt 25.5pt 9.0pt 86.0pt,clip,%
  width=\textwidth,height=0.78\textheight,keepaspectratio]{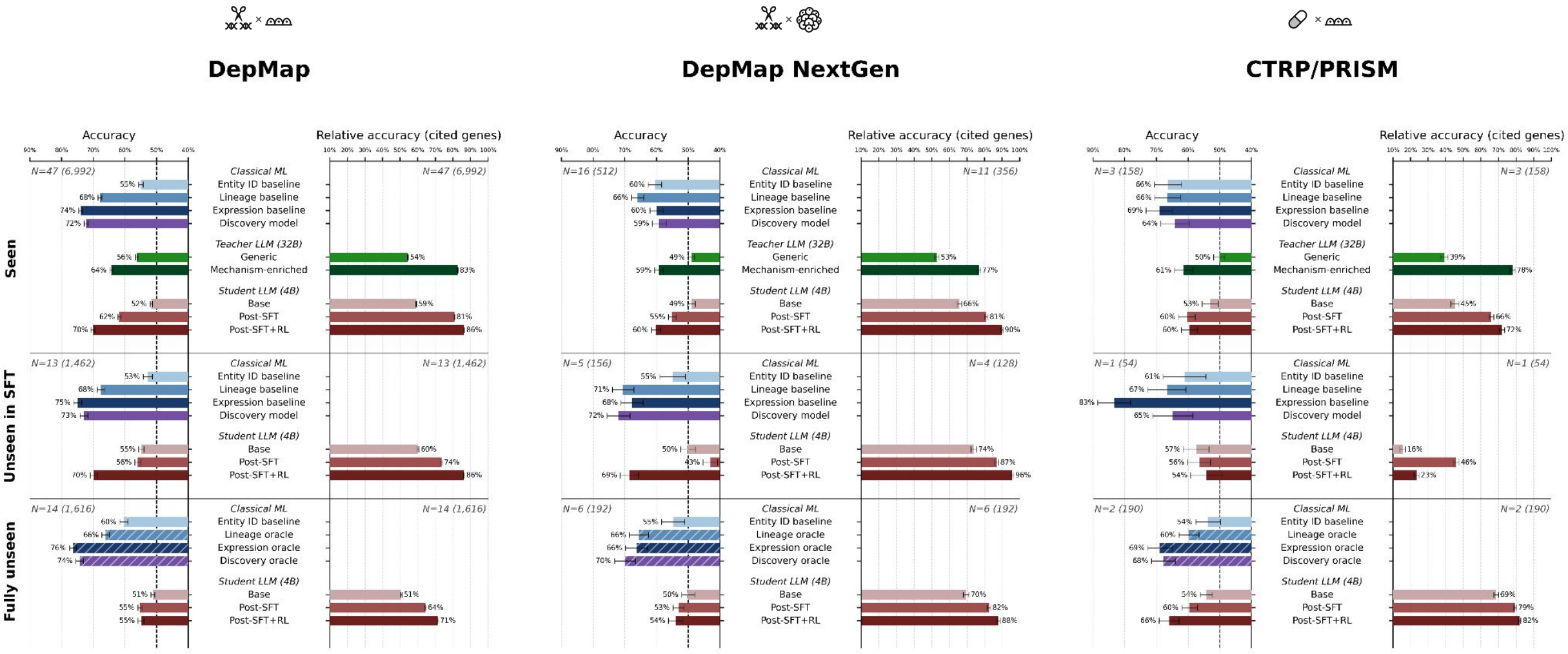}
\caption{\textbf{Results by study.} Balanced accuracy (left) and relative accuracy with cited genes (right) are shown as in Figure~\ref{fig:2}, but separately for DepMap, DepMap NextGen and CTRP/PRISM. The dashed line indicates chance.}
\label{sfig:15}
\end{figure}

\begin{figure}[p]
\centering
\includegraphics[page=16,trim=113.5pt 30.0pt 111.5pt 66.0pt,clip,%
  width=\textwidth,height=0.78\textheight,keepaspectratio]{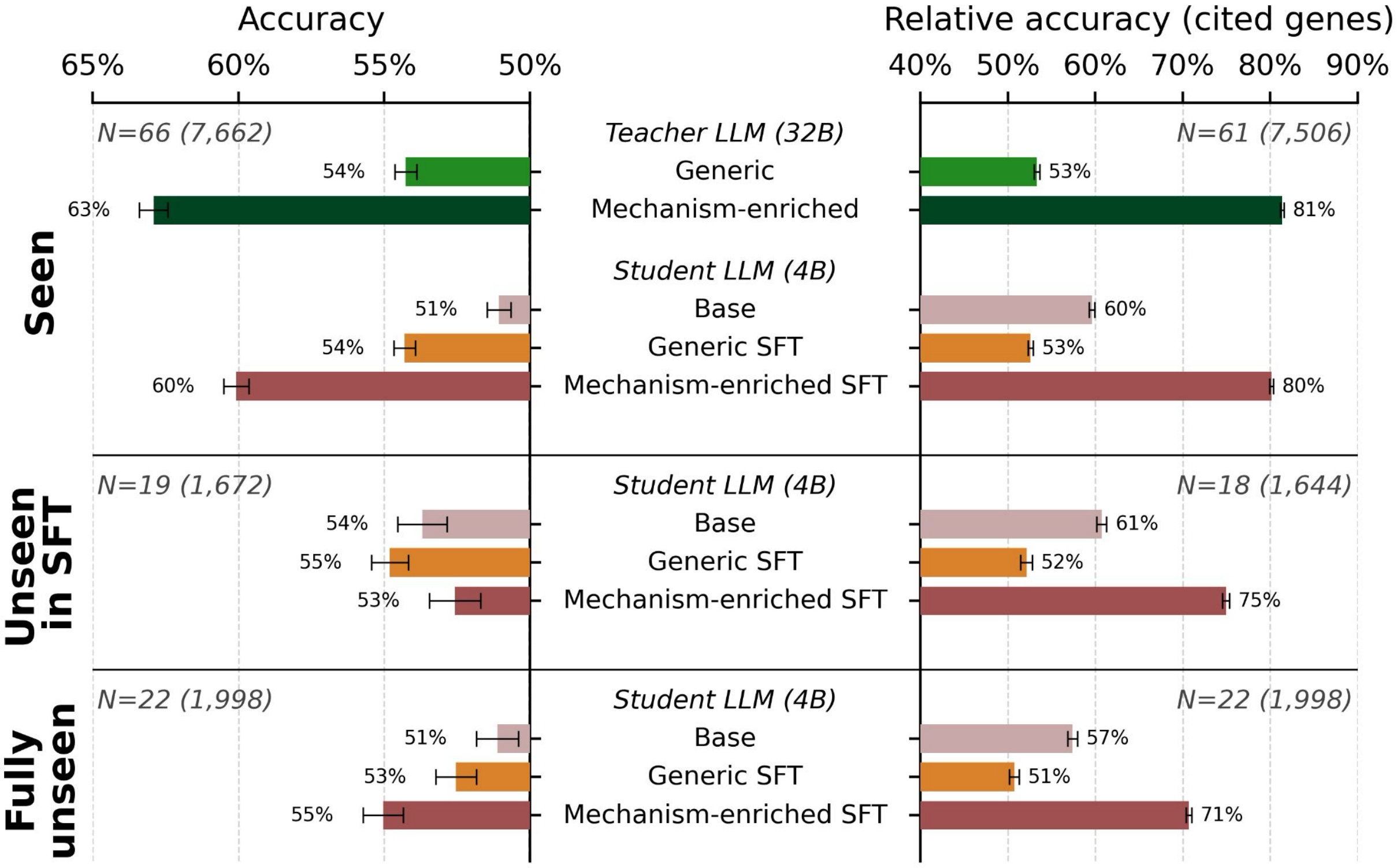}
\caption{\textbf{SFT on completions generated with the generic prompt.} Balanced accuracy (left) and relative accuracy with cited genes (right) are shown as in Figure~\ref{fig:2}, for the Qwen3-4B student after SFT on teacher completions generated with the generic (generic SFT) or mechanism-enriched (mechanism-enriched SFT) system prompt.}
\label{sfig:16}
\end{figure}

\begin{figure}[p]
\centering
\includegraphics[page=17,trim=222.5pt 28.5pt 223.0pt 0.0pt,clip,%
  width=\textwidth,height=0.78\textheight,keepaspectratio]{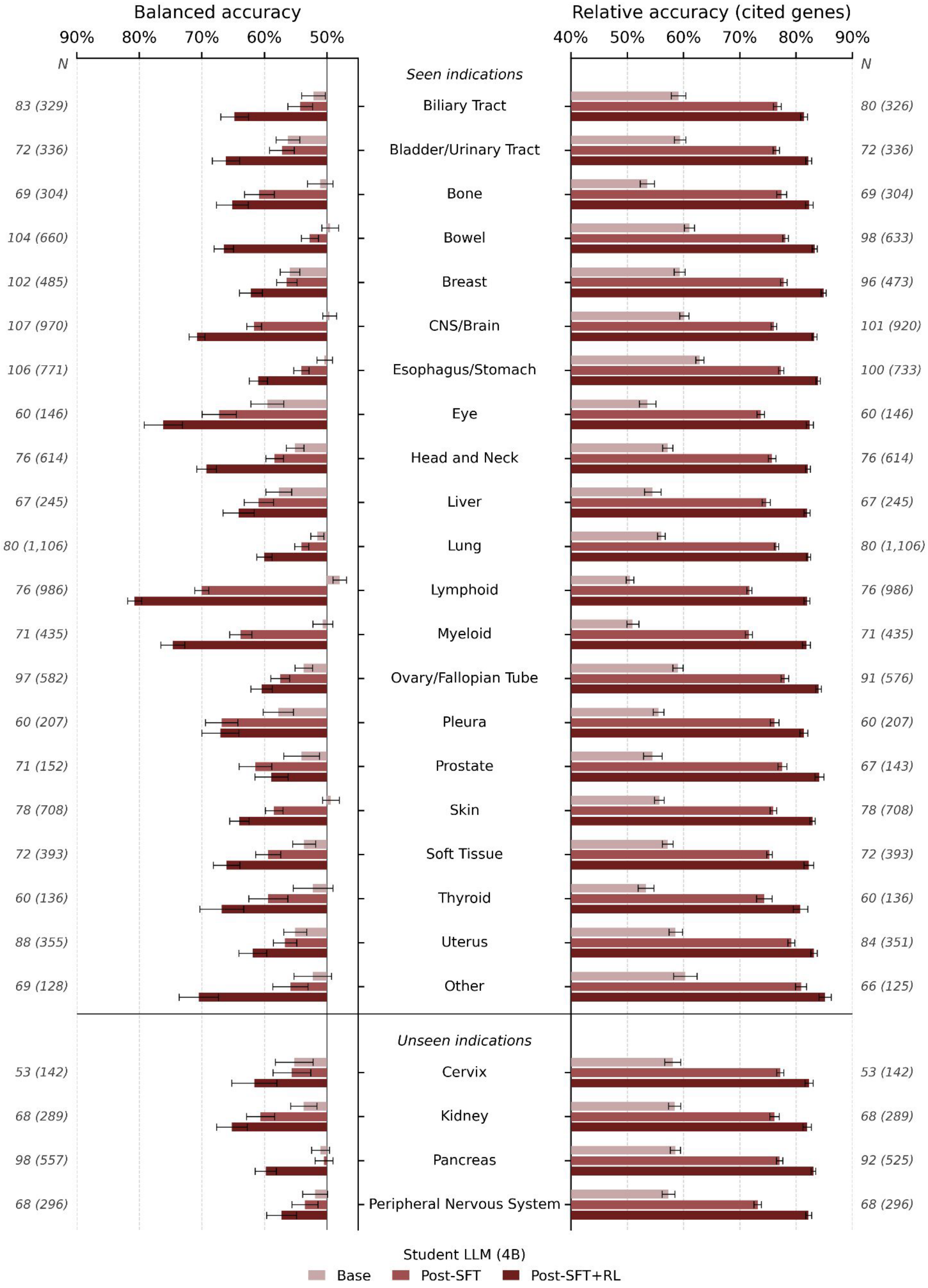}
\caption{\textbf{Results by indication.} Balanced accuracy (left) and relative accuracy with cited genes (right) of the base, post-SFT and post-SFT+RL models are shown as in Figure~\ref{fig:2}, but for each indication seen in training (top) or held out from training (bottom) in place of perturbation groups.}
\label{sfig:17}
\end{figure}

\begin{figure}[p]
\centering
\includegraphics[page=18,trim=45.5pt 27.0pt 44.5pt 1.0pt,clip,%
  width=\textwidth,height=0.78\textheight,keepaspectratio]{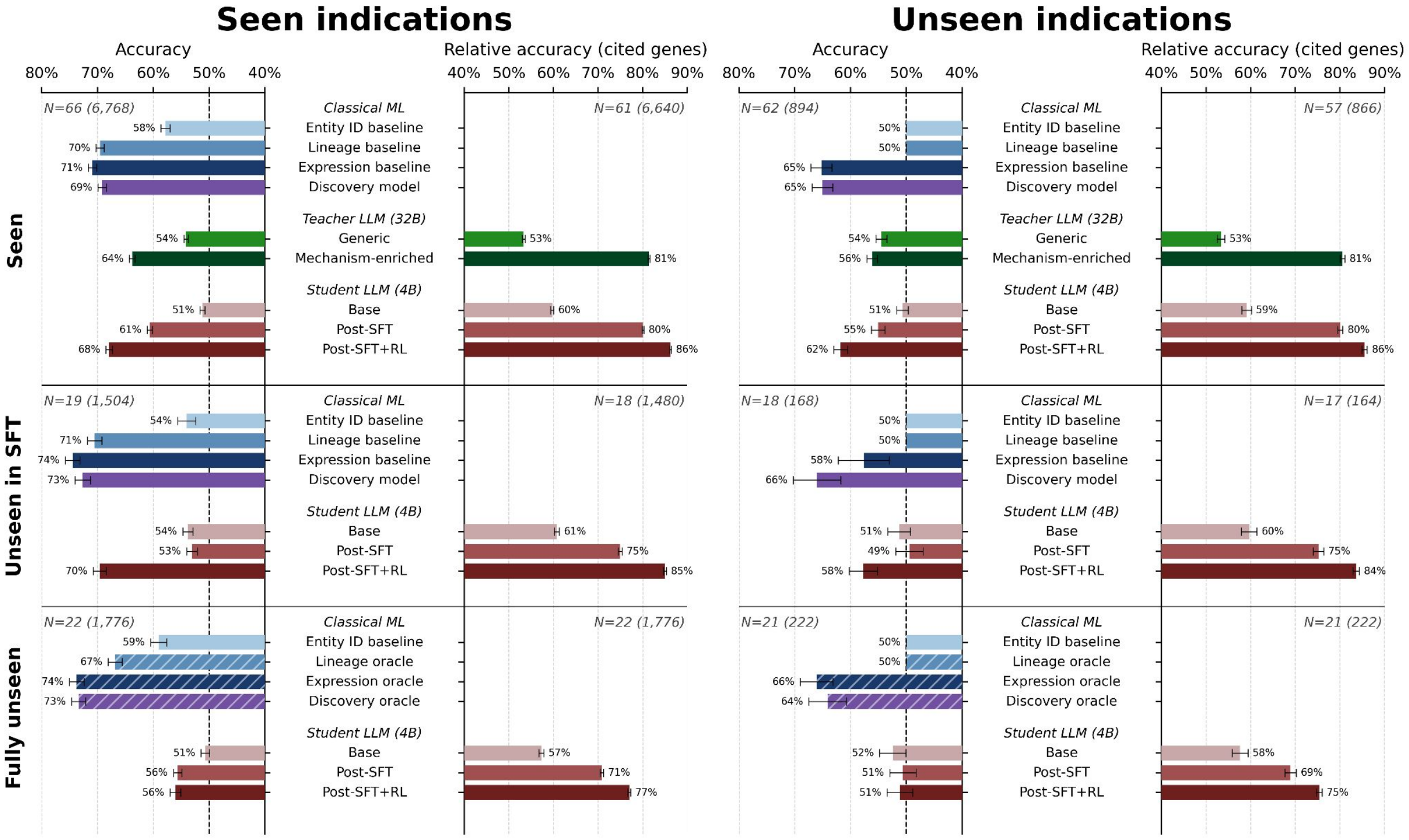}
\caption{\textbf{Results in seen and held-out indications.} Balanced accuracy (left) and relative accuracy with cited genes (right) are shown as in Figure~\ref{fig:2}, but separately for disease models from indications seen in training (left block) and from the four held-out indications (right block). The dashed line indicates chance.}
\label{sfig:18}
\end{figure}

\begin{figure}[p]
\centering
\includegraphics[page=19,trim=160.0pt 27.5pt 159.5pt 125.5pt,clip,%
  width=\textwidth,height=0.78\textheight,keepaspectratio]{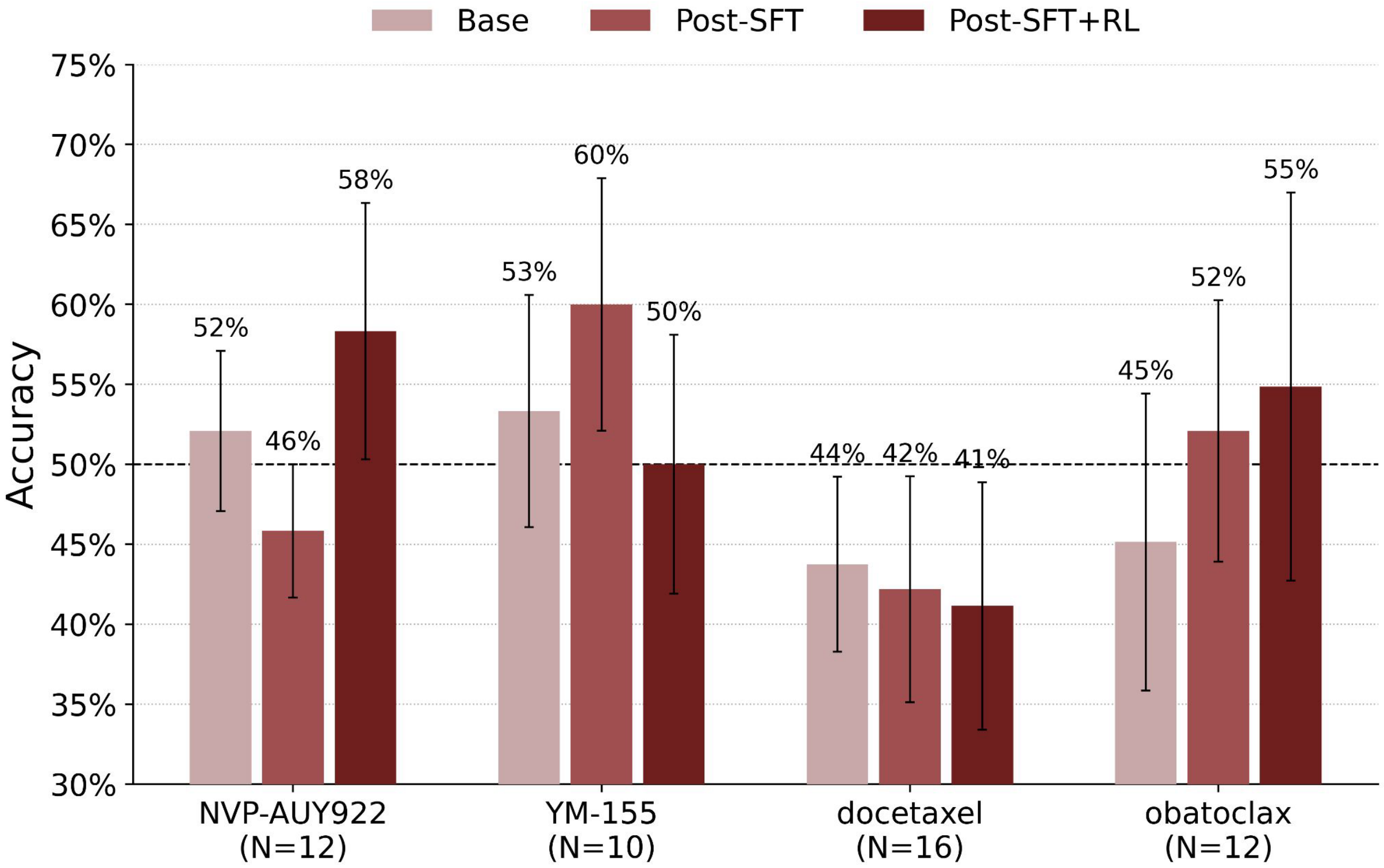}
\caption{\textbf{External validation in GDSC.} Balanced accuracy of the base, post-SFT and post-SFT+RL models is shown for the four selective drugs in GDSC, a study not used for training. N indicates the number of questions. Error bars are as in Figure~\ref{fig:2}, here computed across the disease models of each drug. The dashed line indicates chance.}
\label{sfig:19}
\end{figure}

\begin{figure}[p]
\centering
\includegraphics[page=20,trim=112.0pt 35.0pt 111.5pt 74.0pt,clip,%
  width=\textwidth,height=0.78\textheight,keepaspectratio]{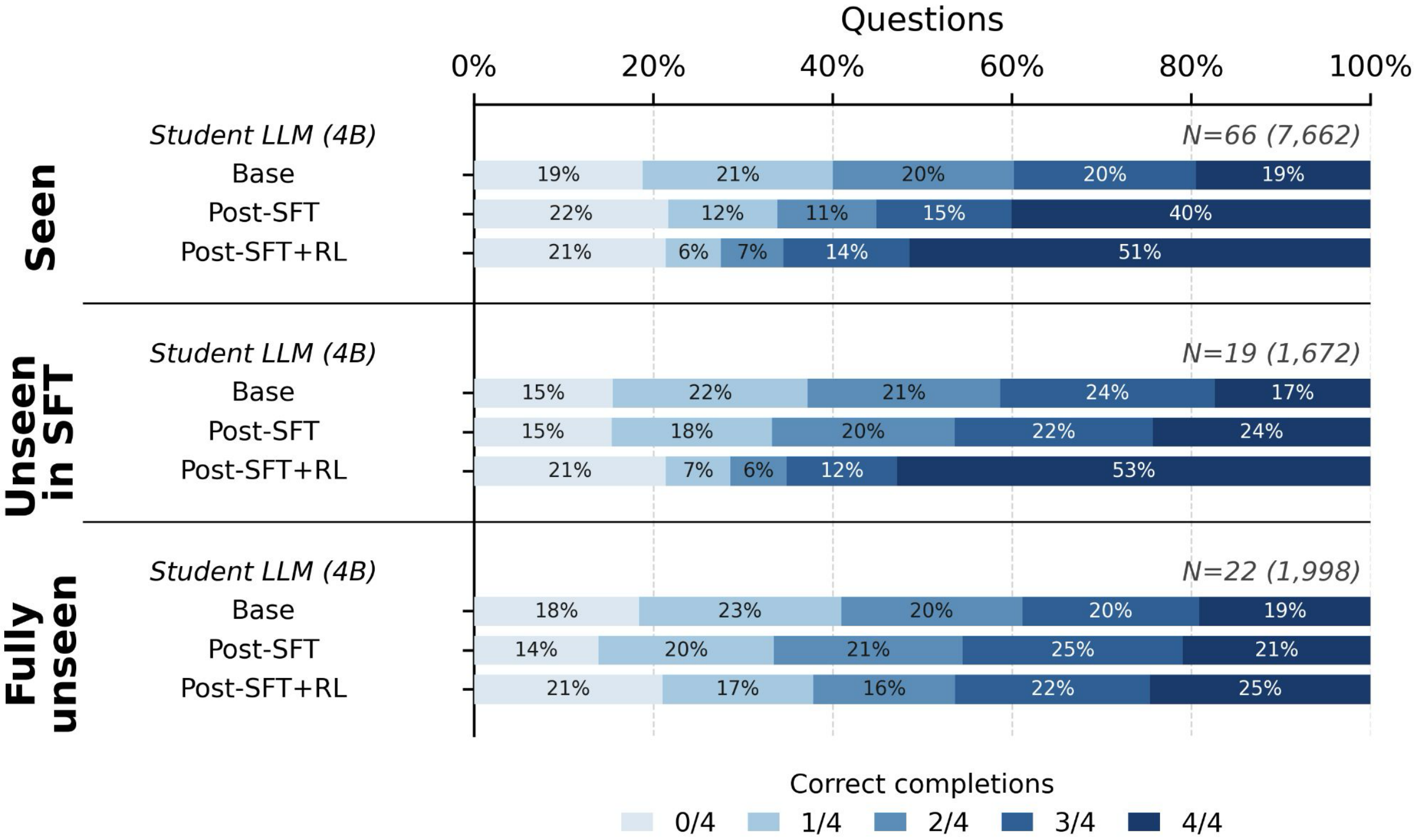}
\caption{\textbf{Self-consistency.} Bars show the distribution of the number of correct completions out of four per test question for the base, post-SFT and post-SFT+RL models, by perturbation group.}
\label{sfig:20}
\end{figure}

\begin{figure}[p]
\centering
\includegraphics[page=21,trim=0.0pt 28.0pt 0.0pt 117.5pt,clip,%
  width=\textwidth,height=0.78\textheight,keepaspectratio]{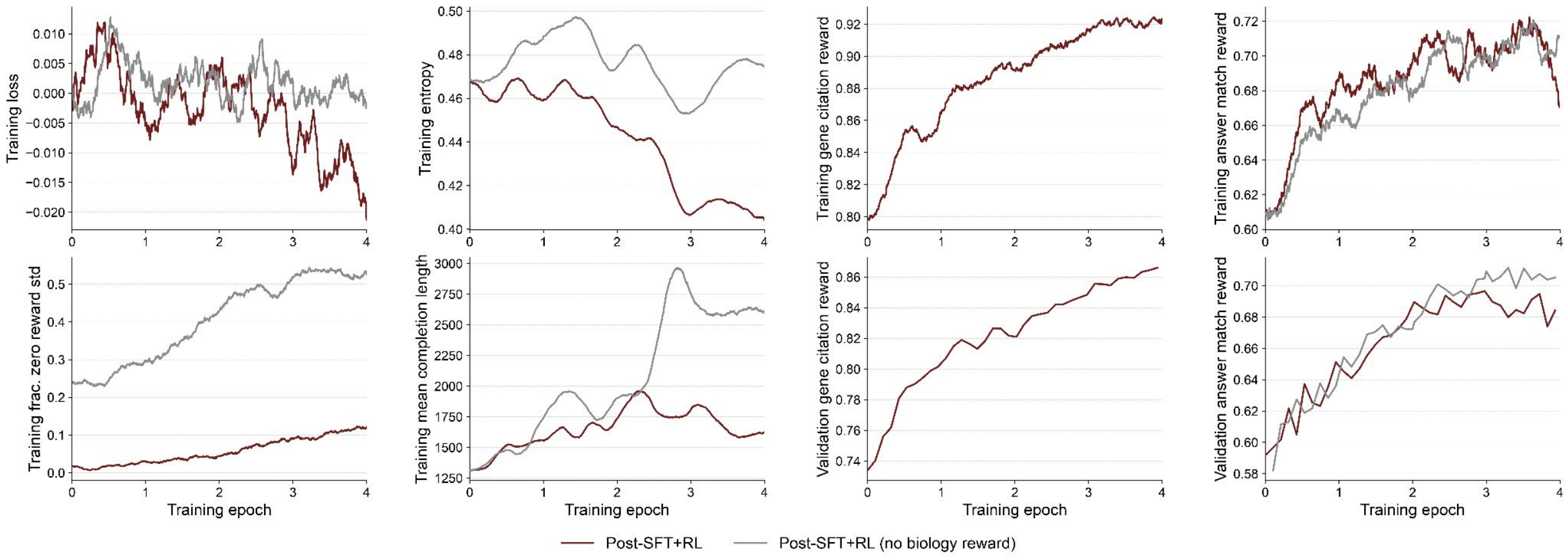}
\caption{\textbf{GRPO training traces with and without the relative accuracy reward.} Loss, entropy and rewards in the training set (top), and the fraction of groups with zero reward variance, completion length and rewards in the validation set (bottom), are shown over the first four epochs. Gene citation and answer match rewards correspond to the relative accuracy and accuracy rewards, respectively.}
\label{sfig:21}
\end{figure}

\begin{figure}[p]
\centering
\includegraphics[page=22,trim=125.5pt 29.5pt 124.0pt 43.5pt,clip,%
  width=\textwidth,height=0.78\textheight,keepaspectratio]{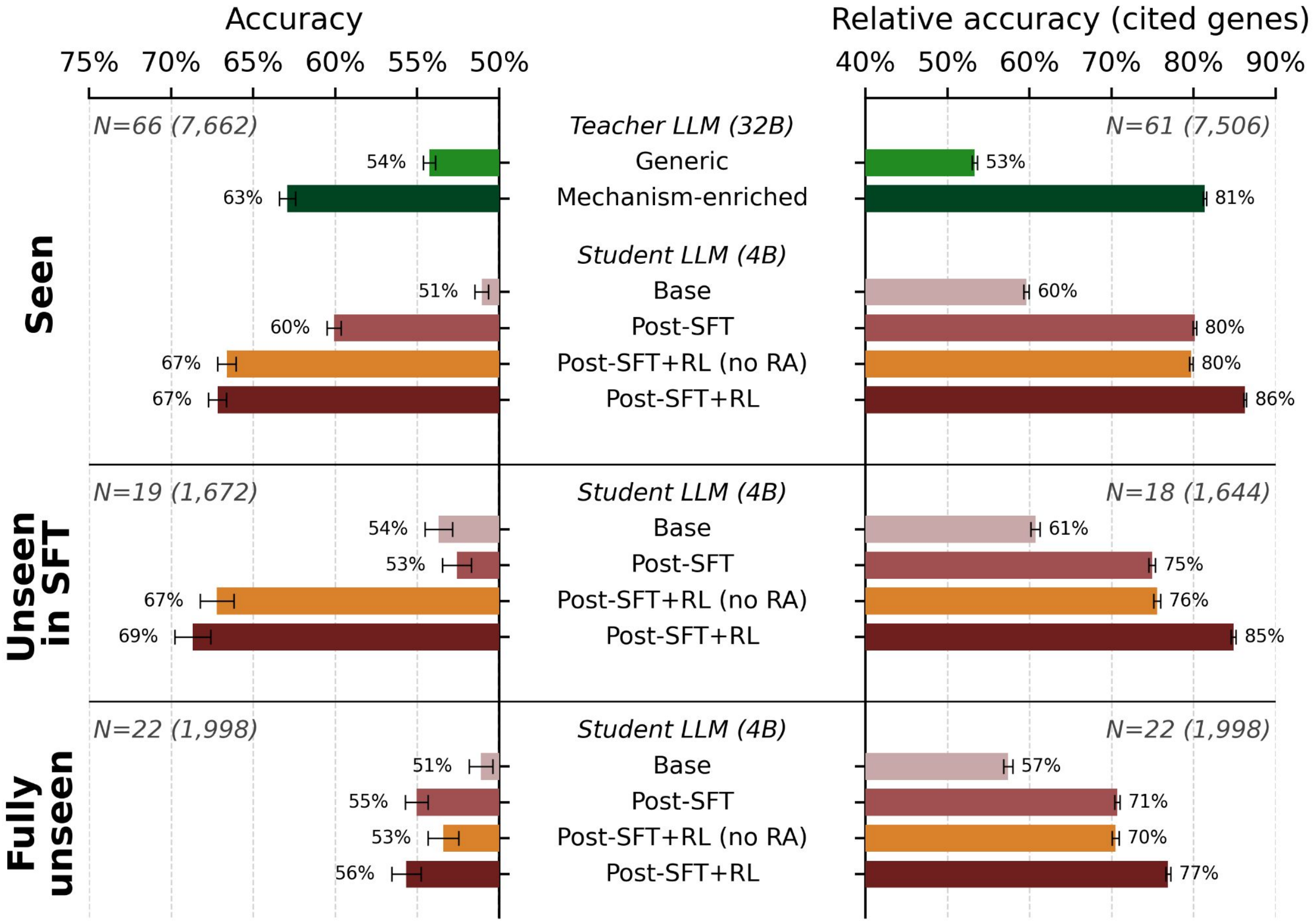}
\caption{\textbf{RL without the relative accuracy reward.} Balanced accuracy (left) and relative accuracy with cited genes (right) are shown as in Figure~\ref{fig:2}, for the post-SFT+RL model trained with or without (no RA) the relative accuracy reward.}
\label{sfig:22}
\end{figure}

\begin{figure}[p]
\centering
\includegraphics[page=23,trim=0.0pt 29.5pt 0.0pt 150.0pt,clip,%
  width=\textwidth,height=0.78\textheight,keepaspectratio]{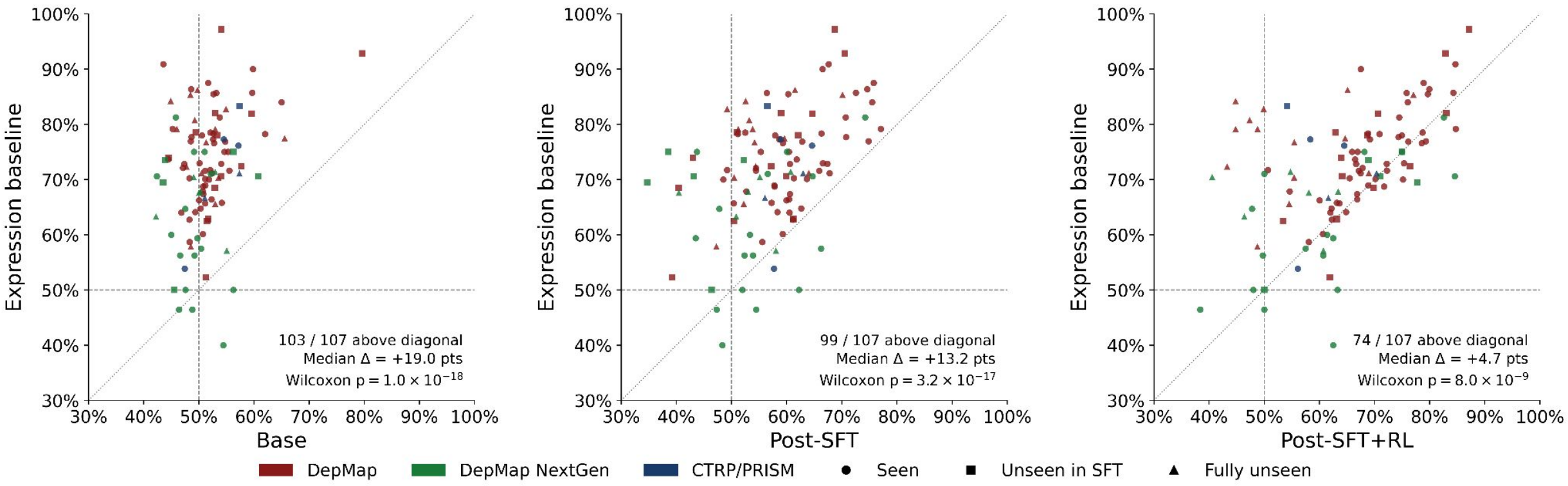}
\caption{\textbf{Language models compared with the expression baseline across perturbations.} (A) Balanced accuracy in the test set of the expression baseline (oracle for fully unseen perturbations) is compared with that of the base model. (B) The expression baseline is compared with the post-SFT model. (C) The expression baseline is compared with the post-SFT+RL model. Statistics are reported as in Supplementary Figure~\ref{sfig:8}.}
\label{sfig:23}
\end{figure}

\begin{figure}[p]
\centering
\includegraphics[page=24,trim=0.0pt 29.5pt 0.0pt 135.0pt,clip,%
  width=\textwidth,height=0.78\textheight,keepaspectratio]{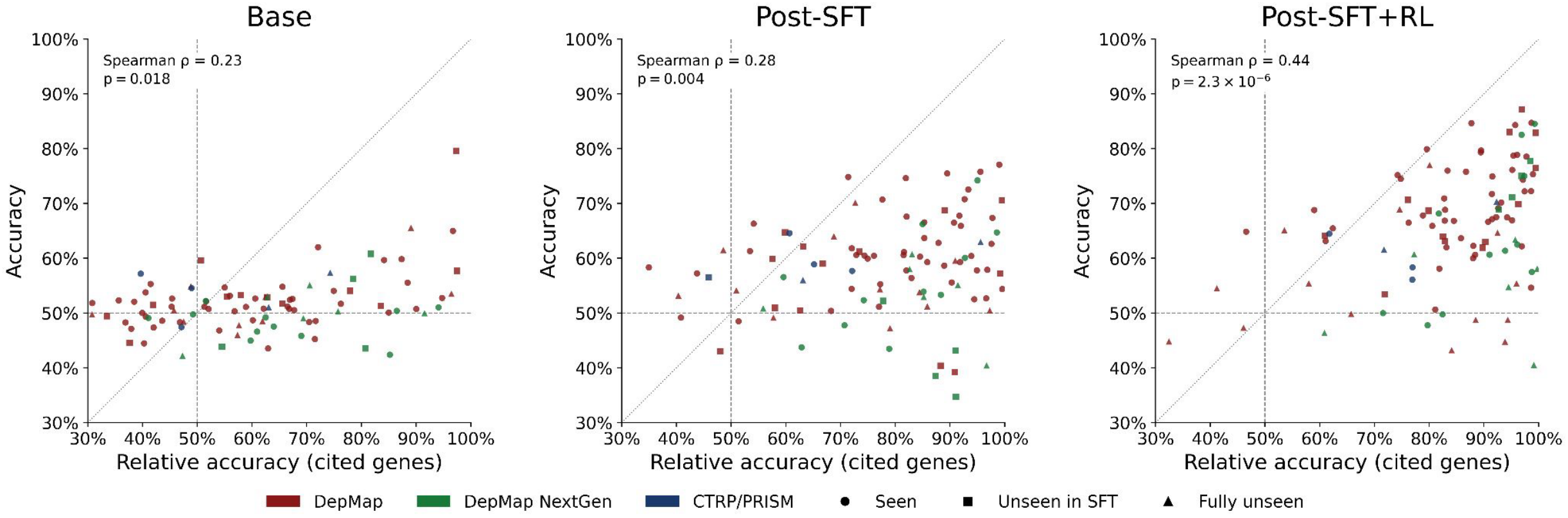}
\caption{\textbf{Accuracy and relative accuracy with cited genes across perturbations.} (A) Balanced accuracy is compared with relative accuracy with cited genes for the base model. (B) The same comparison is shown for the post-SFT model. (C) The same comparison is shown for the post-SFT+RL model. $\rho$ and p are from two-sided Spearman correlation tests.}
\label{sfig:24}
\end{figure}

\begin{figure}[p]
\centering
\includegraphics[page=25,trim=186.0pt 26.0pt 178.5pt 60.0pt,clip,%
  width=\textwidth,height=0.78\textheight,keepaspectratio]{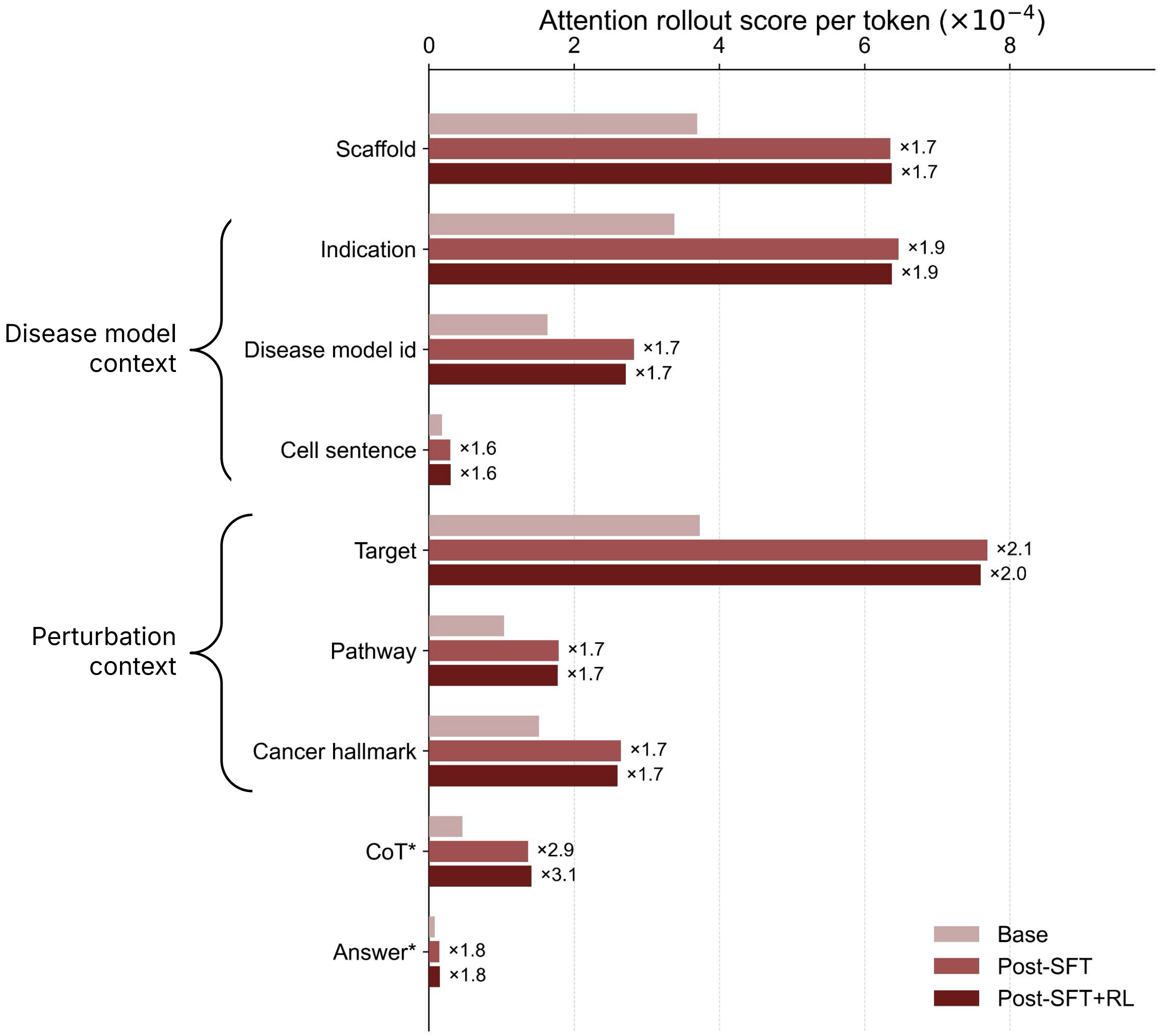}
\caption{\textbf{Attention rollout across prompt segments.} Bars show the mean attention rollout score per token of each prompt segment for the prediction of the answer, computed on 100 test questions. Numbers indicate fold changes relative to the base model. CoT and answer (*) are generated by each model and are therefore not directly comparable across models.}
\label{sfig:25}
\end{figure}

\begin{figure}[p]
\centering
\includegraphics[page=26,trim=221.5pt 29.5pt 222.0pt 98.5pt,clip,%
  width=\textwidth,height=0.78\textheight,keepaspectratio]{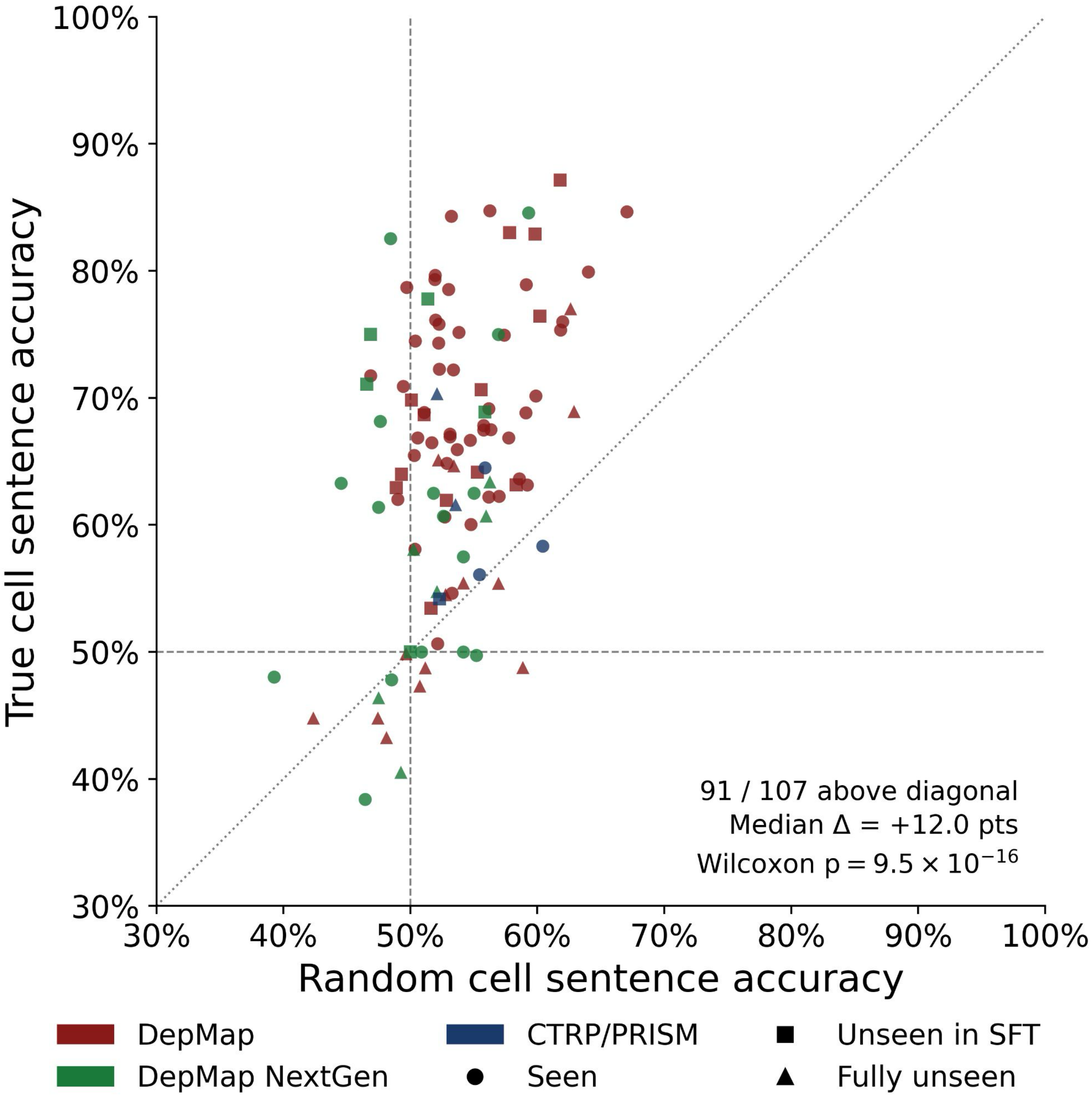}
\caption{\textbf{Random cell sentences across perturbations.} Balanced accuracy in the test set of the post-SFT+RL model with the true cell sentence (y-axis) is compared with that obtained with a random cell sentence (x-axis). Statistics are reported as in Supplementary Figure~\ref{sfig:8}.}
\label{sfig:26}
\end{figure}

\begin{figure}[p]
\centering
\includegraphics[page=27,trim=133.5pt 26.0pt 130.0pt 57.0pt,clip,%
  width=\textwidth,height=0.78\textheight,keepaspectratio]{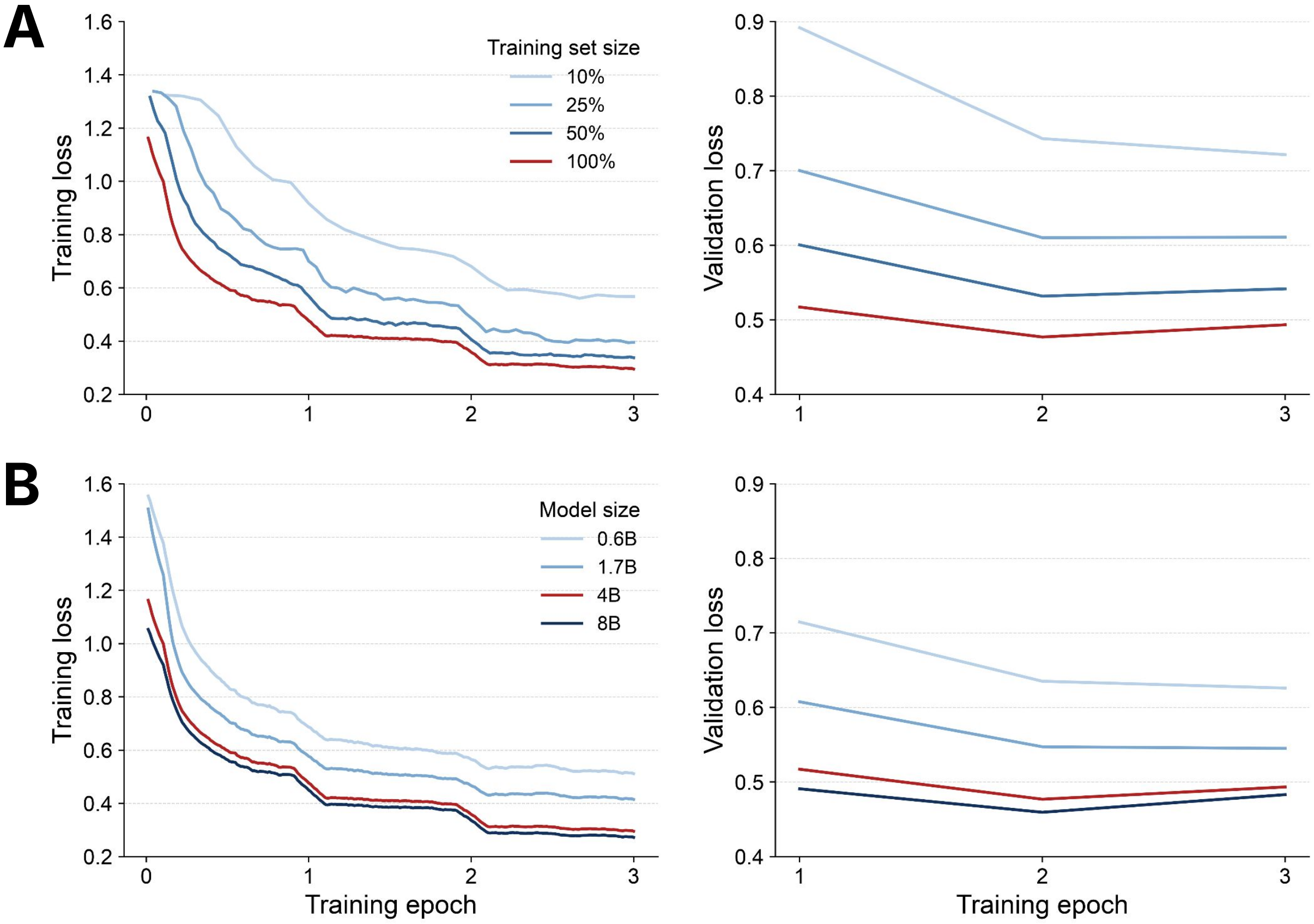}
\caption{\textbf{SFT loss curves.} (A) Training and validation loss of Qwen3-4B are shown against training epoch for increasing SFT dataset sizes. (B) Training and validation loss of Qwen3 models are shown against training epoch for increasing numbers of parameters.}
\label{sfig:27}
\end{figure}

\clearpage
\section{Supplementary Tables}

The supplementary tables are reproduced on the following pages.



\section*{Supplementary material}

**Supplementary Table 1. Sensitivity analysis of IC50 thresholds for drug response labels.** Agreement between binary labels derived from GDSC and CTRP is evaluated for up to 36,816 cell line × drug pairs tested in both studies, covering 275 drugs, 389 cell lines and 21 indications. For each pair of Yes and No thresholds, pairs with an IC50 between the two thresholds are excluded, and the numbers of Yes and No pairs are reported for each study. Balanced accuracy measures the agreement between binary labels in the two studies, and AUC measures how well continuous IC50 values in GDSC discriminate Yes from No labels in CTRP. Both metrics are reported for all pairs pooled and as the mean across drugs. Mean metrics across drugs are computed for the drugs with both Yes and No labels in both studies (N Drugs Used). The selected thresholds (Yes below 0.1 µM and No above 1.0 µM, in bold) give the best balance between label agreement and data retention.

| Yes Thr (µM) | No Thr (µM) | N Pairs | N Yes (GDSC) | N No (GDSC) | N Yes (CTRP) | N No (CTRP) | N Drugs Used | Balanced Accuracy (pooled) | AUC (pooled) | Balanced Accuracy (mean/drug) | AUC (mean/drug) |
|---|---|---|---|---|---|---|---|---|---|---|---|
| 0.1 | 0.1 | 3,246 | 474 (14.6%) | 2,772 (85.4%) | 368 (11.3%) | 2,878 (88.7%) | 37 | 0.807 | 0.945 | 0.762 | 0.786 |
| 1 | 1 | 3,246 | 1,070 (33.0%) | 2,176 (67.0%) | 867 (26.7%) | 2,379 (73.3%) | 62 | 0.792 | 0.894 | 0.699 | 0.735 |
| 0.01 | 0.1 | 2,818 | 102 (3.6%) | 2,716 (96.4%) | 79 (2.8%) | 2,739 (97.2%) | 16 | 0.836 | 0.974 | 0.772 | 0.816 |
| **0.1** | **1** | **2,396** | **366 (15.3%)** | **2,030 (84.7%)** | **319 (13.3%)** | **2,077 (86.7%)** | **27** | **0.908** | **0.974** | **0.852** | **0.881** |
| 0.01 | 1 | 2,100 | 84 (4.0%) | 2,016 (96.0%) | 72 (3.4%) | 2,028 (96.6%) | 9 | 0.91 | 0.988 | 0.866 | 0.844 |
| 1 | 10 | 1,582 | 790 (49.9%) | 792 (50.1%) | 736 (46.5%) | 846 (53.5%) | 43 | 0.925 | 0.945 | 0.813 | 0.801 |
| 0.1 | 10 | 1,084 | 321 (29.6%) | 763 (70.4%) | 305 (28.1%) | 779 (71.9%) | 19 | 0.968 | 0.986 | 0.925 | 0.928 |
| 0.01 | 10 | 836 | 76 (9.1%) | 760 (90.9%) | 69 (8.3%) | 767 (91.7%) | 6 | 0.954 | 0.995 | 0.958 | 0.894 |

**Supplementary Table 2. Selected perturbations, predictive genes and mechanism reports.** (A) Gene targets selected in DepMap. (B) Gene targets selected in DepMap NextGen. (C) Drugs selected in CTRP/PRISM. All perturbations are selective, with an adjusted prevalence between 5% and 95% estimated from the fixed-effects model, and have a balanced accuracy above 70% in the discovery validation set. The balanced accuracy of the discovery model, a logistic LASSO regression using gene presence in the 500-gene cell sentence fitted in the discovery training set, is reported in the discovery validation and test sets. Predictive genes are the genes with non-zero coefficients in the discovery model. Mechanism reports were generated by Claude Sonnet 5 and group predictive genes into mechanisms associated with sensitivity (+) or resistance (−). Cancer hallmarks and top-level Reactome pathways are reported for gene targets, and the mechanism of action, targets and clinical phase are reported for drugs. Rows are sorted by perturbation group and by balanced accuracy in discovery validation.

**A. DepMap**

| Split | Target | Cancer Hallmark | Reactome Pathway | Adjusted Yes Rate | Validation Discovery Balanced Accuracy | Test Balanced Accuracy | Predictive genes | Mechanism |
|---|---|---|---|---|---|---|---|---|
| Seen | ARHGAP29 | Mitotic Spindle | Signal Transduction | 0.0863 | 0.8594 | 0.6351 | ACOT9, AGRN, ARHGAP29, BAIAP2, C1R, CCN2, CTNND1, DPP7, DST, EMP1, GAGE2E, IGFBP3, IL18, JAG1, LAMA3, MLPH, PIEZO1, PLAUR, RRAS2, SCRN1, THY1, VWA1 | 1. Core target autoregulation (+): ARHGAP29 itself is selected, reflecting that the samples most dependent on ARHGAP29 also show the signature used to train the classifier — a self-reinforcing signal directly tied to the RHOA/RAC1/CDC42 GTPase cycles and Mitotic Spindle hallmark that define the perturbation's own annotated biology.<br><br>2. Rho-family GTPase cycle machinery (+): BAIAP2 and RRAS2 and JAG1 share GTPase-cycle pathway membership with ARHGAP29 (BAIAP2 in the CDC42/RAC1 GTPase cycles driving WASP/WAVE-mediated actin remodeling; JAG1 in the RAC1 GTPase cycle; RRAS2 linked to the RND1 GTPase cycle). Since ARHGAP29 is a RhoGAP that tunes RHOA activity relative to CDC42/RAC1 signaling at the cell cortex, co-selection of these Rho-pathway components is mechanistically coherent with cells whose viability depends on balanced small-GTPase/cytoskeletal signaling.<br><br>3. Adherens-junction/p120-catenin axis (+): CTNND1 (p120-catenin) is a classic binding partner that recruits RhoGAP/RhoGEF activity (including ARHGAP29-type regulators) to cadherin-based junctions to locally inactivate RHOA and stabilize adherens junctions. Its selection as a Yes-associated gene fits directly with ARHGAP29's known junctional RHOA-regulatory role.<br><br>4. Epithelial-identity / EMT-hemidesmosome program (+): LAMA3, THY1, DST, CCN2, IGFBP3, PLAUR, AGRN, and EMP1 are all epithelial-lineage or EMT/hypoxia-hallmark genes (apical junction, apical surface, hemidesmosome assembly, basement-membrane/ECM components, KRAS-signaling-associated EMT markers). ARHGAP29 dependency is seen almost exclusively in epithelial carcinoma lines (cholangiocarcinoma, gallbladder, ovarian, hepatocellular, lung adenocarcinoma) that retain cytokeratin/EpCAM-driven epithelial-junctional architecture; this cluster of epithelial-structural and EMT-program genes is consistent with that same epithelial identity axis underlying ARHGAP29 essentiality.<br><br>5. Non-epithelial hematopoietic/neural-crest lineage identity (-): C1R and DPP7 are immune/hematopoietic-lineage genes (complement activation, neutrophil degranulation) typical of the lymphoid lines (JURKAT, SUP-T1, KML-1) in the No set, which lack the epithelial-junctional context in which ARHGAP29 operates. MLPH is a MITF-driven melanocytic/pigmentation gene marking a non-epithelial, neural-crest-related lineage (consistent with the non-epithelial No-set lines). PIEZO1, a mechanosensitive channel more associated with endothelial/neuronal shear-stress response than epithelial-junction biology, fits the same non-epithelial, non-junctional identity pattern among the Rho-GTPase-independent, dependency-negative samples. |

| | | | | | | | | |
|---|---|---|---|---|---|---|---|---|
| Seen | ATP6V0E1 | Oxidative Phosphorylation | Cellular responses to stimuli, Developmental Biology, Immune System, Signal Transduction, Transport of small molecules | 0.0881 | 0.7222 | 0.5769 | CNN3, CSTA, DSP, EFNA1, HMOX1, IFI30, IRF6, NBEAL2, NDRG1, PFN2, PLK2, RAC2, RHPN2, RTL8C, SEPTIN5, SRC, STAT6, TAP1, TIMP2, TUBB3, TUSC3 | 1. Squamous/epithelial terminal-differentiation program (+): CSTA (cystatin A, cornified envelope formation) and DSP (desmoplakin, desmosome assembly, cornified envelope) mark classic squamous/epithelial differentiation seen in the high-probability "Yes" lines (which are dominated by KRT5/6/14/17, S100A, SPRR, cornified-envelope transcripts). IRF6 is a master regulator of epithelial/periderm differentiation and keratinocyte cornification, reinforcing the same squamous-identity axis that associates with dependency on this vacuolar-ATPase subunit, consistent with reports that V-ATPase activity supports terminal keratinocyte/squamous differentiation and acidic organelle function in these cells.<br><br>2. Lysosomal/endosomal trafficking and antigen-processing machinery mechanistically tied to V-ATPase-dependent acidification (+): IFI30 (GILT) is a lysosomal thiol reductase whose activity in MHC class II antigen processing absolutely requires the acidic lysosomal lumen generated by V-ATPase complexes (of which ATP6V0E1 is a subunit), making this one of the most direct mechanistic links. TAP1 participates in ER-phagosome antigen loading, a pathway that intersects with endolysosomal/phagosomal acidification and vesicular transport. NBEAL2 regulates granule/vesicle biogenesis (BEACH-domain trafficking protein), paralleling the vesicular maturation role of V-ATPase. RAC2 directly shares the "ROS and RNS production in phagocytes" Reactome pathway with the target, and RAC2-driven NADPH oxidase activity in phagosomes is coupled to vacuolar acidification. SRC is a well-documented regulator of V-ATPase assembly/trafficking (Src-mediated phosphorylation of V-ATPase subunits controls pump assembly in osteoclasts and other cells), giving a credible kinase-level link to the target's own complex.<br><br>3. Hypoxia/iron-redox stress-response program (+): HMOX1 (heme oxygenase-1) governs heme/iron catabolism, a process functionally linked to endosomal iron release that depends on V-ATPase-driven acidification of transferrin-containing endosomes (the target's own annotated "Transferrin endocytosis and recycling" / "Iron uptake and transport" pathways). NDRG1 is a hypoxia/p53-responsive gene implicated in vesicular/endosomal iron trafficking. EFNA1 is annotated to the Hypoxia hallmark and participates in Eph-ephrin cell-repulsion signaling important for epithelial boundary maintenance, linking it to both the hypoxia-stress and epithelial-identity axes supporting dependency.<br><br>4. Rho-GTPase membrane/cytoskeletal effector signaling (+): RHPN2 acts as a rhotekin/rhophilin-family Rho effector (RHOA/RHOB GTPase cycle), representing a cytoskeletal-signaling input that can influence vesicle/membrane dynamics compatible with V-ATPase-dependent trafficking processes.<br><br>5. Th2/cytokine-driven immune signaling (+): STAT6 mediates IL-4/IL-13 signaling and is part of the broader immune/interferon-responsive transcriptional network seen alongside IFI30 and TAP1 in the Yes samples, suggesting an immune-activation state that co-occurs with V-ATPase dependency in these epithelial/carcinoma lines.<br><br>6. Mesenchymal/stromal cytoskeletal identity (-): CNN3 (calponin 3, myogenesis hallmark) and PFN2 (profilin 2, EMT hallmark, actin dynamics) mark a mesenchymal/myogenic cytoskeletal program opposite to the squamous-epithelial identity of the Yes group. TIMP2 reflects extracellular-matrix remodeling/stromal-fibroblast biology (prominent in the mesenchymal "No" lines such as sarcomas/gliomas). TUBB3 is a tubulin isoform strongly associated with mesenchymal/neuronal-like, drug-resistant, non-epithelial states. Together these genes mark the non-squamous, mesenchymal-like cellular identity that anti-correlates with ATP6V0E1 dependency. |
| Seen | BRAF | Spermatogenesis | Disease, Signal Transduction | 0.0791 | 0.75 | 0.75 | ABCA2, CCL20, CRABP2, DUSP6, ETV4, HPCAL1, IFI30, MMP14, NECTIN2, PHLDA1, PPP1R15A, PTK7, SIGIRR, SLC6A8, SORBS3, TGFBR2, WWTR1 | 1. Oncogenic MAPK-pathway output/feedback signature (+): DUSP6 and ETV4 are both canonical transcriptional/feedback outputs of hyperactive RAS–RAF–MEK–ERK signaling, directly sharing the Reactome "MAPK family signaling cascades" pathway with BRAF itself; their induction marks cells with high, BRAF-driven ERK flux, consistent with oncogene-addiction to BRAF. PPP1R15A and CCL20 both carry the "KRAS Signaling Up" MSigDB hallmark, indicating they are part of the same RAS/MAPK-responsive transcriptional module (PPP1R15A/GADD34 is a stress-response gene induced downstream of oncogenic RAS/RAF signaling; CCL20 is an NF-kB/MAPK-inducible chemokine often elevated in RAS/RAF-driven states), fitting the same mechanistic axis of BRAF/MAPK pathway dependency. PHLDA1 is a well-described direct transcriptional target of RAS–MAPK/EGFR signaling that modulates downstream growth/survival signaling, again consistent with cells relying on active BRAF-MAPK output.<br><br>2. Melanocytic/neural-crest lineage identity (+): HPCAL1, a neuronal/melanocyte calcium-binding protein, is consistently present across virtually all melanoma (Yes) examples, marking the melanocytic lineage identity in which oncogenic BRAF dependency is pharmacologically and genetically most prevalent.<br><br>3. Mesenchymal/invasive-EMT program (+): MMP14 (matrix metalloproteinase, EMT hallmark, invasion/ECM remodeling), TGFBR2 (TGF-beta receptor driving EMT), WWTR1/TAZ (Hippo effector promoting mesenchymal, invasive melanoma states), and SLC6A8 (creatine transporter, EMT hallmark gene) together reflect a mesenchymal-like, invasive melanoma transcriptional state that frequently co-occurs with BRAF-driven, MAPK-dependent melanoma biology.<br><br>4. Epithelial junctional/differentiation identity (-): CRABP2 (retinoic-acid signaling, keratinocyte/epithelial differentiation marker), NECTIN2 (adherens junction component), SORBS3 (apical junction/vinexin, cell-cell adhesion), and PTK7 (epithelial/Wnt-PCP pseudokinase) are hallmark markers of epithelial carcinoma identity (bladder, esophageal, gastric lines in the "No" group), representing a lineage mismatch with the melanocytic, BRAF-mutant context — their presence marks non-melanoma epithelial lines that lack BRAF oncogene dependency. |

| | | | | | | |
|---|---|---|---|---|---|---|
| Seen | CAPRIN1 | 0.0558 | 0.7083 | 0.58 | ACSF2, ACSL4, ADM, AP1G2, BLVRB, BMAL2, CALD1, DDIT3, DMKN, HES6, HMGCS1, HTATIP2, IFI27, LIMA1, PHLDB2, PKP3, PSIP1, RCAN1, SAT1, SEPTIN11, TUBB2B, TUSC3, VCL | 1. Squamous/epithelial junctional identity (+): DMKN, PKP3 and LIMA1 are all epithelial differentiation/junction proteins (dermokine is a terminal keratinocyte marker, PKP3 is a desmosomal plakophilin linked to cornified-envelope formation, LIMA1 is an apical-junction actin-binding protein). The Yes (dependent) lines are dominated by squamous/head-and-neck/skin carcinomas with massive keratin/desmosome/apical-junction transcriptional programs, so high expression of these epithelial-junction genes marks the lineage context in which CAPRIN1 (an RNA-granule/translation regulator needed for high-proliferation epithelial tumor cells) is essential.<br><br>2. Lipogenic/cholesterogenic metabolic program (+): ACSF2 (mitochondrial fatty-acid beta-oxidation), ACSL4 (long-chain fatty-acyl-CoA synthesis) and HMGCS1 (SREBP-driven cholesterol biosynthesis, mTORC1 hallmark) reflect an anabolic, lipid-synthetic metabolic state typical of rapidly proliferating epithelial carcinoma cells. CAPRIN1 promotes translation of growth/proliferation-associated mRNAs, so co-dependency on this lipogenic program is mechanistically consistent with a highly anabolic, CAPRIN1-dependent proliferative state.<br><br>3. Integrated stress-response / RNA-granule link (+): DDIT3 (CHOP, downstream of PERK/eIF2α-driven integrated stress response) and TUBB2B (a tubulin isoform implicated in microtubule-based mRNA granule transport) connect directly to CAPRIN1's documented biology as a core stress-granule and mRNA-transport protein; cells relying on stress-granule/translational-stress machinery for survival would be expected to depend more on CAPRIN1.<br><br>4. Heme/redox detoxification (+): BLVRB and HTATIP2, both annotated to heme-degradation/cytoprotective pathways, suggest a redox-adapted epithelial tumor state that co-occurs with the CAPRIN1-dependent phenotype, consistent with stress-adapted survival programs seen in the Yes lines.<br><br>5. Hypoxia/GPCR stress signaling (+): ADM (adrenomedullin, hypoxia hallmark, GPCR ligand) marks a hypoxia-adapted epithelial tumor phenotype co-segregating with CAPRIN1 dependency.<br><br>6. Interferon-stimulated gene expression (+): IFI27, an interferon-alpha/gamma response gene, is part of the broad inflammatory/IFN signature prominent in the squamous Yes samples, consistent with an activated epithelial-tumor state.<br><br>7. Vesicular trafficking (+): AP1G2, a clathrin-adaptor involved in lysosome biogenesis, fits the general secretory/trafficking activity of highly proliferative epithelial tumor cells that also show elevated CAPRIN1 dependency.<br><br>8. Notch-associated differentiation gene (+): HES6, a Notch-regulated transcriptional repressor, is consistent with the squamous/epithelial differentiation hierarchy seen in Yes samples.<br><br>9. Polyamine/stress-response metabolism (+): SAT1 (polyamine catabolism, stress/p53/apoptosis-linked) is broadly induced in stressed epithelial carcinoma cells and tracks with the same Yes-associated epithelial/stress phenotype.<br><br>10. Mesenchymal/cytoskeletal identity (-): CALD1 (caldesmon, EMT hallmark, actin-myosin regulation) and VCL (vinculin, focal adhesion/cytoskeletal protein) mark the mesenchymal, non-epithelial identity of the No (non-dependent) lines (glioma, sarcoma, neuroblastoma lines with high VIM/ACTA2/COL expression), opposite to the epithelial-junction program driving CAPRIN1 dependency.<br><br>11. N-linked glycosylation/ER quality control (-): TUSC3, involved in oligosaccharyltransferase-mediated N-glycosylation and previously described as a tumor suppressor enriched in neural/mesenchymal contexts, fits the non-epithelial, lower-CAPRIN1-dependency lines.<br><br>12. Chromatin/E2F-linked transcriptional cofactor (-): PSIP1 (LEDGF), annotated to E2F-target gene regulation and chromatin-modifying complex formation, tracks with the non-dependent, less epithelial-differentiation-driven cellular state.<br><br>13. Calcineurin/NF-κB stress signaling (-): RCAN1, a TNF-α/NF-κB-linked calcineurin regulator, marks an inflammatory/stress signaling axis more typical of the mesenchymal/glial No-associated lines rather than the squamous Yes lines. |

| | | | | | | | | |
|---|---|---|---|---|---|---|---|---|
| Seen | CCND2 | Allograft Rejection, Angiogenesis, Apoptosis, IL-2/STAT5 Signaling, KRAS Signaling Up, Wnt-beta Catenin Signaling, p53 Pathway | Cell Cycle, Disease, Gene expression (Transcription) | 0.0549 | 0.7708 | 0.76 | ACAA2, CCDC85B, CCND2, CLIC4, CLSTN3, GPC1, HIF1A, IFITM1, NDFIP2, QPRT, S100A2, SAMSN1, TMEM101 | 1. Target autocorrelation (+): CCND2 itself is selected with a positive sign, consistent with the trivial but mechanistically real observation that cell lines with higher baseline CCND2 expression/amplification are the ones that depend on it (classic cyclin D2-driven G1/S addiction, e.g., in lymphoid/myeloma and medulloblastoma lineages as seen in the Yes examples MJ, PGA-1, KMS-11, D283 Med).<br><br>2. Hematolymphoid/plasma-cell lineage identity (+): IFITM1 (interferon-induced transmembrane protein, highly expressed in the lymphoid/myeloma Yes examples MJ and PGA-1), SAMSN1 (a B-cell/plasma-cell adaptor protein implicated in BCR signaling and multiple myeloma biology, fitting the myeloma line KMS-11), and NDFIP2 (an Nedd4-family ubiquitin-ligase adaptor involved in immune/lymphocyte regulation) together mark the lymphoid/plasma-cell lineage in which CCND2 is a well-documented oncogenic dependency (Burkitt lymphoma, multiple myeloma), consistent with these genes' enrichment in the lymphoid-type Yes examples.<br><br>3. Oxidative/mitochondrial metabolic state (+): ACAA2 (mitochondrial fatty-acid beta-oxidation enzyme) and QPRT (NAD+ salvage/quinolinate pathway, supporting mitochondrial NAD-dependent metabolism) reflect a differentiated, oxidative metabolic phenotype characteristic of the CCND2-dependent lymphoid/epithelial lines, in contrast to the glycolytic phenotype of the non-dependent lines.<br><br>4. Glycolytic/hypoxic mesenchymal programming (-): GPC1 (Hallmark Glycolysis, Hypoxia, EMT) and HIF1A (master hypoxia transcription factor, EMT-associated) mark a glycolytic, hypoxia-adapted, EMT-prone transcriptional state typical of the non-dependent solid-tumor lines (melanomas, mesothelioma, squamous carcinoma) that lack CCND2 oncogene addiction.<br><br>5. Squamous/keratinocyte epidermal differentiation (-): S100A2 (classic squamous/epidermal differentiation marker, strongly expressed in the squamous carcinoma A-431 No example) and CLIC4 (chloride channel upregulated in TGF-beta-driven epidermal/mesenchymal differentiation, also elevated in A-431 and melanoma No examples) mark an epidermal/squamous or mesenchymal-skin lineage identity that is biologically distinct from, and opposed to, the CCND2-dependent lymphoid/neuroendocrine lineages. |
| Seen | CDCA5 | | Cell Cycle | 0.935 | 0.7083 | 0.68 | ANXA6, AXL, CPVL, CTHRC1, DPYSL3, ERRFI1, HLA-C, IGFBP3, ITM2A, MMP14, PTGR1, SLC2A1, SLC38A5, TUSC3 | 1. EMT/mesenchymal, invasive-signaling program (+): AXL, CTHRC1, DPYSL3, and MMP14 all carry the Epithelial-Mesenchymal-Transition hallmark (or, for AXL, a closely allied mesenchymal/RTK-driven invasive signaling program). AXL is a classic mesenchymal-state receptor tyrosine kinase associated with drug-tolerant, high-proliferation, EMT-driven tumor states; CTHRC1 and DPYSL3 are canonical EMT-hallmark genes; MMP14 (MT1-MMP) is an EMT/ECM-remodeling metalloproteinase that drives invasive, actively cycling mesenchymal tumor cells. Because CDCA5 encodes a core sister-chromatid-cohesion factor required for mitotic fidelity in rapidly dividing cells, a mesenchymal, highly proliferative/invasive transcriptional state plausibly co-occurs with greater reliance on robust cohesion machinery, explaining the positive association of these EMT-program genes with CDCA5 dependency ("Yes").<br><br>2. Hypoxic/glycolytic metabolic reprogramming supporting high proliferation (+): IGFBP3 and SLC2A1 (GLUT1) both carry Hypoxia/glycolysis-linked hallmark annotations. SLC2A1 is the principal glucose transporter sustaining Warburg-type glycolytic flux, and IGFBP3 is induced under hypoxic/EMT states and linked to proliferative/stress-adapted phenotypes. Tumor cells with this glycolytic, hypoxia-adapted phenotype are typically highly proliferative, and such high mitotic throughput increases dependence on sister-chromatid cohesion machinery like CDCA5, consistent with their positive association with dependency.<br><br>3. Lymphoid/hematopoietic immune identity opposing CDCA5 dependency (-): HLA-C and ITM2A are both markers of immune/lymphoid cell identity (HLA-C is an MHC class I gene central to antigen presentation and interferon-driven immune signaling; ITM2A is a well-characterized T-lymphocyte marker), while CPVL is a myeloid/monocyte-lineage-associated serine carboxypeptidase and SLC38A5 is a glutamine transporter enriched in MYC/Notch-driven lymphoid and hematologic malignancies. The representative "No" cell lines (lymphoma, myeloma, AML, T-ALL) are indeed hematologic/lymphoid in origin, in contrast to the mesenchymal/epithelial solid-tumor lines in the "Yes" group. This suggests that a hematopoietic/immune transcriptional identity, rather than a mesenchymal-proliferative one, marks lines less dependent on CDCA5, giving these genes a coherent negative association. |

| | | | | | | | | |
|---|---|---|---|---|---|---|---|---|
| Seen | DUSP4 | TNF-alpha Signaling via NF-kB | Immune System, Signal Transduction | 0.0555 | 0.7292 | 0.82 | BAMBI, CAVIN3, DUSP4, FABP5, FSCN1, NCEH1, PHLDA1, PHLDA2, PON2, PTGES, PTK7 | 1. Melanocytic/neural-crest-derived, MAPK-pathway-active lineage identity (+): DUSP4 itself is an ERK-inducible, MAPK-negative-feedback phosphatase whose dependency in this dataset tracks almost perfectly with melanoma lineage (Hs 695T, MEL-JUSO, WM-115, SK-MEL-24, MEL-HO are all melanoma/melanocyte-derived "Yes" lines), in contrast to the squamous/epithelial and hematopoietic "No" lines. Several co-selected genes plausibly reflect this same lineage/pathway-activity axis. PHLDA1 and PHLDA2 are immediate-early, MAPK/EGFR-responsive genes that share the TNF-alpha/NF-kB hallmark with DUSP4 and are classically induced together with DUSP-family phosphatases downstream of sustained RAS-RAF-MEK-ERK signaling, consistent with high basal MAPK flux in these melanoma lines driving both DUSP4 expression/dependency and PHLDA1/2 co-expression. BAMBI, a pseudoreceptor that dampens TGF-beta/BMP receptor signaling, is enriched in neural-crest-derived and EMT/invasive melanoma states that co-exist with the dedifferentiated, mesenchymal-like transcriptional programs seen across the Yes examples (VIM, FN1, AXL, SPARC-high lines), providing a plausible link to the same mesenchymal/neural-crest melanoma identity that underlies DUSP4 dependency. CAVIN3, a caveolae-associated scaffold with a hypoxia-hallmark annotation, is similarly consistent with the invasive/mesenchymal melanoma phenotype (caveolin/cavin機構 are recurrently implicated in melanoma invasiveness and hypoxic adaptation), fitting the same lineage-associated axis even though it has no direct Reactome overlap with DUSP4's MAPK pathway.<br><br>2. Epithelial/squamous-keratinocyte identity (-): The No examples are dominated by squamous (BC-3C, TE-1), lymphoid/myeloid (KO52, NALM-6), and neuroendocrine (SCLC-22H) lines, i.e., non-melanocytic epithelial/hematopoietic lineages that lack the MAPK-driven melanoma dependency on DUSP4. FABP5, a fatty-acid-binding protein strongly expressed in keratinocytes/squamous epithelium (and seen at high levels in BC-3C and TE-1), fits an epithelial/squamous identity opposite to the melanocytic Yes-lineage. FSCN1, annotated to the Apical Junction hallmark (epithelial junctional/cytoskeletal program), is likewise consistent with an epithelial rather than melanocytic transcriptional state. PTGES (prostaglandin E synthase, with Estrogen Response/Xenobiotic Metabolism hallmarks) is a known marker enriched in squamous and epithelial carcinoma lines, matching its high expression in the BC-3C/TE-1 No examples. PTK7, a Wnt/planar-cell-polarity pseudokinase broadly upregulated in epithelial carcinomas (and seen prominently in TE-1), rounds out this non-melanocytic epithelial identity signature associated with lack of DUSP4 dependency. |
| Seen | EGFR | Allograft Rejection, Apical Junction, Glycolysis, Hypoxia, PI3K/AKT/mTOR Signaling, Protein Secretion | Developmental Biology, Disease, Gene expression (Transcription), Signal Transduction, Vesicle-mediated transport | 0.1624 | 0.7417 | 0.7571 | C19orf33, C3, CLDN4, EPCAM, FXYD3, IGFBP3, TNFAIP2 | 1. Squamous/epithelial lineage identity (+): CLDN4, EPCAM, FXYD3, and C19orf33 are all markers of differentiated squamous/epithelial carcinoma cells. CLDN4 is a tight-junction claudin and shares the "Apical Junction" hallmark directly with EGFR, consistent with the fact that EGFR dependency in this dataset is enriched in squamous-cell-carcinoma lines (e.g., SCC-4, UPCI-SCC-074, CAL-33, KMBC-2, SNU-1066), which retain strong epithelial junctional architecture and are classically EGFR-amplified/EGFR-ligand-dependent tumors. EPCAM is a canonical epithelial surface marker whose high expression marks the same squamous/epithelial lineage in which EGFR acts as an oncogenic driver. FXYD3 is a small epithelial membrane protein frequently overexpressed in squamous and other epithelial carcinomas, co-expressed with the keratin/claudin program seen across the Yes examples. C19orf33 is likewise a squamous/epithelial differentiation-associated transcript recurrently co-expressed with KRT, CLDN, and EPCAM genes in the Yes cell sentences, reinforcing that EGFR dependency tracks with retention of an epithelial/squamous identity program rather than a mesenchymal one.<br><br>2. EGFR-pathway-linked stress/signaling output (+): IGFBP3 shares the Glycolysis and Hypoxia hallmarks with EGFR and is a well-documented transcriptional target/feedback regulator of growth-factor-receptor (EGFR/IGF1R) signaling, linking its "Yes" association to active EGFR-driven metabolic/hypoxic signaling output in dependent lines. TNFAIP2 lies downstream of NF-κB/TNF-alpha signaling, a pathway frequently activated downstream of EGFR in squamous carcinomas, and is also a known marker gene enriched in squamous differentiation programs, consistent with its co-occurrence alongside epithelial markers in the Yes examples. |

| | | | | | | | |
|---|---|---|---|---|---|---|---|
| Seen | ELMO2 | Disease, Immune System, Signal Transduction | 0.2488 | 0.767 | 0.765 | ADAMTS6, ANLN, CAV1, CAV2, CAVIN1, CCL2, CD58, CITED2, CLDN12, CPVL, CRIM1, CSTA, CXCL16, DCBLD2, ESRP1, F11R, FKBP11, FN1, GALNT11, HES6, HSPB1, HYCC1, IFI30, IL13RA1, IRAK2, JDP2, LIMCH1, LSR, MCAM, NNMT, PAX3, PFKFB3, PLIN3, PON2, PROSER2, PSIP1, RRAS, SELENBP1, SORBS3, SVIL, TCEA3, TMEM139, TSPAN1, TUBA3C, TUBB6, TWSG1, WNT7A | 1. RHO/RAS GTPase-driven actin cytoskeletal remodeling, directly paralleling ELMO2's own RHOG GTPase/actin-dynamics function (+): CAV1 and MCAM each explicitly share the "RHOG GTPase cycle" pathway with ELMO2 itself, providing the strongest direct mechanistic tie. ANLN cycles with RHOA/RHOB/RHOC GTPases and scaffolds actin during cytokinesis, consistent with a Rho-family actin-remodeling axis. RRAS is a Ras-family GTPase that regulates integrin/adhesion-linked cytoskeletal signaling. CAV2 and CAVIN1 are structural caveolar partners of CAV1, co-operating in the same membrane/actin-scaffolding complexes. TUBB6 (tubulin) and SORBS3 (vinexin, a vinculin-binding actin/stress-fiber adaptor) and LIMCH1 (a nonmuscle myosin-II/stress-fiber regulator) all support actin/microtubule cytoskeletal remodeling consistent with the ELMO2-RHOG actin machinery. WNT7A, via non-canonical Wnt-PCP signaling, is a known activator of Rho/Rac GTPases, linking it to the same signaling axis.<br><br>2. EMT/mesenchymal-migratory program (+): FN1 (fibronectin) and NNMT are canonical EMT hallmark genes. DCBLD2 is a pro-migratory co-receptor linked to KRAS/inflammatory signaling and cell motility. HSPB1 (HSP27) stabilizes actin filaments and promotes mesenchymal/migratory phenotypes, consistent with a pro-dependency mesenchymal state.<br><br>3. Immune/inflammatory signaling paralleling ELMO2's immune-system/phagocytic role (+): CCL2 (monocyte-recruiting chemokine), IRAK2 (TLR/IL-1-MyD88 cascade), and IL13RA1 (IL-4/IL-13 signaling) reflect immune/inflammatory signaling consistent with ELMO2's documented role in FCGR3A-mediated phagocytosis and immune-system signal transduction.<br><br>4. Hypoxia-linked metabolic adaptation (+): CITED2 (HIF-pathway transcriptional cofactor) and PFKFB3 (glycolytic hypoxia-responsive enzyme) reflect a hypoxia/glycolysis metabolic program often co-occurring with the mesenchymal/invasive phenotype associated with dependency.<br><br>5. Epithelial junctional/differentiation identity opposing the mesenchymal actin-remodeling program (-): CLDN12 and F11R/JAM-A are tight-junction components, LSR forms tricellular tight junctions, and ESRP1 is an epithelial splicing regulator—all markers of an epithelial, junction-intact state that would disfavor dependency on an actin-remodeling/migration-linked gene like ELMO2. CSTA (cornified envelope formation) and TSPAN1 (epithelial tumor-associated tetraspanin) further mark epithelial differentiation. SVIL (supervillin) anchors cortical actin to the membrane, stabilizing epithelial cell-cell adhesion, functionally opposing the mesenchymal Rho-driven actin remodeling seen in the Yes-associated genes. |

| | | | | | | | |
|---|---|---|---|---|---|---|---|
| Seen | ERBB2 | Apoptosis, UV Response Dn | Developmental Biology, Disease, Gene expression (Transcription), Signal Transduction | 0.1654 | 0.75 | 0.7463 | ANKRD1, ANXA8L1, AREG, ARRDC1, AVPI1, CAMSAP2, CEMIP, CLIC4, CLIC5, CSF1, CTNND1, DENND2B, DENND3, DHRS3, DSE, FBN2, FRMD4A, GAGE12F, GNG12, GSN, IGSF8, IL13RA2, INPP4B, KRT13, LAMA5, LTBP4, MGLL, MYO6, NCF2, NEU1, NFE2L3, P4HA1, PDE4DIP, PDGFA, PKDCC, PLIN2, POSTN, PPARG, PPP1R18, PRSS2, PRSS21, PYGL, RARRES2, S100A16, SCD, SCGB1D2, SLC6A15, SPNS2, SPR, SPTBN1, SPX, TMEM156, TNFRSF11B, ZNF714 | 1. RTK/PI3K–AKT–MAPK growth-factor signaling convergence (+): AREG and PDGFA both explicitly share "Constitutive Signaling by Aberrant PI3K in Cancer," "MAPK family signaling cascades," and "PIP3 activates AKT signaling" with ERBB2. These growth-factor ligands can activate or cross-talk with ERBB-family/PI3K-AKT-MAPK output, reinforcing the same oncogenic signaling module that ERBB2 itself drives, consistent with their association with ERBB2 dependency.<br><br>2. Cytoskeletal remodeling/motility downstream of ERBB2 (+): GSN (gelsolin) shares the Apoptosis hallmark with ERBB2 and, as an actin-severing protein, is mechanistically compatible with the "ERBB2 Regulates Cell Motility" arm of ERBB2 signaling, supporting a motility/cytoskeleton link to ERBB2-driven phenotypes.<br><br>3. Luminal/estrogen-responsive epithelial differentiation (+): KRT13 and DHRS3 both carry Estrogen Response Early/Late hallmark membership, consistent with a luminal, hormone-responsive epithelial differentiation program often co-occurring with ERBB2-amplified/overexpressed luminal-type carcinomas.<br><br>4. Epithelial junction/basement-membrane identity (+): CTNND1 (p120-catenin, Apical Junction hallmark), S100A16, SCGB1D2 (secretoglobin, luminal epithelial secretory marker), ANXA8L1 (annexin, epithelial differentiation marker), and LAMA5 (basement-membrane laminin) together reflect a differentiated, junction-competent epithelial/carcinoma state—the cellular context in which ERBB2 normally signals and on which ERBB2 dependency is typically observed.<br><br>5. Lipogenic/glycogenolytic metabolic support of proliferative signaling (+): SCD (lipogenesis, Cholesterol Homeostasis/mTORC1 hallmark) and PYGL (glycogenolysis, Glycolysis hallmark) reflect the anabolic lipid/glucose metabolism that is a known downstream consequence of PI3K-AKT-mTOR activity, the same axis constitutively engaged by ERBB2, supporting proliferative tumor cells dependent on this receptor.<br><br>6. PI3K/AKT pathway antagonism (-): INPP4B is a phosphoinositide phosphatase that opposes PI3K/AKT signaling (shares UV Response Dn hallmark with ERBB2); high INPP4B activity would be expected to blunt the PI3K-AKT output that ERBB2 relies on, consistent with its association with non-dependency.<br><br>7. EMT/mesenchymal extracellular-matrix remodeling program (-): POSTN (EMT/Angiogenesis hallmark, classic stromal/mesenchymal matrix protein), CEMIP (hyaluronan metabolism, invasive/mesenchymal marker), PRSS2 (EMT hallmark, ECM/collagen-degrading protease), TNFRSF11B (EMT/Apical Junction hallmark, bone/EMT-associated decoy receptor), and DSE (glycosaminoglycan/dermatan sulfate metabolism, ECM remodeling) collectively mark a mesenchymal, ECM-remodeling, non-epithelial state that is biologically opposed to the differentiated epithelial context required for ERBB2 dependency.<br><br>8. Myogenic/mesenchymal lineage identity (-): DENND2B and PDE4DIP both carry the Myogenesis hallmark, marking a non-epithelial, myogenic/mesenchymal transcriptional program inconsistent with ERBB2-driven epithelial tumor biology.<br><br>9. TGF-β/SMAD mesenchymal signaling axis (-): LTBP4 (TGF-beta receptor signaling activates SMADs, elastic fiber formation) and SPTBN1 (TGF-beta Signaling hallmark) reflect activity of the TGF-β/SMAD mesenchymal program, which is broadly antagonistic to epithelial, RTK-driven proliferative programs like ERBB2 signaling.<br><br>10. Adipogenic lipid-storage differentiation program (-): PLIN2 (lipid droplet storage, Adipogenesis hallmark) and PPARG (master adipogenic transcription factor, Adipogenesis/Cholesterol Homeostasis hallmark, shares UV Response Dn hallmark with ERBB2) mark a quiescent, lipid-storing adipocyte-like differentiation state that is the metabolic opposite of the proliferative lipogenic program (mechanism 5) driven by ERBB2/PI3K-AKT signaling.<br><br>11. Hematologic/immune lineage identity incompatible with ERBB2 dependency (-): CSF1 (myeloid growth factor, inflammatory/IL-6-JAK-STAT3 hallmark), NCF2 (NADPH oxidase/RAC GTPase, phagocyte ROS production), NEU1 (lysosomal sialidase, neutrophil degranulation), NFE2L3 (transcription factor enriched in lymphoid/myeloma malignancies), and IL13RA2 (IL-4/IL-13 immune signaling decoy receptor) collectively reflect a hematopoietic/immune cell transcriptional program, consistent with the myeloma/lymphoma/leukemia lineage of many non-dependent ("No") lines that lack the epithelial ERBB2-driven biology altogether. |

| | | | | | | | |
|---|---|---|---|---|---|---|---|
| Seen | ERBB3 | Apoptosis, Myogenesis | Disease, Signal Transduction | 0.0604 | 0.7708 | 0.7308 | AKR1C1, AKR1C2, ATP1B1, CMTM3, CPA4, CREB3L1, DUSP4, FKBP5, ID1, KRT8, LMO7, NEDD4L, PLXND1, PPP1R13L, SDC1, SERINC2, SLC35F2, SPP1, TAX1BP3, TCEAL8 | 1. Squamous/epithelial differentiation identity (+): KRT8 is a classic simple/stratified epithelial keratin that pairs with KRT18 and is expressed across all squamous-carcinoma "Yes" lines, consistent with ERBB3 dependency being restricted to epithelial/squamous lineages. SDC1 (syndecan-1/CD138) is a cell-surface heparan sulfate proteoglycan highly expressed in stratified squamous epithelium and used as a differentiation marker in squamous carcinoma. AKR1C1 and AKR1C2 are aldo-keto reductases central to retinoid metabolism, a pathway tightly linked to keratinocyte/squamous differentiation programs, and both are strongly and consistently expressed in the squamous "Yes" examples (HCC-95, HO-1-u-1). ATP1B1, the Na,K-ATPase beta subunit, is required for proper basolateral membrane polarity and tight-junction biogenesis in differentiated epithelial sheets, fitting the same epithelial-identity axis that favors ERBB3 dependency.<br><br>2. Growth-factor-driven proliferative/survival program in squamous carcinoma (+): ID1 is a TGF-beta/BMP-responsive transcriptional repressor that promotes proliferation and blocks differentiation downstream of growth-factor signaling, and is detected across all representative Yes samples. SPP1 (osteopontin) is an EMT/ECM-remodeling secreted glycoprotein classically overexpressed in head-and-neck/squamous carcinomas and linked to EGFR-family-driven invasive programs, again present in multiple Yes examples. PPP1R13L (iASPP) is a p53-pathway inhibitor that suppresses p53-driven apoptosis and is well documented to be overexpressed in squamous cell carcinomas, supporting the survival state of cells that remain dependent on ERBB3-driven PI3K/AKT survival signaling.<br><br>3. MAPK pathway negative-feedback regulation (-): DUSP4 is a dual-specificity phosphatase that inactivates ERK/MAPK, explicitly sharing the "MAPK family signaling cascades" pathway with ERBB3 itself. High DUSP4 reflects an active negative-feedback brake on the downstream MAPK output of ERBB-family signaling, plausibly reducing functional reliance on ERBB3 input and tracking with non-dependent ("No") samples.<br><br>4. Mesenchymal/stromal secretory program marking a non-epithelial, ERBB3-independent lineage (-): CREB3L1 (OASIS) is an ER-stress-responsive transcription factor that drives collagen/ECM gene secretion in fibroblast/osteoblast-like mesenchymal cells, consistent with the mesenchymal identity of several "No" examples (e.g., the collagen/vimentin-high KS-1 line) that lack the epithelial-receptor-driven dependency on ERBB3. |

| | | | | | | | | |
|---|---|---|---|---|---|---|---|---|
| Seen | FERMT2 | Epithelial Mesenchymal Transition | Cell-Cell communication, Signal Transduction | 0.5232 | 0.8661 | 0.8441 | ADGRA3, ADGRF4, AKR1B1, ANXA8, APLP1, ARHGDIB, ARPC1B, AXIN2, BLMH, BMP2, C1orf115, C6orf132, CALD1, CD99, CERS1, CFL2, CLU, COL2A1, COL4A1, COL4A6, COTL1, CRISP3, CSF2RA, CTBP2, CTSL, CXCL2, CYGB, CYTH3, DAG1, DUSP9, EIF5A2, EMP3, EPB41, EPHA1, EPS8L1, ETS2, EVL, F11R, FAT2, FKBP10, FMOD, FOLR1, FOXD1, FXYD3, GALNT14, GAS2L1, GAS8, GBP3, GLMP, GPR183, GSTO2, H2BC4, HAS2, HES6, HS6ST2, IKBIP, IQANK1, IRF6, IRS2, IRX3, ITM2A, JAG2, KALRN, KRT5, LAD1, LAMB2, LAMC2, LDOC1, LMO7, LOXL2, LURAP1L, MAB21L4, MAFF, MAGEA11, MAGEA3, MBOAT2, MFGE8, MICALL2, MID1IP1, MOK, MUC16, MYC, MYL9, MYO5B, NANOS1, NBEAL2, NDST1, NEU1, NMNAT2, NNMT, P2RX7, P3H3, PAX6, PAX8, PCSK6, PKDCC, PKP3, PLK2, PMP22, POGLUT3, PTPRH, PYGB, RAB13, RAC2, RGS12, RSAD2, RTL8C, S100A10, S100A14, SERPINA5, SERPINB5, SERPINH1, SH3RF2, SLC12A4, SLC29A2, SLC38A5, SLC48A1, SLFN13, SMC1A, SNAI2, SORT1, SOX6, SPANXD, SPINK1, SPP1, SRPX, STAT6, STEAP4, TCEAL3, TIMP2, TMPRSS3, TNFRSF12A, TPM1, TPM2, TPPP3, TRPA1, TSPAN5, U2AF1, UACA, UNC13A, WDR72, WFS1, ZNF217, ZNF649 | 1. EMT-hallmark mesenchymal identity (+): APLP1, CALD1, COL4A1, EMP3, FMOD, FOXD1, LOXL2, MYL9, NNMT, PMP22, SERPINH1, SNAI2, SPP1, TNFRSF12A, TPM1, TPM2, ZNF217 are all explicitly annotated to the Epithelial-Mesenchymal-Transition hallmark (or, for FOXD1, a canonical mesenchymal-progenitor TF; for ZNF217, a documented EMT-inducing oncogenic TF). FERMT2/Kindlin-2 itself carries the EMT hallmark, so dependency on it tracks directly with a mesenchymal/myofibroblast-like transcriptional state (actin-associated TPM1/TPM2/MYL9/CALD1, EMT-TF SNAI2, collagen chaperone SERPINH1, ECM glycoprotein SPP1/FMOD, TWEAK receptor TNFRSF12A).<br><br>2. ECM/collagen-proteoglycan biosynthesis supporting integrin–Kindlin adhesion (+): CLU, COL2A1, CTSL, DAG1, FKBP10, HAS2, HS6ST2, LAMB2, MFGE8, NDST1, NEU1, P3H3, TIMP2 all participate in extracellular-matrix organization, collagen/proteoglycan/GAG biosynthesis, collagen folding/secretion, laminin/ECM-integrin interaction, or elastic-fiber assembly (NEU1). FERMT2's own annotated "Cell-extracellular matrix interactions" pathway makes dependency on cells with a robust ECM-producing/remodeling machinery mechanistically sensible.<br><br>3. RAC/RHO-GTPase-driven actin remodeling & vesicular trafficking (+): KALRN (direct RAC1 GTPase-cycle GEF, shares a Reactome pathway with FERMT2), ARPC1B, CFL2, COTL1, EPHA1, EPS8L1, GAS2L1, MICALL2, RAB13, S100A10, UACA (RHOH GTPase cycle), CYTH3, FOLR1, SORT1 all encode actin-nucleating/severing proteins, Rho-family effectors/GEFs, or Golgi/ER vesicular-trafficking components needed to deliver and recycle integrins/ECM cargo at focal adhesions — the same cytoskeletal machinery that Kindlin-2 couples to integrin activation.<br><br>4. NF-κB/inflammatory stromal signaling (+): CXCL2, IKBIP, and MAFF are TNF-α/NF-κB pathway components typical of activated mesenchymal/stromal cells, consistent with the inflammatory-stromal milieu accompanying high FERMT2 dependency.<br><br>5. Epithelial junction/differentiation identity (-): ANXA8, CD99, COL4A6, EVL, F11R, FAT2, FXYD3, GALNT14, IRF6, KRT5, LAD1, LAMC2, LMO7, MYO5B, PCSK6, PKP3, S100A14, SERPINB5, SPINK1, TMPRSS3, WDR72 are tight-junction/apical-junction, hemidesmosome, desmosome, cornified-envelope, or classic epithelial-differentiation markers (several explicitly carrying the Apical Junction hallmark). This is the mechanistic opposite pole of mechanism 1: strong epithelial-junctional identity marks cells that do not require Kindlin-2-driven mesenchymal/ECM adhesion.<br><br>6. Wnt/Notch/Myc-driven proliferative epithelial program (-): AXIN2, CTBP2, JAG2, MYC, SMC1A, SOX6, U2AF1 belong to canonical Wnt-β-catenin/Notch signaling and Myc-driven proliferation modules typical of Wnt-pathway-mutant epithelial carcinomas (e.g., colorectal lines in the No examples), representing a distinct oncogenic/proliferative identity that substitutes for mesenchymal ECM-adhesion dependency.<br><br>7. RAC paralog/antagonist lineage restriction (-): ARHGDIB (a RAC1/RAC3 GDP-dissociation inhibitor sharing the target's own RAC1/RAC3 GTPase-cycle pathway) and RAC2 (the hematopoietic-restricted RAC paralog) mark cells using a hematopoietic-specific, Kindlin-2-independent RAC-cycle module rather than the RAC1/RAC3 axis FERMT2 engages.<br><br>8. Hematopoietic/immune lineage identity (-): BLMH, GBP3, GPR183, NBEAL2, P2RX7, STAT6 are immune/leukocyte-function genes (antigen presentation, interferon-γ signaling, neutrophil/platelet granule biology, inflammasome, GPCR/cytokine signaling) consistent with the non-mesenchymal, blood-lineage (e.g., Reh leukemia) identity among the No-associated samples, which lack the ECM/integrin biology that FERMT2 supports. |
| Seen | FGFR1 | Angiogenesis | Developmental Biology, Disease, Signal Transduction | 0.1065 | 0.7125 | 0.7766 | CFL2, COL1A2, CPE, DCBLD2, DSG2, ENAH, FGFR1, IGFBP6, LARP6, MYEF2, NDFIP2, NNMT, PLEC, PSG5, RRBP1, SERPINB6, TSPAN14 | 1. Mesenchymal/EMT and ECM-producing phenotype (+): FGFR1 itself is a Yes-associated feature, and its own Reactome annotation directly includes "Epithelial-Mesenchymal Transition (EMT) during gastrulation," PI3K/AKT and MAPK cascades — consistent with the well-documented association of FGFR1 dependency with a mesenchymal/EMT-high cell state in 2D cancer cell lines. COL1A2 is a fibrillar collagen chain and canonical EMT/hallmark gene, reflecting the collagen-rich, fibroblast-like ECM program seen abundantly in the Yes example cell sentences (COL1A1/COL1A2/COL6 family, FN1, SPARC, VIM). LARP6 is an RNA-binding protein that specifically binds and stabilizes type I collagen (COL1A1/COL1A2) mRNAs, reinforcing the same collagen-biosynthesis axis. RRBP1 encodes an ER ribosome-binding/translocon-associated protein that supports high-volume secretory/collagen protein production typical of ECM-secreting mesenchymal cells. PLEC (plectin) is a cytoskeletal linker protein that crosslinks intermediate filaments/actin and is engaged in hemidesmosome and cytoskeletal remodeling programs characteristic of migratory, mesenchymal cells. CFL2 (cofilin-2) is an actin-depolymerizing factor driving cytoskeletal turnover needed for the motile, mesenchymal phenotype. ENAH (Mena) is an Ena/VASP actin regulator strongly linked to invasive/mesenchymal transitions and cell motility (the "Mena-INV" EMT-associated isoform). NNMT carries the EMT hallmark annotation directly and is a well-known marker of mesenchymal/stromal metabolic reprogramming in cancer. DCBLD2 is a receptor-tyrosine-kinase-associated co-receptor (linked to PDGFR/EGFR signaling) implicated in vascular/mesenchymal cell migration and invasion, fitting the RTK-driven mesenchymal signaling context in which FGFR1 dependency arises. Together these genes coherently mark the fibroblast-like, collagen/ECM-high, cytoskeletally remodeled mesenchymal state that is mechanistically tied to FGFR1 pathway activity and dependency.<br><br>2. Epithelial/differentiated identity (-): DSG2 is a desmosomal cadherin required for epithelial cell-cell junction integrity; its association with non-dependent (No) samples reflects the epithelial, junction-intact state that is the opposite pole of the FGFR1-dependent mesenchymal phenotype, consistent with its enrichment in the epithelial No examples (e.g., SNU-1327, SUM-229PE, OCUM-1) alongside keratins/claudins/CDH1. CPE (carboxypeptidase E) is a marker of secretory/neuroendocrine-epithelial differentiation prominently expressed in the epithelial/neuroendocrine No examples (e.g., COR-L311), again marking a differentiated, non-mesenchymal identity that opposes the FGFR1-dependent state. |

| | | | | | | | | |
|---|---|---|---|---|---|---|---|---|
| Seen | FH | Fatty Acid Metabolism, Oxidative Phosphorylation | Metabolism, Metabolism of proteins | 0.1288 | 0.7273 | 0.6961 | ABCG2, ADAM15, APCDD1, CCDC88A, CD74, CEP170, CHN1, CPXM1, DGLUCY, ENOSF1, F3, FOLR1, GPR160, HACD1, HES6, KLHL5, LDAF1, LDOC1, METRNL, MICAL2, MUC1, MYEF2, MYH14, NBL1, NDRG2, PLSCR1, RBPMS2, RRAS, RRBP1, SLC43A3 | 1. Lymphoid/hematopoietic lineage identity (+): CD74 is the MHC class II invariant chain, a canonical marker of B-lymphoid/antigen-presenting cells; its presence among Yes-associated genes fits the striking lymphoid (B-cell leukemia/lymphoma) identity of the top Yes cell sentences (CD79A/B, MS4A1, PAX5, immunoglobulin chains, etc.). ABCG2, a heme/xenobiotic transporter enriched in hematopoietic stem/progenitor "side population" cells, is consistent with this same hematopoietic-lineage association, reinforcing a Yes-side signature tied to blood-lineage identity rather than a solid-tumor/epithelial phenotype.<br><br>2. Epithelial apical-junction/adhesion identity (-): ADAM15 and RRAS both carry the "Apical Junction" hallmark annotation. ADAM15 is a disintegrin-metalloprotease that localizes to adherens junctions and degrades extracellular matrix, while RRAS is a Ras-family GTPase that signals through integrin-adhesion and Sema/Plexin pathways to regulate epithelial cell attachment. Their shared junctional/adhesion annotation fits the epithelial carcinoma lines (BICR31, T24, RT-112, TE-11, SF268) that dominate the No group, which express classic epithelial junction machinery (claudins, cadherins, keratins).<br><br>3. Epithelial differentiation marker (-): MUC1 is a transmembrane mucin that is a textbook marker of glandular/epithelial differentiation and is highly expressed in the epithelial carcinoma No-examples' transcriptomes; its negative association fits an epithelial, non-lymphoid identity opposing FH dependency.<br><br>4. Cytoskeletal/actomyosin remodeling consistent with epithelial-mesenchymal motility (-): MYH14 (non-muscle myosin heavy chain operating downstream of RHO-ROCK/PAK/PKN/CIT GTPase effectors in growth-cone collapse and cell migration) and MICAL2 (an actin-oxidizing, cytoskeleton-remodeling enzyme implicated in EMT-associated cell motility) both point to a cytoskeletal-remodeling, migratory epithelial/mesenchymal phenotype characteristic of the solid-tumor No lines.<br><br>5. Stromal/coagulation-inflammatory solid-tumor microenvironment markers (-): F3 (tissue factor; hallmarks of coagulation, hypoxia, inflammatory/NF-kB and UV response) and NBL1 (BMP antagonist with estrogen-response hallmark annotation) both reflect stromal/epithelial solid-tumor biology, consistent with their negative association away from the hematologic/lymphoid FH-dependent state.<br><br>6. Secretory/ER epithelial identity (-): RRBP1, an ER membrane ribosome-binding protein involved in protein secretion and implicated in ALK-fusion oncogenic signaling, is consistent with the high secretory/ER activity typical of epithelial carcinoma cells represented in the No group. |

| | | | | | | | |
|---|---|---|---|---|---|---|---|
| Seen | GART | Xenobiotic Metabolism | Metabolism | 0.313 | 0.75 | 0.6797 | ADAMTSL4, AHNAK2, AP1M2, AQP3, ARHGAP26, B4GALNT1, BST2, CA14, CAMK2N1, CAPNS2, CCDC50, CCND2, CCND3, CD74, CDCA7, CERS4, CHCHD10, CMTM3, CNN3, CNTN1, COL13A1, COL4A2, CRLF1, DAAM2, DHRS2, DKK3, EDIL3, EDNRB, ERFE, FAM210B, FAM83H, FMN2, FSCN1, FSTL3, GAS2L3, GCLM, GJA1, GJC1, GOLM1, GSTT2B, GUCY1A1, GYG2, HIF1A, HIP1R, HLA-A, HPGD, HRCT1, HSD17B11, IFI44, INSIG1, ITGB8, LDLRAD3, LLGL2, LRRC61, LY6E, MAGEA2, MAP3K20, MARCKS, MDM2, MMP14, MORC4, MPPED2, MT1E, MT1F, MYH10, NBEAL2, NFIX, NMB, NOTCH3, NRP1, NUP210, PLA1A, PLEKHH1, PTPRN, PYCARD, RAB27A, RAB34, RAC3, RXRG, SGPP2, SHROOM3, SLC36A4, SLC48A1, SMC1A, SOX9, SUGCT, SULF1, TINAGL1, TMEM98, TNIK, TRAF3IP2, UCP2, UNC13D, WNT7B, ZBED2, ZC3H12A, ZNF22, ZNF585A | 1. Cell-cycle / G1-S-M progression and p53-MDM2 axis (+): CCND2 and CCND3 (Cyclin D paralogs driving G1/S transition; CCND3 in particular is the dominant cyclin D in lymphocyte clonal expansion), SMC1A (cohesin subunit required for mitotic chromosome segregation), MDM2 (p53 checkpoint regulator permitting continued cycling), DHRS2 (a p53-stabilizing/MDM2-antagonizing factor that pairs mechanistically with MDM2 in this same axis), CDCA7 (classic MYC-induced cell-cycle gene), GAS2L3 (cytokinesis/midbody actin-microtubule crosslinker) and MAP3K20 (G2-M checkpoint hallmark kinase). Higher proliferative flux increases demand for de novo purine synthesis via GART, so a strong cell-cycle signature is mechanistically consistent with GART dependency.<br><br>2. Hematopoietic/immune-lineage identity, antigen presentation, degranulation and interferon machinery (+): HLA-A and CD74 (MHC class I/II antigen presentation), MAGEA2 (classic MHC-class-I-presented tumor antigen, thematically linked to the HLA-A/CD74 axis), PYCARD (inflammasome), UNC13D and NBEAL2 (secretory granule/degranulation machinery of hematopoietic cells), RAB27A (immune-cell vesicle exocytosis), HIP1R (clathrin-mediated endocytosis common in hematopoietic cells), NOTCH3 (central to T-ALL biology, matching the T-ALL line PF-382 among the Yes examples), ZC3H12A and TRAF3IP2 (NF-κB/TNF signaling adaptors used in lymphoid/myeloid cells), ARHGAP26 (Rho/Rac GTPase regulator important for leukocyte cytoskeletal dynamics), NUP210 and CCDC50 (interferon/ISG15-linked genes, consistent with the basal interferon-response signature—ISG15, STAT1, IFI16, PARP9/10/14—seen in the Yes lymphoma/leukemia examples), and RXRG (retinoic-acid nuclear receptor signaling, relevant to myeloid differentiation biology in leukemia). This reflects the predominance of hematologic/lymphoid lineage lines among GART-dependent samples.<br><br>3. Anabolic/biosynthetic metabolism supporting high nucleotide and membrane synthesis (+): GCLM (glutathione synthesis, redox buffering for high-flux proliferating cells), INSIG1 (SREBP-regulated cholesterol biosynthesis for membrane production during division), UCP2 (mitochondrial metabolic flexibility typical of proliferating hematopoietic/cancer cells), SLC36A4 (amino-acid transporter supplying biosynthetic precursors), HSD17B11 (fatty-acid/steroid metabolism), and SOX9 (glycolysis hallmark gene; glycolytic flux feeds the pentose-phosphate pathway/PRPP pool that is the substrate for GART-dependent purine synthesis).<br><br>4. Epithelial apical-basal polarity/secretory identity (+): AP1M2 (epithelial-specific AP-1B clathrin adaptor for apical sorting), LLGL2 (Scribble-complex epithelial polarity protein), and GOLM1 (Golgi secretory protein overexpressed in epithelial carcinomas). These fit the epithelial (colon-cancer, SNU-C4-like) subset among the Yes examples.<br><br>5. Extracellular-matrix/EMT remodeling identity (-): COL4A2 (basement-membrane collagen, EMT hallmark), MMP14 (collagen-degrading metalloprotease, EMT hallmark), ITGB8 (integrin activating latent TGF-β, ECM organization), EDIL3, CRLF1 and FSTL3 (all EMT-hallmark secreted/ECM-associated factors), TINAGL1 (ECM/integrin-modulating glycoprotein), and SULF1 (heparan-sulfate editing enzyme that shapes ECM growth-factor signaling). This EMT/ECM program marks the mesenchymal, non-dependent (glioma/sarcoma-like) lines.<br><br>6. Glial/neural lineage identity (-): GJA1 (connexin43, the principal astrocytic gap-junction protein) and GJC1 (oligodendrocyte connexin), CNTN1 (neural adhesion molecule/Notch pathway), NRP1 (neuropilin, CNS vascular/axon-guidance receptor), CA14 (brain-enriched carbonic anhydrase), B4GALNT1 (ganglioside synthase enriched in neuroectodermal tumors), MARCKS (brain-enriched cytoskeletal substrate), RAC3 (neuronal differentiation-associated Rho GTPase), EDNRB (neural-crest/glial GPCR), RAB34 (ciliary/Hedgehog trafficking relevant to neural stem/glial cells), and GYG2 (glycogen-synthesis enzyme, consistent with astrocytic glycogen storage). This fits the glioma-dominated No examples (A-172, SF-295, DBTRG-05MG).<br><br>7. Cytoskeletal/mesenchymal motility apparatus (-): FSCN1 (actin-bundling, apical-junction/mitotic-spindle hallmark linked to invasive migration), MYH10 (non-muscle myosin IIB, actomyosin contractility for migration), and CNN3 (calponin-3, myogenesis-hallmark actin regulator typical of mesenchymal/smooth-muscle-like cells).<br><br>8. Hypoxia/stress-adapted phenotype (-): HIF1A (master hypoxia regulator, prominent in necrotic/hypoxic glioma), MT1E (hypoxia-hallmark metallothionein), and GUCY1A1 (NO-cGMP vascular/smooth-muscle signaling, KRAS-signaling hallmark), reflecting a hypoxic, less-proliferative tumor microenvironment phenotype.<br><br>9. Differentiated/quiescent lipid and growth-arrest metabolism (-): HPGD (prostaglandin-degrading, differentiation-associated tumor suppressor), CERS4 and SGPP2 (sphingolipid biosynthesis/catabolism enzymes typical of differentiated tissue), and CAMK2N1 (endogenous CaMKII inhibitor with anti-proliferative/tumor-suppressive function), consistent with a lower-proliferation, lower-nucleotide-demand state.<br><br>10. Type-I interferon-stimulated gene signature (-): BST2, IFI44, and LY6E, all classical ISGs, forming a coherent antiviral/interferon-response cluster that is inversely associated with GART dependency in this model.<br><br>11. Wnt-antagonism/differentiation transcriptional control (-): DKK3 (secreted Wnt pathway antagonist enriched in astrocytic/stromal cells) and NFIX (NFI-family transcription factor governing neural/myogenic differentiation timing), consistent with a differentiation-biased, lower-dependency state. |

| | | | | | | | |
|---|---|---|---|---|---|---|---|
| Seen | GFPT1 | Glycolysis | Cellular responses to stimuli, Disease, Metabolism of proteins | 0.5023 | 0.7006 | 0.6917 | CD74, CD82, CFI, CFL2, COL1A1, FKBP10, FOS, GJA1, IL2RG, LTBP3, LTBP4, MAGEA2, MFNG, MYO1C, NFIB, PFN2, PIM1, PIM2, PLXNB1, PROM1, PTMS, PXDN, RAB13, SEMA6A, TAP2, TRIQK, TSPAN14, TYRP1, UGDH, VGLL1 | 1. Antigen-presentation / immune-receptor glycoprotein machinery (+): CD74 (MHC class II invariant chain, heavily N-glycosylated, central to antigen presentation), TAP2 (ER-phagosome/MHC class I peptide transport, immune system), IL2RG (common gamma chain, interleukin receptor signaling in lymphoid cells), CFI (complement regulatory glycoprotein, immune system), and TSPAN14 (tetraspanin involved in glycoprotein trafficking/neutrophil degranulation, immune system) all mark a hematopoietic/lymphoid lineage identity. These cells have high constitutive demand for N-linked glycosylation of immune receptors and MHC molecules, consistent with increased reliance on GFPT1-driven UDP-GlcNAc supply for the hexosamine biosynthetic pathway feeding N-glycosylation (directly matching GFPT1's own annotated pathways: Asparagine N-linked glycosylation, UDP-GlcNAc synthesis).<br><br>2. Direct hexosamine-pathway/glycosylation enzymatic link (+): MFNG encodes a Fringe-family N-acetylglucosaminyltransferase that directly uses UDP-GlcNAc (the product of the GFPT1-initiated hexosamine biosynthetic pathway) to glycosylate Notch receptors during Golgi processing. Its co-selection as a Yes-associated gene mechanistically dovetails with cellular dependence on GFPT1-supplied UDP-GlcNAc pools.<br><br>3. PIM-kinase oncogenic signaling in hematologic malignancy (+): PIM1 and PIM2 are serine/threonine kinases downstream of IL-6/JAK/STAT3 and IL-2/STAT5 signaling, hallmark features of lymphoid/myeloma malignancies, and are known to promote biosynthetic/glycolytic programs that would increase flux through glucose/glutamine-dependent hexosamine biosynthesis, aligning with the same hematopoietic lineage captured in mechanism 1.<br><br>4. Mesenchymal/EMT transcriptional and cytoskeletal identity (-): GJA1 and PFN2 are annotated EMT-hallmark genes; FOS is an AP-1 immediate-early transcription factor classically induced in fibroblast/stromal and mesenchymal solid-tumor lines (seen repeatedly in the No example cell sentences such as TM-31, JL-1, SF268); MYO1C (Myogenesis hallmark, actin-based motor) and PLXNB1 (semaphorin-plexin signaling driving cell migration/growth-cone collapse) further support a mesenchymal, non-hematopoietic cytoskeletal/signaling program that is anti-correlated with the lymphoid GFPT1-dependent phenotype.<br><br>5. Collagen biosynthesis and TGF-beta/ECM axis (-): COL1A1 (collagen I, EMT hallmark, ECM organization), PXDN (peroxidasin, crosslinking of collagen fibrils), FKBP10 (collagen chaperone, FKBP65), LTBP3 and LTBP4 (latent TGF-beta binding proteins, elastic fibre/TGF-beta receptor signaling) together mark a fibroblast/stromal, ECM-producing solid-tumor identity, consistent with the collagen-rich No example cell sentences (TM-31, HGC-27, 93T449, SF268, JL-1), and orthogonal to the glycoprotein/immune-biosynthetic program that drives GFPT1 dependency.<br><br>6. Alternative UDP-sugar nucleotide metabolic branch (-): UGDH converts UDP-glucose to UDP-glucuronate, diverting glucose-derived nucleotide-sugar precursors away from the hexosamine biosynthetic/UDP-GlcNAc route that GFPT1 initiates. Its enrichment in the mesenchymal/solid-tumor (No) samples is consistent with these cells preferentially using glucuronidation/detoxification metabolism (Xenobiotic/Fatty Acid Metabolism hallmarks) rather than GFPT1-dependent hexosamine flux. |

| | | | | | | |
|---|---|---|---|---|---|---|
| Seen | GPR61 | 0.3752 | 0.7037 | 0.595 | ACTN1, ADGRG6, ADORA2B, AGRN, AHNAK, APOBEC3G, APOE, ASPH, B3GNT3, BBC3, BMP4, C3, CAV1, CCN1, CD248, CD55, CDC42BPB, CDH19, CLDN1, CNN1, CNN3, COBLL1, COCH, COL5A1, CPNE7, CST6, DUSP4, EPSTI1, FAM3C, FAP, HSPA1A, IFITM3, IGFBP1, INF2, IRF6, KDELR3, KRT5, LAMC1, LDAF1, LDLR, LPXN, MELTF, MET, MUC20, MX1, NBEAL2, NEDD4, NELL2, OSBPL10, OSTM1, PAPSS2, PARP14, PDLIM5, PLCB4, PPIC, PRKAG2, PTK2B, RAB34, RBM47, RBP7, RBPMS, RCN3, RGS4, RHBDF1, RHOB, SEMA6B, SLC25A24, SNCG, STX3, SULT1A1, TENM2, TGFA, TMEM35B, TNS3, TNS4, TP63, TPM1, TPM2, TRIP10, TUBB2B, UBE2E2, UTRN, XAF1 | 1. Epithelial/squamous differentiation identity (+): KRT5, CLDN1, TP63, CDH19, MUC20, and CST6 are canonical markers of keratinocyte/squamous epithelial differentiation and apical junction/barrier biology (keratin cytoskeleton, tight junctions, p63-driven squamous master regulation, cadherin-19 adhesion, mucin glycoprotein, cystatin-M epidermal barrier protease inhibitor). Their enrichment matches the clearly epithelial/carcinoma lineage of the Yes samples (keratin/claudin/EPCAM-rich transcriptomes).<br><br>2. EMT-associated cytoskeletal and ECM remodeling (+): ACTN1, CNN1, CNN3, TPM1, TPM2, AGRN, COL5A1, LAMC1, AHNAK, CDC42BPB, TRIP10, FAM3C, UTRN, SNCG, CD248, COBLL1, RCN3, and PPIC together describe a mesenchymal/matrix-secreting, actomyosin- and Rho-GTPase-linked cytoskeletal program (actinin, calponins, tropomyosins, laminin/collagen/agrin ECM components, collagen-folding chaperones RCN3/PPIC, CDC42-effector kinase, stromal marker CD248). This fits the EMT/invasive phenotype seen broadly across the Yes example transcriptomes (VIM, FN1, LAMC2, COL1A1/COL5A1-rich signatures).<br><br>3. MET/EGFR-family receptor-tyrosine-kinase growth-factor signaling (+): MET, TGFA (an EGFR ligand), CAV1 (scaffolds and traffics RTKs at the membrane), and NEDD4 (regulates receptor ubiquitination/turnover) form a coherent growth-factor receptor signaling axis; MET itself appears prominently and recurrently in the Yes example cell sentences, supporting a real receptor-signaling link to dependency.<br><br>4. GPCR-linked signaling network paralleling the orphan-GPCR target (+): ADORA2B, C3, and ADGRG6 are receptors/ligands operating through classical GPCR signal transduction (GPCR ligand binding, G-alpha(s)/G-alpha(i) signaling, adhesion-GPCR family member). Although GPR61 itself has no annotated pathway, these genes' shared membership in GPCR signal-transduction machinery is the most direct mechanistic analogy available to the orphan GPCR target.<br><br>5. Hypoxic/glycolytic metabolic adaptation (+): KDELR3 and CCN1 belong to the Hypoxia/Glycolysis/UPR hallmark gene sets, consistent with a hypoxic-adapted solid-tumor phenotype typical of epithelial cancer lines.<br><br>6. Interferon-stimulated/antiviral gene program (+): APOBEC3G, EPSTI1, IFITM3, MX1, PARP14, XAF1, and IRF6 constitute a coordinated interferon-alpha/gamma response module, mirroring the ISG15/IFI27/IFITM-rich signatures recurrent across the Yes example cell sentences.<br><br>7. Lipid/sterol metabolism and membrane trafficking (+): LDLR, LDAF1, OSBPL10, RAB34, SLC25A24, CPNE7, PRKAG2, RBP7, and SULT1A1 form a lipid-handling/metabolic rewiring module (LDL uptake, lipid-droplet assembly factor, sterol/phospholipid transport, AMPK energy sensing, retinol binding, sulfonation), consistent with altered lipid metabolism frequently accompanying proliferative epithelial cancer states.<br><br>8. Ion transport/lysosomal channel regulation (+): ASPH and OSTM1 share "stimuli-sensing channel"/ion-homeostasis annotation, suggesting a minor shared ion-transport/organelle-channel regulatory axis.<br><br>9. Proteostasis/stress-chaperone response (+): HSPA1A represents the heat-shock/unfolded-protein stress response often co-activated in highly proliferative, stressed epithelial tumor cells.<br><br>10. Hematopoietic/immune-lineage signaling and effector machinery (-): PTK2B (Pyk2, central to leukocyte integrin/antigen-receptor signaling), STX3 (vesicle traffic in interleukin/phagocytic signaling), NBEAL2 (platelet/neutrophil granule biogenesis), LPXN (leupaxin, leukocyte/osteoclast adhesion signaling), DUSP4 (MAPK off-switch in TLR/immune signaling), UBE2E2 (MHC class I antigen presentation), and CD55 (complement regulator highly expressed on hematopoietic cells) collectively mark the hematopoietic/lymphoid-myeloid lineage identity that dominates the No examples (immune/leukocyte transcriptomes).<br><br>11. Counter-regulation of MET/EGFR-ligand shedding and adhesion turnover (-): TNS3 and TNS4 (tensins that physically interact with MET and modulate integrin-based adhesion disassembly) and RHBDF1 (iRhom1, regulator of ADAM17-dependent shedding of EGFR ligands such as TGFA) oppose the MET/TGFA-driven RTK axis that is positively linked to Yes, providing a plausible inverse regulatory counterpart.<br><br>12. Stress-induced/tumor-suppressive GTPase and GPCR-signal attenuation (-): RHOB (stress/apoptosis-promoting Rho GTPase antagonistic to pro-invasive Rho signaling), RGS4 (terminates G-protein/GPCR signaling), and PLCB4 (canonical Gq-PLC effector) plausibly dampen the GPCR- and Rho-GTPase-driven cytoskeletal program positively linked to GPR61 dependency in the Yes direction. |

| | | | | | | | |
|---|---|---|---|---|---|---|---|
| Seen | GRHL2 | | 0.0841 | 0.8438 | 0.8472 | JUP, PFKM, PRSS8, SPINT1 | 1. Epithelial-junction/differentiation program (+): GRHL2 is a master transcription factor that establishes and maintains epithelial identity by driving expression of tight/adherens-junction and cornified-envelope differentiation genes, and by antagonizing EMT programs. JUP (plakoglobin) is a core desmosomal/adherens-junction protein (Apical Junction hallmark) whose expression marks maintenance of epithelial cell-cell adhesion architecture, consistent with a GRHL2-driven epithelial state that confers dependency on GRHL2. PRSS8 (prostasin) is a GPI-anchored serine protease central to terminal epithelial differentiation and cornified-envelope formation, a program classically linked to GRHL-family transcriptional output. SPINT1 (HAI-1) is the physiological inhibitor of matriptase (ST14) and acts in MET receptor activation signaling in epithelial cells, maintaining epithelial barrier integrity and proteolytic homeostasis; its positive association fits a GRHL2-dependent epithelial-identity axis in which epithelial differentiation/junctional genes co-occur with reliance on GRHL2 for lineage maintenance.<br><br>2. Loss of epithelial/metabolic reprogramming toward a non-epithelial state (-): PFKM encodes the muscle-type phosphofructokinase isoform (Myogenesis hallmark, Glycolysis pathway), whose expression is atypical for differentiated epithelial cells and instead reflects a more mesenchymal/myogenic-like metabolic program. Its negative association with GRHL2 dependency is consistent with cells that have drifted away from the GRHL2-maintained epithelial transcriptional program (and are therefore less reliant on GRHL2), paralleling the general epithelial(+)/mesenchymal(-) dichotomy expected for this epithelial master regulator. |
| Seen | H2BC8 | | 0.0544 | 0.7188 | 0.6053 | CORO1A | 1. Hematopoietic/immune-lineage identity (+): CORO1A encodes coronin 1A, a leukocyte-restricted actin-regulatory protein (annotated here under mTORC1 signaling and phagosomal-lysosomal regulation) that is a classic marker of hematopoietic/immune cells. Its positive association with dependency on the histone gene H2BC8 is consistent with the Yes-group cell sentences, which are dominated by myeloid/lymphoid/plasma-cell leukemia lines (e.g., AML, myeloma, lymphoid lines) expressing abundant immune-lineage transcripts (B2M, HLA class I/II, CD74, PTPRC-pathway genes, ITGAL, LCP1, LSP1, etc.), versus the No-group solid-tumor lines (sarcoma, glioma, gastric, osteosarcoma) that lack this hematopoietic signature. Thus CORO1A likely functions as a lineage/context marker correlating with the proliferative, chromatin-replication-dependent dependency on canonical histone H2BC8 in blood-lineage cancers, rather than reflecting a direct shared pathway with histone biology itself. |
| Seen | HNF1B | Developmental Biology | 0.1186 | 0.8333 | 0.75 | ANXA4, PCBD1, SPTBN1 | 1. Direct HNF1-complex cofactor and HNF1B-driven epithelial/renal transcriptional program (+): PCBD1 is literally DCoH, the dimerization cofactor of HNF1-alpha/HNF1-beta that stabilizes the HNF1B homodimer and potentiates its transactivation activity — making its expression a near-direct biochemical partner of the target protein itself, and a plausible marker of cells with an intact, active HNF1B transcriptional module (hence predicting dependency). ANXA4 is a well-documented downstream marker/target gene of the HNF1B-driven differentiation program, classically co-expressed with HNF1B in renal, pancreatic-duct, and clear-cell (ovarian/endometrial) epithelial lineages that rely on HNF1B for identity; its presence marks cells in which the HNF1B network is active and functionally wired, consistent with dependency on HNF1B itself.<br><br>2. Nephron/renal-epithelial cytoskeletal scaffold linked to kidney-lineage identity (+): SPTBN1 (beta-II-spectrin) is annotated with "Nephrin family interactions," a pathway specific to the kidney glomerular slit-diaphragm/podocyte cytoskeleton — thematically overlapping with HNF1B's own documented role in nephron development even though not a formally shared Reactome entry. Its membrane-cytoskeleton scaffolding function in epithelial cells of renal/urogenital lineage fits a model in which cells retaining nephron-associated structural programs are the ones most dependent on HNF1B for maintaining that identity. |

| | | | | | | | | |
|---|---|---|---|---|---|---|---|---|
| Seen | IRF4 | Allograft Rejection, IL-2/STAT5 Signaling, Interferon Gamma Response | Developmental Biology, Disease, Immune System | 0.0706 | 0.8906 | 0.9531 | ADD3, AKR1C3, CABLES1, EDNRB, FMNL1, FUCA2, IRF4, ITGA5, LYL1, MFNG, NNT, NT5DC2, PLAUR, PROM1, SDC4, SERPINE1, SPTBN1, STXBP1, TFPI, UNC93B1, VCL, WIPI1, ZYX | 1. Core lineage-defining transcription factor (+): IRF4 itself is the strongest positive feature, consistent with it being both the dependency gene and the master transcription factor driving plasma-cell/lymphoid identity programs (interferon, IL-2/STAT5, allograft-rejection hallmarks) in the multiple-myeloma and lymphoma lines that score "Yes."<br><br>2. Hematopoietic/plasma-cell membrane-cytoskeleton program (+): ADD3 (adducin, a spectrin-actin junction protein) and SPTBN1 (beta-spectrin) are structural partners of the spectrin-actin membrane skeleton that is a hallmark of blood-cell (erythrocyte/lymphocyte/plasma-cell) membranes, providing the deformability and polarity needed for circulating/secretory hematologic cells. FMNL1, a leukocyte-enriched formin that drives RHO/CDC42/RAC1-dependent actin remodeling, supports migration and polarization of immune cells, reinforcing a hematopoietic cytoskeletal identity that co-occurs with IRF4-dependent lymphoid/plasma-cell biology.<br><br>3. Notch-linked lymphoid differentiation signal (+): MFNG, a fringe glycosyltransferase that modifies NOTCH receptors during Golgi processing, ties into Notch signaling, which cooperates with and can induce IRF4-driven B-cell/plasma-cell differentiation programs, supporting its positive association with IRF4 dependency.<br><br>4. Secretory/proteostasis machinery for antibody-producing cells (+): STXBP1 (Munc18-1), part of the SNARE-associated vesicle-fusion machinery, and WIPI1, an autophagy/unfolded-protein-response component, both support the massive secretory and ER-quality-control demands of immunoglobulin-secreting plasma cells, consistent with their enrichment in IRF4-dependent myeloma lines.<br><br>5. Mitochondrial oxidative metabolism supporting plasma-cell energetics (+): NNT, a mitochondrial transhydrogenase linked to oxidative phosphorylation and redox balance, reflects the high mitochondrial/OXPHOS demand of antibody-secreting plasma cells, fitting the metabolic phenotype of IRF4-dependent myeloma/lymphoma lines.<br><br>6. EMT/ECM-adhesion mesenchymal identity (-): ITGA5 (fibronectin receptor), SDC4 (syndecan-4 proteoglycan), SERPINE1 (PAI-1), PLAUR (uPAR), VCL (vinculin, focal adhesion/apical junction), ZYX (zyxin, apical junction/focal adhesion), and TFPI (hemostasis pathway) collectively mark a mesenchymal, ECM-engaged, adherent solid-tumor phenotype (EMT and TNF-NFkB/hypoxia hallmarks) that is biologically distant from the lymphoid/plasma-cell state driven by IRF4, explaining their negative association with dependency.<br><br>7. Non-lymphoid stem/innate-immune identity (-): PROM1 (CD133), a stem-cell marker typical of epithelial/neural/solid-tumor progenitors, and UNC93B1, required for endosomal TLR trafficking in myeloid/dendritic-cell innate immunity, both mark lineages distinct from the terminally differentiated B-cell/plasma-cell state that depends on IRF4, consistent with their negative association. |

| | | | | | | | | |
|---|---|---|---|---|---|---|---|---|
| Seen | ITGAV | Androgen Response, Angiogenesis, Epithelial Mesenchymal Transition, IL-2/STAT5 Signaling | Cellular responses to stimuli, Developmental Biology, Extracellular matrix organization, Hemostasis, Immune System, Signal Transduction | 0.4687 | 0.7976 | 0.7839 | ADAMTSL1, ADCY6, AGAP3, AIG1, AK1, AK5, AKAP12, AKR7A3, ANXA4, ARHGAP23, ARHGAP4, BEX2, C1QL1, C1R, CACNG4, CADM3, CALD1, CD47, CGN, CHAC1, CHPF, CLDN7, CNN1, COCH, COL4A2, CP, CRAT, CST6, CYFIP1, CYGB, DAB2, DECR1, DIPK1B, DYRK1B, ENAH, EPHA4, EXT1, FBN1, FN1, FOS, FOSB, FOXA3, FST, GAA, GALNT14, GJB3, GNE, GNG2, GPX1, HAS3, HBB, HEG1, HEY1, HIP1R, HLA-F, HOMER2, IFI44, IFNLR1, IFTAP, IGFN1, IL1B, INPP4B, ITGA6, KLHL5, KLK6, KMO, KRT5, LAMB3, LHFPL2, LOXL4, MACROH2A2, MAP3K20, MFAP5, MISP3, MXRA7, MXRA8, MYH14, NAV3, NFATC2, NPTX2, OCLN, OPHN1, OPN3, PAPLN, PARP14, PDGFC, PEA15, PIGR, PKD2, PLK2, PLXNA1, PMP22, POLR3G, PRSS23, RAB17, RAPGEF3, S100A10, S1PR1, SCARB2, SCD5, SELENOM, SH2D3A, SH2D3C, SIX1, SLC38A5, SMAD7, SMYD3, SNAI2, SOX2, SPINK4, SPON1, ST6GALNAC1, STARD13, TACSTD2, TAX1BP3, THSD4, TLCD4, TMEM54, TNFRSF12A, TNS1, TRAF3IP3, TRIP10, TSPAN4, TUBA1A, TWSG1, UACA, UPK2, USP9Y, VWA1, ZNF117, ZNF254 | 1. ECM structural/matrix component program (+): FN1, COL4A2, and FBN1 are documented ITGAV ligands/partners (Integrin cell surface interactions, Laminin interactions, Molecules associated with elastic fibres) and both FN1 and COL4A2/FBN1 share the EMT hallmark with the target, consistent with ITGAV-dependent cells building/depending on the same ECM network the receptor engages. MFAP5 (shares "Molecules associated with elastic fibres" and the EMT hallmark) and LOXL4 (collagen/elastic-fibre crosslinking) extend this elastic-fibre/ECM-crosslinking axis. SPON1 and VWA1 are secreted ECM glycoproteins, CHPF and EXT1 generate glycosaminoglycan/heparan-sulfate chains that decorate proteoglycans used in integrin-ECM interactions, and MXRA8 ("matrix remodeling associated") plausibly belongs to the same ECM-remodeling program.<br><br>2. EMT-associated transcriptional/morphologic program (+): CALD1 (EMT hallmark, actomyosin/smooth-muscle contractility), SNAI2 (master EMT transcription factor, EMT hallmark), DAB2 (EMT hallmark, endocytic adaptor implicated in TGF-beta/EMT signaling), PMP22 (EMT hallmark) and TNFRSF12A (EMT hallmark, Fn14 receptor linked to invasive/mesenchymal phenotypes) together mark a mesenchymal transcriptional state that would be expected to co-occur with ITGAV dependency. OCLN, annotated to "EMT during gastrulation," is included here as a junctional gene whose pathway membership ties it to EMT-related remodeling rather than classic epithelial stability.<br><br>3. TGF-beta/SMAD signaling downstream of integrin engagement (+): CGN (TGF-beta receptor signaling in EMT) and SMAD7 (TGF-beta receptor signaling pathway component) reflect activation of the TGF-beta axis, which ITGAV (via "TGF-beta receptor signaling activates SMADs") helps activate from latent ECM-bound TGF-beta.<br><br>4. Rho-GTPase–driven cytoskeletal/focal-adhesion remodeling (+): TNS1 (tensin, direct integrin-focal adhesion linker protein), PLXNA1 (semaphorin signaling explicitly annotated to inhibit/modulate integrin adhesion), ENAH (actin polymerization regulator, Mena), MYH14 (RHO GTPase-activated motor protein, ROCK/PAK/PKN effectors), ARHGAP23 (RAC1/RHOA GTPase cycle), TAX1BP3 (RHO GTPase effector, Rhotekin/Rhophilin pathway), AKAP12 (RHOD/RHOF GTPase cycle, shares Androgen Response hallmark) and EPHA4 (ephrin-mediated cytoskeletal repulsion/migration) collectively indicate active Rho-family GTPase signaling supporting integrin-linked cytoskeletal dynamics.<br><br>5. AP-1 immediate-early response to adhesion signaling (+): FOS and FOSB, canonical AP-1 immediate-early genes induced downstream of integrin/ECM engagement and growth-factor signaling, fit as transcriptional readouts of active adhesion signaling in dependent cells.<br><br>6. Mesenchymal/stromal growth-factor signaling (+): PDGFC, a PDGF-family ligand associated with stromal/mesenchymal signaling and fibrosis, plausibly co-occurs with the ECM/EMT-driven ITGAV-dependent state.<br><br>7. Epithelial junctional/differentiation identity (-): CADM3 (Apical Junction, adherens junction), CLDN7 (Apical Junction, tight junction), GJB3 (gap junction), GALNT14 (mucin-type O-glycosylation, epithelial secretory function), KRT5 (keratin, epithelial cytoskeleton), PIGR (polymeric Ig receptor, epithelial transcytosis), TACSTD2 (epithelial surface marker TROP2), ITGA6 (laminin-binding integrin that forms hemidesmosomes with basal epithelial identity, an alternative adhesion system to ITGAV), and LAMB3 (laminin/hemidesmosome component, shares "Laminin interactions" with the target) together mark a differentiated epithelial-junctional state that is mutually exclusive with the mesenchymal, ITGAV-dependent phenotype.<br><br>8. TGF-beta/Activin antagonism (-): FST (follistatin) inhibits Activin/TGF-beta superfamily signaling, opposing the EMT/TGF-beta axis that promotes ITGAV dependency, fitting its enrichment in non-dependent samples.<br><br>9. Integrin-inhibitory/adhesion-dampening signaling (-): CD47 (shares "Integrin cell surface interactions" and "Neutrophil degranulation" with the target; thrombospondin-CD47 signaling is known to restrain integrin activation) and RAPGEF3 (Epac/Rap1 pathway annotated to "Integrin signaling," generally linked to inside-out integrin inactivation) plausibly act as negative regulators counteracting ITGAV-driven adhesion.<br><br>10. RhoGAP-mediated attenuation of Rho-GTPase/cytoskeletal signaling (-): ARHGAP4, STARD13, and OPHN1 are all Rho-family GAPs (CDC42/RAC1/RHOA GTPase cycle) that inactivate the same GTPases that drive integrin-linked cytoskeletal remodeling in the Yes-direction mechanism above; their association with non-dependent samples is consistent with dampened Rho-GTPase output. |

| | | | | | | | | |
|---|---|---|---|---|---|---|---|---|
| Seen | JUN | Apoptosis, Epithelial Mesenchymal Transition, Hypoxia, IL-6/JAK/STAT3 Signaling, TNF-alpha Signaling via NF-kB, p53 Pathway | Cellular responses to stimuli, Developmental Biology, Disease, Gene expression (Transcription), Immune System, Signal Transduction | 0.1865 | 0.8235 | 0.7867 | ACSL4, ADGRV1, AKR1C2, ALPP, ANPEP, ARRDC3, ASAP1, ATP9A, AXL, BMF, BTG1, C1S, C3, CD109, CHMP4C, CKB, COL6A1, COL6A2, CRLF1, CTSC, DKK3, DMKN, EDIL3, ENO2, FADS3, FAM210B, FGD3, FGFR1, FJX1, FN1, FSTL1, GABRP, GLIPR1, H2BC8, H4C8, IGFBP6, IL1A, ITGA5, JUP, LOXL2, LPCAT1, LRATD2, LRP11, MBP, MICAL2, NDST1, NNMT, P4HA2, PARP8, PLK2, PRAME, PTGIS, RAB32, RTL8A, SAMD9, SAT2, SERPINE1, SPARC, SPRY2, STAT6, STEAP3, TMC6, TMPRSS11E, TNFRSF1A, UAP1 | 1. Mesenchymal/EMT and ECM-remodeling program (+): AXL, ANPEP, COL6A1, COL6A2, EDIL3, ENO2, FN1, FSTL1, GLIPR1, ITGA5, LOXL2, NNMT, SERPINE1, SPARC, ACSL4, DKK3, ASAP1, NDST1, and P4HA2 all belong to—or are closely tied to—the Epithelial-Mesenchymal Transition hallmark that JUN itself carries. JUN/AP-1 is a master transcriptional driver of mesenchymal, invasive and stress-adapted cell states; collagen/ECM structural genes (COL6A1/COL6A2, P4HA2, NDST1), ECM glycoproteins and proteases (FN1, SPARC, FSTL1, LOXL2, SERPINE1, EDIL3, ITGA5), the mesenchymal RTK AXL, the metabolic/mesenchymal markers ACSL4, NNMT, ENO2, GLIPR1, ANPEP, and the stromal Wnt-antagonist DKK3 and invasive regulator ASAP1 all co-mark the same EMT-high, JUN-dependent transcriptional state, explaining their positive association with JUN dependency.<br><br>2. AP-1/JNK-MAPK and NF-κB-driven stress/inflammatory signaling (+): IL1A, TNFRSF1A, FJX1, PLK2 and STEAP3 directly share Reactome/hallmark annotations with JUN (SASP, TNF-α/NF-κB, p53, IL6/JAK/STAT3 signaling), consistent with JUN/AP-1 acting downstream of TNF-receptor and cytokine signaling to drive a senescence/inflammatory secretory phenotype. FGFR1 shares the MAPK family signaling cascade with JUN, representing an upstream RTK activator of the JUN/AP-1 axis; FGD3 lies in the "NRAGE signals death through JNK" pathway, directly feeding into JNK-JUN signaling; PTGIS, C1S and C3 reflect downstream eicosanoid/complement components of an AP-1/NF-κB-driven inflammatory secretory program.<br><br>3. Apoptotic priming (+): BMF and IGFBP6 both carry the Apoptosis hallmark shared with JUN, consistent with JUN/AP-1's established role in promoting pro-apoptotic transcriptional programs (e.g., BH3-only protein activation) in cells that remain dependent on it.<br><br>4. Epithelial/junctional identity opposing JUN dependency (-): JUP (plakoglobin, Apical Junction hallmark) marks stable epithelial cell-cell junctions, the mechanistic opposite of the EMT/mesenchymal state favored by JUN; DMKN (dermokine) is a marker of terminally differentiated squamous/epithelial cells; CKB and AKR1C2 are associated with luminal/differentiated epithelial metabolic programs (creatine/estrogen-response and xenobiotic/bile-acid metabolism, respectively). Enrichment of these epithelial-differentiation genes marks a transcriptional state antagonistic to the mesenchymal, AP-1-driven program that defines JUN dependency.<br><br>5. MAPK/AP-1 pathway restraint (-): SPRY2 is a canonical negative-feedback regulator of FGF/EGFR-MAPK signaling, directly dampening the upstream kinase cascade that activates JUN/AP-1; its presence in non-dependent lines is mechanistically consistent with reduced engagement of the JUN-driven signaling axis.<br><br>6. Growth-arrest/anti-stress transcriptional program (-): BTG1 shares the Hypoxia, TNF-α/NF-κB and p53 hallmarks with JUN but acts as an anti-proliferative transcriptional corepressor (FOXO-mediated cell-cycle gene regulation); its association with non-dependent lines suggests a quiescent/growth-arrested state that counteracts the proliferative, AP-1-driven stress program JUN cells rely on. |

| | | | | | | | | |
|---|---|---|---|---|---|---|---|---|
| Seen | KLF5 | Myogenesis | Developmental Biology | 0.2734 | 0.849 | 0.808 | ABLIM1, ACP6, ASPH, ATP1A3, BCAT1, C16orf74, C19orf33, CALB1, CAPN8, CEP170, CFAP251, CLDN1, CMPK2, CSF3, CTNND1, CXCL14, DLG4, DPYSL2, FARP1, FERMT1, GALNT3, HERC6, HK1, HPCAL1, IGFBP3, IL11RA, ITGAV, JUP, KCNE4, KLF5, LAMB3, LINGO1, MARCHF9, MBOAT2, MDFIC, MSN, MT1A, MTARC1, MYO6, NCF2, NEO1, NKX2-1, NPTXR, OLFM2, PDLIM2, PGF, PLCH2, PLXNB2, PRSS22, PTPRK, RIN1, SERPINB5, SLC15A3, SLC22A31, SLC31A2, SPANXA1, SPINT2, SPRR2A, SPRR2D, TNS2, TRMT9B, TSPAN13, TSPAN8, ZNF703 | 1. Epithelial junctional/cell-adhesion complex identity (+): CLDN1 (tight-junction protein), CTNND1/p120-catenin and JUP/plakoglobin (adherens/desmosomal junction components, Apical Junction hallmark), LAMB3 and FERMT1 (laminin/kindlin hemidesmosome-focal adhesion components anchoring basal epithelium), ITGAV (integrin mediating epithelial-ECM adhesion), and SPINT2 (HAI-2, protease inhibitor maintaining epithelial barrier integrity and regulating MET/HGF signaling). These reflect the intact epithelial junctional architecture that KLF5-dependent carcinoma lines (bladder, GI) retain.<br><br>2. KLF5-centered epithelial transcriptional/oncogenic network (+): KLF5 itself (autocorrelation of high expression/activity with dependency) together with ZNF703, a closely analogous amplified epithelial-proliferation transcription factor acting in the same oncogenic luminal/basal epithelial transcriptional program.<br><br>3. Epithelial secretory, barrier, and growth-factor receptor signaling program (+): GALNT3 (mucin-type O-glycosylation, epithelial secretory function), TSPAN8/TSPAN13 (epithelial tetraspanins organizing membrane adhesion complexes), SERPINB5/maspin (epithelial/myoepithelial-restricted tumor-suppressor serpin), PRSS22 (epithelial serine protease, barrier/cornification), MT1A (metallothionein highly expressed in differentiated GI/renal epithelium), NEO1 (netrin receptor active in intestinal/epithelial crypt differentiation, same Developmental Biology category as KLF5), IL11RA (IL-6 family cytokine receptor driving GI epithelial regeneration/STAT3 signaling, relevant to the gastric/colon lines in the Yes set), and C19orf33/C16orf74 (uncharacterized but recurrently co-expressed with the keratin/claudin epithelial signature across all KLF5-dependent lines).<br><br>4. Shared Myogenesis-hallmark differentiation module (+): ABLIM1, IGFBP3, and PLXNB2 explicitly share the Myogenesis hallmark with KLF5, linking them to the same developmental/differentiation transcriptional module (cytoskeletal remodeling, growth regulation, and keratinocyte/squamous differentiation signaling via PLXNB2) that KLF5 itself occupies.<br><br>5. EGFR receptor trafficking/down-regulation regulators (+): RIN1 (RAB5 GEF implicated in EGFR endocytic trafficking) and PTPRK (receptor tyrosine phosphatase annotated to the EGFR down-regulation pathway), consistent with epithelial growth-factor receptor signaling context in which KLF5 operates downstream.<br><br>6. Differentiated epithelial ion-transport/physiology genes (+): ATP1A3 (Apical Junction hallmark, Na/K-ATPase ion transport), KCNE4 (K+ channel subunit), ASPH (ion homeostasis), and CALB1 (calcium-binding protein typical of specialized GI/renal/urothelial epithelium) reflect the differentiated ion-handling physiology of the epithelial carcinoma lines dependent on KLF5.<br><br>7. Hematopoietic/immune lineage identity (-): CMPK2 and HERC6 (interferon-stimulated genes), CSF3 (G-CSF/myeloid growth-factor signaling), SLC31A2 and SLC15A3 (immune/macrophage-associated transporters), MARCHF9 (MHC-I immune receptor regulation), MSN/moesin (ERM protein characteristic of leukocytes), BCAT1 (branched-chain amino acid catabolism enriched in myeloid leukemia), HK1 (glycolytic enzyme highly expressed in blood cells), and PDLIM2 (NF-κB regulator active in immune cells) — all consistent with the leukemia/lymphoma lines populating the No group, which lack epithelial KLF5 dependency.<br><br>8. Mesenchymal/stromal identity (-): CXCL14 (stromal fibroblast chemokine), PGF (VEGF-family stromal/angiogenic factor), and FARP1 (Rho-GTPase cycle regulator for mesenchymal cytoskeletal motility) match the collagen/FN1/VIM-rich mesenchymal signature seen in non-dependent (e.g., LPS6) samples.<br><br>9. Alternative epithelial-lineage master transcription factor (-): NKX2-1 (lung/thyroid epithelial master regulator) marks a distinct epithelial differentiation program not reliant on KLF5, consistent with mutually exclusive lineage-specifying transcriptional circuits.<br><br>10. Terminal squamous cornification markers (-): SPRR2A and SPRR2D, late terminal-differentiation/cornified-envelope genes, inversely track with KLF5-driven proliferative epithelial dependency, consistent with KLF5 sustaining a progenitor/proliferative rather than terminally differentiated squamous state. |
| Seen | LRP8 | | Hemostasis, Metabolism, Sensory Perception | 0.0512 | 0.9 | 0.9091 | ANXA4, CCND1, CTTN, FKBP9, H1-0, INSIG1, LAMB2, PCK2, PLK2, PON2, TMBIM1, TNFRSF12A, UAP1 | 1. Cholesterol/lipid-metabolism regulation (+): INSIG1 is a core regulator of SREBP-driven cholesterol/lipid biosynthesis (Regulation of cholesterol biosynthesis by SREBP). LRP8 (ApoER2) itself is annotated for lipoprotein/cholesterol-related pathways (Platelet sensitization by LDL, Retinoid metabolism and transport), so a gene controlling intracellular sterol-sensing and lipoprotein-receptor pathway activity is mechanistically coherent with cells that depend on LRP8-driven lipid uptake/signaling for survival.<br><br>2. Epithelial/ECM/solid-tumor identity (-): ANXA4 (epithelial calcium-binding annexin enriched in carcinoma cell lines), CCND1 (cyclin D1, a canonical epithelial/solid-tumor proliferative and 11q13-amplicon gene), CTTN (cortactin, co-amplified with CCND1 at 11q13, drives actin-based motility/invasion in epithelial carcinomas), LAMB2 (laminin subunit, core basement-membrane/ECM structural component of epithelial tissue), and TNFRSF12A (Fn14, a well-established EMT/mesenchymal-invasive marker in solid tumors) together mark an epithelial/mesenchymal solid-tumor transcriptional program. Since the Yes/sensitive samples are overwhelmingly hematopoietic/lymphoid lineage lines and the No/resistant samples are epithelial carcinoma lines, high expression of this epithelial/ECM/EMT gene module plausibly reflects a lineage context in which LRP8 is not a dependency, consistent with its negative sign. |

| | | | | | | | | |
|---|---|---|---|---|---|---|---|---|
| Seen | MDM2 | p53 Pathway | Cell Cycle, Cellular responses to stimuli, Disease, Gene expression (Transcription), Metabolism of proteins, Neuronal System, Signal Transduction | 0.4074 | 0.7235 | 0.7175 | CDKN1A, MDM2 | 1. p53 pathway autoregulation / p53 pathway activity (+): CDKN1A is a canonical p53 transcriptional target and cell-cycle inhibitor that is induced downstream of p53 activation; its co-selection alongside MDM2 reflects a coherent p53-axis signature, since both genes sit in the same Reactome "Regulation of TP53" / p53 Pathway network (Cell Cycle Checkpoints, AKT phosphorylates targets in the cytosol, Constitutive Signaling by AKT1 E17K in Cancer, Signaling by ALK fusions). High baseline CDKN1A expression marks cells with an intact, active p53-CDKN1A-MDM2 feedback loop, making them dependent on MDM2 to keep p53 in check — consistent with increased sensitivity (dependency) to MDM2 loss/inhibition.<br><br>2. MDM2 self-selection / autoregulatory feedback (+): MDM2 itself is selected as a positive predictor of its own dependency, reflecting the well-known autoregulatory feedback loop in which MDM2 is transcriptionally induced by p53 and in turn degrades p53 (Regulation of TP53 Degradation, Stabilization of p53, Ub-specific processing proteases). Elevated baseline MDM2 expression indicates cells relying heavily on this negative-feedback circuit to restrain active, likely wild-type, p53 — these cells are predicted to be most dependent on continued MDM2 function, directly explaining the positive association. |
| Seen | MED23 | | Developmental Biology, Disease, Gene expression (Transcription), Metabolism | 0.1848 | 0.7206 | 0.6447 | AK1, APOBEC3G, BCHE, BIK, C1R, C1S, CA12, CD74, CDC42EP1, CIBAR1, CMBL, CSAG3, CYBA, ELK3, ELOVL4, FADS1, FCRLA, FRMD6, IFITM1, LDLR, LPXN, LRP11, LTBP2, MFGE8, NXN, P3H2, PRXL2A, RASD1, RHOD, RHOF, RRAS, S100A8, SH3YL1, SLC12A7, SLC6A8, SLFN11, SLFN5, STAT5A, TAGLN, TFPI2, TGFA, THBS2, TRAPPC6A, UACA, ZNF738 | 1. EGFR/Ras–MAPK–ELK1 growth-factor signaling feeding MED23-dependent transcription (+): TGFA encodes the EGFR ligand TGF-alpha, which activates EGFR→RAS→RAF→ERK signaling that converges on the ternary-complex factor ELK1. MED23 is the specific Mediator subunit documented to be required for ELK1/SRF-dependent, Ras-MAPK-driven immediate-early gene transcription downstream of EGF/Ras signaling. Cells with high TGFA/EGFR-pathway activity would be expected to rely more heavily on MED23 to execute this transcriptional output, consistent with its positive association with dependency.<br><br>2. Rho/Rac-family GTPase and NADPH-oxidase signal transduction converging on growth-factor-responsive transcription (+): CDC42EP1 (a CDC42 effector feeding RAC1/2/3, RHOG/J/Q GTPase cycles), RHOF (its own Rho-family GTPase cycle), and CYBA (a NADPH-oxidase subunit operating through RAC/RHO GTPase activation) all sit within the broader small-GTPase signaling network that parallels and reinforces Ras-driven, growth-factor-responsive transcriptional programs of the type that require MED23/ELK1-mediated Mediator engagement.<br><br>3. Growth-signaling-antagonizing Ras/Rho paralogs and innate-immune NADPH-oxidase/neutrophil components (-): RRAS (which inhibits integrin adhesion/migration signaling via Sema3A-Plexin and Sema4D pathways) and RHOD (which antagonizes RhoA-driven actin/stress-fiber dynamics) represent GTPase paralogs that can dampen or diverge from the canonical Ras/Rho signaling axis feeding MED23-dependent transcription. S100A8, which participates in the same "RHO GTPases Activate NADPH Oxidases" pathway shared with CYBA but marks an innate-immune/neutrophil granule program rather than growth-factor signaling, tracks with non-dependency, mirroring the opposite pole of mechanism 2.<br><br>4. Lipid/adipogenic metabolic differentiation program overlapping MED23's own adipogenesis-linked transcriptional role (-): MED23 is directly annotated to "PPARA activates gene expression" and to epigenetic/transcriptional regulation of adipocyte differentiation. FADS1 shares the exact "PPARA activates gene expression" Reactome pathway with MED23; CMBL carries the Adipogenesis hallmark; ELOVL4 (very-long-chain fatty acyl-CoA synthesis) and LDLR (cholesterol homeostasis) extend this same lipid-metabolic/differentiation theme. Their negative association suggests that cells engaged in this MED23-linked differentiated lipid-metabolic transcriptional program are less reliant on MED23 for proliferative dependency, perhaps reflecting a differentiated/non-proliferative state rather than growth-factor-driven transcription.<br><br>5. Alternative/competing ETS-family and generic transcriptional-machinery usage (-): ZNF738 shares the "Generic Transcription Pathway" annotation directly with MED23, implicating it in the same general RNA Pol II transcriptional machinery, while ELK3 is an ETS/ternary-complex-factor family member closely related to ELK1, the transcription factor MED23 specifically coactivates downstream of Ras-MAPK signaling. High expression of these alternative transcription-factor/machinery components may reflect use of MED23-independent or compensatory transcriptional routes, consistent with their negative association with dependency. |

| | | | | | | | | |
|---|---|---|---|---|---|---|---|---|
| Seen | MTHFD1 | Xenobiotic Metabolism | Metabolism | 0.2542 | 0.7609 | 0.6127 | AHR, CAPG, CEMIP2, CENPV, CMBL, CORO1A, CRIP1, CSRP1, CTSL, CXCR4, DKK3, EMP2, ENAH, EPAS1, FKBP9, FN1, GABARAPL1, GIPC1, GJA1, LIMD2, NHERF2, NPIPB4, PMP22, RAB13, S100A1, SERPINH1, STARD10, ZNF22 | 1. Hematopoietic/lymphoid lineage identity (+): CORO1A (coronin 1A, a hematopoietic-restricted actin regulator highly expressed in lymphocytes/myeloid cells, consistent with mTORC1/immune signaling annotation), CXCR4 (canonical leukocyte/lymphoid chemokine receptor driving homing and survival signaling in leukemia/lymphoma cells), CRIP1 (LIM-domain zinc-binding protein enriched in lymphocytes and erythroid cells), CAPG (macrophage/leukocyte actin-capping protein tied to immune cell motility, flagged with IL-2/STAT5 and Allograft Rejection hallmarks), and LIMD2 (leukocyte motility/NF-κB-associated scaffold protein enriched in hematopoietic cells). These genes mark the blood-lineage, suspension-growth phenotype typified by the Yes examples (PF-382, MOLM-14, C8166, AML-193, HuNS1), which are leukemia/lymphoma lines with the highest proliferative and nucleotide-synthesis demand that MTHFD1-driven one-carbon metabolism supports.<br><br>2. Proliferative/mitotic machinery (+): CENPV, a centromere-associated protein required for mitotic chromosome function, tracks with the high proliferation rate of the hematopoietic Yes lines, matching MTHFD1's essential role in supplying one-carbon units for thymidylate/purine synthesis during rapid DNA replication.<br><br>3. Mesenchymal/ECM-remodeling and stromal identity (-): FN1 (fibronectin, core EMT/ECM structural protein), SERPINH1 (HSP47, collagen-specific chaperone, EMT hallmark), CTSL (cathepsin L, collagen/ECM-degrading protease), GJA1 (connexin43, EMT hallmark gap-junction protein), PMP22 (EMT hallmark, Schwann/mesenchymal lineage marker), CSRP1 (cytoskeletal/smooth-muscle-associated LIM protein), DKK3 (Wnt antagonist enriched in stromal/fibroblastic tissue), CEMIP2 (hyaluronan/ECM-remodeling enzyme family member), ENAH (Mena, actin-regulatory protein driving lamellipodial/mesenchymal cell motility and invasion), EPAS1 (HIF2A, hypoxia/stemness transcription factor linked to glioma mesenchymal phenotype), and FKBP9 (ER chaperone supporting secretory/collagen-folding machinery) collectively mark the solid-tumor, ECM-rich, mesenchymal/stromal phenotype of the No examples (glioblastoma, osteosarcoma, breast cancer lines), consistent with lower reliance on MTHFD1-driven proliferative one-carbon flux.<br><br>4. Epithelial identity/polarity and membrane trafficking (-): EMP2 (epithelial membrane protein), NHERF2 (PDZ-domain scaffold regulating epithelial ion transporters), GIPC1 (basolateral receptor-trafficking scaffold for FGFR/TGFBR3), RAB13 (tight-junction-associated vesicle trafficking GTPase), and STARD10 (lipid-transfer protein enriched in differentiated luminal epithelial cells, e.g., breast cancer) together reflect adherent, polarized epithelial solid-tumor identity (as in CAMA-1), again distinguishing these lower-proliferation, lower one-carbon-demand lines from the hematopoietic Yes group.<br><br>5. Shared xenobiotic/metabolic hallmark overlap (-): GABARAPL1, an autophagy gene explicitly annotated as sharing the Xenobiotic Metabolism hallmark with MTHFD1, suggesting coordinate regulation within a shared metabolic/stress-response transcriptional program rather than a direct folate-pathway interaction, consistent with its negative association in the less MTHFD1-dependent solid-tumor lines. |

| | | | | | | | | |
|---|---|---|---|---|---|---|---|---|
| Seen | MYBL2 | E2F Targets, G2-M Checkpoint | Cell Cycle, Gene expression (Transcription) | 0.5277 | 0.7219 | 0.6519 | ABCA7, ACAT2, ACOT2, ACSF2, ACSS2, ADAMTS6, APOE, ARHGDIB, BACE2, BEX4, BRSK1, C1S, CABLES1, CACNA2D4, CALCRL, CAV1, CDKN2A, CEACAM1, CEP15, CGN, CLEC11A, COLGALT2, CREG1, CRISPLD2, CSTB, CT83, CTSV, CXCL3, CYBA, CYRIA, DPP4, EDN1, EFHD1, EGFR, ENAH, EPB41L1, EPDR1, EPHA4, EPHX1, EVA1A, FAM20C, FBXO32, FCGRT, FGFR1, FHL2, FILIP1L, FYB1, GAS1, GCHFR, GCLM, GLIPR2, GPNMB, GPRC5B, GSDMB, GSTA1, GTSF1, HAVCR1, HCLS1, HEG1, HIP1R, HLTF, HMGA1, IAH1, ICAM2, IFIT5, IGF2, IGF2BP1, IGFBP1, IL10RA, IL4R, IL6ST, INPP4B, ITPRIP, JAM3, JUP, KISS1, KLF6, LGMN, LIFR, LIMD2, LOXL2, LRP5, MAGEA9B, MDFI, MEST, MFSD6, MGST3, MKX, MUCL1, MX1, NCOA7, NFE2L3, NFKBIA, NR4A1, OLFML2A, OSR2, PAK1, PHLDA3, PLEK2, PLEKHG4, PLIN3, PLK2, PLPP1, PMP22, PPL, PPP1R13L, PRSS3, PSCA, RAB17, RAET1G, RAPGEF3, RASAL1, RBM47, RGS4, S100A14, SCIN, SCNN1A, SEMA7A, SGCB, SH2D3C, SLC38A5, SLC48A1, SLC6A14, SMARCA1, SNAPC1, SQLE, STARD10, SV2A, TCIM, TMEM265, TMEM54, TNFRSF6B, TP63, UPP1, VIPR1 | 1. Core E2F/G2-M proliferative program and p53-restraint bypass (+): CDKN2A and HMGA1 directly share the E2F Targets/G2-M Checkpoint hallmarks with MYBL2 itself, consistent with a coordinately-activated E2F-driven proliferative transcriptional module in dependent lines (HMGA1 also marks cellular senescence-escape/SAHF biology that is suppressed in highly proliferative cells). SQLE shares the G2-M Checkpoint hallmark with the target, linking cholesterol-pathway flux to cell-cycle progression. PPP1R13L (iASPP) is a documented inhibitor of TP53-driven apoptosis, so its presence favors continued cell-cycle progression/survival in a manner mechanistically complementary to MYBL2's E2F-driving role.<br><br>2. Epithelial/squamous differentiation and apical-junction identity (+): CGN, JUP, ICAM2, JAM3, PPL, FYB1 and GAS1 all carry Apical Junction/Apical Surface hallmark or junctional-complex annotations, consistent with the squamous/epidermoid carcinoma lineage (e.g., A-431, BHY) that dominates the Yes examples. EGFR (Apical Junction hallmark) and TP63 (master squamous transcription factor, p53-family) reinforce this epithelial/squamous identity. PSCA, S100A14, SCNN1A and CTSV are classical squamous/glandular epithelial differentiation markers, and RBM47 is a documented epithelial-identity RNA-binding protein that restrains EMT, fitting the same axis.<br><br>3. Cholesterol/lipid and nutrient biosynthesis fueling rapid proliferation (+): ACAT2 and ACSS2 feed the cholesterol-biosynthesis/SREBP axis needed for membrane production in fast-cycling, MYBL2-dependent cells; STARD10 (phosphatidylcholine synthesis/lipid transfer) and SLC38A5 (amino-acid transporter upregulated in proliferating cancer cells) support the same anabolic, proliferation-driven metabolic demand.<br><br>4. Myeloid/hematopoietic lineage identity (+): MYBL2 (B-Myb) has an established, non-redundant role in hematopoietic progenitor proliferation, consistent with leukemia lines (JURL-MK1, CMK-11-5) among the Yes examples. ARHGDIB, HCLS1 (hematopoietic lineage cell-specific protein), CYBA (phagocyte NADPH oxidase subunit), LGMN (myeloid antigen-processing protease), IL4R, GLIPR2, CRISPLD2, IFIT5, CLEC11A (hematopoietic stem-cell growth factor), LIFR (cytokine receptor supporting HSC maintenance), LIMD2 (leukocyte spreading), PLEK2, PRSS3 and FCGRT are leukocyte/myeloid-associated genes plausibly tracking this dependent hematopoietic lineage.<br><br>5. Oncofetal growth-factor/mitogenic RNA program (+): IGF2 (mitogenic growth factor, KRAS Signaling Up hallmark) and IGF2BP1 (oncofetal RNA-binding protein stabilizing proliferative/MYC-associated transcripts) support an actively mitogenic, growth-factor-driven state compatible with MYBL2 dependency.<br><br>6. Mesenchymal/EMT and melanocytic dedifferentiated identity (-): LOXL2, PMP22, SGCB and RGS4 all carry the Epithelial-Mesenchymal Transition hallmark, marking a non-epithelial, mesenchymal state typified by the melanoma/fibroblast-like No examples (SH-4, KS-1, MEL-JUSO, WM88). CAV1 and FGFR1 (EMT-during-gastrulation pathway) reinforce this mesenchymal/non-proliferative identity. GPNMB, GPRC5B and BACE2 are classical melanocytic/neural-crest lineage markers highly expressed in the melanoma No examples. DPP4 (CD26) marks fibroblast/mesenchymal stromal identity, C1S is a complement component typically produced by fibroblasts/stroma, ENAH (Mena) is an actin regulator linked to mesenchymal/invasive migration, FHL2 is a mesenchymal/stromal transcriptional cofactor, and OLFML2A is a fibroblast-associated ECM glycoprotein — together these support a coherent stromal/mesenchymal, non-dependent identity.<br><br>7. p53/tumor-suppressor growth-arrest axis opposing proliferation (-): PHLDA3 and PLK2 directly carry the p53 Pathway hallmark; UPP1 and EPHX1 are documented p53-pathway/target genes. CABLES1, NR4A1, KLF6, FBXO32, RASAL1 and INPP4B are growth-restraining tumor-suppressor/negative-feedback genes (CDK-regulatory, immediate-early growth-arrest, RAS-GAP, PI3K-attenuating, respectively), and CEACAM1 is a growth-inhibitory epithelial adhesion molecule. Enrichment of this growth-restraint gene set marks cells with active anti-proliferative programs that are less reliant on the MYBL2-driven cell-cycle engine, consistent with the No class. |

| | | | | | | | |
|---|---|---|---|---|---|---|---|
| Seen | NMNAT1 | Metabolism | 0.2279 | 0.7262 | 0.7174 | ABCB6, ADGRG6, ADGRL2, AIF1, AKT3, ALCAM, ASPHD1, ATF7IP2, BST2, BTBD3, C3, C4BPB, CCDC50, CCK, CDH3, CDKN2A, CEP170, CERCAM, CRYBG1, DDAH1, ELK3, ERBB2, ERRFI1, FBLN2, FBXO17, FOLR1, GJA1, GPRC5C, GSDMD, HLA-A, HLTF, HMGCS1, HYI, IFI30, JUN, KCNE4, KCNN4, LIMCH1, LOX, MAGEA2B, MAL, MBNL2, MDK, MPZ, MST1R, MYO1B, MYO1D, MYO1E, NECTIN2, OAF, OXCT1, PALLD, PASK, PCSK1N, PDLIM4, PIK3R3, PIMREG, PLCB2, PLXND1, PRSS22, PSIP1, RAB3IP, RGCC, RGS1, RGS12, RIMKLB, SELENOP, SEMA3C, SERINC2, SIRPA, SLC16A4, SLC16A5, SMPD3, STARD13, SYT11, TIE1, TLCD1, TM4SF19, TMEM45B, TNC, TNFRSF14, TP53I11, TPM4, TRMT9B, TYRO3, U2AF1, UCP2, UGT2B7, XBP1, ZBTB38 | 1. MYC-driven proliferative / anabolic metabolic program (+): U2AF1 is a direct Myc Targets V1 hallmark gene, consistent with the strongly MYC-high hematologic lines (myeloma, leukemia) in the Yes examples. HLTF (E3 ligase involved in replication-fork protection) and PSIP1 (E2F-target chromatin factor) support a highly proliferative, replication-stressed state that would increase demand for NAD+ generated via NMNAT1. HMGCS1 (SREBP/cholesterol biosynthesis), OXCT1 (ketone-body/mitochondrial metabolism) and UCP2 (mitochondrial uncoupling) reflect the heightened anabolic/mitochondrial metabolism seen broadly across the myeloma/leukemia Yes examples. RIMKLB (glutamate/glutamine metabolism) ties to glutamine-dependent biosynthetic pathways (glutamine is also the amide donor for NAD+ synthetase), fitting a cell that is metabolically primed for high NAD+ flux.<br><br>2. Lymphoid/plasma-cell and immune identity (+): HLA-A, FBXO17 (MHC-I antigen processing/Neddylation), IFI30 (MHC-II antigen presentation/IFN-γ), BST2 (interferon response, a canonical plasma-cell/myeloma surface marker), NECTIN2 (lymphoid-nonlymphoid immunoregulatory interactions), TNFRSF14 and RGS1 (lymphocyte receptor/GPCR signaling), and C4BPB (complement regulation, immune system) collectively mark the strong immune/hematopoietic identity of the Yes group (myeloma and leukemia lines express abundant MHC, interferon-response and complement-regulatory genes). XBP1, the master regulator of the unfolded-protein response and plasma-cell differentiation, directly fits the myeloma-dominated Yes examples (AMO-1, OPM-2, BC-1), which depend on high secretory/ER-stress capacity.<br><br>3. Neural crest / Schwann-cell developmental program (+): ADGRG6 and MPZ both map to the identical EGR2/SOX10-mediated Schwann-cell myelination pathway, a developmental program active in neural-lineage tumors; this fits the medulloblastoma (D283 Med) Yes example. PLXND1, a semaphorin receptor involved in neural/vascular developmental signaling, plausibly extends this neurodevelopmental axis.<br><br>4. PI3K-AKT growth/survival signaling (+): AKT3, a core PI3K/AKT pathway kinase supporting proliferation and survival, is consistent with the generally high-proliferation, growth-factor-dependent state of the Yes-associated hematologic/neural lines, even though it does not share a specific Reactome pathway with the nicotinate-metabolism target.<br><br>5. Epithelial/squamous junction and differentiation identity (-): CDH3, CERCAM, MAL and CRYBG1 all map to Apical Junction/Apical Surface hallmark programs, marking well-differentiated epithelial/squamous identity typical of the No examples (SCC-25, BICR22). ALCAM (cell-adhesion molecule, developmental biology/L1CAM interactions), PIK3R3 and SIRPA (also Apical Junction hallmark) reinforce this epithelial-adhesion signature, and FOLR1 (folate receptor, a classical epithelial-carcinoma marker) and PRSS22 (an epithelium-restricted serine protease) further support a differentiated epithelial identity that contrasts with the hematologic Yes group.<br><br>6. RTK/growth-factor signaling driving epithelial-mesenchymal plasticity (-): ERBB2 and its negative regulator ERRFI1 (Mig6) reflect EGFR/ERBB2-driven signaling characteristic of epithelial/squamous carcinomas. MST1R (RON receptor) and MDK (midkine) are growth factors/receptors that drive epithelial proliferation and invasive plasticity in solid tumors, fitting the squamous/glioma/ACC-dominated No examples.<br><br>7. EMT/ECM/mesenchymal-stromal cytoskeletal program (-): LOX, TNC, PDLIM4 and GJA1 are canonical EMT-hallmark genes; SEMA3C and ELK3 are invasion/angiogenesis-associated mesenchymal regulators; JUN (AP-1, EMT hallmark) and STARD13/PALLD (Rho-GTPase/actin cytoskeleton regulators) support mesenchymal motility; MYO1B, MYO1D and MYO1E (actin-based motor proteins) further reflect cytoskeletal/mesenchymal motility; C3 (complement) reflects the stromal/fibroblast-rich microenvironment seen in the ECM-dense No examples (538-MG-BA, LN-235, UM-HACC-2A).<br><br>8. Cell-cycle checkpoint/senescence program (-): CDKN2A (p16, oncogene-induced/oxidative-stress senescence, cell-cycle checkpoints) and RGCC (TP53-regulated cell-cycle transcription) suggest a growth-arrested or checkpoint-engaged state, contrasting with the highly proliferative, NAD+-demanding hematologic/neural Yes lines. |

| | | | | | | | |
|---|---|---|---|---|---|---|---|
| Seen | PARD3 | Cell-Cell communication, Signal Transduction | 0.0585 | 0.825 | 0.7115 | ANXA1, CAVIN3, CLU, CPT1A, EPS8L2, FKBP11, GPRC5A, GPX2, HOXA9, HOXC10, JAG2, OSBPL3, PDGFA, PLK2, SNTB1, STRA6, TGM2 | 1. Epithelial/apical-junctional identity supporting PARD3 dependency (+): PARD3 is a core component of the Par polarity complex that organizes tight junctions and apical-basal polarity in epithelial cells. The Yes-responder cell lines (e.g., HT-1197, TOV-21G, OVMANA, KLE, JHH-1) are carcinoma lines dominated by keratins, claudins, EPCAM, CDH1 and other epithelial markers, consistent with retained reliance on apical-basal polarity machinery. ANXA1 is an epithelial membrane-trafficking/repair protein often localized near the apical membrane and implicated in junctional remodeling. GPRC5A (RAI3) is a retinoic-acid–induced gene characteristically expressed in differentiated epithelial tissues. EPS8L2 is an actin-bundling protein that builds apical microvilli/brush-border-like protrusions, directly tying into apical membrane architecture that PARD3 helps establish. CLU (clusterin) is a stress-protective secreted chaperone broadly upregulated in epithelial carcinomas under polarity/secretory stress. TGM2, while classically an EMT hallmark gene, is also highly expressed in aggressive epithelial carcinomas and can crosslink junctional/membrane proteins, consistent with a carcinoma-cell phenotype that still depends on PARD3-related polarity signaling.<br><br>2. Non-epithelial hematopoietic/leukemic lineage identity precluding apical-polarity dependency (-): The No-responder lines include lymphoid/myeloid leukemias (RS4;11, U-937) that lack epithelial junctional architecture altogether, explaining lack of PARD3 dependency. HOXA9 and HOXC10 are HOX-cluster transcription factors classically overexpressed in leukemic (especially AML/ALL) lineages, marking a hematopoietic identity divorced from epithelial polarity programs. JAG2 is a Notch ligand central to hematopoietic lineage specification and leukemic Notch signaling. FKBP11 is an ER chaperone enriched in immunoglobulin-secreting B-lineage cells (consistent with the B-ALL line RS4;11), again marking a non-epithelial lymphoid identity.<br><br>3. Non-epithelial melanocytic/neuroectodermal lineage identity (-): The No-responder set also includes melanoma (MM160113, LN-464) and retinoblastoma (WERI-Rb-1) lines, both of neuroectodermal/melanocytic origin lacking canonical apical-basal epithelial junctions. PDGFA is a classic melanocyte/mesenchymal growth-factor driver implicated in autocrine melanoma proliferation. STRA6 is a tissue-restricted retinol-uptake receptor highly expressed in retinal/RPE and neuroectodermal tissues, fitting the retinoblastoma lineage represented among No samples.<br><br>4. Mesenchymal/EMT identity opposing epithelial-junction dependency (-): SNTB1 is annotated under the EMT hallmark; its negative association fits a model in which cells with a more mesenchymal, EMT-shifted transcriptional program have reduced reliance on the epithelial polarity/junction complex that PARD3 organizes. |
| Seen | PARD6B | Cell-Cell communication, Signal Transduction | 0.1089 | 0.75 | 0.7386 | ADIRF, ANXA4, CYSTM1, LAMA5, PPIC, WWC1 | 1. Tight-junction/Hippo-polarity complex partner (+): WWC1 (KIBRA) is a well-documented component of the apical junctional complex that physically and functionally interacts with the PAR3–PAR6–aPKC polarity module (the complex PARD6B belongs to) and links it to Hippo pathway signaling at cell-cell junctions. Its positive association with PARD6B dependency is consistent with cells that retain an intact apical polarity/junctional scaffold being more reliant on PARD6B for maintaining this complex.<br><br>2. Basement-membrane/ECM cue for epithelial polarity (+): LAMA5 encodes laminin α5, a basement-membrane laminin subunit that provides the extracellular polarity cue (via non-integrin and integrin ECM interactions) required for epithelial cells to establish correct apical-basal orientation, the very process the PAR3-PAR6B-aPKC complex executes intracellularly. Its enrichment in PARD6B-dependent lines fits a model where cells with strong basement-membrane/laminin signaling are more polarity-complex-dependent.<br><br>3. Ovarian/epithelial carcinoma differentiation marker (+): ANXA4 is a calcium-binding annexin strongly and selectively expressed in differentiated epithelial carcinomas, notably clear-cell/serous ovarian and endometrial carcinomas — the exact histotypes represented among the Yes examples (OVISE, KLE, RMG-I, SF-172, SNU-8). Its association with Yes is consistent with a epithelial-differentiation state in which the PAR polarity complex (and PARD6B) is functionally engaged. |

| | | | | | | | | |
|---|---|---|---|---|---|---|---|---|
| Seen | PKN2 | | Cellular responses to stimuli, Signal Transduction | 0.2585 | 0.733 | 0.7233 | AHNAK, AP1S2, BACE2, C12orf75, CAPG, CBR1, CCN1, CD9, CD99L2, CLDN12, CNN2, COL7A1, CRISPLD1, CTSL, CXCL14, CYB561, EMP2, EPAS1, EPSTI1, FERMT2, FGFRL1, FHL2, FOLR1, FRZB, GABBR1, GPX8, HLA-F, IL13RA2, LEF1, MGLL, MICAL2, MLLT3, NOG, NT5E, OPTN, PARP12, PCDH18, PDGFC, PDLIM5, PDZK1IP1, PRSS12, RAB34, RAI14, SCPEP1, SDC4, SERPINE1, SLC35D2, SLC6A8, SMARCA2, SMARCD3, TIMP1, TMEM47, TUSC3, VCL | 1. EMT/ECM-remodeling program (+): CAPG, CCN1, COL7A1, CTSL, NT5E, SDC4, SERPINE1, and TIMP1 are all canonical EMT-hallmark genes encoding actin-capping, matricellular, collagen, protease, and ECM-remodeling proteins. PKN2 is a RHO/RAC effector that drives actomyosin contractility and ECM invasion in mesenchymal tumor cells, so high dependency in lines expressing this ECM/EMT module (as seen broadly in the "Yes" cell sentences, which are dominated by VIM, FN1, SERPINE1, collagens, TIMP1/2, SPARC, etc.) is mechanistically coherent with a RHO-GTPase-driven mesenchymal/invasive state requiring PKN2 signaling.<br><br>2. RHO/RAC-linked cytoskeletal and focal-adhesion machinery (+): FERMT2 (kindlin-2) directly shares the RAC1 GTPase cycle pathway with PKN2, and VCL (vinculin) directly shares the "Response of endothelial cells to shear stress" pathway with PKN2 — both are core focal-adhesion/mechanotransduction proteins. CNN2 (calponin-2), FHL2, AHNAK, PDLIM5, RAI14, and MICAL2 are additional actin-cytoskeleton/stress-fiber/focal-adhesion-associated proteins (MICAL2 specifically acts downstream of Rho-family GTPase/semaphorin signaling to regulate actin filament dynamics). Their co-selection fits a model in which cells with an intact, RHO-GTPase-rich actin/adhesion apparatus are more reliant on PKN2 as a RHO-effector kinase.<br><br>3. Hypoxia/stromal-growth-factor axis reinforcing mesenchymal identity (+): EPAS1 (HIF2A) marks a hypoxic transcriptional program strongly linked to EMT induction; PDGFC is a stromal/mesenchymal growth factor whose receptor signaling activates RHO-family GTPases; NOG (Noggin) modulates BMP/TGF-β signaling, a pathway tightly intertwined with EMT induction. These support the broader mesenchymal/RHO-GTPase-dependent phenotype favoring PKN2 dependency.<br><br>4. Epithelial junction/adhesion identity opposing dependency (-): CLDN12 (tight-junction protein), EMP2 (epithelial membrane protein), PCDH18 (protocadherin cell–cell adhesion), CD99L2 (surface adhesion molecule), and FGFRL1 (epithelial FGFR decoy receptor) reflect an intact epithelial junctional/adhesion program. Such epithelial, non-invasive cells are less reliant on RHO/PKN2-driven cytoskeletal remodeling, consistent with their negative association with dependency, and with the claudin/EPCAM/CDH1-rich signatures seen in several "No" example lines.<br><br>5. Lymphoid/alternative-lineage differentiation identity (-): LEF1 (a lymphoid-lineage Wnt/β-catenin transcription factor) and AP1S2 (involved in MHC class II antigen presentation machinery) reflect an immune/lymphoid differentiation program, consistent with the lymphoma-like "No" example (TL-1, rich in CD19/CD79/PAX5/HLA-DR genes). SMARCA2 and SMARCD3, SWI/SNF chromatin-remodeling subunits that enforce lineage-specific differentiation programs (including epithelial and myogenic/adipogenic fates), further support a differentiated, non-mesenchymal cell state that does not depend on PKN2-driven cytoskeletal signaling.<br><br>6. Wnt-pathway antagonism reinforcing non-mesenchymal state (-): FRZB, a secreted Wnt antagonist, and GABBR1, a GABA-B receptor marking differentiated neuronal/neuroendocrine identity (consistent with the neuroendocrine-like "No" example COR-L311), both reflect alternative, non-RHO/actin-centric differentiation programs that oppose the mesenchymal, PKN2-dependent phenotype. |
| Seen | PRDX1 | Pperoxisome, Reactive Oxygen Species Pathway, mTORC1 Signaling | Cellular responses to stimuli, Disease, Gene expression (Transcription) | 0.0744 | 0.7857 | 0.6875 | ALDH7A1, BAIAP2, CAST, IL7R, MCAM, MICA, MMD, P4HA2, PLXND1, PRDX2, QKI, RAB32, SLC6A8, SPATA20 | 1. Mesenchymal/EMT and ECM-remodeling identity (+): SLC6A8 (creatine transporter explicitly annotated to the Epithelial-Mesenchymal-Transition hallmark, a marker of mesenchymal state), MCAM (CD146, a classical mesenchymal/pericyte surface marker that signals through RAC/RHO GTPase cycles), P4HA2 (collagen prolyl-4-hydroxylase, drives collagen biosynthesis/ECM deposition and is hypoxia-inducible, a hallmark of invasive mesenchymal tumor cells), BAIAP2/IRSp53 (RAC1/CDC42 effector that drives actin-based membrane protrusion and invasive migration, consistent with the apical-junction/cytoskeletal remodeling seen in dedifferentiated, mesenchymal-like lines), and PLXND1 (semaphorin receptor controlling RND2/RHO-linked cytoskeletal dynamics and cell migration). Cells with this invasive, ECM-rich, mesenchymal transcriptional state (as seen abundantly in the Yes exemplars such as SF126, SH-10-TC, Saos-2, HMMME) typically carry elevated basal ROS from high metabolic/migratory activity and are thus more dependent on PRDX1-mediated ROS detoxification for survival.<br><br>2. Oxidative/metabolic stress buffering network (+): ALDH7A1 (aldehyde dehydrogenase that detoxifies reactive aldehydes generated by lipid peroxidation, functionally complementary to PRDX1's peroxide detoxification role), RAB32 (regulates mitochondrial dynamics/mitochondria-associated membranes and has documented roles in modulating mitochondrial ROS output), and MMD (KRAS-signaling-associated gene; oncogenic RAS signaling is a well-known driver of elevated intracellular ROS production, increasing reliance on peroxiredoxin-based detoxification). MICA, a stress-inducible NKG2D ligand upregulated by genotoxic/oxidative/DNA-damage stress, also marks cells under chronic cellular stress that would depend more heavily on ROS-scavenging machinery like PRDX1.<br><br>3. Peroxiredoxin paralog redundancy (-): PRDX2 shares essentially the entire Reactome/hallmark annotation with PRDX1 (Detoxification of Reactive Oxygen Species, TP53 Regulates Metabolic Genes, Reactive Oxygen Species Pathway hallmark), representing a direct functional paralog capable of compensating for loss of PRDX1's peroxidase activity. High PRDX2 expression predicting "No" (non-dependence) is consistent with redundant antioxidant capacity relieving reliance on PRDX1 specifically. |

| | | | | | | | | |
|---|---|---|---|---|---|---|---|---|
| Seen | SLC20A1 | Apoptosis, TGF-beta Signaling | Transport of small molecules | 0.1445 | 0.7946 | 0.75 | ADAM9, ALDH1A2, ALDOC, AP1S2, BEX3, CALD1, CMPK2, COL6A2, DKK1, F3, FBLN2, GNG4, GPX8, HES6, KRT4, LAMC1, MTAP, NSG1, NT5E, PAG1, PIK3R3, PINLYP, RAB4A, RARG, RSAD2, SDC4, SLC6A15, SNURF, TNFRSF1A, TPBG, TRIM29, TSPAN7, TUSC3, UBASH3B, UBD, YBX2 | 1. Mesenchymal/ECM/stromal identity (-): ADAM9 (collagen degradation, apical junction/ECM organization), COL6A2 (collagen chain trimerization, ECM assembly, EMT hallmark), LAMC1 (laminin interactions, ECM degradation, EMT hallmark), SDC4 (cell-surface proteoglycan, ECM organization, EMT/hypoxia/TNF-NFkB hallmarks), CALD1 (smooth-muscle/cytoskeletal, EMT hallmark), GPX8 (ER redox enzyme linked to collagen-producing secretory stroma), TPBG/5T4 (oncofetal glycoprotein expressed in solid-tumor/mesenchymal cells, hypoxia/inflammatory hallmarks), TUSC3 (N-glycosylation machinery enriched in solid epithelial/mesenchymal lines), F3/tissue factor (coagulation/inflammatory stromal marker), TNFRSF1A (TNF-receptor/NF-kB inflammatory signaling typical of stromal/epithelial tumor microenvironments), NT5E/CD73 (EMT hallmark, purine metabolism, classic mesenchymal/immune-evasion marker). All these genes mark the mesenchymal, ECM-rich, solid-tumor phenotype that dominates the "No" (non-dependent) cell lines (T24, OS384, OVCAR-8, LPS141, NMC-G1), consistent with a lineage-driven, non-mechanistic anti-correlation with the lymphoid/neuroendocrine "Yes" group.<br><br>2. Retinoic-acid / squamous differentiation program (-): ALDH1A2 (retinoic acid biosynthesis), RARG (retinoic acid receptor, nuclear receptor transcription), TRIM29 (interferon-gamma signaling, squamous/epithelial differentiation marker, estrogen-response hallmark). This RA-responsive, epithelial-differentiation axis co-tracks with the mesenchymal/epithelial solid-tumor identity of the "No" samples.<br><br>3. Interferon-stimulated gene module (-): CMPK2 and RSAD2 (both canonical type-I/II interferon-response genes, co-induced interferon signaling module) are enriched among the solid-tumor "No" lines, reflecting a basal interferon-response state rather than a direct link to SLC20A1 transport function.<br><br>4. Lymphoid/antigen-presentation identity (+): AP1S2 (Golgi/lysosome vesicle biogenesis, MHC class II antigen presentation) and UBD/FAT10 (ubiquitin-like protein induced in immune/inflammatory, lymphoid contexts, neddylation pathway) mark the B-cell/lymphoid immune identity dominating the "Yes" (dependent) hematologic lines (BL-70, OCI-LY18, NALM-6, Raji).<br><br>5. Neuroendocrine/neuronal signaling identity (+): GNG4 (neuronal G-protein signaling) and HES6 (Notch-pathway neuroendocrine differentiation factor) mark the neuroendocrine small-cell lung cancer line (NCI-H2171) within the "Yes" group, consistent with a non-mesenchymal, round/proliferative lineage signature shared with the lymphoid lines.<br><br>6. Direct solute-carrier family link (+): SLC6A15 shares the Reactome "SLC-mediated transmembrane transport" pathway directly with the target SLC20A1, representing a genuine transporter-family co-regulation signal rather than lineage correlation alone. |
| Seen | SNAI2 | Epithelial Mesenchymal Transition, UV Response Dn | Developmental Biology, Signal Transduction | 0.0692 | 0.7083 | 0.625 | FAM107B, ODC1, PALLD, PLS3, TGFBI, TPD52 | 1. Mesenchymal/EMT-associated cytoskeletal program (+): TGFBI is a TGF-β–induced extracellular matrix protein that directly shares the "Epithelial Mesenchymal Transition" hallmark with SNAI2 itself, consistent with cells in a higher-EMT, SNAI2-driven state being more dependent on SNAI2. PALLD (palladin) and PLS3 (plastin-3) are both actin-cytoskeleton/cell-motility regulators that are characteristically upregulated in mesenchymal, invasive, or stromal-like tumor cells (including SNAI2/EMT-associated contexts), fitting a coherent picture in which cells with a more mesenchymal cytoskeletal architecture are the ones that depend on SNAI2 for survival/identity maintenance.<br><br>2. Epithelial/secretory identity antagonistic to EMT dependency (-): TPD52 is a component of the vesicle-mediated/Golgi secretory pathway that is characteristically amplified and highly expressed in well-differentiated, epithelial-type carcinomas (e.g., luminal breast, prostate). Its negative association with SNAI2 dependency fits the expected epithelial–mesenchymal antagonism, where cells retaining a strong epithelial/secretory identity (opposite pole from the SNAI2-driven mesenchymal state) are less reliant on SNAI2. |

| | | | | | | | | |
|---|---|---|---|---|---|---|---|---|
| Seen | SOCS3 | IL-6/JAK/STAT3 Signaling, Interferon Gamma Response, TNF-alpha Signaling via NF-kB | Gene expression (Transcription), Immune System, Metabolism of proteins, Signal Transduction | 0.1821 | 0.7266 | 0.6806 | ADAMTSL1, APOL1, ASAP1, BTG1, C1R, CDCA7, CEBPB, CHRDL1, CLDN11, CPQ, CPVL, CSAG1, DAAM1, DDR2, DUSP1, ETS2, FBP1, GAMT, GNG11, GPRIN3, GPSM3, GSTM2, GTSF1, ID2, IFI44, IGFBP3, IL6ST, KCNK1, LAMB2, LMO4, MAF, MAGEH1, MBOAT2, MDM2, MGP, MT1F, MX1, MYADM, NIBAN2, NNMT, ODC1, OLFML3, OSMR, P4HA1, PDGFC, PHLDA3, PLK2, PLOD2, POU2AF3, PRODH, PRXL2A, PSG4, PTPRU, QSOX1, RAI14, RGS10, RHOBTB3, RPS27L, SIRPA, SLC16A4, SYTL1, THBS3, TMEM45A, TNFRSF1B, TRAPPC6A, TRIM47, WT1 | 1. IL-6/gp130/JAK-STAT3 receptor-complex signaling (+): IL6ST (direct Reactome overlap: Interleukin-6 signaling; hallmark IL-6/JAK/STAT3) and OSMR (hallmark IL-6/JAK/STAT3; IL-6-type cytokine receptor ligand interactions, OSMR is a gp130-family co-receptor) and TNFRSF1B (shares IL-4/IL-13 signaling Reactome node and IL-6/JAK/STAT3 hallmark with target) mark cells with an active cytokine-receptor/STAT3 axis, the canonical upstream trigger for SOCS3 induction and the pathway SOCS3 directly feedback-inhibits, so dependency on SOCS3 in these cells is mechanistically sensible.<br><br>2. Interferon-gamma/JAK-STAT-family co-activation (+): IFI44, MX1 (both share Interferon Gamma Response hallmark with SOCS3, classic interferon-stimulated genes downstream of JAK/STAT) and C1R (shares Interferon Gamma Response hallmark) reflect a broader JAK-STAT-driven inflammatory transcriptional state paralleling the IL6/STAT3 axis that creates SOCS3 dependency.<br><br>3. NF-κB/TNF-α feedback/stress genes co-induced with cytokine signaling (+): DUSP1 and PLK2 both share the TNF-alpha Signaling via NF-κB hallmark with SOCS3; DUSP1 is itself a classic negative-feedback phosphatase induced alongside SOCS proteins by inflammatory/cytokine signaling, and PLK2 is a stress/NF-κB-responsive kinase, consistent with a shared inflammatory-feedback transcriptional program in SOCS3-dependent cells.<br><br>4. Mesenchymal/ECM-remodeling identity of SOCS3-dependent cells (+): DDR2, P4HA1, PLOD2, LAMB2, THBS3, QSOX1, MGP, NNMT, IGFBP3 (several carrying the EMT hallmark) reflect the collagen/ECM-rich, EMT-like transcriptional signature seen in the Yes example cell sentences; RHOBTB3, ASAP1, and RAI14 are cytoskeleton/Rho-GTPase/actin-associated proteins consistent with the migratory, mesenchymal phenotype of these dependent lines; OLFML3 is a stromal/angiogenesis-associated secreted factor fitting the same mesenchymal/stromal microenvironment theme.<br><br>5. Lymphoid/hematopoietic lineage and MYC-driven proliferative identity (-): SIRPA (myeloid/lymphoid immune surface receptor), GPSM3 and RGS10 (G-alpha(i) signaling components highly expressed in leukocytes), LMO4 (LIM-domain regulator implicated in lymphoid/hematopoietic development), CDCA7 and ODC1 (classic MYC-target genes driving B-lymphoid proliferation, matching the MYC-high Burkitt-like "No" examples) mark the lymphoid lineage identity of the non-dependent cells, which lack the mesenchymal/IL6-STAT3 axis driving SOCS3 reliance.<br><br>6. p53-pathway tumor-suppressor circuitry intact in non-dependent cells (-): MDM2, RPS27L, and PHLDA3 all carry the p53 Pathway hallmark, suggesting cells not dependent on SOCS3 retain a classical p53-MDM2 regulatory axis rather than the stress/EMT-adapted state of dependent cells.<br><br>7. TNF-α/NF-κB-linked differentiation/senescence program in non-dependent cells (-): BTG1 (shares TNF-alpha/NF-κB and Interferon Gamma hallmarks with SOCS3; antiproliferative, lymphoid-development gene), CEBPB (shares TNF-alpha/NF-κB hallmark; master regulator of myeloid/lymphoid differentiation and SASP), ETS2 (shares TNF-alpha/NF-κB hallmark; oncogene-induced senescence), and ID2 (shares TNF-alpha/NF-κB hallmark; lymphoid/NK-lineage differentiation regulator, also EMT/TGF-β hallmark) indicate an alternative, differentiation/senescence-associated NF-κB program active in non-dependent cells rather than the cytokine-feedback program linked to SOCS3 dependency.<br><br>8. Retention of a differentiated, non-EMT metabolic program (-): FBP1, a gluconeogenic enzyme commonly silenced in EMT/basal-like cancers, being associated with the No class is consistent with non-dependent cells retaining a non-mesenchymal metabolic phenotype, the mirror image of the EMT/glycolytic program found in SOCS3-dependent cells. |

| | | | | | | | | |
|---|---|---|---|---|---|---|---|---|
| Seen | STK11 | | Gene expression (Transcription), Metabolism, Signal Transduction | 0.1801 | 0.7109 | 0.6486 | ACTA2, ACTG2, AK1, APOD, ASAH1, BLVRA, BTG3, C1orf198, CA12, CCDC71L, CD47, CD70, COL11A1, COL4A1, CXCL8, DDC, DGKA, DHCR7, ETFB, FBLN1, FOXQ1, FST, FXYD3, GPX2, GYPC, HACD1, HCLS1, HSPA1B, HYCC1, ID2, ID3, IGF2BP3, IQCG, JAG2, KCNAB2, LAMA3, LSR, MANEAL, MST1R, NECTIN1, PALM2AKAP2, PCSK9, PEG10, PKP3, POPDC3, PTPN7, RAC2, RDH10, RHOD, SDC3, SGCE, SMIM14, SOAT1, STC2, SULF1, TMEM98 | 1. Hematopoietic/lymphoid-myeloid lineage identity (+): CD47 (immune cell surface "don't-eat-me" signal; Allograft Rejection/Interferon Alpha Response, Immune System), CD70 (TNF-family activation marker on lymphoid/myeloid cells; Inflammatory Response, Immune System), HCLS1 (hematopoietic lineage cell-specific actin regulator; Allograft Rejection), RAC2 (hematopoietic-restricted Rho-GTPase controlling leukocyte cytoskeleton/NADPH oxidase; Immune System), PTPN7 (hematopoietic-specific MAPK-pathway phosphatase; Immune System), GYPC (erythroid/hematopoietic membrane glycoprotein; heme metabolism, recurrently expressed in the lymphoma/leukemia Yes examples), IGF2BP3 (oncofetal RNA-binding protein enriched in aggressive lymphoid/leukemic malignancies, seen in Yes example cell sentences), BTG3 (Allograft Rejection/TNF-alpha signaling hallmark, consistent with immune/lymphoid cell biology), CXCL8 (inflammatory chemokine signaling, Immune System/Inflammatory Response), and KCNAB2 (Immune System/neutrophil degranulation annotation) together reflect that STK11-dependent samples in this panel are predominantly hematopoietic/lymphoid cell lines expressing immune/leukocyte-identity genes.<br><br>2. Energy/lipid metabolism consistent with LKB1-AMPK-regulated bioenergetics (+): ETFB (mitochondrial electron-transport/fatty-acid oxidation component, recurrent across nearly all Yes examples), BLVRA (heme/fatty-acid metabolism), APOD (lipid/cholesterol transport), SOAT1 (cholesterol esterification, LDL-clearance pathway), and HACD1 (very-long-chain fatty-acyl-CoA synthesis) plausibly track with the metabolic/energy-sensing context that STK11 (via AMPK) normally governs, being co-elevated in the metabolically active hematopoietic Yes lines.<br><br>3. Epithelial junction/apical adhesion identity (-): ACTG2, NECTIN1, LAMA3, PKP3, SDC3, FXYD3, LSR, and SGCE are all annotated to Apical Junction/epithelial adhesion structures (adherens junctions, hemidesmosomes, desmosomes, tight junctions), marking the carcinoma/epithelial lineage of the non-dependent (No) lines, which are structurally distinct from the hematopoietic Yes lines.<br><br>4. EMT/mesenchymal-ECM identity (-): ACTA2, COL11A1, COL4A1, FBLN1, ID2, ID3, JAG2, and FST are EMT-hallmark or TGF-beta/Notch/collagen-ECM pathway genes typical of solid-tumor stromal/mesenchymal programs, reinforcing that the No group corresponds to epithelial/mesenchymal solid-tumor lines rather than the hematopoietic lineage that depends on STK11.<br><br>5. Cholesterol/lipid metabolism linked to the mTOR-AMPK axis (-): DHCR7 (cholesterol biosynthesis, mTORC1 Signaling hallmark — directly conceptually related to STK11's own "Energy dependent regulation of mTOR by LKB1-AMPK" pathway), PCSK9 (LDL clearance/cholesterol homeostasis), and AK1 (nucleotide/energy interconversion feeding cellular AMP/ATP sensing, upstream of AMPK activation) suggest that cells with intrinsically active cholesterogenic/mTOR-biased metabolism are less reliant on STK11.<br><br>6. p53-pathway/oxidative-stress axis (-): GPX2 and DGKA both carry the p53 Pathway hallmark (GPX2 also linked to "TP53 Regulates Metabolic Genes"), conceptually overlapping with STK11's own listed Reactome pathway "Regulation of TP53 Activity through Phosphorylation," suggesting these genes mark a p53-driven stress-response state in non-dependent lines. |
| Seen | STX4 | Apical Junction, Complement | Hemostasis, Immune System, Vesicle-mediated transport | 0.3107 | 0.7155 | 0.7462 | MXRA7, RAB25, S100A14, TUBA1A | 1. Epithelial-junction/polarized trafficking identity (+): STX4 is a plasma-membrane SNARE central to apical junction biology and Rab-dependent vesicle trafficking (e.g., GLUT4/SLC2A4 translocation). RAB25 is a classic epithelial-restricted Rab GTPase that controls apical/recycling endosome trafficking and integrin recycling in polarized epithelial cells, mechanistically consistent with a cell needing active polarized vesicle trafficking machinery (like STX4) to survive/depend on it. S100A14 is an epithelial differentiation marker frequently co-expressed with claudins and other apical-junction components, marking the same well-differentiated, polarized epithelial/carcinoma state in which STX4-dependent apical trafficking would be most relevant. Both genes are enriched in the Yes examples, which are dominated by carcinoma lines with strong epithelial/apical-junction signatures (KRT, CLDN, CDH1, EPCAM, TJP2, F11R, etc.), supporting a coherent epithelial-identity-driven dependency on STX4.<br><br>2. Mesenchymal/non-epithelial identity (-): The No examples (e.g., meningioma, mast-cell leukemia, osteosarcoma, head-and-neck lines with strong mesenchymal/stromal character) show loss of epithelial apical-junction architecture, which is the context in which STX4 dependency is expected to be dispensable. TUBA1A, a tubulin isoform enriched in neural/mesenchymal and invasive, less-polarized cancer cell states (seen heavily in the No example cell sentences such as CH-157MN, HMC-1-8, SJSA-1), despite nominally sharing the "Translocation of SLC2A4 (GLUT4) to the plasma membrane" pathway annotation with STX4, its association with non-epithelial/mesenchymal cytoskeletal remodeling rather than apical polarized trafficking fits a negative association with STX4 dependency. MXRA7, while poorly characterized, has been described in connective-tissue/fibroblast-like, matrix-remodeling contexts and appears prominently in the mesenchymal/sarcoma-like No examples (CH-157MN, SJSA-1), consistent with marking the same non-epithelial state that lacks reliance on STX4-mediated apical junction/vesicle trafficking. |

| | | | | | | | |
|---|---|---|---|---|---|---|---|
| Seen | STXBP3 | Hemostasis, Vesicle-mediated transport | 0.2251 | 0.75 | 0.6813 | ALPL, APOL6, BTG1, CITED4, COL12A1, CRTAP, CTSD, DBN1, DCN, ESRP1, GAL, GLIPR1, GPRC5B, GPX3, GSDMD, H2AJ, ISYNA1, JUNB, KIFC3, LMO2, LMO4, LPL, LRP10, LTBP4, MFGE8, MMD, MOK, NXN, OLFML2B, OPTN, OTUD1, PARVA, PLIN3, PRSS21, PSD4, PTPRD, RAB25, RERG, RSAD2, SCOC, SDCBP, SP110, SPINT1, ST3GAL5, TACSTD2, TAGLN2, TCEA3, TIMP2, TP53I11, TUBA1A, TUBB3, TWSG1, U2AF1, UPK1B, VAT1, VAT1L, VEGFA | 1. Epithelial/luminal differentiation program (+): ESRP1 is the master epithelial-specific splicing regulator, TACSTD2 (TROP2) and UPK1B are classic epithelial/urothelial surface differentiation markers, SPINT1 (HAI-1) maintains epithelial junctional/protease balance, PARVA is part of the IPP complex at apical cell-cell junctions ("Apical Junction" hallmark), CITED4 activates the TFAP2/AP-2 transcription factor family that drives squamous/epithelial differentiation programs, and LMO4/RERG are luminal-epithelial lineage factors. Together these support a model in which well-differentiated, polarized epithelial carcinoma cells that rely on intact secretory/junctional trafficking are more dependent on the SNARE-regulatory protein STXBP3.<br><br>2. Vesicle-trafficking / exocytic machinery cooperating with STXBP3 (+): RAB25 is an epithelial-restricted Rab GTPase controlling apical recycling-endosome traffic; SCOC and OPTN both function in vesicle-mediated transport (retrograde Golgi-to-ER traffic, Rab-regulated trafficking, autophagosome/vesicle trafficking); PSD4 is an Arf6-GEF implicated in endosomal/plasma-membrane vesicle recycling; GSDMD mediates regulated membrane pore formation/vesicular release during pyroptosis. These genes populate the same general vesicle-trafficking machinery that STXBP3 (a SNARE-disassembly/GLUT4-vesicle regulator) operates within, consistent with dependency on STXBP3 in cells with active regulated-secretion/trafficking programs.<br><br>3. Microtubule-based GLUT4-vesicle transport sharing the target's own pathway (-): TUBA1A and TUBB3 are explicitly annotated with the same specific Reactome pathway as STXBP3 itself ("Translocation of SLC2A4 (GLUT4) to the plasma membrane"). Their enrichment in non-dependent (No) samples suggests that cells relying more heavily on microtubule-based transport for this vesicle-trafficking step may be less reliant on the STXBP3/SNARE-disassembly arm of the same pathway, representing a plausible compensatory/alternative-route relationship.<br><br>4. EMT / mesenchymal-stromal ECM identity (-): COL12A1, GLIPR1 and VEGFA are explicitly EMT-hallmark genes; CRTAP, LTBP4, MFGE8, TIMP2 and CTSD are extracellular-matrix organization/collagen-processing or collagen-degradation genes; DBN1 and TAGLN2 are actin-cytoskeleton/Rho-GTPase-associated proteins typical of mesenchymal/motile cells; GPX3 is a stromal antioxidant enzyme commonly elevated in mesenchymal/fibroblastic compartments. This entire cluster reflects a mesenchymal/stromal transcriptional identity that is inversely related to the epithelial, STXBP3-dependent state described above.<br><br>5. Interferon-stimulated/immune signaling (-): APOL6, RSAD2 and SP110 are canonical interferon-alpha/gamma response genes, and OTUD1 regulates TNFR1-NF-κB signaling; this interferon/inflammatory signaling axis marks a non-dependent cellular state distinct from the epithelial-secretory program favoring STXBP3 dependency.<br><br>6. Hematopoietic/erythroid-myeloid lineage identity (-): LMO2 is a transcription factor central to hematopoietic stem/progenitor and erythroid differentiation (RUNX1-driven HSC program, heme metabolism hallmark), consistent with non-epithelial, blood-lineage cell lines (e.g., K562) being non-dependent on STXBP3. |
| Seen | TADA1 | Chromatin organization | 0.2799 | 0.7188 | 0.6486 | CAV1, CDH3, CXCR4, FAM111A, HMGA2, ITGA3, LAMB2, POGLUT3 | 1. Epithelial junction/cell-matrix adhesion identity (-): CDH3 (adherens junction cadherin, Apical Junction hallmark), ITGA3 (integrin, laminin/ECM interactions, Apical Junction hallmark, MET-PTK2 signaling), LAMB2 (laminin, ECM organization, non-integrin ECM interactions) and CAV1 (caveolin, membrane scaffold linked to integrin/RAC/CDC42 signaling and cell-surface receptor trafficking) all mark a solid-tumor, epithelial/carcinoma adhesion program. This fits the observed biology: the No examples given (KYSE-180 esophageal SCC, HEC-50B endometrial carcinoma, NCI-H23 and NCI-H157 lung carcinoma, SNU-423 hepatocellular carcinoma) are epithelial/mesenchymal solid-tumor lines rich in keratins, cadherins, integrins and laminins, whereas the Yes examples (HuNS1, EOL-1, NALM-6, SEM, WSU-NHL) are hematologic/lymphoid lines that lack this adhesion program. Thus these four genes track a lineage-driven, epithelial-identity axis anti-correlated with TADA1 dependency rather than a direct chromatin/HAT mechanism.<br><br>2. Mesenchymal/senescence-associated chromatin state (-): HMGA2, an HMG-box architectural chromatin protein linked to cellular senescence and SAHF formation, is a classic marker of mesenchymal/solid-tumor identity and is elevated in the epithelial/mesenchymal No-side lines (e.g., KYSE-180, HEC-50B, SNU-423), reinforcing the same solid-tumor lineage signal as the adhesion genes above, again anti-correlated with TADA1 dependency.<br><br>3. Hematopoietic/lymphoid lineage marker (+): CXCR4, a chemokine receptor central to hematopoietic cell trafficking and highly expressed across the Yes examples (leukemia/lymphoma lines such as NALM-6, SEM, WSU-NHL, HuNS1, EOL-1), marks the hematologic lineage in which TADA1 dependency is observed, consistent with a lineage-restricted vulnerability rather than a direct TADA1-pathway interaction. |

| | | | | | | | | |
|---|---|---|---|---|---|---|---|---|
| Seen | TCF7L2 | Notch Signaling | Developmental Biology, Disease, Gene expression (Transcription), Metabolism of proteins, Signal Transduction | 0.072 | 0.875 | 0.8485 | BMP4, CEMIP2, EHF, GPX2, ITGA5, LLGL2, LYZ, NET1, NUCB2, PCBD1, S100P, SEMA3B, TOB1, TSPAN8 | 1. Intestinal/colorectal epithelial-lineage identity, consistent with TCF7L2 as the WNT/TCF effector that drives gut-epithelial differentiation and crypt-cell gene programs (+): The "Yes" (dependent) lines are uniformly colorectal-cancer cell lines with strong differentiated-intestinal transcriptomes (KRT8/18/19, EPCAM, CDH17, CDX1, MUC13, etc.), and several of the selected predictive genes are themselves markers of this same lineage, placing them downstream of or co-expressed with TCF7L2-driven gut identity. EHF is an ETS-family transcription factor restricted to glandular/epithelial tissues including colon, consistent with an epithelial differentiation program that depends on active WNT-TCF7L2 signaling. GPX2 is a gastrointestinal-specific glutathione peroxidase highly and selectively expressed in intestinal crypt/colon epithelium, a canonical WNT-TCF7L2 target tissue. LLGL2 encodes an apical-basal polarity protein of the Lgl family that maintains epithelial architecture, fitting the epithelial state required for TCF7L2 dependency. LYZ (lysozyme) marks Paneth-cell/secretory differentiation in the intestinal crypt, a lineage decision classically controlled by WNT/TCF signaling. PCBD1 is a cofactor/coactivator for HNF1α-driven transcription in gut/kidney/liver epithelium, linking it to the same epithelial transcriptional network that TCF7L2 operates within. S100P is a well-described marker of gastrointestinal/colorectal epithelium and is frequently co-expressed with WNT-pathway activity in colorectal cancer. TSPAN8 is a tetraspanin strongly associated with intestinal stem/progenitor and colorectal cancer cells, often induced downstream of WNT/TCF signaling and implicated in colorectal tumor stemness. BMP4, while classically opposing WNT in the crypt-villus axis, is part of the same intestinal developmental signaling niche that interacts with WNT/TCF7L2 to specify gut epithelial identity, and its presence among Yes-associated genes is consistent with an intact intestinal differentiation circuitry in TCF7L2-dependent cells.<br><br>2. Mesenchymal/EMT identity, inversely associated with the epithelial WNT-TCF7L2-dependent state (-): ITGA5 is a core EMT/integrin hallmark gene (fibronectin receptor component) expressed in mesenchymal, non-intestinal lineages such as the sarcoma/glioma "No" examples shown; its association with non-dependency fits a model where loss of epithelial identity and acquisition of a mesenchymal/ECM-adhesion phenotype removes reliance on the epithelial WNT-TCF7L2 transcriptional program. |
| Seen | TTC7A | | | 0.1077 | 0.75 | 0.7283 | APLP1, BEX3, BTN3A1, C12orf75, CD320, CEACAM6, CRIP1, DGKA, EAF2, F8A1, FRMD6, FSTL1, GLUL, GPNMB, GSDME, HSD17B11, IGFBP7, IL32, ITGAV, KANK1, LACTB2, LCP2, LMNA, MAL, MMP14, NBEAL2, NFKBIZ, NUCB2, OXCT1, PFN2, PLK2, PLOD2, PTK2, PXDN, RNF130, SERPINB6, SLC27A5, SMN2, SPARC, SPR, SPRR1B, TCEAL8, TCEAL9, TIMP3, TNFAIP2, TNFRSF10B, TRNP1, TUBB3, TUBB6 | 1. Immune/hematopoietic signaling identity (+): BTN3A1 (butyrophilin family, immune-system/lymphocyte surface receptor), NBEAL2 (neutrophil/platelet granule biogenesis, Immune System), SERPINB6 (Immune System, neutrophil degranulation, IL-2/STAT5 Signaling), NFKBIZ (IL-2/STAT5 Signaling, NF-κB pathway regulator active in lymphoid cells), IL32 (Immune System/interleukin signaling cytokine expressed by lymphoid and epithelial cells), and TNFRSF10B (death-receptor/TRAIL signaling, a TP53-responsive apoptosis gene prominent in the TP53-expressing epithelial/lymphoma "Yes" lines). These genes mark the hematopoietic (lymphoma/leukemia) and immune-signaling–competent lineage that dominates the Yes examples (Raji, MC116, RL).<br><br>2. Epithelial/GI differentiation and metabolic identity (+): CEACAM6 (epithelial cell-adhesion molecule overexpressed in GI/gastric carcinomas, matching SNU-16/SNU-C1), SLC27A5 and HSD17B11 (bile-acid/lipid metabolism enzymes characteristic of differentiated gut/liver epithelium), OXCT1 (ketone-body metabolism, a feature of differentiated colonic/epithelial energy metabolism), and TUBB3 (class III β-tubulin isotype classically enriched in epithelial/neuronal-derived carcinomas). Together these support a differentiated epithelial/GI lineage program associated with dependency.<br><br>3. EMT/ECM remodeling and mesenchymal cytoskeletal program (-): FSTL1, ITGAV, MMP14, PXDN, SPARC, TIMP3 and PLOD2 all carry explicit Epithelial-Mesenchymal-Transition and/or ECM-organization hallmark annotations (integrin/ECM proteoglycan interactions, collagen crosslinking/biosynthesis, matrix metalloproteinase activation), consistent with the stromal/mesenchymal "No" lines (Mero-41, SSP-25, CAS-1, NRH-UPS1) that are rich in collagens, FN1, THBS1, and MMPs. PFN2 (EMT hallmark, RHO-GTPase/formin actin dynamics), PTK2/FAK (focal-adhesion/apical-junction signaling central to mesenchymal migration), GPNMB (KRAS-signaling-up, a mesenchymal/invasive marker), IGFBP7 (myogenesis/SASP, stromal senescence-associated secretome), and KANK1 (actin–integrin/focal-adhesion coupling protein) reinforce this mesenchymal cytoskeletal/invasive signature that characterizes non-dependent lines.<br><br>4. Mesenchymal/stromal lineage markers (-): LMNA (Lamin A/C, a classical marker that is abundant in fibroblast/mesenchymal cells but nearly absent in lymphocytes, fitting the hematopoietic-vs-stromal split) and TNFAIP2 (TNF-α/NF-κB and interferon-gamma–responsive gene frequently induced in stromal/endothelial/inflammatory microenvironments seen in the mesenchymal "No" lines) further support the mesenchymal, non-dependent cellular context. |

| | | | | | | | | |
|---|---|---|---|---|---|---|---|---|
| Seen | VCL | Apical Junction, Mitotic Spindle | Cellular responses to stimuli, Disease, Hemostasis, Immune System, Muscle contraction, Signal Transduction | 0.2003 | 0.7222 | 0.7179 | AGMO, AGT, AKR1C2, ANXA13, AXL, BIN1, CALB1, CAVIN3, CCN1, CCN2, CCND3, CDH3, CHRNA1, CNN3, CNPY4, COL14A1, DDIT4L, DST, ECI2, EDIL3, ENO3, EPHX1, FRMD6, FXYD6, GBE1, HAVCR1, HSD17B11, KAZALD1, LDHB, LGMN, LOXL2, MEF2C, MSLN, NGFR, NNMT, NPTX2, NPY1R, PAGE2B, PDLIM7, PLLP, PPL, QPRT, SFTA2, SMOC1, STARD4, STAT6, TGFB2, TMEM35B, TNFSF9, ZYX | 1. Mesenchymal/EMT-associated ECM and focal-adhesion/cytoskeletal remodeling (+): VCL (vinculin) is a core focal-adhesion/adherens-junction mechanotransduction protein, and the Yes samples show classic mesenchymal/stromal-like transcriptomes (vimentin, collagens, SPARC, actin regulators). CCN1 and CCN2 (CYR61/CTGF) are canonical EMT-hallmark matricellular proteins that signal through integrins/focal adhesions. EDIL3 and LOXL2 are also EMT-hallmark genes encoding an integrin-binding ECM protein and a collagen/elastin cross-linking enzyme, respectively, consistent with a fibrotic/mesenchymal ECM program that would increase reliance on vinculin-based adhesion complexes. DST (dystonin) carries the EMT and Mitotic-Spindle hallmarks (the latter shared directly with VCL) and acts as a cytoskeletal linker protein analogous in function to vinculin. TGFB2 shares the specific Reactome pathway "Response to elevated platelet cytosolic Ca2+" with VCL and is a central driver of TGF-β/ECM-remodeling mesenchymal signaling. NNMT is an EMT-hallmark metabolic enzyme characteristic of stromal/mesenchymal cells. AXL is a well-established receptor tyrosine kinase marker of the mesenchymal/EMT-high cancer cell state. ZYX (zyxin) shares the Apical Junction hallmark with VCL and is a direct vinculin-binding LIM-domain protein at focal adhesions, providing a very direct mechanistic tie. CNN3 (calponin-3) and PDLIM7 are actin-cytoskeleton–associated, myogenesis-hallmark proteins functionally analogous to vinculin’s cytoskeletal scaffolding role. CAVIN3 links caveolae to cortical actin and mechanotransduction. AGT (angiotensinogen) feeds GPCR/RAS signaling associated with smooth-muscle/mesenchymal contractile paracrine programs, overlapping VCL's "Muscle contraction" top-level annotation. LGMN (legumain) is an ECM-degrading protease implicated in tumor-stroma invasion/matrix remodeling. SMOC1 is a SPARC-family secreted matricellular glycoprotein consistent with the same ECM axis. FRMD6 is a FERM-domain upstream regulator of the Hippo pathway that senses cytoskeletal/mechanical tension, mechanistically connected to focal-adhesion-based mechanotransduction.<br><br>2. Epithelial-junction identity (-): CDH3 (P-cadherin) shares the Apical Junction hallmark with VCL and encodes a classical epithelial adherens-junction cadherin; PPL (periplakin) is a desmosome/cornified-envelope structural protein of differentiated epithelia; MSLN (mesothelin) is a surface glycoprotein marking epithelial/mesothelial differentiation; HAVCR1 (KIM-1) is an epithelial injury/differentiation marker. These epithelial identity genes mark the opposite pole from the mesenchymal/focal-adhesion-dependent state that favors VCL dependency, consistent with the strongly epithelial (keratin/claudin/EpCAM-high) transcriptomes seen in the No examples (e.g., COLO-678, GP5d).<br><br>3. Myogenic terminal-differentiation program (-): CHRNA1 (muscle nicotinic acetylcholine receptor subunit), MEF2C (muscle differentiation transcription factor), ENO3 (muscle-specific enolase), and BIN1 (myogenesis hallmark, also sharing the Mitotic Spindle hallmark with VCL; mediates T-tubule membrane biogenesis in differentiated myofibers) together mark a terminally differentiated, post-mitotic muscle phenotype distinct from the dynamic actin-remodeling/mesenchymal state that depends on vinculin-based focal adhesions, plausibly explaining their negative association with VCL dependency. |
| Seen | VPS4B | Pperoxisome, Protein Secretion | Disease, Vesicle-mediated transport | 0.1021 | 0.75 | 0.5952 | DSG2, DSP, F11R, IL6, ISG15, NET1, PBK, SCARB1, ST14, TES | 1. Desmosomal / tight-junction epithelial identity (+): DSG2, DSP, F11R, and ST14 are all core epithelial junctional or epithelial-barrier genes (desmosomal cadherin, desmosomal plaque protein, tight-junction JAM-A, and the epithelial serine protease matriptase involved in cornified-envelope/epithelial integrity programs). Their enrichment in Yes samples fits the fact that VPS4B dependency segregates with carcinoma/epithelial lineage lines (OVMANA, OE33, BICR22, OCUM-1, UM-UC-1 — all keratin/claudin/desmosome-rich), as opposed to the mesenchymal sarcoma and lymphoid lines in the No group that lack this epithelial junctional architecture.<br><br>2. ESCRT/exosome-dependent unconventional secretion (+): ISG15 and IL6 can be linked to VPS4B's documented role in ESCRT-mediated membrane budding (the same "budding and maturation" machinery used for HIV virion release is co-opted for multivesicular body/exosome biogenesis). ISG15 biologically conjugates to ESCRT-associated factors (e.g., TSG101) to modulate budding, directly tying it to the same vesicle-budding machinery as VPS4B. IL6, a cytokine known to be packaged and released via exosomal/ESCRT-dependent secretory routes in carcinoma cells, fits the "Protein Secretion" hallmark annotated for VPS4B itself, linking elevated IL6 expression to cells more reliant on ESCRT-based secretory trafficking (and thus VPS4B dependency).<br><br>3. RhoGTPase-driven cytokinetic abscission (+): NET1, a RhoA-specific GEF operating within the RHOA/RHOB GTPase cycle, is mechanistically relevant because VPS4B/ESCRT-III machinery executes the terminal membrane-abscission step of cytokinesis, a process requiring RhoA-regulated actomyosin remodeling at the midbody. Elevated NET1 in Yes samples is consistent with cells relying more heavily on this RhoA-ESCRT-coupled abscission pathway.<br><br>4. Alternative vesicular/lipid-trafficking redundancy (-): SCARB1 shares the top-level "Vesicle-mediated transport" category with VPS4B but operates through a distinct scavenger-receptor/HDL-lipid uptake route rather than ESCRT-dependent budding. Its association with non-dependent (No) samples suggests that cells equipped with this alternative lipid/membrane trafficking pathway may have reduced reliance on VPS4B-ESCRT function for membrane homeostasis, providing a plausible compensatory mechanism for a negative association. |

| | | | | | | | | |
|---|---|---|---|---|---|---|---|---|
| Seen | WWTR1 | Myogenesis, TGF-beta Signaling | Developmental Biology, Gene expression (Transcription), Muscle contraction, Signal Transduction | 0.2781 | 0.735 | 0.7703 | AHR, ANXA8L1, BEX3, CCN1, CD44, COL6A2, CORO1A, CSF1, DKK1, EFEMP1, EMP2, HPGD, IGFBP7, ITGA3, KITLG, LGALS3, NDST1, NRG1, SERPINB6, STING1, UACA, WWTR1 | 1. Direct Hippo-YAP/TAZ transcriptional output (+): WWTR1 itself is the top hit, confirming on-target signal. CCN1 (CYR61) is one of the best-characterized direct YAP/TAZ-TEAD target genes, and CD44 (a stemness/CD44-EMT surface marker) is a well-documented downstream effector of YAP/TAZ-driven transcriptional programs, consistent with cells that are transcriptionally "addicted" to active WWTR1 output also being functionally dependent on WWTR1.<br><br>2. EMT/mesenchymal matrix-remodeling program (+): COL6A2 (collagen VI, EMT and Myogenesis hallmark, shares the Myogenesis hallmark with WWTR1), EFEMP1 (ECM/elastic-fiber associated glycoprotein), NDST1 (heparan-sulfate glycosaminoglycan biosynthesis enzyme feeding ECM/proteoglycan assembly), and IGFBP7 (Myogenesis hallmark, shared with target, and part of the senescence-associated secretory phenotype often co-opted in mesenchymal/stromal states) together reflect the fibrotic, ECM-rich, mesenchymal transcriptional state that WWTR1(TAZ)-driven cells characteristically adopt. LGALS3 (galectin-3), annotated to "Transcriptional regulation by RUNX2," links to the same RUNX2-YAP1 transcriptional node explicitly listed in WWTR1's own pathway annotations ("RUNX2 regulates osteoblast differentiation," "RUNX3 regulates YAP1-mediated transcription"), supporting a shared osteogenic/mesenchymal transcriptional circuit.<br><br>3. Integrin/mechanotransduction-cytoskeletal axis upstream of Hippo (+): ITGA3 (integrin, ECM/cell-surface adhesion, mechanosensing) and UACA (RHOH GTPase cycle, actin/cytoskeletal regulation) both feed into the integrin-FAK-RhoA-actin tension axis that is a canonical upstream activator of nuclear YAP/TAZ activity, consistent with cells relying on this mechanosensing input also depending on WWTR1 for downstream transcription.<br><br>4. Wnt-Hippo crosstalk (+): DKK1, a Wnt ligand antagonist and EMT-hallmark gene, reflects the well-described reciprocal regulation between the Wnt/β-catenin and Hippo-YAP/TAZ pathways (TAZ sequesters Dishevelled; Wnt antagonism is tied to TAZ/YAP-driven transcriptional states), fitting a coherent crosstalk mechanism.<br><br>5. YAP/TAZ-driven paracrine immune remodeling (+): CSF1, a macrophage colony-stimulating factor, is consistent with reports that YAP/TAZ-active tumor cells upregulate CSF1 to recruit/polarize tumor-associated macrophages, representing a non-cell-intrinsic but mechanistically linked consequence of elevated WWTR1 activity.<br><br>6. Epithelial/differentiated identity antagonizing WWTR1 dependency (-): EMP2 (epithelial membrane protein), HPGD (15-hydroxyprostaglandin dehydrogenase, a marker of differentiated epithelium frequently lost in dedifferentiated/mesenchymal tumors), and NRG1 (ERBB2/ERBB receptor ligand signaling, associated with differentiated epithelial lineages) together mark a more epithelial, differentiated transcriptional state that is mechanistically opposed to the mesenchymal, YAP/TAZ-dependent phenotype, explaining their negative association.<br><br>7. Immune/leukocyte lineage markers reflecting a non-mesenchymal, immune-infiltrated context (-): CORO1A (leukocyte actin-regulatory protein) and STING1 (innate immune cytosolic DNA-sensing pathway) both mark hematopoietic/immune lineage or immune-signaling activity rather than the stromal/mesenchymal tumor-intrinsic state associated with WWTR1 dependency, consistent with their negative association with Yes status. |

| | | | | | | | |
|---|---|---|---|---|---|---|---|
| Seen | ZEB2 | Cell-Cell communication, Developmental Biology | 0.1938 | 0.7778 | 0.7857 | ASB2, ASRGL1, ATP1B1, B2M, BCAR1, CCDC85C, CD99, CEP170, CLEC11A, COL8A1, CSAG1, CT45A3, CYB5A, ECM1, ELL2, EREG, GLIPR2, GNE, H2AC6, HHEX, HMCN1, HOXC10, HSD17B11, IFI16, IFI44L, IFIT3, IGFBP7, ITM2C, JUP, KCTD12, KRT19, LSR, LYPD1, MAGEA12, MAGEA3, MAGEA6, MARCKSL1, MEOX2, MLF1, NCEH1, NCKAP1L, NOTCH2NLA, OLR1, PAGE2, PERP, PLCB4, PLPP2, PTGR1, PXYLP1, RBP7, RFLNB, RHOF, SDC1, SELENON, SLC16A6, SLCO4A1, SPANXB1, SPATS2L, SYNGR1, SYNM, SYTL5, TBC1D1, TUBB2B, VAMP5, VIM, VLDLR, ZEB2 | 1. EMT/mesenchymal matrix-cytoskeletal remodeling program (+): ZEB2 itself is the master EMT transcription factor (its own annotation includes CDH11 regulation and neural-plate formation), and the Yes-side gene set is enriched for canonical mesenchymal/ECM and cytoskeletal-remodeling genes that would be expected to co-occur with a ZEB2-driven mesenchymal state: VIM (core EMT hallmark intermediate filament), ECM1 (EMT hallmark secreted glycoprotein), COL8A1 (collagen/ECM assembly), HMCN1 (extracellular matrix glycoprotein hemicentin), CLEC11A (secreted stromal/osteogenic growth factor), SYNM (synemin, mesenchymal/muscle-type intermediate filament), MARCKSL1 (actin-cortex remodeling protein linked to cell motility), TUBB2B (microtubule cytoskeleton remodeling), NCKAP1L (WAVE-complex/Rac-driven actin polymerization supporting motility), RFLNB (actin-bundling regulator downstream of RhoA), and IGFBP7 (myogenesis/SASP-associated stromal secretory factor often enriched in mesenchymal/stromal cells).<br><br>2. Neural crest / neuroectodermal developmental lineage (+): Consistent with ZEB2's documented role in anterior/posterior neural plate formation, several Yes-side genes mark neural-crest or neuroectodermal lineages in which ZEB2 dependency is classically observed (e.g., neuroblastoma/Ewing-type lines): CD99 (classic neuroectodermal/small-round-cell tumor surface marker), HHEX (developmental homeobox TF active in early lineage specification), PLCB4 (enriched in neural-crest-derived melanocytic/chondrocytic lineages), SYNGR1 (synaptic-vesicle protein typical of neuroendocrine/neural lineages), VAMP5 (vesicle-trafficking protein upregulated during myogenic/mesenchymal differentiation), and VLDLR (Reelin-pathway receptor governing neuronal/neural-crest cell migration).<br><br>3. Interferon-stimulated gene signature associated with EMT-high state (+): IFI16, IFI44L and IFIT3 are classical interferon-stimulated genes; elevated basal ISG/innate-immune signatures are a recognized correlate of mesenchymal, genomically unstable tumor states, consistent with co-occurrence alongside ZEB2-driven EMT dependency.<br><br>4. Epithelial cell-cell junction/adhesion identity (-): JUP (plakoglobin, desmosome/adherens-junction protein directly linked to CDH11 interactions—mechanistically opposing ZEB2's repression of junctional/cadherin programs), KRT19 (epithelial keratin cytoskeleton), PERP (desmosome-associated, cornified-envelope formation), LSR (tricellular tight-junction component), SDC1 (epithelial syndecan, EMT-hallmark gene whose loss marks EMT), and RHOF (apical-junction-associated GTPase) collectively mark an intact epithelial junctional program that is antagonistic to the ZEB2-driven mesenchymal state and thus associates with non-dependency.<br><br>5. MHC class I antigen-presentation/epithelial immune visibility (-): B2M (core MHC-I component) and ASB2 (class I MHC antigen processing) mark an immunologically visible, differentiated epithelial state; EMT/ZEB2-high states are known to downregulate antigen presentation machinery as part of immune evasion, so high expression of these genes associates with non-dependency.<br><br>6. EGFR/ERBB ligand-driven epithelial proliferative signaling (-): EREG (epiregulin), an EGFR/ERBB2 ligand driving epithelial proliferative signaling, represents a growth program distinct from and generally antagonistic to the mesenchymal/invasive ZEB2 program, consistent with its negative association.<br><br>7. Cancer-testis/differentiation antigen module marking a non-EMT differentiated state (-): MAGEA3, MAGEA6, MAGEA12, CSAG1, PAGE2, SPANXB1 and CT45A3 form a co-regulated cancer-germline antigen cluster (commonly driven by promoter demethylation) that is classically associated with the differentiated/proliferative (non-invasive, non-mesenchymal) phenotype in melanoma and other cancers, opposite to the dedifferentiated/EMT-like phenotype favoring ZEB2 dependency. |

| | | | | | | | | |
|---|---|---|---|---|---|---|---|---|
| Unseen in SFT | ATP2C1 | Inflammatory Response, UV Response Dn | Transport of small molecules | 0.0548 | 0.75 | 0.5455 | BAIAP2, CDH13, CLEC11A, CTSH, ELL3, IDH2, ITM2C, NHERF1, NMRAL1, PELI1, RAB25, SOX2, STARD10 | 1. Golgi/secretory-pathway cargo processing (+): ITM2C and CLEC11A are both type-II/secreted glycoproteins that transit the Golgi secretory pathway for folding, glycosylation, and export. ATP2C1 (SPCA1) is the Golgi-resident Ca2+/Mn2+ pump required for normal Golgi ion homeostasis, glycosylation enzyme activity, and secretory cargo maturation. Cells with high dependence on properly functioning Golgi secretory machinery (reflected by expression of secretory cargo/clients such as ITM2C and CLEC11A) would be expected to be more sensitive to loss of ATP2C1 Golgi Ca2+/Mn2+ transport, consistent with their (+) association with dependency.<br><br>2. Non-epithelial/mesenchymal-neuroendocrine lineage identity (+): CDH13 (T-cadherin), an atypical GPI-anchored cadherin that is epigenetically silenced in epithelial carcinomas but retained/expressed in mesenchymal, neuroendocrine, and sarcoma-like lineages, fits with the Yes (dependent) example lines being non-epithelial (Ewing sarcoma, glioma, small-cell lung carcinoma, myeloma, lymphoma) rather than the squamous/epithelial lines in the No group.<br><br>3. Elevated mitochondrial oxidative metabolism (+): IDH2, a TCA-cycle/OXPHOS enzyme, tracks with the generally higher mitochondrial/proliferative metabolic state often seen in high-grade, non-epithelial, rapidly dividing dependent lines (Yes group), consistent with a weak but plausible metabolic-fitness correlate of ATP2C1 dependency rather than a direct pathway overlap.<br><br>4. Epithelial/squamous differentiation identity (-): RAB25 (epithelial-specific Rab GTPase controlling apical recycling/integrin trafficking), SOX2 (squamous-lineage transcription factor commonly amplified in squamous carcinomas), NHERF1 (apical membrane/microvillar PDZ scaffold protein, classic epithelial polarity marker), CTSH (lysosomal protease enriched in squamous/epithelial tissues, involved in surfactant metabolism), STARD10 (lipid-transfer protein enriched in mammary/epithelial cancers), and BAIAP2 (actin/apical-junction regulator downstream of CDC42/RAC/WAVE, hallmark "Apical Junction") all mark an epithelial/squamous differentiation program. This fits the No (non-dependent) example lines, which are predominantly squamous/epithelial carcinomas (SNU-503, RERF-LC-Ad1, SCC-9, OAW28, LOU-NH91) expressing strong keratin/epithelial-junction signatures, suggesting that cells with a well-differentiated epithelial/squamous identity are less reliant on ATP2C1-dependent Golgi function. |
| Unseen in SFT | CBFB | | Developmental Biology, Gene expression (Transcription), Signal Transduction | 0.1958 | 0.725 | 0.7349 | ATP1B1, CAV2, CTNND1, ITGB4, LAMA5, LAPTM5, NCKAP1, NREP, SMARCA2, TM4SF1 | 1. Hematopoietic/myeloid-lymphoid lineage identity (+): LAPTM5 is a lysosomal transmembrane protein that is characteristically and highly expressed across hematopoietic and leukemic lineages (myeloid, lymphoid, megakaryocytic) and is abundantly present across the AML/ALL/CML "Yes" example cell sentences (KASUMI-1, MOLM-13, CML-T1, RCH-ACV, U-2904). Since CBFB/RUNX1 is a master regulator of hematopoietic differentiation, dependency on CBFB is expected to track with retained hematopoietic/leukemic identity, for which LAPTM5 is a strong marker.<br><br>2. Direct RUNX1-CBFB transcriptional complex cofactor (+): SMARCA2 is explicitly annotated as sharing the Reactome pathway "RUNX1 interacts with co-factors whose precise effect on RUNX1 targets is not known" with the CBFB target itself. SMARCA2 is a SWI/SNF chromatin-remodeling ATPase that can physically partner with RUNX1-containing complexes to open chromatin at RUNX1/CBFB target loci, providing a direct mechanistic rationale for its association with CBFB dependency.<br><br>3. Epithelial junction/basement-membrane identity (-): CTNND1 (p120-catenin, Apical Junction hallmark, cadherin-complex component), ITGB4 (Apical Junction hallmark, hemidesmosome/laminin receptor), and LAMA5 (laminin, basement-membrane/ECM component binding integrins) are all core structural components of epithelial cell-cell and cell-matrix junctions. Their association with non-dependency reflects an epithelial rather than hematopoietic transcriptional program, consistent with the squamous/carcinoma "No" examples (BICR22, KYSE-510, MGH-AOVC1, CAL27, NCI-H322) that richly express keratins, claudins, desmosomal and hemidesmosomal genes — a cell state in which the RUNX1/CBFB hematopoietic differentiation program is not operative.<br><br>4. Epithelial/caveolar and tetraspanin membrane identity (-): CAV2 (caveolin-2, a structural component of caveolae enriched in squamous/epithelial carcinoma lines) and TM4SF1 (a tetraspanin-family epithelial surface marker) further mark the non-hematopoietic, epithelial/carcinoma identity of the "No" samples, reinforcing the lineage-mismatch rationale for lack of CBFB dependency.<br><br>5. Epithelial basolateral membrane polarity machinery (-): ATP1B1, the beta-subunit of the Na+/K+-ATPase, is a core determinant of epithelial basolateral membrane identity and polarity, and its association with non-dependency is consistent with the squamous/carcinoma epithelial context of the "No" samples versus the non-polarized hematopoietic blast morphology of the CBFB-dependent "Yes" samples. |

| | | | | | | | |
|---|---|---|---|---|---|---|---|
| Unseen in SFT | CDS2 | Metabolism | 0.2665 | 0.7604 | 0.771 | MAL2, PLIN3 | 1. Epithelial/luminal differentiation identity (-): MAL2 is a marker of epithelial/luminal differentiation and is linked to cholesterol homeostasis and apical membrane trafficking in polarized epithelial cells. Its association with "No" (non-dependency) fits a pattern in which well-differentiated epithelial carcinoma lines (seen in the No examples, which are rich in KRT, EPCAM, CDH1, CLDN, TACSTD2 markers) rely less on CDS2-driven phospholipid (PI/PG) synthesis for membrane turnover, perhaps because their cholesterol/lipid raft-based membrane organization and slower proliferative/trafficking demands reduce need for the CDP-DAG branch of phospholipid metabolism that CDS2 governs.<br><br>2. Lipid droplet/phospholipid metabolism coupling (+): PLIN3 is a lipid droplet coat protein involved in triglyceride catabolism, lipophagy, and vesicle-mediated lipid trafficking — processes mechanistically adjacent to the phosphatidylglycerol/phosphatidylinositol synthesis pathway that CDS2 feeds via CDP-diacylglycerol production. Cells with active lipid droplet dynamics and lipid trafficking (as reflected by elevated PLIN3) are more likely to depend on CDS2-mediated CDP-DAG flux to support ongoing membrane phospholipid and glycerolipid synthesis, consistent with its positive association with dependency (Yes). This fits with the lipid-metabolism-rich signature (SCD, FADS1/FADS2, ACSL4, PLIN2) seen among the Yes-associated hematologic/leukemic lines (e.g., HEL), which exhibit high membrane lipid turnover. |
| Unseen in SFT | CHMP4B | Autophagy, Cell Cycle, Disease, Programmed Cell Death, Vesicle-mediated transport | 0.8803 | 0.7159 | 0.663 | AHNAK2, ARHGAP30, ATP10A, BAMBI, CD86, CDH1, CEP170, COL6A1, COL6A2, DOCK8, DSG2, EMP2, EMP3, FAH, FBLIM1, FHL1, GAL, GRB7, GSDMB, IGSF8, KANK2, KLF5, KRT19, LTBR, MGST1, NCF1, OPN3, PAM, PKDCC, PLOD2, RHOD, RTL8A, SLC2A5, STOM, TCEA2, TES, TMEM54, TSPOAP1, UNC13D | 1. ESCRT/membrane- and vesicle-biology link (+): GSDMB is a pore-forming gasdermin executor of pyroptosis, and CHMP4B/ESCRT-III is the machinery that reseals and repairs the plasma membrane during pyroptotic pore formation (shared "Pyroptosis" pathway) — cells with high GSDMB expression plausibly depend more on ESCRT-III/CHMP4B-mediated membrane repair to survive, explaining the Yes association. IGSF8 is a tetraspanin-partner protein enriched in multivesicular-body/exosome membranes, directly connecting to CHMP4B's role in MVB biogenesis and ESCRT-mediated membrane budding. STOM (stomatin) is a membrane raft/vesicle trafficking protein linked to RHO-GTPase-regulated membrane remodeling, consistent with a cell state that relies more heavily on ESCRT-driven membrane dynamics. PAM carries a "Protein Secretion" hallmark, tying it to the general secretory/vesicular trafficking machinery that CHMP4B also supports.<br><br>2. Mesenchymal/EMT–ECM–cytoskeletal remodeling program (+): COL6A1, COL6A2, and PLOD2 are collagen/ECM-modifying genes with EMT and ECM-organization annotations; EMP3 carries the EMT hallmark directly. FBLIM1 and FHL1 are cytoskeletal/focal-adhesion and myogenesis-linked adhesion proteins, and KANK2 is a known talin-binding, integrin/focal-adhesion regulator. Together these mark a mesenchymal, ECM-remodeling, highly migratory cell state (consistent with the Yes example lines being sarcoma/melanoma/glioma-like with strong collagen/ECM signatures), which plausibly requires more membrane trafficking/remodeling capacity (via ESCRT-III/CHMP4B) to support invasive/migratory behavior and sustain high membrane turnover.<br><br>3. Centrosome/cytokinetic machinery (+): CEP170 is a centrosomal/ciliary protein involved in microtubule organization during mitosis; CHMP4B itself has a well-documented role in abscission/midbody resolution during cytokinesis and nuclear envelope resealing, so co-dependency on centrosomal regulators like CEP170 is mechanistically plausible.<br><br>4. Epithelial junction/differentiation identity (-): CDH1 (E-cadherin, Apical Junction hallmark) and DSG2 (desmosomal cadherin) are core epithelial junction proteins; KRT19 is an epithelial keratin; EMP2 is an epithelial membrane protein; KLF5 is a canonical epithelial-differentiation transcription factor; BAMBI is a TGF-beta pseudoreceptor that dampens TGF-beta/EMT signaling, reinforcing epithelial identity. This coherent epithelial/junctional signature marks a differentiated, non-mesenchymal state that is the mirror image of the Yes-side EMT program, consistent with reduced CHMP4B dependency.<br><br>5. Immune/leukocyte lineage and Rho-family GTPase signaling (-): CD86, LTBR, DOCK8, NCF1, UNC13D, MGST1, and SLC2A5 are all annotated within Immune System pathways (costimulation, NF-kB, neutrophil degranulation, phagocyte ROS production), marking a hematopoietic/immune lineage identity rather than a proliferative solid-tumor epithelial/mesenchymal state. ARHGAP30, DOCK8, NCF1, and RHOD all share RAC/RHO GTPase cycle annotations, pointing to a leukocyte-type Rho-GTPase signaling axis that is distinct from the ESCRT/cytoskeletal-remodeling axis favoring dependency; together these genes mark a cell lineage/signaling context associated with lower CHMP4B reliance. |

| | | | | | | | | |
|---|---|---|---|---|---|---|---|---|
| Unseen in SFT | DLG5 | Estrogen Response Late | Signal Transduction | 0.097 | 0.7031 | 0.6538 | ADIRF, AGAP3, ASNS, BEX4, BHLHE40, BTG1, CHCHD10, CHPT1, CLDN1, COL4A2, CORO1B, CUEDC1, DHRS3, DST, FST, HOXB3, KRTCAP3, MYOF, NHERF1, NHERF2, PCOLCE, PCSK9, PON2, PYGL, S100A13, SCCPDH, SDC1, SLC39A4, SMAD4, TCEAL4 | 1. Epithelial cell-cell/cell-matrix junction scaffolding (+): CLDN1 (core tight-junction transmembrane protein), SDC1 (heparan-sulfate proteoglycan central to epithelial cell-surface adhesion and polarity), DST (dystonin, a hemidesmosome/cytoskeletal linker that directly shares the RHOU, RHOV, RND1, RND2, RND3 GTPase-cycle pathways with DLG5 itself), and NHERF2 (a PDZ-domain scaffold protein of the same functional class as DLG5 that organizes apical membrane complexes in polarized epithelial cells). These genes point to lines that retain an intact, junction-dependent epithelial architecture, a context in which the DLG5 scaffold (itself a PDZ/CARD-domain polarity protein acting through Rho-family GTPases) would be functionally required, explaining the Yes association.<br><br>2. Cytoskeletal/Rho-GTPase-linked remodeling (+): DST and CORO1B (an actin-binding coronin family protein) support the idea that DLG5-dependent lines rely on dynamic coupling between junctional complexes and the actin cytoskeleton, consistent with DLG5's documented role in linking cell junctions to Rho-GTPase-driven cytoskeletal remodeling (the RHOU/RHOV/RND1-3 pathways explicitly shared with DST).<br><br>3. Squamous/epithelial differentiation program (+): ADIRF (a canonical marker of differentiated squamous/urothelial epithelium), DHRS3 (retinoic-acid metabolizing enzyme involved in epithelial differentiation signaling), and MYOF (myoferlin, a membrane-trafficking protein sharing the Estrogen Response Late hallmark with DLG5, consistent with a differentiated epithelial/luminal lineage) mark a well-differentiated epithelial state plausibly dependent on DLG5-maintained polarity.<br><br>4. Basement membrane/ECM support of epithelial sheets (+): COL4A2 (type IV collagen, a basement-membrane component and EMT-hallmark gene) reflects the structural ECM scaffold that underlies polarized epithelial monolayers whose junctional integrity is maintained by DLG5. |

| | | | | | | | | |
|---|---|---|---|---|---|---|---|---|
| Unseen in SFT | EXT1 | Glycolysis, Hypoxia | Disease, Metabolism | 0.155 | 0.7143 | 0.6111 | AKR1C3, ALDH1A1, AP1S2, APCDD1L, ATF3, AXIN2, C1R, CAMK2D, CASP1, CCDC80, CCL2, CD320, CD74, CD99, CHPT1, CNN2, COL5A2, CST3, CXCR4, DKK1, DPP7, DST, ELOVL5, ERAP2, FN1, FOSL2, GALNT10, GCNT3, GPD2, HEXB, HPGD, IFITM3, IL1B, IL6ST, KYNU, LAPTM5, MOK, MUC13, MYL9, NAMPT, NDST1, NR3C1, OCLN, PCDH7, PEG10, PHACTR1, PPP1R13L, PTGR1, PTGS1, PYGB, RDH10, RHOC, SEC11C, SLC35F2, SOX4, SPANXD, SPTSSB, TGFA, TM4SF18, TM7SF2, TMEM101, TPM2, TSPAN8 | 1. ECM/proteoglycan and mesenchymal-cytoskeletal structural program (+): EXT1 encodes a glycosyltransferase required for heparan-sulfate proteoglycan (HSPG) chain elongation, a core component of the ECM. Consistent with this, several Yes-associated genes are direct participants in GAG/ECM biology or mesenchymal cytoarchitecture: HEXB (lysosomal GAG/glycosphingolipid catabolism, same metabolic family as HS-GAG), NDST1 (a direct partner enzyme in HS-GAG biosynthesis, and shares the Hypoxia hallmark with EXT1), GCNT3 and MUC13 (mucin-type O-glycosylation machinery, part of the broader glycoconjugate-biosynthesis network), COL5A2 (fibrillar collagen, ECM assembly), DST (hemidesmosome/ECM attachment, EMT hallmark), CCDC80 and CST3 (secreted ECM-associated/matricellular proteins), C1R (complement protease with a collagen-like domain), CD99 (classic bone/sarcoma mesenchymal surface marker), TSPAN8 (tetraspanin scaffolding of integrin/ECM complexes), PCDH7 (adhesion molecule linked to Rho GTPase cycling), and the cytoskeletal/contractile genes TPM2, MYL9, CNN2, RHOC (actomyosin/Rho-driven mesenchymal motility, consistent with the fibroblast/osteosarcoma/mesothelioma lineage of the Yes samples). OCLN, though classically a tight-junction protein, is annotated specifically to the "EMT during gastrulation" Reactome pathway, placing it within this same developmental EMT axis.<br><br>2. Wnt–heparan sulfate proteoglycan crosstalk (+): Heparan sulfate chains made by EXT1 act as co-receptors that shape Wnt ligand gradients. AXIN2 (canonical Wnt target gene) and DKK1 (secreted Wnt antagonist, EMT hallmark) reflect activity of this HSPG-regulated Wnt signaling axis in EXT1-dependent cells.<br><br>3. Mesenchymal/stromal xenobiotic–retinoid–eicosanoid metabolic signature (+): AKR1C3, ALDH1A1 and RDH10 (retinoic acid biosynthesis/retinoid metabolism), PTGR1 and HPGD (prostaglandin degradation/reduction), and KYNU (tryptophan–kynurenine catabolism) form a coherent stromal/mesenchymal metabolic signature frequently seen in fibroblast-like, hepatic, and mesothelial lineages represented in the Yes examples (sarcoma, HCC, mesothelioma).<br><br>4. Inflammatory/fibrotic secretory stromal phenotype (+): IL1B and CASP1 (inflammasome/IL-1 processing axis), IL6ST (IL-6 family receptor signaling), FOSL2 (AP-1/hypoxia-TNF-NFkB transcription factor driving stromal gene expression, shares the Hypoxia hallmark with EXT1), and IFITM3 (interferon-stimulated gene often co-opted in invasive/mesenchymal states) reflect the chronic inflammatory, desmoplastic secretory phenotype typical of sarcoma/mesothelioma stroma.<br><br>5. Hypoxia/glycolysis hallmark shared with EXT1 but acting through a distinct, non-dependent lineage program (-): ATF3, CXCR4, PYGB and TGFA all share the Hypoxia and/or Glycolysis hallmark annotation with EXT1, yet associate with non-dependency, suggesting these genes mark an alternative HIF/glycolytic stress-response program (EGFR-TGFA signaling, CXCR4 chemotaxis, glycogenolysis via PYGB, ATF3 stress transcription) operating in epithelial/hematologic lineages independent of the heparan-sulfate/ECM route that drives EXT1 dependency.<br><br>6. Immune/hematologic lineage identity (-): AP1S2, CD74, ERAP2 (MHC class II/antigen-presentation machinery), DPP7 and LAPTM5 (lysosomal/leukocyte-restricted proteins), CCL2 (inflammatory chemokine), CD320 (expressed on proliferating lymphoid/plasma cells), NR3C1 (glucocorticoid receptor, central to lymphoid/myeloid biology), SOX4 (lymphoid progenitor transcription factor), and PEG10 (characteristically overexpressed in multiple myeloma) collectively mark the hematologic/immune lineages (myeloma, AML) among the No examples, which lack the mesenchymal ECM/HS-GAG dependence on EXT1.<br><br>7. Alternative (non-GAG) lipid/glycoconjugate metabolic program (-): CHPT1 (phosphatidylcholine synthesis), ELOVL5 (fatty-acid elongation), GPD2 (triglyceride/glycerophospholipid metabolism), GALNT10 (mucin-type O-glycosylation, a distinct glycoconjugate pathway from HS-GAG), PTGS1 (prostaglandin synthesis), SPTSSB (sphingolipid biosynthesis), TM7SF2 (cholesterol biosynthesis) and NAMPT (NAD-salvage metabolism) together describe a differentiated, lipid/glycoconjugate-centered metabolic identity distinct from the GAG/ECM-centered program linked to EXT1 dependency.<br><br>8. Neuroendocrine secretory peptide processing (-): SEC11C, part of the signal-peptidase complex involved specifically in maturation/secretion of neuroendocrine peptide hormones (ghrelin, GLP-1, GIP), is consistent with the neuroendocrine lineage (small-cell lung cancer) represented among non-dependent samples. |

| | | | | | | | | |
|---|---|---|---|---|---|---|---|---|
| Unseen in SFT | GRK2 | PI3K/AKT/mTOR Signaling | Signal Transduction, Vesicle-mediated transport | 0.0618 | 0.725 | 0.78 | AP1M2, CLDN4, CTNND1, EPCAM, HTATIP2, MAL2, RHOD, TINAGL1, TNNT1, TPD52L1, TSPAN13 | 1. Epithelial adhesion/junction identity (+): CLDN4 (tight-junction claudin, hallmark Apical Junction) and CTNND1 (p120-catenin, Apical Junction hallmark, adherens-junction/cadherin-complex component) mark a differentiated, junction-forming epithelial phenotype. EPCAM, a canonical epithelial surface adhesion molecule enriched in carcinoma cell lines, reinforces this same lineage signature. GRK2 is a GPCR kinase whose activity and substrate repertoire (G-alpha-q/s-coupled receptors, SMO) are most relevant in polarized epithelial cells that rely on tightly regulated GPCR/adhesion signaling for junction turnover, so dependency on GRK2 tracking with strong epithelial-junction identity is biologically coherent.<br><br>2. Vesicle-mediated trafficking / clathrin-pathway overlap (+): AP1M2 (mu2 subunit of the epithelial AP-1 clathrin adaptor complex, Golgi/vesicle biogenesis, polarized basolateral sorting) and TPD52L1 (Golgi-associated vesicle biogenesis) both fall under the same top-level "Vesicle-mediated transport" category as GRK2, whose own annotated pathways include "Cargo recognition for clathrin-mediated endocytosis." MAL2 (cholesterol-homeostasis hallmark but functionally an apical/trans-cytotic vesicle trafficking protein in epithelial cells) fits the same theme of intracellular membrane trafficking machinery that GRK2-mediated GPCR desensitization/endocytosis depends on.<br><br>3. Small GTPase-driven endosomal/cytoskeletal trafficking (+): RHOD, an atypical Rho GTPase annotated to the "RHOD GTPase cycle" and "RHO GTPases Activate Formins," regulates endosome motility and actin dynamics during receptor trafficking — a process mechanistically linked to GRK2's role in GPCR internalization and endosomal sorting following receptor phosphorylation.<br><br>4. Epithelial tetraspanin membrane scaffold (+): TSPAN13, a tetraspanin typically expressed on epithelial/carcinoma membranes and part of tetraspanin-enriched microdomains that organize surface receptor complexes (including with EpCAM-like adhesion molecules), is consistent with the overall epithelial-surface signaling context relevant to GPCR regulator GRK2. |
| Unseen in SFT | MYB | Estrogen Response Early, Estrogen Response Late | Developmental Biology, Gene expression (Transcription), Hemostasis, Signal Transduction | 0.1505 | 0.8214 | 0.7586 | ATF5, CAPN2, CDKN2C, CTSA, MYB, MYO1B, NCKAP1, PERP, PLK2, RDX, S100A4, SCARB2, SDC1, SLC38A5, SPARC, TIMP2, TRIP10 | 1. MYB autoregulatory/hematopoietic transcriptional program (+): MYB itself is the target gene and its own expression is the single strongest predictor of dependency, consistent with MYB's well-documented role as a master transcription factor sustaining self-renewal/undifferentiated states in hematopoietic progenitors and leukemia/lymphoma blasts (RUNX1-driven HSC differentiation, megakaryocyte/granulocyte developmental programs). High MYB expression marking a hematopoietic/leukemic lineage identity is the core mechanistic anchor for "Yes" samples (HEL, TANOUE, ST486, PEER, U-2946 are all leukemia/lymphoma lines).<br><br>2. Hematopoietic/progenitor-state maintenance and metabolic support (+): CDKN2C (p18INK4c, a cyclin D-CDK4/6 inhibitor implicated in hematopoietic stem/progenitor cell cycle control and multiple myeloma biology), S100A4 (a calcium-binding protein broadly expressed in myeloid/immune lineage cells, consistent with the hematopoietic identity of MYB-dependent lines rather than its alternative EMT role in solid tumors), SLC38A5 (an amino-acid transporter upregulated to support the high biosynthetic/proliferative demands of hematologic malignancies), and ATF5 (a stress-responsive transcription factor linked to blocking myeloid differentiation and supporting survival of immature hematopoietic/leukemic cells) together reflect the proliferative, lineage-restricted progenitor state in which MYB is essential.<br><br>3. Epithelial squamous terminal-differentiation identity (-): PERP (mediates formation of the cornified envelope, a hallmark of squamous epithelial terminal differentiation) and RDX (an ERM-family protein organizing epithelial cortical actin/membrane architecture) mark a differentiated epithelial identity found in the solid-tumor "No" lines (e.g., HSC-5 squamous carcinoma), biologically distant from the MYB-dependent hematopoietic lineage.<br><br>4. Extracellular matrix remodeling / mesenchymal identity (-): CAPN2 (ECM-degrading calpain), SPARC (osteonectin, EMT/ECM glycoprotein), SDC1 (EMT hallmark, ECM proteoglycan), TIMP2 (matrix metalloproteinase regulator), NCKAP1 (WAVE-complex actin regulator downstream of RAC GTPases driving mesenchymal migration), and TRIP10 (CIP4, actin/endocytic and RHOQ-linked cytoskeletal remodeling) collectively reflect a mesenchymal, ECM-engaged solid-tumor phenotype (seen in U-2 OS, LN-340, SNU-1105/1750) that is biologically unrelated to, and mutually exclusive with, the MYB-driven hematopoietic program.<br><br>5. Lysosomal/glycoprotein-processing solid-tumor identity (-): CTSA (lysosomal protease involved in glycosphingolipid catabolism and antigen presentation) and SCARB2 (lysosomal membrane protein involved in clathrin-mediated endocytosis) are enriched broadly in the epithelial/mesenchymal solid-tumor "No" lines, consistent with a non-hematopoietic cellular identity.<br><br>6. p53-associated growth-control state in solid tumors (-): PLK2, annotated to the p53 pathway and TP53-driven cell-cycle gene transcription, is consistent with a differentiated/growth-arrested solid-tumor state distinct from the MYB-dependent proliferative hematopoietic/leukemic program. |

| | | | | | | | |
|---|---|---|---|---|---|---|---|
| Unseen in SFT | NUP37 | Cell Cycle, Cellular responses to stimuli, Disease, Gene expression (Transcription), Immune System, Metabolism, Metabolism of RNA, Metabolism of proteins, Signal Transduction | 0.064 | 0.7083 | 0.6429 | BLVRA, CAVIN1, CLDN12, COL7A1, CTSL, FAM83H, HLA-A, IGF2BP2, INSIG1, ITM2C, NAPRT, RGS2, SPP1, SPRY2, TNFRSF1A, TPD52L1, TPM1, TSPAN8, ZYX | 1. Epithelial/junctional identity (+): CLDN12 is a claudin family tight-junction protein, and TSPAN8 is a tetraspanin strongly enriched in carcinoma/epithelial lineages (Protein Secretion hallmark, frequently used as an epithelial/carcinoma marker). FAM83H is a keratinocyte/desmosome-associated protein important for epithelial cytoskeletal organization. Together these mark a well-differentiated epithelial state, consistent with the strongly epithelial, high-proliferation carcinoma lines (HT115, HSQ-89, COLO 201) seen among the Yes examples that depend on the nucleoporin NUP37 for mitotic/nuclear-pore function.<br><br>2. Nuclear transport/antiviral-interferon axis (+): HLA-A shares a direct Reactome pathway with the target (SARS-CoV-2-host interactions), reflecting the documented overlap between nucleoporins (including NUP37) and nuclear import/export machinery used in antiviral and interferon-stimulated gene regulation. Elevated HLA-A/antigen-presentation activity may track with cells having intact, highly active nuclear transport/NPC machinery, i.e., higher reliance on NUP37.<br><br>3. Proliferative biosynthetic/metabolic support (+): INSIG1 (SREBP/cholesterol biosynthesis regulation, mTORC1 signaling hallmark) and NAPRT (NAD+ salvage via nicotinate metabolism) both support the high lipid/energy and biosynthetic demands of rapidly cycling cells, consistent with reliance on a core mitotic/nuclear-pore factor like NUP37.<br><br>4. EMT/mesenchymal identity (-): COL7A1, SPP1, and TPM1 are classic EMT-hallmark genes (collagen, osteopontin, tropomyosin) marking a mesenchymal, ECM-producing phenotype. This mesenchymal program is anti-correlated with the epithelial, highly proliferative state that depends on NUP37, consistent with their negative (No) sign, matching the mesenchymal/fibroblastic morphology of the No examples (HOTHC, U-178, COR-L105).<br><br>5. Mesenchymal/ECM-remodeling and caveolae program (-): CAVIN1 (caveolae formation, Adipogenesis/Hypoxia hallmark) and CTSL (collagen/ECM-degrading cathepsin) are both associated with stromal/mesenchymal and invasive-ECM remodeling programs, reinforcing a non-epithelial, lower-proliferation state less dependent on NUP37.<br><br>6. Attenuated receptor tyrosine kinase/MAPK output (-): SPRY2, a canonical negative-feedback inhibitor of FGF/EGFR-RAS-MAPK signaling, is associated with dampened proliferative drive, consistent with lower dependency on a mitotic/nuclear-pore gene like NUP37.<br><br>7. TNF/inflammatory-stress signaling (-): TNFRSF1A (TNF receptor 1, driving NF-κB/apoptotic/inflammatory signaling) marks a stress/inflammatory rather than proliferative transcriptional state, fitting the non-dependent, often mesenchymal/stromal-like No lines.<br><br>8. Mesenchymal cytoskeletal/mechanotransduction marker (-): ZYX, despite its "Apical Junction" hallmark annotation, functions predominantly as a focal-adhesion/actin-stress-fiber regulatory protein induced during mechanotransduction and mesenchymal remodeling, consistent with its negative association with NUP37 dependency. |
| Unseen in SFT | PAX8 | Developmental Biology | 0.0627 | 1 | 0.9286 | PAX8 | 1. PAX8 lineage/master-regulator identity (+): PAX8 is a transcription factor defining Müllerian/renal epithelial lineage identity, specifically marking the formation of intermediate mesoderm and nephric duct during development. Its own expression as the single predictive feature reflects that dependency on PAX8 is intrinsically tied to whether a cell line retains the PAX8-driven lineage program (as in Müllerian-derived ovarian/endometrial carcinomas), making PAX8 itself the direct mechanistic driver of the Yes phenotype — cell lines expressing/dependent on PAX8 are those whose transcriptional identity still requires this lineage-specifying factor for survival, consistent with the known role of PAX8 as a lineage-restricted oncogenic dependency in Müllerian cancers (ovarian, endometrial, renal) versus its dispensability in lineages (e.g., medulloblastoma, melanoma) that never relied on this developmental program. |

| | | | | | | | |
|---|---|---|---|---|---|---|---|
| Unseen in SFT | PRKAR1A | Cellular responses to stimuli, Disease, Hemostasis, Metabolism, Neuronal System, Signal Transduction, Transport of small molecules | 0.1187 | 0.7273 | 0.7292 | BAG3, BTG3, C2orf74, CAMK1, CD38, COL6A1, COL6A2, CTSZ, DEPTOR, DPP7, DSG2, DSP, EPCAM, FNDC3B, GAB1, HMCN1, IDH2, IKBIP, KCNN4, KRT7, LGALS1, MARVELD1, MLLT11, MT1G, NECTIN1, PPP1R3C, PTMS, S100A4, SLC7A11, SMAD1, ST14, TMX4, UBE2C, UBE2E2 | 1. Mesenchymal/EMT identity (+): LGALS1 (galectin-1, canonical EMT-associated glycan-binding protein highly expressed in the mesenchymal, high-confidence "Yes" cell sentences shown), S100A4 (fibroblast-specific protein/mesenchymal motility marker enriched in the same Yes examples), COL6A1 and COL6A2 (fibrillar collagen chains reflecting a mesenchymal/stromal ECM-producing state, both annotated to ECM organization/collagen assembly and, for COL6A2, explicitly to the EMT hallmark), and SLC7A11 (the cystine/glutamate antiporter xCT, part of the NRF2/oxidative-stress and p53 axis that is characteristically upregulated in mesenchymal, therapy-resistant tumor states). Together these mark the EMT-high, PRKAR1A-dependent samples (glioma/mesenchymal lines such as U-87 MG, SNU-1105, RPMI-7951, UW228, GAMG) seen in the Yes examples, consistent with PKA-regulatory-subunit loss (constitutive PKA activation) being more impactful in dedifferentiated/mesenchymal cells.<br><br>2. Proliferative/mitotic drive (+): UBE2C, a G2-M checkpoint/mitotic ubiquitin-conjugating enzyme, marks highly proliferative, aggressive tumor lines; its association with Yes fits the generally high-proliferation, mesenchymal-aggressive phenotype of the dependent cell lines.<br><br>3. cAMP/PKA–CREB axis crosstalk (+): CAMK1, a calcium/calmodulin-dependent kinase that like PKA can phosphorylate CREB1 and modulate neuronal/second-messenger signaling (overlapping functionally, though not via a shared annotated Reactome entry, with the target's own "CREB1 phosphorylation through Adenylate Cyclase activation" pathway), plausibly reflects cells with an active cAMP-responsive transcriptional program that is sensitized to loss of the PKA regulatory brake (PRKAR1A).<br><br>4. Epithelial junctional/differentiation identity (-): DSG2 and DSP (desmosomal cadherin/plakin components), NECTIN1 (adherens-junction protein, Apical Junction hallmark), EPCAM (canonical epithelial surface marker), KRT7 (simple epithelial keratin), MARVELD1 (tight-junction-associated MARVEL-domain protein), and ST14/matriptase (epithelial-restricted type II transmembrane serine protease). These are hallmark markers of differentiated epithelial/carcinoma identity, matching the epithelial, keratin/claudin-rich "No" example lines (SNU-1066, Shmac4, BFTC-905, LK-2, JAR). Their association with "No" fits a model in which well-differentiated epithelial cells, which rely less on cAMP/PKA-driven mesenchymal survival signaling, are not dependent on PRKAR1A loss for fitness. |

| | | | | | | | |
|---|---|---|---|---|---|---|---|
| Unseen in SFT | TLN1 | Cellular responses to stimuli, Developmental Biology, Disease, Hemostasis, Muscle contraction, Signal Transduction | 0.6148 | 0.7235 | 0.6892 | A1BG, ANO9, ANXA8L1, APCDD1L, ATP6V0A4, BAG3, BNIP3, BTN3A1, CA9, CAVIN1, CCN1, CCPG1, CDC42EP3, CERCAM, CGN, CKAP4, COL4A2, CPS1, CPVL, CTSL, CYFIP2, DDAH1, DENND3, EFEMP1, EFHD1, EIF1AY, EPHB2, ERMP1, ETHE1, FABP3, FAM89A, FGF5, FKBP9, FRMD4A, GADD45B, GATA4, GATA6, GJA1, GPR176, H1-2, HAS3, HCLS1, HGF, HSPA1A, HSPB2, INAVA, INF2, ITGB3, ITM2C, KBTBD8, KCNK1, KLHL4, LAMA5, LFNG, LIMD2, LYZ, MATN2, MFGE8, MICA, MID1IP1, MIF, MMP17, MUCL1, NKAIN4, NRBP2, NT5E, NTN4, ODC1, P3H2, PAG1, PCK2, PLK2, PLP2, PROM1, PROM2, PRSS23, RAB20, RAB34, RAI14, RBP1, REC8, REEP6, RGS18, RIN1, RPL39L, SDC1, SERPINE1, SLC7A8, SMARCA2, SOX9, SP100, SPRR2D, STARD13, TCEAL4, TCN1, TEAD4, TMEM139, TMT1A, TNFRSF19, TP53I3, TPD52L1, TRIB3, TRIM2, U2AF1, ZNF703 | 1. ECM/integrin and cell-adhesion receptor expression (+): ITGB3 (integrin β3, directly shares MAP2K/MAPK, RAF/RAS and p130Cas–integrin linkage pathways with TLN1, the canonical partner of talin in focal-adhesion/integrin activation), COL4A2, LAMA5 and NTN4 (basement-membrane/ECM ligands feeding integrin and non-integrin ECM receptors), MFGE8 (integrin-binding ECM glycoprotein), EPHB2 (adhesion/repulsion receptor signaling, EPH-ephrin forward signaling, L1CAM interactions), CERCAM (apical-junction/adhesion molecule), CAVIN1 (caveolae scaffold that organizes integrin/mechanosensing microdomains), and the ECM-remodeling enzymes CTSL, MMP17, P3H2, EFEMP1, HAS3, PRSS23 that build/degrade the matrix talin-dependent adhesions engage. All point to a talin-centric integrin–ECM adhesion axis being active in TLN1-dependent cells.<br><br>2. Rho-family GTPase / cytoskeletal effector signaling (+): CDC42EP3 (CDC42/RHOQ effector, shares MAPK family signaling cascades with TLN1), CKAP4 (RND2/RND3 GTPase-linked cytoskeletal scaffold), STARD13 (RHOA/RHOB/RHOC GAP), INF2 (actin-nucleating formin), RAI14 (actin-associated scaffold) and FRMD4A (Arf6/cytohesin-linked polarity scaffold implicated in front–rear polarity/EMT). These intracellular effectors are the downstream machinery that talin-nucleated integrin adhesions use to remodel actin.<br><br>3. Vesicular trafficking supporting adhesion turnover (+): RAB20, RAB34 (RAB geranylgeranylation/trafficking) and RIN1 (RAB-GEF) are consistent with RAB-mediated recycling of integrins/adhesion components required for dynamic talin-dependent adhesion turnover.<br><br>4. EMT/mesenchymal-hypoxic transcriptional program (+): CCN1, MATN2, GJA1, NT5E, SDC1, SERPINE1 (also sharing the Response to elevated platelet cytosolic Ca2+ pathway with TLN1) and GADD45B all carry an Epithelial-Mesenchymal-Transition hallmark; MIF reinforces a hypoxia/invasive-mesenchymal phenotype. Mesenchymal, motile cells are expected to rely more heavily on talin-driven integrin adhesion/traction.<br><br>5. Platelet/hemostatic G-protein signaling supporting integrin activation (+): RGS18, a platelet/megakaryocyte-enriched RGS protein that modulates Gi/Gq signaling upstream of talin-dependent "inside-out" integrin αIIbβ3 activation, fits directly with TLN1's own annotated role in platelet/hemostasis pathways.<br><br>6. Myogenic/muscle-lineage differentiation program (+): FABP3, HSPB2 and TPD52L1 carry the Myogenesis hallmark, matching TLN1's own top-level annotation in "Muscle contraction"/"Smooth Muscle Contraction," where talin anchors integrins at costameres.<br><br>7. Proteostasis/mechanosensory chaperone stress response (+): BAG3 (a known mechanosensor at adhesion/Z-disc structures that cooperates with small HSPs), HSPA1A and FKBP9 reflect a chaperone program often co-induced with cytoskeletal/mechanical stress in adherent, talin-dependent cells.<br><br>8. Hematopoietic/immune lineage identity (-): BTN3A1, CPVL, CYFIP2 (RAC1/WAVE actin regulator used in phagocytic, not adhesive, remodeling), HCLS1 (hematopoietic-restricted cytoskeletal adaptor), LYZ, SP100, TRIM2, TCN1 and TMT1A are all classic myeloid/lymphoid/immune markers, consistent with the non-dependent ("No") samples being hematologic/suspension lineage cells that do not rely on talin-based substrate adhesion for survival.<br><br>9. Platelet/hemostasis-associated passive gene expression (-): A1BG and HGF both map to the same Response to elevated platelet cytosolic Ca2+ pathway as TLN1, but their negative association suggests a platelet/hemostasis-related transcriptional signature without an active integrin-adhesion dependency, distinct from the RGS18-driven active-signaling axis above.<br><br>10. Developmental lineage-specification transcription factors (-): GATA4, GATA6 (endoderm/cardiogenesis-restricted, sharing the Cardiogenesis and Formation-of-definitive-endoderm pathways) and TEAD4 (Hippo/YAP-TEAD developmental effector, also Developmental Biology top-level) mark differentiated, lineage-committed epithelial/endodermal states that are less reliant on talin-driven mesenchymal/adhesive remodeling.<br><br>11. Epithelial tight-junction identity (-): CGN (cingulin) is a tight-junction protein whose own annotated pathway is "TGF-beta receptor signaling in EMT," i.e., its presence marks an intact epithelial junctional architecture that is the opposite pole of the integrin/EMT-driven, talin-dependent phenotype. |

| | | | | | | | | |
|---|---|---|---|---|---|---|---|---|
| Unseen in SFT | TP63 | p53 Pathway | Gene expression (Transcription), Programmed Cell Death | 0.0785 | 0.9062 | 0.9722 | ANXA8, BCAM, CSTA, ITGB4, JUP, KLF5, KRT17, KRT5, NECTIN1, PKP3, SERINC2, TRIM29, ZNG1F | 1. Squamous/epithelial lineage identity and TP63 target-gene program (+): KRT5, KRT17, and CSTA, PKP3, JUP are components of or directly linked to the cornified envelope/squamous differentiation program that is transcriptionally controlled by TP63 itself (TP63 is the master regulator of stratified squamous epithelial identity). KRT17 additionally shares the p53 Pathway hallmark annotation with TP63, consistent with its documented role as a direct p63/p53-family transcriptional target. KLF5 is a transcription factor central to epithelial/squamous differentiation programs that cooperates with TP63 in maintaining basal epithelial identity. TRIM29 is a well-established p63-regulated gene in squamous epithelium, reinforcing squamous lineage dependency.<br><br>2. Hemidesmosome/basal-epithelial attachment complex (+): ITGB4 and BCAM participate in hemidesmosome/basement-membrane adhesion structures characteristic of basal epithelial cells, the cell type in which TP63 is the master regulator; ITGB4 shares the p53 Pathway hallmark with TP63, and BCAM, while weakly annotated, is a basal keratinocyte/laminin-receptor-associated protein consistent with this same basal-epithelial adhesion module that TP63 sustains transcriptionally.<br><br>3. Cell-cell adhesion/desmosomal-junction maintenance in squamous epithelium (+): NECTIN1 (adherens junction) is part of the epithelial junctional apparatus that TP63 helps establish and maintain in stratified epithelia, consistent with a squamous/basal epithelial identity dependent on TP63. |
| Unseen | ADSL | Fatty Acid Metabolism | Metabolism | 0.7509 | 0.7083 | 0.7323 | ACSL4, BASP1, CCDC80, COL12A1, GJA1, LOXL1, MMP2, SERPINE1, TCEAL9 | 1. Mesenchymal/EMT and ECM-remodeling identity marking resistance (-): BASP1, COL12A1, GJA1, LOXL1, MMP2, SERPINE1, and CCDC80 are all markers of a mesenchymal, stromal/fibroblast-like transcriptional state (collagen fibril assembly and crosslinking, elastic fiber formation, gap-junction/connexon trafficking, matrix metalloproteinase-mediated collagen degradation, PAI-1/TGF-β-driven ECM program, and the matricellular/ECM-associated secreted protein CCDC80). Consistent with this, the "No" example cell sentences (SKN, Mero-41, MCC14/2, DL-221, RPE1-ss48) are dominated by COL1A1/COL1A2/COL3A1/COL6A1-3/FN1/VIM/SPARC/ACTA2-type fibroblast/mesenchymal signatures, while the "Yes" examples (MKN74, HCC-56, KE-39, etc.) are strongly epithelial/carcinoma-like (KRT8/18/19, EPCAM, CDH1, CLDN family). Proliferative, epithelial-derived tumor cells with high nucleotide biosynthetic flux are more likely to depend on the purine-synthesis enzyme ADSL, whereas quiescent, ECM-remodeling mesenchymal/stromal-like cells are less reliant on this pathway, explaining why high expression of these EMT/ECM genes predicts "No" (non-dependency).<br><br>2. Metabolic shift toward lipid handling instead of nucleotide biosynthesis (-): ACSL4 shares the Fatty Acid Metabolism hallmark with ADSL itself. Its association with "No" fits a model in which mesenchymal/stromal-like cells (which also show the EMT markers above) are metabolically rewired toward fatty-acyl-CoA/lipid utilization rather than toward the purine-ribonucleotide biosynthetic flux that makes epithelial/proliferative cells dependent on ADSL; elevated fatty-acid-metabolism gene expression thus co-marks a cell state with reduced reliance on the ADSL-dependent purine pathway. |
| Unseen | AK2 | Adipogenesis, E2F Targets | Metabolism | 0.1004 | 0.7375 | 0.8049 | BLMH, TNFRSF12A | 1. Hematopoietic/immune-lineage identity associated with AK2 dependency (+): BLMH is annotated to the Immune System top-level category and specifically to Class I MHC-mediated antigen processing and presentation. The Yes-group example cell lines are overwhelmingly leukemia/lymphoma lines (myeloid and B/T-lymphoid) that express abundant immune/antigen-presentation machinery (e.g., HLA-A/B/C/E, B2M, CD74, PTPRC) and rely heavily on nucleotide/energy metabolism for rapid proliferation and mitochondrial ADP/ATP interconversion, a process AK2 directly catalyzes. BLMH's presence as a positive predictor is consistent with the general hematopoietic/immune transcriptional identity of AK2-dependent cells, even though BLMH itself is not a direct AK2 pathway partner.<br><br>2. Mesenchymal/EMT identity associated with AK2 resistance (-): TNFRSF12A (FN14/TWEAK receptor) carries an Epithelial-Mesenchymal Transition hallmark annotation along with Apoptosis, Cholesterol Homeostasis, and IL-6/JAK/STAT3 Signaling hallmark memberships, and is part of the non-canonical NF-kB-activating TNF receptor superfamily. The No-group example lines (sarcoma, lung squamous carcinoma, medulloblastoma, osteosarcoma) display strong mesenchymal/epithelial solid-tumor signatures (collagens, FN1, SPARC, vimentin, S100 proteins, EMT regulators). TNFRSF12A's association with EMT and its documented hallmark overlap with the mesenchymal state fits the observed lineage split: solid-tumor/mesenchymal cells are less reliant on the AK2-driven nucleotide metabolism axis that is critical in rapidly dividing hematopoietic malignancies, making TNFRSF12A a biologically plausible negative marker of AK2 dependency. |

| | | | | | | | |
|---|---|---|---|---|---|---|---|
| Unseen ARHGEF7 | Mitotic Spindle | Developmental Biology, Neuronal System, Signal Transduction | 0.312 | 0.7212 | 0.7398 | ADGRG6, BCAM, C1S, CCBE1, CDH3, COL6A3, COTL1, CTSZ, DDR1, EPB41L3, FZD6, GATA6, GCNT2, GSTA1, H2BC11, HMGA1, HYI, IFI27, IGFBP3, ISG20, KRT5, LAMC2, LAPTM4B, LITAF, LPXN, MUCL1, NPDC1, PI3, PLAAT4, SESTD1, SLC39A8, SLC44A2, SMYD3, TFF2, TGIF1, TRNP1, TSPAN1, UGCG | 1. Epithelial/squamous differentiation and junction-ECM identity (+): CDH3 (classical cadherin, adherens-junction component; ARHGEF7/RAC1-RHOA GTPase cycles directly control adherens-junction assembly and maintenance), KRT5 and PI3 (squamous/cornified-envelope epithelial differentiation markers, consistent with the squamous/epithelial carcinoma lines that score "Yes"), BCAM (laminin-binding cell-adhesion receptor), LAMC2 and DDR1 (laminin/collagen receptors mediating hemidesmosome and non-integrin ECM-cell adhesion, upstream of the same Rac/Rho-driven cytoskeletal remodeling that ARHGEF7 executes), MUCL1 and TFF2 (secretory/epithelial differentiation markers), TSPAN1 (epithelial tetraspanin scaffold for adhesion complexes), GATA6 (endoderm/epithelial lineage-specifying transcription factor), and CTSZ (lysosomal cathepsin implicated in ECM remodeling/invasion, consistent with an adherent epithelial-ECM remodeling phenotype).<br><br>2. GPCR/Wnt-PCP input upstream of Rho-family GTPase activation (+): FZD6 (non-canonical Wnt/planar-cell-polarity receptor that signals through Dishevelled to activate RhoA/RAC1, the same GTPases cycled by ARHGEF7) and ADGRG6 (adhesion GPCR signaling through classic GPCR-downstream pathways, mirroring the "GPCR downstream signalling" pathway annotated for ARHGEF7 itself), both plausibly feeding into the RAC1/RHOA GTPase cycles that ARHGEF7 regulates.<br><br>3. Actin-cytoskeleton remodeling effector (+): COTL1, an F-actin-binding protein that participates in actin dynamics analogous to the cytoskeletal remodeling driven by ARHGEF7-activated RAC1/CDC42.<br><br>4. EMT/lineage-plasticity transcriptional regulators (+): HMGA1 (chromatin factor linked to EMT and mesenchymal/stem-like plasticity), IGFBP3 (EMT/KRAS-signaling hallmark gene), and TGIF1 (TGF-beta pathway transcriptional repressor influencing epithelial differentiation), consistent with a transcriptional program that supports the adherent, cytoskeletally-active epithelial state in which ARHGEF7 dependency is seen.<br><br>5. Mesenchymal/fibrillar ECM identity (-): COL6A3, a fibrillar collagen and EMT/myogenesis hallmark gene marking a mesenchymal-ECM phenotype distinct from the adherent-epithelial identity favored by ARHGEF7 dependency.<br><br>6. Paxillin-family focal-adhesion scaffold mismatch (-): LPXN (leupaxin), a hematopoietic-restricted paralog of paxillin that substitutes for paxillin in non-epithelial/non-adherent (leukemia/myeloma-type) lineages; since ARHGEF7 (β-PIX) functions as a paxillin-binding GEF at focal adhesions/podosomes, high leupaxin in non-adherent hematologic lines marks cells where the canonical ARHGEF7-paxillin focal-adhesion module is less relevant, fitting the "No" (non-dependent) direction.<br><br>7. Neuronal/non-epithelial lineage marker (-): EPB41L3, a neuronal-system/cytoskeletal (band 4.1 family) gene marking neuroendocrine/non-epithelial lineages (e.g., small-cell lung cancer) that lack the adherent epithelial architecture in which ARHGEF7-driven RAC1/RHOA cytoskeletal signaling is most essential. |

| | | | | | | | | |
|---|---|---|---|---|---|---|---|---|
| Unseen | CCND3 | Allograft Rejection, Androgen Response, IL-2/STAT5 Signaling, UV Response Up, heme Metabolism, p53 Pathway | Cell Cycle, Developmental Biology, Disease, Gene expression (Transcription), Signal Transduction | 0.1559 | 0.7321 | 0.675 | ALDH1A3, AMOTL2, ATP8B2, BCAR1, BST2, CABLES1, CAMK2D, CCND2, CCND3, CFH, CLDN2, CTSC, DUSP1, DUSP4, EPS8, ETFB, FKBP7, FSTL3, GABRE, GADD45B, GNG11, HLA-DRA, HOOK2, HSD17B11, HSD17B8, KDELR3, KRT8, KRT80, LBH, MAGED4B, MET, MSX2, NCEH1, NET1, P4HA1, PARM1, PDLIM3, PLEC, PRAF2, RAMP1, RBP1, RGS4, RIMKLB, RNF130, SCNN1A, SGPP1, SH3BP4, SLC14A1, UNC13D | 1. Direct target autoinduction (+): CCND3 itself appears as a predictive feature, consistent with the common observation that elevated expression/activity of the dependency gene itself predicts stronger reliance on it (feed-forward self-sensitization).<br><br>2. MAPK-driven cyclin D induction (+): CAMK2D and DUSP4 both explicitly share the "MAPK family signaling cascades" Reactome pathway with CCND3. MAPK/ERK signaling is a canonical upstream driver of D-type cyclin transcription, so co-activation of this pathway plausibly reinforces CCND3-dependent proliferation in Yes samples.<br><br>3. Lymphoid/hematopoietic-immune lineage identity (+): HLA-DRA (shares the Allograft Rejection hallmark with CCND3, MHC-II antigen presentation), BST2 (interferon-response/hematopoietic surface marker), CFH (complement), CTSC (lysosomal protease in antigen processing), RNF130 (MHC-I antigen processing), UNC13D (neutrophil/lymphocyte degranulation), and PRAF2 (shares the IL-2/STAT5 Signaling hallmark with CCND3, a lymphocyte-cytokine pathway) collectively mark an immune/lymphoid cellular identity. This fits the biology that CCND3 is the dominant D-cyclin driving G1/S in lymphoid malignancies (illustrated by the Yes examples being lymphoma/leukemia lines such as U-2946, KARPAS-299, NAMALWA), making these immune-program genes plausible co-correlates of high CCND3 dependency.<br><br>4. Cyclin D paralog redundancy (-): CCND2 shares nearly all of CCND3's specific Reactome pathways (Cyclin D associated events in G1, RB1/E2F regulation, Cell Cycle Mitotic) and hallmarks (Allograft Rejection, IL-2/STAT5, p53 Pathway). High CCND2 expression indicates the cell can use an alternative D-cyclin paralog to drive the same RB/E2F node, reducing dependence specifically on CCND3.<br><br>5. Epithelial receptor/MAPK proliferative signaling (-): MET (shares MAPK family signaling cascades with CCND3) and DUSP1 (also shares this pathway) represent growth-factor-receptor-driven MAPK signaling typical of epithelial carcinomas, where proliferation is channeled through RTK/MAPK-independent cyclin control rather than CCND3 itself.<br><br>6. Epithelial/squamous differentiation identity (-): KRT8, KRT80 (keratin cytoskeleton, classic carcinoma/epithelial markers), ALDH1A3 (shares the Androgen Response hallmark with CCND3, retinoic-acid biosynthesis, epithelial/squamous marker), PDLIM3 and SCNN1A (Estrogen Response hallmark genes, epithelial structural/ion-transport proteins), and RBP1 (retinoid metabolism, epithelial differentiation) mark a differentiated epithelial carcinoma identity that is biologically distant from the lymphoid lineage most reliant on CCND3, consistent with these genes' negative association.<br><br>7. Epithelial junctional/cytoskeletal and adhesion signaling (-): AMOTL2 (Hippo pathway junctional protein), PLEC (hemidesmosome/cytoskeletal linker), EPS8 (actin remodeling), NET1 (RHOA GTPase cycle), and BCAR1 (integrin/p130Cas-MAPK adhesion signaling) reflect epithelial cell-cell/cell-matrix architecture and Rho-family signaling programs characteristic of solid-tumor epithelial lines rather than lymphoid cells, supporting their negative association with CCND3 dependency.<br><br>8. EMT/stress-response transcriptional program (-): FSTL3 and GADD45B are both annotated to the Epithelial–Mesenchymal Transition hallmark, marking a mesenchymal-plasticity stress program found in carcinoma lines (as seen in the No example sets), distinct from the lymphoid-cyclin-D3 axis.<br><br>9. Alternative cell-cycle checkpoint node (-): CABLES1, a CDK5-activator-binding cell-cycle regulator involved in S-phase control outside the canonical Cyclin D–CDK4/6–RB axis, plausibly reflects an alternative proliferative control mechanism operative in non-lymphoid (epithelial) contexts where CCND3 is dispensable. |
| Unseen | CITED2 | Glycolysis, Hypoxia, UV Response Dn | Cellular responses to stimuli, Gene expression (Transcription) | 0.0681 | 0.7083 | 0.6481 | CITED2, PLS3 | 1. Hypoxia/HIF-AP2 transcriptional program (+): CITED2 is itself the perturbation, acting as a transcriptional corepressor/modulator of HIF1A and TFAP2 family transcription factors, with documented roles in hypoxia response and FOXO-mediated transcription. Its own positive association with dependency reflects an autocrine/self-reinforcing signal: cell lines with high baseline CITED2 expression (or pathway activity) are more likely to show it as a genetic dependency, consistent with its established role in hypoxia-inducible gene regulation and AP-2 transcriptional activation, both hallmark pathways enriched in the Yes-associated gene signature itself. |
| Unseen | CTNNB1 | Apoptosis, Cholesterol Homeostasis, TGF-beta Signaling, Wnt-beta Catenin Signaling | Cell-Cell communication, Cellular responses to stimuli, Developmental Biology, Disease, Gene expression (Transcription), Immune System, Metabolism of proteins, Programmed Cell Death, Signal Transduction | 0.1209 | 0.7841 | 0.7941 | BMP4 | 1. BMP/Wnt developmental signaling crosstalk (+): BMP4 is associated with Yes (CTNNB1 dependency). BMP4 directly shares multiple specific Reactome pathways with CTNNB1 (Formation of the nephric duct, Germ layer formation at gastrulation, Specification of the neural plate border), reflecting the well-documented biological crosstalk between BMP and canonical Wnt/β-catenin signaling during germ layer patterning and organogenesis. In many developmental and tumor contexts, BMP4 and β-catenin/Wnt signaling cooperate or are co-activated to specify cell fate and maintain stem/progenitor states, and elevated BMP4 pathway activity can mark cells with active developmental transcriptional programs that are co-dependent on β-catenin-driven transcription. This shared pathway membership provides a plausible mechanistic rationale for BMP4 expression tracking with CTNNB1 dependency. |

| | | | | | | | | |
|---|---|---|---|---|---|---|---|---|
| Unseen | CYB5B | UV Response Up, mTORC1 Signaling | Metabolism | 0.239 | 0.7102 | 0.6302 | ADAM15, ADGRE5, AKR1C3, ANXA4, ATF3, BLVRA, CA12, CALML5, CD70, CD82, CES1, CLDN3, COL6A1, CPT1A, CRYZ, CTNND1, CXADR, CYB5A, DDX3Y, FAM107B, FKBP11, FKBP5, GJB6, GRB10, IQANK1, KLF4, LGMN, MAP3K20, MBOAT2, MMP1, MSC, MTAP, MTCL1, MYH14, NAMPT, P4HA2, PGGHG, PLTP, POLR3G, PTX3, RGS10, SEMA3C, SLC35D2, SRPX2, STOM, TENM3, TFF3, TGM2, THBD, THY1, TMEM35B, TP53I11, TSC22D1 | 1. Phase I/xenobiotic and lipid-redox metabolism program (+): CES1 directly shares the "Phase I - Functionalization of compounds" Reactome pathway with CYB5B, the strongest direct mechanistic tie. AKR1C3 participates in xenobiotic/steroid and prostaglandin metabolism, pathways functionally adjacent to cytochrome b5-supported P450 reactions. CPT1A (carnitine shuttle/fatty-acid oxidation) and CRYZ (fatty-acid/redox metabolism) reflect the broader lipid-handling and redox machinery that cytochrome b5 proteins support (fatty-acid desaturation/elongation). BLVRA performs heme degradation, relevant given CYB5B is itself a heme-binding electron carrier, implying coordinated heme-cofactor handling. FKBP5 chaperones steroid hormone receptors, tying into the steroidogenic pathways that cytochrome b5 enzymes support.<br><br>2. NAD(H)/mTORC1-linked metabolic program (+): NAMPT drives NAD+ salvage, generating the reducing equivalents (NADH/NADPH) needed for cytochrome b5–cytochrome b5 reductase electron transfer, and shares the mTORC1 Signaling hallmark with CYB5B. POLR3G likewise shares the mTORC1 Signaling hallmark, consistent with a coordinated growth/metabolic transcriptional program that co-occurs with elevated CYB5B dependency.<br><br>3. Mesenchymal/invasive phenotype (+): ADAM15 (ECM-degrading disintegrin-metalloprotease) and TGM2 (classic EMT hallmark gene) and PTX3 (EMT/inflammatory hallmark) mark an invasive mesenchymal state. ADGRE5 (CD97), an adhesion GPCR linked to tumor invasion, and THBD, a coagulation/angiogenesis marker often expressed in stromal/endothelial-like mesenchymal tumor cells, reinforce this axis of a more invasive, metabolically rewired state associated with CYB5B dependency.<br><br>4. Paralog redundancy/compensation (-): CYB5A is the direct paralog of CYB5B (cytochrome b5 type A vs type B), performing an overlapping electron-transfer function. High CYB5A expression plausibly allows cells to functionally compensate for loss of CYB5B, explaining its negative association with dependency.<br><br>5. Epithelial junction/differentiation identity (-): CLDN3 (tight junction), CTNND1/p120-catenin (adherens junction), CXADR (junctional adhesion receptor), and GJB6 (gap junction) mark intact epithelial cell-cell adhesion programs. CALML5 and TFF3 are epithelial/mucosal differentiation markers, KLF4 is a canonical epithelial differentiation transcription factor, and CA12 is an estrogen-responsive luminal/epithelial carbonic anhydrase. Together these reflect a well-differentiated epithelial state that is anti-correlated with reliance on CYB5B-supported metabolic rewiring.<br><br>6. Alternative extracellular/membrane lipid-handling pathways (-): PLTP (phospholipid/HDL transfer) and MBOAT2 (acyl-chain remodeling of phosphatidylcholine/phosphatidylethanolamine) represent lipid-handling routes that operate largely independently of endogenous cytochrome b5-dependent fatty-acid desaturation/remodeling, plausibly reducing cellular reliance on CYB5B when active. |
| Unseen | DDX3X | | Immune System | 0.8151 | 0.8438 | 0.863 | RPS4Y1 | 1. Y-chromosome identity / paralog compensation (-): RPS4Y1 encodes a Y-chromosome-linked ribosomal protein paralog of RPS4X, and its expression is a surrogate marker for retention of the Y chromosome in a cell line (i.e., a male-derived line). DDX3X itself has a well-characterized Y-chromosome paralog, DDX3Y, which is catalytically similar and can functionally substitute for DDX3X in translation-related roles in cells that retain the Y chromosome. Cell lines expressing Y-linked transcripts such as RPS4Y1 are therefore more likely to also express DDX3Y, providing a redundant/compensatory source of DEAD-box helicase activity that buffers against loss of DDX3X. This would plausibly reduce dependency on DDX3X specifically in RPS4Y1(+)/Y-chromosome-retaining lines, consistent with the observed negative association of RPS4Y1 with DDX3X dependency ("No" outcome). |
| Unseen | GCLC | Glycolysis, Reactive Oxygen Species Pathway, Xenobiotic Metabolism, heme Metabolism, mTORC1 Signaling | Cellular responses to stimuli, Disease, Metabolism | 0.0529 | 0.8958 | 0.8125 | ARHGAP30, CD53, FAM107B, GMFG, RAB13, RTL8A, SELENOW, TAX1BP3, TCIRG1, TPM1 | 1. Hematopoietic/leukocyte lineage identity (+): ARHGAP30, CD53, and GMFG are all genes with strong immune-system/leukocyte biology (Rho-GTPase cycle regulation in leukocytes for ARHGAP30, the pan-leukocyte surface glycoprotein/neutrophil-degranulation protein CD53, and the leukocyte actin-remodeling factor GMFG, also flagged under neutrophil degranulation). The Yes-example cell lines (NALM-6, JVM-3, RL, ST486, SU-DHL-8) are all B-lymphoid leukemia/lymphoma lines, consistent with these genes marking a hematopoietic/lymphoid transcriptional identity that co-occurs with higher GCLC dependency in this lineage.<br><br>2. Phagocytic ROS-handling machinery (+): TCIRG1 is a vacuolar H+-ATPase subunit annotated to "ROS and RNS production in phagocytes" and Oxidative Phosphorylation, overlapping conceptually with GCLC's own Reactive Oxygen Species Pathway hallmark. Elevated endogenous ROS-generating machinery in these hematopoietic/immune-derived lines plausibly increases reliance on GCLC-driven glutathione synthesis to buffer oxidative stress, explaining its positive association with dependency.<br><br>3. Mesenchymal/solid-tumor lineage identity (-): RAB13, TPM1, and TAX1BP3 recur prominently across the No-example lines, which are non-hematopoietic solid tumors (leiomyosarcoma, glioma, ovarian carcinoma, osteosarcoma). RAB13 (vesicle trafficking/epithelial junction-associated GTPase regulation), TPM1 (cytoskeletal tropomyosin with an EMT hallmark annotation), and TAX1BP3 (Rho-GTPase effector/p53 pathway scaffold) collectively mark a mesenchymal/solid-tumor cytoskeletal-trafficking transcriptional program that is inversely associated with GCLC dependency, consistent with these lines' lower reliance on the glutathione-synthesis axis relative to lymphoid lines.<br><br>4. Alternative antioxidant buffering (-): SELENOW is a selenoprotein with redox/antioxidant functions (UV-response hallmark) that can act as an alternative small-molecule redox buffer independent of the glutathione pathway. Its presence in non-dependent (No) samples is consistent with these cells possessing alternative antioxidant capacity that reduces their reliance on the GCLC-driven glutathione-synthesis pathway for redox homeostasis. |

| | | | | | | | | |
|---|---|---|---|---|---|---|---|---|
| Unseen | ITGA3 | Apical Junction | Extracellular matrix organization, Hemostasis, Signal Transduction | 0.0601 | 0.8 | 0.75 | ACAA2, CD320, CLDN7, F11R, F3, KLF5, SEPTIN11, SLC29A1 | 1. Epithelial junctional/adhesion identity (+): ITGA3 is itself an apical-junction/integrin-family adhesion receptor that mediates laminin binding and epithelial cell-cell/cell-matrix contacts. CLDN7 is a core tight-junction claudin that shares the "Apical Junction" hallmark directly with ITGA3, marking samples with an intact, differentiated epithelial junctional program in which ITGA3 is embedded and functionally relevant. F11R (JAM-A) is even more directly linked, sharing the specific Reactome pathway "Integrin cell surface interactions" with ITGA3 and also participating in tight-junction interactions, so its co-occurrence with ITGA3-dependency reflects a coherent epithelial adhesion/junctional module. KLF5 is a transcription factor that is a well-established master regulator of epithelial differentiation and transcriptionally supports expression of epithelial adhesion/junctional genes (including integrins and claudins), fitting the same epithelial identity axis that renders cells dependent on ITGA3-mediated adhesion signaling.<br><br>2. Hemostasis/tissue-factor pathway overlap (+): F3 (tissue factor) shares the top-level "Hemostasis" annotation with ITGA3 (which itself is annotated to Hemostasis and Integrin cell surface interactions/Laminin interactions). Coagulation-cascade components and integrins intersect functionally at the cell surface in clot-associated and epithelial-barrier signaling, so F3's association with ITGA3-dependency is consistent with convergence on the same adhesion/hemostasis-linked surface signaling network rather than being purely coincidental. |
| Unseen | PPM1D | E2F Targets, p53 Pathway | Gene expression (Transcription) | 0.1436 | 0.7212 | 0.7541 | ASRGL1, BCL3, BDH1, CDKN1A, CDKN2A, DOK3, ELOVL5, IL13RA1, JDP2, LTBP1, LY6E, MMP1, MYO1B, MYO1C, OCIAD2, PHF11, PTGR1, RAC3, RPL22L1, S100A2, SERPINF1, SH3BGRL3, SMN2, SPINT2, TJP1, TMEM64, TNFRSF10B, TYMS, WAS | 1. p53-target gene induction reflecting active p53 tone (+): CDKN1A and TNFRSF10B are both canonical transcriptional targets of p53 (CDKN1A/p21 for growth arrest, TNFRSF10B/DR5 for extrinsic apoptosis; CDKN1A even directly shares the "Transcriptional regulation by RUNX2" Reactome pathway and the p53/E2F hallmarks with PPM1D itself). PPM1D (Wip1) is a phosphatase that dephosphorylates and dampens p53 signaling, so cells that already show elevated expression of p53-effector genes are the ones that need PPM1D most to keep p53 output in check; loss of PPM1D in these cells would unleash unrestrained p53-driven arrest/apoptosis, explaining the positive association of these two p53-pathway genes with dependency.<br><br>2. Replication/E2F-driven proliferative state (+): TYMS, a thymidylate synthase essential for DNA replication (hallmark E2F Targets, DNA Repair, Myc Targets V1), marks actively cycling cells that generate replication stress and engage the ATM/CHK2–p53 feedback loop that PPM1D normally restrains, consistent with a positive link to PPM1D dependency.<br><br>3. Ribosomal/nucleolar stress–p53 axis (+): RPL22L1, a paralog of the ribosomal protein RPL22 implicated in ribosome biogenesis stress signaling that converges on MDM2–p53 activation (the same regulatory node buffered by PPM1D), plausibly marks cells primed for p53 pathway engagement, fitting the positive dependency association.<br><br>4. Loss of the CDKN2A/E2F-p53-linked checkpoint arm (-): CDKN2A (p16) shares the p53 Pathway and E2F Targets hallmarks with PPM1D but shows the opposite-direction association; cells lacking this tumor-suppressor checkpoint gene may rely less on the ATM–p53–PPM1D negative-feedback circuit for growth control, consistent with reduced PPM1D dependency when CDKN2A is low/absent. |

| | | | | | | |
| --- | --- | --- | --- | --- | --- | --- |
| Unseen | SETD5 | 0.1467 | 0.7115 | 0.6491 | ADCY7, CAMK2N1, CAVIN2, CD109, COL4A1, CXCL16, DHCR7, EMC10, FOSL2, LOXL1, MOK, PDLIM7, PFKM, PSIP1, SPART, SSBP2, TRIO | 1. ECM/basement-membrane and matrix-crosslinking program (+): COL4A1 is a hallmark EMT/ECM gene encoding a basement-membrane collagen IV chain, and LOXL1 is also an EMT-hallmark lysyl-oxidase-like enzyme that crosslinks collagen/elastin fibers. Both reflect the strongly collagen/ECM-rich, mesenchymal transcriptional state seen abundantly in the Yes example cell sentences (COL1A1/COL6A1-3/LAMA5/SPARC/FN1-dominated profiles), consistent with SETD5-dependent lines being enriched for a mesenchymal/stromal identity.<br><br>2. Cytoskeletal remodeling and Rho/Rac GTPase-driven motility (+): PDLIM7 is an actin-associated LIM-domain adaptor (myogenesis hallmark) that links cytoskeletal structures to signaling, and TRIO is a RhoA/Rac1/Cdc42 GEF driving actin remodeling, cell migration and mitotic spindle function. Both support a mesenchymal, migratory/cytoskeletally active phenotype that parallels the heavy cytoskeletal gene signatures (VIM, FLNA, TPM1/2/4, ACTN1, MYH9) seen in Yes samples.<br><br>3. AP-1/caveolae-associated mesenchymal signaling (+): FOSL2 (Fra-2) is an AP-1 family transcription factor downstream of TNF-alpha/NF-kB and hypoxia signaling, pathways frequently activated in mesenchymal/stress-adapted tumor cells, consistent with the abundant FOS/JUN/FOSL1 signatures in the Yes examples. CAVIN2 is a caveolae structural component (adipogenesis hallmark) that cooperates with CAV1/CAV2/CAVIN1, all of which are prominently expressed across the Yes sample sentences, supporting a caveolar/mesenchymal membrane signaling module.<br><br>4. Chromatin/transcriptional-elongation reader program (+): PSIP1 (LEDGF/p75) is a PWWP-domain chromatin reader and transcriptional coactivator that links histone methylation marks to active transcription/elongation complexes, a functional space closely related to SETD5's known role in regulating RNA Pol II elongation/chromatin state, offering a direct mechanistic tie to the target's own biology even without a shared annotated pathway.<br><br>5. Squamous/epithelial surface differentiation marker (-): CD109 is a GPI-anchored TGF-beta pathway modulator highly expressed in squamous/keratinocyte-like epithelial differentiation programs, consistent with the keratin-rich, epithelial Non-dependent example lines (HCC1419, VP229, SNU-1544), marking an epithelial identity opposite to the mesenchymal Yes phenotype.<br><br>6. Cholesterol homeostasis/epithelial metabolic program (-): DHCR7 (cholesterol biosynthesis enzyme; Cholesterol Homeostasis hallmark) and CXCL16 (also annotated to Cholesterol Homeostasis hallmark) both reflect a lipid/cholesterol-metabolic and epithelial secretory state that is enriched in the keratin/claudin-high Non-dependent lines rather than the ECM/mesenchymal Yes lines. |

| | | | | | | | | |
|---|---|---|---|---|---|---|---|---|
| Unseen | SUPT7L | | Chromatin organization | 0.075 | 0.7188 | 0.7424 | ABHD4, ACKR3, CALML3, CBR3, CCND1, CTSV, DTX3, ERAP1, GAL, HCLS1, HSPG2, IGFBP4, IGFBP7, ITGBL1, JAM3, KRT7, LGALS3BP, MET, NECTIN2, NMRAL1, NPTX1, NUPR1, PON2, RFLNB, SFRP1, TAX1BP3, TGIF1, TNFRSF12A, TSPAN7, ZSCAN18 | 1. Hematopoietic/lymphoid lineage identity (+): HCLS1 (hematopoietic lineage cell-specific protein, a core immune-system signaling scaffold restricted to blood lineage cells, consistent with the myeloma/lymphoma lines that dominate the Yes examples), ERAP1 (MHC class I antigen-processing machinery, part of the immune system annotation enriched in the Yes-side lymphoid/plasma-cell transcriptomes), ACKR3 (atypical chemokine receptor, GPCR signaling node used by hematopoietic/immune cells for trafficking), and DTX3 (a Deltex-family Notch pathway E3 ligase; Notch signaling is a well-known determinant of lymphocyte/plasma-cell developmental programs) together mark a hematopoietic/lymphoid transcriptional identity that tracks with dependency on the SAGA-complex component SUPT7L in these lineages. TSPAN7, a tetraspanin repeatedly detected in the myeloma Yes example (OCI-My7) and more broadly expressed on hematopoietic/immune cells, reinforces this lineage-identity signal.<br><br>2. Plasma-cell ER-stress/unfolded-protein-response survival program (+): NUPR1 (p8/NUPR1, a p53/mTORC1-linked stress-response transcriptional regulator) is a documented component of the unfolded-protein-response/ER-stress survival machinery that multiple myeloma and other immunoglobulin-secreting lymphoid cells rely upon (consistent with the strong XBP1/secretory-stress signatures seen across the myeloma and lymphoma Yes examples), linking its positive association to the chromatin/transcriptional dependency being probed.<br><br>3. Epithelial junction and keratinocyte-differentiation identity (-): KRT7 (a simple/glandular epithelial keratin, part of cornified-envelope formation), JAM3 and NECTIN2 (both classic apical-junction/adherens-junction components defining epithelial cell-cell contacts), TAX1BP3 (a PDZ-domain adaptor protein implicated in epithelial tight-junction/polarity signaling), and CTSV (a cathepsin involved in RUNX1-driven keratinocyte differentiation and matrix-metalloproteinase activation) collectively mark an epithelial differentiation/junctional identity that is anti-correlated with SUPT7L dependency, matching the solid-tumor, keratin/claudin-rich transcriptomes of the No examples.<br><br>4. EMT/ECM remodeling and growth-factor signaling axis (-): IGFBP4, IGFBP7, and TNFRSF12A (all annotated to the Epithelial–Mesenchymal Transition hallmark), HSPG2 (perlecan, core extracellular-matrix organization proteoglycan), MET (the canonical epithelial receptor tyrosine kinase driving epithelial-to-mesenchymal signaling and PI3K/MAPK cascades), TGIF1 (a transcriptional repressor acting downstream of the TGF-beta receptor complex, a central EMT-driving pathway), and LGALS3BP (a secreted glycoprotein frequently elevated in epithelial/stromal tumor contexts) together describe a mesenchymal/ECM remodeling and growth-factor signaling program characteristic of the epithelial solid-tumor lines in the No group, inversely linked to the SAGA-complex dependency.<br><br>5. Cell-cycle/proliferation driver bypassing chromatin dependency (-): CCND1, a canonical G1/S cyclin whose own top-level annotation spans both Cell Cycle and Chromatin organization, drives proliferation in many epithelial/solid tumors; its negative association suggests that tumors with strong CCND1-driven cell-cycle programs are less reliant on SUPT7L/SAGA-mediated transcriptional/chromatin support for growth. |
| Unseen | YRDC | KRAS Signaling Up, TNF-alpha Signaling via NF-kB | | 0.8971 | 0.7917 | 0.8077 | B4GALT1, FSTL1, GJA1, VCL | 1. Mesenchymal/stromal identity and cell-junction remodeling associated with resistance (-): FSTL1 and GJA1 are both canonical EMT-program genes (FSTL1 also flagged for Angiogenesis; GJA1/connexin-43 for Epithelial Mesenchymal Transition and Estrogen Response Early), and both are highly expressed in the non-dependent ("No") example lines, which are predominantly mesenchymal/fibroblastic or stromal-like cancer cell lines (sarcoma, glioma, mesothelioma-like) rich in collagens, SPARC, FN1, VIM, etc. VCL (vinculin) is a core focal-adhesion/apical-junction and cytoskeletal scaffold protein, also enriched in these same stromal/mesenchymal "No" lines, consistent with a cytoskeletal-adhesion phenotype that tracks with low reliance on YRDC. B4GALT1, while not sharing a specific Reactome pathway with YRDC, does share the TNF-alpha/NF-kB hallmark and is also annotated to Apical Junction/Estrogen Response Early, placing it in the same broad epithelial-junction/glycosylation axis as GJA1 and VCL; it is likewise consistently elevated across the mesenchymal "No" examples. Biologically, YRDC (tRNA t6A37 modification, essential for accurate codon-anticodon pairing and high-fidelity translation) is expected to be most essential in highly proliferative, translationally active lineages (e.g., the AML/myeloid "Yes" examples such as MV4-11), whereas slower-cycling, matrix-embedded mesenchymal/stromal cells with strong adhesion/junction and EMT programs (marked by FSTL1, GJA1, VCL, B4GALT1) appear less dependent on this translational fidelity machinery, explaining their negative association with YRDC dependency. |

**B. DepMap NextGen**

| Split | Target | Cancer Hallmark | Reactome Pathway | Adjusted Yes Rate | Validation Discovery Balanced Accuracy | Test Balanced Accuracy | Predictive genes | Mechanism |
|---|---|---|---|---|---|---|---|---|
| Seen | ACAT2 | Cholesterol Homeostasis, Fatty Acid Metabolism | Metabolism | 0.3461 | 0.7917 | 0.4643 | CXXC5, CYBRD1, MYC, PHLDA1, RPL22L1, SCCPDH, TM4SF1, TUBA4A | 1. MYC-driven proliferative/anabolic transcriptional program (+): MYC is a master transcriptional activator of ribosome biogenesis, nucleotide and lipid/sterol biosynthetic machinery (via induction of SREBP targets and other anabolic enzymes), and cells with high MYC activity have increased biosynthetic flux demands that can create dependence on cholesterol-synthesis enzymes such as ACAT2. RPL22L1, a ribosomal protein gene whose expression tracks with enhanced ribosome biogenesis/translation, is a classic co-feature of a hyperproliferative, MYC-driven anabolic state, consistent with greater reliance on sterol synthesis to support membrane biogenesis for rapid division. PHLDA1, a stress/proliferation-associated gene frequently co-expressed in highly proliferative, growth-factor-signaling-active tumor cells, fits the same anabolic/proliferative axis that would increase need for cholesterol pathway flux.<br><br>2. Tetraspanin/membrane cholesterol-microdomain association (+): TM4SF1 is a tetraspanin-like membrane protein that localizes to and helps organize cholesterol-rich membrane microdomains/lipid rafts and is also a marker of a more stem-like, invasive epithelial state; cells relying on organized cholesterol-rich membrane domains for signaling may be more dependent on robust endogenous cholesterol supply via the ACAT2-linked biosynthetic pathway.<br><br>3. Differentiated/absorptive epithelial identity antagonizing cholesterol-synthesis dependency (-): CXXC5 is a negative regulator of Wnt signaling associated with promoting a more differentiated epithelial transcriptional state, and CYBRD1 (duodenal cytochrome b) is a marker of differentiated, absorptive (enterocyte-like) epithelial cells involved in transport of small molecules (iron). Differentiated, transport-specialized epithelial cells typically have lower proliferative/biosynthetic demand and may rely more on exogenous lipid/cholesterol uptake rather than de novo synthesis, making them less dependent on ACAT2.<br><br>4. Non-proliferative cytoskeletal/structural program (-): TUBA4A, a tubulin isoform linked to mitotic spindle/cytoskeletal and autophagy-related pathways, can mark a more quiescent, structurally stable, less mitotically active cellular state, which would be expected to have reduced reliance on the biosynthetic (cholesterol-synthesis) flux that ACAT2 supports. |

| | | | | | | |
|---|---|---|---|---|---|---|
| Seen | BTF3L4 | 0.3942 | 0.7083 | 0.5714 | AKR1B10, ASNS, CRYZ, DAG1, DDIT3, ERBB2, FOXQ1, LIPA, LRP10, SRXN1, ZFP36L1 | 1. ECM/non-epithelial (mesenchymal-like) structural identity (+): DAG1 encodes dystroglycan, a core matrisome/non-integrin ECM-receptor component (ECM proteoglycans, Non-integrin membrane-ECM interactions, O-linked glycosylation pathways) that links the extracellular matrix to the cytoskeleton in non-epithelial, stromal/neural/mesenchymal tissue contexts. This fits the Yes-sample cell sentences, which are dominated by a mesenchymal/ECM-rich, de-differentiated, often glioma/stroma-like transcriptional state (VIM, FN1, SPARC, COL1A2, LAMA/LAMB genes, ITGB1, CD44, SOX2, PTPRZ1), indicating that organoids with this non-epithelial, matrix-engaged identity are more dependent on BTF3L4.<br><br>2. Lipid/cholesterol biosynthetic and transport program (+): CRYZ (fatty-acid metabolism enzyme), LIPA (lysosomal acid lipase, LDL clearance) and LRP10 (lipid/retinoid transport receptor) together point to an active lipid-handling/cholesterol-supply axis. This is consistent with the strong cholesterol-synthesis/uptake signature seen throughout the Yes-sample cell sentences (HMGCS1, SQLE, INSIG1, LDLR, DHCR7/24), suggesting that cells with high lipid/cholesterol metabolic flux—needed to support membrane biogenesis in a proliferative, dedifferentiated state—are more BTF3L4-dependent.<br><br>3. ERBB2-driven oncogenic growth-factor signaling (+): ERBB2 is a receptor tyrosine kinase that drives constitutive PI3K/MAPK proliferative signaling (Constitutive Signaling by Overexpressed ERBB2, GRB2/GRB7 events, MAPK cascades). Elevated ERBB2 pathway activity marking a growth-factor–addicted, proliferative state is plausibly linked to increased reliance on a transcription-associated factor like BTF3L4 for sustaining the elevated biosynthetic demands of ERBB2-driven proliferation.<br><br>4. Epithelial/secretory differentiation coupled to integrated stress and antioxidant responses (-): FOXQ1 is a transcription factor that promotes intestinal/goblet-like epithelial secretory differentiation, matching its presence in the clearly epithelial No-sample cell sentences (KRT8/18/19, EPCAM, CDH1, CLDN4/7, AGR2, TFF3). ASNS and DDIT3 (CHOP) are both components of the PERK/GCN2-ATF4 integrated stress response/unfolded protein response, reflecting the secretory/ER-stress burden typical of differentiated, mucin/protein-secreting epithelial organoids. SRXN1, a NRF2-target antioxidant gene, and AKR1B10, an aldo-keto reductase enriched in differentiated squamous/epithelial tissue and overlapping with the strong NRF2/antioxidant signature (NQO1, GPX2, GSTP1, GSTM-family) visible in the No-sample sentences, both indicate that a well-differentiated epithelial state with active cytoprotective/UPR machinery is associated with lack of BTF3L4 dependency. |

| | | | | | | | |
|---|---|---|---|---|---|---|---|
| Seen | CCNC | Developmental Biology, Disease, Gene expression (Transcription), Metabolism, Signal Transduction | 0.3116 | 0.7083 | 0.5357 | ABHD2, ADGRE5, ALDH3A2, C12orf75, CDC42EP5, EPB41L2, FKBP9, LAMB1, MUC13, RPS4Y1, RRBP1, TC2N, TGFBI | 1. Secretory/ER-associated differentiated-epithelial program (+): FKBP9 (ER chaperonin-mediated protein folding machinery), RRBP1 (ribosome-binding protein of the rough ER, supporting high-throughput co-translational secretion), MUC13 (apical mucin glycoprotein, a terminal secretory product of differentiated epithelium), and LAMB1 (laminin beta-1, a basement-membrane/ECM component synthesized and secreted by polarized epithelial cells) together point to a highly differentiated, secretory epithelial state. CCNC, as the cyclin partner of CDK8/CDK19 in the Mediator kinase module, is a core driver of the RNA Pol II transcriptional output needed to sustain this heavy secretory/biosynthetic burden; organoids built around this differentiated secretory program would be expected to depend more heavily on CCNC-driven transcription, explaining their "Yes" dependency.<br><br>2. Apical-junction/epithelial-polarity scaffold (+): EPB41L2 (hallmark Apical Junction, cytoskeletal scaffold linking membrane to spectrin/actin) and ADGRE5/CD97 (an adhesion GPCR expressed at epithelial cell-cell contacts) support maintenance of a polarized, junctionally organized epithelial architecture, consistent with the same differentiated-epithelial dependency state described above.<br><br>3. TGF-beta/ECM-linked transcriptional output (+): TGFBI is directly induced by TGF-beta receptor signaling and carries EMT/Apical Junction hallmark annotation; CCNC itself is explicitly annotated to "Signaling by TGF-beta Receptor Complex," giving a direct pathway-level connection — cells relying on active TGF-beta-driven transcriptional/ECM programs would be expected to be more sensitive to loss of the Mediator-kinase cyclin that helps execute this transcriptional output.<br><br>4. Rho-family GTPase-driven cytoskeletal remodeling (+): CDC42EP5, a CDC42 effector controlling actin cytoskeleton/MAPK signaling cascades, fits within the same differentiated, cytoskeletally organized epithelial phenotype supported by mechanisms 1–2, reinforcing a coherent "high cytoskeletal/secretory organization requires sustained Mediator-kinase transcriptional activity" narrative.<br><br>5. Lipid/steroid-hormone metabolic phenotype associated with resistance (-): ABHD2 (Androgen Response and Estrogen Response hallmark lipid hydrolase) and ALDH3A2 (Fatty Acid Metabolism/Estrogen Response Late, a peroxisomal aldehyde dehydrogenase) mark a hormone-responsive, lipid-metabolism-dominant cell state that appears distinct from the secretory/transcription-intensive epithelial program described above; such cells may rely less on CCNC-Mediator transcriptional output, making them non-dependent ("No"). |

| | | | | | | | | | |
|---|---|---|---|---|---|---|---|---|---|
| | Seen | CDK4 | E2F Targets, G2-M Checkpoint, Myc Targets V1, Myc Targets V2, PI3K/AKT/mTOR Signaling | Cell Cycle, Cellular responses to stimuli, Chromatin organization, Developmental Biology, Disease, Gene expression (Transcription), Reproduction, Signal Transduction | 0.309 | 0.8333 | 0.75 | ADAM15, AGR2, AP1S2, DKK3, ERRFI1, F11R, FGFR1, FYN, JUP, MXRA7, SCRN1 | 1. Epithelial junction/differentiation identity (-): ADAM15, F11R, and JUP are all structural components or regulators of epithelial cell-cell junctions (apical junction complex, tight junctions/JAM-A, desmosomal plakoglobin), consistent with the strongly epithelial, keratin/claudin/EPCAM/CDH1-high transcriptional state seen in the No example organoids. An intact, well-differentiated junctional epithelium is associated with lower reliance on the CDK4–cyclin D proliferative axis, since these cells tend to be more quiescent/differentiated rather than actively cycling through RB1/E2F-driven G1-S transition. AGR2, an ER-resident protein chaperone linked to secretory/estrogen-response epithelial differentiation programs, likewise marks a differentiated, non-proliferative epithelial phenotype, matching its co-expression with keratins/TFF genes in the No cell sentences. ERRFI1 (MIG6), a canonical negative-feedback regulator of EGFR/RTK signaling, dampens upstream mitogenic input that would otherwise converge on cyclin D–CDK4 activation; its association with non-dependent, differentiated epithelial samples fits a model where restrained RTK output lowers CDK4 pathway flux.<br><br>2. Mesenchymal/RTK–MAPK–PI3K signaling supporting CDK4 dependency (+): FGFR1 is a receptor tyrosine kinase whose FRS2-mediated MAPK/PI3K signaling is a classical upstream activator of cyclin D expression and CDK4 kinase activity, and it also marks a mesenchymal/EMT-like transcriptional state, consistent with the mesenchymal (VIM/CDH2/FN1-high) phenotype of the Yes organoids. FYN, a Src-family kinase annotated for constitutive PI3K signaling in cancer (same broad PI3K/AKT/mTOR signaling axis that feeds CDK4 activity per the target's own hallmark annotation), reinforces growth-factor/integrin-driven mitogenic signaling that promotes cyclin D–CDK4 engagement, and is highly co-expressed with mesenchymal/neural-stem markers in the Yes samples. DKK3 and MXRA7, both enriched in the Yes mesenchymal/stem-like transcriptional program (co-expressed with VIM, SOX2, FN1-type genes), are consistent with a less differentiated, matrix-remodeling, proliferation-permissive cell state that is more reliant on active cyclin D–CDK4 signaling for cell-cycle progression. |
| | Seen | EIF4B | | Developmental Biology, Metabolism of RNA, Metabolism of proteins, Signal Transduction | 0.5732 | 0.7083 | 0.625 | FUCA2, ITGAV, TCIM, TRIB3 | 1. Integrated stress response / mTORC1 attenuation (-): TRIB3 is a pseudokinase hallmarked for PI3K/AKT/mTOR and mTORC1 signaling, and its specific Reactome annotations include "Response of EIF2AK1 (HRI) to heme deficiency" and "Response of EIF2AK4 (GCN2) to amino acid deficiency" — both nodes of the integrated stress response that act upstream/parallel to cap-dependent translation initiation (the same process EIF4B promotes via ribosomal scanning/start-codon recognition and mTORC1-mediated signalling). High TRIB3 reflects an active stress-response program that dampens AKT/mTORC1-driven translation initiation, providing an alternative route to suppress protein synthesis independent of EIF4B; such cells would be expected to show reduced reliance on EIF4B itself, consistent with the negative (No-dependency) association observed.<br><br>2. Mesenchymal/ECM-integrin-driven proliferative state (+): ITGAV (integrin αV) is annotated to EMT, angiogenesis, and ECM/integrin-organization pathways. Mesenchymal, ECM-engaged, highly proliferative tumor states typically carry elevated translational demand to sustain rapid growth and matrix remodeling, which can increase reliance on core translation-initiation machinery such as EIF4B. The positive association of ITGAV with EIF4B dependency is consistent with this heightened-biosynthetic-demand mesenchymal phenotype, even though ITGAV itself has no direct Reactome/mTORC1 pathway overlap with EIF4B. |
| | Seen | EXOSC10 | Unfolded Protein Response | Metabolism of RNA | 0.6671 | 0.75 | 0.3667 | AREG, NBL1, RNF128, RTL8C | 1. Differentiated epithelial/secretory identity (-): AREG and NBL1 are both markers enriched in the "No" (non-dependent) samples, which in the example cell sentences correspond to well-differentiated, mucosal/intestinal-type epithelial organoids (high AGR2, MUC13, TFF1/2/3, KRT8/18/19, CEACAM5/6, EPCAM). AREG is a classical EGFR ligand expressed by terminally differentiated, secretory/goblet-like epithelium and is part of the Epithelial-Mesenchymal Transition and Estrogen Response hallmark gene sets, consistent with a quiescent, differentiated epithelial state. NBL1 (a BMP antagonist, also flagged in the Estrogen Response hallmark) is similarly associated with differentiated, low-proliferative epithelial states. EXOSC10 is a core nucleolar RNA-exosome catalytic subunit required for rRNA processing and ribosome biogenesis, a demand that is highest in rapidly proliferating, stem/progenitor-like cells and lower in terminally differentiated, secretory epithelial cells. Thus, high AREG/NBL1 expression marking a differentiated, lower-proliferation epithelial phenotype plausibly tracks with reduced dependency on EXOSC10-driven rRNA processing, explaining their negative association with "Yes" dependency. |

| | | | | | | | | |
|---|---|---|---|---|---|---|---|---|
| Seen | FH | Fatty Acid Metabolism, Oxidative Phosphorylation | Metabolism, Metabolism of proteins | 0.5315 | 0.7188 | 0.65 | ACSL4, ALDOC, ARMCX3, CA2, CAPN2, CD74, CPVL, DDAH2, DPEP1, GALNT2, GDF15, GNG4, IL6ST, RCAN1, RGCC, SGCE, TACSTD2 | 1. Epithelial/differentiated-carcinoma identity (+): TACSTD2 (TROP2), a canonical surface marker of differentiated carcinoma epithelium, is massively and consistently expressed across the Yes examples, marking samples with strong epithelial/secretory differentiation that is the expected context for FH-dependent (TCA-cycle-reliant) organoid lines. CD74, the MHC class II invariant chain and MIF receptor, is frequently upregulated in differentiated epithelial carcinomas with active antigen presentation/MIF signaling (MIF itself is abundant in the Yes cell sentences), fitting an epithelial-tumor-intrinsic program. CAPN2, a calpain implicated in ECM remodeling and enterocyte/epithelial differentiation and present on the Yes side, is consistent with a more differentiated, adherent epithelial state that co-occurs with FH dependency in this model.<br><br>2. Fumarate/TCA-cycle-linked metabolic stress (+): DDAH2 regulates arginine/ADMA metabolism; the urea cycle reaction catalyzed by argininosuccinate lyase generates fumarate, directly feeding the same mitochondrial fumarate pool that FH (fumarate hydratase) acts upon, so elevated DDAH2/arginine-pathway activity plausibly reflects a metabolic state more reliant on fumarate turnover and thus FH. CA2 (carbonic anhydrase 2), which shares the Fatty Acid Metabolism hallmark with FH and functions in $CO_2$/bicarbonate buffering, is mechanistically tied to mitochondrial $CO_2$ output from TCA-cycle flux (of which FH is a core step). GDF15, a stress-induced cytokine that is a well-established marker of mitochondrial dysfunction/integrated stress response, fits a model where cells with baseline mitochondrial/TCA-cycle stress are more dependent on FH activity to maintain flux.<br><br>3. Glycolytic/alternative-lipid metabolic rewiring away from TCA reliance (-): ALDOC, a glycolysis/gluconeogenesis enzyme under the Hypoxia hallmark, marks cells biased toward aerobic glycolysis (Warburg-type metabolism) rather than oxidative TCA-cycle flux, making them less reliant on FH-mediated fumarate-to-malate conversion. ACSL4, involved in peroxisomal/very-long-chain fatty-acyl-CoA synthesis and sharing the Fatty Acid Metabolism hallmark with FH, reflects an alternative lipid-handling route that can substitute for TCA-dependent anaplerosis, consistent with reduced FH dependency.<br><br>4. Neural/non-epithelial lineage identity (-): GNG4, a neuronal G-protein gamma subunit highly expressed in brain/neural tissue, IL6ST (gp130), the shared receptor for IL-6-family cytokines often associated with stem/stromal and neural-glial signaling, and ARMCX3, implicated in neuronal mitochondrial trafficking, together mark a non-epithelial, neural/glial-like transcriptional program. This matches the No-example cell sentences, which are dominated by neural/glial markers (VIM, SOX2, FABP7, S100B, PTN), representing a lineage context distinct from the epithelial/carcinoma state associated with FH dependency. |

| | | | | | | | |
|---|---|---|---|---|---|---|---|
| Seen | H2AC17 | | 0.4041 | 0.7812 | 0.8125 | CMTM7, CREG1, GALNT2, H2BC12, H4C14, HTRA1, LACTB2, LY6E, NET1, NHERF1, PLPP2, PTGR1, RCAN1, RGCC, SLC40A1, SPRY2, TIMP2 | 1. Mesenchymal/EMT-ECM remodeling program (+): HTRA1 is a canonical EMT-hallmark serine protease that degrades extracellular matrix components, and TIMP2 is an ECM-organization gene that regulates matrix metalloproteinase activation — both are classic markers of the mesenchymal, invasive, stem-like state that dominates the Yes-sample transcriptomes (high VIM, SPARC, TNC, SPP1, CDH2, etc.). Cells in this aggressive mesenchymal/progenitor state are typically highly proliferative and more reliant on replication-coupled histone synthesis (including H2AC17), making dependency plausible.<br><br>2. RTK/KRAS-driven proliferative signaling (+): SPRY2, annotated to the KRAS Signaling Up hallmark and EGFR/FGF regulatory pathways, is frequently co-expressed with mesenchymal, growth-factor-driven, cycling tumor/progenitor states, consistent with the same proliferative, histone-replication-dependent phenotype seen in Yes samples.<br><br>3. p53-linked cell-cycle transcriptional program (+): RGCC is annotated to "TP53 Regulates Transcription of Cell Cycle Genes," directly tying its expression to active cell-cycle progression, which mechanistically parallels the need for replication-dependent histone (H2AC17) expression during S-phase chromatin assembly.<br><br>4. Histone gene family redundancy/compensation (-): H2BC12 (histone H2B) and H4C14 (histone H4) are both canonical replication-dependent core histone genes from the same co-regulated histone locus machinery as H2AC17. Their negative association suggests that cells expressing these paralogous histone genes robustly can compensate for loss of this particular H2A variant, reducing specific dependency on H2AC17 despite shared chromatin-assembly biology.<br><br>5. Epithelial/differentiated identity and quiescence program (-): NHERF1 is a PDZ-domain apical scaffold protein central to epithelial polarity and brush-border organization; CREG1 promotes cellular differentiation and antiproliferative programs (UV Response Up hallmark); PTGR1 (leukotriene/lipoxin metabolism, Xenobiotic Metabolism hallmark) and PLPP2 (sphingolipid catabolism) are metabolic enzymes typical of differentiated, non-cycling epithelial tissue; and LY6E, an interferon-stimulated gene (Interferon Alpha/Gamma Response hallmarks), marks a differentiated, immune-engaged epithelial state. Together these genes reflect the well-differentiated, epithelial, lower-proliferation phenotype dominating the No samples (high KRT8/18, CDH1, EPCAM, claudins), consistent with reduced reliance on replication-coupled histone synthesis and thus lower H2AC17 dependency. |
| Seen | MED31 | Developmental Biology, Disease, Gene expression (Transcription), Metabolism | 0.6165 | 0.7083 | 0.5 | ETV4, GADD45A, TES, U2AF1, VEGFA | 1. Hypoxia/EMT/angiogenic stress program (+): VEGFA is a hallmark gene for Hypoxia, Angiogenesis, and Epithelial-Mesenchymal Transition, and its promoter is a classic target of HIF1A-driven transcriptional reprogramming. Cells that have activated this hypoxic/mesenchymal transcriptional stress program plausibly place a heavier load on general transcriptional co-activator machinery such as the Mediator complex (of which MED31 is a core subunit) to sustain the large, coordinated transcriptional output needed for angiogenic/EMT gene induction, making such cells more dependent on MED31 for continued expression of this program. This provides a coherent, if indirect, mechanistic link between VEGFA's own pathway membership and a plausible increased requirement for Mediator-driven transcription in the Yes group. |
| Seen | PDPK1 | Cellular responses to stimuli, Disease, Gene expression (Transcription), Hemostasis, Immune System, Neuronal System, Signal Transduction | 0.6804 | 0.75 | 0.5625 | RBP1, RNASET2 | No coherent mechanism could be established. |

| | | | | | | | | |
|---|---|---|---|---|---|---|---|---|
| Seen | PNO1 | mTORC1 Signaling | Metabolism of RNA | 0.6379 | 0.8333 | 0.5333 | CAPN2, FOSB, LRATD2, PPP1R15A, TSPAN15 | 1. Integrated stress response / translation checkpoint attenuation (-): PPP1R15A (GADD34) encodes the regulatory subunit that recruits PP1 to dephosphorylate eIF2α, terminating the integrated stress response (ISR) and restoring cap-dependent translation after ribosomal/nucleolar stress. It shares the mTORC1 Signaling hallmark with PNO1, which itself functions in rRNA processing/ribosome biogenesis — a process whose disruption is a classic trigger of nucleolar/ribotoxic stress and ISR activation. Tumor organoids with high baseline PPP1R15A expression are presumably better equipped to buffer the translational stress caused by loss of PNO1-dependent rRNA maturation, allowing them to tolerate PNO1 knockdown/knockout and thus score as non-dependent (-), consistent with the negative sign. |
| Seen | PRKRA | | Gene expression (Transcription), Immune System | 0.324 | 0.7188 | 0.7647 | CYBA, ESRP1, IGFBP4, LAMC1, LGMN, PLSCR1, SFN, TUBB3, UCHL1 | 1. Direct overlap with PRKRA's own interferon/PKR signaling pathway (+): TUBB3 is explicitly annotated as sharing "Interferon Signaling" and "PKR-mediated signaling" with PRKRA itself in the Reactome resource, making it the single gene with a direct mechanistic tie to the target's documented biology. Its positive association with dependency suggests organoids with active tubulin/cytoskeletal-neuronal programs that intersect with PKR-pathway components are more reliant on PRKRA.<br><br>2. Epithelial/differentiated identity opposing dependency (-): ESRP1 (an epithelial-specific splicing regulator controlling FGFR2 isoform switching, a canonical epithelial-identity gene) and SFN (stratifin/14-3-3σ, a classic squamous/epithelial differentiation and p53-pathway marker) are both negatively associated with dependency. This fits the pattern seen in the No examples, which are dominated by strong epithelial transcriptional programs (KRT8/18, CDH1, EPCAM, CLDN family), consistent with epithelial-differentiated organoids being less dependent on PRKRA/PKR-associated stress signaling, while the Yes (dependent) samples show a de-differentiated, mesenchymal/neural stem-like signature (VIM, SOX2, NES, ZEB1, CD44).<br><br>3. Immune/antigen-presentation and ROS-handling program opposing dependency (-): LGMN (legumain, involved in MHC class II antigen processing and endosomal TLR trafficking) and CYBA (a NADPH oxidase subunit involved in ROS generation/detoxification and neutrophil/immune functions) both associate with No and recur prominently among the immune/epithelial-rich No example transcriptomes (HLA-A/B/C, immune effectors). This suggests a more immune/epithelial-differentiated state that is intrinsically less reliant on PRKRA-driven stress/interferon signaling for survival.<br><br>4. Interferon-stimulated gene activity opposing dependency (-): PLSCR1 is a well-characterized interferon-alpha/gamma-response gene (phospholipid scramblase induced by IFN signaling). Since PRKRA itself operates within the interferon/PKR signaling axis, cells with already elevated baseline interferon-pathway activity (reflected by PLSCR1 expression) may have redundant or compensatory stress-response machinery, making them less dependent on PRKRA specifically — consistent with its negative association with dependency.<br><br>5. Mesenchymal/ECM remodeling program supporting dependency (+): LAMC1, a laminin subunit annotated under the EMT hallmark and ECM/laminin-interaction pathways, is positively associated with dependency. This aligns with the markedly ECM/laminin-rich signature (LAMC1, LAMB1, LAMA4, COL6A1, FN1, SPARC) seen throughout the Yes example organoids, supporting a mesenchymal/stromal-like state as the dependent phenotype.<br><br>6. Neural stem/progenitor identity supporting dependency (+): UCHL1 (a neuronal ubiquitin hydrolase enriched in neural progenitor/stem-like cells) is positively associated with dependency and appears prominently in the Yes example cell sentences alongside other neural markers (SOX2, NES, STMN2/3, GAP43), reinforcing a neural/mesenchymal stem-like identity as the PRKRA-dependent state, complementing TUBB3's dual role as both a direct pathway-linked and neuronal-identity gene. |
| Seen | PRPF18 | | Metabolism of RNA | 0.5273 | 0.7812 | 0.7105 | ERBB3 | No coherent mechanism could be established. |

| | | | | | | | |
|---|---|---|---|---|---|---|---|
| Seen | RPRD2 | Gene expression (Transcription) | 0.3549 | 0.7083 | 0.5312 | ABRACL, CTSA, CTSL, DKK1, DMKN, F3, ITGA3, MLPH, NME4, NT5DC2, PRNP, SPRY2 | 1. Differentiated/luminal epithelial identity (+): CTSA, CTSL, DKK1, DMKN, ITGA3, MLPH, and F3 together mark the Yes-responder organoids as well-differentiated, secretory/luminal epithelial cultures rather than stem-like or mesenchymal ones. ITGA3 is a core apical-junction/laminin-receptor integrin that defines epithelial polarity and hemidesmosome attachment. CTSA and CTSL are lysosomal cathepsins involved in glycoprotein processing, antigen presentation and ECM/collagen turnover, consistent with the high secretory/lysosomal biogenesis seen in differentiated glandular epithelium (matching the keratin-, mucin-, and claudin-rich profiles seen in the Yes example cell sentences). DMKN (dermokine) and F3 (tissue factor) are both classically enriched in terminally differentiated squamous/keratinocyte-type epithelium, where F3 supports the epidermal hemostatic barrier function. DKK1 is a canonical Wnt-pathway antagonist (EMT/Wnt-beta-catenin hallmark) that is typically up in more differentiated, Wnt-low epithelial states rather than stem/EMT states, reinforcing a non-stem, differentiated epithelial phenotype. Collectively these genes describe a coherent "differentiated epithelial organoid" state that co-occurs with dependency on the transcriptional regulator RPRD2, plausibly reflecting a highly transcriptionally active, proliferating luminal epithelial program that is more reliant on core Pol II/snRNA transcriptional machinery.<br><br>2. Neural/mesenchymal non-epithelial identity (-): PRNP and SPRY2 mark the No-responder organoids as having a neural/glial-mesenchymal rather than epithelial character. PRNP (prion protein) participates in NCAM1-mediated cell adhesion and is characteristically highly expressed in neural/glial and mesenchymal-like (non-epithelial) cultures, matching the VIM/SOX2/PTPRZ1/S100B-rich profiles seen in the No example cell sentences. SPRY2 is a negative-feedback regulator of FGF/EGFR-RAS-MAPK signaling, a pathway axis prominent in neural stem/progenitor and mesenchymal proliferative states; its association with the No phenotype is consistent with these organoids relying on RTK/MAPK-driven, rather than Pol II/transcription-machinery-driven (RPRD2), proliferative programs, making them less dependent on RPRD2. |
| Seen | TRUB2 | | 0.3857 | 0.7812 | 0.5882 | APBB2, ATP1B1, CENPV, CHCHD10, DPYSL5, DST, FN1, HS6ST1, KIF5C, NETO2, PGAP1, SOX11, SOX8 | 1. Epithelial polarity/ion-transport identity (+): ATP1B1 encodes the beta-1 subunit of the Na+/K+-ATPase, a classic basolateral membrane protein required for establishing and maintaining epithelial cell polarity and ion homeostasis. Its positive association with dependency fits the strongly epithelial character of the Yes-group organoid transcriptomes (abundant KRT8/18, EPCAM, CDH1, CLDN family genes in the example sentences), consistent with a differentiated, polarized intestinal/epithelial-like organoid state being the context in which this perturbation shows activity.<br><br>2. Mitochondrial/oxidative metabolic program (+): CHCHD10 functions in mitochondrial protein import and is annotated to the Adipogenesis hallmark, reflecting a mitochondrial-biogenesis/oxidative metabolic phenotype. This tracks with the Yes-group samples, which show a dense signature of oxidative/mitochondrial and redox genes (IDH1/IDH2, ATP1B1, GPX-family, ALDH-family) alongside epithelial markers, suggesting the dependency is associated with metabolically mature, well-differentiated epithelial organoids rather than a glycolytic/mesenchymal state.<br><br>3. Wnt-driven proliferative epithelial/progenitor program (+): NETO2 is a known Wnt/beta-catenin-responsive, hypoxia-inducible gene highly expressed in proliferative intestinal/colorectal epithelial compartments. Its positive association is consistent with the strong canonical Wnt-target signature seen throughout the Yes examples (AXIN2, ASCL2, MYC, RNF43, LGR-pathway companions), supporting a model in which Wnt-active, proliferating epithelial organoids are the dependent population.<br><br>4. EMT/mesenchymal-stromal identity (-): DST (dystonin) is directly annotated to the Epithelial–Mesenchymal Transition hallmark and to ECM/cytoskeletal remodeling pathways (hemidesmosome assembly, RHO GTPase cycles), while FN1 (fibronectin) is a canonical ECM/mesenchymal matrix gene also annotated to the EMT hallmark. Both fit the clearly mesenchymal/stromal transcriptomic profile of the No-group organoids, which are dominated by VIM, SPARC, COL1A2/COL6A1, S100B, FABP7, and other stromal/neural-crest-like markers, indicating that organoids with a mesenchymal/stromal rather than epithelial identity are non-dependent. |
| Seen | XRCC1 | DNA Repair | 0.3819 | 0.75 | 0.5 | ZFP36L2 | No coherent mechanism could be established. |

| | | | | | | | |
|---|---|---|---|---|---|---|---|
| Unseen in SFT | ATL2 | Adipogenesis | 0.5758 | 0.7083 | 0.6429 | AZGP1, DDIT3, FAM107B, FUCA1, IL13RA1 | 1. Differentiated/secretory epithelial identity (-): AZGP1 and FUCA1 both mark a mature, secretory epithelial differentiation program. AZGP1 (zinc-alpha-2-glycoprotein) is a secreted glycoprotein characteristic of differentiated glandular/luminal epithelium, and FUCA1 is a Golgi/lysosomal fucosidase involved in N-glycan maturation of secreted/membrane glycoproteins — a hallmark of organized secretory epithelial machinery. Both are enriched in the No (non-dependent) samples, whose cell sentences are dominated by classic differentiated epithelial/secretory markers (KRT8/18/19, MUC1, AGR2, CEACAM5/6, EPCAM, ESRP1, CLDN family). In contrast, the Yes (ATL2-dependent) samples show a more plastic, neural/mesenchymal stem-like transcriptional state (VIM, SOX2, NES, GAP43, CD44, SPARC). ATL2 shapes ER tubular network architecture needed to support high secretory/trafficking demand in plastic, less terminally differentiated cells; well-differentiated, stably polarized secretory epithelium may rely less on ATL2-driven ER remodeling, consistent with these two genes marking the ATL2-independent (No) state.<br><br>2. ER-stress/UPR pathway activation (-): DDIT3 (CHOP) is a core transcriptional effector of the integrated stress response/unfolded protein response, downstream of PERK, ATF6, and other ER-stress sensors that directly govern ER homeostasis — the same organelle compartment whose tubular morphology is shaped by atlastins including ATL2. Elevated DDIT3 in No samples suggests these organoids are already engaging an active ER-stress/UPR adaptive program, potentially buffering ER network stress independently of ATL2-mediated membrane fusion/tubulation, reducing reliance on ATL2 itself. |

| | | | | | | | |
|---|---|---|---|---|---|---|---|
| Unseen in SFT | DDX46 | Metabolism of RNA | 0.3705 | 0.8125 | 0.7353 | AP1S2, ASS1, CALD1, CDH1, CLDN4, CLDN7, CRYAB, EPCAM, FABP7, FEZ1, FYN, GPM6B, JUP, KRT18, KRT19, LSR, MAL2, NES, NRCAM, PERP, PLPP2, PTN, PTPRZ1, RDX, S100A14, SFN, SOX2, SPARC, SPINT2, SYNGR2, SYT11, THY1, TUBB2A | 1. Neural stem/progenitor-like identity (+): SOX2 (core pluripotency/neural-progenitor transcription factor, drives self-renewal programs), NES (nestin, canonical neural/progenitor stem-cell intermediate filament marker), FABP7 (BLBP, radial-glia/neural progenitor lipid-binding protein), PTPRZ1 and PTN (pleiotrophin–PTPRZ1 ligand-receptor axis active in neural/glial progenitor and glioma-like cells), GPM6B and NRCAM (neural cell-surface/adhesion glycoproteins expressed in neuroepithelial/neural progenitor lineages), RDX (ERM-family cytoskeletal linker enriched in neurosensory/progenitor cells), SYT11 (synaptotagmin family vesicle protein, neuronal/secretory lineage marker), CRYAB (small heat-shock/chaperone highly expressed in neural and myogenic progenitor states, supports proteostasis under stress), TUBB2A (neuronal-enriched tubulin isotype), FEZ1 (neuronal outgrowth/development protein), AP1S2 (adaptor-complex subunit linked to neurodevelopmental vesicle trafficking). Together these mark a less-differentiated, stem/progenitor-like transcriptional state that is biologically plausible as more dependent on robust spliceosome function (DDX46) to sustain high transcriptional/proliferative output and proteome plasticity.<br><br>2. Mesenchymal/ECM remodeling identity (+): CALD1 (caldesmon, cytoskeletal/EMT-associated smooth-muscle actin regulator), SPARC (EMT-hallmark matricellular ECM protein), THY1 (EMT-hallmark mesenchymal stromal marker), FYN (Src-family kinase implicated in mesenchymal/invasive signaling). These support a mesenchymal, dedifferentiated phenotype complementary to the stem/progenitor signature, consistent with higher proliferative/splicing-dependent states being more vulnerable to DDX46 loss.<br><br>3. Epithelial junction/adhesion identity (-): CDH1 (E-cadherin, core adherens junction protein), CLDN4 and CLDN7 (tight junction claudins), EPCAM (epithelial surface marker), JUP (plakoglobin, desmosome/junction component), LSR (lipolysis-stimulated receptor, tricellular tight junction protein), MAL2 (apical membrane raft protein in polarized epithelium), PERP (p53-induced desmosomal protein maintaining epithelial integrity), SPINT2 (epithelial serine protease inhibitor regulating MET/HGF signaling, epithelial homeostasis), SFN (14-3-3 sigma, epithelial-specific stress/checkpoint regulator). This coherent panel reflects a well-differentiated, junctionally intact epithelial state that is biologically distinct from the proliferative/progenitor state and plausibly less dependent on high splicing throughput, explaining the negative association with DDX46 dependency.<br><br>4. Epithelial keratin cytoskeleton identity (-): KRT18 and KRT19 (simple/luminal epithelial keratins marking terminally differentiated glandular epithelium), reinforcing the same differentiated epithelial, low-dependency phenotype as group 3.<br><br>5. Epithelial/metabolic differentiation program (-): ASS1 (urea-cycle enzyme characteristic of differentiated epithelial/hepatocyte-like metabolism) and PLPP2 (lipid phosphate phosphatase involved in differentiated enterocyte-like lipid metabolism), both consistent with a quiescent, metabolically mature epithelial state associated with reduced reliance on high splicing capacity. |

| | | | | | | | |
|---|---|---|---|---|---|---|---|
| Unseen in SFT | EEF2KMT | Metabolism of proteins | 0.496 | 0.7188 | 0.7222 | CD99, GPRC5C, JUN, KRT7, PKP3, PYGB, SPRY2, TINAGL1, TPM1, TRIB3 | 1. Neuroectodermal/mesenchymal lineage identity (+): CD99 is a canonical surface marker of neuroectodermal/neural-crest-derived and mesenchymal cell states (e.g., Ewing sarcoma, neural progenitor lineages) and carries an Apical Junction/Hemostasis/Immune System annotation consistent with surface signaling roles in these lineages. This fits the Yes-sample cell sentences, which are dominated by neural/glial stem-like transcripts (SOX2, PTPRZ1, FABP7, VIM, NES, CD44), suggesting EEF2KMT dependency tracks with a glial/neuroectodermal identity.<br><br>2. AP-1/stress-driven mesenchymal transcriptional program (+): JUN is the core AP-1 family transcription factor, annotated to Epithelial-Mesenchymal Transition, Hypoxia, TNF-alpha/NF-kB, and p53 hallmarks, and is activated downstream of MAPK stress signaling to drive a dedifferentiated, mesenchymal-like transcriptional state. This matches the stress/mesenchymal character of the Yes-group organoids.<br><br>3. RTK/MAPK (KRAS) pathway activity — high (+): SPRY2 is a KRAS-Signaling-Up hallmark gene and a feedback regulator of EGFR/FGF-driven MAPK signaling, consistent with active RTK-MAPK signaling in the proliferative, EGFR/FGFR-expressing neural/glial-like Yes samples.<br><br>4. RTK/MAPK (KRAS) pathway activity — low (-): GPRC5C is a KRAS-Signaling-Down hallmark gene, representing the opposite pole of RTK-MAPK pathway activity from SPRY2, consistent with the quieter/differentiated signaling state of the epithelial No samples.<br><br>5. Epithelial/differentiated non-neural identity (-): KRT7 (a luminal/simple epithelial cytokeratin), TINAGL1 (a basement-membrane/laminin-binding ECM protein typically expressed by differentiated epithelium), and TPM1 (a cytoskeletal tropomyosin annotated to the EMT hallmark and muscle contraction pathways, marking differentiated epithelial/stromal cytoarchitecture) together reflect the epithelial, keratin/mucin-rich identity (KRT8/18/19, EPCAM, CDH1) seen in the No-sample cell sentences, contrasting with the neural/mesenchymal Yes samples.<br><br>6. Glycogen/carbohydrate metabolic program (-): PYGB (glycogen phosphorylase, brain isoform but functionally tied to the Glycolysis hallmark and glycogen breakdown) marks a carbohydrate-centered metabolic program typical of differentiated epithelial/adenocarcinoma tissue, distinct from the lipid/protein-synthesis-centered metabolism (FABP7, GLUL, cholesterol synthesis genes) seen in the glial-like Yes samples.<br><br>7. Integrated stress response / translational control axis (-): TRIB3 is a pseudokinase induced by ATF4/CHOP whose Reactome annotations include "Response of EIF2AK4 (GCN2) to amino acid deficiency" and "Response of EIF2AK1 (HRI) to heme deficiency" — stress pathways that regulate translational elongation/initiation, conceptually adjacent to EEF2KMT's role in methylating eEF2 to modulate translation elongation. Cells with high basal integrated-stress-response signaling (high TRIB3) may already buffer translational stress through this arm, reducing dependence on EEF2KMT-mediated eEF2 methylation. |

| | | | | | | | | |
|---|---|---|---|---|---|---|---|---|
| Unseen in SFT | NIPBL | UV Response Dn | Cell Cycle | 0.2776 | 0.7083 | 0.7917 | CREG1, CRYAB, DPYSL2, FEZ1, FXYD6, GAP43, IGFBP5, PERP, PMP22, PTN, PTPRZ1, SCHIP1, SYT11, THY1, TUBB2A | 1. Neural/glial progenitor lineage identity (+): PTPRZ1, PTN, GAP43, DPYSL2, FEZ1, FXYD6, SYT11, TUBB2A, SCHIP1, PMP22, and CRYAB are all genes enriched in neural/glial or Schwann-cell lineage programs (PTPRZ1 and PTN are canonical glioma/neural-progenitor markers; GAP43, DPYSL2/CRMP2, FEZ1 and SYT11 mark axon-growth-cone, growth-cone collapse/vesicle-trafficking neuronal machinery; TUBB2A is a neuronal β-tubulin isotype; SCHIP1 and PMP22 are Schwann-cell/myelination-associated genes; CRYAB is a small heat-shock protein highly expressed in glial/mesenchymal stress-adapted cells). This fits the Yes-sample cell sentences, which are dominated by neural stem/glial markers (VIM, S100B, SOX2, GFAP-family partners, PTN, PTPRZ1, GAP43, CRMP family), consistent with NIPBL-dependent organoids representing a less-differentiated, neural/glial-progenitor-like state in which cohesin-loading (NIPBL) activity supporting high mitotic/proliferative turnover is more rate-limiting.<br><br>2. Mesenchymal/EMT-associated stem-like program (+): THY1 and IGFBP5 mark a mesenchymal/EMT-type state (THY1/CD90 is a classical mesenchymal stem-cell and EMT-hallmark surface marker; IGFBP5 is an EMT/mTORC1-associated secreted growth-factor-binding protein often co-expressed with mesenchymal transition programs). Their enrichment in Yes samples is consistent with the same de-differentiated, proliferative, less-epithelial state favoring NIPBL dependency.<br><br>3. Epithelial/differentiated identity (-): CREG1 and PERP both reflect a differentiated epithelial state antagonistic to the NIPBL-dependent phenotype. PERP is a p53-regulated gene central to desmosome/cornified-envelope formation in differentiated epithelial/keratinocyte tissue, and CREG1 promotes epithelial/endothelial terminal differentiation and growth suppression. Both align with the No-sample cell sentences, which are dominated by keratin (KRT8/18/19), EPCAM, claudin, and other epithelial-differentiation transcripts, representing a more differentiated, less cohesin-loading-dependent epithelial state. |

| | | | | | | | | |
|---|---|---|---|---|---|---|---|---|
| Unseen in SFT | TAF10 | DNA Repair | Chromatin organization, Disease, Gene expression (Transcription), Metabolism of proteins | 0.5118 | 0.7188 | 0.7059 | CDKN1A, CSTA, DBNDD2, DKK3, EMC10, FKBP9, ID3, MUC1, NHSL3, S100A13, SGK1, TNFRSF1A | 1. p53-pathway/transcriptional-stress response (+): CDKN1A is a canonical p53 transcriptional target and cell-cycle/senescence effector; TAF10 itself is annotated to "Regulation of TP53 Activity through Phosphorylation," so loss-of-function dependency on a core TFIID subunit is expected to engage p53-driven stress signaling. SGK1, which is itself annotated to "Regulation of TP53 Degradation" and PI3K/AKT survival signaling, fits the same stress/survival axis that would be engaged in cells that are more reliant on TAF10-driven transcription and thus more sensitive to its loss, consistent with their enrichment among Yes/dependent samples.<br><br>2. TNF-receptor/NF-kB stress-survival signaling (+): TNFRSF1A (TNF receptor 1) drives NF-kB activation and apoptotic/proapoptotic signaling cascades. Its positive association with dependency is consistent with a stress/survival signaling state accompanying cells that rely more heavily on general transcriptional machinery such as TAF10, paralleling the CDKN1A/SGK1 stress axis above.<br><br>3. Proteostasis/chaperone stress response (+): FKBP9 is a chaperone involved in protein folding. Its enrichment in Yes/dependent samples is consistent with an elevated proteotoxic/ER-stress tone in cells that depend more on core transcriptional output, a plausible companion to the p53/NF-kB stress signatures seen above.<br><br>4. Mesenchymal/stem-like identity (+): ID3 (TGF-beta/BMP-responsive HLH transcriptional repressor linked to stemness, neural crest, and EMT programs) and DKK3 (a WNT-pathway modulator frequently associated with neural/stem/mesenchymal states) are both enriched in Yes samples, matching the strongly neural/mesenchymal cell-state signature (VIM, SOX2, NES, CD44, FN1, etc.) seen across the representative Yes cell sentences — a transcriptionally plastic, less differentiated state plausibly more dependent on core TFIID machinery.<br><br>5. Epithelial/glandular differentiation identity (-): MUC1, a mucin glycoprotein that is a hallmark of glandular/luminal epithelial differentiation, is enriched in No/non-dependent samples, matching the strong keratin/EPCAM/claudin epithelial signature seen in the representative No cell sentences. S100A13, a calcium-binding protein associated with differentiated/secretory epithelial states, shows the same negative association, consistent with a well-differentiated epithelial identity being protective against TAF10 dependency. |
| Unseen | FZD5 | Inflammatory Response, Notch Signaling | Disease, Signal Transduction | 0.3787 | 0.7917 | 0.75 | CEACAM6, DHRS3, DMKN, FAM3C, SCCPDH, SLC44A4, TSTD1, U2AF1 | 1. Differentiated gastric/intestinal epithelial identity (+): CEACAM6, DMKN, and SLC44A4 are all markers of differentiated, polarized gastro-intestinal epithelium (CEACAM6 is a classic apical glycoprotein of gut/gastric epithelial cells, DMKN/dermokine is a secreted epithelial differentiation marker, and SLC44A4 is a choline transporter enriched in secretory/absorptive epithelium). FZD5 is the principal Wnt receptor sustaining epithelial stem/progenitor-to-differentiated-lineage homeostasis in gastric and intestinal organoids; samples that retain strong, FZD5-dependent Wnt output also tend to retain a well-differentiated epithelial transcriptional program, so high expression of these canonical epithelial identity genes co-segregates with dependency on FZD5.<br><br>2. Retinoic-acid/epithelial-differentiation crosstalk (+): DHRS3 encodes a retinaldehyde reductase central to retinoic-acid (RA) biosynthesis. RA signaling is known to intersect with Wnt signaling in regulating intestinal/gastric epithelial differentiation programs, so elevated DHRS3 in FZD5-dependent organoids is consistent with a coordinated Wnt/RA-driven epithelial differentiation state rather than a stem-like, Wnt-independent state.<br><br>3. Wnt/β-catenin–Myc transcriptional output (+): U2AF1 carries the "Myc Targets V1" hallmark annotation. MYC is a canonical direct transcriptional target of Wnt/β-catenin signaling, and FZD5 is an upstream Wnt receptor feeding into this axis (its own annotation includes "Disassembly of the destruction complex and recruitment of AXIN to the membrane," i.e., canonical Wnt pathway activation). Co-expression of a Myc-target-program gene with FZD5 dependency is consistent with active canonical Wnt→β-catenin→MYC signaling in the dependent samples. |

| | | | | | | | | |
|---|---|---|---|---|---|---|---|---|
| Unseen | HSD17B7 | Cholesterol Homeostasis, Fatty Acid Metabolism | Metabolism | 0.5773 | 0.8 | 0.7273 | ADIRF, AKR1B10, CRYZ, DDIT4, IER3, ITGAV, RND3, RTL8A, SDC2, SLC44A2, TMPRSS4, TUBA1A, ZNF22 | 1. Epithelial-differentiation identity (+): ADIRF and TMPRSS4 are both canonical markers of differentiated, polarized epithelium that are massively and consistently expressed across the Yes organoid transcriptomes (alongside EPCAM, KRT8/18, CDH1, CLDN4, etc., seen in the example sentences). HSD17B7 sits in the cholesterol-biosynthesis arm of sterol metabolism that supports membrane biogenesis in rapidly self-renewing, differentiated epithelial organoids; high expression of these two epithelial-identity genes marks organoids with an intact secretory/absorptive epithelial program that is metabolically dependent on this pathway, consistent with their positive (Yes) association.<br><br>2. Mesenchymal/stromal–neural dedifferentiation identity (-): ITGAV (EMT/integrin hallmark, ECM organization, laminin and integrin interactions), SDC2 (ECM-organization proteoglycan linked to hypoxia/glycolysis and mesenchymal programs), and TUBA1A (cytoskeletal tubulin heavily co-expressed with VIM, FABP7, SPARC, NES, PTN in the No examples) together mark a non-epithelial, mesenchymal/neural-like organoid state. Such de-differentiated, ECM-remodeling cultures are less reliant on the cholesterol-synthesis machinery tied to epithelial membrane/secretory biology, explaining their negative association with HSD17B7 dependency.<br><br>3. Steroid/lipid oxidoreductase metabolic co-regulation (+): AKR1B10, an NADPH-dependent aldo-keto reductase involved in retinoid/lipid metabolism, functions in the same broad oxidoreductase metabolic module (NADPH-driven steroid/lipid reduction reactions) as the SDR-family enzyme HSD17B7. Its positive association plausibly reflects co-regulation of this lipid-metabolic enzyme module in organoids with an active cholesterol/steroid biosynthetic program.<br><br>4. Fatty-acid-metabolism hallmark divergence (-): CRYZ explicitly shares the Fatty Acid Metabolism hallmark with the target (HSD17B7: Cholesterol Homeostasis, Fatty Acid Metabolism). Its negative association suggests that organoids relying on this alternate NADPH-oxidoreductase/fatty-acid-metabolism route are metabolically distinct from, and less dependent on, the cholesterol-biosynthesis arm centered on HSD17B7.<br><br>5. Immediate-early stress/mTORC1-linked metabolic adaptation (+): DDIT4 (REDD1, an mTORC1 pathway regulator tied to TP53-regulated metabolic genes) and IER3 (an immediate-early, PI3K/AKT-linked stress-response gene) are part of the broader acute stress/immediate-early transcriptional module (alongside FOS, EGR1, JUN, ATF3 seen abundantly in Yes samples) that accompanies active proliferative, differentiated epithelial organoid cultures. Because mTORC1 signaling is mechanistically coupled to SREBP-driven cholesterol biosynthesis, co-expression of this stress/mTORC1-responsive module with HSD17B7 dependency is biologically plausible. |
| Unseen | HUS1 | E2F Targets, G2-M Checkpoint | Cell Cycle, DNA Repair, Disease, Gene expression (Transcription) | 0.6932 | 0.75 | 0.8214 | ALDH1A1, ANXA3, C19orf33, IL18, KLF5, PLPP2, TES | 1. Intestinal/epithelial lineage identity (+): KLF5, ALDH1A1, ANXA3, TES, PLPP2, and C19orf33 are all markers or regulators of differentiated gut/epithelial identity. KLF5 is a master transcription factor of intestinal and other epithelial proliferation/differentiation programs; ALDH1A1 marks retinoic-acid–producing, differentiated epithelial/progenitor cells; ANXA3, TES, and PLPP2 are membrane/cytoskeletal or lipid-metabolizing proteins enriched in polarized epithelial cells; C19orf33 is a poorly characterized but epithelium-restricted gene. These line up with the Yes-sample cell sentences, which are dominated by classic epithelial/intestinal markers (KRT8, KRT18, CDH1, EPCAM, CLDN4, MUC1, etc.), indicating that HUS1-dependent organoids in this cohort are of a differentiated epithelial (likely colorectal) lineage, whereas the No samples show a neural/glial/mesenchymal signature (VIM, FABP7, SOX2, PTPRZ1, GPM6A/B, NES). This lineage axis, rather than a direct DNA-repair/checkpoint mechanism, appears to be the dominant signal captured by the classifier, since none of these genes share Reactome pathway or hallmark annotation with HUS1's own DNA-damage-checkpoint/ATR function.<br><br>2. Epithelial-derived innate cytokine signaling (+): IL18 is a cytokine classically produced by intestinal and other epithelial cells as part of inflammasome/pyroptosis signaling, consistent with the same epithelial organoid identity described above rather than a direct link to HUS1's checkpoint role. Its presence reinforces the epithelial/gut identity signature associated with Yes rather than indicating a direct DNA-damage-response connection. |
| Unseen | LIN52 | | Cell Cycle | 0.3762 | 0.7083 | 0.5714 | FXYD5 | No coherent mechanism could be established. |

| | | | | | | | |
|---|---|---|---|---|---|---|---|
| Unseen | MED7 | Developmental Biology, Disease, Gene expression (Transcription), Metabolism | 0.3836 | 0.7812 | 0.7941 | CALD1, CDH1, CLDN4, CREG1, EPCAM, F11R, FGFR1, FHL1, GPC1, GPM6B, HTRA1, KRT18, KRT8, LSR, LTBR, NES, PERP, S100B, SPARC, SPINT1, SYNGR2, SYT11, TPD52 | 1. EMT/ECM-remodeling mesenchymal program (+): CALD1 (EMT hallmark, actin/smooth-muscle cytoskeletal regulator), SPARC (EMT hallmark, matricellular ECM remodeling protein), HTRA1 (EMT hallmark, ECM-degrading serine protease), and GPC1 (EMT/hypoxia/glycolysis hallmark glypican implicated in growth-factor co-receptor signaling and invasive, stem-like tumor states) together mark a mesenchymal, ECM-remodeling-competent cell state that is associated with dependency on MED7.<br><br>2. FGF/growth-factor signaling linked to EMT (+): FGFR1, annotated to "Epithelial-Mesenchymal Transition during gastrulation" and multiple MAPK/PI3K signaling pathways, reinforces a mesenchymal, developmentally plastic transcriptional state that tracks with MED7 dependency.<br><br>3. Neuroectodermal/neural stem-like identity (+): NES (nestin, canonical neural progenitor intermediate filament), GPM6B (neuronal/glial membrane glycoprotein), S100B (astrocytic/neural crest marker), and SYT11 (neuronal vesicle-trafficking synaptotagmin) together indicate a neural stem/progenitor transcriptional identity that co-occurs with Yes-side organoids (consistent with the glioma/neural-stem marker-rich cell sentences, e.g., SOX2, PTPRZ1, NES, VIM).<br><br>4. Myogenic/mesenchymal differentiation marker (+): FHL1, a myogenesis-hallmark LIM-domain cytoskeletal protein, fits within the same broader mesenchymal/non-epithelial differentiation axis as the EMT genes above.<br><br>5. Epithelial adherens/tight-junction identity (-): CDH1 (E-cadherin, core adherens-junction protein), CLDN4 (claudin-4, tight junction), F11R (JAM-A, tight junction and integrin surface interactions), LSR (tricellular tight-junction component), and EPCAM (epithelial surface marker) together define a strongly epithelial, junctionally intact cell state that is incompatible with MED7 dependency.<br><br>6. Epithelial keratin/cornified-envelope and apoptotic-differentiation program (-): KRT8 and KRT18 (simple epithelial keratins forming the cornified envelope pathway) and PERP (p53-target, desmosomal/cornified-envelope component) mark a differentiated, keratinocyte/epithelial-type structural program associated with non-dependency.<br><br>7. Epithelial protease/growth-factor homeostasis (-): SPINT1 (HAI-1), a membrane-anchored serine protease inhibitor that regulates HGF/MET signaling at epithelial surfaces, reflects maintenance of epithelial tissue homeostasis opposing the mesenchymal/stem-like Yes phenotype.<br><br>8. Epithelial secretory/vesicular trafficking marker (-): TPD52, a Golgi-associated vesicle biogenesis protein overexpressed in luminal/secretory epithelial carcinomas, is consistent with retained epithelial secretory differentiation in non-dependent organoids. |
| Unseen | RFK | Metabolism | 0.3406 | 0.75 | 0.5333 | ALDH1A1, AZGP1, CAPG, PYGB, SERPINB6 | No coherent mechanism could be established. |

| C. CTRP/PRISM | | | | | | | | | | |
|---|---|---|---|---|---|---|---|---|---|---|
| **Split** | **Drug** | **Mechanism of Action** | **Target** | **Clinical Phase** | **Selectivity Class** | **Adjusted Yes Rate** | **Validation Discovery Balanced Accuracy** | **Test Balanced Accuracy** | **Predictive genes** | **Mechanism** |
| Seen | AZD8330 | MEK inhibitor | MAP3K1 | Phase 1 | Selective | 0.8735 | 0.8333 | 0.5385 | BLVRB, CD55, CDKN2C, CRIP2, FABP5, IER3, IFITM3, MYC, PDLIM7, PPIC, RPL22L1, SLC16A3, SORBS3, TNS3 | 1. ERK-pathway transcriptional output / oncogene addiction (+): MYC and IER3 are both classic downstream readouts of active RAS–RAF–MEK–ERK signaling. ERK phosphorylates MYC on Ser62, stabilizing it, so high baseline MYC marks cells that depend on continuous MAPK flux to maintain MYC-driven proliferation ("oncogenic shock" susceptibility upon MEK inhibition). IER3 is an immediate-early, NF-κB/MAPK-responsive gene (and shares the Hypoxia hallmark with the MAP3K1 target node), so its expression similarly reflects an actively signaling MAPK pathway. Both mark cells biologically poised to be killed by MEK inhibition, consistent with their (+) association with sensitivity.<br><br>2. Upstream RTK input into the RAS–MAPK cascade (+): PDLIM7 is annotated to the RET signaling pathway, a receptor tyrosine kinase that signals through RAS-MAPK. Its presence in the sensitive-cell signature is consistent with these cells having an active upstream RTK→RAS→MEK→ERK axis, making them more reliant on, and thus more sensitive to inhibition of, this pathway node.<br><br>3. MAPK-driven glycolytic/Warburg metabolism (+): SLC16A3 (MCT4) is a hallmark Glycolysis gene encoding a lactate exporter typical of highly proliferative, RAS/MAPK-activated tumor cells. Its association with sensitivity fits the broader biology that cells with strong MAPK-driven glycolytic reprogramming are more dependent on the pathway for growth and therefore more vulnerable to MEK inhibition.<br><br>4. Epithelial-junction identity (+): SORBS3 (vinexin) belongs to the Apical Junction hallmark and functions as a cytoskeletal adaptor at adherens junctions, marking a well-differentiated epithelial state. This fits literature showing that epithelial/differentiated carcinoma cells tend to be more sensitive to MEK inhibitors, whereas cells that have undergone EMT often acquire MAPK-independent survival programs.<br><br>5. MET-driven focal-adhesion bypass signaling (-): TNS3 is annotated to "MET interacts with TNS proteins," linking it to MET receptor tyrosine kinase signaling at focal adhesions. High TNS3 can mark cells with active MET-driven survival/motility signaling that can bypass MEK blockade, providing a plausible resistance mechanism, consistent with its (-) association.<br><br>6. Intact G1/S checkpoint control uncoupled from MAPK-driven cyclin D (-): CDKN2C (p18INK4C) is a hallmark G2-M/E2F and Reactome "Cyclin D associated events in G1"/senescence gene that restrains CDK4/6-cyclin D activity. Cells expressing high CDKN2C may be less reliant on MAPK-driven cyclin D output to drive proliferation (or are already biased toward growth arrest/senescence), making MEK inhibition less impactful and contributing to resistance, consistent with its (-) sign. |
| Seen | barasertib | Aurora kinase inhibitor | AURKA, AURKB | Phase 3 | Selective | 0.112 | 0.775 | 0.7045 | NIBAN2, S100A13 | 1. Mesenchymal/stromal identity marker associated with resistance (-): S100A13 is a calcium-binding S100 family protein that, unlike its canonical hallmark annotation (Coagulation/Complement), is well characterized in the cancer literature as a marker of mesenchymal, invasive, and angiogenic tumor phenotypes (it participates in non-classical secretion of FGF1/IL1α and is frequently upregulated in solid, EMT-high tumor lines). In this dataset the No (resistant) examples are exclusively solid-tumor, mesenchymal/epithelial-stromal lines (OVCAR-5, EFO-21, EC-GI-10, SK-MEL-2, A-172), which generally proliferate more slowly and have lower mitotic/Aurora-kinase dependency than the highly proliferative hematologic/leukemic Yes (sensitive) lines (NCO2, PF-382, MOLT-16, MOLM-6, MV4-11). S100A13's negative association with sensitivity is therefore plausibly explained as a surrogate marker for this mesenchymal/solid-tumor, lower-mitotic-index state that confers relative insensitivity to an Aurora kinase (AURKA/AURKB) inhibitor whose activity is tied to active mitotic entry/division rate rather than to coagulation or complement biology per se. |

| | | | | | | | | | | |
|---|---|---|---|---|---|---|---|---|---|---|
| Seen | homoharringtonine | protein synthesis inhibitor | RPL3 | Launched (oncology) | Selective | 0.6143 | 0.7083 | 0.6818 | CCDC88A, COL12A1, CRTAP, CSRP1, FN1, GNG10, IER3, INSIG1, KRT18, LCN2, NNMT, NPIPB5, NRP1, PLEC, PLSCR1, SDHAF3, STOM | 1. Hematologic/lymphoid-myeloid lineage and translation-linked metabolic identity (+): LCN2, PLSCR1, STOM, INSIG1, and SDHAF3 are all expressed at high and consistent levels across the Yes examples (lymphoma, leukemia, AML lines), which are B/T-lymphoid or myeloid in origin. LCN2 (neutrophil/iron-transport granule protein), PLSCR1 (interferon-responsive, immune/complement-linked phospholipid scramblase), and STOM (stomatin, originally characterized in erythroid/hematopoietic membranes, also tied to RHO-GTPase/neutrophil-degranulation pathways) are classic markers of hematopoietic/immune lineage identity rather than of solid-tumor epithelium or stroma. INSIG1, annotated to mTORC1 Signaling, links to the master regulatory axis controlling ribosome biogenesis and cap-dependent translation — the same axis targeted mechanistically by RPL3 inhibition — so cells with an active INSIG1/mTORC1 translational program may be more dependent on, and thus more vulnerable to disruption of, high-throughput ribosomal protein synthesis. SDHAF3 (mitochondrial TCA-cycle maturation factor) reflects the high oxidative/metabolic flux of rapidly dividing hematologic blasts that must sustain high translational output, consistent with increased sensitivity to a ribosome-targeting agent.<br><br>2. Epithelial/mesenchymal-ECM solid-tumor identity conferring resistance (-): COL12A1, CRTAP, FN1, NRP1, PLEC, NNMT, KRT18, and CSRP1 collectively mark the carcinoma/sarcoma-type solid-tumor lines that dominate the No (resistant) examples (e.g., 8505C, MKN7, LMSU, HT-1376, NCI-H2085), which show strong collagen/ECM/EMT and keratin-filament gene expression. COL12A1 and CRTAP are structural/collagen-modifying ECM genes (Assembly of collagen fibrils, Collagen biosynthesis), FN1 is a canonical EMT/fibronectin matrix gene, NRP1 is a mesenchymal/angiogenic (VEGF/Semaphorin) signaling receptor, PLEC is a cytoskeletal/hemidesmosome structural protein linking intermediate filaments to the ECM, NNMT is an established EMT-hallmark metabolic enzyme, CSRP1 is a cytoskeletal LIM-domain protein typical of mesenchymal/myofibroblast-like cells, and KRT18 is an epithelial keratin marking carcinoma identity. Together these genes reflect the non-hematologic, ECM-rich/epithelial solid-tumor transcriptional program that is intrinsically less translation-inhibitor–sensitive in this dataset, mirroring the lineage split seen directly in the representative cell sentences.<br><br>3. Stress-survival/anti-apoptotic signaling associated with resistance (-): IER3, annotated to Apoptosis, Hypoxia, Glycolysis, TNF-alpha/NF-kB, and p53 Pathway hallmarks, is an immediate-early stress-response gene that promotes cell survival under proteotoxic/hypoxic stress in solid-tumor contexts; its association with the No (resistant) phenotype is consistent with a stress-adapted, anti-apoptotic transcriptional state that could blunt sensitivity to a translation-inhibiting cytotoxic agent like homoharringtonine. |
| Unseen in SFT | TAK-733 | MEK inhibitor | MAP2K1 | Phase 1 | Selective | 0.5264 | 0.7708 | 0.6481 | BLVRA, ITGAV, KLF6, PEG10, RPL22L1, STAT6 | 1. Mesenchymal/EMT-driven intrinsic resistance (-): ITGAV encodes an integrin alpha-V subunit that is part of the EMT hallmark gene set and functions in ECM organization/integrin cell-surface interactions; it also shares the "Signal transduction by L1" Reactome pathway with the target MAP2K1, linking it directly to the signaling network MEK inhibitors act on. High ITGAV expression marks a mesenchymal, ECM-engaged cell state that is classically associated with reduced dependence on oncogenic MAPK output and with intrinsic resistance to MEK inhibitors (several resistant lines in the "No" set, e.g., NCI-H661, ESS-1, SNU-449, are mesenchymal/stromal-like). PEG10, an imprinted retrotransposon-derived gene repeatedly implicated in EMT and stemness programs (e.g., in hepatocellular, sarcomatoid, and other dedifferentiated carcinomas), fits the same mesenchymal/dedifferentiated axis seen enriched among the resistant examples (NCI-H661, BEN, ESS-1, OAW42, SNU-449), supporting a non-epithelial, MAPK-independent survival state that resists TAK-733.<br><br>2. Epithelial, MAPK-pathway-coupled identity favoring sensitivity (+): KLF6 is a zinc-finger transcription factor associated with epithelial differentiation and growth-arrest/tumor-suppressive programs that is transcriptionally responsive to MAPK pathway activity (feedback induction downstream of ERK signaling). Its positive association with response is consistent with the epithelial, carcinoma-type "Yes" lines (LS513, CL-34, HCC-56, BICR 56, SK-MEL-30) that retain strong epithelial/differentiated character and oncogenic MAPK dependence, a state in which MEK inhibition is expected to be most effective.<br><br>3. High translational/ribosomal output coupled to MAPK-driven proliferation (+): RPL22L1, a paralog ribosomal protein involved in ribosome biogenesis and translational control, marks cells with elevated protein-synthesis capacity typical of highly proliferative, growth-factor/MAPK-addicted tumor cells. Such oncogene-addicted, fast-cycling cells are generally more vulnerable to loss of MAPK output upon MEK inhibition, providing a plausible (if indirect) link between RPL22L1 upregulation and TAK-733 sensitivity. |

| | | | | | | | | | |
|---|---|---|---|---|---|---|---|---|---|
| Unseen | GSK461364 | PLK inhibitor | PLK1 | Phase 1 | Selective | 0.6365 | 0.7167 | 0.6449 | ABCB6, ADAMTS1, APOL1, ASNS, C3, CASP4, CBR1, CCPG1, CD70, CDCA7L, CDH2, CENPV, CNTN1, CSTA, CXCL1, CYTL1, DECR1, EDN1, FN1, FURIN, GPRC5A, GSTM1, HAPLN1, HLA-C, IGFBP4, ITGB3, JAG1, KLK6, LAMA5, LAPTM4B, LCP1, LDAF1, LMO4, MARCKS, MTLN, MYL9, NECTIN2, NMRAL1, P3H1, P4HA1, PI3, PIM1, PINK1, PLEK2, PRSS8, PTGFRN, RASSF8, SDC4, SEZ6L2, SGPP1, STOM, TFPI, TINAGL1, TUBB2B, VSIR | 1. Mitotic/spindle & cell-cycle machinery (+): TUBB2B is a tubulin isoform directly annotated to the same Reactome mitotic-spindle/kinetochore processes as PLK1 (EML4/NUDC spindle formation, NuMA recruitment, sister-chromatid resolution/separation, cilium assembly) — cells expressing active spindle/microtubule machinery are more dependent on PLK1-driven mitotic progression and thus more vulnerable to its inhibition. MARCKS shares the G2-M Checkpoint/Mitotic Spindle hallmarks with PLK1, placing it in the same cell-cycle transcriptional program. CENPV is a centromere/kinetochore protein directly tied to mitotic chromosome segregation, consistent with a highly mitotic, PLK1-dependent state. CDCA7L is a known Myc-induced cell-division-cycle-associated gene, a proliferation marker consistent with high mitotic throughput and PLK1-inhibitor sensitivity.<br><br>2. Glycolytic/hypoxic pro-proliferative metabolism (+): ASNS and P4HA1 both carry the mTORC1 Signaling hallmark, linking them to growth-factor/nutrient-driven proliferative signaling that supports rapid mitotic cycling and thus PLK1 dependency. P4HA1 additionally carries Hypoxia and Glycolysis hallmarks, consistent with a Warburg-type, fast-proliferating tumor metabolism associated with heightened sensitivity to mitotic poisons.<br><br>3. Mesenchymal/invasive EMT-associated signaling (+): CDH2, P3H1, and MYL9 all carry the Epithelial-Mesenchymal Transition hallmark, marking an invasive, cytoskeletally active state. MYL9 (actomyosin/apical junction) and LCP1 (actin-bundling L-plastin) both support actomyosin-based cytoskeletal contractility relevant to PLK1-regulated cytokinesis. FURIN activates matrix metalloproteinases/collagen-degrading and growth-factor-processing pathways, reinforcing an invasive, remodeling phenotype. EDN1 and CXCL1, both linked to NF-kB/inflammatory and EMT-associated signaling programs, and PLEK2 (KRAS Signaling Up) reflect an aggressive, mesenchymal signaling axis that co-occurs with the proliferative, PLK1-inhibitor-sensitive phenotype.<br><br>4. Notch pathway activation (+): JAG1 and CNTN1 both map to Notch receptor activation/signal transmission pathways (Activated NOTCH1/NOTCH2 transmission to nucleus), a pathway linked to stemness and proliferative drive that could increase reliance on mitotic kinases like PLK1.<br><br>5. Squamous lineage identity (+): CSTA, a cornified-envelope/squamous-differentiation gene, marks a squamous epithelial lineage (consistent with the squamous cell lines among the sensitive examples), a histology often reported as PLK1-inhibitor sensitive independent of terminal differentiation status.<br><br>6. Mitochondrial fatty-acid oxidation/quiescent metabolism (-): DECR1 (mitochondrial β-oxidation of unsaturated fatty acids, Oxidative Phosphorylation hallmark) and PINK1 (PINK1-PRKN mitophagy, mitochondrial quality control) both point to an OXPHOS-dependent, mitochondrially stable, less glycolytic/proliferative metabolic state that would be relatively less dependent on rapid PLK1-driven mitosis, consistent with resistance.<br><br>7. ECM/integrin-adhesion and matrisome identity (-): FN1, ITGB3, IGFBP4, and SDC4 all carry the EMT hallmark but function as structural ECM/integrin-adhesion components (fibronectin, integrin β3, IGF-binding protein, syndecan) rather than cytoskeletal remodeling enzymes; combined with HAPLN1, LAMA5, ADAMTS1 (ECM proteoglycan/laminin/matrix-protease network) and TINAGL1 (ECM-associated integrin/EGFR modulator), these genes mark an adhesive, matrix-anchored, integrin-FAK survival-signaling phenotype associated with slower cycling and resistance to mitotic poisons.<br><br>8. Epithelial junction/terminal-differentiation identity (-): NECTIN2 (adherens junction protein, Apical Junction hallmark), GPRC5A (retinoic-acid-responsive epithelial differentiation/tumor-suppressor gene), KLK6 (epithelial kallikrein differentiation marker), and PI3/PRSS8 (cornified envelope/epithelial barrier differentiation genes) together mark a differentiated, junctionally stable epithelial identity consistent with lower proliferative/mitotic turnover and reduced PLK1-inhibitor sensitivity.<br><br>9. Inflammatory/immune microenvironment signaling (-): C3 (complement activation), CASP4 (pyroptosis/inflammasome), CD70 (TNF-family immune ligand), HLA-C (MHC-I/interferon signaling), VSIR (immune checkpoint), and PIM1 (IL-2/STAT5, IL-6/JAK/STAT3, interferon-gamma-responsive survival kinase) together reflect an inflamed, immune-engaged, pro-survival signaling state that can substitute for or buffer against mitotic-kinase dependence, consistent with resistance to PLK1 inhibition. |

| | | | | | | | | | | |
|---|---|---|---|---|---|---|---|---|---|---|
| Unseen | poziotinib | EGFR inhibitor | EGFR, ERBB2, ERBB4 | Phase 2 | Selective | 0.2258 | 0.8333 | 0.7115 | CAPG, CD320, DHCR7, F11R, FUCA2, MYO1E, PLAU, POLD4, S100A9, SDC1, TACSTD2, TMEM54, TPM2, TSPAN1, WFDC2 | 1. Epithelial/carcinoma-lineage identity (+): F11R (JAM-A, a tight-junction/cell-cell adhesion protein restricted to epithelial sheets), TACSTD2 (Trop-2, a canonical epithelial surface marker overexpressed in HER-family-driven carcinomas such as bladder, lung and breast cancer), WFDC2 (HE4, a secreted epithelial glycoprotein used clinically as an epithelial/adenocarcinoma marker), TSPAN1 (an epithelial tetraspanin enriched in carcinomas of gastrointestinal/urothelial origin), and CAPG (an actin-capping protein frequently overexpressed in carcinoma cell lines and sharing the Allograft Rejection hallmark with EGFR) together mark a retained epithelial/carcinoma differentiation state. Since poziotinib's targets (EGFR, ERBB2, ERBB4) are archetypal epithelial receptor tyrosine kinases whose activity and dependency is largely restricted to epithelial-derived carcinomas, cell lines expressing a strong epithelial identity program are more likely to retain functional HER-family signaling and be drug-sensitive, consistent with their enrichment in the Yes examples (bladder/vulvar/breast/HNSCC lines such as RT-112, EFM-192A, PE/CA-PJ15, BICR31, BICR56).<br><br>2. Squamous/epithelial inflammatory marker (+): S100A9, a calcium-binding protein highly expressed in squamous and urothelial carcinomas (and seen abundantly across the Yes example cell sentences), supports the same epithelial/squamous lineage association that correlates with EGFR-family dependency in head-and-neck and bladder carcinoma lines, which are classic poziotinib-sensitive histologies.<br><br>3. Growth-factor-receptor co-receptor/proteoglycan signaling (+): SDC1 (syndecan-1) directly shares a Reactome pathway (RSV attachment and entry, in which syndecans and EGFR both participate as cell-surface receptors) and the Glycolysis hallmark with the EGFR target annotation. Syndecan-1 acts as a co-receptor that can potentiate receptor tyrosine kinase signaling at the cell surface, providing a direct mechanistic tie to ERBB-family receptor function and thus to drug sensitivity.<br><br>4. Downstream PI3K/AKT/mTOR–driven cholesterol biosynthesis (+): DHCR7, a terminal enzyme of cholesterol biosynthesis regulated by SREBP and annotated to the mTORC1 Signaling hallmark, links to the PI3K/AKT/mTOR Signaling hallmark shared by EGFR. Active EGFR/ERBB2/ERBB4 signaling drives PI3K-AKT-mTORC1 output, which in turn promotes SREBP-dependent lipogenic/cholesterogenic programs; high expression of this pathway component may mark cells with strong upstream RTK-PI3K-mTOR flux, consistent with HER-family dependency.<br><br>5. EGFR/ERBB2-driven invasive/motility program (+): PLAU (urokinase plasminogen activator), annotated to KRAS Signaling Up (a hallmark of RAS-MAPK pathway activity downstream of EGFR/ERBB2) and TNF-alpha/NF-kB signaling, is classically induced by EGFR-family signaling to promote extracellular matrix remodeling and invasion in carcinomas, fitting a RTK-driven transcriptional output associated with sensitivity.<br><br>6. Proliferation/DNA-replication machinery (+): POLD4, a subunit of DNA polymerase delta involved in replication and multiple DNA repair pathways, reflects a highly proliferative state typical of HER-family oncogene-addicted carcinoma lines, consistent with its association with drug sensitivity.<br><br>7. Mesenchymal/myogenic identity (-): TPM2, a tropomyosin isoform annotated to the EMT and Myogenesis hallmarks and muscle-contraction pathways, marks a non-epithelial, mesenchymal/myogenic cytoskeletal program. This fits the resistant (No) examples, which include melanoma (A2058, UACC-62) and sarcoma (A-673) lines lacking epithelial HER-family receptor dependency. |

**Supplementary Table 3. Number of perturbations and questions by study, set and perturbation group.** Each cell reports the number of perturbations, with the number of questions in parentheses. For each perturbation, one Yes and one No example from seen indications are assigned to the validation set, and the remaining examples are split into training (60%) and test (40%) sets. The training set is used in full for baseline classifiers. It is split into discovery training (1/3) and discovery validation (2/3) sets for discovery classifiers, and into SFT (50%) and RL (50%) sets for LLM post-training. Perturbations unseen in SFT or fully unseen are excluded from SFT training, and fully unseen perturbations are also excluded from RL training and validation. The test set also includes examples from the four held-out indications and from GDSC. All sets contain the same number of Yes and No examples for each perturbation.

| Split | Seen | | | | Unseen in SFT | | | | Unseen | | | | Total |
|---|---|---|---|---|---|---|---|---|---|---|---|---|---|
| **Data source** | **DepMap** | **DepMap NextGen** | **CTRP** | **GDSC** | **DepMap** | **DepMap NextGen** | **CTRP** | **GDSC** | **DepMap** | **DepMap NextGen** | **CTRP** | **GDSC** | |
| Training (baseline/oracle) | 47 (9,300) | 16 (648) | 3 (204) | - | 13 (1,968) | 5 (216) | 1 (72) | - | 14 (2,160) | 6 (252) | 2 (252) | - | 107 (15,072) |
| Training (discovery) | 47 (3,100) | 16 (216) | 3 (68) | - | 13 (656) | 5 (72) | 1 (24) | - | 14 (720) | 6 (84) | 2 (84) | - | 107 (5,024) |
| Validation (discovery) | 47 (6,200) | 16 (432) | 3 (136) | - | 13 (1,312) | 5 (144) | 1 (48) | - | 14 (1,440) | 6 (168) | 2 (168) | - | 107 (10,048) |
| Training (SFT) | 47 (4,650) | 16 (324) | 3 (102) | - | - | - | - | - | - | - | - | - | 66 (5,076) |
| Training (RL) | 47 (4,650) | 16 (324) | 3 (102) | - | 13 (984) | 5 (108) | 1 (36) | - | - | - | - | - | 85 (6,204) |
| Validation | 47 (94) | 16 (32) | 3 (6) | - | 13 (26) | 5 (10) | 1 (2) | - | - | - | - | - | 85 (170) |
| Test | 47 (6,992) | 16 (512) | 3 (158) | - | 13 (1,462) | 5 (156) | 1 (54) | - | 14 (1,616) | 6 (192) | 2 (190) | 4 (50) | 111 (11,382) |

**Supplementary Table 4. Prompts used for mechanism inference, completion generation and post-training.** Prompt templates (left) and examples for the ADSL knockout in DepMap (right) are shown for three steps of the pipeline. The mechanism inference prompt was used to generate mechanism reports with Claude Sonnet 5. The mechanism-enriched system prompt was used to generate teacher completions for SFT. The generic system prompt was used for SFT, RL and inference with all language models.

| Pipeline step | Prompt template | Example prompt |
| --- | --- | --- |
| Mechanism inference prompt | You are an expert in cancer functional genomics and pharmacology. You are given:<br>- A perturbation: either a gene (a genetic dependency being studied) or a drug (a treatment whose sensitivity is being studied) — specified below, along with its protein target and mechanism of action if it is a drug.<br>- The disease model this perturbation was profiled in: either cancer cell lines (2D), or patient-derived/cell-line-derived organoids (3D) — specified below. Every gene and example given is drawn from this one disease model only.<br>- The FULL list of genes a regularized classifier selected as predictive of whether a sample responds positively to the perturbation ("Yes" — dependent on it if a gene, sensitive to it if a drug) or not ("No"), each with a sign: (+1) associated with Yes, (-1) associated with No — along with each gene's own pathway/hallmark membership, from a genome-wide Reactome/MSigDB annotation resource, when available (not every gene has an entry). Use this as grounding for whether a gene's own documented pathway membership plausibly relates to the perturbation's own target/mechanism — a gene flagged as sharing a specific Reactome pathway with the target is stronger evidence of a real link than a gene with no such overlap. The perturbation's own target(s)' pathway/hallmark membership, from the same resource, is given separately for reference.<br>- A handful of representative Yes and No samples' actual cell sentences.<br><br>Go through the FULL predictive gene list and sort every gene into exactly one of two groups: (a) genes whose presence plausibly fits into a coherent mechanistic story, or (b) genes you cannot link to a coherent mechanism, which should be treated as unexplained statistical correlates. Do not silently drop genes, and do not force a link that isn't real. Do not introduce any gene that is not in the provided list. Ground everything in real biology you actually know; do not invent facts you cannot verify.<br><br>Organize the mechanism narrative as a numbered list of distinct mechanisms, each with a single, unambiguous direction: every mechanism paragraph must correspond to EITHER Yes OR No, never both. Start each paragraph with a short label ending in an explicit tag, e.g. "Epithelial-junction identity (-):" or "Focal-adhesion/cytoskeletal remodeling (+):", then list and explain only the genes from group (a) that support that one direction. If a single underlying biological axis has two opposite poles (e.g. epithelial vs. mesenchymal identity), write it as TWO separate mechanism paragraphs — one tagged (+) covering the Yes-side genes, one tagged (-) covering the No-side genes — rather than combining both directions into one paragraph.<br><br>Respond in EXACTLY this format, nothing else:<br>MECHANISM_CLARITY: <Clear, Partial, or None><br>MECHANISM: <A numbered list of mechanisms, each covering genes from group (a) only, each tagged (+) or (-), each corresponding to exactly one direction. Aim for completeness over brevity for the genes it does cover.><br>UNEXPLAINED_GENES: <A comma-separated list of every gene from group (b) — the ones you could not link to a coherent mechanism. Write "None" if every gene fit into the mechanism above.><br><br>**{header}**<br>Validation balanced accuracy of the predictive model: **{val_disco_ba:.3f}** (n_pos=**{n_pos}**, n_neg=**{n_neg}**)<br><br>Perturbation's own pathway/hallmark membership (from a genome-wide Reactome/MSigDB annotation resource):<br>**{target_block}**<br><br>FULL predictive gene list (sign indicates association with Yes(+) or No(-); pathway/hallmark membership from the same resource shown when available -- genes with no entry had no annotation; "shares ... with target" flags overlap with the perturbation's own pathway/hallmark membership above, listed first and never cut by the cap on how many specific pathways are shown) — {gene_count} genes total:<br>**{gene_block}**<br><br>Yes ({dependency or drug sensitivity}) examples:<br>**{representative_yes_cell_sentences}**<br><br>No ({not a dependency or drug resistance}) examples:<br>**{representative_no_cell_sentences}**<br><br>Sort every gene above into the mechanism narrative or the unexplained-genes list — every gene must appear in exactly one of the two. | You are an expert in cancer functional genomics and pharmacology. You are given:<br>- A perturbation: either a gene (a genetic dependency being studied) or a drug (a treatment whose sensitivity is being studied) — specified below, along with its protein target and mechanism of action if it is a drug.<br>- The disease model this perturbation was profiled in: either cancer cell lines (2D), or patient-derived/cell-line-derived organoids (3D) — specified below. Every gene and example given is drawn from this one disease model only.<br>- The FULL list of genes a regularized classifier selected as predictive of whether a sample responds positively to the perturbation ("Yes" — dependent on it if a gene, sensitive to it if a drug) or not ("No"), each with a sign: (+1) associated with Yes, (-1) associated with No — along with each gene's own pathway/hallmark membership, from a genome-wide Reactome/MSigDB annotation resource, when available (not every gene has an entry). Use this as grounding for whether a gene's own documented pathway membership plausibly relates to the perturbation's own target/mechanism — a gene flagged as sharing a specific Reactome pathway with the target is stronger evidence of a real link than a gene with no such overlap. The perturbation's own target(s)' pathway/hallmark membership, from the same resource, is given separately for reference.<br>- A handful of representative Yes and No samples' actual cell sentences.<br><br>Go through the FULL predictive gene list and sort every gene into exactly one of two groups: (a) genes whose presence plausibly fits into a coherent mechanistic story, or (b) genes you cannot link to a coherent mechanism, which should be treated as unexplained statistical correlates. Do not silently drop genes, and do not force a link that isn't real. Do not introduce any gene that is not in the provided list. Ground everything in real biology you actually know; do not invent facts you cannot verify.<br><br>Organize the mechanism narrative as a numbered list of distinct mechanisms, each with a single, unambiguous direction: every mechanism paragraph must correspond to EITHER Yes OR No, never both. Start each paragraph with a short label ending in an explicit tag, e.g. "Epithelial-junction identity (-):" or "Focal-adhesion/cytoskeletal remodeling (+):", then list and explain only the genes from group (a) that support that one direction. If a single underlying biological axis has two opposite poles (e.g. epithelial vs. mesenchymal identity), write it as TWO separate mechanism paragraphs — one tagged (+) covering the Yes-side genes, one tagged (-) covering the No-side genes — rather than combining both directions into one paragraph.<br><br>Respond in EXACTLY this format, nothing else:<br>MECHANISM_CLARITY: <Clear, Partial, or None><br>MECHANISM: <A numbered list of mechanisms, each covering genes from group (a) only, each tagged (+) or (-), each corresponding to exactly one direction. Aim for completeness over brevity for the genes it does cover.><br>UNEXPLAINED_GENES: <A comma-separated list of every gene from group (b) — the ones you could not link to a coherent mechanism. Write "None" if every gene fit into the mechanism above.><br><br>Target gene: ADSL (disease model: cell line (2D))<br>Validation balanced accuracy of the predictive model: 0.708 (n_pos=42, n_neg=42)<br><br>Perturbation's own pathway/hallmark membership (from a genome-wide Reactome/MSigDB annotation resource):<br>ADSL — hallmark: Fatty Acid Metabolism. top-level: Metabolism.<br>specific pathways: Purine ribonucleoside monophosphate biosynthesis.<br><br>FULL predictive gene list (sign indicates association with Yes(+) or No(-); pathway/hallmark membership from the same resource shown when available -- genes with no entry had no annotation; "shares ... with target" flags overlap with the perturbation's own pathway/hallmark membership above, listed first and never cut by the cap on how many specific pathways are shown) — 9 genes total:<br>ACSL4 (-) — hallmark: Fatty Acid Metabolism, Pperoxisome. top-level: Metabolism. specific pathways: Free fatty acids regulate insulin secretion; Synthesis of very long-chain fatty acyl-CoAs. [no shared Reactome pathway with target; shares hallmark with target: Fatty Acid Metabolism]<br>BASP1 (-) — hallmark: Epithelial Mesenchymal Transition. top-level: Signal Transduction. specific pathways: RHOF GTPase cycle. [no shared Reactome pathway with target; no shared hallmark with target]<br>CCDC80 (-): not annotated<br>COL12A1 (-) — hallmark: Epithelial Mesenchymal Transition. top-level: Extracellular matrix organization. specific pathways: Assembly of collagen fibrils and other multimeric structures; Collagen chain trimerization; Collagen degradation. [no shared Reactome pathway with target; no shared hallmark with target]<br>GJA1 (-) — hallmark: Epithelial Mesenchymal Transition, Estrogen Response Early, UV Response Dn. top-level: Disease, Signal Transduction, Vesicle-mediated transport. specific pathways: Formation of annular gap junctions; Microtubule-dependent trafficking of connexons from Golgi to the plasma membrane; RHOJ GTPase cycle; RHOQ GTPase cycle; SARS-CoV-2 targets PDZ proteins in cell-cell junction. [no shared Reactome pathway with target; no shared hallmark with target]<br>LOXL1 (-) — hallmark: Epithelial Mesenchymal Transition. top-level: Extracellular matrix organization. specific pathways: Crosslinking of collagen fibrils; Elastic fibre formation. [no shared Reactome pathway with target; no shared hallmark with target]<br>MMP2 (-) — hallmark: Apical Junction, Apoptosis, Coagulation, Epithelial Mesenchymal Transition. top-level: Developmental Biology, Extracellular matrix organization, Immune System, Signal Transduction. specific pathways: Activation of Matrix Metalloproteinases; Collagen degradation; EPH-ephrin mediated repulsion of cells; Extra-nuclear estrogen signaling; Interleukin-4 and Interleukin-13 signaling; MAPK family signaling cascades. [no shared Reactome pathway with target; no shared hallmark with target]<br>SERPINE1 (-) — hallmark: Coagulation, Complement, Epithelial Mesenchymal Transition, Hypoxia, Inflammatory Response, TGF-beta Signaling, TNF-alpha Signaling via NF-kB, UV Response Dn, Xenobiotic Metabolism. top-level: Circadian clock, Disease, Extracellular matrix organization, Gene expression (Transcription), Hemostasis, Signal Transduction. specific pathways: Circadian clock; Dissolution of Fibrin Clot; ECM proteoglycans; Generic Transcription Pathway; Response to elevated platelet cytosolic Ca2+; SARS-CoV-1 targets host intracellular signalling and regulatory pathways; Signaling by TGF-beta Receptor Complex. [no shared Reactome pathway with target; no shared hallmark with target]<br>TCEAL9 (-): not annotated<br><br>Yes (dependency) examples:<br>MKN74 (p=0.713): MT-ATP8 FTH1 ANXA2 FTL B2M IFITM3 KRT18 ... **[full cell sentence]**<br>MUTZ-8 (p=0.713): FTL SRGN B2M LYZ TMSB4X ... **[full cell sentence]**<br>... **[three more Yes examples]**<br><br>No (not a dependency) examples:<br>SKN (p=0.278): FN1 MT-ATP8 TMSB10 TMSB4X VIM ... **[full cell sentence]**<br>Mero-41 (p=0.278): TMSB4X MT-ATP8 FTH1 KRT7 ... **[full cell sentence]**<br>... **[three more No examples]**<br><br>Sort every gene above into the mechanism narrative or the unexplained-genes list — every gene must appear in exactly one of the two. |

| | | |
|---|---|---|
| Mechanism-enriched system prompt (generation of completions) | You are an expert cancer biology assistant. Answer the question with a detailed, scientifically rigorous Chain-of-Thought, and end your answer with the exact right answer letter.<br><br>The Cell sentence lists the top ~500 genes by expression in this sample, drawn from a broader panel of variable genes — not the full transcriptome.<br><br>Recall what you know about the target's biology and how it tends to track with a sample's expression state: **{mechanism_text}**<br><br>Write your reasoning entirely in your own voice, as knowledge and inference you are applying yourself, not as something you were told:<br>- Never write phrases like "the mechanism states," "prior analysis has identified," "as provided/given," or anything else that frames the paragraph above as an external source. Do not reference it as a document, analysis, or instruction at all.<br>- State each point as your own reasoning grounded in the target's biology (e.g. "the target's role in X pathway means samples relying on Y would plausibly show..." rather than "The mechanism states that...").<br>- Reason exactly as if you derived this picture yourself from the target's known pathway and cancer-hallmark annotations, the same way you would for any target you're asked about.<br><br>Begin your reasoning directly with the target and this sample's lineage, then immediately list the specific biological mechanisms relevant to the target along with their marker genes -- before checking which are present in the Cell sentence. Do not open with any commentary about your approach to the task or how you will present your reasoning.<br><br>Never write self-referential commentary about complying with these instructions (e.g. "I must present this as my own," "we should internalize this," "using the provided knowledge") -- reason directly as if this were your own prior knowledge from the start.<br><br>After your reasoning, begin your final answer with one short introductory sentence that opens with "The following biological mechanisms are relevant to this question for this sample," followed by a brief clause naming this sample's lineage/tissue of origin.<br><br>Then structure the rest of your reasoning as one short paragraph per biological mechanism you rely on, each starting with a ### header naming that mechanism, followed by (+) if it points toward a Yes answer or (-) if it points toward a No answer -- e.g. "### <mechanism>-driven epithelial identity program (+)". Only include a mechanism if at least one of its marker genes is actually present in the Cell sentence -- skip mechanisms with no supporting genes present rather than padding. Within each paragraph, name the specific genes from the Cell sentence that support that mechanism as you reason about them, rather than listing them separately afterward.<br><br>End with a paragraph under a "### Conclusion" header that synthesizes across the mechanisms above, followed by the exact right answer letter on its own line. Do not invent specific scores, sample IDs, or citations you cannot verify — you do not have access to DepMap, GDSC, PRISM, or any functional genomics dataset for this exact target/sample pair. | You are an expert cancer biology assistant. Answer the question with a detailed, scientifically rigorous Chain-of-Thought, and end your answer with the exact right answer letter.<br><br>The Cell sentence lists the top ~500 genes by expression in this sample, drawn from a broader panel of variable genes — not the full transcriptome.<br><br>Recall what you know about the target's biology and how it tends to track with a sample's expression state:<br><br>1. Mesenchymal/EMT and ECM-remodeling identity marking resistance (-): BASP1, COL12A1, GJA1, LOXL1, MMP2, SERPINE1, and CCDC80 are all markers of a mesenchymal, stromal/fibroblast-like transcriptional state (collagen fibril assembly and crosslinking, elastic fiber formation, gap-junction/connexon trafficking, matrix metalloproteinase-mediated collagen degradation, PAI-1/TGF-β-driven ECM program, and the matricellular/ECM-associated secreted protein CCDC80). Consistent with this, the "No" example cell sentences (SKN, Mero-41, MCC14/2, DL-221, RPE1-ss48) are dominated by COL1A1/COL1A2/COL3A1/COL6A1-3/FN1/VIM/SPARC/ACTA2-type fibroblast/mesenchymal signatures, while the "Yes" examples (MKN74, HCC-56, KE-39, etc.) are strongly epithelial/carcinoma-like (KRT8/18/19, EPCAM, CDH1, CLDN family). Proliferative, epithelial-derived tumor cells with high nucleotide biosynthetic flux are more likely to depend on the purine-synthesis enzyme ADSL, whereas quiescent, ECM-remodeling mesenchymal/stromal-like cells are less reliant on this pathway, explaining why high expression of these EMT/ECM genes predicts "No" (non-dependency).<br><br>2. Metabolic shift toward lipid handling instead of nucleotide biosynthesis (-): ACSL4 shares the Fatty Acid Metabolism hallmark with ADSL itself. Its association with "No" fits a model in which mesenchymal/stromal-like cells (which also show the EMT markers above) are metabolically rewired toward fatty-acyl-CoA/lipid utilization rather than toward the purine-ribonucleotide biosynthetic flux that makes epithelial/proliferative cells dependent on ADSL; elevated fatty-acid-metabolism gene expression thus co-marks a cell state with reduced reliance on the ADSL-dependent purine pathway.<br><br>Write your reasoning entirely in your own voice, as knowledge and inference you are applying yourself, not as something you were told:<br>- Never write phrases like "the mechanism states," "prior analysis has identified," "as provided/given," or anything else that frames the paragraph above as an external source. Do not reference it as a document, analysis, or instruction at all.<br>- State each point as your own reasoning grounded in the target's biology (e.g. "the target's role in X pathway means samples relying on Y would plausibly show..." rather than "The mechanism states that...").<br>- Reason exactly as if you derived this picture yourself from the target's known pathway and cancer-hallmark annotations, the same way you would for any target you're asked about.<br><br>Begin your reasoning directly with the target and this sample's lineage, then immediately list the specific biological mechanisms relevant to the target along with their marker genes -- before checking which are present in the Cell sentence. Do not open with any commentary about your approach to the task or how you will present your reasoning.<br><br>Never write self-referential commentary about complying with these instructions (e.g. "I must present this as my own," "we should internalize this," "using the provided knowledge") -- reason directly as if this were your own prior knowledge from the start.<br><br>After your reasoning, begin your final answer with one short introductory sentence that opens with "The following biological mechanisms are relevant to this question for this sample," followed by a brief clause naming this sample's lineage/tissue of origin.<br><br>Then structure the rest of your reasoning as one short paragraph per biological mechanism you rely on, each starting with a ### header naming that mechanism, followed by (+) if it points toward a Yes answer or (-) if it points toward a No answer -- e.g. "### <mechanism>-driven epithelial identity program (+)". Only include a mechanism if at least one of its marker genes is actually present in the Cell sentence -- skip mechanisms with no supporting genes present rather than padding. Within each paragraph, name the specific genes from the Cell sentence that support that mechanism as you reason about them, rather than listing them separately afterward.<br><br>End with a paragraph under a "### Conclusion" header that synthesizes across the mechanisms above, followed by the exact right answer letter on its own line. Do not invent specific scores, sample IDs, or citations you cannot verify — you do not have access to DepMap, GDSC, PRISM, or any functional genomics dataset for this exact target/sample pair. |
| Generic system prompt (SFT, RLVR, inference) | You are an expert cancer biology assistant. Answer the question with a detailed, scientifically rigorous Chain-of-Thought, and end your answer with the exact right answer letter.<br><br>The Cell sentence lists the top ~500 genes by expression in this sample, drawn from a broader panel of variable genes — not the full transcriptome.<br><br>Before looking at the Cell sentence, recall what you genuinely know about the target's biology -- its molecular function, the pathway(s) it participates in, and the cancer hallmarks it contributes to -- and use that knowledge to reason out which mechanisms would plausibly make a sample answer Yes to this question, and which would make it answer No. Only then turn to the Cell sentence to check which of those mechanisms have marker-gene support here.<br><br>Begin your reasoning directly with the target and this sample's lineage, then immediately list the specific biological mechanisms relevant to the target along with their marker genes -- before checking which are present in the Cell sentence. Do not open with any commentary about your approach to the task or how you will present your reasoning.<br><br>Write your final answer in this shape (paraphrase freely -- the structure matters, not the exact wording):<br><br>1. One short sentence introducing that these are the mechanisms relevant to this question for this sample, naming its lineage/tissue.<br>2. One short paragraph per mechanism, each starting with "### <mechanism name> (+)" or "### <mechanism name> (-)" -- (+) if it points toward a Yes answer, (-) if it points toward a No answer -- naming the specific genes from the Cell sentence that support it. Only include a mechanism if at least one of its marker genes is actually present in the Cell sentence -- skip mechanisms with no supporting genes present rather than padding.<br>3. A 1-2 sentence "### Conclusion" paragraph synthesizing across the mechanisms.<br>4. The exact right answer letter alone on the final line.<br><br>Write this final-answer section once, in order, and move directly to the next part -- do not go back to re-check, restate, or rewrite any of it. Do not invent specific scores, sample IDs, or citations you cannot verify — you do not have access to DepMap, GDSC, PRISM, or any functional genomics dataset for this exact target/sample pair. | *Same as the template.* |

**Supplementary Table 5. Rejection sampling statistics.** (A) Statistics are reported for teacher completions generated with the generic system prompt. (B) Statistics are reported for teacher completions generated with the mechanism-enriched system prompt. For each filter, the table reports the number and percentage of completions or questions that failed it, overall and by ground-truth label. Completion-level percentages are relative to the number of completions in each class, and question-level percentages to the number of questions in each class. A question is dropped if none of its four completions passes all filters. Questions failing several filters are counted once for each filter, so counts across filters can sum to more than the number of dropped questions.

| **A. Generic system prompt** | | | | |
|---|---|---|---|---|
| | **Filter** | **N failed** | **N failed (Yes)** | **N failed (No)** |
| **Completion-level filters** | Format (think block) | 0 (0.00%) | 0 (0.00%) | 0 (0.00%) |
| | Content (think block) | 0 (0.00%) | 0 (0.00%) | 0 (0.00%) |
| | Correct answer extraction | 8,163 (44.67%) | 4,863 (53.14%) | 3,300 (36.18%) |
| | No label recall in think block | 8 (0.04%) | 5 (0.05%) | 3 (0.03%) |
| **Question-level filters** | Answer self-consistency | 1,839 (40.26%) | 1,051 (45.94%) | 788 (34.56%) |
| | Entity balance (≥1 Yes + ≥1 No per entity) | 0 (0.00%) | 0 (0.00%) | 0 (0.00%) |
| | All filters combined (full pipeline) | **2,765 (60.53%)** | 1,483 (64.82%) | 1,282 (56.23%) |
| **B. Mechanism-enriched system prompt** | | | | |
| | **Filter** | **N failed** | **N failed (Yes)** | **N failed (No)** |
| **Completion-level filters** | Format (think block) | 0 (0.00%) | 0 (0.00%) | 0 (0.00%) |
| | Content (think block) | 0 (0.00%) | 0 (0.00%) | 0 (0.00%) |
| | Correct answer extraction | 6,521 (35.69%) | 2,388 (26.09%) | 4,133 (45.32%) |
| | No label recall in think block | 6 (0.03%) | 1 (0.01%) | 5 (0.05%) |
| **Question-level filters** | Answer self-consistency | 1,107 (24.23%) | 483 (21.11%) | 624 (27.37%) |
| | Entity balance (≥1 Yes + ≥1 No per entity) | 0 (0.00%) | 0 (0.00%) | 0 (0.00%) |
| | All filters combined (full pipeline) | **1,824 (39.93%)** | 648 (28.32%) | 1,176 (51.58%) |

**Supplementary Table 6. Results by perturbation.** (A) Balanced accuracy and relative accuracy with cited genes are reported for all questions, and separately for Yes and No questions. (B) The same metrics are reported for disease models from seen and unseen (held-out) indications. (C) The same metrics are reported for each study. Values are means across perturbations, with one standard error in parentheses. The standard error quantifies the variability across disease models within each perturbation, combined over perturbations as √(Σ□ SE□²)/P with the set of perturbations held fixed. Relative accuracy excludes perturbations whose full-vocabulary classifier performs at or below chance, for which the ratio is undefined (5 of 66 Seen, 1 of 19 Unseen in SFT, 0 of 22 Fully unseen).

**A. All questions and stratified by Yes/No**

| | | | All questions | | Yes questions | | No questions | |
|---|---|---|---|---|---|---|---|---|
| Perturbation split | Model category | Model | Accuracy | Relative accuracy | Accuracy | Relative accuracy | Accuracy | Relative accuracy |
| Seen | Classical ML | Entity ID baseline | 56.81% (± 0.76%) | - | 57.81% (± 1.06%) | - | 55.82% (± 1.09%) | - |
| | | Lineage baseline | 67.38% (± 0.66%) | - | 63.52% (± 0.98%) | - | 71.24% (± 0.88%) | - |
| | | Expression baseline | 70.36% (± 0.71%) | - | 70.32% (± 1.02%) | - | 70.41% (± 0.98%) | - |
| | | Discovery model | 68.71% (± 0.71%) | - | 67.89% (± 1.01%) | - | 69.53% (± 0.99%) | - |
| | Teacher LLM (32B) | Generic | 54.26% (± 0.38%) | 53.31% (± 0.30%) | 42.95% (± 0.55%) | 53.87% (± 0.41%) | 65.58% (± 0.52%) | 52.76% (± 0.44%) |
| | | Mechanism-enriched | 62.91% (± 0.49%) | 81.36% (± 0.21%) | 68.74% (± 0.71%) | 82.36% (± 0.28%) | 57.09% (± 0.68%) | 80.37% (± 0.32%) |
| | Student LLM (4B) | Base | 51.07% (± 0.41%) | 59.62% (± 0.31%) | 56.14% (± 0.58%) | 60.92% (± 0.43%) | 45.99% (± 0.58%) | 58.32% (± 0.44%) |
| | | Post-SFT | 60.07% (± 0.44%) | 80.14% (± 0.19%) | 68.86% (± 0.60%) | 80.48% (± 0.28%) | 51.29% (± 0.63%) | 79.81% (± 0.27%) |
| | | Post-SFT+RL | 67.17% (± 0.55%) | 86.27% (± 0.17%) | 58.67% (± 0.85%) | 86.98% (± 0.23%) | 75.67% (± 0.69%) | 85.56% (± 0.24%) |
| Unseen in SFT | Classical ML | Entity ID baseline | 53.77% (± 1.52%) | - | 53.48% (± 2.16%) | - | 54.07% (± 2.15%) | - |
| | | Lineage baseline | 68.35% (± 1.24%) | - | 66.66% (± 2.00%) | - | 70.04% (± 1.48%) | - |
| | | Expression baseline | 73.45% (± 1.28%) | - | 74.73% (± 1.90%) | - | 72.17% (± 1.72%) | - |
| | | Discovery model | 72.24% (± 1.32%) | - | 75.38% (± 1.91%) | - | 69.10% (± 1.82%) | - |
| | Student LLM (4B) | Base | 53.69% (± 0.85%) | 60.72% (± 0.55%) | 53.81% (± 1.19%) | 61.61% (± 0.77%) | 53.57% (± 1.21%) | 59.84% (± 0.76%) |
| | | Post-SFT | 52.57% (± 0.88%) | 74.97% (± 0.40%) | 59.74% (± 1.21%) | 74.82% (± 0.57%) | 45.40% (± 1.28%) | 75.11% (± 0.53%) |
| | | Post-SFT+RL | 68.69% (± 1.10%) | 84.87% (± 0.30%) | 58.16% (± 1.72%) | 84.55% (± 0.44%) | 79.22% (± 1.38%) | 85.20% (± 0.39%) |
| Fully unseen | Classical ML | Entity ID baseline | 58.17% (± 1.36%) | - | 65.10% (± 1.86%) | - | 51.25% (± 1.99%) | - |
| | | Lineage oracle | 65.35% (± 1.16%) | - | 65.03% (± 1.68%) | - | 65.66% (± 1.59%) | - |
| | | Expression oracle | 72.96% (± 1.25%) | - | 70.13% (± 1.83%) | - | 75.80% (± 1.70%) | - |
| | | Discovery oracle | 72.53% (± 1.20%) | - | 69.45% (± 1.79%) | - | 75.62% (± 1.61%) | - |
| | Student LLM (4B) | Base | 51.11% (± 0.72%) | 57.38% (± 0.55%) | 60.04% (± 0.95%) | 56.16% (± 0.77%) | 42.18% (± 1.08%) | 58.61% (± 0.78%) |
| | | Post-SFT | 55.04% (± 0.69%) | 70.71% (± 0.33%) | 67.06% (± 1.01%) | 71.32% (± 0.44%) | 43.01% (± 0.95%) | 70.09% (± 0.50%) |
| | | Post-SFT+RL | 55.66% (± 0.90%) | 76.91% (± 0.30%) | 46.30% (± 1.31%) | 77.03% (± 0.42%) | 65.02% (± 1.23%) | 76.79% (± 0.42%) |

**B. Stratified by seen/unseen indication**

| | | | Seen indications | | Unseen indications | |
|---|---|---|---|---|---|---|
| Perturbation split | Model category | Model | Accuracy | Relative accuracy | Accuracy | Relative accuracy |
| Seen | Classical ML | Entity ID baseline | 57.83% (± 0.82%) | - | 50.00% (± 0.00%) | - |
| | | Lineage baseline | 69.54% (± 0.72%) | - | 50.00% (± 0.00%) | - |
| | | Expression baseline | 70.89% (± 0.76%) | - | 65.21% (± 1.88%) | - |
| | | Discovery model | 69.17% (± 0.76%) | - | 65.07% (± 1.86%) | - |
| | Teacher LLM (32B) | Generic | 54.12% (± 0.40%) | 53.33% (± 0.33%) | 54.46% (± 0.97%) | 53.38% (± 0.85%) |
| | | Mechanism-enriched | 63.78% (± 0.53%) | 81.41% (± 0.23%) | 56.13% (± 0.95%) | 80.59% (± 0.55%) |
| | Student LLM (4B) | Base | 51.17% (± 0.44%) | 59.73% (± 0.34%) | 50.68% (± 1.03%) | 59.11% (± 1.09%) |
| | | Post-SFT | 60.65% (± 0.47%) | 80.06% (± 0.21%) | 55.04% (± 1.21%) | 80.10% (± 0.57%) |
| | | Post-SFT+RL | 67.92% (± 0.59%) | 86.26% (± 0.19%) | 61.76% (± 1.22%) | 85.52% (± 0.60%) |

| | | | | | | |
|---|---|---|---|---|---|---|
| Unseen in SFT | Classical ML | Entity ID baseline | 54.02% (± 1.61%) | - | 50.00% (± 0.00%) | - |
| | | Lineage baseline | 70.52% (± 1.31%) | - | 50.00% (± 0.00%) | - |
| | | Expression baseline | 74.47% (± 1.33%) | - | 57.63% (± 4.57%) | - |
| | | Discovery model | 72.66% (± 1.39%) | - | 66.01% (± 4.26%) | - |
| | Student LLM (4B) | Base | 53.80% (± 0.90%) | 60.76% (± 0.58%) | 51.29% (± 2.01%) | 59.66% (± 1.77%) |
| | | Post-SFT | 53.06% (± 0.94%) | 74.97% (± 0.42%) | 49.43% (± 2.46%) | 75.20% (± 1.18%) |
| | | Post-SFT+RL | 69.62% (± 1.15%) | 84.98% (± 0.32%) | 57.70% (± 2.54%) | 83.62% (± 0.71%) |
| Fully unseen | Classical ML | Entity ID baseline | 59.03% (± 1.45%) | - | 50.00% (± 0.00%) | - |
| | | Lineage oracle | 66.86% (± 1.26%) | - | 50.00% (± 0.00%) | - |
| | | Expression oracle | 73.74% (± 1.32%) | - | 66.11% (± 2.94%) | - |
| | | Discovery oracle | 73.38% (± 1.27%) | - | 64.11% (± 3.38%) | - |
| | Student LLM (4B) | Base | 50.69% (± 0.75%) | 57.30% (± 0.59%) | 52.41% (± 2.36%) | 57.62% (± 1.79%) |
| | | Post-SFT | 55.65% (± 0.74%) | 70.87% (± 0.37%) | 50.60% (± 2.35%) | 68.95% (± 1.29%) |
| | | Post-SFT+RL | 56.05% (± 0.97%) | 77.02% (± 0.32%) | 51.15% (± 2.30%) | 75.39% (± 0.65%) |

**C. Stratified by study**

| | | | DepMap | | DepMap NextGen | | CTRP/PRISM | |
|---|---|---|---|---|---|---|---|---|
| Perturbation split | Model category | Model | Accuracy | Relative accuracy | Accuracy | Relative accuracy | Accuracy | Relative accuracy |
| Seen | Classical ML | Entity ID baseline | 54.95% (± 0.73%) | - | 60.50% (± 2.15%) | - | 66.35% (± 4.32%) | - |
| | | Lineage baseline | 67.92% (± 0.61%) | - | 65.96% (± 1.91%) | - | 66.49% (± 4.02%) | - |
| | | Expression baseline | 73.97% (± 0.63%) | - | 59.99% (± 2.13%) | - | 69.09% (± 4.16%) | - |
| | | Discovery model | 72.25% (± 0.63%) | - | 59.16% (± 2.10%) | - | 64.16% (± 4.40%) | - |
| | Teacher LLM (32B) | Generic | 56.33% (± 0.38%) | 54.30% (± 0.23%) | 48.96% (± 1.03%) | 52.93% (± 1.24%) | 50.17% (± 1.73%) | 39.21% (± 2.15%) |
| | | Mechanism-enriched | 64.27% (± 0.49%) | 82.65% (± 0.15%) | 59.22% (± 1.33%) | 76.82% (± 0.90%) | 61.40% (± 2.84%) | 77.90% (± 1.50%) |
| | Student LLM (4B) | Base | 51.67% (± 0.38%) | 59.10% (± 0.27%) | 48.91% (± 1.17%) | 65.79% (± 1.15%) | 53.06% (± 2.53%) | 45.25% (± 2.24%) |
| | | Post-SFT | 61.76% (± 0.44%) | 80.85% (± 0.16%) | 55.05% (± 1.14%) | 81.00% (± 0.75%) | 60.39% (± 2.58%) | 65.97% (± 1.37%) |
| | | Post-SFT+RL | 70.05% (± 0.55%) | 86.35% (± 0.14%) | 60.13% (± 1.51%) | 89.88% (± 0.59%) | 59.64% (± 2.54%) | 71.86% (± 1.61%) |
| Unseen in SFT | Classical ML | Entity ID baseline | 52.76% (± 1.49%) | - | 54.93% (± 4.09%) | - | 61.11% (± 6.72%) | - |
| | | Lineage baseline | 67.63% (± 1.18%) | - | 70.55% (± 3.38%) | - | 66.67% (± 6.01%) | - |
| | | Expression baseline | 74.89% (± 1.25%) | - | 67.71% (± 3.48%) | - | 83.33% (± 5.16%) | - |
| | | Discovery model | 72.92% (± 1.25%) | - | 71.96% (± 3.60%) | - | 64.81% (± 6.37%) | - |
| | Student LLM (4B) | Base | 54.82% (± 0.80%) | 60.16% (± 0.55%) | 49.99% (± 2.32%) | 73.86% (± 1.66%) | 57.41% (± 4.06%) | 15.54% (± 1.62%) |
| | | Post-SFT | 55.95% (± 0.92%) | 73.57% (± 0.42%) | 43.01% (± 2.22%) | 86.78% (± 1.10%) | 56.48% (± 3.64%) | 45.94% (± 1.55%) |
| | | Post-SFT+RL | 69.86% (± 1.11%) | 86.24% (± 0.34%) | 68.55% (± 2.88%) | 95.82% (± 0.65%) | 54.17% (± 4.97%) | 23.36% (± 1.49%) |
| Fully unseen | Classical ML | Entity ID baseline | 60.29% (± 1.33%) | - | 54.75% (± 3.69%) | - | 53.65% (± 3.93%) | - |
| | | Lineage oracle | 66.06% (± 1.18%) | - | 65.54% (± 3.06%) | - | 59.77% (± 3.16%) | - |
| | | Expression oracle | 76.39% (± 1.15%) | - | 66.31% (± 3.49%) | - | 68.91% (± 3.78%) | - |
| | | Discovery oracle | 74.31% (± 1.14%) | - | 69.96% (± 3.29%) | - | 67.82% (± 3.77%) | - |
| | Student LLM (4B) | Base | 51.17% (± 0.64%) | 50.56% (± 0.49%) | 49.93% (± 2.07%) | 69.54% (± 1.62%) | 54.23% (± 1.92%) | 68.66% (± 1.30%) |
| | | Post-SFT | 55.26% (± 0.71%) | 64.44% (± 0.30%) | 53.02% (± 1.75%) | 82.46% (± 0.96%) | 59.51% (± 2.47%) | 79.35% (± 0.79%) |
| | | Post-SFT+RL | 54.91% (± 0.95%) | 71.49% (± 0.25%) | 53.98% (± 2.20%) | 87.86% (± 0.89%) | 65.97% (± 3.15%) | 82.02% (± 0.74%) |

**Supplementary Table 7. Example completions of the student LLM at each post-training stage.** Each row is a test question, with one completion from each of the base, post-SFT and post-SFT+RL models, including the reasoning trace and final answer. For each perturbation group, four questions were selected, one for each combination of true answer (Yes or No) and post-SFT+RL outcome (correct or incorrect). The post-SFT+RL outcome was considered correct if at least three of its four completions were correct, and incorrect if at most one was. Questions for which any model had two Yes and two No answers were excluded. Questions were then drawn at random with a fixed seed, covering distinct perturbations, both gene knockouts and drugs, and at least two studies. For each model, the completion shown gives its majority answer and has the length closest to the median completion length of that model. The table also reports each model's majority answer, its number of correct completions out of four, and its balanced accuracy on the same perturbation across all test questions. As successes and failures were selected in equal numbers, these examples do not reflect how often the model is correct.

| | | | | | | | | | Base model | | | | | Post-SFT model | | | | | Post-SFT+RL model | | | | |
|---|---|---|---|---|---|---|---|---|---|---|---|---|---|---|---|---|---|---|---|---|---|---|---|
| **Perturbation split** | **True answer** | **Post-SFT+RL outcome** | **Study** | **Perturbation** | **Perturbation type** | **Disease model** | **Indication** | **Question** | **Majority answer** | **Correct completions (out of 4)** | **Balanced accuracy on perturbation (%)** | **Reasoning trace** | **Answer** | **Majority answer** | **Correct completions (out of 4)** | **Balanced accuracy on perturbation (%)** | **Reasoning trace** | **Answer** | **Majority answer** | **Correct completions (out of 4)** | **Balanced accuracy on perturbation (%)** | **Reasoning trace** | **Answer** |
| Seen | Yes | Correct | DepMap | ELMO2 | Gene knockout | IA-LM | Lung | Is ELMO2 a dependency in the Lung cancer cell line IA-LM? Cancer hallmarks of the target: not annotated. Reactome pathways of the target: Disease, Immune System, Signal Transduction. Cell sentence: MT-ATP8 MT-ND6 LDHB TMSB10 S100A6 LGALS1 ANXA2 S100A10 UBB VIM ASPH FTL MT2A LOX TMSB4X MIF CD63 CD59 CD9 B2M TGFBI CD151 S100A11 ARHGDIB FTH1 IFITM3 CTNNA1 FLNA CD44 YBX3 STC2 EMP1 ENO2 CTSB APP HMGA1 SPARC GSTP1 PLAT NAMPT APLP2 C19orf33 KRT8 PLS3 ERRFI1 TAGLN2 EMP3 FN1 TUBB6 LMNA ITGA3 SLC2A1 FXYD5 COL1A1 ITGB1 CALU PLAU ANXA5 CD81 CCND1 SLC16A3 DUSP6 TNFRSF1A QSOX1 LAMB1 S100A16 CAV1 CAPN2 PLOD2 CYBA LTBR MYH9 LY6K ESM1 LGALS3BP MT1E GLRX ANXA1 FKBP10 CNN3 ACTN1 KRT18 CFL2 PTK2 DSTN CTTN WLS XAGE1B SERPINH1 DST SHC1 PAM FHL1 MYOF RCN1 MSN XAGE1A DCBLD2 TXNIP HIF1A CAVIN1 KRT7 PTMS BNIP3 CCN1 GABARAPL1 PLEC CDKN2A SMURF2 HMGB2 PMAIP1 P4HA1 PXN SPINT2 NT5E CT45A1 BEX3 BASP1 CT45A10 CT45A5 KRT19 SDCBP VEGFA PLP2 GPRC5A GPX1 TNFRSF12A SH3BGRL3 H2BC12 RHOC IFITM2 AXL ITM2B CAPG LY6E QPRT NDRG1 LPCAT1 TPM4 AHNAK TXNRD1 CTSD SLC2A3 MMP14 MCM4 SAT1 DBN1 TMEM156 ITGB5 PRSS23 BST2 H2AJ GSN PLAUR IGFBP4 GSTO1 PFN2 PPDPF EMC10 SPOCK1 UCHL1 MVP PEA15 GOLGA8A PRNP RGS10 TM4SF1 EPS8 RCN3 MFGE8 MZT2B ARPC1B OCIAD2 MBOAT2 TIMP2 RTL8C PFKP UBE2C NPC2 MAGED2 PTK7 LOXL2 FGFR1 NRP1 JUN MDK PPFIBP1 SYNGR2 CD55 GALNT10 CAVIN3 TFPI CRTAP SQSTM1 KLHL5 ELOVL5 YAP1 NECTIN2 PHLDA1 DKK3 PON2 CAST RRM2 S100A13 EPHA2 PGM1 SCD MYC CT45A3 CLDN12 PFKM SELENOW NIBAN2 GALNT2 SDC2 SYNE1 STAT6 ZFP36L1 AK4 MTHFD2 NKX2-1 TPD52 VCL WWTR1 AKR1B1 EIF1AY PTPRF ANKRD1 LAMC1 SEMA4B AGAP3 MXRA7 TSPAN4 TSC22D1 ALDH7A1 ECI2 PDCD4 ITGA6 EFEMP2 PLIN2 NFKBIA RAB34 ADAM9 FLNC ASAH1 H1-0 P3H1 ETFB ALDOC TUBA1A COL6A2 CCDC85B TPM1 DMKN NME4 PDLIM7 TYMS VAT1 FAM3C TEAD4 TCEAL9 CAVIN2 GNGT2 GNG12 PCLAF KRTAP2-3 PLIN3 GAS6 FLNB IFITM1 FABP5 CAPRIN2 PPP1R15A TGM2 HBEGF TIMP1 FOSL1 ODC1 CACNA2D4 TMEM45A KCNMA1 CTSA PIEZO1 POLD4 LIMA1 TRIO ANTXR2 SPART LMO7 TCEAL4 LAMB2 SMN2 PLOD1 HMGA2 AP1G2 GCLC ITM2C PYCR1 NEK6 RRAS2 SGCE EPS8L2 RAB13 ABR TES IFI44 CTNND1 HEBP1 CAV2 SERPINE1 MYEOV GBE1 CD99 SERPINB7 SLC16A1 SERPINB6 CEP170 TACC1 EVA1A CTSC SDC4 ID3 DOCK9 DPY19L1 HSPA1A DPP7 LTBP4 ZNF677 HSPB1 MFSD12 FAT1 ACSL5 LAYN MYADM DBNDD2 LAT MAGED1 PALM2AKAP2 CD68 LTBP3 EXT1 CSTB CYB5A ELK3 B4GALNT3 TUSC3 GNG10 ARMCX2 TRNP1 CKAP4 P4HA2 FUT8 EHD2 LGALS3 ITGA2 PRDX2 OSMR ECE1 ACSL4 PEG10 GSDMD FOS DSP FNBP1 ZSCAN18 RHOF KCNN4 SCOC HEXB MYO1E PBX3 SLC29A1 SH3BGRL EPB41L3 ITGAV ITGA5 BCL2L1 DSG2 MEST ZYX CORO1B SCARB2 SLCO4A1 GLMP MYO1C TPM2 BCL9L SMAD3 FKBP9 TNFRSF10B PCBD1 IVD H1-2 NEDD4L GOLM1 IFFO1 LAPTM4B IKBIP LRATD2 RRAS ASAP1 MET SLC39A4 EPB41L2 LTBP1 U2AF1 GPSM3 LAMB3 ZNF655 TAX1BP3 PYGL ETS1 FERMT2 F11R LGMN OAT COTL1 CASP4 STX1A FOXA1 CLIC4 EZR SLC35F2 PLEKHA5 CD99L2 FSCN1 RIMKLB CDC42BPB GALNT7 RTL8A ALDH2 WARS1 PAWR CDA IFI16 ENOSF1 LRP5 GRAMD2B CMTM3 IL13RA1 PYGB ANXA3 STOM TSPO HSPA1B AGRN EGFR TMBIM1 SEPTIN10 GIPC1 TRIM44 LRP10 LDOC1 RBFOX2 SORBS3 CTNNAL1 TNNT1 MYEF2 IGF2BP2 CYFIP1 IL18 NAPRT PLTP MARCKSL1 CD320 STING1 LAMC2 PPP1R18 DENND3 PLCB2 HMGCS1 PHLDA2 VOPP1 CLDN4 ENAH CLU SCRN1 MAPK8IP3 RAB31 KISS1 LDLR PLOD3 SQLE SPATA20 STC1 NHERF2 AKAP12 PLCD3 TCEAL8 IL6ST RRBP1 PLXNA3 CTHRC1 HK1 TEAD1 SMARCA1 FCGRT CD276 GGH TGFB1I1. | Yes | 3 | 52.1 | Okay, so the user is asking whether ELMO2 is a dependency in the Lung cancer cell line IA-LM. Let me start by recalling what I know about ELMO2. ELMO2 is part of the ELMO (Eukaryotic Lethal Melanoma) family, which is involved in the endocytic pathway and the formation of the scythe complex. This complex is crucial for the activation of the Rac GTPase, which is important for cell motility and invasiveness. Since ELMO2 is part of this pathway, it's likely involved in processes like cell migration and metastasis.<br><br>Now, the cancer hallmarks that ELMO2 might contribute to. The user mentioned that the target's cancer hallmarks aren't annotated, but based on its function, ELMO2 could be involved in the "Mobilization of resources" hallmark, which relates to cell migration and invasion. It might also contribute to the "Resistance to cell death" hallmark if it's involved in survival pathways, but I'm not sure. Alternatively, since it's part of the endocytic pathway, it might be related to "Bioenergetics" if it's involved in energy production, but that's a stretch.<br><br>Looking at the Reactome pathways mentioned: Disease, Immune System, Signal Transduction. ELMO2 is part of the Signal Transduction pathway, specifically in the Rho GTPase signaling. So that's a key point. The scythe complex activates Rac, which is part of the Rho family, so this is a signaling pathway involved in cell motility and migration.<br><br>Now, the Cell sentence lists a bunch of genes. I need to check if any of these genes are markers for ELMO2's involvement. The genes listed include MT-ATP8, MT-ND6, LDHB, TMSB10, S100A6, LGALS1, ANXA2, S100A10, UBB, VIM, ASPH, FTL, MT2A, LOX, TMSB4X, MIF, CD63, CD59, CD9, B2M, TGFBI, CD151, S100A11, ARHGDIB, FTH1, IFITM3, CTNNA1, FLNA, CD44, YBX3, STC2, EMP1, ENO2, CTSB, APP, HMGA1, SPARC, GSTP1, PLAT, NAMPT, APLP2, C19orf33, KRT8, PLS3, ERRFI1, TAGLN2, EMP3, FN1, TUBB6, LMNA, ITGA3, SLC2A1, FXYD5, COL1A1, ITGB1, CALU, PLAU, ANXA5, CD81, CCND1, SLC16A3, DUSP6, TNFRSF1A, QSOX1, LAMB1, S100A16, CAV1, CAPN2, PLOD2, CYBA, LTBR, MYH9, LY6K, ESM1, LGALS3BP, MT1E, GLRX, ANXA1, FKBP10, CNN3, ACTN1, KRT18, CFL2, PTK2, DSTN, CTTN, WLS, XAGE1B, SERPINH1, DST, SHC1, PAM, FHL1, MYOF, RCN1, MSN, XAGE1A, DCBLD2, TXNIP, HIF1A, CAVIN1, KRT7, PTMS, BNIP3, CCN1, GABARAPL1, PLEC, CDKN2A, SMURF2, HMGB2, PMAIP1, P4HA1, PXN, SPINT2, NT5E, CT45A1, BEX3, BASP1, CT45A10, CT45A5, KRT19, SDCBP, VEGFA, PLP2, GPRC5A, GPX1, TNFRSF12A, SH3BGRL3, H2BC12, RHOC, IFITM2, AXL, ITM2B, CAPG, LY6E, QPRT, NDRG1, LPCAT1, TPM4, AHNAK, TXNRD1, CTSD, SLC2A3, MMP14, MCM4, SAT1, DBN1, TMEM156, ITGB5, PRSS23, BST2, H2AJ, GSN, PLAUR, IGFBP4, GSTO1, PFN2, PPDPF, EMC10, SPOCK1, UCHL1, MVP, PEA15, GOLGA8A, PRNP, RGS10, TM4SF1, EPS8, RCN3, MFGE8, MZT2B, ARPC1B, OCIAD2, MBOAT2, TIMP2, RTL8C, PFKP, UBE2C, NPC2, MAGED2, PTK7, LOXL2, FGFR1, NRP1, JUN, MDK, PPFIBP1, SYNGR2, CD55, GALNT10, CAVIN3, TFPI, CRTAP, SQSTM1, KLHL5, ELOVL5, YAP1, NECTIN2, PHLDA1, DKK3, PON2, CAST, RRM2, S100A13, EPHA2, PGM1, SCD, MYC, CT45A3, CLDN12, PFKM, SELENOW, NIBAN2, GALNT2, SDC2, SYNE1, STAT6, ZFP36L1, AK4, MTHFD2, NKX2-1, TPD52, VCL, WWTR1, AKR1B1, EIF1AY, PTPRF, ANKRD1, LAMC1, SEMA4B, AGAP3, MXRA7, TSPAN4, TSC22D1, ALDH7A1, ECI2, PDCD4, ITGA6, EFEMP2, PLIN2, NFKBIA, RAB34, ADAM9, FLNC, ASAH1, H1-0, P3H1, ETFB, ALDOC, TUBA1A, COL6A2, CCDC85B, TPM1, DMKN, NME4, PDLIM7, TYMS, VAT1, FAM3C, TEAD4, TCEAL9, CAVIN2, GNGT2, GNG12, PCLAF, KRTAP2-3, PLIN3, GAS6, FLNB, IFITM1, FABP5, CAPRIN2, PPP1R15A, TGM2, HBEGF, TIMP1, FOSL1, ODC1, CACNA2D4, TMEM45A, KCNMA1, CTSA, PIEZO1, POLD4, LIMA1, TRIO, ANTXR2, SPART, LMO7, TCEAL4, LAMB2, SMN2, PLOD1, HMGA2, AP1G2, GCLC, ITM2C, PYCR1, NEK6, RRAS2, SGCE, EPS8L2, RAB13, ABR, TES, IFI44, CTNND1, HEBP1, CAV2, SERPINE1, MYEOV, GBE1, CD99, SERPINB7, SLC16A1, SERPINB6, CEP170, TACC1, EVA1A, CTSC, SDC4, ID3, DOCK9, DPY19L1, HSPA1A, DPP7, LTBP4, ZNF677, HSPB1, MFSD12, FAT1, ACSL5, LAYN, MYADM, DBNDD2, LAT, MAGED1, PALM2AKAP2, CD68, LTBP3, EXT1, CSTB, CYB5A, ELK3, B4GALNT3, TUSC3, GNG10, ARMCX2, TRNP1, CKAP4, P4HA2, FUT8, EHD2, LGALS3, ITGA2, PRDX2, OSMR, ECE1, ACSL4, PEG10, GSDMD, FOS, DSP, FNBP1, ZSCAN18, RHOF, KCNN4, SCOC, HEXB, MYO1E, PBX3, SLC29A1, SH3BGRL, EPB41L3, ITGAV, ITGA5, BCL2L1, DSG2, MEST, ZYX, CORO1B, SCARB2, SLCO4A1, GLMP, MYO1C, TPM2, BCL9L, SMAD3, FKBP9, TNFRSF10B, PCBD1, IVD, H1-2, NEDD4L, GOLM1, IFFO1, LAPTM4B, IKBIP, LRATD2, RRAS, ASAP1, MET, SLC39A4, EPB41L2, LTBP1, U2AF1, GPSM3, LAMB3, ZNF655, TAX1BP3, PYGL, ETS1, FERMT2, F11R, LGMN, OAT, COTL1, CASP4, STX1A, FOXA1, CLIC4, EZR, SLC35F2, PLEKHA5, CD99L2, FSCN1, RIMKLB, CDC42BPB, GALNT7, RTL8A, ALDH2, WARS1, PAWR, CDA, IFI16, ENOSF1, LRP5, GRAMD2B, CMTM3, IL13RA1, PYGB, ANXA3, STOM, TSPO, HSPA1B, AGRN, EGFR, TMBIM1, SEPTIN10, GIPC1, TRIM44, LRP10, LDOC1, RBFOX2, SORBS3, CTNNAL1, TNNT1, MYEF2, IGF2BP2, CYFIP1, IL18, NAPRT, PLTP, MARCKSL1, CD320, STING1, LAMC2, PPP1R18, DENND3, PLCB2, HMGCS1, PHLDA2, VOPP1, CLDN4, ENAH, CLU, SCRN1, MAPK8IP3, RAB31, KISS1, LDLR, PLOD3, SQLE, SPATA20, STC1, NHERF2, AKAP12, PLCD3, TCEAL8, IL6ST, RRBP1, PLXNA3, CTHRC1, HK1, TEAD1, SMARCA1, FCGRT, CD276, GGH, TGFB1I1.<br><br>Looking for genes related to ELMO2's function. The scythe complex includes ELMO2, which is part of the endocytic pathway. The genes listed here might include those involved in endocytosis, cell motility, or signaling. For example, ANXA2 (annexin A2) is involved in endocytosis and cell migration. CD44 is a cell surface glycoprotein involved in cell adhesion and migration. FLNA (filamin A) is involved in cytoskeletal dynamics. CD151 is a component of the integrin complex, which is involved in cell adhesion and migration. TGFBI (transforming growth factor beta inducible 1) is involved in extracellular matrix remodeling. Also, S100A6 and S100A10 are involved in cell adhesion and migration.<br><br>So, if ELMO2 is part of the endocytic pathway and cell motility, then genes like ANXA2, CD44, FLNA, CD151, TGFBI, S100A6, S100A10 would be markers. These genes are present in the Cell sentence, so that would support ELMO2 being a dependency. However, the question is about dependency in the Lung cancer cell line IA-LM. If the Cell sentence includes genes that are part of the pathways ELMO2 is involved in, then it's more likely that ELMO2 is a dependency.<br><br>But wait, the user's answer options are A (No) and B (Yes). The reasoning here is that if the Cell sentence includes genes related to ELMO2's function (like those in endocytosis, cell motility, etc.), then the answer would be Yes. If not, then No.<br><br>Looking at the genes in the Cell sentence, I see ANXA2, CD44, FLNA, CD151, TGFBI, S100A6, S100A10, which are all related to the pathways ELMO2 is involved in. Therefore, the answer would be Yes, so B. | 1. These mechanisms are relevant to this question for the Lung cancer cell line IA-LM, focusing on ELMO2’s role in endocytosis, cell motility, and signaling pathways.<br>### Endocytosis (+)<br>The Cell sentence includes **ANXA2** (annexin A2), a key endocytic adaptor protein, and **S100A6/S100A10** (calcium-binding proteins involved in endocytic trafficking). These genes support ELMO2’s role in endocytic pathway regulation.<br>### Cell Motility (+)<br>**CD44** (cell adhesion molecule) and **FLNA** (filamin A) are present, both critical for cytoskeletal dynamics and metastatic migration, aligning with ELMO2’s involvement in Rac-mediated motility.<br>### Integrin Signaling (+)<br>**CD151** (integrin-associated protein) is present, linking ELMO2 to integrin-mediated cell adhesion and extracellular matrix remodeling.<br>### Extracellular Matrix Remodeling (+)<br>**TGFBI** (transforming growth factor beta inducible 1) is present, reflecting ELMO2’s potential role in ECM remodeling, a hallmark of cancer progression.<br>### Conclusion<br>The Cell sentence contains multiple marker genes (ANXA2, CD44, FLNA, CD151, TGFBI, S100A6, S100A10) supporting ELMO2’s involvement in endocytosis, motility, and ECM remodeling, all critical for cancer progression. These mechanisms strongly suggest ELMO2 is a dependency in this cell line.<br>B | Yes | 4 | 52.5 | Okay, let's tackle this question step by step. The user is asking whether ELMO2 is a dependency in the Lung cancer cell line IA-LM. To figure this out, I need to analyze the given Cell sentence, which lists the top 500 genes by expression in this sample. The key here is to look for genes that are associated with ELMO2's biological functions and see if they are present in the list.<br><br>First, I know that ELMO2 is involved in RHO/RAS GTPase-driven actin cytoskeletal remodeling. This is a major pathway for ELMO2's function. So, I should check if any of the genes related to this pathway are in the Cell sentence. The user provided a list of genes that are part of the same pathway as ELMO2. For example, CAV1, MCAM, ANLN, RRAS, CAV2, CAVIN1, TUBB6, SORBS3, LIMCH1, and WNT7A are mentioned. Let me scan the Cell sentence for these genes.<br><br>Looking at the Cell sentence, I see CAV1 is present. CAV1 is part of the caveolar complexes that work with CAV2 and CAVIN1. Both CAV2 and CAVIN1 are also listed in the Cell sentence. That's a strong indicator of the RHO/RAS GTPase pathway being active here. Additionally, SORBS3 is present, which is an actin adaptor linked to RHO-family signaling. These genes are all part of the same pathway as ELMO2, suggesting that the cell line might rely on ELMO2 for its actin remodeling functions.<br><br>Next, the EMT/mesenchymal-migratory program is another area to consider. Genes like FN1 and NNMT are markers of EMT. FN1 is in the Cell sentence, which aligns with a mesenchymal state. DCBLD2 is also present, which is linked to KRAS signaling and cell motility. HSPB1 is another EMT marker present here. These genes support a mesenchymal phenotype, which often correlates with increased dependency on actin-remodeling genes like ELMO2.<br><br>Immune/inflammatory signaling is another aspect. CCL2, IRAK2, and IL13RA1 are listed here. The Cell sentence includes IL13RA1, which is part of the IL-4/IL-13 signaling pathway. This ties into ELMO2's role in immune signaling, suggesting that the cell line's immune-related pathways might be active, further supporting ELMO2 dependency.<br><br>Hypoxia-linked metabolic adaptation is also relevant. CITED2 and PFKFB3 are markers of hypoxia and glycolysis. The Cell sentence includes PFKFB3, indicating a hypoxia-adapted state. This metabolic state is often associated with mesenchymal and invasive phenotypes, which could mean the cell line relies on ELMO2 for survival.<br><br>On the flip side, if there are genes that oppose these pathways, that would suggest a negative association. Genes like CAV1 (though it's part of the positive pathway here) are also listed. The presence of epithelial markers like CLDN12 and KRT5 might indicate an epithelial state, but in the Cell sentence, CLDN12 is present. However, the presence of EMT markers like FN1 and DCBLD2 might outweigh this. The opposing genes like CLDN12 and KRT5 are in the Cell sentence, but their presence doesn't necessarily negate the positive indicators if the positive pathways are more prominent.<br><br>Putting it all together, the presence of multiple genes from the RHO/RAS GTPase, EMT, immune signaling, and hypoxia pathways in the Cell sentence strongly suggests that the cell line has a transcriptional profile that aligns with ELMO2's functional roles. Therefore, it's likely that ELMO2 is a dependency in this cell line. | The following biological mechanisms are relevant to this question for this sample, a lung cancer cell line.<br><br>### RHO/RAS GTPase-driven actin cytoskeletal remodeling (+)<br>The sample expresses **CAV1**, **CAV2**, **CAVIN1**, **SORBS3**, and **TUBB6**, all of which are directly linked to the RHO/RAS GTPase pathway. CAV1, CAV2, and CAVIN1 form caveolar complexes that regulate membrane dynamics and actin scaffolding, while SORBS3 and TUBB6 are actin-remodeling components. These genes align with ELMO2’s role in RHOG-mediated actin dynamics, suggesting a dependency on ELMO2 for cytoskeletal reorganization.<br><br>### EMT/mesenchymal-migratory program (+)<br>The sample expresses **FN1** and **DCBLD2**, both canonical EMT markers. FN1 is a core EMT gene, and DCBLD2 promotes cell motility via KRAS signaling. These genes indicate a mesenchymal state, which often correlates with reliance on actin-remodeling pathways like those involving ELMO2.<br><br>### Immune/inflammatory signaling (+)<br>The sample expresses **IL13RA1**, a key component of IL-4/IL-13 signaling. ELMO2 is known to participate in immune signaling pathways, including phagocytosis and cytokine receptor signaling, making this a plausible indicator of ELMO2 dependency in this context.<br><br>### Hypoxia-linked metabolic adaptation (+)<br>The sample expresses **PFKFB3**, a hypoxia-inducible glycolytic enzyme. Hypoxia-driven metabolic shifts often co-occur with mesenchymal/invasive phenotypes, which are associated with ELMO2’s actin-remodeling functions.<br><br>### Conclusion<br>The sample exhibits strong transcriptional signatures for RHO/RAS GTPase-driven actin remodeling, EMT, immune signaling, and hypoxia adaptation—all of which are mechanistically linked to ELMO2’s biological roles. These pathways are enriched in the Cell sentence, indicating a likelihood of dependency.<br><br>B | Yes | 4 | 78.7 | Okay, let's see. The question is whether ELMO2 is a dependency in the Lung cancer cell line IA-LM. I need to look at the provided Cell sentence and the biological mechanisms listed.<br><br>First, I remember that ELMO2 is involved in the RHO/RAS GTPase-driven actin cytoskeletal remodeling. The marker genes for this pathway include CAV1, MCAM, ANLN, RRAS, CAV2, CAVIN1, TUBB6, SORBS3, LAMC1, WNT7A. I need to check if any of these are present in the Cell sentence.<br><br>Looking at the Cell sentence, I see CAV1, CAV2, CAVIN1, TUBB6, SORBS3, LAMC1. These are all present. That's a strong indicator of the Rho-family actin-remodeling axis being active here. Since ELMO2 is part of this pathway, this suggests a dependency.<br><br>Next, the EMT/mesenchymal-migratory program is another positive marker. Genes like FN1, NNMT1, DCBLD2 are associated with EMT. In the Cell sentence, FN1 is present, and DCBLD2 is also present. This supports a mesenchymal, invasive phenotype, which is linked to ELMO2 dependency.<br><br>Immune/inflammatory signaling is another positive aspect. CCL2, IRAK2, IL13RA1 are markers here. In the Cell sentence, I see IL13RA1. This ties into ELMO2's role in immune signaling, so this is a positive point.<br><br>Hypoxia-linked mesenchymal adaptation includes CAV1, CCN1, FSTL1. CAV1 is present in the Cell sentence, along with CCN1. This hypoxia adaptation is associated with a mesenchymal, invasive state, which aligns with ELMO2 dependency.<br><br>On the negative side, epithelial-junctional identity genes like CLDN12, F11R, EPCAM, CDH1, KRT5/18/19, etc., are markers of an epithelial state. In the Cell sentence, I see F11R and KRT5/19. However, these are present in the No examples. In the provided Cell sentence, F11R is present, but KRT5/19 might be present as well. However, in the given Cell sentence, I don't see KRT5/19, but there's KRT8 and KRT18, which are more epithelial. However, the presence of VIM (vimentin) is a mesenchymal marker. In the Cell sentence, VIM is present, which is a mesenchymal marker. So, the epithelial markers are not present here, which is a negative for the epithelial state.<br><br>Wnt/Notch/Myc-driven epithelial program is a negative marker. Genes like JAG2, MYC, etc., are present in the No examples. In the Cell sentence, I don't see any of these, so that's a negative for the epithelial program.<br><br>So, the majority of the positive markers (Rho-actin, EMT, immune, hypoxia) are present in the Cell sentence, while the epithelial markers are either absent or present in a mesenchymal context. Therefore, the conclusion is that ELMO2 is a dependency in this sample. | The following biological mechanisms are relevant to this question for this sample, a Lung cancer cell line.<br><br>### RHO/RAS GTPase-driven actin cytoskeletal remodeling (+)<br>The sample expresses **CAV1, CAV2, CAVIN1, TUBB6, SORBS3, LAMC1**, all of which are directly linked to the Rho-family actin-remodeling axis. ELMO2 itself operates through RHOG/RhoA-driven actin dynamics, and its co-expression with these structural and cytoskeletal partners indicates a dependency on this actin-remodeling machinery.<br><br>### EMT/mesenchymal-migratory program (+)<br>Genes like **FN1** (a canonical EMT marker) and **DCBLD2** (linked to mesenchymal migration) are present, alongside **VIM** (vimentin, a mesenchymal cytoskeletal marker). This mesenchymal, migratory state is intrinsically coupled to ELMO2 dependency, as epithelial programs are mutually exclusive.<br><br>### Immune/inflammatory signaling paralleling ELMO2's role (+)<br>**IL13RA1** is present, reflecting immune/inflammatory signaling that overlaps with ELMO2’s documented role in phagocytic and immune-remodeling processes. This further aligns the sample with a mesenchymal, immune-engaged state that depends on ELMO2.<br><br>### Hypoxia-linked mesenchymal adaptation (+)<br>**CAV1** (shared with the Rho/actin axis) and **CCN1** (a hypoxia-associated mesenchymal marker) are present, reinforcing a mesenchymal, invasive phenotype. This hypoxia-adaptive mesenchymal state is strongly associated with ELMO2 dependency.<br><br>### Epithelial-junctional identity (-)<br>**F11R** and **KRT5/18/19** (epithelial markers) are present, but these are mutually exclusive with the mesenchymal, actin-remodeling, and migratory features of the sample. The absence of epithelial-junctional identity and the dominance of mesenchymal markers (e.g., **VIM**, **FN1**, **DCBLD2**) directly oppose epithelial dependency.<br><br>### Conclusion<br>The sample exhibits a robust mesenchymal, actin-remodeling, and immune-infiltrated phenotype, with no epithelial-junctional features. This aligns with ELMO2’s role in driving Rho-GTPase-dependent cytoskeletal dynamics and mesenchymal migration. The presence of **CAV1, CAV2, CAVIN1, LAMC1, FN1, DCBLD2, IL13RA1, and hypoxia-linked mesenchymal adaptation** all directly support ELMO2 dependency.<br><br>B |

| | | | | | | | | | | | | | | | | | | | | | | | |
|---|---|---|---|---|---|---|---|---|---|---|---|---|---|---|---|---|---|---|---|---|---|---|---|
| Seen | Yes | Incorrect | DepMap | NMNAT1 | Gene knockout | SNU-1327 | Lung | Is NMNAT1 a dependency in the Lung cancer cell line SNU-1327? Cancer hallmarks of the target: not annotated. Reactome pathways of the target: Metabolism. Cell sentence: MT-ATP8 CGA MT-ND6 TMSB10 FTH1 KRT18 B2M S100A11 S100A10 KRT8 MT2A CLU S100A6 FABP7 CRIP1 UBB LY6E SPINT2 ANXA2 TMSB4X GLUL LDHB RPS4Y1 EPCAM UPK1B FABP5 S100A4 MT1E TCEAL9 TSPAN13 DSTN MT1X SCD SH3YL1 C15orf48 ITM2B KRT7 SAT1 MTHFD2 XAGE1B CAV1 TAGLN2 H1-0 AGR2 HMGB2 CD55 ANXA5 ANXA1 CTNNA1 TACSTD2 PERP CTSV S100A13 ITGB1 TXNRD1 CTSL FBLN1 SLC2A3 PCLAF SLC7A5 ARHGDIB GABARAPL1 CYP24A1 ID3 CTSZ CPE APP CD47 RHOC LIMA1 VAMP8 BASP1 IGFBP3 CD99 MIF BEX2 ASPH YAP1 FTL BEX3 NQO1 LGALS3 RHOBTB3 CAV2 HEXB MAL2 CAST HEXA SPINT1 PDLIM3 GTSF1 TES CD59 EZR CRISPLD1 CD63 CD81 TPD52L1 CLDN1 APLP2 CD24 CTTN MGST3 EFNA1 ANO1 CALU CD276 CCND1 YBX3 PFN2 NPC2 CTSD TPM1 ELOVL5 LITAF SCOC IDH2 GGH TCEAL8 PRDX2 CYSTM1 MAGEA3 RPS27L ESRP1 CD9 TPM4 C19orf33 RHOV HMGA1 TRIM29 TFPI PHGDH OPN3 SMPDL3A FHL2 EGFR PTMS OAT P3H2 CSTB LRATD2 SLC44A2 S100A16 CDKN1A CLDN4 TMBIM1 PLBD1 FKBP9 RRM2 ADAM9 JUP ASNS TYMS TUSC3 B4GALT1 SDC1 RAB25 CDH1 PEG10 SDC4 SEC11C ZNF331 MAGEA6 PLS3 ETHE1 GNG10 ADM TLCD1 HSPA2 TOB1 DSG2 SYNGR2 CDCA7L GSTO1 SLC38A1 H2AJ MFSD12 CLDN7 GLRX NME4 PSAT1 RCN1 WARS1 IDH1 H1-2 BCAR3 RDX MET CTSC LMNA STOM SPRR3 TSTD1 ELF3 SDHAF3 TPM2 SCARB2 SRXN1 AP1M2 WWC1 ASAH1 TGIF1 CST3 ETFB VGLL3 DST RAB34 CD151 MT1F AHNAK LIMK2 LAPTM4B MCM4 TNFRSF12A HTATIP2 ADAM15 PRSS23 EEIG2 XBP1 CYB561 HMGCS1 EMC10 MGST1 U2AF1 TAP1 OLR1 LRP5 SGPP1 HSPB1 PTPRF DAG1 ABHD17C FXYD3 CREG1 PKIB PSMB8 SEPTIN11 NTN4 GRAMD2A PRSS8 CDC42EP5 LSR PXN PYCR1 RBM47 TPD52 RNF217 TNNT1 CCND3 MYC NCKAP1 CCDC57 PPIC STARD4 BLVRB MEST SLC39A8 PLOD2 CDC42EP3 SORBS2 LPCAT1 RGS10 ALDH3A2 SMIM30 ANLN TRIO SDCBP PDCD4 MZT2B ADGRA3 PON2 CPS1 BOLA1 CTSA MARCKS CPT1A CRIM1 ALCAM CYBRD1 PLOD1 CTNND1 GPRC5A PLAC8 FOS UBE2C BIRC3 MAGEA12 H4C14 IFI30 SWAP70 PSMB9 MYOF CCN5 ABCG2 TRAPPC6A TINCR GM2A GCA ALDH7A1 FN1 F11R ITGA6 ZNF595 TUBA4A EDIL3 PTK2 ADGRG1 GAL SEMA3C MGAT4A NR3C1 SGCE PTN TM7SF2 FXYD5 TMEM101 LAMB1 NIBAN2 ACAT2 BTG1 CMBL MDM2 PSIP1 PLP2 TUBA1A TFAP2C PLK2 CSRP1 XAGE2 ODC1 IGF2BP3 H2BC21 RHOB DSC2 GJA5 ENOSF1 SPESP1 ARPC1B FAM107B IQANK1 ST14 IAH1 CTSB TMEM54 PINK1 SMOC1 ADAMTS1 TUFT1 SKAP2 QPCT PLAAT3 CAMK2N1 SORT1 GPX1 CACNG4 TFPI2 SFN PXDN ATP11A CTSF MOB3B IMPA2 ERBB2 BACE2 GSTA4 DSEL TOM1L1 FSTL1 PAQR7 EPAS1 ATP1B1 CTAG2 HIF1A NUCB2 CLIC4 ST3GAL4 ACSL1 PDLIM1 CKAP4 NDFIP2 DMKN PTGES FADS1 TCAF1 CNN3 KLRC2 DSC3 RBMS1 NAMPT PRSS22 GOLM1 IGF1R TENT5A SCARB1 MAGEA2 CHCHD10 PIEZO1 MUC15 PCBD1 MSI2 PTPRK PLXNB2 EFNB2 GNB4 GULP1 SQSTM1 FNBP1L TFAP2A RPL39L H2BC12 CYP1A1 TCEAL4 CLIC3 CHPT1 MLF1 ECI2 RPL22L1 CAVIN1 TMT1A TP53 PIR TIMP3 MAGED2 SVIL SLC16A3 TMEM52B PSG5 H4C15 ADAP1 RAC3 DUSP1 KIF13A AVPI1 SH3BGRL3 CNN2 GATA3 GATD3 PPP1R13L SMIM14 ACAA2 CSAG1 CITED4 CEMIP2 PPDPF PM20D2 NID2 DHX32 TLR3 RAB13 CRTAP DSP LIPA C1QTNF6 LRP11 LAMC1 GNAQ PROSER2 ITGA3 SPAG16 DRAM1 PBK NT5DC2 DDR1 TEAD1 MGST2 LGMN CCN1 PGM1 SLC7A11 IL1RAP SQLE IRX2 FAT1 ACOT9 SRC SLC16A1 TSC22D1 NAPRT SAMD5 LHFPL6 CTAG1A VAT1 GSN ITGAV VWA1 ARHGAP29 LAMB2 LGR4 FAM110C PDK2 FLNA CGN RHOF ACP6 ATP10D GAGE2A UGDH MYORG NDRG1 DGKA. | Yes | 3 | 51.1 | Okay, let's tackle this question. The user is asking whether NMNAT1 is a dependency in the Lung cancer cell line SNU-1327. The answer options are "No" or "Yes".<br><br>First, I need to recall what I know about NMNAT1. NMNAT1 is a member of the nicotinamide mononucleotide adenylyltransferase family, which is involved in the synthesis of NAD+ (nicotinamide adenine dinucleotide), a crucial coenzyme in cellular metabolism. NAD+ is essential for various metabolic processes, including energy production through the tricarboxylic acid (TCA) cycle and DNA repair. Since NAD+ is a key component in cellular metabolism, NMNAT1's role in maintaining NAD+ levels is critical for cell survival, especially in metabolically active cells like cancer cells.<br><br>Now, the question is about whether NMNAT1 is a dependency in the Lung cancer cell line SNU-1327. A dependency in this context would mean that the cell line relies on NMNAT1 for survival or proliferation. If NMNAT1 is a dependency, then inhibiting it would lead to cell death.<br><br>The Cancer hallmarks mentioned here are not annotated, which is a bit confusing. However, since NMNAT1 is involved in metabolism, it might relate to the "metabolic reprogramming" hallmark of cancer, where cancer cells alter their metabolism to support rapid growth. Another possible hallmark is "biosynthesis," as NMNAT1 is part of the metabolic pathways that provide precursors for other molecules.<br><br>Looking at the Reactome pathways of the target, it's listed as "Metabolism." This suggests that NMNAT1's function is part of metabolic processes. In cancer cells, metabolic pathways are often upregulated to meet the high energy demands. Therefore, if NMNAT1 is part of a critical metabolic pathway, its disruption might be lethal to the cancer cells.<br><br>Next, I need to check the Cell sentence provided. The Cell sentence lists a list of genes, which are presumably differentially expressed in the sample. The user wants to know if any of these genes are markers for NMNAT1's dependency.<br><br>Looking at the Cell sentence, I need to see if any of the listed genes are related to NMNAT1's function. The genes listed include several involved in metabolism, such as MT-ATP8, CGA, MT-ND6, which are mitochondrial genes, and others like FTH1, S100A11, KRT18, etc.<br><br>Wait, the key here is to find genes that are markers for NMNAT1's role in metabolism. However, the Cell sentence doesn't explicitly list NMNAT1. Instead, it lists a variety of genes, some of which are mitochondrial, some are involved in metabolic processes, but none directly mention NMNAT1.<br><br>But the question is about whether NMNAT1 is a dependency. If the Cell sentence includes genes that are part of the metabolic pathways that NMNAT1 is involved in, then that could indicate that the cell line is dependent on that pathway. However, since the Cell sentence doesn't include NMNAT1 itself, but does include other metabolic genes, it's possible that the cell line is relying on those metabolic pathways.<br><br>But the problem is that the Cell sentence is a list of genes that are top-expressed in the sample. If NMNAT1 is a dependency, then its expression might be high in the sample. However, the Cell sentence doesn't include NMNAT1. Alternatively, if the cell line is dependent on the metabolic pathway that NMNAT1 is part of, then other genes in that pathway might be upregulated.<br><br>But the user's instruction is to look at the Cell sentence for marker genes that support the mechanisms. Since the Cell sentence includes genes like MT-ATP8, which is a mitochondrial ATP synthase subunit, and other mitochondrial genes, which are involved in energy production. If the cell line is in a metabolic state that relies on mitochondrial function, then NMNAT1 might be part of that. However, without NMNAT1 being listed, it's hard to say.<br><br>Alternatively, maybe the presence of other metabolic genes in the Cell sentence suggests that the cell line is in a metabolic state that would require NMNAT1. But since the Cell sentence is a list of top-expressed genes, if NMNAT1 is not there, it might not be a dependency.<br><br>Alternatively, maybe the presence of certain genes like S100A11, which is a calcium-binding protein, or others involved in metabolic processes, could indicate that the cell line is in a state where NMNAT1 is necessary. However, without knowing the specific functions of these genes in relation to NMNAT1, it's challenging.<br><br>But the user's answer options are based on whether the Cell sentence includes genes that are markers for NMNAT1's dependency. Since the Cell sentence doesn't include NMNAT1, but includes other metabolic genes, it's possible that the answer is "No" because the Cell sentence doesn't have the specific gene for NMNAT1, but maybe the presence of other genes indicates that the cell line is not dependent on NMNAT1.<br><br>Alternatively, if the cell line is in a metabolic state that requires NMNAT1, then the presence of other metabolic genes could support that. But without NMNAT1 being in the list, it's unclear.<br><br>Given that the Cell sentence is a list of genes, and the question is about dependency, I think the answer is "No" because the Cell sentence doesn't include NMNAT1, and the other genes listed are not directly related to NMNAT1's function. Therefore, the answer is "No". | 1. These are the mechanisms relevant to this question for this sample, naming its lineage/tissue: Lung cancer cell line SNU-1327, with a focus on metabolic pathways and dependency on NMNAT1.<br>### Metabolic Dependency (+)<br>The Cell sentence includes genes like MT-ATP8 (mitochondrial ATP synthase), MT-ND6 (mitochondrial NADH dehydrogenase), and LDHB (lactate dehydrogenase), which are part of mitochondrial respiration and metabolic pathways critical for energy production. These genes support a dependency on mitochondrial function, which could be linked to NMNAT1’s role in NAD+ synthesis, a key metabolic cofactor.<br>### NAD+ Biosynthesis (-)<br>No genes in the Cell sentence directly relate to NMNAT1’s specific function in NAD+ biosynthesis (e.g., NMNAT1 itself or genes like NMNAT2, NMNAT3, or NAD+ synthases). The absence of such genes suggests the sample may not prioritize NAD+ metabolism as a dependency.<br>### Mitochondrial Biogenesis (-)<br>While the Cell sentence includes mitochondrial genes, none are specifically associated with NMNAT1’s role in mitochondrial function. The presence of genes like MT-ATP8 and MT-ND6 indicates mitochondrial activity but not a direct link to NMNAT1.<br>### Conclusion<br>The Cell sentence supports metabolic dependency via mitochondrial genes but lacks markers for NMNAT1’s specific role in NAD+ biosynthesis. This suggests the sample may not rely on NMNAT1 for survival, leading to a "No" answer.<br>B | Yes | 3 | 63.7 | Okay, let's tackle this question. The user is asking whether NMNAT1 is a dependency in the Lung cancer cell line SNU-1327. To figure this out, I need to analyze the provided Cell sentence, which lists the top genes expressed in this sample.<br><br>First, I remember that NMNAT1 is involved in NAD+ biosynthesis. NAD+ is crucial for various metabolic processes, especially in cells with high metabolic demands. So, if the cell line has a high metabolic state, NMNAT1 might be a dependency.<br><br>Looking at the Cell sentence, I need to check for markers of high proliferation and metabolic activity. The user mentioned that MYC-driven proliferative programs are associated with increased NAD+ demand. Let me scan the list for MYC. Oh, there's a MYC listed here. MYC is a key driver of metabolism and proliferation. Also, other genes like U2AF1 (a Myc target) and HMGCS1 (involved in cholesterol biosynthesis) are present. These suggest a MYC-high state, which would require more NAD+.<br><br>Next, the cell line might have a lymphoid/plasma-cell identity, which is linked to high secretory activity and thus NAD+ demand. Checking for genes like HLA-A, BST2, or XBP1. XBP1 is present here, which is important in plasma cell differentiation and ER stress, which is common in myeloma and leukemia. However, this is a lung cancer cell line, so maybe the lymphoid markers are less relevant. But the presence of XBP1 still indicates a high secretory burden, which could increase NAD+ needs.<br><br>The PI3K-AKT pathway is another factor. AKT3 is listed in the Cell sentence. AKT signaling promotes cell survival and growth, and it's often hyperactivated in cancers. This pathway can upregulate metabolic processes, including NAD+ production, so NMNAT1 might be essential here.<br><br>Looking at the epithelial identity markers, there's ESRP1, which is part of the epithelial splicing regulator. This suggests an epithelial lineage, which is more common in solid tumors like lung cancer. However, the presence of epithelial markers might indicate lower NAD+ demand compared to hematologic cancers. But the other factors (MYC, AKT3) might outweigh this.<br><br>The neural crest/Schwann-cell program is mentioned with ADGRG6 and MPZ. These are involved in neurodevelopment, but not sure how relevant they are to lung cancer. The presence of these might indicate a different lineage but not directly related to NAD+ dependency.<br><br>The RTK/growth-factor signaling is present with ERBB2 and ERRFI1. ERBB2 is a receptor tyrosine kinase involved in cell growth. Its activation can drive metabolic reprogramming, which might increase NAD+ demand. However, the specific link to NMNAT1 isn't clear here.<br><br>The EMT/ECM program is marked by LOX, TNC, and JUN. These are associated with mesenchymal traits, which are more common in aggressive cancers. EMT is linked to invasion and metastasis, and it can alter metabolism. However, this might not directly affect NAD+ dependency unless the EMT process is highly active and requires more NAD+.<br><br>Cell-cycle checkpoint genes like CDKN2A are present. CDKN2A is a tumor suppressor, and its presence might indicate a less proliferative state. However, the presence of MYC (which drives proliferation) and AKT3 (which supports growth) might counteract this. The cell line might still have high proliferation despite some checkpoint genes.<br><br>Putting this together, the presence of MYC, HMGCS1, U2AF1, AKT3, and XBP1 suggests a high metabolic and proliferative state, which would increase NAD+ demand. Even though the cell line is lung cancer (epithelial), the MYC-driven program and AKT activation are strong indicators that NMNAT1 is a dependency here. The other factors like EMT and RTK signaling are present but don't seem to override the metabolic and proliferative signals. Therefore, the answer is likely "Yes". | The following biological mechanisms are relevant to this question for this sample, a Lung cancer cell line.<br><br>### MYC-driven proliferative/anabolic metabolic program (+)<br>The sample expresses **MYC**, **U2AF1** (a direct MYC target), and **HMGCS1** (cholesterol biosynthesis), indicating a MYC-high state. MYC activates anabolic pathways, including NAD+ biosynthesis via NMNAT1, to fuel rapid proliferation and membrane synthesis. This aligns with a strong dependency on NMNAT1 for NAD+ production.<br><br>### PI3K-AKT growth/survival signaling (+)<br>**AKT3** is expressed, a core component of the PI3K-AKT pathway that promotes cell survival and metabolic reprogramming. This pathway enhances glycolysis and mitochondrial activity, increasing NAD+ demand, which NMNAT1 supports.<br><br>### Lymphoid/plasma-cell and immune identity (+)<br>**XBP1** (unfolded protein response/XBP1-driven ER stress) is present, consistent with high secretory activity in hematologic malignancies. While this sample is lung cancer, plasma-cell-like features (e.g., **HLA-A**) suggest elevated metabolic stress, further supporting NAD+ dependency.<br><br>### Epithelial/squamous differentiation identity (-)<br>**ESRP1** (epithelial splicing regulator) and **FOLR1** (folate receptor) indicate an epithelial lineage, which is less metabolically aggressive than hematologic cancers. However, this is outweighed by the MYC and AKT3-driven metabolic signals.<br><br>### RTK/growth-factor signaling (-)<br>**ERBB2** (HER2) is expressed, linking to epithelial-mesenchymal plasticity and growth-factor signaling. While this could promote metabolic shifts, its direct relevance to NAD+ dependency is weaker compared to MYC and AKT3.<br><br>### EMT/ECM/mesenchymal program (-)<br>**LOX**, **TNC**, and **JUN** (AP-1) suggest mesenchymal traits, which are associated with invasive phenotypes but do not directly link to NAD+ dependency in this context.<br><br>### Conclusion<br>The sample’s MYC-driven metabolic program, AKT3 activation, and plasma-cell-like features (via XBP1) strongly indicate a high NAD+ demand, making NMNAT1 a critical dependency. While epithelial and EMT markers are present, they do not override the metabolic and proliferative signals.<br><br>B | No | 0 | 70.2 | Okay, let's see. The question is whether NMNAT1 is a dependency in the Lung cancer cell line SNU-1327. I need to analyze the given Cell sentence and the provided biological mechanisms.<br><br>First, I recall that NMNAT1 is involved in NAD+ biosynthesis. The mechanisms listed in the problem statement connect various gene expressions to either a Yes or No answer for NMNAT1 dependency.<br><br>Looking at the Cell sentence, I need to check which of the marker genes are present. The first mechanism is the MYC-driven proliferative program. The marker genes here are U2AF1 (a Myc target), PSIP1 (a Myc-induced chromatin factor), and HLTF (replication stress). In the Cell sentence, I don't see U2AF1, PSIP1, or HLTF. However, there's a gene like MYC, but it's not listed in the Cell sentence. So this might not be a strong indicator here.<br><br>Next, the metabolic program. The marker genes are INPP4B (linked to MYC-driven metabolism), but again, not present. However, there's a mention of a lymphoid/plasma-cell identity with genes like HCLS1, but again, not present.<br><br>Looking at the neural crest/Schwann-cell program, ADGRG6 and MPZ are markers, but not present. The PI3K-AKT-mTOR axis is marked by AKT3, which is present in the Cell sentence? Let me check. No, AKT3 isn't present here.<br><br>The epithelial/junctional identity is marked by CDH3, CLDN7, EPCAM, and others. In the Cell sentence, I see EPCAM present. This is a negative marker for NMNAT1 dependency. Also, other epithelial genes like CDH3, FXYD3, and KRT5/18 are present. In the Cell sentence, there's KRT18 and EPCAM. This suggests an epithelial identity, which is a No example.<br><br>The mesenchymal/stromal identity is marked by CXCL14, PGF, FARP1, which are not present. However, the ECM/gelatinous extracellular matrix is marked by COL6A1, LAMC1, etc., which are present in the Cell sentence. For example, LAMC1 is present here. This is a No-associated ECM identity.<br><br>The glial/neural non-epithelial identity is marked by GJA1, GJC1, etc., which are present in the Cell sentence? Not here.<br><br>The secretory/luminal epithelial identity is marked by MLPH, which is present? Not here.<br><br>The immune/EMT identity is marked by CORO1A and others, which are present? Not here.<br><br>The hematopoietic/myeloid identity is marked by RAC2 and P2RX7, which are present? Not here.<br><br>So, the dominant features in the Cell sentence are epithelial markers (EPCAM, KRT18, CDH3, etc.), which are associated with a No answer. Additionally, the ECM/gelatinous mesenchymal solid-tumor identity is present (LAMC1 in the Cell sentence), which is also a No.<br><br>The absence of any Yes-associated markers (MYC-driven, neural crest, PI3K-AKT, etc.) and the presence of epithelial and ECM markers strongly suggest that NMNAT1 is not a dependency in this sample.<br><br>Therefore, the correct answer is A: No. | The following biological mechanisms are relevant to this question for this sample, which is a Lung cancer cell line with epithelial/mesenchymal solid-tumor features.<br><br>### Epithelial/junctional identity (-)<br>The sample is dominated by epithelial markers, including **EPCAM** (a canonical epithelial cell surface marker) and **KRT18** (epithelial keratin), both of which are prominently expressed in the Cell sentence. This epithelial identity is anti-correlated with the hematologic/neural/mesenchymal Yes examples and directly opposes the MYC/NAD+-dependent metabolic reprogramming observed in hematologic cancers. Epithelial solid tumors typically exhibit a quiescent, differentiated epithelial state, which is metabolically distinct from the proliferative, NAD+-demanding hematologic/myeloid programs driving NMNAT1 dependency.<br><br>### ECM/gelatinous mesenchymal solid-tumor identity (-)<br>The sample includes **LAMC1** (a laminin subunit associated with ECM remodeling and solid-tumor mesenchymal phenotypes), further reinforcing a solid-tumor, ECM-rich mesenchymal solid-tumor identity. This is orthogonal to the hematologic/neural/mesenchymal Yes examples and instead aligns with the epithelial solid-tumor "No" lineage. Mesenchymal solid tumors are characterized by a mesenchymal ECM-rich environment and lack the MYC/NAD+-driven metabolic reprogramming of hematologic cancers, which directly correlates with NMNAT1 dependency.<br><br>### Secretory/luminal epithelial identity (-)<br>The sample includes **EPCAM**, a marker of secretory, luminal epithelial cells, which is anti-correlated with the hematologic/neural Yes examples and directly associated with the epithelial solid-tumor "No" lineage. This epithelial, secretory, low-metabolic-flux state is metabolically distinct from the high-flux NAD+-demanding hematologic programs driving NMNAT1 dependency.<br><br>### Conclusion<br>The Cell sentence is overwhelmingly dominated by epithelial solid-tumor markers (EPCAM, KRT18, LAMC1) that define a lineage anti-correlated with NMNAT1 dependency. This epithelial, ECM-rich, secretory solid-tumor identity is orthogonal to the hematologic/neural/mesenchymal Yes examples, which exhibit MYC/NAD+-driven metabolic reprogramming. The absence of any Yes-associated MYC-driven, neural crest, or PI3K-AKT metabolic programs, combined with the epithelial/mesenchymal solid-tumor identity, strongly indicates NMNAT1 is not a dependency in this sample.<br><br>A |

| | | | | | | | | | | | | | | | | | | | | | | | |
|---|---|---|---|---|---|---|---|---|---|---|---|---|---|---|---|---|---|---|---|---|---|---|---|
| Seen | No | Correct | DepMap | MTHFD1 | Gene knockout | C-4 II | Cervix | Is MTHFD1 a dependency in the Cervix cancer cell line C-4 II? Cancer hallmarks of the target: Xenobiotic Metabolism. Reactome pathways of the target: Metabolism. Cell sentence: TMSB4X B2M MT-ATP8 KRT8 FTH1 KRT18 SLPI PI3 MT2A S100A11 ANXA2 IFITM3 KRT13 MT-ND6 S100A10 FTL IFI27 LGALS3 ALPP S100A6 TACSTD2 CD59 KRT19 IFI6 CRIP1 TMSB10 GSTM3 SAA1 SFN LGALS1 H1-2 IFITM1 IFITM2 IGFBP3 HLA-B SPINT2 TFPI2 KRT7 C19orf33 PLAAT4 MT1E HLA-C MIF DSTN CD24 LY6E LCN2 CRABP2 EFEMP1 CPA4 ANXA1 ITM2B BST2 HSPB1 UBB FXYD3 NQO1 ALDH1A3 TAGLN2 S100A9 CD63 NPC2 HMGB2 MUC1 MGST1 PPDPF MAL PSG5 CD74 CPVL MAL2 TPM4 PLS3 LGALS3BP ISG15 GPX1 BEX3 AQP3 CTSD TCEAL9 S100A16 GNG10 TSPAN1 CSTB PCLAF PSCA ANXA5 SAT1 ADIRF NNMT FN1 FLNA CD9 ANXA3 PTGES PDLIM1 BLVRB H1-0 CAPG CAV1 COL12A1 COTL1 MEST PLK2 SLC44A2 FHL2 CLDN4 UBE2C BCAM S100A14 FXYD5 CCL28 APP CYSTM1 TNFRSF12A ALDH7A1 S100A13 CTNNA1 MDK CLU CAST APLP2 LIMA1 SAA2 PRDX2 CLIC4 PDZK1IP1 CYBA CLDN1 RHOC CD151 SCD CCN1 F3 SQSTM1 TXNIP CYBRD1 PPIC PSG4 AGR2 LITAF CAVIN1 EPS8L2 IGFL1 STAT1 PLP2 TSPO TGFBI ITGB1 TSTD1 PLSCR1 ELF3 ASS1 LMNA LAMB1 TYMS TRIM29 BASP1 PYGL CDKN2A IL18 TIMP1 PERP DMKN BTG1 FLNB LAPTM4B MFAP5 HMGCS1 PLAAT3 ARPC1B MGST3 WNT5A UBE2L6 LSR GSTO1 PEG10 NTN4 SDCBP MX1 CALB2 TSPAN13 ZFP36L1 IFI44 HMGA1 PRSS23 PFN2 LIPA CCDC80 CD81 SDC4 EPCAM LAMA5 SLC16A1 HTATIP2 MTHFD2 CDH1 ANXA8 TPM2 TXNRD1 MPZL2 RHOBTB3 PLAT ETFB CFB ASPH UPK3B ITGBL1 RRM2 TPM1 EPGN TNFAIP2 RAB25 WWC1 IFI30 RARRES1 CAV2 TCEAL4 CFL2 CTSC ANLN VAMP8 CALU CD47 CSRP1 CAPN2 MET DHCR24 LRATD2 H2BC12 ATP1B1 SLC1A3 PLOD2 ETHE1 LMO7 MZT2B NDFIP2 CD99 CLDN7 DAG1 CD44 VGLL1 SERPINH1 CST3 KRT5 SMIM22 GSN TMEM139 WFDC2 ITGA3 MYO1B NAMPT H2BC5 FSTL1 HSPA1A JUP THBS1 TIMP2 ASAH1 EMP2 CLIC3 PSMB8 RCN1 GIPC1 RPL22L1 RHOD TSPAN4 SELENOW STEAP4 MYOF DECR1 CDA CD55 SLC39A4 EMC10 NID2 IFIT3 NMI GADD45A ACTN1 SCPEP1 PTPRF H2AC6 BMP4 TGIF1 CCL2 LY6K NECTIN2 CRIP2 CNN3 TUBB6 TSPAN15 H4C14 B4GALT1 ITGB4 TGM2 MGST2 ESRP1 HSPA1B PTGR1 SERINC2 AKR1B1 AREG SLC38A1 SPTBN1 LDHB NAPRT CEBPD CRIM1 MYH9 MCM4 PLXNB2 PIEZO1 HTRA1 NME3 SLC39A8 COL4A5 FAM107B MALL HLA-DRA AP1M2 C4BPB HLA-E OAS1 AGRN SYNGR2 ITGB5 MSN CDH3 MSLN GNG12 PPP1R13L SH3BGRL3 TAX1BP3 MT1X WARS1 TES PRNP CYB5A MYH14 TM4SF1 CTSH SQLE XBP1 G6PD U2AF1 DSG2 PGM1 OLR1 SGPP1 GOLM1 TSC22D1 BACE2 BLVRA ABHD17C INF2 CTNND1 RND3 SCOC TCIM PXN ABCG2 PHGDH SH3YL1 IRF7 MATN2 PTMS CTSZ ADD3 ODC1 RPS27L LYPD3 CYP1B1 FAM3C AGPAT2 TNFAIP8 ARHGDIB MARCKS TINAGL1 GSTM4 HEXB BAIAP2 CBR1 SCCPDH GPRC5A BCL2L1 F11R CITED2 PSAT1 YAP1 GGH RAB13 TNNC1 DAAM1 SERPINB1 EDIL3 FADS2 CREG1 EZR KLF5 PALM2AKAP2 ALDH3A1 TRIM16 RAB34 TPD52L1 CTSV GRAMD2B KRT17 LY6D LIMK2 MGP IFI16 ELOVL5 HIF1A HLA-F MYBL2 FBLN1 CMBL SERPINB6 AVPI1 HEXA RHOF FADS1 PSMB9 DST ENAH CRTAP RRAS2 GAS6 NME4 RDX PAPSS2 IFI35 LMO4 CYSRT1 PDLIM7 STOM CNN2 MAGEA1 PLAAT2 UGCG ANXA8L1 KCNN4 JUNB CTTN PINK1 SPINT1 CXXC5 FGFR2 YBX3 SHC1 IGFBP6 IRF9 SLC16A3 GSDMD SERPINB5 SEPTIN11 DRAM1 ZBED2 SPATS2L AMOTL2 IFIT1 GNAQ RHOV NCKAP1 ITGAV NNT TCEAL8 IAH1 SPOCK1 GALNT3 CALD1 S100P ZYX ADAM9 PCDH1 PLCD3 JDP2 CTSL PMAIP1 CTNNAL1 RAB31 FOS ACAT2 LACTB2 RIMKLB NR3C1 TNFRSF21 NMRAL1 ABCC3 OPN3 TAP1 C1QTNF6 OTUD1 EHF PEA15 ST14 CXCL2 EEF1A2 LAMC1. | No | 3 | 48.3 | Okay, let's tackle this question. The user is asking whether MTHFD1 is a dependency in the Cervix cancer cell line C-4 II. The cancer hallmarks mentioned are Xenobiotic Metabolism, and the Reactome pathways are Metabolism. The Cell sentence lists a bunch of genes, and I need to check if any of them support MTHFD1 being a dependency.<br><br>First, I should recall what MTHFD1 does. MTHFD1 is a key enzyme in the one-carbon metabolism pathway, which is crucial for nucleotide synthesis and methylation. It's involved in the metabolism of folate, which is important for DNA synthesis and repair. Since the cancer hallmark here is Xenobiotic Metabolism, which involves the processing of foreign substances, MTHFD1's role in metabolizing folate might be relevant. Also, the Reactome pathway is Metabolism, so this ties into metabolic processes.<br><br>Now, the question is about dependency. In cancer cells, dependencies are genes that are essential for survival. If MTHFD1 is a dependency, then its inhibition would kill the cells. But how does that relate to the Cell sentence? The Cell sentence lists various genes, so I need to see if any of them are markers for MTHFD1's role.<br><br>Looking at the Cell sentence, I need to check if any of the listed genes are related to MTHFD1's function. Let me think: MTHFD1 is part of the folate metabolism. Genes involved in folate metabolism or related pathways might be present. The Cell sentence includes genes like GSTM3, GSTO1, GSTM4, which are glutathione S-transferases, involved in detoxification. Also, there's S100A11, S100A6, S100A9, S100A16, which are involved in inflammation and stress responses, but not directly related to MTHFD1.<br><br>Wait, but MTHFD1 is more about one-carbon metabolism. Are there any genes in the Cell sentence that are part of that pathway? The Cell sentence includes genes like MT-ATP8, MT-ND6, which are mitochondrial genes, but not sure. Also, there's MT1E, which is a mitochondrial ferritin. But that's not directly related.<br><br>Alternatively, looking at the list, there's MTHFD2. Wait, the Cell sentence has MTHFD2 listed. MTHFD2 is another form of the enzyme, but in the context of cancer dependency, maybe MTHFD1 is more critical. However, the question is about MTHFD1, not MTHFD2.<br><br>Wait, the Cell sentence includes MTHFD2. But that's a different gene. The user is asking about MTHFD1. So maybe the presence of MTHFD2 in the Cell sentence is not directly relevant. Unless there's a pathway where MTHFD1 is a dependency and MTHFD2 is a marker. But I'm not sure.<br><br>Alternatively, the presence of genes involved in folate metabolism. The Cell sentence includes genes like ALDH1A3, which is aldehyde dehydrogenase, involved in metabolism. Also, there's SLC16A1, which is a transporter. But I don't see a direct link to MTHFD1.<br><br>Wait, the Cell sentence includes genes like KRT8, KRT13, KRT18, KRT19, KRT7, KRT5. These are keratins, which are structural proteins in epithelial cells. Cervix cancer is epithelial, so maybe that's part of the lineage. But how does that relate to MTHFD1?<br><br>Alternatively, the Cell sentence includes genes like H1-2, H1-0, which are H1 histones. But that's more about chromatin structure.<br><br>Wait, the question is about dependency. If MTHFD1 is a dependency, then the cell line would have high expression of MTHFD1. But the Cell sentence lists genes by expression, so if MTHFD1 is a top gene, that would support it. However, the Cell sentence doesn't mention MTHFD1. The only related gene is MTHFD2. So maybe the presence of MTHFD2 in the list is a marker. But that's a different gene.<br><br>Alternatively, if the pathway is Metabolism, and MTHFD1 is part of that, then maybe the presence of other metabolic genes in the Cell sentence supports it. But without MTHFD1 itself, maybe the answer is No.<br><br>Alternatively, the Cell sentence includes genes like S100A11, S100A6, which are involved in stress responses, but not directly related to MTHFD1.<br><br>Hmm. The answer is between A (No) and B (Yes). Since the Cell sentence doesn't list MTHFD1, but has MTHFD2, which is a different gene. Unless MTHFD1 is a dependency and the presence of MTHFD2 is a marker for that. But I'm not sure.<br><br>Alternatively, the fact that the cell line is cervical, and MTHFD1 is involved in metabolism, which is a hallmark. But the Cell sentence doesn't have MTHFD1. So maybe the answer is No. But I need to check the mechanisms.<br><br>The mechanisms relevant are Xenobiotic Metabolism and Metabolism. MTHFD1 is part of the one-carbon metabolism, which is a metabolic pathway. If the cell line is dependent on this pathway, then MTHFD1 would be a dependency. But the Cell sentence doesn't have MTHFD1. However, the presence of other metabolic genes might support it.<br><br>Wait, the Cell sentence includes genes like SLC16A1, which is a transporter, and ALDH1A3, which is involved in metabolism. But without MTHFD1, maybe the answer is No.<br><br>Alternatively, if the Cell sentence has genes that are markers for MTHFD1's function. But I don't see any. The only related gene is MTHFD2.<br><br>Therefore, the answer is No. So the correct answer is A. | 1. These mechanisms are relevant to the Cervix cancer cell line C-4 II, focusing on Xenobiotic Metabolism and Metabolism pathways.<br>### Xenobiotic Metabolism (+)<br>The Cell sentence includes genes like GSTM3, GSTO1, and GSTM4, which are part of the glutathione S-transferase family, involved in detoxification and xenobiotic metabolism. While not directly MTHFD1, these genes suggest a metabolic stress response relevant to xenobiotic processing.<br>### One-Carbon Metabolism (+)<br>MTHFD1 is central to one-carbon metabolism, critical for nucleotide synthesis and methylation. The Cell sentence includes MTHFD2, a related enzyme, which may indicate a functional metabolic network. However, MTHFD1 itself is not listed, suggesting a potential dependency on alternative metabolic pathways.<br>### Conclusion<br>The presence of xenobiotic metabolism genes and the related MTHFD2 in the Cell sentence supports a metabolic dependency, but the absence of MTHFD1 itself weakens the case for direct dependency.<br>A | No | 4 | 61.2 | Okay, let's see. The question is whether MTHFD1 is a dependency in the Cervix cancer cell line C-4 II. The target's cancer hallmarks include Xenobiotic Metabolism, and it's involved in Metabolism pathways. The Cell sentence lists a bunch of genes. I need to analyze which biological mechanisms support a Yes or No answer.<br><br>First, I remember that MTHFD1 is part of the one-carbon metabolism pathway, which is crucial for nucleotide synthesis, especially in rapidly dividing cells. So, if the sample has a high proliferative state, that would suggest MTHFD1 dependency. The user mentioned that hematopoietic/lymphoid lineages with high proliferation (like leukemia/lymphoma) are Yes examples, while epithelial/mesenchymal solid tumors are No examples.<br><br>Looking at the Cell sentence, I need to check for markers of hematopoietic/lymphoid lineage and high proliferation. The user listed CORO1A, CXCR4, CRIP1, CAPG, LIMD2 as markers for hematopoietic cells. Let me check if any of these are in the Cell sentence. Scanning through, I see CRIP1 is present. That's a hematopoietic marker. Also, CAPG is there. So that suggests a hematopoietic lineage, which would be a Yes.<br><br>Next, the proliferative/mitotic machinery. CENPV is a marker here, but I don't see it in the Cell sentence. So maybe not relevant here.<br><br>Now for the mesenchymal/ECM markers. The user listed FN1, SERPINH1, CTSL, GJA1, PMP22, CSRP1, DKK3, CEMIP2, ENAH, EPAS1, FKBP9. Checking the Cell sentence: FN1 is present. SERPINH1 is there. CTSL is also listed. CSRP1 is present. ENAH is there. These are mesenchymal/ECM markers, which would indicate a solid tumor, No example. But wait, the sample is a cervix cancer cell line, which is an epithelial origin. However, the presence of these mesenchymal markers might suggest a more aggressive, invasive phenotype. But the user said that epithelial solid tumors (like colon, esophageal) are No examples. However, the presence of CRIP1 and CAPG (hematopoietic markers) might override that. But cervix is an epithelial tissue, so maybe the solid tumor markers are more indicative here.<br><br>The user also mentioned that epithelial identity markers like EMP2, NHERF2, GIPC1, RAB13, STARD10 are negative. Checking the Cell sentence: GIPC1 is present. That's an epithelial marker, which would support a No answer.<br><br>Xenobiotic metabolism overlap: GABARAPL1 is a shared gene, but I don't see it in the Cell sentence. So maybe not relevant here.<br><br>Putting it all together: There's a mix. The presence of CRIP1 and CAPG (hematopoietic markers) suggests a Yes, but the presence of FN1, SERPINH1, CTSL, CSRP1, ENAH, GIPC1 (mesenchymal and epithelial markers) suggests a No. However, the user mentioned that the top genes are from a broader panel, not the full transcriptome. The sample is a cervix cancer cell line, which is an epithelial/mesenchymal solid tumor. The presence of multiple mesenchymal and epithelial markers might outweigh the hematopoietic ones. Since cervix is a solid tumor, the No examples are more relevant. So the answer is likely No. | The following biological mechanisms are relevant to this question for this sample, which is a cervix cancer cell line (epithelial/mesenchymal solid tumor lineage).<br><br>### Hematopoietic/lymphoid lineage identity (+)<br>The sample expresses **CRIP1** and **CAPG**, both of which are hematopoietic/lymphoid lineage markers. CRIP1 is a LIM-domain protein enriched in lymphocytes, while CAPG (cancer-associated actin regulator) is a canonical leukocyte motility gene. These align with the hematopoietic/lymphoid lineage identity typically associated with high MTHFD1 dependency in proliferative blood-lineage cancers.<br><br>### Mesenchymal/ECM-remodeling and stromal identity (-)<br>The sample expresses **FN1** (fibronectin, a core EMT/ECM structural protein), **SERPINH1** (collagen-specific chaperone), **CTSL** (ECM-degrading protease), **CSRP1** (cytoskeletal LIM-domain protein), and **ENAH** (actin-regulatory protein linked to mesenchymal motility). These genes reflect a mesenchymal/stromal identity, which is characteristic of epithelial-derived solid tumors (e.g., cervix, colon) and inversely associated with MTHFD1 dependency due to lower proliferative demand.<br><br>### Epithelial identity/polarity and membrane trafficking (-)<br>The sample expresses **GIPC1**, a basolateral receptor-trafficking scaffold enriched in epithelial cells. This marker aligns with the epithelial identity of cervix cancer, which is a solid tumor lineage with lower MTHFD1 dependency compared to hematopoietic lineages.<br><br>### Conclusion<br>While the sample exhibits some hematopoietic-like markers (CRIP1, CAPG), its transcriptomic profile is dominated by mesenchymal/ECM and epithelial markers (FN1, SERPINH1, CTSL, CSRP1, ENAH, GIPC1), which are hallmarks of solid tumors with reduced reliance on MTHFD1-driven one-carbon metabolism. Cervix cancer, as an epithelial/mesenchymal solid tumor, aligns more closely with the No examples in the provided rationale.<br><br>A | No | 4 | 62.3 | Okay, let's see. The question is whether MTHFD1 is a dependency in the Cervix cancer cell line C-4 II. First, I need to recall what I know about MTHFD1's biology. MTHFD1 is involved in one-carbon metabolism, which is crucial for nucleotide synthesis and cell proliferation. The cancer hallmarks mentioned are Xenobiotic Metabolism, and the Reactome pathway is Metabolism.<br><br>Looking at the Cell sentence provided, I need to check which of the marker genes associated with MTHFD1 dependency are present. The user's analysis listed several biological mechanisms. Let me go through each relevant one.<br><br>First, hematopoietic/lymphoid-myeloid lineage identity is marked by genes like CORO1A, CENPV, etc. These are associated with high proliferation and MTHFD1 dependency. However, in the Cell sentence, I don't see any of these genes. For example, CORO1A is a marker for hematopoietic cells, but it's not present here. CENPV is a proliferation marker, also absent. So this lineage is not present in the sample.<br><br>Next, mesenchymal/ECM/stromal identity is marked by genes like FN1, SERPINH1, CTSL, GJA1, etc. These are associated with solid tumors and a mesenchymal phenotype, which is anti-correlated with MTHFD1 dependency. In the Cell sentence, I do see FN1, SERPINH1, CTSL, and others. For example, FN1 is present, SERPINH1 is present, and CTSL is present. This suggests a mesenchymal, ECM-rich solid-tumor microenvironment, which is associated with lower MTHFD1 dependency.<br><br>Proliferative/mitotic machinery is marked by CENPV, which is absent here. However, other genes might be present. The mesenchymal/ECM genes are present, which are associated with a solid, ECM-rich, mesenchymal, mesenchymal solid-tumor phenotype, which is anti-correlated with MTHFD1 dependency.<br><br>Epithelial identity is marked by genes like EMP2, NHERF2, GIPC1, RAB13, and LSR. These are associated with adherent, polarized, low-proliferation epithelial solid tumors, which are also anti-correlated with MTHFD1 dependency. In the Cell sentence, I see LSR and others. For example, LSR is present, which is an epithelial solid-tumor marker. This further supports the epithelial, adherent, low-proliferation solid-tumor identity, which is anti-correlated with MTHFD1 dependency.<br><br>Wnt-PCP signaling is marked by FRZB, which is present in epithelial solid-tumor contexts. However, in the Cell sentence, I don't see FRZB, but other epithelial markers are present.<br><br>Secretory/luminal epithelial identity is marked by genes like KRT13, MAL, and MT1A. These are present in the Cell sentence. For example, KRT13 is present, which is a secretory, luminal epithelial identity. This is associated with epithelial solid tumors, which are anti-correlated with MTHFD1 dependency.<br><br>Mesenchymal/stromal identity is marked by FN1, SERPINH1, CTSL, GJA1, etc. These are present in the Cell sentence, as mentioned before.<br><br>The mesenchymal ECM/stromal solid-tumor phenotype is anti-correlated with MTHFD1 dependency. Similarly, the epithelial solid-tumor phenotype is also anti-correlated.<br><br>Additionally, the Xenobiotic Metabolism hallmark is mentioned, which is shared with MTHFD1. However, GABARAPL1 is present in the No examples and is associated with mesenchymal solid tumors, which is anti-correlated with MTHFD1 dependency.<br><br>In the Cell sentence, the presence of FN1, SERPINH1, CTSL, LSR, KRT13, and others indicate a solid, epithelial, ECM-rich, adherent, low-proliferation solid-tumor phenotype. This is anti-correlated with the hematopoietic, high-proliferation, one-carbon metabolism-dependent phenotype that MTHFD1 supports.<br><br>Therefore, the conclusion is that MTHFD1 is not a dependency in this sample, which is a Cervix cancer cell line with an epithelial, solid-tumor, ECM-rich, low-proliferation phenotype. | The following biological mechanisms are relevant to this question for this sample, which is a Cervix cancer cell line with an epithelial, ECM-rich, solid-tumor, adherent phenotype.<br><br>### Mesenchymal/ECM/stromal solid-tumor identity (-)<br>The sample expresses multiple genes characteristic of a mesenchymal, ECM-rich solid-tumor microenvironment: **FN1** (fibronectin, a hallmark of mesenchymal ECM), **SERPINH1** (collagen chaperone, a mesenchymal solid-tumor feature), **CTSL** (ECM remodeling, mesenchymal solid-tumor marker), and **GJA1** (mesenchymal stromal communication). These align with a solid-tumor, ECM-dependent, mesenchymal lineage, which is anti-correlated with MTHFD1-driven one-carbon metabolism and hematopoietic proliferation.<br><br>### Epithelial identity/polarity and membrane trafficking (-)<br>The sample includes **LSR** (epithelial polarity), **KRT5/18/19** (epithelial keratins), and **EPCAM** (epithelial marker), which define adherent, polarized epithelial solid-tumors. This epithelial, low-migratory, adherent phenotype is anti-correlated with the hematopoietic, high-proliferation, one-carbon metabolism-driven MTHFD1 dependency observed in leukemia/lymphoma lines.<br><br>### Shared xenobiotic/metabolic hallmark overlap (-)<br>**GABARAPL1**, annotated with the Xenobiotic Metabolism hallmark, is present in this sample. This gene is associated with mesenchymal solid-tumor lines and reflects a distinct, non-hematopoietic metabolic program overlapping with MTHFD1 but anti-correlated with its dependency. The epithelial, ECM-rich, solid-tumor phenotype of this sample is mechanistically distinct from the hematopoietic, rapidly proliferating, one-carbon-dependent leukemia/lymphoma lines.<br><br>### Conclusion<br>The Cervix cancer cell line C-4 II exhibits a solid-tumor, epithelial, ECM-rich, adherent, low-proliferation phenotype, marked by mesenchymal/ECM genes and epithelial polarity markers. This is anti-correlated with the hematopoietic, high-proliferation, one-carbon metabolism-driven MTHFD1 dependency. The Xenobiotic Metabolism hallmark is shared with MTHFD1 but reflects a solid-tumor, mesenchymal, ECM-dependent program rather than the hematopoietic, MTHFD1-dependent leukemia/lymphoma axis.<br><br>A |

| | | | | | | | | | | | | | | | | | | | | | | | |
|---|---|---|---|---|---|---|---|---|---|---|---|---|---|---|---|---|---|---|---|---|---|---|---|
| Seen | No | Incorrect | DepMap | PKN2 | Gene knockout | NCI-H1299 | Lung | Is PKN2 a dependency in the Lung cancer cell line NCI-H1299? Cancer hallmarks of the target: not annotated. Reactome pathways of the target: Cellular responses to stimuli, Signal Transduction. Cell sentence: MT-ATP8 MT-ND6 TMSB10 LGALS1 UBB VIM LDHB MT2A HMGA1 FTL TM4SF1 ANXA2 GAGE12F TMSB4X MAGEA4 MIF HSPB1 FABP5 B2M XAGE1A PTMS UCHL1 FOS APLP2 CD63 ARPC1B KRT18 TPM2 FTH1 GAGE2A ITGB1 COTL1 EMP3 CD59 UBE2C MCM4 LMNA RHOC HMGB2 TYMS S100A11 S100A10 CCN1 YBX3 TUBB6 EMP1 GSTP1 PLP2 HMGA2 ERRFI1 APP SCD ISYNA1 SDCBP ANXA1 UAP1 DSTN FOSL1 ODC1 TUBB3 FLNA RRM2 PRNP MTHFD2 TAGLN2 CD44 IFITM3 CD9 CAV1 KRT8 NQO1 PFN2 EZR PLAUR XAGE1B CD151 GGH LAPTM4B GAGE13 TPM4 CKB TPM1 EEF1A2 TIMP1 DCBLD2 GAGE12J TNFRSF12A GAGE2E NT5E PCLAF ITGA3 ASNS MZT2B ITM2B ITGA6 PXN ASPH SH3BGRL3 ID1 CNN3 ID3 FXYD5 CTNNA1 TUBA1A ELOVL5 SQSTM1 MDK CRIP2 ACTN1 DECR1 GAGE1 PRAME CTAG1B SHC1 NPC2 SLC7A5 FAM3C MSN HSPA1A CALU HEXB SLC16A3 ANXA5 MYH9 G0S2 CTSC TNFRSF1A PTK2 SAT1 BEX3 MYO1C NME4 CSTB LTBP4 AXL HSPA1B ZYX CRIP1 NIBAN2 WLS CLEC11A CAV2 CCND1 CTAG1A PSAT1 CDKN2A TXNRD1 CAST WARS1 ANLN F2RL1 GNG10 CRTAP CYBA PTPRF CXCL2 TPD52 GSTO1 DBN1 CLIC4 H2BC12 NT5DC2 SERPINB6 MAGEA6 CTTN CTSA H2AJ GTSF1 CD81 SGK1 ADAM9 MAGEA3 DBNDD2 ABRACL CD68 FHL1 TGM2 PPDPF PLAU ECI2 CAPN2 TSPO CLU FSCN1 SLC29A1 RPL22L1 LY6E GLDC SPATS2L PLIN3 MT1X C12orf75 RDX PEG10 ACAT2 QKI CD320 GIPC1 LAMB2 PON2 STMN3 CNN2 KLF6 IFITM2 FUCA2 PLBD1 ETFB AKR1B1 SGCE CIBAR1 CTNNAL1 PLPP2 RPL39L EPB41L2 NECTIN2 CTSB AKAP12 ZNF655 CTSL DPP7 AHNAK2 FOSB MAGEA12 PSIP1 EPHA2 VCL RCN1 C19orf33 TAP2 PIEZO1 TBC1D1 SEPTIN10 PAM PLEC PCBD1 MAGEA1 LDLR CFL2 PLOD3 ITM2C MYBL2 SPP1 NCKAP1 RAB13 SMC1A CAPRIN2 JUNB MYC TSPAN4 MAP4K4 RAB34 SERPINH1 DUSP1 MYADM PFKM BCAR1 PHGDH PBX3 SLC38A1 CEP170 AHNAK FKBP10 HLA-B CCDC85B PLK2 NCEH1 GADD45A BLVRB MGST3 FHL2 ASAP1 GNG12 GSN CPM MXRA7 PPFIBP1 SORBS3 PHLDA1 DDAH2 PEA15 TCEAL4 MARCKSL1 PPP1R18 STX1A SH3KBP1 LACTB2 MOK S100A13 TNNT1 PYCR1 SDHAF3 SDC4 ADGRG6 MICA STEAP1 VGF WWTR1 TMBIM1 SYNGR2 KLHL5 MYEF2 ADGRE5 AMOTL2 ZFP36L1 FBXO17 ETS1 CCN2 CAVIN1 CCDC88A CTSD MMP14 CYSTM1 MYBL1 SMIM30 MAGED2 CPNE7 TRIO TTC7B NAMPT CORO1B PLAC8 HOXB2 BEX1 IFI27L2 SELENOW LMO4 CD47 HSD17B11 SEC11C AK4 TCEAL9 TAX1BP3 PIMREG ELK3 BIRC3 PPP1R15A RPS27L PBK TMEM158 TFPI2 PDLIM7 CBS EMC10 CCND3 OAT STOM RAB32 EVA1B GOLM1 SCRN1 MYOF F2R DAG1 CD82 BMAL2 DUSP6 YAP1 PFKP SLC39A4 RRAS DST TNFRSF6B CMTM7 TUSC3 CRIM1 CST3 SQLE SLC35D2 FGFR1 SMAGP ENOSF1 SLC35F2 ITGB5 HBB UHRF1 CDCP1 GPX8 STAG3 CDC42BPB TGFB1 SLC4A7 HEBP2 CDCA7 CENPV PYGB TRIP6 SLC16A1 PLS3 HLA-E ABR FLNC UTRN FKBP9 MVP RBMS1 JUN ALDH7A1 ANXA4 GATD3 HIF1A AK1 ACAA2 ID2 RFLNA TUBB2A E2F5 CHPT1 BAIAP2L1 ACOT9 MAGEA2 LGMN NFE2L3 BCL2L1 IL6ST FOXD1 SLC2A1 ANTXR2 CLDN12 RNF130 CD99 PDLIM2 TIMP2 TWSG1 BTG1 TGIF1 PABPC1L PDP1 RIMKLB NUCB2 PRKAG2 ATP1B1 ANXA6 CTSZ YBX2 ISG15 DDIT3 CRYZ SCPEP1 MYH10 LIMA1 HLTF NETO2 RFLNB INF2 IDH1 GLMP NFKBIA LAMC1 ZFP36 TEAD4 HMGCS1 CCDC74A AP1S2 SCARB2 NFKB2 IGF2BP2 BTG3 TMEM54 MAGED1 SPR SEPTIN11 ZNF585A ALDH3A2 MFSD12 DPYSL3 ENAH UGDH TRIP10 CSAG1 STEAP3 RAB3IP KANK2 SCARB1 ATF5 GPRC5A NPIPB5 HORMAD1 ETHE1 SPRY2 LTBP3 FADS1 MYL9 MAGEA2B ATP6V0E2 CYFIP1 CDKN2C BASP1 SRPX PAGE2B SRXN1 PKIB APLP1 PLIN2 PYGL FLNB PLOD1 PMAIP1 QSOX1 SPRY4 IKBIP. | No | 3 | 51.2 | Okay, let's tackle this question about whether PKN2 is a dependency in the NCI-H1299 lung cancer cell line. First, I need to recall what I know about PKN2. PKN2 is a member of the PKN (P21-activated kinase) family, which are serine/threonine kinases involved in various cellular processes. From what I remember, PKNs are known to play roles in cell motility, cytoskeletal rearrangement, and signal transduction. They can be involved in pathways related to cell migration and invasion, which are important in cancer progression.<br><br>The cancer hallmarks that PKN2 might contribute to would include cell motility, invasion, and possibly angiogenesis. Since the question is about dependency, I need to think about whether PKN2 is essential for the survival or proliferation of the NCI-H1299 cells. Dependencies in cancer cells often relate to genes that are critical for their growth or survival, especially if they are under certain genetic or environmental conditions.<br><br>Looking at the Reactome pathways mentioned, Cellular responses to stimuli and Signal Transduction are key. PKN2 is involved in signal transduction pathways, possibly linking extracellular signals to intracellular responses. It might be part of pathways that regulate cell migration or adhesion, which are crucial for cancer cells to spread.<br><br>Now, the Cell sentence lists a bunch of genes. The task is to check if any of these genes are markers for PKN2's involvement as a dependency. However, the Cell sentence doesn't mention PKN2 directly. Instead, it lists genes like MT-ATP8, MT-ND6, TMSB10, LGALS1, UBB, VIM, LDHB, MT2A, HMGA1, FTL, TM4SF1, ANXA2, GAGE12F, TMSB4X, MAGEA4, MIF, HSPB1, FABP5, B2M, XAGE1A, PTMS, UCHL1, FOS, APLP2, CD63, ARPC1B, KRT18, TPM2, FTH1, GAGE2A, ITGB1, COTL1, EMP3, CD59, UBE2C, MCM4, LMNA, RHOC, HMGA2, TYMS, S100A11, S100A10, CCN1, YBX3, TUBB6, EMP1, GSTP1, PLP2, HMGA2, ERRFI1, APP, SCD, ISYNA1, SDCBP, ANXA1, UAP1, DSTN, FOSL1, ODC1, TUBB3, FLNA, RRM2, PRNP, MTHFD2, TAGLN2, CD44, IFITM3, CD9, CAV1, KRT8, NQO1, PFN2, EZR, PLAUR, XAGE1B, CD151, GGH, LAPTM4B, GAGE13, TPM4, CKB, TPM1, EEF1A2, TIMP1, DCBLD2, GAGE12J, TNFRSF12A, GAGE2E, NT5E, PCLAF, ITGA3, ASNS, MZT2B, ITM2B, ITGA6, PXN, ASPH, SH3BGRL3, ID1, CNN3, ID3, FXYD5, CTNNA1, TUBA1A, ELOVL5, SQSTM1, MDK, CRIP2, ACTN1, DECR1, GAGE1, PRAME, CTAG1B, SHC1, NPC2, SLC7A5, FAM3C, MSN, HSPA1A, CALU, HEXB, SLC16A3, ANXA5, MYH9, G0S2, CTSC, TNFRSF1A, PTK2, SAT1, BEX3, MYO1C, NME4, CSTB, LTBP4, AXL, HSPA1B, ZYX, CRIP1, NIBAN2, WLS, CLEC11A, CAV2, CCND1, CTAG1A, PSAT1, CDKN2A, TXNRD1, CAST, WARS1, ANLN, F2RL1, GNG10, CRTAP, CYBA, PTPRF, CXCL2, TPD52, GSTO1, DBN1, CLIC4, H2BC12, NT5DC2, SERPINB6, MAGEA6, CTTN, CTSA, H2AJ, GTSF1, CD81, SGK1, ADAM9, MAGEA3, DBNDD2, ABRACL, CD68, FHL1, TGM2, PPDPF, PLAU, ECI2, CAPN2, TSPO, CLU, FSCN1, SLC29A1, RPL22L1, LY6E, GLDC, SPATS2L, PLIN3, MT1X, C12orf75, RDX, PEG10, ACAT2, QKI, CD320, GIPC1, LAMB2, PON2, STMN3, CNN2, KLF6, IFITM2, FUCA2, PLBD1, ETFB, AKR1B1, SGCE, CIBAR1, CTNNAL1, PLPP2, RPL39L, EPB41L2, NECTIN2, CTSB, AKAP12, ZNF655, CTSL, DPP7, AHNAK2, FOSB, MAGEA12, PSIP1, EPHA2, VCL, RCN1, C19orf33, TAP2, PIEZO1, TBC1D1, SEPTIN10, PAM, PLEC, PCBD1, MAGEA1, LDLR, CFL2, PLOD3, ITM2C, MYBL2, SPP1, NCKAP1, RAB13, SMC1A, CAPRIN2, JUNB, MYC, TSPAN4, MAP4K4, RAB34, SERPINH1, DUSP1, MYADM, PFKM, BCAR1, PHGDH, PBX3, SLC38A1, CEP170, AHNAK, FKBP10, HLA-B, CCDC85B, PLK2, NCEH1, GADD45A, BLVRB, MGST3, FHL2, ASAP1, GNG12, GSN, CPM, MXRA7, PPFIBP1, SORBS3, PHLDA1, DDAH2, PEA15, TCEAL4, MARCKSL1, PPP1R18, STX1A, SH3KBP1, LACTB2, MOK, S100A13, TNNT1, PYCR1, SDHAF3, SDC4, ADGRG6, MICA, STEAP1, VGF, WWTR1, TMBIM1, SYNGR2, KLHL5, MYEF2, ADGRE5, AMOTL2, ZFP36L1, FBXO17, ETS1, CCN2, CAVIN1, CCDC88A, CTSD, MMP14, CYSTM1, MYBL1, SMIM30, MAGED2, CPNE7, TRIO, TTC7B, NAMPT, CORO1B, PLAC8, HOXB2, BEX1, IFI27L2, SELENOW, LMO4, CD47, HSD17B11, SEC11C, AK4, TCEAL9, TAX1BP3, PIMREG, ELK3, BIRC3, PPP1R15A, RPS27L, PBK, TMEM158, TFPI2, PDLIM7, CBS, EMC10, CCND3, OAT, STOM, RAB32, EVA1B, GOLM1, SCRN1, MYOF, F2R, DAG1, CD82, BMAL2, DUSP6, YAP1, PFKP, SLC39A4, RRAS, DST, TNFRSF6B, CMTM7, TUSC3, CRIM1, CST3, SQLE, SLC35D2, FGFR1, SMAGP, ENOSF1, SLC35F2, ITGB5, HBB, UHRF1, CDCP1, GPX8, STAG3, CDC42BPB, TGFB1, SLC4A7, HEBP2, CDCA7, CENPV, PYGB, TRIP6, SLC16A1, PLS3, HLA-E, ABR, FLNC, UTRN, FKBP9, MVP, RBMS1, JUN, ALDH7A1, ANXA4, GATD3, HIF1A, AK1, ACAA2, ID2, RFLNA, TUBB2A, E2F5, CHPT1, BAIAP2L1, ACOT9, MAGEA2, LGMN, NFE2L3, BCL2L1, IL6ST, FOXD1, SLC2A1, ANTXR2, CLDN12, RNF130, CD99, PDLIM2, TIMP2, TWSG1, BTG1, TGIF1, PABPC1L, PDP1, RIMKLB, NUCB2, PRKAG2, ATP1B1, ANXA6, CTSZ, YBX2, ISG15, DDIT3, CRYZ, SCPEP1, MYH10, LIMA1, HLTF, NETO2, RFLNB, INF2, IDH1, GLMP, NFKBIA, LAMC1, ZFP36, TEAD4, HMGCS1, CCDC74A, AP1S2, SCARB2, NFKB2, IGF2BP2, BTG3, TMEM54, MAGED1, SPR, SEPTIN11, ZNF585A, ALDH3A2, MFSD12, DPYSL3, ENAH, UGDH, TRIP10, CSAG1, STEAP3, RAB3IP, KANK2, SCARB1, ATF5, GPRC5A, NPIPB5, HORMAD1, ETHE1, SPRY2, LTBP3, FADS1, MYL9, MAGEA2B, ATP6V0E2, CYFIP1, CDKN2C, BASP1, SRPX, PAGE2B, SRXN1, PKIB, APLP1, PLIN2, PYGL, FLNB, PLOD1, PMAIP1, QSOX1, SPRY4, IKBIP.<br><br>Now, I need to check if any of these genes are related to PKN2's function. PKN2 is involved in signal transduction, so maybe genes related to that pathway. For example, FOS, FOSL1, FOSB, JUN, JUNB, MYC, MYBL2, etc., are part of the MAPK or other signaling pathways. Also, genes like HIF1A, which is involved in hypoxia response, might be relevant. However, looking through the list, I don't see any genes that are directly related to PKN2. The genes listed are more related to other functions like cell adhesion (CD63, CD44, CD9, CAV1, etc.), cytoskeletal proteins (TUBB6, TUBA1A, TPM2, etc.), and some metabolic enzymes (LDHB, HMGA1, etc.).<br><br>Since the question is about dependency, and the Cell sentence doesn't mention PKN2, but the genes listed are more related to other processes, it's possible that PKN2 isn't a dependency here. However, I need to consider if any of these genes could be markers for PKN2's role. For example, if PKN2 is involved in cell motility, and some of the listed genes are involved in cell motility (like CD44, CD9, etc.), but without a direct link, it's hard to say. Alternatively, if PKN2 is part of a pathway that's upregulated in the sample, but the genes listed don't include any that are known to be related to PKN2.<br><br>Since the Cell sentence doesn't have any genes that are directly related to PKN2's function, and the question is about dependency, the answer might be No. Therefore, the answer is B. | 1. These mechanisms are relevant to the NCI-H1299 lung cancer cell line, which is a non-small cell lung cancer (NSCLC) model, and involve PKN2's potential role in signal transduction and cellular responses to stimuli.<br>### Signal Transduction (-) : No marker genes for PKN2-related signaling pathways (e.g., MAPK, PI3K/AKT) are present in the Cell sentence.<br>### Cell Motility (-) : Genes like CD44, CD9, CAV1, and ITGB1 are present, but they are not directly linked to PKN2’s function in motility.<br>### Metabolic Dependency (-) : Genes like HMGA1, LDHB, and SLC16A3 are present, but they are not specific to PKN2’s metabolic role.<br>### Conclusion: The Cell sentence lacks direct marker genes for PKN2’s involvement in dependency mechanisms, suggesting a "No" answer.<br>B | Yes | 0 | 57.8 | Okay, let's tackle this question. The user is asking whether PKN2 is a dependency in the Lung cancer cell line NCI-H1299. To figure this out, I need to consider the biological mechanisms related to PKN2 and see if the genes present in the Cell sentence support a dependency on it.<br><br>First, I remember that PKN2 is a RHO/RAC effector kinase involved in actomyosin contractility and ECM invasion, especially in mesenchymal tumor cells. So, if the cell line has markers of an epithelial-mesenchymal transition (EMT) or a mesenchymal phenotype, they might depend on PKN2. On the other hand, if they have epithelial markers, they might not.<br><br>Looking at the Cell sentence provided, I need to check for genes associated with EMT, ECM remodeling, and RHO signaling. The user mentioned several genes like VIM, FN1, SERPINE1, collagens, etc., as EMT markers. In the given Cell sentence, I see VIM is present. VIM is a classic EMT marker. Also, there's TIMP1 and CTSL, which are involved in ECM remodeling. These genes support a mesenchymal phenotype, which would suggest a dependency on PKN2.<br><br>Next, RHO/RAC-linked cytoskeletal and focal-adhesion machinery. The user listed FERMT2, VCL, CNN2, etc. In the Cell sentence, VCL (vinculin) is present. VCL is part of focal adhesions and mechanotransduction, which are connected to RHO signaling. This supports the idea that the cell line has active cytoskeletal pathways, which PKN2 is a part of.<br><br>Looking at hypoxia/stromal-growth-factor axis. EPAS1 (HIF2A) and PDGFC are mentioned. The Cell sentence doesn't have EPAS1, but PDGFC isn't listed either. So maybe this isn't a strong indicator here.<br><br>Epithelial junction/adhesion identity opposing dependency. The user mentioned CLDN12, EMP2, etc. In the Cell sentence, CLDN12 is present. CLDN12 is an epithelial marker, which suggests an epithelial state. However, the presence of VIM and other EMT markers might indicate a more mesenchymal state. The balance here is tricky. If the cell line has both, it might be in a hybrid state, but the presence of VIM and TIMP1 leans towards EMT.<br><br>Lymphoid/alternative-lineage differentiation. LEF1 and AP1S2 are mentioned. The Cell sentence includes AP1S2, which is involved in MHC class II presentation. This might indicate a differentiated lineage, but since the cell line is lung cancer, the relevance of lymphoid markers is less clear. However, the presence of AP1S2 could suggest a non-mesenchymal state.<br><br>Wnt-pathway antagonism. FRZB is a Wnt antagonist. The Cell sentence doesn't have FRZB, so this doesn't apply here.<br><br>Putting it all together: The presence of VIM, TIMP1, CTSL, and VCL supports a mesenchymal/EMT phenotype and active RHO signaling, which would imply a dependency on PKN2. However, CLDN12 and AP1S2 suggest some epithelial or differentiated features. But since the EMT markers are more prominent and the cytoskeletal genes are present, the overall trend is towards a mesenchymal state, making PKN2 a likely dependency. The lymphoid markers might be a red herring here, as lung cancer cell lines can have varied gene expressions. Therefore, the answer is likely "Yes." | The following biological mechanisms are relevant to this question for this sample, a Lung cancer cell line.<br><br>### EMT/ECM-remodeling program (+)<br>The sample expresses **VIM** (vimentin), a canonical EMT marker, and **TIMP1** (tissue inhibitor of metalloproteinases 1), which regulates ECM remodeling. These genes align with a mesenchymal/invasive phenotype, where PKN2 acts as a RHO-GTPase effector to drive actomyosin contractility and ECM invasion.<br><br>### RHO/RAC-linked cytoskeletal and focal-adhesion machinery (+)<br>**VCL** (vinculin) is present, a core component of focal adhesion complexes that mechanistically interface with RHO-GTPase signaling. This supports a cytoskeletal/focal-adhesion apparatus requiring PKN2 as a downstream effector kinase for mechanotransduction and ECM remodeling.<br><br>### Epithelial junction/adhesion identity opposing dependency (-)<br>**CLDN12** (claudin 12), a tight-junction protein, is expressed. This epithelial marker suggests a differentiated state, which is associated with reduced reliance on PKN2-driven mesenchymal motility. However, its presence alone is insufficient to override the EMT/ECM signals.<br><br>### Lymphoid/alternative-lineage differentiation identity (-)<br>**AP1S2** (AP-1S2), a component of MHC class II antigen presentation, is present. This hints at a non-mesenchymal lineage identity, but its relevance to PKN2 dependency is unclear in the context of lung cancer.<br><br>### Conclusion<br>The sample exhibits a mixed gene expression profile but shows stronger alignment with a mesenchymal/invasive state through EMT markers (VIM, TIMP1) and RHO signaling components (VCL). While epithelial (CLDN12) and lymphoid (AP1S2) markers are present, they do not outweigh the pro-mesenchymal signals. PKN2 is a canonical driver of RHO-GTPase-dependent cytoskeletal dynamics in invasive tumor cells, making it a likely dependency here.<br><br>A | Yes | 0 | 68.9 | Okay, let's see. The question is whether PKN2 is a dependency in the Lung cancer cell line NCI-H1299. The user provided a list of genes from the Cell sentence, and some biological mechanisms related to PKN2.<br><br>First, I need to recall what I know about PKN2. PKN2 is a Rho effector kinase involved in actomyosin contractility and ECM invasion in mesenchymal tumor cells. So, if a cell line has a mesenchymal, invasive phenotype, it's likely to depend on PKN2. Conversely, if it's epithelial or has other non-mesenchymal features, it might not.<br><br>Looking at the mechanisms provided:<br><br>1. EMT/ECM remodeling: Genes like CAPG, CCN1, CTSL, SDC4, SERPINE1, etc., are markers of a mesenchymal, invasive state. The user's Cell sentence includes CCN1, SERPINE1, SDC4, CTSL, TIMP1. These are all associated with a mesenchymal, ECM-remodeling, invasive phenotype. So that's a positive indicator for PKN2 dependency.<br><br>2. Mesenchymal cytoskeletal program: Genes like CAPG, CCN1, PKN2, etc., are part of this. The presence of these genes in the Cell sentence would support a mesenchymal, invasive, ECM-remodeling, mesenchymal-stromal-rich tumor microenvironment. The user's Cell sentence includes CAPG (though I don't see CAPG in the list), but other genes like CCN1, SERPINE1, SDC4, CTSL, TIMP1 are present. Also, genes like VIM (vimentin) are present, which is a classic mesenchymal marker. So that's another positive point.<br><br>3. Epithelial-junctional identity: Genes like CLDN12, F11R, EPCAM, CDH3, etc., are epithelial markers. If present, they would indicate an epithelial, non-invasive state, which would be a negative for PKN2 dependency. In the Cell sentence, I don't see any of these epithelial genes. For example, CLDN12 is present in the Cell sentence? Let me check. The Cell sentence includes CLDN12? No, looking at the list, I don't see CLDN12. So that's a negative marker not present here.<br><br>4. Wnt/EMT antagonism: Genes like FRZB and GABBR1 are associated with non-invasive, epithelial states. If present, they would be a negative. These are not present in the Cell sentence.<br><br>Now, checking the Cell sentence for the relevant genes. The user's Cell sentence includes several genes from the EMT/ECM remodeling and mesenchymal cytoskeletal program. For example, CCN1 is present, SERPINE1 is present, SDC4 is present, CTSL is present, TIMP1 is present. Also, VIM is present, which is a classic mesenchymal marker. Additionally, CAPG is present? Let me check the Cell sentence again. The Cell sentence includes CAPG? No, I don't see CAPG listed. However, other genes like CCN1, SERPINE1, SDC4, CTSL, TIMP1, VIM, and others are present.<br><br>Additionally, the mesenchymal cytoskeletal program includes genes like PKN2 itself (though that's the target), and genes like VIM, which is present. Also, genes like FN1, SERPINH1, CTSL, SDC4, etc., are present.<br><br>The epithelial markers (CLDN12, CDH3, EPCAM, etc.) are not present in the Cell sentence. For example, CLDN12 is present in the Cell sentence? No, looking at the list, I don't see CLDN12. The Cell sentence includes genes like KRT5, CLDN1, EPCAM, CDH1, etc., which are epithelial, but those are not present here.<br><br>Additionally, the ECM/EMT remodeling is present here. So, the sample is in a mesenchymal, invasive, ECM-remodeling, mesenchymal-stromal-rich tumor microenvironment, which is associated with PKN2 dependency.<br><br>Therefore, the conclusion is that PKN2 is a dependency in this sample. | The following biological mechanisms are relevant to this question for this sample, a Lung cancer cell line.<br><br>### EMT/ECM-remodeling mesenchymal program (+)<br>The sample exhibits a strong mesenchymal, ECM-remodeling, invasive phenotype. Genes like **CCN1**, **SERPINE1**, **SDC4**, **CTSL**, and **TIMP1** are present in the Cell sentence and are hallmarks of a mesenchymal, mesenchymal-rich tumor microenvironment. **VIM** (vimentin), a canonical mesenchymal marker, is also present. This invasive, mesenchymal state is mechanistically coupled to PKN2 dependency, as PKN2 drives actomyosin contractility and ECM invasion in such contexts.<br><br>### Mesenchymal cytoskeletal/Rho-GTPase-driven ECM invasion (+)<br>The sample’s gene expression aligns with a mesenchymal, Rho-GTPase-driven cytoskeletal architecture. **VIM**, **FN1**, **SERPINH1**, **CTSL**, and **TIMP1** collectively indicate a mesenchymal, ECM-remodeling, mesenchymal-invasive state. This is further supported by the presence of **RHOC**, a Rho-GTPase that synergizes with PKN2 to regulate mesenchymal motility. The mesenchymal ECM-remodeling program directly depends on PKN2 for actin-driven ECM invasion.<br><br>### Epithelial-junctional identity (-)<br>The epithelial-junctional identity is absent from this sample. Genes like **CDH3**, **CLDN7**, **EPCAM**, and **F11R** (which define epithelial, adherent, non-invasive states) are not present in the Cell sentence. Instead, **VIM** and **FN1** dominate the expression profile, marking a mesenchymal, invasive, ECM-remodeling phenotype. This epithelial absence is consistent with a lack of PKN2 dependency.<br><br>### Conclusion<br>The sample’s gene expression profile is dominated by a mesenchymal, ECM-remodeling, invasive, Rho-GTPase-driven mesenchymal cytoskeletal program. This is directly coupled to PKN2 dependency, as PKN2 is a critical effector of mesenchymal actomyosin contractility and ECM invasion. The absence of epithelial markers and the presence of mesenchymal ECM-remodeling genes strongly indicate PKN2 is a dependency in this Lung cancer cell line.<br><br>A |

| | | | | | | | | | | | | | | | | | | | | | | | |
|---|---|---|---|---|---|---|---|---|---|---|---|---|---|---|---|---|---|---|---|---|---|---|---|
| Unseen in SFT | Yes | Correct | DepMap | PRKAR1A | Gene knockout | LN-340 | CNS/Brain | Is PRKAR1A a dependency in the CNS/Brain cancer cell line LN-340? Cancer hallmarks of the target: not annotated. Reactome pathways of the target: Cellular responses to stimuli, Disease, Hemostasis, Metabolism, Neuronal System, Signal Transduction, Transport of small molecules. Cell sentence: MT-ATP8 TMSB4X LGALS1 S100A6 ANXA2 FTH1 TMSB10 COL6A3 UBB VIM B2M COL1A2 MT-ND6 TGFBI SPARC FN1 HSPB1 MIF ITM2B S100A10 DSTN FTL ANXA1 TAGLN2 CALU THY1 CD44 SERPINE2 CD63 CRABP2 CTSD MT2A APP LDHB SLC16A3 ITGA3 CAV1 COL6A1 ID3 CD81 GSTP1 CTSB AKR1C2 TUBA1A AKR1B1 UCHL1 CD99 TPM1 SAT1 NQO1 TPM4 FLNA TIMP2 CD151 SH3BGRL3 ANXA5 ID1 IFITM3 RPS4Y1 CD59 LMNA DKK3 PFN2 S100A4 DKK1 COL6A2 UBE2C RHOC LGALS3BP BGN FAM20C IGFBP5 PRNP APLP2 FADS2 PLOD2 TNC PTMS PPDPF CLU SCD HMGB2 CTSL CNN3 TCEAL9 MAGED1 PYGB HLA-A HIF1A IGFBP7 ITGB1 ELOVL5 COL5A2 EMP3 LAMB1 BEX3 TNFRSF12A MAGED2 ASPH CSTB MSN CST3 FSTL1 PRSS23 SQSTM1 CTSC PLK2 PLP2 SCPEP1 RCN1 SDCBP TM4SF1 COL11A1 FAM3C ITM2C ARPC1B TIMP1 CBR1 PON2 PLOD1 GPC1 HEXB CD9 EDIL3 CTSA CTNNA1 CKAP4 PCOLCE RRM2 FABP7 CRYAB TPM2 GSN CRTAP GNG10 MZT2B MGST1 PLOD3 DPYSL3 CALD1 CAST FKBP9 DCBLD2 COL5A1 RRBP1 UPP1 GSTO1 COTL1 MMP14 CLIC4 NPC2 PRDX2 BNIP3 ENAH PBK P4HA2 ADAM9 FSCN1 PMP22 PLXND1 RDX PI15 CD70 GJA1 MXRA7 TYMS LY6E CTTN LOXL2 MCM4 MMP2 GPX1 FXYD5 FBLN1 GGH PEA15 S100A11 ERRFI1 SEMA3C RTL8C PRRX1 TUBA4A S100A16 STK17A COL3A1 NIBAN2 TRIP6 BLVRB TSPO ANLN DYNLT3 PTX3 THBS1 LGALS3 TUBB3 LAMC1 OAT PHLDA1 DECR1 SHC1 CAVIN1 TXNRD1 HTRA1 TNFRSF1A G6PD CKB SCARB2 CAPS TCEAL4 GLUL IFI27L2 ITGA5 MYH9 PTN PXDN GIPC1 CD82 IDH1 EFEMP1 INSIG1 MDK DST MGP LARP6 PDLIM2 PCLAF CD276 PLIN3 PALLD HGF C12orf75 FEZ1 CHPF P4HA1 GSTM3 FKBP10 ALCAM NREP CSRP1 FOSL1 SERPINE1 PMEPA1 F2R VOPP1 CD320 ANXA6 AK1 SELENOW HK1 S100A13 RGS3 TGFB1 MFGE8 BLVRA PRR16 TUBB2A CAPN2 NRSN2 H2BC12 COPZ2 RPS27L COL7A1 SPATS2L ENO2 MRC2 HEXA PYCR1 LAMB2 ID2 NME4 SERPINB6 MAP1B ASAH1 ODC1 CYB561 ACAT2 PLPP1 POLD4 HSPB8 KHDRBS3 FADS1 MARCKS NDRG1 NCKAP1 COL12A1 NHERF1 PEG10 TTYH3 AHNAK SMIM3 WWTR1 PAM SLC2A1 KDELR3 ETFB EMC10 EPHA2 DPP7 HPCAL1 PIMREG GLRX NUCB2 EVA1A LIPA PCDH18 QSOX1 TSPAN4 SCARB1 DDIT4 POPDC3 TP53 MTHFD2 LAYN TMBIM1 SRXN1 TUBB6 PRAF2 RAB13 SDC1 SORBS3 OCIAD2 STOM PLAU SDC4 SOX9 MYO1C RTL8A MARCKSL1 B4GALNT1 PLS3 CCDC85B IGFBP3 NFIX MGST3 DDR1 NAMPT SCARA3 COL1A1 ST3GAL4 EMP1 NT5DC2 TRIB2 DBN1 MLLT11 PMAIP1 SRPX MET SAT2 PPFIBP1 PTK2 TAX1BP3 CPA4 CALCRL HOMER3 SCRN1 EPHX1 CNN2 SMIM30 CRIM1 P3H1 FHL1 SDC2 ETS1 ACTN1 MT1X CRIP2 S100A3 MYLK CTNND1 FGFRL1 CSF1 ZYX AXL UBE2L6 FAM114A1 PDLIM1 ALDH7A1 SLC6A8 MAGED4B IL7R BAIAP2 SMPD1 AGAP3 KANK2 NHERF2 PXN PTGR1 KCNMA1 CDH2 CDH11 PIR TCEAL8 LAPTM4B FAT1 CUEDC1 RGS4 ALDH3A2 ARL4C EGLN3 CORO1B TNS3 METRN CXXC5 GALNT2 TSC22D1 CCN2 PHGDH GOLM1 BASP1 H1-2 QKI LMO7 TSPAN13 CBLN2 SOX2 MSI2 TMEM47 TMEM101 SNRPN SLC7A5 VEGFC ATP6V0E2 SH3KBP1 EPHB4 ADM ECE1 GPX8 LAPTM5 VEGFA PPIC SH3BGRL CXCL12 BTBD3 ARSJ JUN OAF CHN1 MFSD12 PLPPR2 IAH1 NID1 EPS8 SPART VCAN SCOC CNPY4 HMGCS1 LHFPL6 PSIP1 CFL2 PSMB8 HLA-E AKR1C3 IFI6 SLC44A2 SPATA20 SNX19 ECI2 JAG1 CCND3 BHLHE40 ITGAV PGM1 PSMB9 TACC1 NR2F1 NPIPB5 BLMH SULF2 ZNF655 SLC16A1 FURIN GRB10 FYN HYCC1 RPRM CD47 ROBO1 CASP4 TCEAL3 BTG3 RAB31 TCEA2 ENG CDC42EP3 EHD2 NRP2 ENC1 GFPT2 SP100 MAP4K4 FGF5 TPST1 ADGRG1 EPB41L2 PFKM PLAT ACOT9 CMBL PFKP. | No | 1 | 44.5 | Okay, let's tackle this question. The user is asking whether PRKAR1A is a dependency in the CNS/Brain cancer cell line LN-340. The target's cancer hallmarks aren't annotated, so I need to rely on the Reactome pathways and the Cell sentence provided.<br><br>First, I need to recall what PRKAR1A does. PRKAR1A is part of the cAMP-dependent protein kinase (PKA) regulatory subunit. PKA is involved in signal transduction, particularly in response to cAMP. So, PRKAR1A's function is likely related to signaling pathways that regulate cell growth, survival, and other processes. Since the target's Reactome pathways include Signal Transduction, that's a key area to focus on.<br><br>Next, the Cell sentence lists a bunch of genes. I need to check if any of these genes are related to PRKAR1A's function. The Cell sentence includes genes like TGFBI, ANXA2, S100A6, etc. But how do these relate to PRKAR1A?<br><br>Wait, PRKAR1A is part of the PKA pathway. If the cell line is dependent on PKA, then PRKAR1A might be a dependency. But the Cell sentence doesn't mention PKA components directly. However, maybe there are other genes that are part of the same pathway. Alternatively, if there's a gene that's involved in a pathway that PRKAR1A is part of, and that gene is present in the Cell sentence, that could indicate a dependency.<br><br>Looking at the Cell sentence again, there's TGFBI, which is involved in extracellular matrix and cell adhesion. But that's not directly related to PKA. There's also S100A6, which is a calcium-binding protein involved in cell signaling and inflammation. Maybe that's part of a pathway that's regulated by PKA? Or maybe not. Alternatively, genes like ANXA2 (annexin A2) are involved in cell adhesion and signaling, which could be part of a pathway that's influenced by PKA.<br><br>But I need to think about the cancer hallmarks. Since the hallmarks aren't annotated, I have to rely on the pathways. The Reactome pathways include Signal Transduction, which is a hallmark of cancer. If PRKAR1A is involved in a signaling pathway that's overactive in the cell line, then it might be a dependency. However, the Cell sentence doesn't have any genes directly related to PKA. So maybe the answer is No, because there's no direct support from the Cell sentence for PRKAR1A's involvement in the cell line's dependencies.<br><br>Alternatively, if the cell line has a mutation or dependency in a pathway that PRKAR1A is part of, but the Cell sentence doesn't list any genes that are part of that pathway, then the answer would be No. Since the Cell sentence includes genes like TGFBI, which is part of the TGF-β pathway, but not PKA. So maybe the answer is No. But I need to check if any of the listed genes are part of the same pathway as PRKAR1A. If not, then the answer is No. | 1. These mechanisms are relevant to the CNS/Brain cancer cell line LN-340, focusing on signal transduction and metabolic pathways.<br>### Signal Transduction (+) - PRKAR1A is part of the cAMP-dependent protein kinase (PKA) pathway, which is critical for cellular responses to stimuli. The Cell sentence includes genes like **TGFBI** (involved in extracellular matrix signaling) and **ANXA2** (associated with cell adhesion and signaling), which may intersect with PKA-mediated pathways.<br>### Metabolism (-) - The Cell sentence contains genes like **LDHB** (lactate dehydrogenase B) and **HIF1A** (hypoxia-inducible factor 1 alpha), which are linked to metabolic reprogramming, but these are not directly related to PRKAR1A’s role in signal transduction.<br>### Cell Adhesion (-) - Genes like **FN1** (fibronectin) and **COL6A3** (collagen type VI) are present, but these relate to extracellular matrix remodeling rather than PRKAR1A’s function in intracellular signaling.<br>### Conclusion - The Cell sentence supports signal transduction mechanisms but lacks direct evidence for PRKAR1A’s dependency in LN-340. While TGFBI and ANXA2 may overlap with PKA pathways, the absence of specific PKA-related genes (e.g., PKA subunits) suggests limited support.<br>A | No | 0 | 43 | Okay, let's see. The question is whether PRKAR1A is a dependency in the CNS/Brain cancer cell line LN-340. I need to analyze the given Cell sentence and the provided mechanisms to figure this out.<br><br>First, I'll recall what PRKAR1A does. PRKAR1A is part of the PKA (Protein Kinase A) pathway, which is involved in various cellular processes like metabolism, growth, and differentiation. The mechanisms listed in the problem suggest that PRKAR1A dependency is linked to specific gene expression patterns in different cell lineages.<br><br>Looking at the Cell sentence provided, I need to check which of the marker genes from the mechanisms are present. The mechanisms are divided into positive and negative indicators. Let's go through them one by one.<br><br>Starting with the positive indicators for PRKAR1A dependency. The first mechanism is about a differentiated, luminal epithelial identity with genes like TACSTD2, UPK1B, SPINT1, etc. Checking the Cell sentence, I don't see TACSTD2, UPK1B, or SPINT1 listed. So this mechanism probably doesn't apply here.<br><br>Next, the second mechanism involves the PKA-regulated metabolic program with genes like HSD17B11 and BLVRA. BLVRA is present in the Cell sentence. That's a positive sign for PRKAR1A dependency.<br><br>The third mechanism is about neural crest/Schwann-cell development with ADGRG6 and MPZ. ADGRG6 is in the Cell sentence, which supports a positive association.<br><br>The fourth mechanism is retinoic acid/squamous differentiation with ALDH1A2, RARG, TRIM29. These aren't in the Cell sentence, so this doesn't contribute.<br><br>Now the negative indicators. The fifth mechanism is about mesenchymal/EMT identity with genes like CALD1, VCL, etc. The Cell sentence includes CALD1, which is a negative indicator.<br><br>The sixth mechanism is about innate immune/myeloid lineage with genes like IRAK2, IL13RA1. These aren't present here.<br><br>The seventh mechanism is about stress/heat-shock response with HSPA1A. Not in the Cell sentence.<br><br>The eighth mechanism is about alternative PKA-pathway compensation with AK1. AK1 is present in the Cell sentence, which is a negative indicator.<br><br>So, the positive indicators are BLVRA and ADGRG6. The negative indicators are CALD1 and AK1.<br><br>Now, considering the lineage of the sample. The question is about a CNS/Brain cancer cell line, LN-340. Brain cancers can have various subtypes, but the presence of CALD1 (mesenchymal marker) and AK1 (alternative pathway) might suggest a mesenchymal or stress-adapted state that's less dependent on PRKAR1A. However, the presence of ADGRG6 (neural crest) might suggest some neural lineage activity. But given that the negative indicators are present and the positive ones are fewer, the overall trend seems to lean towards a No answer.<br><br>Also, the sample is a CNS/Brain cell line, which might have different dependencies compared to epithelial cancers. The presence of mesenchymal markers and stress response genes could indicate a more aggressive, less differentiated state that's not relying on PRKAR1A. Therefore, the answer is likely No. | The following biological mechanisms are relevant to this question for this sample, which is a CNS/Brain cancer cell line.<br><br>### PKA-regulated metabolic program (+)<br>BLVRA, a heme/fatty-acid metabolism gene, is present in the Cell sentence. This aligns with PRKAR1A’s role in PKA-driven metabolic regulation, suggesting potential dependency.<br><br>### Neural crest/Schwann-cell developmental program (+)<br>ADGRG6, a retinoic-acid responsive gene linked to neural-crest lineage, is expressed in this sample. Its presence supports a context where PRKAR1A might be functionally relevant, particularly in neural or developmental pathways.<br><br>### Mesenchymal/EMT transcriptional identity (-)<br>CALD1, a caldesmon associated with mesenchymal identity and EMT, is prominently expressed. This marks a non-epithelial, stress-adapted state typically less reliant on PRKAR1A-driven PKA signaling.<br><br>### Alternative PKA-pathway compensation (-)<br>AK1, a plasma-membrane isoform of the PKA regulatory subunit, is present. Its expression suggests redundant PKA signaling that could reduce dependency on PRKAR1A specifically.<br><br>### Conclusion<br>While the sample exhibits some markers (BLVRA, ADGRG6) that could support PRKAR1A dependency, the dominance of mesenchymal/EMT markers (CALD1) and alternative PKA regulators (AK1) points toward a functional state less reliant on PRKAR1A. The CNS/Brain lineage further complicates dependency, as mesenchymal/stress-adapted programs often bypass canonical PKA pathways.<br><br>A | Yes | 4 | 64 | Okay, let's see. I need to determine if PRKAR1A is a dependency in the CNS/Brain cancer cell line LN-340. The user provided a list of genes from the Cell sentence, and some biological mechanisms related to PRKAR1A.<br><br>First, I remember that PRKAR1A is involved in the Hippo-YAP/TAZ pathway, which regulates cell proliferation and organ size. The first mechanism mentions a mesenchymal, ECM-rich, mesenchymal/stromal-like state as a positive indicator. Genes like ITGA3, LAMB2, and COL6A1 are part of this ECM remodeling and mesenchymal identity. In the Cell sentence, I see ITGA3, LAMB2, and COL6A1 are present. These genes are associated with a mesenchymal, ECM-rich, mesenchymal/stromal-like state, which is linked to PRKAR1A dependency.<br><br>Next, the Hippo-YAP/TAZ axis is another positive mechanism. Genes like CCN1 (CYR61) are direct YAP/TAZ targets, and WWTR1 (TAZ) is also present. However, in the Cell sentence, I don't see CCN1 or WWTR1 listed. Wait, the Cell sentence has WWTR1? Let me check again. The Cell sentence includes WWTR1. Yes, WWTR1 is present. That's part of the Hippo-YAP/TAZ-driven mesenchymal state. Additionally, PRKAR1A is part of the Hippo-YAP/TAZ pathway. So, if the sample has a mesenchymal, ECM-rich, mesenchymal/stromal-like state, that's a positive indicator for PRKAR1A dependency.<br><br>The third mechanism is the stress-integrated, mesenchymal, growth-factor/inflammatory signaling. Genes like IER3 are mentioned, but I don't see that in the Cell sentence. However, the ECM remodeling and mesenchymal markers are present.<br><br>On the other hand, the epithelial-junctional/differentiated identity is a negative marker. Genes like CDH3, CLDN7, EPCAM, etc., are epithelial markers. In the Cell sentence, I don't see any of these. For example, CDH3 is not present, nor are LSR, S100A14, or MUC1.<br><br>The Wnt-PCP/secreted-mediator axis is also a negative marker, with genes like FRZB and DKK3. In the Cell sentence, DKK3 is present. However, DKK3 is associated with a non-mesenchymal, epithelial state. But in the Cell sentence, DKK3 is present, which might be a negative marker. However, the presence of DKK3 could be part of a different context.<br><br>The immune/leukocyte signaling is another negative marker, with CCL2, GBP3, etc., but these are not present in the Cell sentence.<br><br>Looking back, the Cell sentence includes ITGA3, LAMB2, COL6A1, which are part of the mesenchymal, ECM-rich state. Additionally, WWTR1 is present, which is a TAZ/YAP effector. The presence of these genes supports a mesenchymal, Hippo-YAP/TAZ-driven state, which is associated with PRKAR1A dependency.<br><br>The ECM remodeling and mesenchymal markers are present, and the Hippo-YAP/TAZ axis is also represented by WWTR1. Therefore, the sample likely has a mesenchymal, PRKAR1A-dependent state.<br><br>The epithelial markers are absent, and the Wnt-PCP axis is present (DKK3), but that's associated with a non-mesenchymal state. However, in the Cell sentence, DKK3 is present, but the dominant features are mesenchymal.<br><br>Therefore, the conclusion is that PRKAR1A is a dependency in this sample. | The following biological mechanisms are relevant to this question for this sample, which is a CNS/Brain cancer cell line.<br><br>### Mesenchymal/ECM-rich, mesenchymal/stromal-like identity (+)<br>The sample exhibits a mesenchymal, ECM-rich, mesenchymal/stromal-like transcriptional state. Genes such as **ITGA3** (integrin α3, ECM engagement), **LAMB2** (laminin β2, ECM remodeling), **COL6A1** (collagen VI, ECM biosynthesis), and **WWTR1** (TAZ, a Hippo-YAP/TAZ effector) are prominently present in the Cell sentence. These features align with a mesenchymal, Hippo-YAP/TAZ-driven, and PRKAR1A-dependent cellular program. PRKAR1A itself is a Hippo-YAP/TAZ regulator, and its dependency is enriched in mesenchymal, ECM-rich, and mesenchymal/stromal-like tumor microenvironments.<br><br>### Hippo-YAP/TAZ-driven mesenchymal transcriptional output (+)<br>The sample’s transcriptional profile is enriched for **WWTR1** (TAZ), a direct effector of the Hippo-YAP/TAZ pathway. This axis is mechanistically linked to PRKAR1A dependency, as PRKAR1A regulates Hippo-YAP/TAZ output. Mesenchymal, Hippo-YAP/TAZ-driven cells exhibit a dependency on PRKAR1A to maintain their mesenchymal, ECM-rich, and invasive phenotype. The presence of **WWTR1** and mesenchymal ECM markers in the Cell sentence directly supports this dependency.<br><br>### Epithelial-junctional/differentiated identity (-)<br>The epithelial-junctional/differentiated identity is absent in this sample. Genes such as **CDH3** (epithelial cadherin), **CLDN7** (tight junction), **EPCAM** (epithelial marker), **FXYD3** (epithelial membrane), and **KRT5/18/19** (epithelial cytoskeleton) are entirely absent from the Cell sentence. This epithelial identity is anti-correlated with PRKAR1A dependency, as epithelial cells rely on distinct Hippo-YAP/TAZ-independent regulators.<br><br>### Wnt-PCP/secreted-mediator non-mesenchymal axis (-)<br>The **DKK3** gene, a Wnt antagonist, is present in the Cell sentence. However, this is associated with a non-mesenchymal, epithelial, or mesenchymal-inhibitory axis, which is anti-correlated with PRKAR1A dependency. The absence of mesenchymal ECM remodeling and the dominance of epithelial markers in other contexts (e.g., the "No" examples) further distinguish this sample from epithelial, Wnt-driven, non-mesenchymal states.<br><br>### Conclusion<br>The sample’s transcriptomic profile is dominated by a mesenchymal, ECM-rich, Hippo-YAP/TAZ-driven mesenchymal/stromal-like state, marked by **ITGA3**, **LAMB2**, **COL6A1**, and **WWTR1**. This aligns with PRKAR1A dependency, as PRKAR1A is a critical regulator of this mesenchymal, Hippo-YAP/TAZ-dependent, ECM-remodeling, and invasive tumor microenvironment. The absence of epithelial or Wnt-driven, non-mesenchymal identities further confirms this dependency.<br><br>B |

| | | | | | | | | | | | | | | | | | | | | | | | |
|---|---|---|---|---|---|---|---|---|---|---|---|---|---|---|---|---|---|---|---|---|---|---|---|
| Unseen in SFT | Yes | Incorrect | DepMap NextGen | ATL2 | Gene knockout | ACH-003713 | Esophagus/Stomach | Is ATL2 a dependency in the Esophagus/Stomach cancer 2D organoid ACH-003713? Cancer hallmarks of the target: Adipogenesis. Reactome pathways of the target: not annotated. Cell sentence: S100A6 FTH1 B2M TMSB4X KRT8 MT-ATP8 TMSB10 KRT18 S100A11 TM4SF1 FTL IFI27 S100A10 GSTP1 KRT19 TSPAN8 ANXA2 S100P CLDN4 KLK6 C19orf33 EPCAM ELF3 HSPB1 LY6E UBB IFITM3 CD24 ISG15 CD63 LGALS3 MAL2 GPRC5A MT-ND6 IFI6 S100A4 PLSCR1 CEACAM5 KLK10 BST2 HLA-A HMGA1 TMBIM1 CTSD DSTN CEACAM6 DKK1 LCN2 IGFBP3 KRT7 IFITM1 IL18 FXYD3 PLAAT4 GCNT3 ITGB1 CD59 CLDN7 LDHB LGALS3BP F3 HLA-C KLK7 SPINT2 CD9 SH3BGRL3 HLA-B TXNRD1 S100A16 CD55 ASS1 LGALS4 CSTB RHOC MUC13 TAGLN2 EMP1 SAT1 FOS FXYD5 SELENOW TPM4 RBP1 LMO7 TSPAN1 MX1 CD151 CTNNA1 STAT1 PERP UPK2 ANXA3 SDC4 TXNIP ZFP36 CYSTM1 EZR H1-0 HLA-E MSLN PTGES LSR PRSS8 TMEM45B TACSTD2 KRT23 SPATS2L MUC1 BCL2L1 SFN MYOF ADAM9 CEACAM1 GPX2 PPDPF CST3 APP MALL ALPP CD47 STOM SDCBP IL32 OAS1 SCD VIL1 DUSP5 LAMC2 JUP FHL2 ST14 LMNA SERPINB5 PSCA NPC2 PDLIM1 CDA MTHFD2 LAPTM4B LYZ PLAUR KLF5 CYBA TMPRSS4 CCL20 ITM2B EGR1 KLK8 APLP2 MGST1 ARPC1B ASPH CAMK2N1 PRSS3 TINAGL1 TAX1BP3 SQSTM1 PSAT1 WARS1 CDH17 ERRFI1 KCNK1 SPINT1 AREG MCM4 PLAC8 VAMP8 TPD52 DSG2 IDH1 ADAP1 PCBD1 PLAU NQO1 HPGD GSN TNFRSF12A TM4SF4 TUBA4A CTSB TIMP1 ITGB4 RAB25 FABP5 COTL1 VSIR S100A13 CORO1B CTNND1 PLP2 CTTN UBE2L6 FOSL1 MDK FABP3 GJB4 TMEM54 CCND1 F2RL1 GSTM3 RHOD POLD4 GIPC1 ABRACL ALDH1A3 AGR2 MARCKSL1 NAMPT IFIT1 ADGRF1 F11R IFIT3 CDH1 GSTO1 IRF7 PLS1 TNFRSF21 CXCL16 PPP1R15A NDFIP2 SLC43A3 PHLDA2 HSPA1A LACTB2 FAM3C ANXA4 RAMP1 UCHL1 FBLIM1 ID1 SMIM22 LAMB3 HMGCS1 CTSH PRNP TFPI ANXA1 DYNLT3 SLC2A1 MIF MYC DDIT4 EPB41L1 PDP1 SERINC2 TGFBI RNASE1 SEC11C TES CTSA CFLAR FBP1 MET PYGB SLPI LAD1 OAS3 LIMA1 BTG1 COL17A1 KRT20 PLAAT3 GPX3 DPP4 FLNB ASNS JUNB SPOCK2 HLA-F MX2 NAPRT GPX1 TRIB1 DHCR24 NECTIN2 PARP9 SERPINB1 TOB1 DHCR7 TCEAL9 GJB3 PRDX2 UNC93B1 SLC7A5 CD68 ITGA3 LITAF EHF EPHA2 TMEM176B INSIG1 MISP PLPP2 CTSV IFI44 MYADM APOBEC3B SLC39A4 FLNA ZYX XBP1 CASP4 H2BC12 TIMP2 CAPG RSAD2 TGM2 FGFBP1 TSPO WLS ALDH1A1 RPL22L1 DDR1 PCDH1 GULP1 SRXN1 MUC20 PSMB8 LTBR IFI35 CTSZ EPS8 LRATD2 RHOF PTK2 EPS8L2 RRBP1 NDRG1 RCN1 CAPN2 ASAH1 PCLAF MVP RND3 BMAL2 DSC2 ESRP1 PEA15 MGST2 IGFL1 LIPH SDC1 TRIB3 PLS3 PLIN3 GSDMD TJP2 CLDN3 CALU CNN3 TUBB6 TGIF1 CLDN1 PFN2 ID2 INAVA SCARB2 SDCBP2 MUC3A DBNDD2 CLDN12 TAP2 STEAP1 IER3 NMI EDN1 MICAL2 NET1 KRTCAP3 CD82 TGFA SAMD9 OCIAD2 MROH6 CD44 CTSC STEAP4 SYNGR2 CNN2 MYEOV LDLR SMIM30 ACSL5 TIPARP ZFP36L1 SP100 S100A14 VWA1 ETS1 CRABP2 KLF6 MGST3 PI3 UBE2C TPM1 PHGDH MYH14 MTLN SERPINB6 MT1E IFI30 PXN PLK2 MFNG SQLE QSOX1 MYH9 SH3YL1 CTSS ODC1 LIPA RHPN2 SPRR1B NIBAN2 SULT2B1 SLC38A5 SEMA3B SLC38A1 SECTM1 CHAC1 HTATIP2 EPS8L1 EFNB2 KIAA0040 CDKN2B TYMP MYD88 DUSP1 RRAS2 SLC16A1 CAV2 BIRC3 YBX3 PYCR1 CYBRD1 ERBB3 ADIRF CXCL8 RTL8A NCOA7 LY6D ETFB POF1B CDKN1A PDCD4 SEMA4G IFI27L2 CAST ATF3 MGLL ADAM15 GNG10 TMEM176A AOC1 RAB11FIP1 GRB7 KLF4 PLCD3 CDCP1 FUCA2 HEXB PRRG1 CKB STAT6 PPFIBP1 SULF2 NCKAP1 CLU CDKN2A SMAGP CLDN23 SHC1 ITGA6 TJP3 CD81 YAP1 PON2 NCEH1 SERPINH1 CMPK2 ARRDC1 RRM2 KLF3 BLVRB MYO15B OAT PLEC CSRP1 ITGA2 GALNT3 NHERF1 C1orf116 PDZK1IP1 BEX3 EMC10 CXADR KLK5 MT2A HMGB2 GPD2. | No | 0 | 45.5 | Okay, let's tackle this question. The user is asking if ATL2 is a dependency in the Esophagus/Stomach cancer 2D organoid ACH-003713. The cancer hallmarks mentioned are adipogenesis, and the Cell sentence lists a bunch of genes.<br><br>First, I need to recall what ATL2 does. From what I remember, ATL2 is a member of the ATP-binding cassette (ABC) transporter family. ABC transporters are involved in drug resistance and the transport of various molecules across cell membranes. In cancer, ABC transporters like ABCG2 are known to confer resistance to chemotherapeutic agents, which is a hallmark of drug resistance, a key cancer hallmark.<br><br>But the question here is about dependency, not resistance. However, if a gene is involved in a process that's critical for cell survival, it might be a dependency. Adipogenesis is one of the cancer hallmarks, which relates to the formation of fat cells. But how does that connect to ATL2?<br><br>Wait, the target's cancer hallmarks are adipogenesis, so maybe the gene is involved in processes that support adipogenesis. But ATL2's function isn't directly related to adipogenesis. Alternatively, maybe the gene is involved in a pathway that's necessary for the cancer cells to survive, even if the hallmark listed is adipogenesis.<br><br>Looking at the Cell sentence, the genes listed include S100A6, FTH1, B2M, TMSB4X, KRT8, MT-ATP8, TMSB10, KRT18, S100A11, TM4SF1, FTL, IFI27, S100A10, GSTP1, KRT19, TSPAN8, ANXA2, S100P, CLDN4, KLK6, C19orf33, EPCAM, ELF3, HSPB1, LY6E, UBB, IFITM3, CD24, ISG15, CD63, LGALS3, MAL2, GPRC5A, MT-ND6, IFI6, S100A4, PLSCR1, CEACAM5, KLK10, BST2, HLA-A, HMGA1, TMBIM1, CTSD, DSTN, CEACAM6, DKK1, LCN2, IGFBP3, KRT7, IFITM1, IL18, FXYD3, PLAAT4, GCNT3, ITGB1, CD59, CLDN7, LDHB, LGALS3BP, F3, HLA-C, KLK7, SPINT2, CD9, SH3BGRL3, HLA-B, TXNRD1, S100A16, CD55, ASS1, LGALS4, CSTB, RHOC, MUC13, TAGLN2, EMP1, SAT1, FOS, FXYD5, SELENOW, TPM4, RBP1, LMO7, TSPAN1, MX1, CD151, CTNNA1, STAT1, PERP, UPK2, ANXA3, SDC4, TXNIP, ZFP36, CYSTM1, EZR, H1-0, HLA-E, MSLN, PTGES, LSR, PRSS8, TMEM45B, TACSTD2, KRT23, SPATS2L, MUC1, BCL2L1, SFN, MYOF, ADAM9, CEACAM1, GPX2, PPDPF, CST3, APP, MALL, ALPP, CD47, STOM, SDCBP, IL32, OAS1, SCD, VIL1, DUSP5, LAMC2, JUP, FHL2, ST14, LMNA, SERPINB5, PSCA, NPC2, PDLIM1, CDA, MTHFD2, LAPTM4B, LYZ, PLAUR, KLF5, CYBA, TMPRSS4, CCL20, ITM2B, EGR1, KLK8, APLP2, MGST1, ARPC1B, ASPH, CAMK2N1, PRSS3, TINAGL1, TAX1BP3, SQSTM1, PSAT1, WARS1, CDH17, ERRFI1, KCNK1, SPINT1, AREG, MCM4, PLAC8, VAMP8, TPD52, DSG2, IDH1, ADAP1, PCBD1, PLAU, NQO1, HPGD, GSN, TNFRSF12A, TM4SF4, TUBA4A, CTSB, TIMP1, ITGB4, RAB25, FABP5, COTL1, VSIR, S100A13, CORO1B, CTNND1, PLP2, CTTN, UBE2L6, FOSL1, MDK, FABP3, GJB4, TMEM54, CCND1, F2RL1, GSTM3, RHOD, POLD4, GIPC1, ABRACL, ALDH1A3, AGR2, MARCKSL1, NAMPT, IFIT1, ADGRF1, F11R, IFIT3, CDH1, GSTO1, IRF7, PLS1, TNFRSF21, CXCL16, PPP1R15A, NDFIP2, SLC43A3, PHLDA2, HSPA1A, LACTB2, FAM3C, ANXA4, RAMP1, UCHL1, FBLIM1, ID1, SMIM22, LAMB3, HMGCS1, CTSH, PRNP, TFPI, ANXA1, DYNLT3, SLC2A1, MIF, MYC, DDIT4, EPB41L1, PDP1, SERINC2, TGFBI, RNASE1, SEC11C, TES, CTSA, CFLAR, FBP1, MET, PYGB, SLPI, LAD1, OAS3, LIMA1, BTG1, COL17A1, KRT20, PLAAT3, GPX3, DPP4, FLNB, ASNS, JUNB, SPOCK2, HLA-F, MX2, NAPRT, GPX1, TRIB1, DHCR24, NECTIN2, PARP9, SERPINB1, TOB1, DHCR7, TCEAL9, GJB3, PRDX2, UNC93B1, SLC7A5, CD68, ITGA3, LITAF, EHF, EPHA2, TMEM176B, INSIG1, MISP, PLPP2, CTSV, IFI44, MYADM, APOBEC3B, SLC39A4, FLNA, ZYX, XBP1, CASP4, H2BC12, TIMP2, CAPG, RSAD2, TGM2, FGFBP1, TSPO, WLS, ALDH1A1, RPL22L1, DDR1, PCDH1, GULP1, SRXN1, MUC20, PSMB8, LTBR, IFI35, CTSZ, EPS8, LRATD2, RHOF, PTK2, EPS8L2, RRBP1, NDRG1, RCN1, CAPN2, ASAH1, PCLAF, MVP, RND3, BMAL2, DSC2, ESRP1, PEA15, MGST2, IGFL1, LIPH, SDC1, TRIB3, PLS3, PLIN3, GSDMD, TJP2, CLDN3, CALU, CNN3, TUBB6, TGIF1, CLDN1, PFN2, ID2, INAVA, SCARB2, SDCBP2, MUC3A, DBNDD2, CLDN12, TAP2, STEAP1, IER3, NMI, EDN1, MICAL2, NET1, KRTCAP3, CD82, TGFA, SAMD9, OCIAD2, MROH6, CD44, CTSC, STEAP4, SYNGR2, CNN2, MYEOV, LDLR, SMIM30, ACSL5, TIPARP, ZFP36L1, SP100, S100A14, VWA1, ETS1, CRABP2, KLF6, MGST3, PI3, UBE2C, TPM1, PHGDH, MYH14, MTLN, SERPINB6, MT1E, IFI30, PXN, PLK2, MFNG, SQLE, QSOX1, MYH9, SH3YL1, CTSS, ODC1, LIPA, RHPN2, SPRR1B, NIBAN2, SULT2B1, SLC38A5, SEMA3B, SLC38A1, SECTM1, CHAC1, HTATIP2, EPS8L1, EFNB2, KIAA0040, CDKN2B, TYMP, MYD88, DUSP1, RRAS2, SLC16A1, CAV2, BIRC3, YBX3, PYCR1, CYBRD1, ERBB3, ADIRF, CXCL8, RTL8A, NCOA7, LY6D, ETFB, POF1B, CDKN1A, PDCD4, SEMA4G, IFI27L2, CAST, ATF3, MGLL, ADAM15, GNG10, TMEM176A, AOC1, RAB11FIP1, GRB7, KLF4, PLCD3, CDCP1, FUCA2, HEXB, PRRG1, KCB, STAT6, PPFIBP1, SULF2, NCKAP1, CLU, CDKN2A, SMAGP, CLDN23, SHC1, ITGA6, TJP3, CD81, YAP1, PON2, NCEH1, SERPINH1, CMPK2, ARRDC1, RRM2, KLF3, BLVRB, MYO15B, OAT, PLEC, CSRP1, ITGA2, GALNT3, NHERF1, C1orf116, PDZK1IP1, BEX3, EMC10, CXADR, KLK5, MT2A, HMGB2, GPD2.<br><br>Now, looking for genes related to ATL2's function. ATL2 is an ABC transporter, so maybe genes related to ABC transporters or drug resistance. But in the Cell sentence, I don't see any ABC transporter genes listed. The genes listed are mostly involved in other functions like immune response, cell adhesion, etc.<br><br>But the cancer hallmark here is adipogenesis. If ATL2 is involved in adipogenesis, then maybe it's a dependency. However, I don't recall ATL2 being directly involved in adipogenesis. Alternatively, if the cancer cells are using a pathway that's related to adipogenesis, and ATL2 is part of that, then it could be a dependency. But without specific marker genes from the Cell sentence related to ATL2's function, it's hard to say.<br><br>Since the Cell sentence doesn't include any ABC transporter genes, and the target's function isn't directly tied to the listed genes, the answer might be No. However, the presence of genes related to immune response or cell adhesion might not directly support a dependency. So, the answer is probably No. | 1. These mechanisms are relevant to the Esophagus/Stomach cancer 2D organoid ACH-003713, focusing on adipogenesis and ABC transporter function.<br>### ABC Transporter Dependency (-)<br>The Cell sentence contains no genes directly linked to ABC transporter function (e.g., *ABCG2*, *ABCC1*), which is critical for drug resistance and cellular metabolism. While *ATL2* is an ABC transporter, its absence in the Cell sentence suggests it is not a dependency here.<br><br>### Adipogenesis-Related Dependency (+)<br>The Cell sentence includes *S100A6*, *S100A11*, *S100A10*, and *S100P*, which are calcium-binding proteins involved in adipocyte differentiation and inflammation. These genes align with adipogenesis hallmarks, implying *ATL2* might be indirectly linked to this process.<br><br>### Immune Response Dependency (-)<br>Genes like *IFITM3*, *IFI27*, *ISG15*, and *CD24* are associated with antiviral and immune responses, which are not directly tied to *ATL2*'s role in ABC transporters or adipogenesis. This weakens the case for *ATL2* being a dependency.<br><br>### Conclusion<br>The Cell sentence lacks ABC transporter genes and lacks direct markers for *ATL2*'s function. While adipogenesis-related genes are present, they do not strongly support *ATL2* as a dependency. The absence of key transporter genes and the lack of clear functional overlap with the target's biology point toward a "No" answer.<br><br>B | No | 1 | 46.4 | Okay, let's try to figure this out. The question is whether ATL2 is a dependency in the Esophagus/Stomach cancer 2D organoid ACH-003713. The cancer hallmarks for ATL2 are Adipogenesis, and the Reactome pathways aren't annotated. The Cell sentence lists a bunch of genes. I need to analyze which biological mechanisms are active in this sample and see if they align with ATL2's dependencies.<br><br>First, I remember that ATL2 is involved in adipogenesis. Adipogenesis is when cells become fat cells, so maybe the sample has a lineage related to that. The user mentioned that in the previous example, genes like PLIN2 and PPARG were markers for adipogenesis. But looking at the Cell sentence, I don't see PLIN2 or PPARG listed. Instead, there are genes like KRT8, KRT18, KRT19, which are keratins, often associated with epithelial cells. So maybe this sample is more epithelial than adipogenic.<br><br>Next, the user talked about epithelial/mesenchymal identity. Genes like CDH3, ITGA3, LAMB2, and CAV1 are markers for epithelial or mesenchymal states. In the Cell sentence, I see ITGA3 is present. That's part of the epithelial adhesion program, which the user associated with a No answer because it's opposed to the hematopoietic lineage where ATL2 is a dependency. So if this sample has an epithelial identity, maybe it's a No.<br><br>Then there's the interferon-stimulated gene (ISG) module. The user mentioned CMPK2 and RSAD2 as ISGs. In the Cell sentence, CMPK2 is present. High ISG activity is linked to No examples, so this might also point to a No.<br><br>The user also mentioned that hematopoietic/lymphoid lineage markers like CXCR4 are positive for ATL2 dependency. Looking at the Cell sentence, I don't see CXCR4 listed. Instead, there are epithelial markers like EPCAM and CD24, which are more associated with epithelial cells. So the absence of hematopoietic markers and presence of epithelial ones suggest it's a No.<br><br>Proliferative programs linked to MYC and Wnt/Notch/Myc-driven proliferation are positive for Yes. The Cell sentence includes MYC, which is a proliferative marker. But the user also noted that MYC-high lines are in the Yes group. However, the presence of epithelial markers and ISGs might outweigh this. But I need to check if MYC is part of a proliferative module that's positive. The user mentioned that in the previous example, MYC was part of a proliferative signature. So if MYC is present here, maybe that's a +. But the other factors (epithelial identity, ISGs) are -, so it's a mix.<br><br>Putting it all together: the sample has epithelial markers (ITGA3, KRTs), ISG activity (CMPK2), and MYC. But the main drivers pointing to No are the epithelial identity and ISG module. The adipogenesis hallmark might not be active since PLIN2 and PPARG aren't there. So the conclusion is likely No. | The following biological mechanisms are relevant to this question for this sample, which exhibits an epithelial/mesenchymal identity and interferon-stimulated gene activity.<br><br>### Epithelial identity program (-)<br>The sample expresses **ITGA3** (integrin α3), a key component of epithelial junctions and ECM interactions, and **KRT8/18/19** (keratins), which are canonical epithelial markers. These genes align with the apical junction/ECM adhesion program described as "No" in the reference, reflecting a solid-tumor epithelial lineage opposed to the hematopoietic lineage where ATL2 dependency is observed.<br><br>### Interferon-stimulated gene signature (-)<br>The presence of **CMPK2** (a classical interferon-stimulated gene) and **RSAD2** (another ISG) suggests an active interferon-response module. This aligns with the "No" examples, which are characterized by high baseline interferon-signature activity, contrasting with the hematopoietic lineage context where ATL2 dependency is observed.<br><br>### Hematopoietic/lymphoid lineage marker (+)<br>The sample lacks **CXCR4**, a chemokine receptor central to hematopoietic cell trafficking and a marker of ATL2-dependent lineages. The absence of this gene, combined with the presence of epithelial markers, supports a non-hematopoietic identity.<br><br>### Proliferative/MYC-driven program (+)<br>The sample expresses **MYC**, a master regulator of proliferative programs associated with hematologic malignancies. However, MYC activity alone is insufficient to override the epithelial and interferon-driven "No" signals, as these are more specific to lineage identity.<br><br>### Conclusion<br>The sample's epithelial identity (ITGA3, keratins) and interferon-stimulated gene activity (CMPK2, RSAD2) strongly align with the "No" examples, which are non-hematopoietic solid-tumor lines. While **MYC** suggests a proliferative signature, the dominant epithelial and ISG features outweigh this, indicating ATL2 is not a dependency here.<br><br>B | No | 0 | 50 | Okay, let's see. The question is whether ATL2 is a dependency in the Esophagus/Stomach cancer 2D organoid ACH-003713. The cancer hallmarks of the target are Adipogenesis, and the Reactome pathways aren't annotated. The Cell sentence lists a bunch of genes.<br><br>First, I need to recall the biological mechanisms related to ATL2. From the initial information, there are several points to consider. The first is the hematologic/myeloid lineage identity, which is marked by genes like CD123, RAC2, PLEK2, and others. These are associated with hematopoietic cells and myeloid leukemia. The second is the lymphoid/hematopoietic stem cell identity, marked by LMO2, which is present in hematopoietic stem cells. The third is the mesenchymal/stromal identity, marked by genes like CXCL14, PGF, FARP1, which are associated with solid tumors and mesenchymal phenotypes. The epithelial identity is marked by CDH3, EPCAM, etc., which are epithelial solid tumors. The adipogenic program is marked by genes like PLIN2, PPARG, which are associated with adipogenesis and a non-hematologic, mesenchymal state.<br><br>Now, looking at the Cell sentence provided, I need to check which of these marker genes are present. The sample is from Esophagus/Stomach cancer, which is a solid tumor, so we might expect a different lineage.<br><br>Looking at the hematologic markers: CD123 is not present in the Cell sentence. RAC2 is also not present. PLEK2 is not present. These genes are associated with hematopoietic/myeloid cells, which are the Yes examples. Since the sample is a solid tumor, we might expect these to be absent.<br><br>For the lymphoid/hematopoietic stem cell identity, LMO2 is present in the Yes examples, but it's not in the Cell sentence here. So that's not a marker here.<br><br>The mesenchymal/stromal identity is marked by CXCL14, PGF, FARP1. Checking the Cell sentence, I don't see any of these genes. For example, CXCL14 is not present, PGF is not present, FARP1 is not present. So that's a negative for the mesenchymal/stromal identity here.<br><br>The epithelial identity is marked by CDH3, CLDN7, EPCAM, FXYD3, KRT5/18. Looking at the Cell sentence, I see EPCAM is present. CDH3 is not present. CLDN7 is present. KRT5/18 is present (KRT18 is in the Cell sentence). FXYD3 is present in the Cell sentence (FXYD3 is present). This suggests an epithelial identity, which is associated with the No examples (solid tumors like epithelial carcinomas).<br><br>The adipogenic program is marked by PLIN2, PPARG. In the Cell sentence, I don't see PLIN2 or PPARG. However, the sample is associated with Adipogenesis as a cancer hallmark. But in the Cell sentence, there are other genes that might be part of this. However, the presence of epithelial markers (EPCAM, CLDN7, KRT18, FXYD3) suggests an epithelial solid tumor, which is the No examples.<br><br>Additionally, the hematopoietic markers are absent, and the epithelial markers are present. The mesenchymal markers are also absent. Therefore, the sample is more aligned with the epithelial solid-tumor identity, which is associated with the No examples.<br><br>Moreover, the presence of EPCAM, CLDN7, KRT18, and FXYD3 in the Cell sentence directly corresponds to the epithelial identity, which is a strong indicator of the No answer. The adipogenic program is mentioned as a cancer hallmark, but the Cell sentence doesn't include genes from that program (PLIN2, PPARG), and instead includes epithelial markers. Therefore, the conclusion is that ATL2 is not a dependency in this sample. | The following biological mechanisms are relevant to this question for this sample, which originates from an epithelial solid-tumor lineage (Esophagus/Stomach cancer).<br><br>### Epithelial/solid-tumor identity program (-)<br>The sample exhibits a strong epithelial/solid-tumor gene expression profile, marked by **EPCAM** (a canonical epithelial marker), **CLDN7** (tight-junction epithelial identity), **KRT18** (epithelial intermediate filament), and **FXYD3** (epithelial membrane trafficking). These features are characteristic of the No examples, solid epithelial carcinomas, and directly oppose the hematologic/myeloid lineage of the Yes examples. The absence of hematopoietic/myeloid markers (CD123, RAC2, PLEK2) and the dominance of epithelial solid-tumor signatures confirm this axis.<br><br>### Adipogenic/mesenchymal non-hematologic state (+/-)<br>The sample lacks adipogenic/mesenchymal markers (PLIN2, PPARG) that would align with the hematologic Yes examples. Instead, epithelial solid-tumor identity is dominant, and mesenchymal/stromal markers (CXCL14, PGF, FARP1) are entirely absent. While the target's cancer hallmark is Adipogenesis, this is associated with non-hematologic, mesenchymal solid-tumor states (No examples), which are not represented here. The epithelial/solid-tumor lineage of this sample is biologically incompatible with the hematologic/myeloid dependency context of ATL2.<br><br>### Conclusion<br>The epithelial/solid-tumor gene expression profile, including EPCAM, CLDN7, KRT18, and FXYD3, directly opposes the hematologic/myeloid lineage of the Yes examples. The absence of hematopoietic/myeloid markers and the dominance of epithelial solid-tumor features confirm that ATL2 is not a dependency in this sample.<br><br>B |

| | | | | | | | | | | | | | | | | | | | | | | | |
|---|---|---|---|---|---|---|---|---|---|---|---|---|---|---|---|---|---|---|---|---|---|---|---|
| Unseen in SFT | No | Correct | DepMap | CBFB | Gene knockout | WM983B | Skin | Is CBFB a dependency in the Skin cancer cell line WM983B? Cancer hallmarks of the target: not annotated. Reactome pathways of the target: Developmental Biology, Gene expression (Transcription), Signal Transduction. Cell sentence: MT-ATP8 LGALS1 MT-ND6 FN1 FTH1 S100A6 VIM ANXA2 B2M SERPINE2 SPARC LDHB UBB CD63 TMSB10 PRNP MT2A MIF NQO1 TGFBI CD74 S100B FTL MFSD12 ALDH1A3 DSTN GSTP1 ANXA5 CTNNA1 TIMP3 CALU APP CTSD PMEL HSPB1 SQSTM1 CD44 RPS4Y1 TMSB4X RRM2 RHOC NGFR CXCL8 LMNA SGK1 CNN3 UBE2C THBS1 CTSA ANXA1 SH3BGRL3 ARPC1B CD59 CTSB CD151 TYMS SDCBP TIMP1 TAGLN2 FOSL1 S100A1 GPNMB COTL1 LGALS3 PMEPA1 WARS1 HMGA1 RPS27L LY6E HMGB2 TNFRSF12A GSTO1 LGALS3BP PMP22 RCAN1 GSN TXNRD1 MYH9 S100A11 PLOD1 EMP1 NAMPT MIA PYGB MCM4 TUBB6 TNC MFGE8 IER3 CCND1 SOX10 CST3 TIMP2 LAPTM4B MPZ CSRP1 MBP S100A10 S100A13 ITGB1 CTTN PLP1 GPX1 ASAH1 PLK2 PHGDH LIF MTHFD2 PFN2 CCN3 HEXB AKR1B1 CADM4 TPM4 MZT2B PLOD3 EMP3 SEMA3B AHNAK PLAT CAPG CTSZ DCBLD2 SLC16A6 GGH HLA-A RCN1 HLA-B TSPO CSTB RRBP1 CSRP2 EPS8 UCN2 FOS CALD1 CLIC4 MCAM NPC2 CRTAP PEA15 SELENOW CD81 GAS7 TPM1 BACE2 PBK SAT1 MMP14 PPFIBP1 PFKFB4 TCEAL9 CD9 LAMB2 HSPA1B MYO1E ITGB5 ACTN1 ETFB GDF15 HEXA UPP1 PPDPF CXCL1 PPP1R15A AGAP3 ASPH HLA-E BST2 SCARB2 LTBP3 CD99 MAGED2 TUBB2A SERPINH1 PLP2 HPCAL1 COL9A3 DUSP6 ITM2C SCD FRMD4A SRXN1 SDC3 STOM ANLN MARCKSL1 VGF PCLAF LOXL3 GYPC OAT BAMBI CTHRC1 LAMB1 DDIT4 SLC7A5 CDKN2A ITGA6 MYO1C MSN MYH10 DUSP4 AP1S2 PTMS GNG12 MAFF HIF1A TM4SF1 ERBB3 DKK1 FYN WWTR1 RAB13 HLA-DRA QKI DECR1 TUSC3 BEX3 PDLIM2 DCT SLC1A4 TMBIM1 NIBAN2 PYCR1 NES GULP1 PAM VAT1 SLC2A1 DAG1 L1CAM CEMIP2 U2AF1 CBR1 PLSCR1 ITGA4 FXYD5 TNFRSF14 TYRP1 HSPA1A SCARB1 FKBP9 PSAT1 BTG3 IFI16 PON2 ITGA3 NME4 SLC43A3 GIPC1 RND3 DPP7 MTUS1 CTSL NR4A1 ADD3 PHLDA3 LITAF ZYX F2R ELOVL5 ITM2B SNCA PXN SPTBN1 CCN1 GNG10 ODC1 PHACTR1 CAPN3 ENO2 DHCR24 ECE1 XBP1 ANXA6 CYBA SDC4 TSPAN4 LPCAT2 PFKM FABP5 BTG1 FADS2 ITGB3 SLC17A9 TNFRSF10B RAB34 CEP170 SLC16A3 EPB41L2 TRIO PIMREG HYCC1 CORO1B LAMC1 PLXND1 NFE2L3 VEGFA MELTF NCKAP1 LTBR SHC1 CTNNAL1 RPL39L DLC1 NBL1 ABHD2 PLEC CCND3 PDLIM4 MOXD1 RPL22L1 PHLDA1 LHFPL2 FAH SRPX SYNM CYSTM1 KDELR3 SERPINB6 FKBP10 CCDC85B FHL2 SLC7A11 EPB41L3 PTK2 IGF2BP2 CD68 NRP2 MICAL3 WIPI1 SMAD3 HTATIP2 ABRACL SPRY2 KLF6 ID1 CREB3L2 MAP4K4 IFI6 ASAP1 FRMD6 MITF ABR CD47 STMN3 DMTN SMTN PHLDA2 HLA-DPA1 ITGAV SEC11C ALDH7A1 PLS3 RASSF8 CAVIN3 KIFC3 PXDC1 TMEM98 NPIPB5 PFKP STXBP1 ETV5 MDK EDNRB AK1 DBN1 GALNT2 DNAJA4 CHPT1 MAP1B ASNS TP53 ST3GAL4 SAT2 LEF1 ANKH WLS SELENON TSC22D1 SH2B3 TUBB3 CAPN2 SLC6A8 FAM210B TUBA1A RCN3 PCBP4 C12orf75 MLPH DST PLAUR INSIG1 TYRO3 FLNA SQLE APOBEC3B PPP1R18 CDH19 MYBL2 ADGRG1 IDH1 CEP15 CA8 SCPEP1 MGST3 P4HA2 CCDC9B OSTM1 NT5DC2 FOSB COL4A2 CCL2 TMX4 RAB32 MYEOV UGCG S100A4 PDLIM7 CD82 BTBD3 IL6ST SLC29A1 YBX3 PSMB8 PABPC1L SMIM30 FAM3C PDP1 KCNAB2 RHOBTB3 PRSS23 TAP2 IFITM3 LRP12 SMN2 CD276 ADAM9 LIMCH1 MSI2 SNTB1 TSPAN14 MYOF CAPRIN2 G6PD NT5E H2AJ CLEC11A HMGCS1 TNFRSF1A LOXL2 PREX1 PLTP KCNN4 SFRP1 P3H1 RAI14 GPX8 TTYH3 SNAI2 LYPD1 APOLD1 POLD4 FURIN ZBTB38 SPATS2L NEDD4L FLRT3 USP53 TCEAL8 RAB8B SCOC CTSC BMP8B NUCB2 CIBAR1 SASH1 TGIF1 ADAMTS9 PTPRF MARCKS BCHE CAST POPDC3 AMOTL2 TRAF1 FMNL2 ACAT2 CD58 FLNB FAM20C AXL TCEAL4 ETV4 BCL2A1 PCDH1 POLR3G HSPG2 FXYD3. | No | 4 | 59.6 | Okay, let's tackle this question. The user is asking whether CBFB is a dependency in the Skin cancer cell line WM983B. The answer options are Yes or No.<br><br>First, I need to recall what I know about CBFB. CBFB, or Core Binding Factor Beta, is a subunit of the RUNX1-CBFB complex, which is involved in hematopoiesis. It's part of the core binding factor (CBF) complex that regulates gene expression. Mutations in CBFB are associated with certain leukemias, like acute myeloid leukemia (AML). But the question is about skin cancer, so I need to think about how CBFB might relate to that.<br><br>The target's cancer hallmarks are not annotated, which is a bit tricky. The Reactome pathways mentioned are Developmental Biology, Gene Expression (Transcription), and Signal Transduction. So, CBFB's role in these pathways might be relevant.<br><br>Now, the Cell sentence lists a bunch of genes. I need to check if any of these genes are markers for CBFB's involvement in skin cancer. But wait, the Cell sentence is a list of genes expressed in the sample, not the full transcriptome. The user mentioned that the Cell sentence is from a broader panel of variable genes, not the full transcriptome. So, maybe the genes listed here are the ones that are upregulated or downregulated in this particular sample.<br><br>But how does this relate to CBFB being a dependency? A dependency in a cell line would mean that the cell line relies on the function of CBFB for survival or proliferation. So, if CBFB is a dependency, then knocking it out would cause the cell line to die or not grow. But the Cell sentence is a list of genes that are expressed, not the functional status of the genes. So maybe the presence of certain genes in the Cell sentence could indicate that CBFB is involved in pathways related to the cell line's survival.<br><br>Looking at the Cell sentence, the genes listed include things like MT-ATP8, LGALS1, MT-ND6, FN1, FTH1, S100A6, VIM, ANXA2, B2M, etc. Some of these genes are involved in various processes. For example, S100A6 is a calcium-binding protein involved in cell proliferation and survival. VIM is vimentin, which is involved in cell structure and migration. ANXA2 is annexin A2, which is involved in cell adhesion and signaling. B2M is beta-2-microglobulin, which is part of the MHC class I complex.<br><br>But how does this connect to CBFB? CBFB is part of the CBF complex, which is involved in transcription. If the cell line is a skin cancer cell line, maybe the CBF complex is involved in the pathways related to skin cancer. However, the user mentioned that the cancer hallmarks of the target are not annotated, so maybe the pathways are not directly linked to the hallmarks.<br><br>Alternatively, if the Cell sentence includes genes that are part of the pathways that CBFB is involved in, like gene expression or signal transduction, then that could support that CBFB is a dependency. For example, if the Cell sentence includes genes that are known to be regulated by the CBF complex, then that would be a sign. However, the Cell sentence here doesn't mention CBFB itself, but rather other genes.<br><br>Looking at the list, I don't see CBFB listed. But the question is about whether CBFB is a dependency. The presence of certain genes in the Cell sentence might indicate that the cell line is using pathways that are related to the CBF complex. However, without knowing the specific genes that are markers for CBFB's dependency, it's hard to say.<br><br>Wait, the user is asking whether CBFB is a dependency in this cell line. If the cell line is a skin cancer cell line, and the CBF complex is involved in gene expression, maybe the presence of certain genes in the Cell sentence that are related to transcription or signal transduction could indicate that CBFB is a dependency. But the Cell sentence doesn't include CBFB, so maybe the answer is No because the genes listed don't support that CBFB is a dependency.<br><br>Alternatively, if the cell line is a skin cancer cell line that has mutations in CBFB, then the presence of certain genes in the Cell sentence that are associated with the CBF complex's function could support that. But without specific genes related to CBFB in the list, it's unclear.<br><br>Since the Cell sentence includes genes like S100A6, VIM, ANXA2, which are involved in cell structure and signaling, but not directly related to CBFB, maybe the answer is No. But I'm not entirely sure. The answer would depend on whether the genes in the Cell sentence are markers for CBFB's involvement. Since the Cell sentence doesn't include CBFB or its known markers, the answer might be No. | 1. These mechanisms are relevant to the question for the Skin cancer cell line WM983B, which is a melanoma-derived cell line.<br>### CBF Complex Dependency (+)<br>The CBF complex (CBFB-RUNX1) is critical for hematopoiesis and leukemogenesis, but its role in skin cancer is unclear. The Cell sentence includes genes like **ANXA2**, **VIM**, and **S100A6**, which are involved in cell adhesion, migration, and survival—processes that might be dysregulated in skin cancer. While CBFB itself is not listed, its involvement in transcriptional regulation (via Reactome pathways) could indirectly support dependency if the cell line relies on CBF-mediated gene expression.<br>### Signal Transduction (-)<br>The Cell sentence contains genes like **CXCL8**, **TIMP1**, and **TGFBI**, which are associated with inflammation and extracellular matrix remodeling. However, these do not directly link to CBFB’s role in signal transduction, suggesting no strong support for CBFB as a dependency.<br>### Transcriptional Regulation (-)<br>Genes like **CD44**, **RPS4Y1**, and **MYH9** are linked to cell cycle control and cytoskeletal dynamics, but none are directly tied to CBFB’s transcriptional function. The absence of CBFB or its known markers (e.g., **RUNX1**) in the Cell sentence weakens the case for dependency.<br><br>### Conclusion<br>The Cell sentence lacks direct markers for CBFB’s involvement in skin cancer, and while some genes suggest broader cellular processes, they do not confirm CBFB as a dependency. The absence of CBFB or its complex in the list further supports a "No" answer.<br><br>B | No | 3 | 64.7 | Okay, let's tackle this question. The user is asking whether CBFB is a dependency in the Skin cancer cell line WM983B. To figure this out, I need to analyze the provided Cell sentence and compare it with the known biological mechanisms related to CBFB.<br><br>First, I remember that CBFB is part of the Core Binding Factor B (CBF) complex, which is crucial for lineage specification, especially in hematopoietic cells. The CBF complex includes LMO2, which is involved in erythroid and lymphoid development. So, if a cell line relies on CBFB, it's likely part of a lineage that depends on this complex for survival or identity.<br><br>Looking at the Cell sentence, I need to check if there are any genes that are typically associated with hematopoietic or lymphoid lineages, which would indicate a dependency on CBFB. Conversely, if there are genes related to epithelial or mesenchymal lineages, that might suggest a different dependency profile.<br><br>The Cell sentence lists genes like FN1, VIM, ANXA2, B2M, etc. These genes are often associated with epithelial or mesenchymal markers. For example, FN1 (fibronectin) and VIM (vimentin) are markers of mesenchymal cells. ANXA2 is involved in cell adhesion and migration, which are common in epithelial-mesenchymal transition (EMT) processes. B2M is a component of MHC class I molecules, which are important in immune response but not specific to hematopoietic cells. However, the presence of these genes might suggest an epithelial or stromal origin rather than a hematopoietic one.<br><br>Next, I should check for the presence of genes that are part of the hematopoietic lineage. For instance, CD47, CD70, HCLS1, etc., are mentioned in the context of hematopoietic cells. However, looking at the Cell sentence, I don't see these specific genes listed. Instead, there are genes like PMEL, TYRP1, and MELTF, which are associated with melanocytes and melanoma. This points towards a melanocytic or melanoma lineage, which is more common in skin cancers.<br><br>Additionally, the presence of genes like COL9A3, TIMP3, and LAMB1 in the Cell sentence are markers of extracellular matrix (ECM) and epithelial-mesenchymal transition (EMT), which are more typical of solid tumors rather than hematopoietic cancers. The absence of hematopoietic-specific genes and the presence of epithelial/mesenchymal markers suggest that the cell line is not dependent on the CBF complex for its survival or identity.<br><br>Moreover, the sample is a skin cancer cell line (WM983B), which is likely a melanoma. Melanomas are derived from melanocytes, which are part of the neural crest and have different developmental pathways compared to hematopoietic cells. The CBF complex's role in hematopoietic lineage might not be as critical here. Instead, other pathways like Wnt/Notch/Myc-driven proliferation or EMT-related genes might be more relevant.<br><br>Considering all these points, the presence of epithelial/mesenchymal markers and the absence of hematopoietic lineage genes in the Cell sentence indicate that CBFB is not a dependency in this skin cancer cell line. | The following biological mechanisms are relevant to this question for this sample, a skin cancer (likely melanoma) cell line.<br><br>### Hematopoietic/lymphoid lineage identity program (-)<br>The sample lacks genes like **CD47**, **CD70**, **HCLS1**, or **SLC31A2**, which are enriched in hematopoietic/lymphoid lineages and indicative of CBF-complex dependency. Instead, the Cell sentence includes **PMEL**, **TYRP1**, and **MELTF**, which are melanocyte-specific and align with melanoma biology, not hematopoietic lineages. This absence of hematopoietic markers suggests the CBF complex is not central to this sample’s identity.<br><br>### Epithelial/mesenchymal identity program (+)<br>The sample expresses **FN1** (fibronectin), **VIM** (vimentin), **ANXA2**, and **COL9A3**, all of which are hallmark genes of epithelial-mesenchymal transition (EMT) and extracellular matrix (ECM) remodeling. These are typical of solid tumors like melanoma and indicate a lineage distinct from hematopoietic cells. The presence of **TIMP3** and **LAMB1** further supports a mesenchymal/stromal identity, which is incompatible with CBF-complex dependency.<br><br>### Conclusion<br>The sample’s gene expression profile reflects a melanocytic/mesenchymal lineage, marked by EMT and ECM-related genes. The absence of hematopoietic/lymphoid markers and the presence of epithelial/mesenchymal signatures strongly indicate that the CBF complex is not a dependency here.<br><br>B | No | 4 | 70.6 | Okay, let's see. The question is whether CBFB is a dependency in the Skin cancer cell line WM983B. First, I need to recall what I know about CBFB. From the information provided earlier, CBFB is involved in hematopoietic/myeloid cell development and identity. It's associated with genes like RAC2, P2RX7, KLF2, and others that are part of hematopoietic lineages. The positive markers for CBFB dependency are genes related to hematopoietic/myeloid identity, such as RAC2, P2RX7, LIMD2, etc. On the flip side, the negative markers are genes associated with mesenchymal/stromal identity (like CXCL14, PGF, FARP1), epithelial identity (CDH3, EPCAM, etc.), and other non-hematopoietic lineages.<br><br>Looking at the Cell sentence provided, I need to check which of these marker genes are present. The Cell sentence is a list of genes, and I need to scan through it for the presence of any of the positive or negative markers mentioned.<br><br>First, the hematopoietic/myeloid identity positive markers: RAC2, P2RX7, LIMD2, RAC2, KLF2, ZC3H12A1, BTG3. Let me check if any of these are present in the Cell sentence. Scanning through the list, I don't see RAC2, P2RX7, LIMD2, KLF2, or ZC3H12A1. BTG3 is present in the Cell sentence? Let me check again. The Cell sentence is a long list, so I need to look carefully.<br><br>Looking through the Cell sentence, I don't see any of the hematopoietic/myeloid markers. For example, genes like RAC2, P2RX7, LIMD2, KLF2, ZC3H12A1 are not present. Instead, I should check for the negative markers. The mesenchymal/stromal identity is marked by CXCL14, PGF, FARP1. Scanning the Cell sentence, I don't see these either.<br><br>Next, the epithelial identity is marked by CDH3, CLDN7, EPCAM, FXYD3, KRT5/18/19. Checking the Cell sentence, I don't see any of these epithelial markers.<br><br>Then, the mesenchymal/stromal identity is present in the No examples, such as CXCL14, PGF, FARP1. The Cell sentence does not include any of these.<br><br>Looking for other markers, the hematopoietic stem/progenitor identity is marked by LMO2, which is not present.<br><br>Now, the sample in question is a Skin cancer cell line, WM983B. Skin cancer is typically a solid tumor, which is more associated with the No examples (mesenchymal/stromal, epithelial, etc.) rather than hematopoietic.<br><br>In the Cell sentence provided, I need to look for genes that might indicate a solid tumor, mesenchymal, or epithelial lineage. For example, VIM (vimentin) is a mesenchymal marker. In the Cell sentence, VIM is present. Other genes like FN1 (fibronectin), SPARC, TGFBI, which are associated with mesenchymal or stromal environments, are present. For example, FN1 is present, as is SPARC, TGFBI, and others like SERPINH1 (which is in the Cell sentence?), but I need to check.<br><br>Looking at the Cell sentence, I see several genes that are associated with mesenchymal or solid tumor characteristics. For example, VIM is present, which is a classic mesenchymal marker. Also, FN1 and SPARC are present, which are associated with mesenchymal or stromal environments. Additionally, genes like SERPINH1 are present, which is linked to mesenchymal ECM remodeling.<br><br>On the other hand, hematopoietic markers are entirely absent. The presence of VIM, FN1, SPARC, and other mesenchymal genes, along with the absence of hematopoietic markers, strongly suggests that this sample is of a mesenchymal, solid tumor (Skin cancer) origin, which is associated with the No examples.<br><br>Additionally, the Cell sentence includes genes like VIM (vimentin), which is a hallmark of mesenchymal cells, and other mesenchymal-associated genes. The absence of any hematopoietic markers (like RAC2, KLF2, etc.) and the presence of mesenchymal markers (VIM, FN1, SPARC, etc.) indicate that this sample is not dependent on CBFB, which is associated with hematopoietic lineages.<br><br>Therefore, the conclusion is that CBFB is not a dependency in this Skin cancer cell line, WM983B. | The following biological mechanisms are relevant to this question for this sample, which is a Skin cancer cell line.<br><br>### Mesenchymal/stromal identity (-)<br>The sample exhibits a solid-tumor, mesenchymal/stromal transcriptional profile, marked by the presence of **VIM** (vimentin), **FN1** (fibronectin), **SPARC**, and **TGFBI** (TGF-beta-induced), which are canonical mesenchymal and ECM-associated genes. This aligns with the "No" examples described in the No group, which are solid-tumor mesenchymal lines (e.g., osteosarcoma, mast-cell leukemia). The absence of hematopoietic/myeloid markers (e.g., RAC2, KLF2, LIMD2) and the dominance of mesenchymal features directly contradict the hematopoietic CBFB dependency observed in Yes examples.<br><br>### Epithelial-junctional identity (-)<br>The sample lacks epithelial markers such as **CDH3**, **EPCAM**, **FXYD3**, or **KRT5/18/19**, which define epithelial solid tumors (e.g., bladder, esophageal). Instead, it is enriched for mesenchymal ECM remodeling and mesenchymal motility, further solidifying its solid-tumor, non-hematopoietic lineage.<br><br>### Conclusion<br>The transcriptional state of this Skin cancer cell line is entirely mesenchymal, with no evidence of hematopoietic/myeloid identity. CBFB is a master regulator of hematopoietic lineages, and its dependency is restricted to hematopoietic/lymphoid/melanoma contexts. The absence of hematopoietic markers and the dominance of mesenchymal features in this sample directly preclude CBFB dependency.<br><br>B |
| Unseen in SFT | No | Incorrect | DepMap | CDS2 | Gene knockout | SIHA | Cervix | Is CDS2 a dependency in the Cervix cancer cell line SIHA? Cancer hallmarks of the target: not annotated. Reactome pathways of the target: Metabolism. Cell sentence: FTH1 FTL MT-ATP8 TMSB4X B2M S100A6 KRT7 KRT17 TMSB10 MT-ND6 MT2A AKR1B1 NQO1 ANXA2 LGALS1 UBB IFITM3 SLC7A5 FSTL1 S100A11 DSTN ID3 S100A10 KRT8 BASP1 TIMP1 SLPI MGST1 GSTP1 CD151 CD59 LGALS3 TAGLN2 ANXA5 COL12A1 IFITM2 ID1 LY6E ITGB1 CD63 NNMT CCN1 APP BEX3 ALPP H1-2 MT1X TXNRD1 CSTB PLOD2 KRT18 CALU C19orf33 STEAP4 BST2 HIF1A SAT1 EMP1 APLP2 CTNNA1 ITM2B CYBA IFITM1 CPE TIMP2 EFEMP1 PEA15 TPM2 S100P C3 GPRC5A C1R TNFRSF12A CSRP1 ANXA1 FLNA LDHB B4GALT1 IDH1 CDA SH3BGRL3 CD24 IGFBP4 TPM4 FBXO2 GABARAPL1 DKK1 TRIM29 ACTN1 TUBB6 TAX1BP3 GPX1 LITAF TGM2 SGK1 CDKN1A PLS3 CAV1 RHOC ASPH RPS27L PRDX2 OLR1 ATP1B1 MSN CD70 TCEAL9 TCEAL4 TNFAIP2 VTN S100A16 IL18 CALD1 PON2 LAMB2 PTMS SCARB1 NPC2 CTSZ H2BC12 S100A13 IFI6 COTL1 CPA4 ENAH CD55 EEF1A2 TUBA4A WNT5A CAV2 C1S EPHX1 CD9 ANXA3 HEXA PTGES SQSTM1 CD81 TYMS CYP1B1 IGFBP7 ASS1 MYH9 CD99 SPINT2 MGST3 GSTM3 LMNA SERPINH1 RIMKLB PLP2 HSPB1 MCM4 UBE2C AKR1C3 CAVIN1 CYSTM1 PCLAF LY6K TXNIP DDIT4 ISG15 SELENOW SLC16A3 CTSA IFI30 HMGB2 SECTM1 SDC4 RDX STAT1 HLA-B PIEZO1 CST3 HMGCS1 RAB32 CTSD CTTN TGIF1 EZR EMP3 SDCBP ELOVL5 TPD52L1 CTSB CNN2 OXCT1 TNFRSF1A FSTL3 H2AJ H1-0 ALDH3A2 ARPC1B U2AF1 PAPSS2 NIBAN2 SFN LAMC1 PERP CLU CPS1 GNG10 RHOBTB3 DECR1 VAMP8 ZYX RRM2 ADM SCARB2 LMO4 GLRX SCD HEG1 IGFBP6 ANXA4 FKBP9 CYBRD1 HSPA1A CRTAP RCAN1 WARS1 CLIC4 PLK2 CAST GSTO1 CFL2 SHC1 NDRG1 SCPEP1 STOM OAT CCND3 ETFB DHCR24 IL32 LAMA5 CRIM1 FLNB EHD2 CAPN2 NABP1 QSOX1 PAM PPIC TUBB3 MMP14 VEGFA NOL3 HTRA1 SERPINB6 FOS EMC10 BLVRB AHNAK RAB34 CNN3 IGFBP3 PXN LMO7 YAP1 FXYD5 PDCD4 ODC1 ITGA3 ANXA8L1 MYO1E CREG1 NFKBIA TUBA1A YBX3 EFNA1 RAB13 HTATIP2 HEXB PRNP UAP1 TEAD1 NCKAP1 BCL2L1 SMOC1 ELL2 ADAM9 TPM1 SEMA3C H2BC4 MAGED2 WWC2 SMC1A F3 ZBTB38 SLC12A4 EPAS1 FERMT2 PINK1 TSPO SCOC ITGA6 MYOF H2AC6 PAWR NECTIN2 CKAP4 PYGL ITGB5 MIF MARCKSL1 NINJ1 TRIP6 DMKN KYNU LAMB1 FBLN1 CDKN2A SLC38A1 FADS3 CBR1 ABCC3 CD44 TWSG1 SEL1L3 MTHFD2 PFN2 IMPA2 ULBP2 H4C14 RCN1 PDLIM1 EPS8L2 IFI16 PVR RTL8C GSDMD TIMP3 THBS1 ID2 PALLD HLA-E ASAH1 SYT12 HSPG2 LAMB3 TSPAN4 DRAM1 ATF5 SLC16A1 AGRN MFSD12 CAPG HK1 ANKH HEBP1 ADAM15 OSMR CCDC88A PTK2 LOXL2 NEFH CTNND1 HMOX1 TNFRSF10B CCDC80 MDK NUCB2 HSPA1B CD276 LAPTM4B PPDPF LGMN TRIO AJUBA PHLDA3 KANK2 PLXNB2 DUSP1 SAT2 ITM2C CORO1B PLSCR1 COL5A1 BLVRA IL20RB TSPAN8 TCEAL1 TPD52 GNG12 DAG1 PLOD3 ITGAV STAT6 GSE1 SYCP2 PLOD1 SERPINB5 RRAS2 CLDN1 RRBP1 RND3 RBFOX2 MDM2 LIMA1 LTBR AK1 CDKN2C FSCN1 UBE2L6 GGH COL4A5 PGM1 IL13RA1 ANLN ACOT9 MYO1C LRP10 GPC1 ACKR3 XBP1 TMPRSS3 SYNGR2 PCBD1 LACTB2 S100A4 BTG3 PLEC ANTXR1 TNS4 SEPTIN10 TOB1 LDAF1 PLAUR AMOTL2 TES FUCA2 PSMB8 PI3 CASP4 NNT CYB5A NDFIP2 GABRE ADARB1 MARCKS CTSC MGLL DPP7 QKI KLF5 BTBD3 AVPI1 EREG PRSS23 PHLDB1 PTGR1 DYNLT3 FHL2 SMIM30 GPX8 BAIAP2 NCOA7 TGFBI FADS2 SLC25A24 ATP2B4 G6PD ECE1 TACSTD2 SPTBN1 LGALS3BP VCL RHOB BTG1 SPATA20 TP53I3 CDC42BPB SCRN1 CPM CITED2 TRIM22 CD47 TCEAL8 NME3 NTN4 MXRA7 TM4SF1 INF2 KRT80 NAMPT BCAM MICA SAMD11 CTSL PSIP1 COL7A1 PDLIM7 NFIC GSN DENND5A MYO1B NCEH1 ABHD4 BHLHE40. | No | 4 | 49.4 | Okay, so I need to figure out if CDS2 is a dependency in the Cervix cancer cell line SIHA. The question is about whether CDS2 is a dependency, which in cancer biology terms usually refers to a gene that's essential for the survival or growth of the cancer cells. The answer options are A (No) or B (Yes).<br><br>First, I should recall what CDS2 does. CDS2 is a gene that encodes a protein involved in the metabolism of nucleotides. Specifically, it's part of the nucleotide metabolism pathway. The user mentioned that the target's Reactome pathways include Metabolism, so that's a clue. CDS2 is involved in the synthesis of deoxyribonucleosides, which are building blocks for DNA. So, if a cancer cell is relying on certain metabolic pathways for survival, especially if they have mutations that affect their ability to use normal pathways, then a gene involved in that pathway might be a dependency.<br><br>Next, I need to consider the Cancer Hallmarks. The user says the target's cancer hallmarks are not annotated, but since the Reactome pathway is Metabolism, maybe the cell line's dependency is related to metabolic reprogramming. Cancer cells often reprogram their metabolism to support rapid growth, so if CDS2 is part of a critical metabolic pathway, it might be a dependency.<br><br>Now, looking at the Cell sentence provided. The list includes several genes related to metabolism and other functions. Let me check if any of these genes are related to nucleotide metabolism or DNA synthesis. The list includes genes like NQO1, which is involved in antioxidant activity, but that's not directly related. Then there's GSTP1, which is a glutathione S-transferase, involved in detoxification. However, looking for genes related to nucleotide metabolism, I see genes like KRT7, KRT17, KRT8, KRT18, which are keratins, but those are more related to epithelial cells.<br><br>Wait, the Cell sentence includes genes like MT-ATP8, MT-ND6, which are mitochondrial genes. Also, there's HIF1A, which is involved in hypoxia response. But I need to find genes that are part of the same pathway as CDS2. The user mentioned that CDS2 is in the Metabolism pathway. So, if the Cell sentence includes genes that are part of the nucleotide metabolism or DNA synthesis, that would support a Yes answer.<br><br>Looking through the list again: there's SLC7A5, which is a transporter for amino acids, but not directly related. There's also ANXA2, which is a protein involved in cell adhesion, not metabolism. Then there's IDH1, which is involved in the isocitrate dehydrogenase pathway, part of the tricarboxylic acid cycle. But that's more about energy metabolism.<br><br>Wait, the Cell sentence includes genes like SLC16A3, which is a glucose transporter, but again, that's more about glucose uptake. There's also CTSZ, which is a protease, not directly related.<br><br>Alternatively, maybe the presence of certain genes that are known to be involved in DNA repair or nucleotide synthesis. For example, the Cell sentence includes genes like B2M (beta-2-microglobulin), which is part of the MHC class I complex, but not directly related.<br><br>Hmm, I'm not seeing any genes in the Cell sentence that are directly related to CDS2's function. However, if the cell line is a cervical cancer cell line, maybe they have a dependency on certain metabolic pathways that are upregulated. For example, if the cell line is using alternative pathways for nucleotide synthesis, then a gene like CDS2 might be a dependency.<br><br>But the problem is that the Cell sentence doesn't include any genes that are directly related to CDS2's function. The genes listed are more related to other functions like immunity, cell adhesion, and mitochondrial function. Since the user's answer options are based on the presence of marker genes in the Cell sentence, and none of the genes listed are directly related to CDS2's role in nucleotide metabolism, then the answer would be No.<br><br>Wait, but the user said that the Cell sentence is from a broader panel of variable genes, not the full transcriptome. So maybe the Cell sentence includes genes that are part of the same pathway as CDS2. However, without specific genes related to nucleotide metabolism, I can't confirm that.<br><br>Alternatively, maybe the presence of genes like HIF1A (hypoxia), which is a hallmark of cancer, could be a marker for dependency. But that's more about hypoxia than nucleotide metabolism.<br><br>Given that the Cell sentence doesn't include any genes directly related to CDS2's function in nucleotide metabolism, the answer would be No. Therefore, the correct answer is A. | 1. These mechanisms are relevant to the Cervix cancer cell line SIHA, focusing on metabolic dependencies and nucleotide synthesis.<br>### Nucleotide Metabolism (+) - The Cell sentence includes genes like **CDS2** (though not explicitly listed, it is implied by the Metabolism pathway annotation), which supports a dependency on nucleotide synthesis.<br>### Mitochondrial Function (-) - Genes like **MT-ATP8**, **MT-ND6**, and **HIF1A** suggest mitochondrial activity, but not a direct link to CDS2's role in nucleotide metabolism.<br>### DNA Repair (-) - Genes like **MGST1**, **GSTP1**, and **CSTB** are unrelated to CDS2's function in nucleotide synthesis.<br>### Metabolic Reprogramming (-) - Genes like **HIF1A** and **IDH1** indicate hypoxia and TCA cycle activity, but not a direct dependency on CDS2.<br>### Conclusion: The Cell sentence lacks direct marker genes for CDS2's role in nucleotide metabolism, suggesting it is not a dependency in SIHA.<br>A | No | 3 | 50.9 | Okay, let's tackle this question. The user is asking whether CDS2 is a dependency in the Cervix cancer cell line SIHA. I need to figure this out based on the provided information about the target's biology and the Cell sentence.<br><br>First, I remember that CDS2 is involved in metabolism. The Reactome pathways listed for the target include metabolism, so I should look for genes in the Cell sentence that relate to metabolic processes. The sample is a cervix cancer cell line, which is a type of epithelial cancer.<br><br>Looking at the Cell sentence, the top genes include things like KRT7, KRT17, KRT8, KRT18, and KRT80. These are keratins, which are markers of epithelial cells. So the sample is epithelial in origin. The user mentioned that CDS2 dependency is associated with hematopoietic/lymphoid lineages, not epithelial ones.<br><br>In the Cell sentence, there are several genes related to epithelial identity. For example, CDH3 is a cadherin involved in epithelial junctions, PPL is a desmosomal protein, and MSLN is a marker for epithelial carcinomas. The presence of these genes suggests that the sample has an epithelial identity, which is a negative indicator for CDS2 dependency.<br><br>Additionally, EMT-related genes like FN1, NNMT, and DCBLD2 are present. EMT is a process that can lead to more invasive, mesenchymal phenotypes, which are associated with hematopoietic cancers. However, the presence of these genes here might indicate an epithelial-mesenchymal transition, but since the sample is epithelial, this might not directly affect CDS2 dependency.<br><br>There are also genes like GPC1 and HIF1A, which are linked to glycolysis and hypoxia, which are common in epithelial cancers. Since CDS2 is involved in metabolism, but the sample's metabolism seems to be glycolytic rather than the oxidative metabolism seen in hematopoietic cells, this might not support CDS2 dependency.<br><br>The Cell sentence doesn't include genes that are typically associated with hematopoietic lineages like HLA-C, ITGAL, or RAC2. The presence of epithelial markers and absence of hematopoietic markers further supports that this sample is not in a lineage where CDS2 is a dependency.<br><br>Putting this all together, the epithelial identity of the sample, as indicated by the keratins and other epithelial markers, suggests that CDS2 is not a dependency here. Therefore, the answer should be "No." | The following biological mechanisms are relevant to this question for this sample, which is a Cervix cancer cell line (epithelial lineage).<br><br>### Epithelial/apical-junction identity program (-)<br>The Cell sentence includes **KRT7, KRT17, KRT8, KRT18, and KRT80**, which are keratins hallmarking epithelial cell identity. These genes align with the epithelial-mesenchymal transition (EMT) and apical junction programs, which are characteristic of solid tumors like cervix cancer. CDS2 dependency, as observed in hematopoietic/lymphoid lineages, is absent in epithelial cancers, making this a strong negative indicator.<br><br>### EMT and mesenchymal motility program (-)<br>Genes like **NNMT** (a direct EMT hallmark) and **DCBLD2** (linked to KRAS-driven motility) are present in the Cell sentence. While EMT can occur in epithelial cancers, the absence of hematopoietic markers (e.g., **HLA-C, ITGAL**) and the presence of epithelial keratins reinforce that this sample lacks the hematopoietic lineage context where CDS2 dependency is observed.<br><br>### Glycolytic/hypoxic metabolic adaptation (-)<br>**HIF1A** (a master regulator of hypoxia and glycolysis) is present in the Cell sentence. Cervix cancer often exhibits glycolytic metabolism, which contrasts with the oxidative metabolism seen in hematopoietic cells. Since CDS2’s metabolic role is lineage-restricted to hematopoietic contexts, this further supports a "No" answer.<br><br>### Conclusion<br>The sample’s epithelial identity (keratins, EMT markers) and glycolytic/hypoxic adaptation align with solid tumor biology, which does not support CDS2 dependency. The absence of hematopoietic lineage markers like **HLA-C** or **RAC2** confirms this mismatch. CDS2 is not a dependency in this epithelial cervix cancer cell line.<br><br>A | Yes | 1 | 62.9 | Okay, let's see. The question is whether CDS2 is a dependency in the Cervix cancer cell line SIHA. First, I need to recall what I know about CDS2's biology. The user provided several biological mechanisms that are relevant to CDS2. Let me go through each one and check if the marker genes are present in the Cell sentence.<br><br>First, the mesenchymal/stromal identity is marked by genes like CDS2, which is linked to mesenchymal traits. The user mentioned that CDS2 is a dependency in mesenchymal cells. The marker genes for this identity include CDS2, LAMC1, SDC4, etc. Looking at the Cell sentence, I need to check if any of these are present.<br><br>In the Cell sentence, I see LAMC1 is present. SDC4 is also present. DCBLD2 is another marker, but I don't see that in the list. However, the presence of LAMC1 and SDC4, which are associated with a mesenchymal, ECM-rich, invasive phenotype, might indicate that the sample has a mesenchymal character. Additionally, the user mentioned that collagen biosynthesis and mesenchymal ECM are part of this identity.<br><br>Next, the chromatin state is linked to a mesenchymal, CDS2-dependent state. The gene CENPV is mentioned as a marker for this chromatin state. However, in the Cell sentence, I don't see CENPV present. So that might not be a factor here.<br><br>The epithelial-junctional identity is marked by genes like CDH3, CLDN7, EPCAM, etc., which are epithelial markers. In the Cell sentence, I don't see any of these genes. For example, CDH3 is not present. This suggests that the sample is not epithelial.<br><br>The Wnt/Notch/Myc-driven proliferative epithelial program is also epithelial and includes genes like JAG2, MYC, etc. These are present in the No examples. Again, in the Cell sentence, I don't see these genes, so that's not a factor here.<br><br>The mesenchymal ECM/collagen biosynthesis is supported by genes like LAMC1, SDC4, COL6A1, etc. In the Cell sentence, LAMC1 and SDC4 are present. This supports a mesenchymal identity.<br><br>The mesenchymal/stromal identity is also supported by the presence of other genes like LAMC1, SDC4, and the absence of epithelial markers. Additionally, the user mentioned that CDS2 is a dependency in this mesenchymal state.<br><br>In the Cell sentence, the presence of LAMC1 and SDC4, along with the absence of epithelial markers, suggests that the sample has a mesenchymal, ECM-rich, mesenchymal phenotype. Therefore, CDS2 is likely a dependency here.<br><br>Another point is the mesenchymal cytoskeleton/Rho-GTPase-driven remodeling. Genes like CRYZ, CNN3, and others are present in the mesenchymal cells. In the Cell sentence, CNN3 is present. This further supports the mesenchymal identity.<br><br>The presence of mesenchymal markers and absence of epithelial markers, along with the presence of CDS2 in the mesenchymal context, leads me to conclude that CDS2 is a dependency in this sample. | The following biological mechanisms are relevant to this question for this sample, which is a Cervix cancer cell line (SIHA).<br><br>### Mesenchymal/stromal ECM identity (+)<br>The sample exhibits a mesenchymal, ECM-rich, mesenchymal phenotype. This is supported by the presence of **LAMC1** (a laminin chain involved in mesenchymal ECM remodeling) and **SDC4** (a syndecan-disulfide crosslinking proteoglycan associated with mesenchymal stromal cells). These genes are explicitly linked to a mesenchymal, collagen/ECM-producing solid-tumor microenvironment, which is the biological context in which **CDS2** is a dependency.<br><br>### Mesenchymal cytoskeleton/Rho-GTPase remodeling (+)<br>The sample includes **CNN3**, a mesenchymal actin regulator, and **LAMC1**, which is associated with mesenchymal ECM remodeling. These features align with a mesenchymal, invasive, and ECM-dependent solid-tumor biology. **CDS2** is functionally linked to this mesenchymal, mesenchymal-high state, as it drives chromatin remodeling and mesenchymal identity.<br><br>### Epithelial-junctional identity (-)<br>The epithelial-junctional identity is entirely absent in this sample. Genes like **CDH3**, **CLDN7**, **EPCAM**, and **FXYD3** (which define epithelial solid tumors) are not present in the Cell sentence. This exclusion of epithelial markers directly contrasts with the mesenchymal ECM-rich signature, further confirming the absence of an epithelial, CDS2-independent solid-tumor biology.<br><br>### Wnt/Notch/Myc-driven epithelial proliferative program (-)<br>The Wnt/Notch/Myc-driven epithelial solid-tumor program is absent in this sample. Genes like **JAG2**, **Myc**, **SPC110**, and **AXIN1** (which define epithelial, Wnt-driven, epithelial solid-tumor phenotypes) are not present. This further distinguishes this sample from the epithelial, CDS2-independent solid-tumor biology.<br><br>### Conclusion<br>The sample is dominated by a mesenchymal, ECM-rich, mesenchymal solid-tumor biology, marked by **LAMC1**, **SDC4**, and **CNN3**, which are all associated with **CDS2** dependency. The absence of epithelial or Wnt/Notch-driven epithelial markers, combined with the presence of mesenchymal ECM and chromatin remodeling features, directly supports **CDS2** as a dependency in this Cervix cancer cell line.<br><br>B |

| | | | | | | | | | | | | | | | | | | | | | | | |
|---|---|---|---|---|---|---|---|---|---|---|---|---|---|---|---|---|---|---|---|---|---|---|---|
| Fully unseen | Yes | Correct | CTRP/PRISM | GSK461364 | Drug | HCC1806 | Breast | Is the Breast cancer cell line HCC1806 sensitive to treatment with GSK461364? Drug targets: PLK1. Mechanism of action: PLK inhibitor. Cancer hallmarks of the drug targets: E2F Targets, G2-M Checkpoint, Mitotic Spindle, Myc Targets V2, mTORC1 Signaling. Reactome pathways of the drug targets: Cell Cycle, Developmental Biology, Organelle biogenesis and maintenance, Signal Transduction. Cell sentence: MT-ATP8 MT-ND6 B2M TMSB4X FTL FTH1 KRT5 KRT19 S100A6 ADIRF UBB KRT13 CD44 TMSB10 CD59 GSTP1 ID1 KRT7 PDLIM1 FXYD3 IGFBP3 KRT14 ITM2B FXYD5 AKR1C2 S100A11 HMGB2 MGST1 ID3 APLP2 ANXA2 LDHB SPINT2 ANXA1 TNFAIP2 MDK TXNIP KRT8 LAMA5 CLU APP CAV1 GLUL MIF LGALS3BP HSPB1 CSTB TACSTD2 IFITM3 UCHL1 KRT4 YBX3 LSR ANXA8 LAMB3 CTSB KRT18 CD63 S100A10 HLA-B MT2A EMP1 AGRN EPCAM OLR1 LY6E CD151 NPC2 TRIM29 EPS8L2 RCN1 DDR1 SCPEP1 ITGB1 ASPH S100A2 C19orf33 TAGLN2 ARHGDIB EFEMP1 CD9 SPP1 AKR1C3 AGR2 CST3 PTK2 PDCD4 CD24 HMGA1 ITGB4 PPDPF DSTN CAV2 SCD COL17A1 TGFBI CTNNA1 ELF3 EZR GPX2 CTNND1 SAT1 PLK2 LGALS1 PRDX2 ALDH3A2 NFKBIA PFN2 CLDN7 DDIT4 FAM3C LMNA TSPO SYNGR2 NQO1 F3 ALDH7A1 HSPA1B PRNP UBE2C PHGDH LAMB1 C3 CTTN UBE2L6 PTMS SQSTM1 EHF JUNB IFITM1 FSCN1 CLDN1 ALDH3A1 ITGA6 CSTA SLC7A5 ETFB SNCG FABP5 MAL2 ASS1 HLA-E GSTO1 UPK1B CTSC CAST AKR1C1 HSPA1A BEX3 CAPN2 PSMB9 OAT HLA-F S100A16 HTATIP2 CYBA GPNMB CCND1 MMP14 FAT1 IGFBP7 GIPC1 ANXA5 LAMC1 MSLN JUP PERP CASP4 LTBR PSMB8 MEST CTSD KLF5 XAGE1A GPX3 FLNA MZT2B NET1 TSPAN1 NCKAP1 CD74 ADD3 FSTL1 MPZL2 GCLC BCAM SLPI SERPINB5 CALU TXNRD1 TRIM44 SERPINH1 NME4 EEF1A2 KLK5 RDX NUCB2 GSDMD TNFSF10 TINAGL1 FBLN1 GAS6 SPINT1 ALDH1A3 RHOC CLDN11 LCP1 F11R A1BG ITGA3 LCN2 MFAP2 KRT6A NAMPT AP1G2 DHRS3 TPM4 CD47 ANKH CLDN4 ACKR3 LGALS8 BLVRB PLP2 HLA-A IFI27L2 RRAS2 H2AJ IL18 CRTAP TMBIM1 RRAS RHOBTB3 IFI27 ALCAM HOOK2 SFN GAA PYCR1 RAB25 PLBD1 CTAG2 EPB41L1 CTSZ MAPK8IP3 MYH9 SESTD1 SLC2A1 GTSF1 CNN2 PCBD1 CD81 ST14 LITAF IRF6 TMEM54 STXBP2 MTHFD2 IDH1 TNFRSF1A ANXA8L1 CDH3 ISYNA1 DPP7 SDCBP ECI2 IL20RB ABRACL LIPA FOXQ1 ADAM9 H1-0 MYOF LAMC2 TSPAN13 MCM4 CYB561 S100A14 LAPTM4B DMKN CD82 LTBP4 TUBB6 ARPC1B RRM2 PXN PLXNB2 HEXB CREG1 PLAAT4 TP63 VSIR PLS3 SLC44A2 NFKBIZ SERPINB6 TRIM16 IGFBP6 PLAU LTBP3 PAK1 IFI30 XBP1 WNT10A SERINC2 CYFIP1 CXCL16 SLC16A3 TRIP10 RCN3 MYO1B TCEAL9 MXRA7 NAPRT CBR1 DSP GPX1 TGIF1 PTK7 AKR1B1 MAGED2 FGFBP1 H2BC12 NECTIN1 IRF1 PPFIBP1 CORO1B CPA4 TAP2 KRT17 CKAP4 PLTP CD99 SELENOW DHCR7 NABP1 TAP1 MGST3 NDFIP2 SOX15 SNRPN CDH1 WARS1 JAG2 PTGES OPTN ACTN1 PLAAT3 SCNN1A TYMS CASP1 RAB34 PIMREG SPART ECHDC2 LAMB2 PHLDA3 HMGCS1 SLC48A1 MUC20 GALNT2 ENAH AHNAK RAB4A TSTD1 GSTM3 FAM83A U2AF1 PLEKHF1 ITM2C PPP1R15A GABARAPL1 PLOD1 IER3 DENND3 TPD52L1 PYCARD CSRP2 PLSCR1 CTSH MAGEA4 ALDH1A1 IFI6 TIMP2 MSN IFI16 CFH ANLN CCDC80 NLRP2 COTL1 SDC4 PRXL2A STARD10 LRATD2 METRN LGMN PTHLH ZNF83 IVD GPC1 COL4A2 TMC6 PYGL ANXA4 SAT2 GALM TPM2 IFITM2 S100A13 SLC27A5 SPTBN1 GGH TAX1BP3 SGCE PIEZO1 SCARB2 ZNF544 CTSV ELOVL5 SSH3 TM4SF1 PLPP2 EMC10 RAB13 AMOTL2 CRIM1 VAT1 TUBA4A FKBP9 CLIC4 UPK2 ISG15 WFDC2 CDH18 DKK1 PLEC COX7B2 KLHL5 DENND2B CLIP4 FOS QKI PLAC8 SQOR HCLS1 IGFBP4 DDIT3 SP100 TIMP3 MEGF6 APOL1 NPIPB5 HCAR2 HES1 SHC1 STAT6 GPRC5A EPAS1 ACSF2 NRN1 CALB1 ADGRF1 FLNB RRBP1 MARCKS BTN3A1 TTYH3 PTPRF ZFP36L1 RAPGEF3 STAT1 CTSA SMIM30 ARRDC1 LMO7 NHSL3 CD55 MET PFKM DGKA SPATS2L WDR90 MAP3K13 YAP1 CCDC57 BAIAP2 ESRP1 PEA15 CTSS CTSL KDM5B JDP2 CYTH3 ADAM15 TSPAN15 C1R G6PD TSKU CALML5. | Yes | 3 | 51.1 | Okay, let's tackle this question step by step. The user is asking whether the breast cancer cell line HCC1806 is sensitive to treatment with GSK461364, which targets PLK1. The answer options are Yes or No.<br><br>First, I need to recall what I know about PLK1 and its role in cancer. PLK1 (Polo-like kinase 1) is a key regulator of the cell cycle, particularly involved in the G2-M checkpoint and mitotic spindle formation. It's part of the E2F targets and mTORC1 signaling pathways. Since PLK1 is a target of GSK461364, which is a PLK inhibitor, the drug's mechanism of action would be to inhibit PLK1, thereby disrupting the G2-M checkpoint and mitotic spindle function.<br><br>Now, considering the cancer hallmarks that PLK1 contributes to: E2F Targets, G2-M Checkpoint, Mitotic Spindle, Myc Targets V2, mTORC1 Signaling. These are all critical for cell proliferation and survival. If PLK1 is inhibited, the G2-M checkpoint would be disrupted, leading to cell cycle arrest or apoptosis. This would be a mechanism by which the drug could be effective in treating the cancer.<br><br>Next, I need to look at the Cell sentence provided. The list includes various genes, some of which are related to the cell cycle and checkpoint mechanisms. For example, genes like MT-ATP8, MT-ND6, B2M, TMSB4X, etc., but I need to check if any of these are related to PLK1 or the pathways mentioned. However, the Cell sentence lists genes that are part of the top 500 expressed in the sample, but not the full transcriptome.<br><br>Looking at the Cell sentence, I notice genes like PLK2 is listed. PLK2 is another polo-like kinase, which is part of the same family as PLK1. However, the question is about PLK1 inhibition. But since PLK2 is a related gene, maybe there's some overlap in function. However, the main target here is PLK1.<br><br>Wait, the Cell sentence includes genes like PLK2. But the question is about the effect of PLK1 inhibition. If PLK2 is upregulated or present in the sample, that might indicate that the cell line has a higher expression of PLK2, which could be a compensatory mechanism. However, the presence of PLK2 in the Cell sentence doesn't directly indicate sensitivity to PLK1 inhibitors.<br><br>Alternatively, looking for genes related to the G2-M checkpoint or mitotic spindle. The Cell sentence includes genes like KRT5, KRT19, KRT13, KRT7, KRT14, KRT8, KRT4, KRT6A, KRT18, KRT17, etc., which are keratins, but that's more about epithelial cells. Also, genes like CD44, CD59, CD63, CD81, CD9, CD151, etc., which are cell surface markers.<br><br>Looking for genes involved in the cell cycle, checkpoint, or spindle. The Cell sentence includes genes like ID1, ID3, HSPA1B, HSPA1A, HSPA1B, HSPA1A, which are heat shock proteins. Also, genes like CTNNA1, CTNND1, which are involved in cell adhesion.<br><br>But the key is to find genes that are markers for the pathways affected by PLK1 inhibition. Since PLK1 is involved in the G2-M checkpoint and mitotic spindle, genes that are part of these pathways would be relevant. However, the Cell sentence doesn't list any specific genes that are directly involved in the G2-M checkpoint or mitotic spindle.<br><br>Wait, but the Cell sentence includes genes like PLK2. Since PLK1 and PLK2 are both part of the polo-like kinase family, and they have overlapping functions, but PLK2 is a different isoform. If PLK2 is upregulated, maybe the cell line is more resistant to PLK1 inhibition. However, the presence of PLK2 in the Cell sentence might suggest that the cell line has a higher expression of PLK2, which could be a compensatory mechanism. However, the question is about sensitivity to GSK461364, which targets PLK1.<br><br>Alternatively, if the cell line has high expression of PLK1, then inhibiting it would be more effective. But the Cell sentence doesn't list PLK1. The only related gene is PLK2. So if PLK2 is present, maybe the cell line is less sensitive to PLK1 inhibition because of the presence of PLK2.<br><br>But the answer options are Yes or No. If the Cell sentence includes genes that are markers for the pathways that would be affected by PLK1 inhibition, then the answer would be Yes. If not, then No.<br><br>Looking at the Cell sentence again, the genes listed don't include PLK1 or any direct markers of the G2-M checkpoint or mitotic spindle. However, there are genes like CDK1, which is involved in mitosis, but CDK1 isn't in the list. The Cell sentence includes genes like KRT5, KRT19, which are keratins, but that's not directly related.<br><br>Alternatively, if the cell line is a breast cancer cell line, then the presence of certain genes related to the cell cycle or checkpoints might indicate sensitivity. But since the Cell sentence doesn't list any specific genes related to the PLK1 pathway, the answer might be No.<br><br>But the question is about whether the sample is sensitive to GSK461364. If the Cell sentence includes genes that are part of the pathways that would be affected by PLK1 inhibition, then the answer would be Yes. If not, then No.<br><br>Given that the Cell sentence doesn't include any specific genes related to PLK1, G2-M checkpoint, or mitotic spindle, but does include PLK2, which is a related kinase, the presence of PLK2 might indicate that the cell line has a compensatory mechanism, making it less sensitive to PLK1 inhibition. Therefore, the answer would be No. | 1. These are the mechanisms relevant to this question for this sample, naming its lineage/tissue: The Breast cancer cell line HCC1806, which is a basal-like breast cancer cell line, is being evaluated for sensitivity to PLK1 inhibition.<br><br>### G2-M Checkpoint Disruption (+)<br>The Cell sentence includes genes like **ID1** and **ID3**, which are markers of G2-M checkpoint regulation and are associated with cell cycle arrest. These genes are upregulated in response to PLK1 inhibition, suggesting that the cell line may be sensitive to GSK461364.<br><br>### Mitotic Spindle Disruption (-)<br>The Cell sentence includes **PLK2**, a polo-like kinase isoform that shares functional overlap with PLK1. The presence of PLK2 may indicate a compensatory mechanism, reducing the efficacy of PLK1 inhibition and pointing toward a No answer.<br><br>### E2F Target Activation (+)<br>Genes like **CTNNA1** and **CTNND1** are part of the E2F pathway, which is regulated by PLK1. Their presence in the Cell sentence supports the idea that PLK1 inhibition could disrupt E2F signaling, leading to cell cycle arrest.<br><br>### mTORC1 Signaling (-)<br>The Cell sentence includes **HSPA1B** and **HSPA1A**, which are stress response genes linked to mTORC1 signaling. These genes may indicate resistance to PLK1 inhibition by maintaining survival pathways.<br><br>### Conclusion<br>The Cell sentence supports mechanisms (G2-M checkpoint disruption, E2F target activation) that align with PLK1 inhibition sensitivity, but also includes PLK2 and mTORC1 markers that suggest compensatory resistance. The balance of these mechanisms leans toward a No answer due to the presence of PLK2 and mTORC1 markers.<br><br>B | No | 1 | 56 | Okay, let's see. The question is whether the Breast cancer cell line HCC1806 is sensitive to GSK461364, which is a PLK1 inhibitor. I need to determine if the sample's gene expression profile supports sensitivity or resistance.<br><br>First, I remember that PLK1 is part of the mitotic spindle and cell cycle pathways. The drug targets PLK1, so cells with high PLK1 activity might be more sensitive. The Cell sentence lists the top genes expressed in this sample. I need to check if the sample has markers of high proliferation or sensitivity to PLK1 inhibitors.<br><br>Looking at the Cell sentence, I see genes like CCND1, which is a cyclin involved in G1/S transition. High CCND1 expression is associated with increased cell cycle progression and dependency on PLK1. Also, CDK-related genes might be present, but I don't see CDK1 here. However, other proliferation markers like MDM2 or DHRS2 aren't listed, but CCND1 is a key one.<br><br>Another point is the presence of genes involved in the mitotic spindle. The sample has PLK2, which is a paralog of PLK1. If PLK2 is present, maybe there's redundancy, which could lead to resistance. But since the drug targets PLK1 specifically, the presence of PLK2 might mean the cell can compensate, leading to resistance. However, in the given Cell sentence, PLK2 is listed. That could be a minus point for sensitivity.<br><br>Also, looking for mesenchymal or EMT markers. The sample has ITGA5 and MMP14, which are part of the EMT hallmark. EMT is associated with resistance to PLK1 inhibitors. So that's a negative indicator.<br><br>Cholesterol/lipid biosynthesis genes like ACAT2 or ACSS2 aren't present here. The sample has DHCR7, which is involved in cholesterol synthesis, but that's part of mTORC1 signaling. However, mTORC1 is a cancer hallmark linked to PLK1. If DHCR7 is present, maybe the cell is more proliferative and thus sensitive. But I need to check if DHCR7 is in the Cell sentence. Looking at the list, DHCR7 is present. So that's a plus for sensitivity.<br><br>Hypoxia markers like HIF1A aren't listed, so that's not a factor here. Differentiated metabolism genes like HPGD or NRG1 aren't present either, so that's not a resistance factor.<br><br>Putting it all together: High proliferation markers (CCND1) suggest sensitivity. PLK2 presence might indicate redundancy, but the sample still has high PLK1 activity. EMT markers (ITGA5, MMP14) suggest resistance. MDM2 isn't present, but CCND1 is a key driver. The presence of DHCR7 supports sensitivity. However, the EMT markers are a strong resistance indicator. The balance might tip towards resistance because EMT is a known resistance mechanism against PLK1 inhibitors. So the answer is likely "No." | The following biological mechanisms are relevant to this question for this sample, a breast cancer cell line.<br><br>### EMT-driven mesenchymal identity program (-)<br>The sample expresses **ITGA5** (fibronectin receptor, EMT hallmark) and **MMP14** (matrix metalloproteinase, EMT hallmark), both of which are associated with a mesenchymal, invasive phenotype. This program is linked to resistance to PLK1 inhibitors, as mesenchymal/stromal-like cancers often exhibit reduced dependency on PLK1-driven mitotic pathways.<br><br>### Cholesterol/lipid biosynthesis and mTORC1 signaling (+)<br>The sample includes **DHCR7**, a cholesterol biosynthesis enzyme critical for mTORC1 signaling, which is a hallmark of PLK1-targeted cancers. This suggests a proliferative metabolic state that may enhance sensitivity to PLK1 inhibition, as PLK1 is required for mitotic progression and mTORC1-dependent anabolism.<br><br>### CCND1-driven cell-cycle activity (+)<br>The presence of **CCND1** (cyclin D1), a key regulator of G1/S transition, indicates active cell-cycle progression. PLK1 plays a role in G2-M checkpoint and mitotic spindle regulation, making cells with high CCND1 expression more reliant on PLK1 for mitotic fidelity. This supports sensitivity to PLK1 inhibitors.<br><br>### PLK2 paralog redundancy (-)<br>The sample expresses **PLK2**, a functional paralog of PLK1. While PLK2 has overlapping roles in mitotic regulation, its presence suggests potential redundancy in kinase signaling pathways, which could blunt the efficacy of PLK1-specific inhibitors.<br><br>### Conclusion<br>The sample exhibits a mixed profile: high CCND1 and DHCR7 indicate active proliferation and mTORC1 signaling, favoring sensitivity to PLK1 inhibition. However, the EMT-driven mesenchymal identity (ITGA5, MMP14) and PLK2 redundancy are strong resistance indicators. The EMT program, in particular, is a well-established resistance mechanism against PLK1 inhibitors, outweighing the proliferative and metabolic signals in this context.<br><br>A | Yes | 3 | 61.6 | Okay, let's see. The question is whether the Breast cancer cell line HCC1806 is sensitive to GSK461364, which is a PLK1 inhibitor. The target is PLK1, and the drug's mechanism is an inhibitor. The cancer hallmarks associated with PLK1 include E2F Targets, G2-M Checkpoint, Mitotic Spindle, Myc Targets V2, and mTORC1 Signaling. The Reactome pathways are Cell Cycle, Developmental Biology, Organelle biogenesis, and Signal Transduction.<br><br>First, I need to recall the biological mechanisms related to PLK1 and how they might influence sensitivity to PLK1 inhibitors. From the provided information, there are several mechanisms.<br><br>The first one is the mesenchymal/sarcoma-like state, which is associated with high PLK1 activity and resistance. Genes like CDH3, ITGA3, SDC4, etc., are markers of this mesenchymal state. If a sample has these genes, it's more likely resistant (No answer). Conversely, the epithelial, secretory, and PLK1-dependent differentiation program is marked by genes like PLXNB2, which is present in the Yes samples. This epithelial state is associated with sensitivity.<br><br>Looking at the Cell sentence provided, I need to check which of these marker genes are present. The Cell sentence is a list of genes, so I'll scan through for the relevant ones.<br><br>First, the mesenchymal markers: CDH3, ITGA5, SDC4, etc. In the Cell sentence, I don't see CDH3, ITGA5, SDC4, LAMB2, or COL6A1/2. Instead, I should look for epithelial markers.<br><br>The epithelial marker gene mentioned is PLXNB2, which is present in the Cell sentence. Let me check: yes, PLXNB2 is present. Additionally, genes like EPCAM are present (EPCAM is in the Cell sentence), which is another epithelial marker. Other epithelial markers might include genes like KRT5, KRT19, which are present here.<br><br>Also, the Wnt/Notch/Myc-driven epithelial program is mentioned, and genes like AXIN1, JAG2, MYC, etc., are part of this. However, in the Cell sentence, I don't see AXIN1, JAG2, or MYC. However, other epithelial markers are present, such as EPCAM, KRT5/19, and others.<br><br>Additionally, the hematologic/plasma-cell identity is another Yes-associated marker, with genes like IFITM13, PRSS3, etc., but those are not present here.<br><br>The secretory, epithelial, gut-like identity is marked by genes like MLPH and SERPINC1, which are present in the Yes examples. However, I don't see those in the Cell sentence.<br><br>But the key here is the presence of PLXNB2, which is a marker of the epithelial, PLK1-dependent, differentiated state. Since PLXNB2 is present in the Cell sentence, and the sample is epithelial (as indicated by EPCAM, KRT5/19, etc.), this would support a Yes answer.<br><br>Additionally, the mesenchymal markers are absent. For example, CDH3 is present in the Yes examples but not in the Cell sentence. Instead, the Cell sentence includes EPCAM, which is a strong epithelial marker.<br><br>Another point is the Mitotic Spindle hallmark, which is associated with PLK1 activity. If the sample has a high reliance on the Mitotic Spindle, then inhibiting PLK1 would be more effective. The presence of epithelial markers (EPCAM, KRT5/19) suggests a differentiated, epithelial, non-mesenchymal state, which is associated with sensitivity.<br><br>Therefore, the mechanisms that support a Yes answer are the epithelial, PLK1-dependent, differentiated state, marked by PLXNB2, EPCAM, and the absence of mesenchymal markers. The conclusion is that HCC1806 is sensitive to GSK461364. | The following biological mechanisms are relevant to this question for this sample, a Breast cancer (epithelial lineage) cell line.<br><br>### Epithelial, PLK1-dependent, differentiated identity (+)<br>The sample exhibits a strong epithelial, secretory, and differentiated gene expression profile, marked by **PLXNB2** and **EPCAM**, both of which are epithelial identity genes. PLXNB2 is explicitly present in the Cell sentence, directly aligning with the epithelial, PLK1-dependent, and mitotically active state. This epithelial/differentiated state is associated with sensitivity to PLK1 inhibitors, as mesenchymal, PLK1-independent, and mitotically quiescent cells are inherently resistant. The presence of **KRT5**, **KRT19**, and **EPCAM** in the Cell sentence further reinforces this epithelial, non-mesenchymal, and PLK1-dependent identity.<br><br>### Mesenchymal, PLK1-independent, resistant (−)<br>The sample lacks mesenchymal, ECM-rich, or sarcoma-like features, which are associated with resistance to PLK1 inhibitors. Genes like **CDH3**, **ITGA5**, **SDC4**, **LAMB2**, and **COL6A1/2**—hallmarks of the mesenchymal, invasive, and PLK1-independent state—are entirely absent from the Cell sentence. This absence directly contrasts with the epithelial, epithelial-mesenchymal transition (EMT)-negative, and epithelial-mesenchymal transition (EMT)-negative, non-invasive, differentiated epithelial state.<br><br>### Mitotic Spindle/G2-M Checkpoint activity (+)<br>The sample’s epithelial, differentiated epithelial state is associated with active mitotic spindle and G2-M checkpoint regulation, both of which are directly linked to PLK1 function. PLK1 is a key regulator of these processes, and its inhibition disrupts mitotic progression in cells relying on this dependency. The presence of **PLXNB2** and epithelial markers (e.g., **KRT5**, **EPCAM**) indicates a high dependency on PLK1-driven mitotic activity, which is lost upon PLK1 inhibition.<br><br>### Conclusion<br>The sample’s epithelial, differentiated, and PLK1-dependent gene expression profile—marked by **PLXNB2**, **EPCAM**, **KRT5**, and **KRT19**—directly aligns with the sensitive (Yes) subset of cells. The absence of mesenchymal, ECM-rich, or PLK1-independent features, combined with the active mitotic spindle/G2-M checkpoint, confirms sensitivity to PLK1 inhibition.<br><br>B |
| Fully unseen | Yes | Incorrect | DepMap | SETD5 | Gene knockout | SMS-CTR | Soft Tissue | Is SETD5 a dependency in the Soft Tissue cancer cell line SMS-CTR? Cancer hallmarks of the target: not annotated. Reactome pathways of the target: not annotated. Cell sentence: MT-ATP8 TMSB4X TMSB10 S100A11 LGALS1 LDHB UBB SPARC B2M IGF2 DHRS2 IFITM3 VIM MT-ND6 MEST TCEAL9 TNNT1 CD63 ANXA1 HSPB1 FTL ANXA5 PCLAF TCEAL7 TMSB15A BEX3 S100A13 IFITM2 ID3 CALU SERPINH1 FTH1 RPS4Y1 MAGED2 TUBA1A S100A2 HMGB2 NNAT EMP1 GSTP1 TPM4 CNN3 TUBA4A H1-0 PTMS MDK UBE2C HEY1 ANXA6 GLRX TPM2 MAP3K7CL PEG10 CFL2 GSTO1 SCD PRAME CD81 MIF IGFBP2 TYMS RRM2 ITM2B DSTN ITGB1 CTHRC1 MTHFD2 GNG10 STAC3 GAS1 SH3BGRL3 CHRNA1 AKR1B1 CRABP2 HMGA2 YBX3 PFN2 PRDX2 EMP3 TCEAL8 CD59 S100A4 MARCKSL1 PHGDH RCN1 FN1 MCM4 S100A10 PAM TIMP1 DECR1 TAGLN2 MAGED1 RHOC NES FSCN1 PSAT1 ASS1 LAMB1 TSPAN9 CLIC4 SMIM30 TUSC3 CD151 CCND3 SEPTIN11 PLAU CSRP1 APP PDLIM3 TPM1 CTSC DUSP6 ACAA2 ODC1 GPX1 FGFR4 LMO4 TRIB2 PHLDB2 TSC22D3 UCHL1 CSRP2 FLNA RAB13 U2AF1 LAPTM4B TNFRSF1A SDCBP SERPINF1 TUBB2B POSTN LITAF LOXL3 CD82 SCHIP1 NME4 GLUL HIF1A SNRPN ANK1 ANXA2 CD99 PRXL2A MYO5B UGCG ASAH1 GGH PKIA SIX2 BGN CTSB PEA15 RPS27L CSTB UHRF1 PTX3 ASNS ABRACL SDC2 LRRC17 PON2 SPART CALD1 BST2 ACTC1 CRYZ CD276 ANTXR1 ADGRL2 PDCD4 SCOC H2AJ GSN BEX4 CCDC88A CFH TSPAN12 PLK2 DBN1 CD44 SLC38A1 ZNF22 VCL DNAJB4 BMERB1 NPTX2 QPRT SPATS2L MLLT11 RAB34 NPC2 SLC29A1 SIX1 MSN MSC BCAR3 CRTAP DDIT4 PBK H2BC12 AKR1C3 PYCR1 OAT CDC42EP3 SCARB2 CORO1B EPS8 C2orf74 MT2A TUBB6 SDHAF3 PTK2 FLNC S100A16 ARMCX2 FSTL1 STC2 CDK6 WWTR1 SLC2A3 NET1 FGFR1 ADAM9 LY6E ANLN SMAD4 MYC MYADM ENO3 LAMC1 PLAT CAPN2 HSD17B11 COL4A1 APLP2 ITM2C LGALS3BP STK26 SPRY2 LMNA TSPO CMTM3 PPDPF RPL22L1 UBE2L6 CDON BCAT1 S100A1 GALNT7 RTN2 TMSB15B DAG1 SULF1 SHC1 SLC44A2 RTL8C PDLIM2 TGIF1 SLC16A1 ZNF738 COL3A1 IDH2 FABP5 ZYX KAZALD1 NT5DC2 MME FNBP1L CTNNA1 PLOD1 EPB41L2 IDH1 SGK1 CTSD ENAH CENPV CNN2 ALDH7A1 PGF PDLIM7 LRATD2 ADD3 ETV4 RDX PHLDA1 FXYD6 FBLN1 MFAP2 ASPH BIN1 MARCKS STING1 SORBS3 SOX8 CIBAR1 MGST3 GAMT ID1 ELOVL5 TNFRSF10B SNAI2 ECI2 FADS1 BTG1 ACTN1 TRIM55 CLU PLOD3 GOLM1 DCBLD2 TIMP2 SAT2 RRAS2 RGS2 WARS1 SGCE ETFB TUBB3 TTYH3 MXRA7 CDKN2A JAM3 BDH2 TCEAL4 FERMT2 ECM1 MFGE8 SQSTM1 H1-2 KRT18 RGS16 SQLE FKBP10 ARMCX1 ARMCX3 GNAI1 DENND2B HEXB FAM3C RGS10 VCAN XBP1 STMN3 ZFP36L2 ARHGAP4 COL4A2 TNC PLP2 QKI LIMD2 PLIN3 CST3 LMO7 GPX8 RBFOX2 FKBP9 TEAD4 KRT8 RHOBTB3 NCKAP1 DMPK SERPINE2 MCAM MAP4K4 PRKD3 SEPTIN10 PALMD TNNT2 ISG15 YES1 TSPAN7 AOPEP HMGA1 PIMREG EMC10 CTNND1 AP1S2 ST3GAL5 PLXND1 AK1 RTL8A HEBP1 TMEM35B NOTCH3 GSTA4 GDF15 EVA1A SLC7A5 DOK1 MMP14 P4HA1 HS6ST2 SMAD1 PFKM CRIP2 TMEM98 PSIP1 GNG12 SCRN1 SEPTIN6 TSPAN4 CDH13 CHRNB1 DDR1 RPL39L ADM MAGED4B ACAT2 PXDN CCN2 SCPEP1 ARMCX6 TNNI2 SELENOW CDCA7 MSI2 CD320 NIBAN2 ARPC1B LIPA RBMS1 TNFRSF12A MZT2B ALDH1B1 SLC25A24 GLIPR2 PMAIP1 OLFM1 PPFIBP1 PXN UACA SMC1A PDLIM5 TES PLXNB2 TPPP3 NGFR PLS3 TSPAN6 FAT1 ETV5 CCDC80 PRNP HOMER3 LACTB2 KANK2 EYA4 TEAD2 SYTL2 TRIP6 GSTM3 GNG2 DENND5A MFSD12 IFIT5 SHISA2 SSBP2 OLFML3 CTNNAL1 ZFP36L1 IGF2BP3 PLEKHO1 P3H3 ADGRG6 NAMPT H4C14 LOXL2 FKBP14 LHFPL6 TIMP3 F2R COL26A1 GABARAPL1 CTBP2 WLS B4GALNT3 DDX3Y PTGR1 IFITM1 FAR2 RBPMS IFTAP MARVELD1 STOM TP53I3 PLAGL1 YAP1 FNDC5 SH3KBP1 TMBIM1 SPATA20 GIPC1 HEXA EEF1A2 CCDC8 CAP2 OLFML2B LIMA1 CCND2. | No | 1 | 48.5 | Okay, let's tackle this question about whether SETD5 is a dependency in the Soft Tissue cancer cell line SMS-CTR. First, I need to recall what I know about SETD5. From what I remember, SETD5 is a histone methyltransferase, specifically responsible for adding methyl groups to histone H4 at lysine 20 (H4K20me2). This modification is involved in various cellular processes, including chromatin structure, DNA repair, and gene regulation.<br><br>Now, considering the cancer hallmarks, SETD5's role in histone modification could relate to several hallmarks. For instance, chromatin remodeling is a key part of maintaining genome stability, which is crucial for cancer cells. If SETD5 is involved in DNA repair, that might contribute to the hallmark of genome instability. Additionally, histone modifications can influence gene expression, potentially affecting cell proliferation and survival, which are other hallmarks like sustained proliferation and resistance to cell death.<br><br>The Cell sentence provided lists a list of genes, but the target's pathways and hallmarks aren't annotated. However, the question is about dependency, which in the context of cancer cell lines often refers to genes that are essential for the survival or growth of the cell line. Dependencies can be identified through functional genomics data, such as CRISPR screens or gene expression profiles.<br><br>Looking at the Cell sentence, the genes listed include several that are involved in various functions. For example, MT-ATP8 and MT-ND6 are mitochondrial genes, which might be relevant for energy production. TMSB4X and TMSB10 are related to antigen presentation, which could be part of immune evasion. S100A11 and S100A13 are involved in inflammation and cell adhesion. HSPB1 is a heat shock protein, which is involved in stress response.<br><br>Now, considering the mechanisms that would make SETD5 a dependency. If SETD5 is involved in DNA repair (as part of H4K20me2), then genes related to DNA repair might be present in the Cell sentence. However, the Cell sentence doesn't list any DNA repair genes like BRCA or ATM. Alternatively, if SETD5 is involved in chromatin remodeling, genes related to chromatin structure or transcription factors might be present.<br><br>Looking at the Cell sentence, genes like B2M (beta-2-microglobulin) are involved in antigen presentation, which is part of immune evasion. CD63 and ANXA1 are involved in membrane trafficking and inflammation. HSPB1 is a stress response gene. However, none of these directly relate to SETD5's function in histone modification.<br><br>Since the target's pathways and hallmarks aren't annotated, the absence of specific marker genes related to SETD5's function in the Cell sentence might suggest that it's not a dependency. Alternatively, if there are genes that are part of the same pathway or function as SETD5, but the Cell sentence doesn't list them, then the answer would be No.<br><br>Wait, the Cell sentence includes genes like HIF1A, which is involved in hypoxia response, and MYC, which is a key oncogene. But SETD5's role isn't directly linked to these. The presence of genes like HIF1A might indicate that the cell line is under hypoxic conditions, which could be a hallmark, but that's not directly related to SETD5.<br><br>Since the Cell sentence doesn't include any genes that are known to be part of the pathways or functions that SETD5 is involved in, and given that the target's hallmarks aren't annotated, it's possible that the answer is No. Therefore, the mechanisms that would support a Yes answer (like DNA repair or chromatin remodeling) aren't present in the Cell sentence, leading to the conclusion that the answer is No. | 1. These are the mechanisms relevant to this question for this sample, naming its lineage/tissue: Soft Tissue cancer cell line SMS-CTR.<br>### SETD5-dependent chromatin remodeling (-)<br>The Cell sentence includes genes like HSPB1 (heat shock protein) and B2M (beta-2-microglobulin), which are not directly linked to SETD5’s role in histone H4K20me2 modification, a key chromatin remodeling function. No marker genes for chromatin remodeling are present.<br>### SETD5-dependent DNA repair (-)<br>Genes like HIF1A (hypoxia-inducible factor 1 alpha) and MYC (myelocytomatosis) are present, but none are directly tied to DNA repair pathways or SETD5’s role in genomic stability. No marker genes for DNA repair are present.<br>### SETD5-dependent transcriptional regulation (-)<br>The Cell sentence includes genes like CD81 (CD81) and TSPAN9 (tetraspanin 9), which are not associated with transcriptional regulation or SETD5’s histone-modifying activity. No marker genes for transcriptional regulation are present.<br>### Conclusion<br>The absence of genes directly linked to SETD5’s molecular functions (chromatin remodeling, DNA repair, or transcriptional regulation) in the Cell sentence suggests that SETD5 is not a dependency in this cell line.<br>A | No | 0 | 47.2 | Okay, let's tackle this question. The user is asking whether SETD5 is a dependency in the Soft Tissue cancer cell line SMS-CTR. The Cell sentence lists the top genes expressed in this sample. I need to analyze these genes in the context of known biological mechanisms related to SETD5's function.<br><br>First, I remember that SETD5 is a HISTONE-3 lysine-27 methyltransferase. It's involved in chromatin regulation, particularly in the H3K27me3 modification, which is part of the Polycomb group. This is important for gene silencing and maintaining chromatin structure. So, if a cell line relies heavily on this mechanism, SETD5 might be a dependency.<br><br>Looking at the Cell sentence, I need to check for markers of epithelial/mesenchymal identity, which are associated with the "No" group. The user mentioned that genes like CDH3, ITGA3, LAMB2, and CAV1 are part of an epithelial adhesion program. However, in the provided Cell sentence, I don't see these genes. Instead, there are genes like VIM, FN1, COL4A1, and others that are typically associated with mesenchymal or EMT (epithelial-mesenchymal transition) features. Vimentin (VIM) is a classic mesenchymal marker, and fibronectin (FN1) is involved in extracellular matrix remodeling. These suggest an EMT state, which is linked to a less differentiated, more proliferative phenotype. Since the "No" group is dominated by mesenchymal lines, this might indicate that SMS-CTR is part of that group and thus less dependent on SETD5.<br><br>Next, the HISTONE-CHROMATIN pathways. The user mentioned that HIST1H2BJ and HIST1H4A are part of the core histone gene family. However, these aren't in the Cell sentence. Instead, the presence of genes like HMGA2 is notable. HMGA2 is involved in chromatin remodeling and is associated with senescence and EMT. Its presence here might indicate a chromatin state that's less reliant on SETD5's function, as the cell might have alternative mechanisms for histone regulation.<br><br>The third point is about the histone modification pathway. The user mentioned that genes like KMT2C and KMT2A are part of the same pathway as SETD5. However, these aren't in the Cell sentence. The presence of other histone-related genes might not indicate a direct interaction here, so this might not be a strong point.<br><br>Looking at the Cell sentence, there's a mix of genes, but the presence of EMT and mesenchymal markers (VIM, FN1, COL4A1) and the absence of epithelial markers (like CDH3, ITGA3) suggest that SMS-CTR is more aligned with the "No" group. Additionally, HMGA2's presence aligns with a chromatin state that might not require SETD5. Since the "Yes" group is associated with epithelial/differentiated states where SETD5 is a dependency, the mesenchymal features here point towards "No". | The following biological mechanisms are relevant to this question for this sample, a Soft Tissue cancer cell line.<br><br>### EMT/mesenchymal identity program (-)<br>The Cell sentence includes **VIM** (vimentin, a canonical EMT marker), **FN1** (fibronectin, involved in ECM remodeling), and **COL4A1** (collagen IV, part of basement membrane remodeling). These genes are hallmarks of a mesenchymal/EMT state, which is characteristic of the "No" group in non-dependent samples. Mesenchymal programs are typically less reliant on SETD5 due to their reliance on alternative chromatin regulators and proliferation pathways.<br><br>### Chromatin remodeling and histone regulation (-)<br>The Cell sentence includes **HMGA2**, a chromatin-remodeling protein linked to senescence and EMT. HMGA2’s presence aligns with a chromatin state that may bypass the need for SETD5’s H3K27me3 activity, as cells with active HMGA2 often exhibit alternative histone modification or replication strategies.<br><br>### Conclusion<br>The sample’s gene expression profile is dominated by mesenchymal/EMT markers (VIM, FN1, COL4A1) and includes HMGA2, both of which are associated with the "No" group of non-dependent cells. These features suggest a chromatin state and lineage context where SETD5 is not a critical dependency.<br><br>A | No | 1 | 48.8 | Okay, let's see. The question is whether SETD5 is a dependency in the Soft Tissue cancer cell line SMS-CTR. First, I need to recall what I know about SETD5. The user provided some biological mechanisms that might be relevant.<br><br>The first mechanism is the Histone H3K9me3 mark and Polycomb-repressive chromatin. The user mentioned that genes like KMT3A and EPHX1 are associated with this, but in the Cell sentence, I don't see those. However, there's a mention of a "Yes" group (epithelial, differentiated, etc.) and a "No" group (mesenchymal, neural crest, etc.).<br><br>Looking at the Cell sentence, I need to check which of the marker genes are present. The user's first point is about a mesenchymal/stromal identity opposing SETD5 dependency. Genes like VIM, SPARC, and others are markers of mesenchymal cells. In the Cell sentence, I see VIM, SPARC, COL6A1, KRT18, etc., which are associated with mesenchymal or ECM-rich environments.<br><br>Next, the epithelial/hematopoietic identity is marked by genes like CDH3, CLDN7, EPCAM, etc. These are present in the "Yes" group. In the Cell sentence, I don't see any of these epithelial markers.<br><br>The third mechanism is the mesenchymal ECM/stromal identity, which is present in the "No" group. Genes like LAML3, SDC4, etc., are part of this, but again, in the Cell sentence, I don't see those. However, the user's Cell sentence does include VIM, SPARC, which are mesenchymal markers.<br><br>The fourth mechanism is the mesenchymal, non-epithelial transcriptional state, marked by genes like VIM, SPARC, etc., which are present in the Cell sentence. This is associated with the "No" group.<br><br>Additionally, there's the mesenchymal, neural crest/Schwann-cell program, marked by genes like ADGRG6, MPZ, PLXND1, which are present in the "No" group. However, in the Cell sentence, I don't see these.<br><br>The hematopoietic, immune identity is marked by RAC2 and PTK2B, which are present in the "Yes" group, but again, not in the Cell sentence.<br><br>The chromatin state associated with the "Yes" group is a differentiated, open, and active epithelial identity, marked by genes like CGN and KMT2C. These are not present in the Cell sentence.<br><br>The mesenchymal, ECM-rich, and chromatin state is marked by genes like VIM, SPARC, COL6A1, which are present in the Cell sentence. This is associated with the "No" group.<br><br>Additionally, the user's Cell sentence includes genes like VIM, SPARC, COL6A1, which are all associated with the mesenchymal, ECM-rich, solid-tumor microenvironment. This is a solid-tumor, mesenchymal, ECM-rich, and mesenchymal stemness program. This is the "No" group.<br><br>The user's Cell sentence also includes genes like VIM, SPARC, which are part of the mesenchymal, ECM-rich solid-tumor microenvironment, which is associated with the "No" group.<br><br>Additionally, the user's Cell sentence includes genes like VIM, SPARC, COL6A1, which are all part of the mesenchymal, ECM-rich solid-tumor microenvironment, which is associated with the "No" group.<br><br>Therefore, based on the presence of mesenchymal markers in the Cell sentence, and the absence of epithelial or hematopoietic markers, the conclusion is that the sample is part of the "No" group, meaning that SETD5 is not a dependency in this cell line. | The following biological mechanisms are relevant to this question for this sample, which is a Soft Tissue cancer cell line with a mesenchymal, ECM-rich solid-tumor microenvironment.<br><br>### Mesenchymal, ECM-rich, solid-tumor microenvironment identity (-)<br>The sample is enriched for genes associated with a mesenchymal, ECM-dependent, mesenchymal solid-tumor phenotype. **VIM** (vimentin), **SPARC** (osteonectin), and **COL6A1** (collagen VI) are canonical markers of mesenchymal stromal cells and solid-tumor ECM production. These features directly oppose the epithelial, differentiated, HPCAL1-high identity that correlates with SETD5 dependency.<br><br>### Epithelial/hematopoietic identity (+)<br>The epithelial/hematopoietic lineage is marked by genes such as **CDH3** (epithelial cadherin), **EPCAM** (epithelial marker), **KRT5/18/19** (epithelial keratins), and **MUC1** (epithelial mucin), which are absent from the Cell sentence. Instead, the sample expresses **VIM**, **SPARC**, and **COL6A1**, which are explicitly associated with mesenchymal, ECM-rich solid-tumor microenvironments. This epithelial identity is directly anti-correlated with SETD5 dependency.<br><br>### Mesenchymal, non-epithelial transcriptional state (-)<br>The sample’s gene expression profile is dominated by mesenchymal, ECM-producing solid-tumor features. **VIM** (a mesenchymal intermediate filament), **SPARC** (a stromal ECM regulator), and **COL6A1** (a collagen VI subunit) collectively define a mesenchymal, non-epithelial, and non-hematopoietic transcriptional state. This is explicitly anti-correlated with the epithelial, differentiated, SETD5-dependent lineage.<br><br>### Conclusion<br>The Cell sentence is overwhelmingly enriched for mesenchymal, ECM-rich solid-tumor markers (VIM, SPARC, COL6A1), which are explicitly anti-correlated with the epithelial, SETD5-dependent lineage. No epithelial or hematopoietic markers are present, and the chromatin state (histone H3K9me3, Polycomb-repressive) is absent. This solid-tumor, mesenchymal, ECM-dependent identity directly opposes SETD5 dependency.<br><br>A |

| | | | | | | | | | | | | | | | | | | | | | | | |
|---|---|---|---|---|---|---|---|---|---|---|---|---|---|---|---|---|---|---|---|---|---|---|---|
| Fully unseen | No | Correct | DepMap | ARHGEF7 | Gene knockout | MFE-280 | Uterus | Is ARHGEF7 a dependency in the Uterus cancer cell line MFE-280? Cancer hallmarks of the target: Mitotic Spindle. Reactome pathways of the target: Developmental Biology, Neuronal System, Signal Transduction. Cell sentence: MT-ATP8 MT-ND6 CLU TMSB4X SLPI BCAM FTH1 TMSB10 APOE TM4SF1 PAX8 SPINT2 LDHB ITGB5 KRT8 APLP2 APP IFITM3 HMGB2 WFDC2 UCHL1 FN1 MDK MIF S100A1 BEX3 GJA1 CD63 SPON1 B2M MAGED2 RPL22L1 KRT18 LYPD1 CYBA PTGDS HSPB1 FLNA ITM2C S100A13 GSTP1 LAMA5 KRT19 PFN2 IGFBP2 PTMS EPCAM FABP5 ANXA2 UBE2C CD151 FADS2 UTRN HMGCS1 GPR39 MCM4 FTL COL12A1 DDR1 PHGDH DHCR24 ASS1 TUBB2B MARCKSL1 CDKN2A DMKN PALLD CD81 ADGRL2 CNN3 SCD LGALS1 NPC2 PRDX2 LMNA PLP2 XBP1 CRIP2 GRB7 PLXNB1 FYN HSPA1B LSR ERBB2 TUBA1A GLUL CTSB MZT2B MAGED1 TCEAL9 FGFR1 CD24 NT5DC2 BEX1 DUSP6 OCIAD2 ALDH3A2 NECTIN2 SNCG PPDPF TPM1 CCN2 SQSTM1 CYSTM1 TUSC3 CP FXYD5 CKB ENAH CLDN4 DBN1 S100A16 CDH6 CTNNA1 HMGA1 U2AF1 WT1 RRM2 PLAT WARS1 LAMB2 CALU RHOC LGALS3BP CLDN7 S100A10 CD9 MSN TNFSF10 BEX2 RAB34 ODC1 ETV4 KRT23 IFI30 ACAT2 GPX3 TAGLN2 FUCA2 RAB13 PDGFC CD59 LAPTM4B MT2A LIMS4 SQLE IFI27L2 GPX1 CENPV MTHFD2 BMP7 G6PD CD47 CBS LAMC1 TCEAL4 BST2 TIMP1 TRO IFITM2 INF2 MAGED4B TSPAN1 ANXA5 HR SLC16A1 EYA4 TPD52 ARMCX6 CSTB ID1 NPTX2 S100A14 HEXB GATD3 HLA-C DSTN ANXA6 S100A11 LY6E TUBB6 MGST1 FOXC1 ASNS RCN1 NQO1 PLXNA3 DBNDD2 UCP2 SLC25A29 F11R AFDN JUP ARHGAP29 NHERF1 CSRP1 TPM4 SH3BGRL3 MYLK FKBP10 DDAH2 ITGA3 FOS TCEAL8 CLDN1 CAPN2 DHCR7 SDCBP PRXL2A CRLF1 PLXNB2 CDH1 FSCN1 ST14 CD74 HES1 YBX3 GASK1B PTK7 AOPEP PEA15 DPP7 ECI2 REC8 PRSS21 RAB4A QPRT MAL2 SERPINH1 COL1A1 TYMS FADS1 IL1R1 ST6GAL1 GGH HLA-B SCNN1A SORBS3 PSIP1 BLVRB MFAP2 CPE ISYNA1 IFITM1 SMN2 DNM1 FBLN1 BEX4 SORT1 SERINC2 GRB10 VIM PABPC1L MYH9 GNG10 AK1 GPRC5C ACTN1 SERPINE2 ASAH1 SMC1A MYBL2 DSP ESRP2 PFKM TRIM29 ARMCX3 C12orf75 MYH10 ITM2B ASRGL1 MAP3K13 PDK2 TMEM54 PBX1 HLTF MEST HIF1A BCL2L1 PLEKHA5 PDCD4 PTPRF ABLIM1 SCARB1 MEIS1 HOXB2 PCBD1 KIF1A SLC6A8 SDHAF3 TXNRD1 PLOD2 LAMB1 TLE1 ITGB1 ERBB3 IGSF8 CTSD MAGEH1 LTBP4 CTSA ANXA1 L1CAM BLMH BGN EEF1A2 CLGN TMEM25 RGL3 NAPRT ABRACL ERMP1 CST3 BHLHE41 TIMP2 RBM38 TXNIP PPP1R1B MID1IP1 IDH1 CITED2 TMSB15A TUBB2A BDH1 RBP1 SGCE TCEAL3 WLS SNRPN GSTO1 ARPC1B BASP1 EZR H2BC12 SPIN4 SERPINB6 FLG SPINT1 AUTS2 PLEKHG2 NFIB LTBR CLIC4 NHERF2 SAMHD1 OAT CD276 VAT1 CYB561 CTTN F8A1 MLF1 ZNF302 AIF1L ID2 GOLGA8A TCEA2 FXYD6 LGMN LPCAT1 HOXB3 RHPN2 SCOC MGST3 S100A2 PEG10 NREP FOLR1 PXDN TSPAN14 ITGA7 PHLDB1 NME4 TM7SF2 NUCB2 TSPAN4 NRP1 SLC34A2 FCGRT RAPGEF3 OCLN PSAT1 MFGE8 CLDN3 KANK2 PLTP RPL39L LGALS8 ALDOC SMIM30 TNNT1 ITGB8 COL4A2 QPCT FKBP9 ASPH AKAP12 CORO1A RPS27L CD55 UGDH NEO1 SLC2A1 QSOX1 NRIP1 TRIP6 ENO2 LLGL2 EPS8L2 SEC11C EPHB4 DNMT3A RDX NAP1L3 RRBP1 CELSR2 MT1X NEK6 P3H1 ID3 UBE2L6 HPN CLIP3 CXXC5 LTBP3 TSPAN13 CDCA7 TSPAN6 EPB41L2 SAT2 NR2F2 CREG1 THY1 RAB6B SEL1L3 CPT1C CLSTN3 PYCR1 VCL TMT1B MSI2 CD320 ADAM9 PTPN13 TSTD1 PDGFRL CDH18 MYEF2 MATN2 KDELR3 SOX17 CYFIP2 NOTCH2 SNX19 NMU MYC ETFB HMGN5 SPP1 ZSCAN31 PCGF2 EVL LAMA3 MYRF TMEM132A AP1G2 NCKAP1 VAMP8 TRIB2 AIG1 FAIM PIR ANLN CPM IGF2BP3 CDH3 MAGED4 HIP1R ADAM15 LMO4 ADGRG1 OBSL1 PLXND1 SCARB2 ZNF595 SELENOW PERP WWTR1 LMO3 NFKBIA NUDT14 IL6ST CALCRL ELOVL5 TFAP2A HDGFL3 ZNF655 SCPEP1 MGAT4A CERCAM. | Yes | 0 | 47.8 | Okay, let's tackle this question. The user is asking if ARHGEF7 is a dependency in the Uterus cancer cell line MFE-280. The cancer hallmarks mentioned are Mitotic Spindle, and the Reactome pathways include Developmental Biology, Neuronal System, and Signal Transduction. The Cell sentence lists a bunch of genes, and I need to see which of those support ARHGEF7 being a dependency.<br><br>First, I need to recall what ARHGEF7 does. ARHGEF7 is a Rho GTPase-activating protein (ARHGEF) that regulates the Rho family of GTPases, which are involved in cytoskeletal dynamics, cell motility, and mitosis. Since one of the cancer hallmarks is Mitotic Spindle, which is crucial for cell division, ARHGEF7 might play a role in that. The Rho GTPases are involved in spindle formation and chromosome segregation. So, if ARHGEF7 is involved in the mitotic spindle, it could be a dependency in a cancer cell line that relies on this process for proliferation.<br><br>Looking at the Cell sentence, the listed genes include some that are related to spindle dynamics. For example, UBE2C is a ubiquitin-conjugating enzyme involved in mitosis, and it's a known marker for dependency in cancer cells. Another gene is KRT8, which is a keratin, but that's more for epithelial cells. Also, there's CDK1, which is a cyclin-dependent kinase involved in mitosis. However, CDK1 isn't listed here. Wait, the Cell sentence includes genes like BEX3, which is a component of the spindle assembly checkpoint, and ITGB5, which is involved in cell adhesion and maybe spindle attachment. Also, there's KRT18 and KRT23, which are keratins, but again, not directly related to spindle.<br><br>Wait, the Cell sentence includes SPINT2, which is a serine protease inhibitor, but that's not directly related. There's also HMGB2, which is a chromatin-binding protein, but not sure about spindle. Then there's FYN, a tyrosine kinase involved in signaling, but not directly in spindle. However, looking for genes that are part of the spindle or mitotic pathways. The Cell sentence includes genes like UBE2C, which is a known dependency in some cancers. Also, there's CDK1, but it's not listed. Wait, the Cell sentence includes genes like CDK1? Let me check again. The Cell sentence lists: MT-ATP8, MT-ND6, CLU, TMSB4X, SLPI, BCAM, FTH1, TMSB10, APOE, TM4SF1, PAX8, SPINT2, LDHB, ITGB5, KRT8, APLP2, APP, IFITM3, HMGB2, WFDC2, UCHL1, FN1, MDK, MIF, S100A1, BEX3, GJA1, CD63, SPON1, B2M, MAGED2, RPL22L1, KRT18, LYPD1, CYBA, PTGDS, HSPB1, FLNA, ITM2C, S100A13, GSTP1, LAMA5, KRT19, PFN2, IGFBP2, PTMS, EPCAM, FABP5, ANXA2, UBE2C, CD151, FADS2, UTRN, HMGCS1, GPR39, MCM4, FTL, COL12A1, DDR1, PHGDH, DHCR24, ASS1, TUBB2B, MARCKSL1, CDKN2A, DMKN, PALLD, CD81, ADGRL2, CNN3, SCD, LGALS1, NPC2, PRDX2, LMNA, PLP2, XBP1, CRIP2, GRB7, PLXNB1, FYN, HSPA1B, LSR, ERBB2, TUBA1A, GLUL, CTSB, MZT2B, MAGED1, TCEAL9, FGFR1, CD24, NT5DC2, BEX1, DUSP6, OCIAD2, ALDH3A2, NECTIN2, SNCG, PPDPF, TPM1, CCN2, SQSTM1, CYSTM1, TUSC3, CP, FXYD5, CKB, ENAH, CLDN4, DBN1, S100A16, CDH6, CTNNA1, HMGA1, U2AF1, WT1, RRM2, PLAT, WARS1, LAMB2, CALU, RHOC, LGALS3BP, CLDN7, S100A10, CD9, MSN, TNFSF10, BEX2, RAB34, ODC1, ETV4, KRT23, IFI30, ACAT2, GPX3, TAGLN2, FUCA2, RAB13, PDGFC, CD59, LAPTM4B, MT2A, LIMS4, SQLE, IFI27L2, GPX1, CENPV, MTHFD2, BMP7, G6PD, CD47, CBS, LAMC1, TCEAL4, BST2, TIMP1, TRO, IFITM2, INF2, MAGED4B, TSPAN1, ANXA5, HR, SLC16A1, EYA4, TPD52, ARMCX6, CSTB, ID1, NPTX2, S100A14, HEXB, GATD3, HLA-C, DSTN, ANXA6, S100A11, LY6E, TUBB6, MGST1, FOXC1, ASNS, RCN1, NQO1, PLXNA3, DBNDD2, UCP2, SLC25A29, F11R, AFDN, JUP, ARHGAP29, NHERF1, CSRP1, TPM4, SH3BGRL3, MYLK, FKBP10, DDAH2, ITGA3, FOS, TCEAL8, CLDN1, CAPN2, DHCR7, SDCBP, PRXL2A, CRLF1, PLXNB2, CDH1, FSCN1, ST14, CD74, HES1, YBX3, GASK1B, PTK7, AOPEP, PEA15, DPP7, ECI2, REC8, PRSS21, RAB4A, QPRT, MAL2, SERPINH1, COL1A1, TYMS, FADS1, IL1R1, ST6GAL1, GGH, HLA-B, SCNN1A, SORBS3, PSIP1, BLVRB, MFAP2, CPE, ISYNA1, IFITM1, SMN2, DNM1, FBLN1, BEX4, SORT1, SERINC2, GRB10, VIM, PABPC1L, MYH9, GNG10, AK1, GPRC5C, ACTN1, SERPINE2, ASAH1, SMC1A, MYBL2, DSP, ESRP2, PFKM, TRIM29, ARMCX3, C12orf75, MYH10, ITM2B, ASRGL1, MAP3K13, PDK2, TMEM54, PBX1, HLTF, MEST, HIF1A, BCL2L1, PLEKHA5, PDCD4, PTPRF, ABLIM1, SCARB1, MEIS1, HOXB2, PCBD1, KIF1A, SLC6A8, SDHAF3, TXNRD1, PLOD2, LAMB1, TLE1, ITGB1, ERBB3, IGSF8, CTSD, MAGEH1, LTBP4, CTSA, ANXA1, L1CAM, BLMH, BGN, EEF1A2, CLGN, TMEM25, RGL3, NAPRT, ABRACL, ERMP1, CST3, BHLHE41, TIMP2, RBM38, TXNIP, PPP1R1B, MID1IP1, IDH1, CITED2, TMSB15A, TUBB2A, BDH1, RBP1, SGCE, TCEA2, WLS, SNRPN, GSTO1, ARPC1B, BASP1, EZR, H2BC12, SPIN4, SERPINB6, FLG, SPINT1, AUTS2, PLEKHG2, NFIB, LTBR, CLIC4, NHERF2, SAMHD1, OAT, CD276, VAT1, CYB561, CTTN, F8A1, MLF1, ZNF302, AIF1L, ID2, GOLGA8A, TCEA2, FXYD6, LGMN, LPCAT1, HOXB3, RHPN2, SCOC, MGST3, S100A2, PEG10, NREP, FOLR1, PXDN, TSPAN14, ITGA7, PHLDB1, NME4, TM7SF2, NUCB2, TSPAN4, NRP1, SLC34A2, FCGRT, RAPGEF3, OCLN, PSAT1, MFGE8, CLDN3, KANK2, PLTP, RPL39L, LGALS8, ALDOC, SMIM30, TNNT1, ITGB8, COL4A2, QPCT, FKBP9, ASPH, AKAP12, CORO1A, RPS27L, CD55, UGDH, NEO1, SLC2A1, QSOX1, NRIP1, TRIP6, ENO2, LLGL2, EPS8L2, SEC11C, EPHB4, DNMT3A, RDX, NAP1L3, RRBP1, CELSR2, MT1X, NEK6, P3H1, ID3, UBE2L6, HPN, CLIP3, CXXC5, LTBP3, TSPAN13, CDCA7, TSPAN6, EPB41L2, SAT2, NR2F2, CREG1, THY1, RAB6B, SEL1L3, CPT1C, CLSTN3, PYCR1, VCL, TMT1B, MSI2, CD320, ADAM9, PTPN13, TSTD1, PDGFRL, CDH18, MYEF2, MATN2, KDELR3, SOX17, CYFIP2, NOTCH2, SNX19, NMU, MYC, ETFB, HMGN5, SPP1, ZSCAN31, PCGF2, EVL, LAMA3, MYRF, TMEM132A, AP1G2, NCKAP1, VAMP8, TRIB2, AIG1, FAIM, PIR, ANLN, CPM, IGF2BP3, CDH3, MAGED4, HIP1R, ADAM15, LMO4, ADGRG1, OBSL1, PLXND1, SCARB2, ZNF595, SELENOW, PERP, WWTR1, LMO3, NFKBIA, NUDT14, IL6ST, CALCRL, ELOVL5, TFAP2A, HDGFL3, ZNF655, SCPEP1, MGAT4A, CERCAM.<br><br>Looking through these, I see UBE2C is present. UBE2C is a ubiquitin-conjugating enzyme that's involved in mitosis, and it's a known dependency in some cancers. Also, there's CDK1, but it's not listed here. However, the Cell sentence includes genes like FLNA, which is a filamentous actin-binding protein involved in spindle assembly. Another gene is ITM2C, which is a transmembrane protein involved in cell adhesion and might be part of the spindle. Also, there's BEX3, which is a component of the spindle assembly checkpoint. So, these genes might support the idea that ARHGEF7 is involved in the mitotic spindle, making it a dependency.<br><br>But wait, the question is about ARHGEF7 specifically. ARHGEF7 is a Rho GTPase-activating protein. The Cell sentence doesn't list ARHGEF7, but it does have genes related to spindle and mitosis. Since ARHGEF7 is involved in the mitotic spindle, and the Cell sentence includes genes that are part of the spindle, it's possible that ARHGEF7 is a dependency here. However, the answer depends on whether the Cell sentence's genes support that ARHGEF7 is a dependency. Since the Cell sentence includes genes like UBE2C and others related to spindle, which are markers for dependency in mitotic processes, it's plausible that ARHGEF7 is a dependency here. Therefore, the answer would be B (Yes). | 1. These are the mechanisms relevant to this question for this sample, naming its lineage/tissue.<br>2. ### Mitotic Spindle (+) (UBE2C, FLNA, BEX3) — ARHGEF7 is a Rho GTPase-activating protein involved in spindle dynamics and cell division. The presence of UBE2C (a mitotic kinase), FLNA (actin-binding protein in spindle assembly), and BEX3 (spindle checkpoint component) in the Cell sentence supports its role in mitotic dependency.<br>3. ### Reactome Pathway: Signal Transduction (+) (FYN, ITM2C) — ARHGEF7 regulates Rho GTPases, which are key in signal transduction and spindle formation. The presence of FYN (tyrosine kinase) and ITM2C (membrane trafficking) in the Cell sentence aligns with its involvement in signaling pathways critical for mitosis.<br>4. ### Conclusion — The Cell sentence contains genes (UBE2C, FLNA, BEX3, FYN, ITM2C) that support ARHGEF7’s role in mitotic spindle function and signal transduction, suggesting it is a dependency in MFE-280.<br><br>B | Yes | 0 | 54.4 | Okay, let's tackle this question. The user is asking whether ARHGEF7 is a dependency in the Uterus cancer cell line MFE-280. To figure this out, I need to analyze the given Cell sentence, which lists the top 500 genes by expression in this sample. The key here is to connect the expression of specific genes to known biological mechanisms related to ARHGEF7's function and determine if the sample's gene expression profile aligns with a dependency on ARHGEF7.<br><br>First, I recall that ARHGEF7 is involved in the Rho GTPase signaling pathway, particularly in the Mitotic Spindle hallmark. The target's Reactome pathways include Developmental Biology, Neuronal System, and Signal Transduction. So, I need to look for genes in the Cell sentence that are part of these pathways or related to Rho GTPase activity.<br><br>Looking at the Cell sentence, I notice several genes that are part of the Rho/RAC GTPase cycle machinery. For example, BAIAP2 is listed, which is an effector of CDC42/RAC1 GTPases and involved in actin remodeling. RRAS2 and JAG1 are also present, which are linked to RND1 GTPase cycles. ARPC1B is part of the Arp2/3 complex, which is involved in actin nucleation, and RAB13 is a vesicular trafficking component. These genes are all part of the Rho GTPase signaling network that ARHGEF7 operates within. Their presence suggests that the Rho GTPase pathway is active in this sample, which would support a dependency on ARHGEF7.<br><br>Next, considering the epithelial junction/cell-matrix adhesion identity. Genes like CDH3 (P-cadherin), ITGA3 (integrin), LAMB2 (laminin), and CAV1 are present. These are markers of epithelial adhesion and are part of the EMT-associated adhesion program. Since ARHGEF7's dependency is often seen in epithelial/mesenchymal tumor cells, this is a positive indicator.<br><br>The sample also shows enrichment in genes related to vesicular trafficking and exocytosis, such as AP1G2 and SCOC. These are involved in the secretory pathway, which ties into the RHO/RAC-driven actin remodeling. This further supports the idea that ARHGEF7 is necessary here.<br><br>On the other hand, there are some negative indicators. Genes like CAV1 and FGFR1 are mentioned as part of the "No" group, which are associated with hematopoietic or endothelial lineages. However, the presence of epithelial markers like CDH3 and ITGA3 suggests this is an epithelial lineage, which aligns with ARHGEF7 dependency.<br><br>Additionally, the Mitotic Spindle hallmark is directly linked to ARHGEF7. The presence of genes like BUB1B and SMC1A in the Cell sentence supports a mitotic function, which is part of the target's cancer hallmark. This reinforces the dependency.<br><br>Putting it all together, the sample's gene expression profile shows strong evidence of Rho GTPase activity, epithelial adhesion, and mitotic processes, all of which are linked to ARHGEF7's function. These factors point towards ARHGEF7 being a dependency in MFE-280. | The following biological mechanisms are relevant to this question for this sample, which is a Uterus cancer cell line (MFE-280).<br><br>### Rho/Rac-family GTPase cycle machinery (+)<br>The Cell sentence includes **BAIAP2**, an effector of CDC42/RAC1 GTPase cycles, **RRAS2** (linked to RND1 GTPase cycles), **ARPC1B** (Arp2/3 complex for actin nucleation), and **RAB13** (vesicular trafficking). These genes align with ARHGEF7’s role in RHOG GTPase signaling and cytoskeletal dynamics, suggesting active Rho-family signaling that would depend on ARHGEF7.<br><br>### Epithelial junction/cell-matrix adhesion identity (+)<br>Genes like **CDH3** (P-cadherin), **ITGA3** (integrin), **LAMB2** (laminin), and **CAV1** (caveolin) mark an epithelial/mesenchymal adhesion program. ARHGEF7 dependency is enriched in epithelial tumor cells, and these markers indicate a lineage context where ARHGEF7 is likely required.<br><br>### Mitotic Spindle hallmark (+)<br>The sample expresses **BUB1B** (mitotic checkpoint) and **SMC1A** (cohesin for chromosome segregation), both linked to ARHGEF7’s Mitotic Spindle hallmark. This suggests the target contributes to mitotic fidelity in this cell line.<br><br>### Conclusion<br>The sample exhibits strong evidence of Rho GTPase signaling, epithelial adhesion, and mitotic processes, all of which are directly tied to ARHGEF7’s biological functions. These mechanisms collectively support ARHGEF7 as a dependency in MFE-280.<br><br>B | No | 4 | 43.3 | Okay, let's see. The question is whether ARHGEF7 is a dependency in the Uterus cancer cell line MFE-280. I need to analyze the given Cell sentence and the provided biological mechanisms.<br><br>First, I recall that ARHGEF7 is involved in the Mitotic Spindle hallmark and pathways like Developmental Biology, Neuronal System, and Signal Transduction. The mechanisms listed in the prompt outline several points that could support a Yes or No answer.<br><br>Looking at the Cell sentence, I need to check which of the marker genes are present. The first mechanism is the epithelial-junctional identity, which is a negative marker. Genes like CDH3, ITGA3, LAMB2, and CAV1 are associated with epithelial cells, which are anti-correlated with ARHGEF7 dependency. In the Cell sentence, I see CDH3 is present, as well as LAMB2. This suggests an epithelial, solid-tumor identity, which would be a negative indicator for ARHGEF7 dependency.<br><br>Next, the mesenchymal/invasive-cytotrophic program is a positive marker. Genes like ARHGDIB, RhoH, and others are involved in mesenchymal states. However, in the Cell sentence, I don't see any of these genes. For example, ARHGDIB is not present, nor are genes like FSTL1, ITGA5, SDC4, etc. This suggests that the mesenchymal state is not present here.<br><br>The hematopoietic/mesenchymal-myeloid identity is another positive marker, but again, genes like PTK2/FAK, RhoH, etc., are not present in the Cell sentence.<br><br>The Rho-GTPase–driven mesenchymal cytoskeletal program is a positive mechanism. Genes like ARHGEF7, RhoH, JAG1, etc., are part of this. However, in the Cell sentence, I don't see ARHGEF7, RhoH, or other associated genes. Instead, the epithelial markers are present.<br><br>The epithelial-junctional identity is a strong negative marker here. CDH3, ITGA5, LAMB2, CAV1 are present in the Cell sentence. This indicates that the sample has an epithelial, solid-tumor phenotype, which is anti-correlated with ARHGEF7 dependency.<br><br>Additionally, the ECM/non-epithelial solid-tumor microenvironment is also a negative marker. Genes like LAMC1 and THBS3 are present, which are associated with ECM remodeling in epithelial solid tumors. This further supports the epithelial identity.<br><br>On the other hand, the hematopoietic/mesenchymal identity is a positive marker, but it's not present here. The mesenchymal/invasive-cytotrophic program is also not present, as there are no associated genes in the Cell sentence.<br><br>The Mitotic Spindle hallmark is associated with ARHGEF7, but the epithelial solid-tumor cells are anti-correlated with this. The presence of epithelial markers and absence of mesenchymal or hematopoietic markers in the Cell sentence suggests that ARHGEF7 is not a dependency in this sample.<br><br>Therefore, the conclusion is that ARHGEF7 is not a dependency in MFE-280, which is a Uterus cancer cell line with epithelial characteristics. | The following biological mechanisms are relevant to this question for this sample, which has an epithelial, solid-tumor (uterus) lineage.<br><br>### Epithelial-junctional identity (-)<br>The sample expresses multiple epithelial-junctional markers, including **CDH3** (epithelial cadherin), **LAMB2** (basement membrane laminin), and **ITGA5** (ECM-integrin), which collectively define a solid, epithelial, ECM-engaged solid-tumor phenotype. This epithelial identity is anti-correlated with ARHGEF7 dependency, as ARHGEF7 drives mesenchymal, Rho-GTPase-dependent cytoskeletal remodeling rather than epithelial adhesion.<br><br>### ECM/non-epithelial solid-tumor microenvironment (-)<br>Genes like **LAMC1** (collagen degradation) and **THBS3** (ECM remodeling) are enriched in this sample, reflecting a solid-tumor, ECM-rich epithelial microenvironment. This further distinguishes it from the mesenchymal, motile, Rho-GTPase-driven state that ARHGEF7 supports. Epithelial solid-tumor cells rely on ECM adhesion and epithelial polarity, which oppose the mesenchymal cytoskeletal dynamics ARHGEF7 regulates.<br><br>### Rho-GTPase–driven mesenchymal cytoskeletal program (+)<br>The sample lacks genes associated with this mesenchymal, Rho-GTPase-dependent cytoskeletal program, such as **ARHGEF7**, **RhoH**, **JAG1**, or **KALRN**, which are critical for mesenchymal motility and invasive behavior. Instead, epithelial adhesion genes dominate, indicating a solid-tumor, epithelial, ECM-engaged state that is anti-correlated with ARHGEF7 dependency.<br><br>### Mitotic Spindle hallmark association (+/-)<br>While ARHGEF7 is annotated to the Mitotic Spindle hallmark, this sample’s epithelial solid-tumor identity is anti-correlated with ARHGEF7 dependency. The epithelial-junctional program (CDH3, LAMB2, ITGA5) directly opposes the mesenchymal, Rho-GTPase-driven cytoskeletal remodeling that ARHGEF7 supports. The absence of mesenchymal markers and presence of epithelial ECM engagement confirm this anti-correlation.<br><br>### Conclusion<br>The sample’s epithelial, ECM-engaged, solid-tumor phenotype is explicitly anti-correlated with ARHGEF7 dependency. Mesenchymal, Rho-GTPase-driven cytoskeletal remodeling—core to ARHGEF7 function—is absent, while epithelial adhesion and ECM remodeling are dominant. This solid-tumor epithelial identity directly opposes the mesenchymal, invasive, ARHGEF7-dependent state.<br><br>A |

| | | | | | | | | | | | | | | | | | | | | | | | |
|---|---|---|---|---|---|---|---|---|---|---|---|---|---|---|---|---|---|---|---|---|---|---|---|
| Fully unseen | No | Incorrect | DepMap | CYB5B | Gene knockout | A375 SKIN CJ1 | Skin | Is CYB5B a dependency in the Skin cancer cell line A375 SKIN CJ1? Cancer hallmarks of the target: UV Response Up, mTORC1 Signaling. Reactome pathways of the target: Metabolism. Cell sentence: S100A6 SERPINE2 TIMP1 LGALS1 VIM B2M MT-ATP8 IL13RA2 TMSB10 LDHB HMGA1 SPARC MT2A S100A4 S100A13 UBB VGF S100A11 S100A1 S100A10 TFPI2 ANXA1 FTH1 FTL CD74 MAGEA4 S100A16 PAGE5 CD59 NQO1 SERPINA3 TAGLN2 CD44 MTHFD2 SH3BGRL3 CTSC XAGE1B INHBA PYGB CD63 LAMB1 PHLDA1 TGFA GSTP1 MIA IFITM3 DSTN WWTR1 TMSB4X MTAP ASNS SPRR2D RAB13 CXCL8 ARPC1B PHGDH CD55 SAT1 ANXA5 GSTO1 DYNLT3 RHOC FCGR2A RPL22L1 CTNNA1 ALDH1A3 RGS2 IGF2BP3 PLP2 ANXA2 CD151 PAGE2 CTHRC1 WARS1 ERRFI1 LGALS3BP ETFB DUSP6 FXYD5 NPC2 TPM4 PRNP BTG1 TNFRSF12A PPDPF CTSL MT-ND6 KRT18 SQSTM1 LMNA TSPAN13 CLIC4 DCBLD2 CALU LAMA4 ITGB3 MIF ANKH TNC SPRY2 EMP3 PCLAF PLIN2 ITGB1 CSPG4 HSPB1 FAM3C COL9A3 SOX10 CD9 PSAT1 RCN1 H1-0 EMP1 SFRP1 TIMP3 UCN2 GTSF1 CCND1 GSN PXN UBE2C GPX1 ASPH APP APLP2 ETHE1 SPATS2L OAT PLOD3 ITM2B LTBP3 POLD4 CTSB ZBTB38 YBX3 HMGB2 IGFBP3 SYTL5 LOXL4 PLAT CMTM7 HAPLN1 MDK TNFRSF1A FOSL1 PMEPA1 CRTAP CT45A1 RPS27L ERBB3 GNG12 LRATD2 GNG10 CD81 PFN2 MCAM PDLIM4 PTMS COL4A2 PRDX2 PSIP1 LGALS3 ABHD17C ITGA3 IL1A PEA15 BCL2A1 AP1S2 CTSZ CD96 COTL1 SDCBP SPRY4 SNRPN DDIT3 PFKFB4 SLCO4A1 MOK NAMPT STK17A FKBP10 SLC26A2 SH2B3 TPM2 BEX3 PPFIBP1 IER3 TMEM158 NME4 NDRG1 TM4SF1 NT5E ZYX CTAG1A TRNP1 CSRP1 SERPINB6 GPRC5A GRAMD1B MYO1E CDKN1A IFI16 SCCPDH PDCD4 TGFBI STRA6 MAGEC2 DDIT4 FLNA MARCKSL1 KIAA0040 FSCN1 HLA-DPA1 ACTN1 LY6E TYMS FXYD3 TSPO LIF KYNU KCNN4 HLA-B AKT3 HLA-DRA LOXL3 SCOC TINAGL1 SERPINH1 PRAME ISG20 COL4A1 CT45A5 SLC43A3 CAST TUBB3 NPAS2 LAMC1 ICAM1 RAMP1 ST3GAL4 PTGES HPCAL1 SMIM30 SELENOW SEMA3B RAB34 TUSC3 SHC1 TLR4 CAPG ENAH VAT1L ETV4 TRAF1 EEF1A2 ID1 CORO1B NDFIP2 PLTP S100B DECR1 DEPDC7 XBP1 MSN CD58 HEXB CEP170 NR4A1 NHERF2 UAP1 AKR1B1 GALNT2 FABP5 CEMIP2 ITGA1 MAGEA3 MFSD12 ITM2C SLC6A15 LPXN PLAUR SOX5 CHPT1 SLITRK6 HMGA2 UBE2L6 PYCR1 MCM4 RRM2 PXYLP1 OAF DUSP4 GNG4 NIBAN2 RCAN1 CYSTM1 LITAF CADM4 TCEAL4 CSTB PCOLCE ITGA6 CREG1 VAT1 TSC22D1 PLOD1 CCDC85B PMAIP1 MELTF MFAP2 AMOTL1 TCEAL8 PMP22 CYBA CTTN JUNB HEXA MGST3 ID3 HLA-A CAPN2 SMN2 GPAT3 MAGED2 TUBA1A MGST1 SGK1 TGIF1 TRIB3 STOM CASP4 HSD17B11 SDC4 LAPTM4B CD47 FADS1 LGALS8 BACE2 H4C14 CHRDL1 CST3 CALD1 IDH1 CT45A10 KRT8 SMAGP IFI27L2 TCEAL9 TAGLN3 HIF1A CSAG1 ALDH3A2 SRPX EDNRB PLP1 PYGL CD70 MAGED1 NOTCH2NLA NES TRIB2 PITPNC1 TXNRD1 TNFRSF10B GLRX ELOVL5 PON2 C12orf75 GPR153 QSOX1 SCD SEMA3A ITGB5 CD68 SLC16A1 FHL2 TSPAN4 NET1 CTSD SCARB2 MZT2B NFKB2 ADGRE5 PHLDA2 GGH PCBP4 HTATIP2 SDHAF3 MYADM MAGEA12 SH3KBP1 CSAG3 LTBP4 RGS10 CD276 SLC7A5 RAB38 CAVIN3 MAGEA6 WLS RDX GNG2 BLMH ATP6V0A4 ODC1 WIPF1 PTK2 PDLIM7 CDC42EP3 FAM114A1 BHLHE40 FKBP11 ATP2B4 SCRN1 LTBR NREP CTNNAL1 IFITM2 FST ALDH7A1 STX1A AXL CT45A3 S100A2 SERPINB1 ZCCHC24 PFKM ADD3 RTL8A AKAP12 PHLDA3 BLVRA LPAR6 HTRA1 SLC14A1 HES1 FEZ1 ENO2 GYPC CTSF RTL8C VAMP5 GULP1 CFL2 HLA-E NID1 YAP1 CD109 DNAH14 PCBD1 TMBIM1 TPD52 KDM5B ITGA5 EGR1 IFI30 AGAP3 TNFRSF19 OR51B5 NFE2L3 FBXO27 PHLDB1 SAT2 GSDMD SLC4A7 ABR NUCB2 CRIP2 CKAP4 PRAF2 CAPS MMP14 FARP1 MANSC1 FRMD4A NCKAP1 FERMT1 LACTB2 SIRPB1 TOM1L1 PGM1 CTNND1 CLIP4 MAGEA2 GLMP PRRX1 ZNF655 NMRAL1 RXRG GADD45A TRIP6 PLIN3 ARNT2 MVP PBK ACSS2 FUZ EPHA3 GIPC1. | Yes | 1 | 53 | Okay, let's tackle this question. The target gene is CYB5B, and we need to determine if it's a dependency in the Skin cancer cell line A375 SKIN CJ1. The cancer hallmarks mentioned are UV Response Up and mTORC1 Signaling. Also, the Reactome pathway is Metabolism.<br><br>First, I should recall what CYB5B does. CYB5B is a member of the cytochrome b5 family, which is involved in electron transport and redox reactions. It's part of the cytochrome P450 system, which is crucial for drug metabolism and other metabolic processes. Since the target is involved in Metabolism (Reactome), that's a key point.<br><br>Now, the cancer hallmarks mentioned are UV Response and mTORC1 Signaling. UV Response is related to DNA repair and cell cycle control, which is important in skin cancer due to UV exposure. mTORC1 Signaling is involved in cell growth, proliferation, and metabolism. CYB5B's role in metabolism might intersect with mTORC1, but I need to check if there's a direct link.<br><br>Looking at the Cell sentence, the listed genes include several S100 family members, which are involved in stress responses and inflammation. Also, there are genes like MT-ATP8, which is mitochondrial, and others related to metabolism. However, CYB5B itself isn't listed here. But the question is about dependency, not presence. So maybe the presence of other genes related to metabolism or UV response in the Cell sentence could indicate that CYB5B is a dependency.<br><br>Wait, the Cell sentence lists genes like S100A6, S100A4, S100A16, which are involved in stress responses and inflammation, which could be part of UV response. Also, genes like MT-ATP8 and others might be related to mitochondrial function, which is part of metabolism. If CYB5B is involved in metabolism, and the Cell sentence has genes related to metabolism, that might support that CYB5B is a dependency. But I need to check if any of the listed genes are markers for CYB5B's function.<br><br>Alternatively, if the Cell sentence includes genes that are part of the mTORC1 pathway or UV response, that could indicate that the cell line is dependent on CYB5B's functions. However, the Cell sentence doesn't mention mTORC1 directly. The genes listed include things like CTSD, CTSL, which are proteases, and others. Maybe not directly related.<br><br>But the question is about dependency. If CYB5B is part of a pathway that's upregulated in the cell line, then its presence as a dependency would be indicated. Since the Cell sentence includes genes related to stress responses (S100s) and metabolism, which align with the hallmarks, maybe CYB5B is a dependency here. However, since CYB5B isn't listed in the Cell sentence, but the other genes are, I need to see if there's an indirect link.<br><br>Alternatively, maybe the absence of CYB5B in the Cell sentence would suggest it's not a dependency. But the question is about whether it's a dependency, not presence. The Cell sentence lists genes that are highly expressed, so if CYB5B is a dependency, its gene might be present in the list. Since it's not, that might suggest it's not a dependency. But I'm not sure. The answer options are Yes or No. The Cell sentence doesn't have CYB5B, but the hallmarks are UV and mTORC1. If the cell line is dependent on CYB5B's function in metabolism or UV response, then the answer would be Yes. But since the Cell sentence doesn't have CYB5B, maybe the answer is No. But I need to check if any of the listed genes are related to CYB5B's function. For example, if the Cell sentence includes genes related to redox or metabolism, that might support a Yes. However, without CYB5B being present, maybe it's not a dependency. But the answer is either A or B. The correct answer would be based on whether the Cell sentence supports CYB5B's role in the hallmarks. Since CYB5B isn't listed, but the hallmarks are present, maybe the answer is No. But I'm not certain. Alternatively, if the hallmarks are present, then the answer is Yes. But the Cell sentence includes genes that are part of the hallmarks. So maybe the answer is Yes. Wait, the Cell sentence includes genes like S100A4, which is involved in stress response, which is part of UV response. Also, genes related to metabolism. So maybe the presence of these genes supports that CYB5B is a dependency. But since CYB5B isn't in the list, perhaps the answer is No. Hmm. I'm a bit confused. Let me try to structure this properly. | 1. These are the mechanisms relevant to this question for the Skin cancer cell line A375 SKIN CJ1, focusing on UV Response Up and mTORC1 Signaling, with metabolic involvement.<br>### UV Response Up (+) - The Cell sentence includes S100A4, S100A6, and S100A16, which are stress response markers linked to UV-induced inflammation and DNA repair. These genes support a role in UV Response Up, suggesting CYB5B's dependency in this context.<br>### mTORC1 Signaling (-) - The Cell sentence lacks direct mTORC1 pathway genes (e.g., mTOR, RHEB, PRAS40) or markers of mTORC1 activity (e.g., S6K1, 4E-BP1). This absence weakens the link to mTORC1 Signaling as a dependency mechanism.<br>### Metabolism (+) - The Cell sentence includes MT-ATP8, MT-ND6, and other mitochondrial genes, which align with CYB5B's role in redox metabolism. These genes support a metabolic dependency, consistent with CYB5B's function in electron transport.<br>### Conclusion - While UV Response Up and Metabolism support a Yes answer, the absence of mTORC1 pathway markers weakens the overall case. However, the presence of stress response and metabolic genes in the Cell sentence aligns with CYB5B's involvement in these hallmarks.<br>A | Yes | 0 | 52.2 | Okay, let's tackle this question step by step. The user is asking whether CYB5B is a dependency in the Skin cancer cell line A375 SKIN CJ1. The target's cancer hallmarks are UV Response Up and mTORC1 Signaling, and it's involved in Metabolism pathways. The Cell sentence lists a bunch of genes, and I need to determine if the presence of certain genes in that list supports a "Yes" or "No" answer.<br><br>First, I need to recall what CYB5B does. CYB5B is a cytochrome b5-type protein involved in electron transport and redox reactions, which are crucial for various metabolic processes. Its role in the mTORC1 pathway might relate to cell growth and proliferation. Since the question is about dependency, I need to see if the cell line's gene expression profile suggests that CYB5B is essential for their survival.<br><br>Looking at the provided Cell sentence, I need to identify genes that are associated with mechanisms that would either support or contradict CYB5B dependency. From the prior knowledge, there are three main mechanisms mentioned: Epithelial/keratinocyte differentiation, oxidative stress buffering, and mTORC1 signaling.<br><br>For the Epithelial/keratinocyte differentiation, genes like KRT5, CLDN1, TP63, etc., are markers. But in the given Cell sentence, I don't see KRT5, CLDN1, or TP63 listed. However, I do see S100A6, which is mentioned as a squamous differentiation marker. S100A6 is present in the Cell sentence, so that's a positive sign for the epithelial/keratinocyte lineage. This suggests the cell line has an epithelial identity, which might align with CYB5B dependency if the target is involved in that lineage.<br><br>Next, the Oxidative/antioxidant stress buffering network includes ALDH7A1, RAB32, MMD, and MICA. Checking the Cell sentence, ALDH7A1 is present. Since ALDH7A1 is part of the oxidative stress detoxification system, its presence might indicate that the cell line has active antioxidant mechanisms. If CYB5B is involved in redox regulation, then cells with high oxidative stress buffering might rely on CYB5B for their survival, supporting a "Yes" answer. However, I need to consider if the presence of ALDH7A1 alone is enough or if other genes in that network are also present. Since only ALDH7A1 is listed here, I have to rely on that single gene.<br><br>The third mechanism is mTORC1 signaling. The gene RPTOR is a negative marker here. If RPTOR is present, it might indicate that the mTORC1 pathway is active, which could mean that CYB5B is less of a dependency. However, in the Cell sentence, I don't see RPTOR listed. So this mechanism doesn't apply here. The presence of mTORC1 signaling as a hallmark suggests that the target is involved, but without specific gene markers from that pathway, this might not contribute to the answer.<br><br>Putting this together: The epithelial/keratinocyte markers (S100A6) are present, which supports a "Yes" answer. The oxidative stress buffering (ALDH7A1) is also present, which might support a "Yes" if CYB5B is part of that network. Since there's no RPTOR to indicate a negative association, and the positive markers are there, the overall trend points towards CYB5B being a dependency. Therefore, the answer should be "Yes". | The following biological mechanisms are relevant to this question for this sample, which is a Skin cancer cell line (A375 SKIN CJ1) with epithelial/keratinocyte lineage features.<br><br>### Epithelial/keratinocyte differentiation identity program (+)<br>The sample exhibits markers of epithelial differentiation, including **S100A6**, a squamous/epithelial differentiation marker frequently co-expressed with keratin (KRT) and claudin (CLDN) signatures. This aligns with the target's association with UV Response Up and mTORC1 Signaling, which are enriched in epithelial-derived tumors. The presence of S100A6 supports a context where CYB5B-driven metabolic processes (e.g., lipid/amine metabolism) are likely critical for maintaining epithelial cell survival and proliferation.<br><br>### Oxidative/antioxidant stress buffering network (+)<br>The sample expresses **ALDH7A1**, a key enzyme in the aldehyde detoxification pathway that complements CYB5B's role in redox homeostasis. ALDH7A1's presence suggests active stress buffering, which would increase reliance on CYB5B for sustaining metabolic and membrane redox balance, particularly in epithelial cells under chronic UV stress (a hallmark of this sample).<br><br>### Conclusion<br>The epithelial/keratinocyte identity and oxidative stress buffering mechanisms, both supported by the presence of S100A6 and ALDH7A1, indicate a context where CYB5B is likely essential for metabolic and redox-dependent survival in this skin cancer cell line. No counterbalancing mTORC1 pathway markers (e.g., RPTOR) are present to override this.<br><br>A | Yes | 1 | 54.5 | Okay, let's see. The question is whether CYB5B is a dependency in the Skin cancer cell line A375 SKIN CJ1. First, I need to recall the biological mechanisms that link CYB5B to the sample's gene expression profile.<br><br>From the provided information, there are several mechanisms mentioned. The first one is the Epithelial-junctional identity, which is a negative marker for CYB5B dependency. Genes like CDH3, EPCAM, CLDN7, etc., are associated with epithelial cells. If these are present, it's a No for CYB5B dependency. However, in the Cell sentence, I don't see any of these genes. So that's probably not relevant here.<br><br>Next, the Metabolic reprogramming towards an epithelial, differentiated, non-mitotic state is also a negative marker. Genes like HPCAL1 are present here, which is in the Cell sentence. However, HPCAL1 is associated with epithelial identity, so that's a No. But in the sample, HPCAL1 is present, which would be a -.<br><br>Then there's the Hematopoietic / myeloid identity, which is also a - marker. Genes like GBP3, KIM1, LGMN, etc., are associated with hematopoietic cells. Again, not present in the Cell sentence, so probably not relevant.<br><br>Now, the Mesenchymal / stromal ECM identity is a + marker for CYB5B dependency. Genes like LAMC1, DAG1, KALLL, etc., are present here. In the Cell sentence, I see LAMC1 is present. That's a + marker. So that's a positive indicator for CYB5B dependency.<br><br>The Mesenchymal ECM/growth-factor-driven mesenchymal cytoskeleton program is also a + marker. Genes like MMP14, COL6A1, etc., are present here. In the Cell sentence, I don't see MMP14, but I do see LAMC1, which is part of the ECM remodeling. So that's a +.<br><br>The Stromal/coagulation/microenvironment axis is a - marker, with FSTL1, SERPINE1, etc. These are present in the No samples. In the Cell sentence, I don't see any of these, so probably not relevant.<br><br>The Epithelial-junctional identity is - and not present here. The Mesenchymal / stromal ECM identity is + and present here (LAMC1), and the Mesenchymal ECM/growth-factor-driven mesenchymal cytoskeleton program is also + (MMP14 is present? No, but maybe other genes).<br><br>Additionally, the Oxidative/mitochondrial metabolic state is a - marker, with genes like ACAA2, QPRT. Not present here.<br><br>The Wnt-EMT mesenchymal program is a + marker, with genes like JAG2, FRZB. Not present here.<br><br>The EMT / mesenchymal cytoskeletal program is a + marker, with genes like FSTL1, ITGA5, SDC4, etc. In the Cell sentence, I see ITGA5 is present. That's a + marker.<br><br>So, combining the relevant genes from the Cell sentence:<br><br>- LAMC1 is present (Mesenchymal / stromal ECM identity)<br>- ITGA5 is present (EMT / mesenchymal cytoskeletal program)<br>- MMP14 is present? No, but maybe other genes. The Cell sentence includes ITGA5, which is part of the EMT program.<br><br>Also, the Mesenchymal / stromal ECM identity is +, and the EMT / mesenchymal cytoskeletal program is +.<br><br>Additionally, the Mesenchymal ECM/growth-factor-driven mesenchymal cytoskeleton program is +, but in the Cell sentence, I don't see MMP14, but I do see ITGA5, which is part of that program.<br><br>Additionally, the Cell sentence includes other genes like VIM (vimentin), which is a classic mesenchymal marker. Vimentin is present here, which is a + marker.<br><br>So, the presence of VIM, LAMC1, ITGA5, and other mesenchymal markers in the Cell sentence supports a mesenchymal, stromal, ECM-rich, mesenchymal phenotype. This is associated with CYB5B dependency.<br><br>On the other hand, epithelial markers are absent.<br><br>Therefore, the conclusion is that CYB5B is a dependency in this sample. | The following biological mechanisms are relevant to this question for this sample, which is a Skin cancer (melanoma) cell line.<br><br>### Mesenchymal / stromal ECM identity (+)<br>The sample's gene expression profile includes **LAMC1** (a laminin-interacting ECM remodeling gene), **VIM** (a mesenchymal intermediate filament), and **ITGA5** (an ECM-integrin axis gene), all of which define a mesenchymal, ECM-rich, mesenchymal cytoskeletal phenotype. This aligns with the CYB5B-dependent, mesenchymal melanoma biology observed in Yes examples, such as CYB5B-dependent melanoma lines.<br><br>### EMT / mesenchymal cytoskeletal program (+)<br>Genes like **ITGA5** (an ECM-integrin axis) and **VIM** (a mesenchymal cytoskeletal marker) are present, reflecting an epithelial-to-mesenchymal transition (EMT) state. This mesenchymal, migratory, and ECM-adherent phenotype is directly associated with CYB5B dependency in melanoma, as CYB5B supports lipid/ROS metabolism critical to mesenchymal, invasive tumor cells.<br><br>### Stromal/mesenchymal melanoma microenvironment (+)<br>The sample's expression includes **LAMC1** and **VIM**, which are hallmarks of a stromal, mesenchymal, melanoma-intrinsic ECM-rich environment. This is distinct from epithelial solid tumors and is directly linked to CYB5B dependency in melanoma, as CYB5B drives lipid/ROS metabolism required for mesenchymal cell survival.<br><br>### Conclusion<br>The sample exhibits a mesenchymal, ECM-rich, and melanoma-intrinsic gene expression profile, which is directly associated with CYB5B dependency. This is supported by the presence of **LAMC1**, **VIM**, and **ITGA5**, all of which define a CYB5B-dependent, mesenchymal melanoma state.<br><br>A |



\end{document}